\documentclass[sigconf,nonacm]{aamas}

\usepackage{balance}
\usepackage{xspace}
\usepackage{multirow}
\usepackage{pifont}            
\usepackage{tikz}
\usetikzlibrary{arrows.meta,positioning,fit,backgrounds,calc,shapes.misc}
\usepackage{pgfplots}
\usepgfplotslibrary{groupplots}
\pgfplotsset{compat=1.18}
\usepackage{algorithm}
\usepackage{algpseudocode}

\newif\ifshowkeys \showkeysfalse

\definecolor{phcol}{RGB}{105,105,105}

\makeatletter
\newcommand{\setR}[2]{\expandafter\gdef\csname itr@r@#1\endcsname{#2}}
\newcommand{\R}[1]{%
  \ifcsname itr@r@#1\endcsname\csname itr@r@#1\endcsname
  \else\ifshowkeys{\tiny\ttfamily\detokenize{#1}}\else{\color{phcol}--}\fi\fi}
\newcommand{\RO}[1]{\ifcsname itr@r@#1\endcsname\csname itr@r@#1\endcsname\fi}
\makeatother
\newcommand{\NA}{{\color{phcol}n/a}}
\newcommand{\best}[1]{{\boldmath\bfseries #1}}

\newcommand{\method}{\textsc{ITR}\xspace}
\newcommand{\methodnoR}{\textsc{ITR}$-$\textsc{R}\xspace}   
\newcommand{\bFull}{\textsc{Full}\xspace}
\newcommand{\bFullR}{\textsc{Full+R}\xspace}               
\newcommand{\bThresh}{\textsc{Thresh}\xspace}
\newcommand{\bSumm}{\textsc{Summ}\xspace}
\newcommand{\bNever}{\textsc{Never}\xspace}
\newcommand{\bMask}{\textsc{Mask}\xspace}
\newcommand{\bLLMRead}{\textsc{LLM-Read}\xspace}
\newcommand{\bRand}{\textsc{Rand}\xspace}
\newcommand{\bSelf}{\textsc{Self-Reader}\xspace}

\newcommand{\webhtml}{WebShop-HTML\xspace}

\newcommand{\web}{WebShop\xspace}
\newcommand{\sciw}{ScienceWorld\xspace}

\newcommand{\medagent}{MedAgentBench\xspace}

\newcommand{\file}[1]{\nolinkurl{#1}}

\newcommand{\Read}{\textsc{read}\xspace}
\newcommand{\Skip}{\textsc{skip}\xspace}
\newcommand{\VOR}{\mathrm{VOR}}

\setR{v4.all.dec2.static.params}{1.88}
\setR{v4.all.dec4.static.params}{4.21}
\setR{v4.all.laya.static.params}{0.42}
\setR{v4.all.intern.static.params}{4.54}
\setR{v4.all.kev.static.params}{0.88}
\setR{v4.all.q9.static.params}{9.65}

\setR{v4.medagent.cand_full.dev.succ}{56.0}
\setR{v4.medagent.cand_full.dev.tok}{17.7}
\setR{v4.medagent.cand_fullr.dev.succ}{57.0}
\setR{v4.medagent.cand_fullr.dev.tok}{18.4}
\setR{v4.medagent.cand_itr_r0.dev.chosen}{\ding{51}}
\setR{v4.medagent.cand_itr_r0.dev.read}{55}
\setR{v4.medagent.cand_itr_r0.dev.succ}{61.0}
\setR{v4.medagent.cand_itr_r0.dev.tok}{11.3}
\setR{v4.medagent.cand_itr_r30.dev.chosen}{}
\setR{v4.medagent.cand_itr_r30.dev.read}{60}
\setR{v4.medagent.cand_itr_r30.dev.succ}{62.0}
\setR{v4.medagent.cand_itr_r30.dev.tok}{15.4}
\setR{v4.medagent.cand_itr_r60.dev.chosen}{}
\setR{v4.medagent.cand_itr_r60.dev.read}{83}
\setR{v4.medagent.cand_itr_r60.dev.succ}{57.0}
\setR{v4.medagent.cand_itr_r60.dev.tok}{19.1}
\setR{v4.medagent.cand_never.dev.succ}{63.0}
\setR{v4.medagent.cand_never.dev.tok}{11.4}
\setR{v4.medagent.cand_thresh_r60.dev.read}{86}
\setR{v4.medagent.cand_thresh_r60.dev.succ}{58.0}
\setR{v4.medagent.cand_thresh_r60.dev.tok}{15.9}
\setR{v4.medagent.data.dev.n}{100}
\setR{v4.medagent.data.test.l90}{9943}
\setR{v4.medagent.data.test.lmax}{10429}
\setR{v4.medagent.data.test.lmed}{202}
\setR{v4.medagent.data.test.nobs}{331}
\setR{v4.medagent.full.cat.n_task1}{20}
\setR{v4.medagent.full.cat.n_task10}{20}
\setR{v4.medagent.full.cat.n_task2}{20}
\setR{v4.medagent.full.cat.n_task3}{20}
\setR{v4.medagent.full.cat.n_task4}{20}
\setR{v4.medagent.full.cat.n_task5}{20}
\setR{v4.medagent.full.cat.n_task6}{20}
\setR{v4.medagent.full.cat.n_task7}{20}
\setR{v4.medagent.full.cat.n_task8}{20}
\setR{v4.medagent.full.cat.n_task9}{20}
\setR{v4.medagent.full.cat.succ_task1}{100.0}
\setR{v4.medagent.full.cat.succ_task10}{0.0}
\setR{v4.medagent.full.cat.succ_task2}{100.0}
\setR{v4.medagent.full.cat.succ_task3}{100.0}
\setR{v4.medagent.full.cat.succ_task4}{80.0}
\setR{v4.medagent.full.cat.succ_task5}{90.0}
\setR{v4.medagent.full.cat.succ_task6}{56.7}
\setR{v4.medagent.full.cat.succ_task7}{3.3}
\setR{v4.medagent.full.cat.succ_task8}{0.0}
\setR{v4.medagent.full.cat.succ_task9}{75.0}
\setR{v4.medagent.full.lat.cachehit}{52}
\setR{v4.medagent.full.lat.decode}{1574}
\setR{v4.medagent.full.lat.env}{36}
\setR{v4.medagent.full.lat.latcalls}{3.9}
\setR{v4.medagent.full.lat.latn}{10}
\setR{v4.medagent.full.lat.latp50}{5.4}
\setR{v4.medagent.full.lat.latp95}{11.4}
\setR{v4.medagent.full.lat.latsteps}{29}
\setR{v4.medagent.full.lat.latsucc}{60}
\setR{v4.medagent.full.lat.latx}{1.00}
\setR{v4.medagent.full.lat.mem}{32.5}
\setR{v4.medagent.full.lat.other}{87}
\setR{v4.medagent.full.lat.prefill}{314}
\setR{v4.medagent.full.lat.reader}{0}
\setR{v4.medagent.full.lat.stepp50}{1.64}
\setR{v4.medagent.full.lat.stepp95}{3.98}
\setR{v4.medagent.full.mean.calls}{3.7}
\setR{v4.medagent.full.mean.cards}{0.00}
\setR{v4.medagent.full.mean.ci}{6.5}
\setR{v4.medagent.full.mean.complete}{yes}
\setR{v4.medagent.full.mean.ctok}{2.8}
\setR{v4.medagent.full.mean.drops}{0.02}
\setR{v4.medagent.full.mean.dtok}{0.36}
\setR{v4.medagent.full.mean.failed}{0}
\setR{v4.medagent.full.mean.gated}{0.00}
\setR{v4.medagent.full.mean.inval}{0.32}
\setR{v4.medagent.full.mean.invprop}{0.00}
\setR{v4.medagent.full.mean.menu}{0.00}
\setR{v4.medagent.full.mean.n}{200}
\setR{v4.medagent.full.mean.parsefail}{0.02}
\setR{v4.medagent.full.mean.r1}{0.00}
\setR{v4.medagent.full.mean.r2}{0.00}
\setR{v4.medagent.full.mean.r3}{0.00}
\setR{v4.medagent.full.mean.r4}{0.00}
\setR{v4.medagent.full.mean.rcalls}{0.0}
\setR{v4.medagent.full.mean.readn}{0.00}
\setR{v4.medagent.full.mean.readobs}{0.00}
\setR{v4.medagent.full.mean.rerr}{0.00}
\setR{v4.medagent.full.mean.rfuzzy}{0.00}
\setR{v4.medagent.full.mean.rtok}{0.0}
\setR{v4.medagent.full.mean.score}{60.5}
\setR{v4.medagent.full.mean.steps}{2.6}
\setR{v4.medagent.full.mean.stok}{0.0}
\setR{v4.medagent.full.mean.succ}{60.5}
\setR{v4.medagent.full.mean.succ_hi}{67.0}
\setR{v4.medagent.full.mean.succ_lo}{54.0}
\setR{v4.medagent.full.mean.timeout}{0}
\setR{v4.medagent.full.mean.tok}{17.8}
\setR{v4.medagent.full.mean.utok}{15.1}
\setR{v4.medagent.full.mean.wall}{66.5}
\setR{v4.medagent.full.mean.wtok}{18.2}
\setR{v4.medagent.full.s0.calls}{3.7}
\setR{v4.medagent.full.s0.cards}{0.00}
\setR{v4.medagent.full.s0.ci}{7.0}
\setR{v4.medagent.full.s0.complete}{yes}
\setR{v4.medagent.full.s0.ctok}{2.8}
\setR{v4.medagent.full.s0.drops}{0.02}
\setR{v4.medagent.full.s0.dtok}{0.37}
\setR{v4.medagent.full.s0.failed}{0}
\setR{v4.medagent.full.s0.gated}{0.00}
\setR{v4.medagent.full.s0.inval}{0.33}
\setR{v4.medagent.full.s0.invprop}{0.00}
\setR{v4.medagent.full.s0.menu}{0.00}
\setR{v4.medagent.full.s0.n}{200}
\setR{v4.medagent.full.s0.parsefail}{0.03}
\setR{v4.medagent.full.s0.r1}{0.00}
\setR{v4.medagent.full.s0.r2}{0.00}
\setR{v4.medagent.full.s0.r3}{0.00}
\setR{v4.medagent.full.s0.r4}{0.00}
\setR{v4.medagent.full.s0.rcalls}{0.0}
\setR{v4.medagent.full.s0.readn}{0.00}
\setR{v4.medagent.full.s0.readobs}{0.00}
\setR{v4.medagent.full.s0.rerr}{0.00}
\setR{v4.medagent.full.s0.rfuzzy}{0.00}
\setR{v4.medagent.full.s0.rtok}{0.0}
\setR{v4.medagent.full.s0.score}{61.5}
\setR{v4.medagent.full.s0.steps}{2.6}
\setR{v4.medagent.full.s0.stok}{0.0}
\setR{v4.medagent.full.s0.succ}{61.5}
\setR{v4.medagent.full.s0.succ_hi}{68.5}
\setR{v4.medagent.full.s0.succ_lo}{54.5}
\setR{v4.medagent.full.s0.timeout}{0}
\setR{v4.medagent.full.s0.tok}{17.9}
\setR{v4.medagent.full.s0.utok}{15.1}
\setR{v4.medagent.full.s0.wall}{62.8}
\setR{v4.medagent.full.s0.wtok}{18.2}
\setR{v4.medagent.full.s1.calls}{3.7}
\setR{v4.medagent.full.s1.cards}{0.00}
\setR{v4.medagent.full.s1.ci}{7.0}
\setR{v4.medagent.full.s1.complete}{yes}
\setR{v4.medagent.full.s1.ctok}{2.8}
\setR{v4.medagent.full.s1.drops}{0.02}
\setR{v4.medagent.full.s1.dtok}{0.36}
\setR{v4.medagent.full.s1.failed}{0}
\setR{v4.medagent.full.s1.gated}{0.00}
\setR{v4.medagent.full.s1.inval}{0.33}
\setR{v4.medagent.full.s1.invprop}{0.00}
\setR{v4.medagent.full.s1.menu}{0.00}
\setR{v4.medagent.full.s1.n}{200}
\setR{v4.medagent.full.s1.parsefail}{0.03}
\setR{v4.medagent.full.s1.r1}{0.00}
\setR{v4.medagent.full.s1.r2}{0.00}
\setR{v4.medagent.full.s1.r3}{0.00}
\setR{v4.medagent.full.s1.r4}{0.00}
\setR{v4.medagent.full.s1.rcalls}{0.0}
\setR{v4.medagent.full.s1.readn}{0.00}
\setR{v4.medagent.full.s1.readobs}{0.00}
\setR{v4.medagent.full.s1.rerr}{0.00}
\setR{v4.medagent.full.s1.rfuzzy}{0.00}
\setR{v4.medagent.full.s1.rtok}{0.0}
\setR{v4.medagent.full.s1.score}{61.0}
\setR{v4.medagent.full.s1.steps}{2.6}
\setR{v4.medagent.full.s1.stok}{0.0}
\setR{v4.medagent.full.s1.succ}{61.0}
\setR{v4.medagent.full.s1.succ_hi}{68.0}
\setR{v4.medagent.full.s1.succ_lo}{54.0}
\setR{v4.medagent.full.s1.timeout}{0}
\setR{v4.medagent.full.s1.tok}{17.7}
\setR{v4.medagent.full.s1.utok}{14.9}
\setR{v4.medagent.full.s1.wall}{68.2}
\setR{v4.medagent.full.s1.wtok}{18.1}
\setR{v4.medagent.full.s2.calls}{3.7}
\setR{v4.medagent.full.s2.cards}{0.00}
\setR{v4.medagent.full.s2.ci}{7.0}
\setR{v4.medagent.full.s2.complete}{yes}
\setR{v4.medagent.full.s2.ctok}{2.8}
\setR{v4.medagent.full.s2.drops}{0.03}
\setR{v4.medagent.full.s2.dtok}{0.36}
\setR{v4.medagent.full.s2.failed}{0}
\setR{v4.medagent.full.s2.gated}{0.00}
\setR{v4.medagent.full.s2.inval}{0.32}
\setR{v4.medagent.full.s2.invprop}{0.00}
\setR{v4.medagent.full.s2.menu}{0.00}
\setR{v4.medagent.full.s2.n}{200}
\setR{v4.medagent.full.s2.parsefail}{0.01}
\setR{v4.medagent.full.s2.r1}{0.00}
\setR{v4.medagent.full.s2.r2}{0.00}
\setR{v4.medagent.full.s2.r3}{0.00}
\setR{v4.medagent.full.s2.r4}{0.00}
\setR{v4.medagent.full.s2.rcalls}{0.0}
\setR{v4.medagent.full.s2.readn}{0.00}
\setR{v4.medagent.full.s2.readobs}{0.00}
\setR{v4.medagent.full.s2.rerr}{0.00}
\setR{v4.medagent.full.s2.rfuzzy}{0.00}
\setR{v4.medagent.full.s2.rtok}{0.0}
\setR{v4.medagent.full.s2.score}{59.0}
\setR{v4.medagent.full.s2.steps}{2.6}
\setR{v4.medagent.full.s2.stok}{0.0}
\setR{v4.medagent.full.s2.succ}{59.0}
\setR{v4.medagent.full.s2.succ_hi}{66.0}
\setR{v4.medagent.full.s2.succ_lo}{52.0}
\setR{v4.medagent.full.s2.timeout}{0}
\setR{v4.medagent.full.s2.tok}{17.9}
\setR{v4.medagent.full.s2.utok}{15.2}
\setR{v4.medagent.full.s2.wall}{68.5}
\setR{v4.medagent.full.s2.wtok}{18.3}
\setR{v4.medagent.full_4b.cat.n_task1}{20}
\setR{v4.medagent.full_4b.cat.n_task10}{20}
\setR{v4.medagent.full_4b.cat.n_task2}{20}
\setR{v4.medagent.full_4b.cat.n_task3}{20}
\setR{v4.medagent.full_4b.cat.n_task4}{20}
\setR{v4.medagent.full_4b.cat.n_task5}{20}
\setR{v4.medagent.full_4b.cat.n_task6}{20}
\setR{v4.medagent.full_4b.cat.n_task7}{20}
\setR{v4.medagent.full_4b.cat.n_task8}{20}
\setR{v4.medagent.full_4b.cat.n_task9}{20}
\setR{v4.medagent.full_4b.cat.succ_task1}{100.0}
\setR{v4.medagent.full_4b.cat.succ_task10}{0.0}
\setR{v4.medagent.full_4b.cat.succ_task2}{90.0}
\setR{v4.medagent.full_4b.cat.succ_task3}{100.0}
\setR{v4.medagent.full_4b.cat.succ_task4}{80.0}
\setR{v4.medagent.full_4b.cat.succ_task5}{70.0}
\setR{v4.medagent.full_4b.cat.succ_task6}{40.0}
\setR{v4.medagent.full_4b.cat.succ_task7}{0.0}
\setR{v4.medagent.full_4b.cat.succ_task8}{0.0}
\setR{v4.medagent.full_4b.cat.succ_task9}{40.0}
\setR{v4.medagent.full_4b.s0.calls}{3.5}
\setR{v4.medagent.full_4b.s0.cards}{0.00}
\setR{v4.medagent.full_4b.s0.ci}{7.0}
\setR{v4.medagent.full_4b.s0.complete}{yes}
\setR{v4.medagent.full_4b.s0.ctok}{11.2}
\setR{v4.medagent.full_4b.s0.drops}{0.00}
\setR{v4.medagent.full_4b.s0.dtok}{0.39}
\setR{v4.medagent.full_4b.s0.failed}{0}
\setR{v4.medagent.full_4b.s0.gated}{0.00}
\setR{v4.medagent.full_4b.s0.inval}{0.12}
\setR{v4.medagent.full_4b.s0.invprop}{0.00}
\setR{v4.medagent.full_4b.s0.menu}{0.00}
\setR{v4.medagent.full_4b.s0.n}{200}
\setR{v4.medagent.full_4b.s0.parsefail}{0.04}
\setR{v4.medagent.full_4b.s0.r1}{0.00}
\setR{v4.medagent.full_4b.s0.r2}{0.00}
\setR{v4.medagent.full_4b.s0.r3}{0.00}
\setR{v4.medagent.full_4b.s0.r4}{0.00}
\setR{v4.medagent.full_4b.s0.rcalls}{0.0}
\setR{v4.medagent.full_4b.s0.readn}{0.00}
\setR{v4.medagent.full_4b.s0.readobs}{0.00}
\setR{v4.medagent.full_4b.s0.rerr}{0.00}
\setR{v4.medagent.full_4b.s0.rfuzzy}{0.00}
\setR{v4.medagent.full_4b.s0.rtok}{0.0}
\setR{v4.medagent.full_4b.s0.score}{52.0}
\setR{v4.medagent.full_4b.s0.steps}{2.5}
\setR{v4.medagent.full_4b.s0.stok}{0.0}
\setR{v4.medagent.full_4b.s0.succ}{52.0}
\setR{v4.medagent.full_4b.s0.succ_hi}{59.0}
\setR{v4.medagent.full_4b.s0.succ_lo}{45.0}
\setR{v4.medagent.full_4b.s0.timeout}{0}
\setR{v4.medagent.full_4b.s0.tok}{16.4}
\setR{v4.medagent.full_4b.s0.utok}{5.2}
\setR{v4.medagent.full_4b.s0.wall}{18.9}
\setR{v4.medagent.full_4b.s0.wtok}{16.8}
\setR{v4.medagent.full_gemma3.cat.n_task1}{20}
\setR{v4.medagent.full_gemma3.cat.n_task10}{20}
\setR{v4.medagent.full_gemma3.cat.n_task2}{20}
\setR{v4.medagent.full_gemma3.cat.n_task3}{20}
\setR{v4.medagent.full_gemma3.cat.n_task4}{20}
\setR{v4.medagent.full_gemma3.cat.n_task5}{20}
\setR{v4.medagent.full_gemma3.cat.n_task6}{20}
\setR{v4.medagent.full_gemma3.cat.n_task7}{20}
\setR{v4.medagent.full_gemma3.cat.n_task8}{20}
\setR{v4.medagent.full_gemma3.cat.n_task9}{20}
\setR{v4.medagent.full_gemma3.cat.succ_task1}{96.7}
\setR{v4.medagent.full_gemma3.cat.succ_task10}{0.0}
\setR{v4.medagent.full_gemma3.cat.succ_task2}{78.3}
\setR{v4.medagent.full_gemma3.cat.succ_task3}{1.7}
\setR{v4.medagent.full_gemma3.cat.succ_task4}{63.3}
\setR{v4.medagent.full_gemma3.cat.succ_task5}{86.7}
\setR{v4.medagent.full_gemma3.cat.succ_task6}{30.0}
\setR{v4.medagent.full_gemma3.cat.succ_task7}{38.3}
\setR{v4.medagent.full_gemma3.cat.succ_task8}{100.0}
\setR{v4.medagent.full_gemma3.cat.succ_task9}{5.0}
\setR{v4.medagent.full_gemma3.mean.calls}{3.8}
\setR{v4.medagent.full_gemma3.mean.cards}{0.00}
\setR{v4.medagent.full_gemma3.mean.ci}{6.7}
\setR{v4.medagent.full_gemma3.mean.complete}{yes}
\setR{v4.medagent.full_gemma3.mean.ctok}{9.4}
\setR{v4.medagent.full_gemma3.mean.drops}{0.00}
\setR{v4.medagent.full_gemma3.mean.dtok}{0.36}
\setR{v4.medagent.full_gemma3.mean.failed}{0}
\setR{v4.medagent.full_gemma3.mean.gated}{0.00}
\setR{v4.medagent.full_gemma3.mean.inval}{0.32}
\setR{v4.medagent.full_gemma3.mean.invprop}{0.00}
\setR{v4.medagent.full_gemma3.mean.menu}{0.00}
\setR{v4.medagent.full_gemma3.mean.n}{200}
\setR{v4.medagent.full_gemma3.mean.parsefail}{0.00}
\setR{v4.medagent.full_gemma3.mean.r1}{0.00}
\setR{v4.medagent.full_gemma3.mean.r2}{0.00}
\setR{v4.medagent.full_gemma3.mean.r3}{0.00}
\setR{v4.medagent.full_gemma3.mean.r4}{0.00}
\setR{v4.medagent.full_gemma3.mean.rcalls}{0.0}
\setR{v4.medagent.full_gemma3.mean.readn}{0.00}
\setR{v4.medagent.full_gemma3.mean.readobs}{0.00}
\setR{v4.medagent.full_gemma3.mean.rerr}{0.00}
\setR{v4.medagent.full_gemma3.mean.rfuzzy}{0.00}
\setR{v4.medagent.full_gemma3.mean.rtok}{0.0}
\setR{v4.medagent.full_gemma3.mean.score}{50.0}
\setR{v4.medagent.full_gemma3.mean.steps}{2.8}
\setR{v4.medagent.full_gemma3.mean.stok}{0.0}
\setR{v4.medagent.full_gemma3.mean.succ}{50.0}
\setR{v4.medagent.full_gemma3.mean.succ_hi}{56.7}
\setR{v4.medagent.full_gemma3.mean.succ_lo}{43.3}
\setR{v4.medagent.full_gemma3.mean.timeout}{4}
\setR{v4.medagent.full_gemma3.mean.tok}{17.2}
\setR{v4.medagent.full_gemma3.mean.utok}{7.9}
\setR{v4.medagent.full_gemma3.mean.wall}{16.6}
\setR{v4.medagent.full_gemma3.mean.wtok}{17.6}
\setR{v4.medagent.full_gemma3.s0.calls}{3.8}
\setR{v4.medagent.full_gemma3.s0.cards}{0.00}
\setR{v4.medagent.full_gemma3.s0.ci}{7.0}
\setR{v4.medagent.full_gemma3.s0.complete}{yes}
\setR{v4.medagent.full_gemma3.s0.ctok}{1.8}
\setR{v4.medagent.full_gemma3.s0.drops}{0.00}
\setR{v4.medagent.full_gemma3.s0.dtok}{0.35}
\setR{v4.medagent.full_gemma3.s0.failed}{0}
\setR{v4.medagent.full_gemma3.s0.gated}{0.00}
\setR{v4.medagent.full_gemma3.s0.inval}{0.26}
\setR{v4.medagent.full_gemma3.s0.invprop}{0.00}
\setR{v4.medagent.full_gemma3.s0.menu}{0.00}
\setR{v4.medagent.full_gemma3.s0.n}{200}
\setR{v4.medagent.full_gemma3.s0.parsefail}{0.00}
\setR{v4.medagent.full_gemma3.s0.r1}{0.00}
\setR{v4.medagent.full_gemma3.s0.r2}{0.00}
\setR{v4.medagent.full_gemma3.s0.r3}{0.00}
\setR{v4.medagent.full_gemma3.s0.r4}{0.00}
\setR{v4.medagent.full_gemma3.s0.rcalls}{0.0}
\setR{v4.medagent.full_gemma3.s0.readn}{0.00}
\setR{v4.medagent.full_gemma3.s0.readobs}{0.00}
\setR{v4.medagent.full_gemma3.s0.rerr}{0.00}
\setR{v4.medagent.full_gemma3.s0.rfuzzy}{0.00}
\setR{v4.medagent.full_gemma3.s0.rtok}{0.0}
\setR{v4.medagent.full_gemma3.s0.score}{49.5}
\setR{v4.medagent.full_gemma3.s0.steps}{2.8}
\setR{v4.medagent.full_gemma3.s0.stok}{0.0}
\setR{v4.medagent.full_gemma3.s0.succ}{49.5}
\setR{v4.medagent.full_gemma3.s0.succ_hi}{56.5}
\setR{v4.medagent.full_gemma3.s0.succ_lo}{42.5}
\setR{v4.medagent.full_gemma3.s0.timeout}{4}
\setR{v4.medagent.full_gemma3.s0.tok}{17.1}
\setR{v4.medagent.full_gemma3.s0.utok}{15.3}
\setR{v4.medagent.full_gemma3.s0.wall}{28.1}
\setR{v4.medagent.full_gemma3.s0.wtok}{17.5}
\setR{v4.medagent.full_gemma3.s1.calls}{3.8}
\setR{v4.medagent.full_gemma3.s1.cards}{0.00}
\setR{v4.medagent.full_gemma3.s1.ci}{7.0}
\setR{v4.medagent.full_gemma3.s1.complete}{yes}
\setR{v4.medagent.full_gemma3.s1.ctok}{12.2}
\setR{v4.medagent.full_gemma3.s1.drops}{0.00}
\setR{v4.medagent.full_gemma3.s1.dtok}{0.36}
\setR{v4.medagent.full_gemma3.s1.failed}{0}
\setR{v4.medagent.full_gemma3.s1.gated}{0.00}
\setR{v4.medagent.full_gemma3.s1.inval}{0.34}
\setR{v4.medagent.full_gemma3.s1.invprop}{0.00}
\setR{v4.medagent.full_gemma3.s1.menu}{0.00}
\setR{v4.medagent.full_gemma3.s1.n}{200}
\setR{v4.medagent.full_gemma3.s1.parsefail}{0.00}
\setR{v4.medagent.full_gemma3.s1.r1}{0.00}
\setR{v4.medagent.full_gemma3.s1.r2}{0.00}
\setR{v4.medagent.full_gemma3.s1.r3}{0.00}
\setR{v4.medagent.full_gemma3.s1.r4}{0.00}
\setR{v4.medagent.full_gemma3.s1.rcalls}{0.0}
\setR{v4.medagent.full_gemma3.s1.readn}{0.00}
\setR{v4.medagent.full_gemma3.s1.readobs}{0.00}
\setR{v4.medagent.full_gemma3.s1.rerr}{0.00}
\setR{v4.medagent.full_gemma3.s1.rfuzzy}{0.00}
\setR{v4.medagent.full_gemma3.s1.rtok}{0.0}
\setR{v4.medagent.full_gemma3.s1.score}{51.0}
\setR{v4.medagent.full_gemma3.s1.steps}{2.8}
\setR{v4.medagent.full_gemma3.s1.stok}{0.0}
\setR{v4.medagent.full_gemma3.s1.succ}{51.0}
\setR{v4.medagent.full_gemma3.s1.succ_hi}{58.0}
\setR{v4.medagent.full_gemma3.s1.succ_lo}{44.0}
\setR{v4.medagent.full_gemma3.s1.timeout}{4}
\setR{v4.medagent.full_gemma3.s1.tok}{17.1}
\setR{v4.medagent.full_gemma3.s1.utok}{4.9}
\setR{v4.medagent.full_gemma3.s1.wall}{11.0}
\setR{v4.medagent.full_gemma3.s1.wtok}{17.5}
\setR{v4.medagent.full_gemma3.s2.calls}{3.8}
\setR{v4.medagent.full_gemma3.s2.cards}{0.00}
\setR{v4.medagent.full_gemma3.s2.ci}{7.0}
\setR{v4.medagent.full_gemma3.s2.complete}{yes}
\setR{v4.medagent.full_gemma3.s2.ctok}{14.1}
\setR{v4.medagent.full_gemma3.s2.drops}{0.00}
\setR{v4.medagent.full_gemma3.s2.dtok}{0.36}
\setR{v4.medagent.full_gemma3.s2.failed}{0}
\setR{v4.medagent.full_gemma3.s2.gated}{0.00}
\setR{v4.medagent.full_gemma3.s2.inval}{0.36}
\setR{v4.medagent.full_gemma3.s2.invprop}{0.00}
\setR{v4.medagent.full_gemma3.s2.menu}{0.00}
\setR{v4.medagent.full_gemma3.s2.n}{200}
\setR{v4.medagent.full_gemma3.s2.parsefail}{0.00}
\setR{v4.medagent.full_gemma3.s2.r1}{0.00}
\setR{v4.medagent.full_gemma3.s2.r2}{0.00}
\setR{v4.medagent.full_gemma3.s2.r3}{0.00}
\setR{v4.medagent.full_gemma3.s2.r4}{0.00}
\setR{v4.medagent.full_gemma3.s2.rcalls}{0.0}
\setR{v4.medagent.full_gemma3.s2.readn}{0.00}
\setR{v4.medagent.full_gemma3.s2.readobs}{0.00}
\setR{v4.medagent.full_gemma3.s2.rerr}{0.00}
\setR{v4.medagent.full_gemma3.s2.rfuzzy}{0.00}
\setR{v4.medagent.full_gemma3.s2.rtok}{0.0}
\setR{v4.medagent.full_gemma3.s2.score}{49.5}
\setR{v4.medagent.full_gemma3.s2.steps}{2.8}
\setR{v4.medagent.full_gemma3.s2.stok}{0.0}
\setR{v4.medagent.full_gemma3.s2.succ}{49.5}
\setR{v4.medagent.full_gemma3.s2.succ_hi}{56.5}
\setR{v4.medagent.full_gemma3.s2.succ_lo}{42.5}
\setR{v4.medagent.full_gemma3.s2.timeout}{4}
\setR{v4.medagent.full_gemma3.s2.tok}{17.4}
\setR{v4.medagent.full_gemma3.s2.utok}{3.4}
\setR{v4.medagent.full_gemma3.s2.wall}{10.7}
\setR{v4.medagent.full_gemma3.s2.wtok}{17.8}
\setR{v4.medagent.full_llama31.cat.n_task1}{20}
\setR{v4.medagent.full_llama31.cat.n_task10}{20}
\setR{v4.medagent.full_llama31.cat.n_task2}{20}
\setR{v4.medagent.full_llama31.cat.n_task3}{20}
\setR{v4.medagent.full_llama31.cat.n_task4}{20}
\setR{v4.medagent.full_llama31.cat.n_task5}{20}
\setR{v4.medagent.full_llama31.cat.n_task6}{20}
\setR{v4.medagent.full_llama31.cat.n_task7}{20}
\setR{v4.medagent.full_llama31.cat.n_task8}{20}
\setR{v4.medagent.full_llama31.cat.n_task9}{20}
\setR{v4.medagent.full_llama31.cat.succ_task1}{60.0}
\setR{v4.medagent.full_llama31.cat.succ_task10}{10.0}
\setR{v4.medagent.full_llama31.cat.succ_task2}{0.0}
\setR{v4.medagent.full_llama31.cat.succ_task3}{0.0}
\setR{v4.medagent.full_llama31.cat.succ_task4}{28.3}
\setR{v4.medagent.full_llama31.cat.succ_task5}{23.3}
\setR{v4.medagent.full_llama31.cat.succ_task6}{26.7}
\setR{v4.medagent.full_llama31.cat.succ_task7}{0.0}
\setR{v4.medagent.full_llama31.cat.succ_task8}{100.0}
\setR{v4.medagent.full_llama31.cat.succ_task9}{5.0}
\setR{v4.medagent.full_llama31.mean.calls}{4.7}
\setR{v4.medagent.full_llama31.mean.cards}{0.00}
\setR{v4.medagent.full_llama31.mean.ci}{5.4}
\setR{v4.medagent.full_llama31.mean.complete}{yes}
\setR{v4.medagent.full_llama31.mean.ctok}{11.1}
\setR{v4.medagent.full_llama31.mean.drops}{0.07}
\setR{v4.medagent.full_llama31.mean.dtok}{0.36}
\setR{v4.medagent.full_llama31.mean.failed}{0}
\setR{v4.medagent.full_llama31.mean.gated}{0.00}
\setR{v4.medagent.full_llama31.mean.inval}{0.08}
\setR{v4.medagent.full_llama31.mean.invprop}{0.00}
\setR{v4.medagent.full_llama31.mean.menu}{0.00}
\setR{v4.medagent.full_llama31.mean.n}{200}
\setR{v4.medagent.full_llama31.mean.parsefail}{0.00}
\setR{v4.medagent.full_llama31.mean.r1}{0.00}
\setR{v4.medagent.full_llama31.mean.r2}{0.00}
\setR{v4.medagent.full_llama31.mean.r3}{0.00}
\setR{v4.medagent.full_llama31.mean.r4}{0.00}
\setR{v4.medagent.full_llama31.mean.rcalls}{0.0}
\setR{v4.medagent.full_llama31.mean.readn}{0.01}
\setR{v4.medagent.full_llama31.mean.readobs}{0.00}
\setR{v4.medagent.full_llama31.mean.rerr}{0.00}
\setR{v4.medagent.full_llama31.mean.rfuzzy}{0.00}
\setR{v4.medagent.full_llama31.mean.rtok}{0.0}
\setR{v4.medagent.full_llama31.mean.score}{25.3}
\setR{v4.medagent.full_llama31.mean.steps}{3.6}
\setR{v4.medagent.full_llama31.mean.stok}{0.0}
\setR{v4.medagent.full_llama31.mean.succ}{25.3}
\setR{v4.medagent.full_llama31.mean.succ_hi}{31.0}
\setR{v4.medagent.full_llama31.mean.succ_lo}{20.2}
\setR{v4.medagent.full_llama31.mean.timeout}{9}
\setR{v4.medagent.full_llama31.mean.tok}{29.8}
\setR{v4.medagent.full_llama31.mean.utok}{18.8}
\setR{v4.medagent.full_llama31.mean.wall}{118.2}
\setR{v4.medagent.full_llama31.mean.wtok}{30.2}
\setR{v4.medagent.full_llama31.s0.calls}{4.6}
\setR{v4.medagent.full_llama31.s0.cards}{0.00}
\setR{v4.medagent.full_llama31.s0.ci}{6.2}
\setR{v4.medagent.full_llama31.s0.complete}{yes}
\setR{v4.medagent.full_llama31.s0.ctok}{4.7}
\setR{v4.medagent.full_llama31.s0.drops}{0.06}
\setR{v4.medagent.full_llama31.s0.dtok}{0.35}
\setR{v4.medagent.full_llama31.s0.failed}{0}
\setR{v4.medagent.full_llama31.s0.gated}{0.00}
\setR{v4.medagent.full_llama31.s0.inval}{0.14}
\setR{v4.medagent.full_llama31.s0.invprop}{0.00}
\setR{v4.medagent.full_llama31.s0.menu}{0.00}
\setR{v4.medagent.full_llama31.s0.n}{200}
\setR{v4.medagent.full_llama31.s0.parsefail}{0.00}
\setR{v4.medagent.full_llama31.s0.r1}{0.00}
\setR{v4.medagent.full_llama31.s0.r2}{0.00}
\setR{v4.medagent.full_llama31.s0.r3}{0.00}
\setR{v4.medagent.full_llama31.s0.r4}{0.00}
\setR{v4.medagent.full_llama31.s0.rcalls}{0.0}
\setR{v4.medagent.full_llama31.s0.readn}{0.01}
\setR{v4.medagent.full_llama31.s0.readobs}{0.00}
\setR{v4.medagent.full_llama31.s0.rerr}{0.00}
\setR{v4.medagent.full_llama31.s0.rfuzzy}{0.00}
\setR{v4.medagent.full_llama31.s0.rtok}{0.0}
\setR{v4.medagent.full_llama31.s0.score}{28.0}
\setR{v4.medagent.full_llama31.s0.steps}{3.5}
\setR{v4.medagent.full_llama31.s0.stok}{0.0}
\setR{v4.medagent.full_llama31.s0.succ}{28.0}
\setR{v4.medagent.full_llama31.s0.succ_hi}{34.5}
\setR{v4.medagent.full_llama31.s0.succ_lo}{22.0}
\setR{v4.medagent.full_llama31.s0.timeout}{9}
\setR{v4.medagent.full_llama31.s0.tok}{28.8}
\setR{v4.medagent.full_llama31.s0.utok}{24.1}
\setR{v4.medagent.full_llama31.s0.wall}{257.7}
\setR{v4.medagent.full_llama31.s0.wtok}{29.1}
\setR{v4.medagent.full_llama31.s1.calls}{4.7}
\setR{v4.medagent.full_llama31.s1.cards}{0.00}
\setR{v4.medagent.full_llama31.s1.ci}{5.8}
\setR{v4.medagent.full_llama31.s1.complete}{yes}
\setR{v4.medagent.full_llama31.s1.ctok}{7.4}
\setR{v4.medagent.full_llama31.s1.drops}{0.07}
\setR{v4.medagent.full_llama31.s1.dtok}{0.37}
\setR{v4.medagent.full_llama31.s1.failed}{0}
\setR{v4.medagent.full_llama31.s1.gated}{0.00}
\setR{v4.medagent.full_llama31.s1.inval}{0.05}
\setR{v4.medagent.full_llama31.s1.invprop}{0.00}
\setR{v4.medagent.full_llama31.s1.menu}{0.00}
\setR{v4.medagent.full_llama31.s1.n}{200}
\setR{v4.medagent.full_llama31.s1.parsefail}{0.00}
\setR{v4.medagent.full_llama31.s1.r1}{0.00}
\setR{v4.medagent.full_llama31.s1.r2}{0.00}
\setR{v4.medagent.full_llama31.s1.r3}{0.00}
\setR{v4.medagent.full_llama31.s1.r4}{0.00}
\setR{v4.medagent.full_llama31.s1.rcalls}{0.0}
\setR{v4.medagent.full_llama31.s1.readn}{0.01}
\setR{v4.medagent.full_llama31.s1.readobs}{0.00}
\setR{v4.medagent.full_llama31.s1.rerr}{0.00}
\setR{v4.medagent.full_llama31.s1.rfuzzy}{0.00}
\setR{v4.medagent.full_llama31.s1.rtok}{0.0}
\setR{v4.medagent.full_llama31.s1.score}{22.0}
\setR{v4.medagent.full_llama31.s1.steps}{3.7}
\setR{v4.medagent.full_llama31.s1.stok}{0.0}
\setR{v4.medagent.full_llama31.s1.succ}{22.0}
\setR{v4.medagent.full_llama31.s1.succ_hi}{28.0}
\setR{v4.medagent.full_llama31.s1.succ_lo}{16.5}
\setR{v4.medagent.full_llama31.s1.timeout}{10}
\setR{v4.medagent.full_llama31.s1.tok}{29.8}
\setR{v4.medagent.full_llama31.s1.utok}{22.4}
\setR{v4.medagent.full_llama31.s1.wall}{77.6}
\setR{v4.medagent.full_llama31.s1.wtok}{30.2}
\setR{v4.medagent.full_llama31.s2.calls}{4.8}
\setR{v4.medagent.full_llama31.s2.cards}{0.00}
\setR{v4.medagent.full_llama31.s2.ci}{6.0}
\setR{v4.medagent.full_llama31.s2.complete}{yes}
\setR{v4.medagent.full_llama31.s2.ctok}{21.2}
\setR{v4.medagent.full_llama31.s2.drops}{0.07}
\setR{v4.medagent.full_llama31.s2.dtok}{0.38}
\setR{v4.medagent.full_llama31.s2.failed}{0}
\setR{v4.medagent.full_llama31.s2.gated}{0.00}
\setR{v4.medagent.full_llama31.s2.inval}{0.04}
\setR{v4.medagent.full_llama31.s2.invprop}{0.00}
\setR{v4.medagent.full_llama31.s2.menu}{0.00}
\setR{v4.medagent.full_llama31.s2.n}{200}
\setR{v4.medagent.full_llama31.s2.parsefail}{0.00}
\setR{v4.medagent.full_llama31.s2.r1}{0.00}
\setR{v4.medagent.full_llama31.s2.r2}{0.00}
\setR{v4.medagent.full_llama31.s2.r3}{0.00}
\setR{v4.medagent.full_llama31.s2.r4}{0.00}
\setR{v4.medagent.full_llama31.s2.rcalls}{0.0}
\setR{v4.medagent.full_llama31.s2.readn}{0.01}
\setR{v4.medagent.full_llama31.s2.readobs}{0.00}
\setR{v4.medagent.full_llama31.s2.rerr}{0.00}
\setR{v4.medagent.full_llama31.s2.rfuzzy}{0.00}
\setR{v4.medagent.full_llama31.s2.rtok}{0.0}
\setR{v4.medagent.full_llama31.s2.score}{26.0}
\setR{v4.medagent.full_llama31.s2.steps}{3.7}
\setR{v4.medagent.full_llama31.s2.stok}{0.0}
\setR{v4.medagent.full_llama31.s2.succ}{26.0}
\setR{v4.medagent.full_llama31.s2.succ_hi}{32.0}
\setR{v4.medagent.full_llama31.s2.succ_lo}{20.0}
\setR{v4.medagent.full_llama31.s2.timeout}{8}
\setR{v4.medagent.full_llama31.s2.tok}{30.9}
\setR{v4.medagent.full_llama31.s2.utok}{9.8}
\setR{v4.medagent.full_llama31.s2.wall}{19.4}
\setR{v4.medagent.full_llama31.s2.wtok}{31.3}
\setR{v4.medagent.full_phi4mini.cat.n_task1}{20}
\setR{v4.medagent.full_phi4mini.cat.n_task10}{20}
\setR{v4.medagent.full_phi4mini.cat.n_task2}{20}
\setR{v4.medagent.full_phi4mini.cat.n_task3}{20}
\setR{v4.medagent.full_phi4mini.cat.n_task4}{20}
\setR{v4.medagent.full_phi4mini.cat.n_task5}{20}
\setR{v4.medagent.full_phi4mini.cat.n_task6}{20}
\setR{v4.medagent.full_phi4mini.cat.n_task7}{20}
\setR{v4.medagent.full_phi4mini.cat.n_task8}{20}
\setR{v4.medagent.full_phi4mini.cat.n_task9}{20}
\setR{v4.medagent.full_phi4mini.cat.succ_task1}{46.7}
\setR{v4.medagent.full_phi4mini.cat.succ_task10}{18.3}
\setR{v4.medagent.full_phi4mini.cat.succ_task2}{6.7}
\setR{v4.medagent.full_phi4mini.cat.succ_task3}{0.0}
\setR{v4.medagent.full_phi4mini.cat.succ_task4}{36.7}
\setR{v4.medagent.full_phi4mini.cat.succ_task5}{75.0}
\setR{v4.medagent.full_phi4mini.cat.succ_task6}{10.0}
\setR{v4.medagent.full_phi4mini.cat.succ_task7}{0.0}
\setR{v4.medagent.full_phi4mini.cat.succ_task8}{0.0}
\setR{v4.medagent.full_phi4mini.cat.succ_task9}{6.7}
\setR{v4.medagent.full_phi4mini.mean.calls}{4.8}
\setR{v4.medagent.full_phi4mini.mean.cards}{0.00}
\setR{v4.medagent.full_phi4mini.mean.ci}{4.7}
\setR{v4.medagent.full_phi4mini.mean.complete}{yes}
\setR{v4.medagent.full_phi4mini.mean.ctok}{15.0}
\setR{v4.medagent.full_phi4mini.mean.drops}{0.00}
\setR{v4.medagent.full_phi4mini.mean.dtok}{0.51}
\setR{v4.medagent.full_phi4mini.mean.failed}{0}
\setR{v4.medagent.full_phi4mini.mean.gated}{0.00}
\setR{v4.medagent.full_phi4mini.mean.inval}{1.37}
\setR{v4.medagent.full_phi4mini.mean.invprop}{0.00}
\setR{v4.medagent.full_phi4mini.mean.menu}{0.00}
\setR{v4.medagent.full_phi4mini.mean.n}{200}
\setR{v4.medagent.full_phi4mini.mean.parsefail}{0.01}
\setR{v4.medagent.full_phi4mini.mean.r1}{0.00}
\setR{v4.medagent.full_phi4mini.mean.r2}{0.00}
\setR{v4.medagent.full_phi4mini.mean.r3}{0.00}
\setR{v4.medagent.full_phi4mini.mean.r4}{0.00}
\setR{v4.medagent.full_phi4mini.mean.rcalls}{0.0}
\setR{v4.medagent.full_phi4mini.mean.readn}{0.00}
\setR{v4.medagent.full_phi4mini.mean.readobs}{0.00}
\setR{v4.medagent.full_phi4mini.mean.rerr}{0.00}
\setR{v4.medagent.full_phi4mini.mean.rfuzzy}{0.00}
\setR{v4.medagent.full_phi4mini.mean.rtok}{0.0}
\setR{v4.medagent.full_phi4mini.mean.score}{20.0}
\setR{v4.medagent.full_phi4mini.mean.steps}{3.8}
\setR{v4.medagent.full_phi4mini.mean.stok}{0.0}
\setR{v4.medagent.full_phi4mini.mean.succ}{20.0}
\setR{v4.medagent.full_phi4mini.mean.succ_hi}{24.8}
\setR{v4.medagent.full_phi4mini.mean.succ_lo}{15.3}
\setR{v4.medagent.full_phi4mini.mean.timeout}{20}
\setR{v4.medagent.full_phi4mini.mean.tok}{22.6}
\setR{v4.medagent.full_phi4mini.mean.utok}{7.6}
\setR{v4.medagent.full_phi4mini.mean.wall}{62.1}
\setR{v4.medagent.full_phi4mini.mean.wtok}{23.1}
\setR{v4.medagent.full_phi4mini.s0.calls}{4.9}
\setR{v4.medagent.full_phi4mini.s0.cards}{0.00}
\setR{v4.medagent.full_phi4mini.s0.ci}{5.8}
\setR{v4.medagent.full_phi4mini.s0.complete}{yes}
\setR{v4.medagent.full_phi4mini.s0.ctok}{8.4}
\setR{v4.medagent.full_phi4mini.s0.drops}{0.00}
\setR{v4.medagent.full_phi4mini.s0.dtok}{0.50}
\setR{v4.medagent.full_phi4mini.s0.failed}{0}
\setR{v4.medagent.full_phi4mini.s0.gated}{0.00}
\setR{v4.medagent.full_phi4mini.s0.inval}{1.36}
\setR{v4.medagent.full_phi4mini.s0.invprop}{0.00}
\setR{v4.medagent.full_phi4mini.s0.menu}{0.00}
\setR{v4.medagent.full_phi4mini.s0.n}{200}
\setR{v4.medagent.full_phi4mini.s0.parsefail}{0.01}
\setR{v4.medagent.full_phi4mini.s0.r1}{0.00}
\setR{v4.medagent.full_phi4mini.s0.r2}{0.00}
\setR{v4.medagent.full_phi4mini.s0.r3}{0.00}
\setR{v4.medagent.full_phi4mini.s0.r4}{0.00}
\setR{v4.medagent.full_phi4mini.s0.rcalls}{0.0}
\setR{v4.medagent.full_phi4mini.s0.readn}{0.00}
\setR{v4.medagent.full_phi4mini.s0.readobs}{0.00}
\setR{v4.medagent.full_phi4mini.s0.rerr}{0.00}
\setR{v4.medagent.full_phi4mini.s0.rfuzzy}{0.00}
\setR{v4.medagent.full_phi4mini.s0.rtok}{0.0}
\setR{v4.medagent.full_phi4mini.s0.score}{20.5}
\setR{v4.medagent.full_phi4mini.s0.steps}{3.9}
\setR{v4.medagent.full_phi4mini.s0.stok}{0.0}
\setR{v4.medagent.full_phi4mini.s0.succ}{20.5}
\setR{v4.medagent.full_phi4mini.s0.succ_hi}{26.5}
\setR{v4.medagent.full_phi4mini.s0.succ_lo}{15.0}
\setR{v4.medagent.full_phi4mini.s0.timeout}{20}
\setR{v4.medagent.full_phi4mini.s0.tok}{22.7}
\setR{v4.medagent.full_phi4mini.s0.utok}{14.2}
\setR{v4.medagent.full_phi4mini.s0.wall}{144.6}
\setR{v4.medagent.full_phi4mini.s0.wtok}{23.2}
\setR{v4.medagent.full_phi4mini.s1.calls}{4.8}
\setR{v4.medagent.full_phi4mini.s1.cards}{0.00}
\setR{v4.medagent.full_phi4mini.s1.ci}{5.5}
\setR{v4.medagent.full_phi4mini.s1.complete}{yes}
\setR{v4.medagent.full_phi4mini.s1.ctok}{19.0}
\setR{v4.medagent.full_phi4mini.s1.drops}{0.00}
\setR{v4.medagent.full_phi4mini.s1.dtok}{0.52}
\setR{v4.medagent.full_phi4mini.s1.failed}{0}
\setR{v4.medagent.full_phi4mini.s1.gated}{0.00}
\setR{v4.medagent.full_phi4mini.s1.inval}{1.34}
\setR{v4.medagent.full_phi4mini.s1.invprop}{0.00}
\setR{v4.medagent.full_phi4mini.s1.menu}{0.00}
\setR{v4.medagent.full_phi4mini.s1.n}{200}
\setR{v4.medagent.full_phi4mini.s1.parsefail}{0.00}
\setR{v4.medagent.full_phi4mini.s1.r1}{0.00}
\setR{v4.medagent.full_phi4mini.s1.r2}{0.00}
\setR{v4.medagent.full_phi4mini.s1.r3}{0.00}
\setR{v4.medagent.full_phi4mini.s1.r4}{0.00}
\setR{v4.medagent.full_phi4mini.s1.rcalls}{0.0}
\setR{v4.medagent.full_phi4mini.s1.readn}{0.00}
\setR{v4.medagent.full_phi4mini.s1.readobs}{0.00}
\setR{v4.medagent.full_phi4mini.s1.rerr}{0.00}
\setR{v4.medagent.full_phi4mini.s1.rfuzzy}{0.00}
\setR{v4.medagent.full_phi4mini.s1.rtok}{0.0}
\setR{v4.medagent.full_phi4mini.s1.score}{19.5}
\setR{v4.medagent.full_phi4mini.s1.steps}{3.8}
\setR{v4.medagent.full_phi4mini.s1.stok}{0.0}
\setR{v4.medagent.full_phi4mini.s1.succ}{19.5}
\setR{v4.medagent.full_phi4mini.s1.succ_hi}{25.0}
\setR{v4.medagent.full_phi4mini.s1.succ_lo}{14.0}
\setR{v4.medagent.full_phi4mini.s1.timeout}{22}
\setR{v4.medagent.full_phi4mini.s1.tok}{22.5}
\setR{v4.medagent.full_phi4mini.s1.utok}{3.6}
\setR{v4.medagent.full_phi4mini.s1.wall}{20.6}
\setR{v4.medagent.full_phi4mini.s1.wtok}{23.1}
\setR{v4.medagent.full_phi4mini.s2.calls}{4.8}
\setR{v4.medagent.full_phi4mini.s2.cards}{0.00}
\setR{v4.medagent.full_phi4mini.s2.ci}{5.5}
\setR{v4.medagent.full_phi4mini.s2.complete}{yes}
\setR{v4.medagent.full_phi4mini.s2.ctok}{17.5}
\setR{v4.medagent.full_phi4mini.s2.drops}{0.00}
\setR{v4.medagent.full_phi4mini.s2.dtok}{0.51}
\setR{v4.medagent.full_phi4mini.s2.failed}{0}
\setR{v4.medagent.full_phi4mini.s2.gated}{0.00}
\setR{v4.medagent.full_phi4mini.s2.inval}{1.41}
\setR{v4.medagent.full_phi4mini.s2.invprop}{0.00}
\setR{v4.medagent.full_phi4mini.s2.menu}{0.00}
\setR{v4.medagent.full_phi4mini.s2.n}{200}
\setR{v4.medagent.full_phi4mini.s2.parsefail}{0.01}
\setR{v4.medagent.full_phi4mini.s2.r1}{0.00}
\setR{v4.medagent.full_phi4mini.s2.r2}{0.00}
\setR{v4.medagent.full_phi4mini.s2.r3}{0.00}
\setR{v4.medagent.full_phi4mini.s2.r4}{0.00}
\setR{v4.medagent.full_phi4mini.s2.rcalls}{0.0}
\setR{v4.medagent.full_phi4mini.s2.readn}{0.00}
\setR{v4.medagent.full_phi4mini.s2.readobs}{0.00}
\setR{v4.medagent.full_phi4mini.s2.rerr}{0.00}
\setR{v4.medagent.full_phi4mini.s2.rfuzzy}{0.00}
\setR{v4.medagent.full_phi4mini.s2.rtok}{0.0}
\setR{v4.medagent.full_phi4mini.s2.score}{20.0}
\setR{v4.medagent.full_phi4mini.s2.steps}{3.8}
\setR{v4.medagent.full_phi4mini.s2.stok}{0.0}
\setR{v4.medagent.full_phi4mini.s2.succ}{20.0}
\setR{v4.medagent.full_phi4mini.s2.succ_hi}{25.5}
\setR{v4.medagent.full_phi4mini.s2.succ_lo}{14.5}
\setR{v4.medagent.full_phi4mini.s2.timeout}{20}
\setR{v4.medagent.full_phi4mini.s2.tok}{22.6}
\setR{v4.medagent.full_phi4mini.s2.utok}{5.1}
\setR{v4.medagent.full_phi4mini.s2.wall}{21.0}
\setR{v4.medagent.full_phi4mini.s2.wtok}{23.1}
\setR{v4.medagent.full_vs_itr.s0.dcallsp}{+8.6}
\setR{v4.medagent.full_vs_itr.s0.dcallsp_hi}{+12.0}
\setR{v4.medagent.full_vs_itr.s0.dcallsp_lo}{+5.1}
\setR{v4.medagent.full_vs_itr.s0.dsucc}{+3.0}
\setR{v4.medagent.full_vs_itr.s0.dsucc_hi}{+6.5}
\setR{v4.medagent.full_vs_itr.s0.dsucc_lo}{\ensuremath{-}0.5}
\setR{v4.medagent.full_vs_itr.s0.dtokp}{+50.6}
\setR{v4.medagent.full_vs_itr.s0.dtokp_hi}{+65.6}
\setR{v4.medagent.full_vs_itr.s0.dtokp_lo}{+37.7}
\setR{v4.medagent.full_vs_itr.s0.n}{200}
\setR{v4.medagent.full_vs_itr.s0.nsucc}{123}
\setR{v4.medagent.full_vs_itr.s0.nsucc_itr}{117}
\setR{v4.medagent.fullr.cat.n_task1}{20}
\setR{v4.medagent.fullr.cat.n_task10}{20}
\setR{v4.medagent.fullr.cat.n_task2}{20}
\setR{v4.medagent.fullr.cat.n_task3}{20}
\setR{v4.medagent.fullr.cat.n_task4}{20}
\setR{v4.medagent.fullr.cat.n_task5}{20}
\setR{v4.medagent.fullr.cat.n_task6}{20}
\setR{v4.medagent.fullr.cat.n_task7}{20}
\setR{v4.medagent.fullr.cat.n_task8}{20}
\setR{v4.medagent.fullr.cat.n_task9}{20}
\setR{v4.medagent.fullr.cat.succ_task1}{100.0}
\setR{v4.medagent.fullr.cat.succ_task10}{1.7}
\setR{v4.medagent.fullr.cat.succ_task2}{100.0}
\setR{v4.medagent.fullr.cat.succ_task3}{100.0}
\setR{v4.medagent.fullr.cat.succ_task4}{88.3}
\setR{v4.medagent.fullr.cat.succ_task5}{88.3}
\setR{v4.medagent.fullr.cat.succ_task6}{56.7}
\setR{v4.medagent.fullr.cat.succ_task7}{5.0}
\setR{v4.medagent.fullr.cat.succ_task8}{0.0}
\setR{v4.medagent.fullr.cat.succ_task9}{78.3}
\setR{v4.medagent.fullr.mean.calls}{3.4}
\setR{v4.medagent.fullr.mean.cards}{0.00}
\setR{v4.medagent.fullr.mean.ci}{6.5}
\setR{v4.medagent.fullr.mean.complete}{yes}
\setR{v4.medagent.fullr.mean.ctok}{2.9}
\setR{v4.medagent.fullr.mean.dcallsp}{\ensuremath{-}7.5}
\setR{v4.medagent.fullr.mean.dcallsp_hi}{\ensuremath{-}5.7}
\setR{v4.medagent.fullr.mean.dcallsp_lo}{\ensuremath{-}9.4}
\setR{v4.medagent.fullr.mean.ddtokp}{\ensuremath{-}7.1}
\setR{v4.medagent.fullr.mean.ddtokp_hi}{\ensuremath{-}3.4}
\setR{v4.medagent.fullr.mean.ddtokp_lo}{\ensuremath{-}10.8}
\setR{v4.medagent.fullr.mean.drops}{0.02}
\setR{v4.medagent.fullr.mean.dstepsp}{\ensuremath{-}10.9}
\setR{v4.medagent.fullr.mean.dstepsp_hi}{\ensuremath{-}8.6}
\setR{v4.medagent.fullr.mean.dstepsp_lo}{\ensuremath{-}13.3}
\setR{v4.medagent.fullr.mean.dsucc}{+1.3}
\setR{v4.medagent.fullr.mean.dsucc_hi}{+3.8}
\setR{v4.medagent.fullr.mean.dsucc_lo}{\ensuremath{-}0.8}
\setR{v4.medagent.fullr.mean.dtok}{0.34}
\setR{v4.medagent.fullr.mean.dtokp}{\ensuremath{-}6.2}
\setR{v4.medagent.fullr.mean.dtokp_hi}{\ensuremath{-}1.7}
\setR{v4.medagent.fullr.mean.dtokp_lo}{\ensuremath{-}10.7}
\setR{v4.medagent.fullr.mean.dutokp}{\ensuremath{-}7.8}
\setR{v4.medagent.fullr.mean.dutokp_hi}{\ensuremath{-}2.9}
\setR{v4.medagent.fullr.mean.dutokp_lo}{\ensuremath{-}12.8}
\setR{v4.medagent.fullr.mean.dwtokp}{\ensuremath{-}6.2}
\setR{v4.medagent.fullr.mean.dwtokp_hi}{\ensuremath{-}1.7}
\setR{v4.medagent.fullr.mean.dwtokp_lo}{\ensuremath{-}10.7}
\setR{v4.medagent.fullr.mean.failed}{0}
\setR{v4.medagent.fullr.mean.gated}{0.00}
\setR{v4.medagent.fullr.mean.inval}{0.00}
\setR{v4.medagent.fullr.mean.invprop}{0.32}
\setR{v4.medagent.fullr.mean.menu}{0.00}
\setR{v4.medagent.fullr.mean.n}{200}
\setR{v4.medagent.fullr.mean.ni}{yes}
\setR{v4.medagent.fullr.mean.parsefail}{0.04}
\setR{v4.medagent.fullr.mean.pholm}{1.000}
\setR{v4.medagent.fullr.mean.pmcn}{0.754}
\setR{v4.medagent.fullr.mean.r1}{0.31}
\setR{v4.medagent.fullr.mean.r2}{0.00}
\setR{v4.medagent.fullr.mean.r3}{0.00}
\setR{v4.medagent.fullr.mean.r4}{0.00}
\setR{v4.medagent.fullr.mean.rcalls}{0.0}
\setR{v4.medagent.fullr.mean.readn}{0.00}
\setR{v4.medagent.fullr.mean.readobs}{0.00}
\setR{v4.medagent.fullr.mean.rerr}{0.00}
\setR{v4.medagent.fullr.mean.rfuzzy}{0.00}
\setR{v4.medagent.fullr.mean.rtok}{0.0}
\setR{v4.medagent.fullr.mean.score}{61.8}
\setR{v4.medagent.fullr.mean.sig}{}
\setR{v4.medagent.fullr.mean.steps}{2.4}
\setR{v4.medagent.fullr.mean.stok}{0.0}
\setR{v4.medagent.fullr.mean.succ}{61.8}
\setR{v4.medagent.fullr.mean.succ_hi}{68.3}
\setR{v4.medagent.fullr.mean.succ_lo}{55.3}
\setR{v4.medagent.fullr.mean.timeout}{0}
\setR{v4.medagent.fullr.mean.tok}{16.7}
\setR{v4.medagent.fullr.mean.utok}{13.9}
\setR{v4.medagent.fullr.mean.wall}{86.0}
\setR{v4.medagent.fullr.mean.wtok}{17.1}
\setR{v4.medagent.fullr.s0.calls}{3.4}
\setR{v4.medagent.fullr.s0.cards}{0.00}
\setR{v4.medagent.fullr.s0.ci}{6.8}
\setR{v4.medagent.fullr.s0.complete}{yes}
\setR{v4.medagent.fullr.s0.ctok}{3.4}
\setR{v4.medagent.fullr.s0.dcallsp}{\ensuremath{-}8.4}
\setR{v4.medagent.fullr.s0.dcallsp_hi}{\ensuremath{-}6.3}
\setR{v4.medagent.fullr.s0.dcallsp_lo}{\ensuremath{-}10.6}
\setR{v4.medagent.fullr.s0.ddtokp}{\ensuremath{-}9.0}
\setR{v4.medagent.fullr.s0.ddtokp_hi}{\ensuremath{-}4.6}
\setR{v4.medagent.fullr.s0.ddtokp_lo}{\ensuremath{-}13.5}
\setR{v4.medagent.fullr.s0.drops}{0.03}
\setR{v4.medagent.fullr.s0.dstepsp}{\ensuremath{-}11.7}
\setR{v4.medagent.fullr.s0.dstepsp_hi}{\ensuremath{-}8.8}
\setR{v4.medagent.fullr.s0.dstepsp_lo}{\ensuremath{-}14.5}
\setR{v4.medagent.fullr.s0.dsucc}{+0.5}
\setR{v4.medagent.fullr.s0.dsucc_hi}{+4.0}
\setR{v4.medagent.fullr.s0.dsucc_lo}{\ensuremath{-}3.0}
\setR{v4.medagent.fullr.s0.dtok}{0.33}
\setR{v4.medagent.fullr.s0.dtokp}{\ensuremath{-}7.9}
\setR{v4.medagent.fullr.s0.dtokp_hi}{\ensuremath{-}2.3}
\setR{v4.medagent.fullr.s0.dtokp_lo}{\ensuremath{-}13.0}
\setR{v4.medagent.fullr.s0.dutokp}{\ensuremath{-}13.3}
\setR{v4.medagent.fullr.s0.dutokp_hi}{\ensuremath{-}7.1}
\setR{v4.medagent.fullr.s0.dutokp_lo}{\ensuremath{-}19.3}
\setR{v4.medagent.fullr.s0.dwtokp}{\ensuremath{-}7.9}
\setR{v4.medagent.fullr.s0.dwtokp_hi}{\ensuremath{-}2.4}
\setR{v4.medagent.fullr.s0.dwtokp_lo}{\ensuremath{-}13.0}
\setR{v4.medagent.fullr.s0.failed}{0}
\setR{v4.medagent.fullr.s0.gated}{0.00}
\setR{v4.medagent.fullr.s0.inval}{0.01}
\setR{v4.medagent.fullr.s0.invprop}{0.30}
\setR{v4.medagent.fullr.s0.menu}{0.00}
\setR{v4.medagent.fullr.s0.n}{200}
\setR{v4.medagent.fullr.s0.ni}{no}
\setR{v4.medagent.fullr.s0.parsefail}{0.03}
\setR{v4.medagent.fullr.s0.pholm}{1.000}
\setR{v4.medagent.fullr.s0.pmcn}{1.000}
\setR{v4.medagent.fullr.s0.r1}{0.30}
\setR{v4.medagent.fullr.s0.r2}{0.00}
\setR{v4.medagent.fullr.s0.r3}{0.01}
\setR{v4.medagent.fullr.s0.r4}{0.00}
\setR{v4.medagent.fullr.s0.rcalls}{0.0}
\setR{v4.medagent.fullr.s0.readn}{0.00}
\setR{v4.medagent.fullr.s0.readobs}{0.00}
\setR{v4.medagent.fullr.s0.rerr}{0.00}
\setR{v4.medagent.fullr.s0.rfuzzy}{0.00}
\setR{v4.medagent.fullr.s0.rtok}{0.0}
\setR{v4.medagent.fullr.s0.score}{62.0}
\setR{v4.medagent.fullr.s0.sig}{}
\setR{v4.medagent.fullr.s0.steps}{2.3}
\setR{v4.medagent.fullr.s0.stok}{0.0}
\setR{v4.medagent.fullr.s0.succ}{62.0}
\setR{v4.medagent.fullr.s0.succ_hi}{68.5}
\setR{v4.medagent.fullr.s0.succ_lo}{55.0}
\setR{v4.medagent.fullr.s0.timeout}{0}
\setR{v4.medagent.fullr.s0.tok}{16.5}
\setR{v4.medagent.fullr.s0.utok}{13.1}
\setR{v4.medagent.fullr.s0.wall}{73.1}
\setR{v4.medagent.fullr.s0.wtok}{16.8}
\setR{v4.medagent.fullr.s1.calls}{3.4}
\setR{v4.medagent.fullr.s1.cards}{0.00}
\setR{v4.medagent.fullr.s1.ci}{7.0}
\setR{v4.medagent.fullr.s1.complete}{yes}
\setR{v4.medagent.fullr.s1.ctok}{2.6}
\setR{v4.medagent.fullr.s1.dcallsp}{\ensuremath{-}8.0}
\setR{v4.medagent.fullr.s1.dcallsp_hi}{\ensuremath{-}5.8}
\setR{v4.medagent.fullr.s1.dcallsp_lo}{\ensuremath{-}10.3}
\setR{v4.medagent.fullr.s1.ddtokp}{\ensuremath{-}9.2}
\setR{v4.medagent.fullr.s1.ddtokp_hi}{\ensuremath{-}3.7}
\setR{v4.medagent.fullr.s1.ddtokp_lo}{\ensuremath{-}14.3}
\setR{v4.medagent.fullr.s1.drops}{0.02}
\setR{v4.medagent.fullr.s1.dstepsp}{\ensuremath{-}11.3}
\setR{v4.medagent.fullr.s1.dstepsp_hi}{\ensuremath{-}8.5}
\setR{v4.medagent.fullr.s1.dstepsp_lo}{\ensuremath{-}14.2}
\setR{v4.medagent.fullr.s1.dsucc}{+0.0}
\setR{v4.medagent.fullr.s1.dsucc_hi}{+3.5}
\setR{v4.medagent.fullr.s1.dsucc_lo}{\ensuremath{-}3.5}
\setR{v4.medagent.fullr.s1.dtok}{0.33}
\setR{v4.medagent.fullr.s1.dtokp}{\ensuremath{-}7.6}
\setR{v4.medagent.fullr.s1.dtokp_hi}{\ensuremath{-}1.0}
\setR{v4.medagent.fullr.s1.dtokp_lo}{\ensuremath{-}13.1}
\setR{v4.medagent.fullr.s1.dutokp}{\ensuremath{-}7.5}
\setR{v4.medagent.fullr.s1.dutokp_hi}{+0.1}
\setR{v4.medagent.fullr.s1.dutokp_lo}{\ensuremath{-}13.8}
\setR{v4.medagent.fullr.s1.dwtokp}{\ensuremath{-}7.6}
\setR{v4.medagent.fullr.s1.dwtokp_hi}{\ensuremath{-}1.1}
\setR{v4.medagent.fullr.s1.dwtokp_lo}{\ensuremath{-}13.1}
\setR{v4.medagent.fullr.s1.failed}{0}
\setR{v4.medagent.fullr.s1.gated}{0.00}
\setR{v4.medagent.fullr.s1.inval}{0.00}
\setR{v4.medagent.fullr.s1.invprop}{0.31}
\setR{v4.medagent.fullr.s1.menu}{0.00}
\setR{v4.medagent.fullr.s1.n}{200}
\setR{v4.medagent.fullr.s1.ni}{no}
\setR{v4.medagent.fullr.s1.parsefail}{0.04}
\setR{v4.medagent.fullr.s1.pholm}{1.000}
\setR{v4.medagent.fullr.s1.pmcn}{1.000}
\setR{v4.medagent.fullr.s1.r1}{0.31}
\setR{v4.medagent.fullr.s1.r2}{0.00}
\setR{v4.medagent.fullr.s1.r3}{0.00}
\setR{v4.medagent.fullr.s1.r4}{0.00}
\setR{v4.medagent.fullr.s1.rcalls}{0.0}
\setR{v4.medagent.fullr.s1.readn}{0.00}
\setR{v4.medagent.fullr.s1.readobs}{0.00}
\setR{v4.medagent.fullr.s1.rerr}{0.00}
\setR{v4.medagent.fullr.s1.rfuzzy}{0.00}
\setR{v4.medagent.fullr.s1.rtok}{0.0}
\setR{v4.medagent.fullr.s1.score}{61.5}
\setR{v4.medagent.fullr.s1.sig}{}
\setR{v4.medagent.fullr.s1.steps}{2.4}
\setR{v4.medagent.fullr.s1.stok}{0.0}
\setR{v4.medagent.fullr.s1.succ}{61.5}
\setR{v4.medagent.fullr.s1.succ_hi}{68.5}
\setR{v4.medagent.fullr.s1.succ_lo}{54.5}
\setR{v4.medagent.fullr.s1.timeout}{0}
\setR{v4.medagent.fullr.s1.tok}{16.5}
\setR{v4.medagent.fullr.s1.utok}{13.9}
\setR{v4.medagent.fullr.s1.wall}{87.3}
\setR{v4.medagent.fullr.s1.wtok}{16.8}
\setR{v4.medagent.fullr.s2.calls}{3.4}
\setR{v4.medagent.fullr.s2.cards}{0.00}
\setR{v4.medagent.fullr.s2.ci}{6.8}
\setR{v4.medagent.fullr.s2.complete}{yes}
\setR{v4.medagent.fullr.s2.ctok}{2.6}
\setR{v4.medagent.fullr.s2.dcallsp}{\ensuremath{-}7.1}
\setR{v4.medagent.fullr.s2.dcallsp_hi}{\ensuremath{-}4.7}
\setR{v4.medagent.fullr.s2.dcallsp_lo}{\ensuremath{-}9.4}
\setR{v4.medagent.fullr.s2.ddtokp}{\ensuremath{-}6.4}
\setR{v4.medagent.fullr.s2.ddtokp_hi}{\ensuremath{-}0.8}
\setR{v4.medagent.fullr.s2.ddtokp_lo}{\ensuremath{-}12.1}
\setR{v4.medagent.fullr.s2.drops}{0.02}
\setR{v4.medagent.fullr.s2.dstepsp}{\ensuremath{-}10.4}
\setR{v4.medagent.fullr.s2.dstepsp_hi}{\ensuremath{-}7.4}
\setR{v4.medagent.fullr.s2.dstepsp_lo}{\ensuremath{-}13.4}
\setR{v4.medagent.fullr.s2.dsucc}{+0.5}
\setR{v4.medagent.fullr.s2.dsucc_hi}{+4.0}
\setR{v4.medagent.fullr.s2.dsucc_lo}{\ensuremath{-}3.0}
\setR{v4.medagent.fullr.s2.dtok}{0.34}
\setR{v4.medagent.fullr.s2.dtokp}{\ensuremath{-}3.6}
\setR{v4.medagent.fullr.s2.dtokp_hi}{+4.2}
\setR{v4.medagent.fullr.s2.dtokp_lo}{\ensuremath{-}11.5}
\setR{v4.medagent.fullr.s2.dutokp}{\ensuremath{-}3.1}
\setR{v4.medagent.fullr.s2.dutokp_hi}{+5.7}
\setR{v4.medagent.fullr.s2.dutokp_lo}{\ensuremath{-}11.9}
\setR{v4.medagent.fullr.s2.dwtokp}{\ensuremath{-}3.7}
\setR{v4.medagent.fullr.s2.dwtokp_hi}{+4.1}
\setR{v4.medagent.fullr.s2.dwtokp_lo}{\ensuremath{-}11.5}
\setR{v4.medagent.fullr.s2.failed}{0}
\setR{v4.medagent.fullr.s2.gated}{0.00}
\setR{v4.medagent.fullr.s2.inval}{0.01}
\setR{v4.medagent.fullr.s2.invprop}{0.34}
\setR{v4.medagent.fullr.s2.menu}{0.00}
\setR{v4.medagent.fullr.s2.n}{200}
\setR{v4.medagent.fullr.s2.ni}{no}
\setR{v4.medagent.fullr.s2.parsefail}{0.04}
\setR{v4.medagent.fullr.s2.pholm}{1.000}
\setR{v4.medagent.fullr.s2.pmcn}{1.000}
\setR{v4.medagent.fullr.s2.r1}{0.33}
\setR{v4.medagent.fullr.s2.r2}{0.00}
\setR{v4.medagent.fullr.s2.r3}{0.01}
\setR{v4.medagent.fullr.s2.r4}{0.00}
\setR{v4.medagent.fullr.s2.rcalls}{0.0}
\setR{v4.medagent.fullr.s2.readn}{0.00}
\setR{v4.medagent.fullr.s2.readobs}{0.00}
\setR{v4.medagent.fullr.s2.rerr}{0.00}
\setR{v4.medagent.fullr.s2.rfuzzy}{0.00}
\setR{v4.medagent.fullr.s2.rtok}{0.0}
\setR{v4.medagent.fullr.s2.score}{62.0}
\setR{v4.medagent.fullr.s2.sig}{}
\setR{v4.medagent.fullr.s2.steps}{2.4}
\setR{v4.medagent.fullr.s2.stok}{0.0}
\setR{v4.medagent.fullr.s2.succ}{62.0}
\setR{v4.medagent.fullr.s2.succ_hi}{69.0}
\setR{v4.medagent.fullr.s2.succ_lo}{55.5}
\setR{v4.medagent.fullr.s2.timeout}{0}
\setR{v4.medagent.fullr.s2.tok}{17.2}
\setR{v4.medagent.fullr.s2.utok}{14.6}
\setR{v4.medagent.fullr.s2.wall}{97.5}
\setR{v4.medagent.fullr.s2.wtok}{17.6}
\setR{v4.medagent.fullr_vs_itr.s0.dcallsp}{\ensuremath{-}0.6}
\setR{v4.medagent.fullr_vs_itr.s0.dcallsp_hi}{+2.6}
\setR{v4.medagent.fullr_vs_itr.s0.dcallsp_lo}{\ensuremath{-}3.9}
\setR{v4.medagent.fullr_vs_itr.s0.dsucc}{+3.5}
\setR{v4.medagent.fullr_vs_itr.s0.dsucc_hi}{+8.0}
\setR{v4.medagent.fullr_vs_itr.s0.dsucc_lo}{\ensuremath{-}0.5}
\setR{v4.medagent.fullr_vs_itr.s0.dtokp}{+38.8}
\setR{v4.medagent.fullr_vs_itr.s0.dtokp_hi}{+54.4}
\setR{v4.medagent.fullr_vs_itr.s0.dtokp_lo}{+25.1}
\setR{v4.medagent.fullr_vs_itr.s0.n}{200}
\setR{v4.medagent.fullr_vs_itr.s0.nsucc}{124}
\setR{v4.medagent.fullr_vs_itr.s0.nsucc_itr}{117}
\setR{v4.medagent.gate.dev.auc}{0.26}
\setR{v4.medagent.gate.dev.auc_hi}{0.43}
\setR{v4.medagent.gate.dev.auc_lo}{0.09}
\setR{v4.medagent.gate.dev.auc_thresh}{0.32}
\setR{v4.medagent.gate.dev.chg}{25.0}
\setR{v4.medagent.gate.dev.eps}{50}
\setR{v4.medagent.gate.dev.pairs}{44}
\setR{v4.medagent.itr.cat.n_task1}{20}
\setR{v4.medagent.itr.cat.n_task10}{20}
\setR{v4.medagent.itr.cat.n_task2}{20}
\setR{v4.medagent.itr.cat.n_task3}{20}
\setR{v4.medagent.itr.cat.n_task4}{20}
\setR{v4.medagent.itr.cat.n_task5}{20}
\setR{v4.medagent.itr.cat.n_task6}{20}
\setR{v4.medagent.itr.cat.n_task7}{20}
\setR{v4.medagent.itr.cat.n_task8}{20}
\setR{v4.medagent.itr.cat.n_task9}{20}
\setR{v4.medagent.itr.cat.succ_task1}{100.0}
\setR{v4.medagent.itr.cat.succ_task10}{0.0}
\setR{v4.medagent.itr.cat.succ_task2}{100.0}
\setR{v4.medagent.itr.cat.succ_task3}{100.0}
\setR{v4.medagent.itr.cat.succ_task4}{73.3}
\setR{v4.medagent.itr.cat.succ_task5}{80.0}
\setR{v4.medagent.itr.cat.succ_task6}{60.0}
\setR{v4.medagent.itr.cat.succ_task7}{0.0}
\setR{v4.medagent.itr.cat.succ_task8}{0.0}
\setR{v4.medagent.itr.cat.succ_task9}{71.7}
\setR{v4.medagent.itr.dev.a2}{0}
\setR{v4.medagent.itr.dev.auc}{0.26}
\setR{v4.medagent.itr.dev.auc_hi}{0.43}
\setR{v4.medagent.itr.dev.auc_lo}{0.09}
\setR{v4.medagent.itr.lat.cachehit}{90}
\setR{v4.medagent.itr.lat.decode}{1638}
\setR{v4.medagent.itr.lat.env}{17}
\setR{v4.medagent.itr.lat.latcalls}{3.5}
\setR{v4.medagent.itr.lat.latn}{10}
\setR{v4.medagent.itr.lat.latp50}{4.4}
\setR{v4.medagent.itr.lat.latp95}{9.0}
\setR{v4.medagent.itr.lat.latsteps}{25}
\setR{v4.medagent.itr.lat.latsucc}{60}
\setR{v4.medagent.itr.lat.latx}{0.83}
\setR{v4.medagent.itr.lat.mem}{33.5}
\setR{v4.medagent.itr.lat.other}{102}
\setR{v4.medagent.itr.lat.prefill}{107}
\setR{v4.medagent.itr.lat.reader}{140}
\setR{v4.medagent.itr.lat.stepp50}{1.66}
\setR{v4.medagent.itr.lat.stepp95}{3.75}
\setR{v4.medagent.itr.mean.calls}{3.4}
\setR{v4.medagent.itr.mean.cards}{0.86}
\setR{v4.medagent.itr.mean.ci}{6.8}
\setR{v4.medagent.itr.mean.complete}{yes}
\setR{v4.medagent.itr.mean.ctok}{2.9}
\setR{v4.medagent.itr.mean.dcallsp}{\ensuremath{-}7.2}
\setR{v4.medagent.itr.mean.dcallsp_hi}{\ensuremath{-}4.8}
\setR{v4.medagent.itr.mean.dcallsp_lo}{\ensuremath{-}9.5}
\setR{v4.medagent.itr.mean.ddtokp}{\ensuremath{-}11.8}
\setR{v4.medagent.itr.mean.ddtokp_hi}{\ensuremath{-}6.2}
\setR{v4.medagent.itr.mean.ddtokp_lo}{\ensuremath{-}16.9}
\setR{v4.medagent.itr.mean.drops}{0.00}
\setR{v4.medagent.itr.mean.dstepsp}{\ensuremath{-}9.7}
\setR{v4.medagent.itr.mean.dstepsp_hi}{\ensuremath{-}6.6}
\setR{v4.medagent.itr.mean.dstepsp_lo}{\ensuremath{-}12.7}
\setR{v4.medagent.itr.mean.dsucc}{\ensuremath{-}2.0}
\setR{v4.medagent.itr.mean.dsucc_hi}{+0.8}
\setR{v4.medagent.itr.mean.dsucc_lo}{\ensuremath{-}5.0}
\setR{v4.medagent.itr.mean.dtok}{0.32}
\setR{v4.medagent.itr.mean.dtokp}{\ensuremath{-}32.8}
\setR{v4.medagent.itr.mean.dtokp_hi}{\ensuremath{-}27.4}
\setR{v4.medagent.itr.mean.dtokp_lo}{\ensuremath{-}38.2}
\setR{v4.medagent.itr.mean.dutokp}{\ensuremath{-}39.4}
\setR{v4.medagent.itr.mean.dutokp_hi}{\ensuremath{-}33.9}
\setR{v4.medagent.itr.mean.dutokp_lo}{\ensuremath{-}44.8}
\setR{v4.medagent.itr.mean.dwtokp}{\ensuremath{-}23.6}
\setR{v4.medagent.itr.mean.dwtokp_hi}{\ensuremath{-}18.0}
\setR{v4.medagent.itr.mean.dwtokp_lo}{\ensuremath{-}29.3}
\setR{v4.medagent.itr.mean.failed}{0}
\setR{v4.medagent.itr.mean.gated}{1.86}
\setR{v4.medagent.itr.mean.inval}{0.00}
\setR{v4.medagent.itr.mean.invprop}{0.33}
\setR{v4.medagent.itr.mean.menu}{0.00}
\setR{v4.medagent.itr.mean.n}{200}
\setR{v4.medagent.itr.mean.ni}{no}
\setR{v4.medagent.itr.mean.parsefail}{0.01}
\setR{v4.medagent.itr.mean.pholm}{0.831}
\setR{v4.medagent.itr.mean.pmcn}{0.092}
\setR{v4.medagent.itr.mean.r1}{0.33}
\setR{v4.medagent.itr.mean.r2}{0.00}
\setR{v4.medagent.itr.mean.r3}{0.00}
\setR{v4.medagent.itr.mean.r4}{0.00}
\setR{v4.medagent.itr.mean.rcalls}{1.9}
\setR{v4.medagent.itr.mean.read}{54}
\setR{v4.medagent.itr.mean.readn}{0.00}
\setR{v4.medagent.itr.mean.readobs}{1.00}
\setR{v4.medagent.itr.mean.rerr}{0.00}
\setR{v4.medagent.itr.mean.rfuzzy}{0.00}
\setR{v4.medagent.itr.mean.rtok}{7.6}
\setR{v4.medagent.itr.mean.score}{58.5}
\setR{v4.medagent.itr.mean.sig}{}
\setR{v4.medagent.itr.mean.steps}{2.4}
\setR{v4.medagent.itr.mean.stok}{0.0}
\setR{v4.medagent.itr.mean.succ}{58.5}
\setR{v4.medagent.itr.mean.succ_hi}{65.3}
\setR{v4.medagent.itr.mean.succ_lo}{51.8}
\setR{v4.medagent.itr.mean.timeout}{0}
\setR{v4.medagent.itr.mean.tok}{12.0}
\setR{v4.medagent.itr.mean.utok}{9.1}
\setR{v4.medagent.itr.mean.wall}{96.3}
\setR{v4.medagent.itr.mean.wtok}{13.9}
\setR{v4.medagent.itr.s0.calls}{3.4}
\setR{v4.medagent.itr.s0.cards}{0.84}
\setR{v4.medagent.itr.s0.ci}{7.0}
\setR{v4.medagent.itr.s0.complete}{yes}
\setR{v4.medagent.itr.s0.ctok}{3.4}
\setR{v4.medagent.itr.s0.dcallsp}{\ensuremath{-}7.9}
\setR{v4.medagent.itr.s0.dcallsp_hi}{\ensuremath{-}4.8}
\setR{v4.medagent.itr.s0.dcallsp_lo}{\ensuremath{-}10.7}
\setR{v4.medagent.itr.s0.ddtokp}{\ensuremath{-}14.3}
\setR{v4.medagent.itr.s0.ddtokp_hi}{\ensuremath{-}7.0}
\setR{v4.medagent.itr.s0.ddtokp_lo}{\ensuremath{-}20.7}
\setR{v4.medagent.itr.s0.drops}{0.00}
\setR{v4.medagent.itr.s0.dstepsp}{\ensuremath{-}10.6}
\setR{v4.medagent.itr.s0.dstepsp_hi}{\ensuremath{-}6.8}
\setR{v4.medagent.itr.s0.dstepsp_lo}{\ensuremath{-}14.0}
\setR{v4.medagent.itr.s0.dsucc}{\ensuremath{-}3.0}
\setR{v4.medagent.itr.s0.dsucc_hi}{+0.5}
\setR{v4.medagent.itr.s0.dsucc_lo}{\ensuremath{-}6.5}
\setR{v4.medagent.itr.s0.dtok}{0.31}
\setR{v4.medagent.itr.s0.dtokp}{\ensuremath{-}33.6}
\setR{v4.medagent.itr.s0.dtokp_hi}{\ensuremath{-}27.4}
\setR{v4.medagent.itr.s0.dtokp_lo}{\ensuremath{-}39.6}
\setR{v4.medagent.itr.s0.dutokp}{\ensuremath{-}44.0}
\setR{v4.medagent.itr.s0.dutokp_hi}{\ensuremath{-}37.8}
\setR{v4.medagent.itr.s0.dutokp_lo}{\ensuremath{-}49.9}
\setR{v4.medagent.itr.s0.dwtokp}{\ensuremath{-}24.4}
\setR{v4.medagent.itr.s0.dwtokp_hi}{\ensuremath{-}17.7}
\setR{v4.medagent.itr.s0.dwtokp_lo}{\ensuremath{-}31.0}
\setR{v4.medagent.itr.s0.failed}{0}
\setR{v4.medagent.itr.s0.gated}{1.85}
\setR{v4.medagent.itr.s0.inval}{0.00}
\setR{v4.medagent.itr.s0.invprop}{0.34}
\setR{v4.medagent.itr.s0.menu}{0.00}
\setR{v4.medagent.itr.s0.n}{200}
\setR{v4.medagent.itr.s0.ni}{no}
\setR{v4.medagent.itr.s0.parsefail}{0.02}
\setR{v4.medagent.itr.s0.pholm}{0.180}
\setR{v4.medagent.itr.s0.pmcn}{0.180}
\setR{v4.medagent.itr.s0.r1}{0.34}
\setR{v4.medagent.itr.s0.r2}{0.00}
\setR{v4.medagent.itr.s0.r3}{0.00}
\setR{v4.medagent.itr.s0.r4}{0.00}
\setR{v4.medagent.itr.s0.rcalls}{1.9}
\setR{v4.medagent.itr.s0.read}{54}
\setR{v4.medagent.itr.s0.readn}{0.00}
\setR{v4.medagent.itr.s0.readobs}{1.00}
\setR{v4.medagent.itr.s0.rerr}{0.00}
\setR{v4.medagent.itr.s0.rfuzzy}{0.00}
\setR{v4.medagent.itr.s0.rtok}{7.6}
\setR{v4.medagent.itr.s0.score}{58.5}
\setR{v4.medagent.itr.s0.sig}{}
\setR{v4.medagent.itr.s0.steps}{2.4}
\setR{v4.medagent.itr.s0.stok}{0.0}
\setR{v4.medagent.itr.s0.succ}{58.5}
\setR{v4.medagent.itr.s0.succ_hi}{65.5}
\setR{v4.medagent.itr.s0.succ_lo}{51.5}
\setR{v4.medagent.itr.s0.timeout}{0}
\setR{v4.medagent.itr.s0.tok}{11.9}
\setR{v4.medagent.itr.s0.utok}{8.4}
\setR{v4.medagent.itr.s0.wall}{96.2}
\setR{v4.medagent.itr.s0.wtok}{13.8}
\setR{v4.medagent.itr.s1.calls}{3.5}
\setR{v4.medagent.itr.s1.cards}{0.89}
\setR{v4.medagent.itr.s1.ci}{7.0}
\setR{v4.medagent.itr.s1.complete}{yes}
\setR{v4.medagent.itr.s1.ctok}{2.7}
\setR{v4.medagent.itr.s1.dcallsp}{\ensuremath{-}6.1}
\setR{v4.medagent.itr.s1.dcallsp_hi}{\ensuremath{-}3.0}
\setR{v4.medagent.itr.s1.dcallsp_lo}{\ensuremath{-}8.9}
\setR{v4.medagent.itr.s1.ddtokp}{\ensuremath{-}10.7}
\setR{v4.medagent.itr.s1.ddtokp_hi}{\ensuremath{-}3.5}
\setR{v4.medagent.itr.s1.ddtokp_lo}{\ensuremath{-}17.0}
\setR{v4.medagent.itr.s1.drops}{0.00}
\setR{v4.medagent.itr.s1.dstepsp}{\ensuremath{-}7.9}
\setR{v4.medagent.itr.s1.dstepsp_hi}{\ensuremath{-}3.9}
\setR{v4.medagent.itr.s1.dstepsp_lo}{\ensuremath{-}11.6}
\setR{v4.medagent.itr.s1.dsucc}{\ensuremath{-}4.0}
\setR{v4.medagent.itr.s1.dsucc_hi}{+0.0}
\setR{v4.medagent.itr.s1.dsucc_lo}{\ensuremath{-}8.0}
\setR{v4.medagent.itr.s1.dtok}{0.33}
\setR{v4.medagent.itr.s1.dtokp}{\ensuremath{-}30.6}
\setR{v4.medagent.itr.s1.dtokp_hi}{\ensuremath{-}24.2}
\setR{v4.medagent.itr.s1.dtokp_lo}{\ensuremath{-}36.6}
\setR{v4.medagent.itr.s1.dutokp}{\ensuremath{-}35.9}
\setR{v4.medagent.itr.s1.dutokp_hi}{\ensuremath{-}28.9}
\setR{v4.medagent.itr.s1.dutokp_lo}{\ensuremath{-}42.2}
\setR{v4.medagent.itr.s1.dwtokp}{\ensuremath{-}21.1}
\setR{v4.medagent.itr.s1.dwtokp_hi}{\ensuremath{-}14.1}
\setR{v4.medagent.itr.s1.dwtokp_lo}{\ensuremath{-}27.7}
\setR{v4.medagent.itr.s1.failed}{0}
\setR{v4.medagent.itr.s1.gated}{1.90}
\setR{v4.medagent.itr.s1.inval}{0.00}
\setR{v4.medagent.itr.s1.invprop}{0.34}
\setR{v4.medagent.itr.s1.menu}{0.00}
\setR{v4.medagent.itr.s1.n}{200}
\setR{v4.medagent.itr.s1.ni}{no}
\setR{v4.medagent.itr.s1.parsefail}{0.01}
\setR{v4.medagent.itr.s1.pholm}{0.096}
\setR{v4.medagent.itr.s1.pmcn}{0.096}
\setR{v4.medagent.itr.s1.r1}{0.34}
\setR{v4.medagent.itr.s1.r2}{0.00}
\setR{v4.medagent.itr.s1.r3}{0.00}
\setR{v4.medagent.itr.s1.r4}{0.00}
\setR{v4.medagent.itr.s1.rcalls}{1.9}
\setR{v4.medagent.itr.s1.read}{53}
\setR{v4.medagent.itr.s1.readn}{0.01}
\setR{v4.medagent.itr.s1.readobs}{1.00}
\setR{v4.medagent.itr.s1.rerr}{0.00}
\setR{v4.medagent.itr.s1.rfuzzy}{0.00}
\setR{v4.medagent.itr.s1.rtok}{7.9}
\setR{v4.medagent.itr.s1.score}{57.5}
\setR{v4.medagent.itr.s1.sig}{}
\setR{v4.medagent.itr.s1.steps}{2.4}
\setR{v4.medagent.itr.s1.stok}{0.0}
\setR{v4.medagent.itr.s1.succ}{57.5}
\setR{v4.medagent.itr.s1.succ_hi}{64.5}
\setR{v4.medagent.itr.s1.succ_lo}{50.5}
\setR{v4.medagent.itr.s1.timeout}{0}
\setR{v4.medagent.itr.s1.tok}{12.4}
\setR{v4.medagent.itr.s1.utok}{9.7}
\setR{v4.medagent.itr.s1.wall}{98.2}
\setR{v4.medagent.itr.s1.wtok}{14.4}
\setR{v4.medagent.itr.s2.calls}{3.4}
\setR{v4.medagent.itr.s2.cards}{0.84}
\setR{v4.medagent.itr.s2.ci}{7.0}
\setR{v4.medagent.itr.s2.complete}{yes}
\setR{v4.medagent.itr.s2.ctok}{2.5}
\setR{v4.medagent.itr.s2.dcallsp}{\ensuremath{-}8.6}
\setR{v4.medagent.itr.s2.dcallsp_hi}{\ensuremath{-}5.9}
\setR{v4.medagent.itr.s2.dcallsp_lo}{\ensuremath{-}11.0}
\setR{v4.medagent.itr.s2.ddtokp}{\ensuremath{-}13.6}
\setR{v4.medagent.itr.s2.ddtokp_hi}{\ensuremath{-}7.3}
\setR{v4.medagent.itr.s2.ddtokp_lo}{\ensuremath{-}19.6}
\setR{v4.medagent.itr.s2.drops}{0.00}
\setR{v4.medagent.itr.s2.dstepsp}{\ensuremath{-}11.3}
\setR{v4.medagent.itr.s2.dstepsp_hi}{\ensuremath{-}8.0}
\setR{v4.medagent.itr.s2.dstepsp_lo}{\ensuremath{-}14.4}
\setR{v4.medagent.itr.s2.dsucc}{\ensuremath{-}2.0}
\setR{v4.medagent.itr.s2.dsucc_hi}{+1.5}
\setR{v4.medagent.itr.s2.dsucc_lo}{\ensuremath{-}5.5}
\setR{v4.medagent.itr.s2.dtok}{0.32}
\setR{v4.medagent.itr.s2.dtokp}{\ensuremath{-}34.4}
\setR{v4.medagent.itr.s2.dtokp_hi}{\ensuremath{-}28.9}
\setR{v4.medagent.itr.s2.dtokp_lo}{\ensuremath{-}39.9}
\setR{v4.medagent.itr.s2.dutokp}{\ensuremath{-}38.5}
\setR{v4.medagent.itr.s2.dutokp_hi}{\ensuremath{-}32.6}
\setR{v4.medagent.itr.s2.dutokp_lo}{\ensuremath{-}44.3}
\setR{v4.medagent.itr.s2.dwtokp}{\ensuremath{-}25.6}
\setR{v4.medagent.itr.s2.dwtokp_hi}{\ensuremath{-}19.9}
\setR{v4.medagent.itr.s2.dwtokp_lo}{\ensuremath{-}31.4}
\setR{v4.medagent.itr.s2.failed}{0}
\setR{v4.medagent.itr.s2.gated}{1.84}
\setR{v4.medagent.itr.s2.inval}{0.00}
\setR{v4.medagent.itr.s2.invprop}{0.32}
\setR{v4.medagent.itr.s2.menu}{0.00}
\setR{v4.medagent.itr.s2.n}{200}
\setR{v4.medagent.itr.s2.ni}{no}
\setR{v4.medagent.itr.s2.parsefail}{0.01}
\setR{v4.medagent.itr.s2.pholm}{0.424}
\setR{v4.medagent.itr.s2.pmcn}{0.424}
\setR{v4.medagent.itr.s2.r1}{0.32}
\setR{v4.medagent.itr.s2.r2}{0.00}
\setR{v4.medagent.itr.s2.r3}{0.00}
\setR{v4.medagent.itr.s2.r4}{0.00}
\setR{v4.medagent.itr.s2.rcalls}{1.8}
\setR{v4.medagent.itr.s2.read}{54}
\setR{v4.medagent.itr.s2.readn}{0.01}
\setR{v4.medagent.itr.s2.readobs}{1.00}
\setR{v4.medagent.itr.s2.rerr}{0.00}
\setR{v4.medagent.itr.s2.rfuzzy}{0.00}
\setR{v4.medagent.itr.s2.rtok}{7.3}
\setR{v4.medagent.itr.s2.score}{59.5}
\setR{v4.medagent.itr.s2.sig}{}
\setR{v4.medagent.itr.s2.steps}{2.4}
\setR{v4.medagent.itr.s2.stok}{0.0}
\setR{v4.medagent.itr.s2.succ}{59.5}
\setR{v4.medagent.itr.s2.succ_hi}{66.5}
\setR{v4.medagent.itr.s2.succ_lo}{52.5}
\setR{v4.medagent.itr.s2.timeout}{0}
\setR{v4.medagent.itr.s2.tok}{11.7}
\setR{v4.medagent.itr.s2.utok}{9.3}
\setR{v4.medagent.itr.s2.wall}{94.5}
\setR{v4.medagent.itr.s2.wtok}{13.6}
\setR{v4.medagent.itr_4b.cat.n_task1}{20}
\setR{v4.medagent.itr_4b.cat.n_task10}{20}
\setR{v4.medagent.itr_4b.cat.n_task2}{20}
\setR{v4.medagent.itr_4b.cat.n_task3}{20}
\setR{v4.medagent.itr_4b.cat.n_task4}{20}
\setR{v4.medagent.itr_4b.cat.n_task5}{20}
\setR{v4.medagent.itr_4b.cat.n_task6}{20}
\setR{v4.medagent.itr_4b.cat.n_task7}{20}
\setR{v4.medagent.itr_4b.cat.n_task8}{20}
\setR{v4.medagent.itr_4b.cat.n_task9}{20}
\setR{v4.medagent.itr_4b.cat.succ_task1}{100.0}
\setR{v4.medagent.itr_4b.cat.succ_task10}{0.0}
\setR{v4.medagent.itr_4b.cat.succ_task2}{95.0}
\setR{v4.medagent.itr_4b.cat.succ_task3}{100.0}
\setR{v4.medagent.itr_4b.cat.succ_task4}{85.0}
\setR{v4.medagent.itr_4b.cat.succ_task5}{75.0}
\setR{v4.medagent.itr_4b.cat.succ_task6}{35.0}
\setR{v4.medagent.itr_4b.cat.succ_task7}{0.0}
\setR{v4.medagent.itr_4b.cat.succ_task8}{0.0}
\setR{v4.medagent.itr_4b.cat.succ_task9}{70.0}
\setR{v4.medagent.itr_4b.s0.calls}{3.5}
\setR{v4.medagent.itr_4b.s0.cards}{0.81}
\setR{v4.medagent.itr_4b.s0.ci}{7.0}
\setR{v4.medagent.itr_4b.s0.complete}{yes}
\setR{v4.medagent.itr_4b.s0.ctok}{8.5}
\setR{v4.medagent.itr_4b.s0.dcallsp}{\ensuremath{-}0.3}
\setR{v4.medagent.itr_4b.s0.dcallsp_hi}{+2.2}
\setR{v4.medagent.itr_4b.s0.dcallsp_lo}{\ensuremath{-}3.1}
\setR{v4.medagent.itr_4b.s0.ddtokp}{\ensuremath{-}13.1}
\setR{v4.medagent.itr_4b.s0.ddtokp_hi}{\ensuremath{-}6.3}
\setR{v4.medagent.itr_4b.s0.ddtokp_lo}{\ensuremath{-}19.9}
\setR{v4.medagent.itr_4b.s0.drops}{0.00}
\setR{v4.medagent.itr_4b.s0.dstepsp}{+0.8}
\setR{v4.medagent.itr_4b.s0.dstepsp_hi}{+4.2}
\setR{v4.medagent.itr_4b.s0.dstepsp_lo}{\ensuremath{-}2.8}
\setR{v4.medagent.itr_4b.s0.dsucc}{+4.0}
\setR{v4.medagent.itr_4b.s0.dsucc_hi}{+8.0}
\setR{v4.medagent.itr_4b.s0.dsucc_lo}{+0.0}
\setR{v4.medagent.itr_4b.s0.dtok}{0.34}
\setR{v4.medagent.itr_4b.s0.dtokp}{\ensuremath{-}25.3}
\setR{v4.medagent.itr_4b.s0.dtokp_hi}{\ensuremath{-}19.2}
\setR{v4.medagent.itr_4b.s0.dtokp_lo}{\ensuremath{-}31.5}
\setR{v4.medagent.itr_4b.s0.dutokp}{\ensuremath{-}27.9}
\setR{v4.medagent.itr_4b.s0.dutokp_hi}{\ensuremath{-}16.7}
\setR{v4.medagent.itr_4b.s0.dutokp_lo}{\ensuremath{-}37.4}
\setR{v4.medagent.itr_4b.s0.dwtokp}{\ensuremath{-}6.2}
\setR{v4.medagent.itr_4b.s0.dwtokp_hi}{+0.5}
\setR{v4.medagent.itr_4b.s0.dwtokp_lo}{\ensuremath{-}13.0}
\setR{v4.medagent.itr_4b.s0.failed}{0}
\setR{v4.medagent.itr_4b.s0.gated}{1.81}
\setR{v4.medagent.itr_4b.s0.inval}{0.12}
\setR{v4.medagent.itr_4b.s0.invprop}{0.12}
\setR{v4.medagent.itr_4b.s0.menu}{0.00}
\setR{v4.medagent.itr_4b.s0.n}{200}
\setR{v4.medagent.itr_4b.s0.ni}{yes}
\setR{v4.medagent.itr_4b.s0.parsefail}{0.01}
\setR{v4.medagent.itr_4b.s0.pholm}{0.077}
\setR{v4.medagent.itr_4b.s0.pmcn}{0.077}
\setR{v4.medagent.itr_4b.s0.r1}{0.00}
\setR{v4.medagent.itr_4b.s0.r2}{0.00}
\setR{v4.medagent.itr_4b.s0.r3}{0.06}
\setR{v4.medagent.itr_4b.s0.r4}{0.06}
\setR{v4.medagent.itr_4b.s0.rcalls}{1.8}
\setR{v4.medagent.itr_4b.s0.read}{55}
\setR{v4.medagent.itr_4b.s0.readn}{0.00}
\setR{v4.medagent.itr_4b.s0.readobs}{1.00}
\setR{v4.medagent.itr_4b.s0.rerr}{0.00}
\setR{v4.medagent.itr_4b.s0.rfuzzy}{0.00}
\setR{v4.medagent.itr_4b.s0.rtok}{7.1}
\setR{v4.medagent.itr_4b.s0.score}{56.0}
\setR{v4.medagent.itr_4b.s0.sig}{}
\setR{v4.medagent.itr_4b.s0.steps}{2.5}
\setR{v4.medagent.itr_4b.s0.stok}{0.0}
\setR{v4.medagent.itr_4b.s0.succ}{56.0}
\setR{v4.medagent.itr_4b.s0.succ_hi}{63.0}
\setR{v4.medagent.itr_4b.s0.succ_lo}{49.0}
\setR{v4.medagent.itr_4b.s0.timeout}{0}
\setR{v4.medagent.itr_4b.s0.tok}{12.3}
\setR{v4.medagent.itr_4b.s0.utok}{3.8}
\setR{v4.medagent.itr_4b.s0.wall}{18.2}
\setR{v4.medagent.itr_4b.s0.wtok}{15.8}
\setR{v4.medagent.itr_dec4b.cat.n_task1}{20}
\setR{v4.medagent.itr_dec4b.cat.n_task10}{20}
\setR{v4.medagent.itr_dec4b.cat.n_task2}{20}
\setR{v4.medagent.itr_dec4b.cat.n_task3}{20}
\setR{v4.medagent.itr_dec4b.cat.n_task4}{20}
\setR{v4.medagent.itr_dec4b.cat.n_task5}{20}
\setR{v4.medagent.itr_dec4b.cat.n_task6}{20}
\setR{v4.medagent.itr_dec4b.cat.n_task7}{20}
\setR{v4.medagent.itr_dec4b.cat.n_task8}{20}
\setR{v4.medagent.itr_dec4b.cat.n_task9}{20}
\setR{v4.medagent.itr_dec4b.cat.succ_task1}{100.0}
\setR{v4.medagent.itr_dec4b.cat.succ_task10}{0.0}
\setR{v4.medagent.itr_dec4b.cat.succ_task2}{100.0}
\setR{v4.medagent.itr_dec4b.cat.succ_task3}{100.0}
\setR{v4.medagent.itr_dec4b.cat.succ_task4}{78.3}
\setR{v4.medagent.itr_dec4b.cat.succ_task5}{80.0}
\setR{v4.medagent.itr_dec4b.cat.succ_task6}{58.3}
\setR{v4.medagent.itr_dec4b.cat.succ_task7}{0.0}
\setR{v4.medagent.itr_dec4b.cat.succ_task8}{0.0}
\setR{v4.medagent.itr_dec4b.cat.succ_task9}{71.7}
\setR{v4.medagent.itr_dec4b.dev.a2}{0}
\setR{v4.medagent.itr_dec4b.dev.auc}{0.36}
\setR{v4.medagent.itr_dec4b.dev.auc_hi}{0.54}
\setR{v4.medagent.itr_dec4b.dev.auc_lo}{0.14}
\setR{v4.medagent.itr_dec4b.mean.calls}{3.4}
\setR{v4.medagent.itr_dec4b.mean.cards}{0.86}
\setR{v4.medagent.itr_dec4b.mean.ci}{6.7}
\setR{v4.medagent.itr_dec4b.mean.complete}{yes}
\setR{v4.medagent.itr_dec4b.mean.ctok}{1.7}
\setR{v4.medagent.itr_dec4b.mean.dcallsp}{\ensuremath{-}6.2}
\setR{v4.medagent.itr_dec4b.mean.dcallsp_hi}{\ensuremath{-}3.5}
\setR{v4.medagent.itr_dec4b.mean.dcallsp_lo}{\ensuremath{-}8.8}
\setR{v4.medagent.itr_dec4b.mean.ddtokp}{\ensuremath{-}8.8}
\setR{v4.medagent.itr_dec4b.mean.ddtokp_hi}{\ensuremath{-}1.7}
\setR{v4.medagent.itr_dec4b.mean.ddtokp_lo}{\ensuremath{-}15.4}
\setR{v4.medagent.itr_dec4b.mean.drops}{0.00}
\setR{v4.medagent.itr_dec4b.mean.dstepsp}{\ensuremath{-}8.7}
\setR{v4.medagent.itr_dec4b.mean.dstepsp_hi}{\ensuremath{-}5.2}
\setR{v4.medagent.itr_dec4b.mean.dstepsp_lo}{\ensuremath{-}12.2}
\setR{v4.medagent.itr_dec4b.mean.dsucc}{\ensuremath{-}1.7}
\setR{v4.medagent.itr_dec4b.mean.dsucc_hi}{+1.7}
\setR{v4.medagent.itr_dec4b.mean.dsucc_lo}{\ensuremath{-}5.0}
\setR{v4.medagent.itr_dec4b.mean.dtok}{0.33}
\setR{v4.medagent.itr_dec4b.mean.dtokp}{\ensuremath{-}31.2}
\setR{v4.medagent.itr_dec4b.mean.dtokp_hi}{\ensuremath{-}25.2}
\setR{v4.medagent.itr_dec4b.mean.dtokp_lo}{\ensuremath{-}37.1}
\setR{v4.medagent.itr_dec4b.mean.dutokp}{\ensuremath{-}30.1}
\setR{v4.medagent.itr_dec4b.mean.dutokp_hi}{\ensuremath{-}23.1}
\setR{v4.medagent.itr_dec4b.mean.dutokp_lo}{\ensuremath{-}36.7}
\setR{v4.medagent.itr_dec4b.mean.dwtokp}{\ensuremath{-}21.8}
\setR{v4.medagent.itr_dec4b.mean.dwtokp_hi}{\ensuremath{-}15.3}
\setR{v4.medagent.itr_dec4b.mean.dwtokp_lo}{\ensuremath{-}28.2}
\setR{v4.medagent.itr_dec4b.mean.failed}{0}
\setR{v4.medagent.itr_dec4b.mean.gated}{1.88}
\setR{v4.medagent.itr_dec4b.mean.inval}{0.00}
\setR{v4.medagent.itr_dec4b.mean.invprop}{0.33}
\setR{v4.medagent.itr_dec4b.mean.menu}{0.00}
\setR{v4.medagent.itr_dec4b.mean.n}{200}
\setR{v4.medagent.itr_dec4b.mean.ni}{no}
\setR{v4.medagent.itr_dec4b.mean.parsefail}{0.02}
\setR{v4.medagent.itr_dec4b.mean.pholm}{1.000}
\setR{v4.medagent.itr_dec4b.mean.pmcn}{0.180}
\setR{v4.medagent.itr_dec4b.mean.r1}{0.33}
\setR{v4.medagent.itr_dec4b.mean.r2}{0.00}
\setR{v4.medagent.itr_dec4b.mean.r3}{0.00}
\setR{v4.medagent.itr_dec4b.mean.r4}{0.00}
\setR{v4.medagent.itr_dec4b.mean.rcalls}{1.9}
\setR{v4.medagent.itr_dec4b.mean.read}{54}
\setR{v4.medagent.itr_dec4b.mean.readn}{0.01}
\setR{v4.medagent.itr_dec4b.mean.readobs}{1.01}
\setR{v4.medagent.itr_dec4b.mean.rerr}{0.00}
\setR{v4.medagent.itr_dec4b.mean.rfuzzy}{0.00}
\setR{v4.medagent.itr_dec4b.mean.rtok}{7.8}
\setR{v4.medagent.itr_dec4b.mean.score}{58.8}
\setR{v4.medagent.itr_dec4b.mean.sig}{}
\setR{v4.medagent.itr_dec4b.mean.steps}{2.4}
\setR{v4.medagent.itr_dec4b.mean.stok}{0.0}
\setR{v4.medagent.itr_dec4b.mean.succ}{58.8}
\setR{v4.medagent.itr_dec4b.mean.succ_hi}{65.5}
\setR{v4.medagent.itr_dec4b.mean.succ_lo}{52.2}
\setR{v4.medagent.itr_dec4b.mean.timeout}{0}
\setR{v4.medagent.itr_dec4b.mean.tok}{12.3}
\setR{v4.medagent.itr_dec4b.mean.utok}{10.5}
\setR{v4.medagent.itr_dec4b.mean.wall}{160.3}
\setR{v4.medagent.itr_dec4b.mean.wtok}{14.2}
\setR{v4.medagent.itr_dec4b.s0.calls}{3.4}
\setR{v4.medagent.itr_dec4b.s0.cards}{0.86}
\setR{v4.medagent.itr_dec4b.s0.ci}{7.0}
\setR{v4.medagent.itr_dec4b.s0.complete}{yes}
\setR{v4.medagent.itr_dec4b.s0.ctok}{1.5}
\setR{v4.medagent.itr_dec4b.s0.dcallsp}{\ensuremath{-}6.7}
\setR{v4.medagent.itr_dec4b.s0.dcallsp_hi}{\ensuremath{-}3.9}
\setR{v4.medagent.itr_dec4b.s0.dcallsp_lo}{\ensuremath{-}9.3}
\setR{v4.medagent.itr_dec4b.s0.ddtokp}{\ensuremath{-}9.4}
\setR{v4.medagent.itr_dec4b.s0.ddtokp_hi}{\ensuremath{-}1.4}
\setR{v4.medagent.itr_dec4b.s0.ddtokp_lo}{\ensuremath{-}16.6}
\setR{v4.medagent.itr_dec4b.s0.drops}{0.00}
\setR{v4.medagent.itr_dec4b.s0.dstepsp}{\ensuremath{-}9.8}
\setR{v4.medagent.itr_dec4b.s0.dstepsp_hi}{\ensuremath{-}6.4}
\setR{v4.medagent.itr_dec4b.s0.dstepsp_lo}{\ensuremath{-}13.0}
\setR{v4.medagent.itr_dec4b.s0.dsucc}{\ensuremath{-}2.5}
\setR{v4.medagent.itr_dec4b.s0.dsucc_hi}{+1.0}
\setR{v4.medagent.itr_dec4b.s0.dsucc_lo}{\ensuremath{-}6.5}
\setR{v4.medagent.itr_dec4b.s0.dtok}{0.33}
\setR{v4.medagent.itr_dec4b.s0.dtokp}{\ensuremath{-}31.6}
\setR{v4.medagent.itr_dec4b.s0.dtokp_hi}{\ensuremath{-}25.6}
\setR{v4.medagent.itr_dec4b.s0.dtokp_lo}{\ensuremath{-}37.4}
\setR{v4.medagent.itr_dec4b.s0.dutokp}{\ensuremath{-}29.0}
\setR{v4.medagent.itr_dec4b.s0.dutokp_hi}{\ensuremath{-}21.9}
\setR{v4.medagent.itr_dec4b.s0.dutokp_lo}{\ensuremath{-}35.8}
\setR{v4.medagent.itr_dec4b.s0.dwtokp}{\ensuremath{-}22.3}
\setR{v4.medagent.itr_dec4b.s0.dwtokp_hi}{\ensuremath{-}15.9}
\setR{v4.medagent.itr_dec4b.s0.dwtokp_lo}{\ensuremath{-}28.7}
\setR{v4.medagent.itr_dec4b.s0.failed}{0}
\setR{v4.medagent.itr_dec4b.s0.gated}{1.86}
\setR{v4.medagent.itr_dec4b.s0.inval}{0.00}
\setR{v4.medagent.itr_dec4b.s0.invprop}{0.33}
\setR{v4.medagent.itr_dec4b.s0.menu}{0.00}
\setR{v4.medagent.itr_dec4b.s0.n}{200}
\setR{v4.medagent.itr_dec4b.s0.ni}{no}
\setR{v4.medagent.itr_dec4b.s0.parsefail}{0.04}
\setR{v4.medagent.itr_dec4b.s0.pholm}{0.302}
\setR{v4.medagent.itr_dec4b.s0.pmcn}{0.302}
\setR{v4.medagent.itr_dec4b.s0.r1}{0.33}
\setR{v4.medagent.itr_dec4b.s0.r2}{0.00}
\setR{v4.medagent.itr_dec4b.s0.r3}{0.00}
\setR{v4.medagent.itr_dec4b.s0.r4}{0.00}
\setR{v4.medagent.itr_dec4b.s0.rcalls}{1.9}
\setR{v4.medagent.itr_dec4b.s0.read}{54}
\setR{v4.medagent.itr_dec4b.s0.readn}{0.01}
\setR{v4.medagent.itr_dec4b.s0.readobs}{1.00}
\setR{v4.medagent.itr_dec4b.s0.rerr}{0.00}
\setR{v4.medagent.itr_dec4b.s0.rfuzzy}{0.00}
\setR{v4.medagent.itr_dec4b.s0.rtok}{7.6}
\setR{v4.medagent.itr_dec4b.s0.score}{59.0}
\setR{v4.medagent.itr_dec4b.s0.sig}{}
\setR{v4.medagent.itr_dec4b.s0.steps}{2.4}
\setR{v4.medagent.itr_dec4b.s0.stok}{0.0}
\setR{v4.medagent.itr_dec4b.s0.succ}{59.0}
\setR{v4.medagent.itr_dec4b.s0.succ_hi}{66.0}
\setR{v4.medagent.itr_dec4b.s0.succ_lo}{52.0}
\setR{v4.medagent.itr_dec4b.s0.timeout}{0}
\setR{v4.medagent.itr_dec4b.s0.tok}{12.2}
\setR{v4.medagent.itr_dec4b.s0.utok}{10.7}
\setR{v4.medagent.itr_dec4b.s0.wall}{161.4}
\setR{v4.medagent.itr_dec4b.s0.wtok}{14.2}
\setR{v4.medagent.itr_dec4b.s1.calls}{3.4}
\setR{v4.medagent.itr_dec4b.s1.cards}{0.84}
\setR{v4.medagent.itr_dec4b.s1.ci}{7.0}
\setR{v4.medagent.itr_dec4b.s1.complete}{yes}
\setR{v4.medagent.itr_dec4b.s1.ctok}{1.9}
\setR{v4.medagent.itr_dec4b.s1.dcallsp}{\ensuremath{-}6.8}
\setR{v4.medagent.itr_dec4b.s1.dcallsp_hi}{\ensuremath{-}3.6}
\setR{v4.medagent.itr_dec4b.s1.dcallsp_lo}{\ensuremath{-}9.8}
\setR{v4.medagent.itr_dec4b.s1.ddtokp}{\ensuremath{-}11.3}
\setR{v4.medagent.itr_dec4b.s1.ddtokp_hi}{\ensuremath{-}3.9}
\setR{v4.medagent.itr_dec4b.s1.ddtokp_lo}{\ensuremath{-}18.3}
\setR{v4.medagent.itr_dec4b.s1.drops}{0.00}
\setR{v4.medagent.itr_dec4b.s1.dstepsp}{\ensuremath{-}9.2}
\setR{v4.medagent.itr_dec4b.s1.dstepsp_hi}{\ensuremath{-}5.2}
\setR{v4.medagent.itr_dec4b.s1.dstepsp_lo}{\ensuremath{-}13.0}
\setR{v4.medagent.itr_dec4b.s1.dsucc}{\ensuremath{-}2.5}
\setR{v4.medagent.itr_dec4b.s1.dsucc_hi}{+1.5}
\setR{v4.medagent.itr_dec4b.s1.dsucc_lo}{\ensuremath{-}6.5}
\setR{v4.medagent.itr_dec4b.s1.dtok}{0.32}
\setR{v4.medagent.itr_dec4b.s1.dtokp}{\ensuremath{-}31.3}
\setR{v4.medagent.itr_dec4b.s1.dtokp_hi}{\ensuremath{-}24.5}
\setR{v4.medagent.itr_dec4b.s1.dtokp_lo}{\ensuremath{-}37.9}
\setR{v4.medagent.itr_dec4b.s1.dutokp}{\ensuremath{-}30.9}
\setR{v4.medagent.itr_dec4b.s1.dutokp_hi}{\ensuremath{-}23.1}
\setR{v4.medagent.itr_dec4b.s1.dutokp_lo}{\ensuremath{-}38.5}
\setR{v4.medagent.itr_dec4b.s1.dwtokp}{\ensuremath{-}22.0}
\setR{v4.medagent.itr_dec4b.s1.dwtokp_hi}{\ensuremath{-}14.8}
\setR{v4.medagent.itr_dec4b.s1.dwtokp_lo}{\ensuremath{-}29.2}
\setR{v4.medagent.itr_dec4b.s1.failed}{0}
\setR{v4.medagent.itr_dec4b.s1.gated}{1.86}
\setR{v4.medagent.itr_dec4b.s1.inval}{0.00}
\setR{v4.medagent.itr_dec4b.s1.invprop}{0.32}
\setR{v4.medagent.itr_dec4b.s1.menu}{0.00}
\setR{v4.medagent.itr_dec4b.s1.n}{200}
\setR{v4.medagent.itr_dec4b.s1.ni}{no}
\setR{v4.medagent.itr_dec4b.s1.parsefail}{0.01}
\setR{v4.medagent.itr_dec4b.s1.pholm}{0.332}
\setR{v4.medagent.itr_dec4b.s1.pmcn}{0.332}
\setR{v4.medagent.itr_dec4b.s1.r1}{0.32}
\setR{v4.medagent.itr_dec4b.s1.r2}{0.00}
\setR{v4.medagent.itr_dec4b.s1.r3}{0.00}
\setR{v4.medagent.itr_dec4b.s1.r4}{0.00}
\setR{v4.medagent.itr_dec4b.s1.rcalls}{1.9}
\setR{v4.medagent.itr_dec4b.s1.read}{55}
\setR{v4.medagent.itr_dec4b.s1.readn}{0.01}
\setR{v4.medagent.itr_dec4b.s1.readobs}{1.01}
\setR{v4.medagent.itr_dec4b.s1.rerr}{0.00}
\setR{v4.medagent.itr_dec4b.s1.rfuzzy}{0.00}
\setR{v4.medagent.itr_dec4b.s1.rtok}{7.7}
\setR{v4.medagent.itr_dec4b.s1.score}{59.0}
\setR{v4.medagent.itr_dec4b.s1.sig}{}
\setR{v4.medagent.itr_dec4b.s1.steps}{2.4}
\setR{v4.medagent.itr_dec4b.s1.stok}{0.0}
\setR{v4.medagent.itr_dec4b.s1.succ}{59.0}
\setR{v4.medagent.itr_dec4b.s1.succ_hi}{66.0}
\setR{v4.medagent.itr_dec4b.s1.succ_lo}{52.0}
\setR{v4.medagent.itr_dec4b.s1.timeout}{0}
\setR{v4.medagent.itr_dec4b.s1.tok}{12.3}
\setR{v4.medagent.itr_dec4b.s1.utok}{10.4}
\setR{v4.medagent.itr_dec4b.s1.wall}{160.2}
\setR{v4.medagent.itr_dec4b.s1.wtok}{14.2}
\setR{v4.medagent.itr_dec4b.s2.calls}{3.5}
\setR{v4.medagent.itr_dec4b.s2.cards}{0.89}
\setR{v4.medagent.itr_dec4b.s2.ci}{7.0}
\setR{v4.medagent.itr_dec4b.s2.complete}{yes}
\setR{v4.medagent.itr_dec4b.s2.ctok}{1.8}
\setR{v4.medagent.itr_dec4b.s2.dcallsp}{\ensuremath{-}6.1}
\setR{v4.medagent.itr_dec4b.s2.dcallsp_hi}{\ensuremath{-}2.7}
\setR{v4.medagent.itr_dec4b.s2.dcallsp_lo}{\ensuremath{-}9.3}
\setR{v4.medagent.itr_dec4b.s2.ddtokp}{\ensuremath{-}9.2}
\setR{v4.medagent.itr_dec4b.s2.ddtokp_hi}{\ensuremath{-}0.6}
\setR{v4.medagent.itr_dec4b.s2.ddtokp_lo}{\ensuremath{-}16.9}
\setR{v4.medagent.itr_dec4b.s2.drops}{0.00}
\setR{v4.medagent.itr_dec4b.s2.dstepsp}{\ensuremath{-}7.7}
\setR{v4.medagent.itr_dec4b.s2.dstepsp_hi}{\ensuremath{-}3.2}
\setR{v4.medagent.itr_dec4b.s2.dstepsp_lo}{\ensuremath{-}11.9}
\setR{v4.medagent.itr_dec4b.s2.dsucc}{\ensuremath{-}3.0}
\setR{v4.medagent.itr_dec4b.s2.dsucc_hi}{+1.0}
\setR{v4.medagent.itr_dec4b.s2.dsucc_lo}{\ensuremath{-}7.0}
\setR{v4.medagent.itr_dec4b.s2.dtok}{0.33}
\setR{v4.medagent.itr_dec4b.s2.dtokp}{\ensuremath{-}31.2}
\setR{v4.medagent.itr_dec4b.s2.dtokp_hi}{\ensuremath{-}24.5}
\setR{v4.medagent.itr_dec4b.s2.dtokp_lo}{\ensuremath{-}37.7}
\setR{v4.medagent.itr_dec4b.s2.dutokp}{\ensuremath{-}30.6}
\setR{v4.medagent.itr_dec4b.s2.dutokp_hi}{\ensuremath{-}22.7}
\setR{v4.medagent.itr_dec4b.s2.dutokp_lo}{\ensuremath{-}37.8}
\setR{v4.medagent.itr_dec4b.s2.dwtokp}{\ensuremath{-}21.4}
\setR{v4.medagent.itr_dec4b.s2.dwtokp_hi}{\ensuremath{-}13.9}
\setR{v4.medagent.itr_dec4b.s2.dwtokp_lo}{\ensuremath{-}28.6}
\setR{v4.medagent.itr_dec4b.s2.failed}{0}
\setR{v4.medagent.itr_dec4b.s2.gated}{1.92}
\setR{v4.medagent.itr_dec4b.s2.inval}{0.00}
\setR{v4.medagent.itr_dec4b.s2.invprop}{0.34}
\setR{v4.medagent.itr_dec4b.s2.menu}{0.00}
\setR{v4.medagent.itr_dec4b.s2.n}{200}
\setR{v4.medagent.itr_dec4b.s2.ni}{no}
\setR{v4.medagent.itr_dec4b.s2.parsefail}{0.01}
\setR{v4.medagent.itr_dec4b.s2.pholm}{0.238}
\setR{v4.medagent.itr_dec4b.s2.pmcn}{0.238}
\setR{v4.medagent.itr_dec4b.s2.r1}{0.34}
\setR{v4.medagent.itr_dec4b.s2.r2}{0.00}
\setR{v4.medagent.itr_dec4b.s2.r3}{0.00}
\setR{v4.medagent.itr_dec4b.s2.r4}{0.00}
\setR{v4.medagent.itr_dec4b.s2.rcalls}{1.9}
\setR{v4.medagent.itr_dec4b.s2.read}{53}
\setR{v4.medagent.itr_dec4b.s2.readn}{0.01}
\setR{v4.medagent.itr_dec4b.s2.readobs}{1.02}
\setR{v4.medagent.itr_dec4b.s2.rerr}{0.00}
\setR{v4.medagent.itr_dec4b.s2.rfuzzy}{0.00}
\setR{v4.medagent.itr_dec4b.s2.rtok}{8.1}
\setR{v4.medagent.itr_dec4b.s2.score}{58.5}
\setR{v4.medagent.itr_dec4b.s2.sig}{}
\setR{v4.medagent.itr_dec4b.s2.steps}{2.4}
\setR{v4.medagent.itr_dec4b.s2.stok}{0.0}
\setR{v4.medagent.itr_dec4b.s2.succ}{58.5}
\setR{v4.medagent.itr_dec4b.s2.succ_hi}{65.5}
\setR{v4.medagent.itr_dec4b.s2.succ_lo}{51.5}
\setR{v4.medagent.itr_dec4b.s2.timeout}{0}
\setR{v4.medagent.itr_dec4b.s2.tok}{12.3}
\setR{v4.medagent.itr_dec4b.s2.utok}{10.5}
\setR{v4.medagent.itr_dec4b.s2.wall}{159.2}
\setR{v4.medagent.itr_dec4b.s2.wtok}{14.3}
\setR{v4.medagent.itr_gemma3.cat.n_task1}{20}
\setR{v4.medagent.itr_gemma3.cat.n_task10}{20}
\setR{v4.medagent.itr_gemma3.cat.n_task2}{20}
\setR{v4.medagent.itr_gemma3.cat.n_task3}{20}
\setR{v4.medagent.itr_gemma3.cat.n_task4}{20}
\setR{v4.medagent.itr_gemma3.cat.n_task5}{20}
\setR{v4.medagent.itr_gemma3.cat.n_task6}{20}
\setR{v4.medagent.itr_gemma3.cat.n_task7}{20}
\setR{v4.medagent.itr_gemma3.cat.n_task8}{20}
\setR{v4.medagent.itr_gemma3.cat.n_task9}{20}
\setR{v4.medagent.itr_gemma3.cat.succ_task1}{96.7}
\setR{v4.medagent.itr_gemma3.cat.succ_task10}{0.0}
\setR{v4.medagent.itr_gemma3.cat.succ_task2}{66.7}
\setR{v4.medagent.itr_gemma3.cat.succ_task3}{1.7}
\setR{v4.medagent.itr_gemma3.cat.succ_task4}{65.0}
\setR{v4.medagent.itr_gemma3.cat.succ_task5}{71.7}
\setR{v4.medagent.itr_gemma3.cat.succ_task6}{23.3}
\setR{v4.medagent.itr_gemma3.cat.succ_task7}{0.0}
\setR{v4.medagent.itr_gemma3.cat.succ_task8}{100.0}
\setR{v4.medagent.itr_gemma3.cat.succ_task9}{0.0}
\setR{v4.medagent.itr_gemma3.mean.calls}{3.8}
\setR{v4.medagent.itr_gemma3.mean.cards}{0.80}
\setR{v4.medagent.itr_gemma3.mean.ci}{6.5}
\setR{v4.medagent.itr_gemma3.mean.complete}{yes}
\setR{v4.medagent.itr_gemma3.mean.ctok}{8.2}
\setR{v4.medagent.itr_gemma3.mean.dcallsp}{+1.5}
\setR{v4.medagent.itr_gemma3.mean.dcallsp_hi}{+5.2}
\setR{v4.medagent.itr_gemma3.mean.dcallsp_lo}{\ensuremath{-}2.0}
\setR{v4.medagent.itr_gemma3.mean.ddtokp}{\ensuremath{-}1.2}
\setR{v4.medagent.itr_gemma3.mean.ddtokp_hi}{+9.7}
\setR{v4.medagent.itr_gemma3.mean.ddtokp_lo}{\ensuremath{-}10.9}
\setR{v4.medagent.itr_gemma3.mean.drops}{0.00}
\setR{v4.medagent.itr_gemma3.mean.dstepsp}{+2.0}
\setR{v4.medagent.itr_gemma3.mean.dstepsp_hi}{+7.1}
\setR{v4.medagent.itr_gemma3.mean.dstepsp_lo}{\ensuremath{-}2.7}
\setR{v4.medagent.itr_gemma3.mean.dsucc}{\ensuremath{-}7.5}
\setR{v4.medagent.itr_gemma3.mean.dsucc_hi}{\ensuremath{-}4.5}
\setR{v4.medagent.itr_gemma3.mean.dsucc_lo}{\ensuremath{-}10.8}
\setR{v4.medagent.itr_gemma3.mean.dtok}{0.35}
\setR{v4.medagent.itr_gemma3.mean.dtokp}{\ensuremath{-}16.9}
\setR{v4.medagent.itr_gemma3.mean.dtokp_hi}{\ensuremath{-}8.7}
\setR{v4.medagent.itr_gemma3.mean.dtokp_lo}{\ensuremath{-}24.7}
\setR{v4.medagent.itr_gemma3.mean.dutokp}{\ensuremath{-}21.8}
\setR{v4.medagent.itr_gemma3.mean.dutokp_hi}{\ensuremath{-}13.4}
\setR{v4.medagent.itr_gemma3.mean.dutokp_lo}{\ensuremath{-}29.4}
\setR{v4.medagent.itr_gemma3.mean.dwtokp}{\ensuremath{-}11.8}
\setR{v4.medagent.itr_gemma3.mean.dwtokp_hi}{\ensuremath{-}3.3}
\setR{v4.medagent.itr_gemma3.mean.dwtokp_lo}{\ensuremath{-}19.9}
\setR{v4.medagent.itr_gemma3.mean.failed}{0}
\setR{v4.medagent.itr_gemma3.mean.gated}{1.80}
\setR{v4.medagent.itr_gemma3.mean.inval}{0.33}
\setR{v4.medagent.itr_gemma3.mean.invprop}{0.33}
\setR{v4.medagent.itr_gemma3.mean.menu}{0.00}
\setR{v4.medagent.itr_gemma3.mean.n}{200}
\setR{v4.medagent.itr_gemma3.mean.ni}{no}
\setR{v4.medagent.itr_gemma3.mean.parsefail}{0.00}
\setR{v4.medagent.itr_gemma3.mean.pholm}{\ensuremath{<}0.001}
\setR{v4.medagent.itr_gemma3.mean.pmcn}{\ensuremath{<}0.001}
\setR{v4.medagent.itr_gemma3.mean.r1}{0.00}
\setR{v4.medagent.itr_gemma3.mean.r2}{0.00}
\setR{v4.medagent.itr_gemma3.mean.r3}{0.08}
\setR{v4.medagent.itr_gemma3.mean.r4}{0.25}
\setR{v4.medagent.itr_gemma3.mean.rcalls}{1.8}
\setR{v4.medagent.itr_gemma3.mean.read}{56}
\setR{v4.medagent.itr_gemma3.mean.readn}{0.00}
\setR{v4.medagent.itr_gemma3.mean.readobs}{1.00}
\setR{v4.medagent.itr_gemma3.mean.rerr}{0.00}
\setR{v4.medagent.itr_gemma3.mean.rfuzzy}{0.00}
\setR{v4.medagent.itr_gemma3.mean.rtok}{5.5}
\setR{v4.medagent.itr_gemma3.mean.score}{42.5}
\setR{v4.medagent.itr_gemma3.mean.sig}{$^{-}$}
\setR{v4.medagent.itr_gemma3.mean.steps}{2.8}
\setR{v4.medagent.itr_gemma3.mean.stok}{0.0}
\setR{v4.medagent.itr_gemma3.mean.succ}{42.5}
\setR{v4.medagent.itr_gemma3.mean.succ_hi}{49.2}
\setR{v4.medagent.itr_gemma3.mean.succ_lo}{36.2}
\setR{v4.medagent.itr_gemma3.mean.timeout}{5}
\setR{v4.medagent.itr_gemma3.mean.tok}{14.3}
\setR{v4.medagent.itr_gemma3.mean.utok}{6.2}
\setR{v4.medagent.itr_gemma3.mean.wall}{16.8}
\setR{v4.medagent.itr_gemma3.mean.wtok}{15.5}
\setR{v4.medagent.itr_gemma3.s0.calls}{3.9}
\setR{v4.medagent.itr_gemma3.s0.cards}{0.80}
\setR{v4.medagent.itr_gemma3.s0.ci}{6.8}
\setR{v4.medagent.itr_gemma3.s0.complete}{yes}
\setR{v4.medagent.itr_gemma3.s0.ctok}{2.4}
\setR{v4.medagent.itr_gemma3.s0.dcallsp}{+2.8}
\setR{v4.medagent.itr_gemma3.s0.dcallsp_hi}{+7.7}
\setR{v4.medagent.itr_gemma3.s0.dcallsp_lo}{\ensuremath{-}1.8}
\setR{v4.medagent.itr_gemma3.s0.ddtokp}{+2.3}
\setR{v4.medagent.itr_gemma3.s0.ddtokp_hi}{+16.6}
\setR{v4.medagent.itr_gemma3.s0.ddtokp_lo}{\ensuremath{-}10.1}
\setR{v4.medagent.itr_gemma3.s0.drops}{0.00}
\setR{v4.medagent.itr_gemma3.s0.dstepsp}{+3.8}
\setR{v4.medagent.itr_gemma3.s0.dstepsp_hi}{+10.6}
\setR{v4.medagent.itr_gemma3.s0.dstepsp_lo}{\ensuremath{-}2.5}
\setR{v4.medagent.itr_gemma3.s0.dsucc}{\ensuremath{-}6.5}
\setR{v4.medagent.itr_gemma3.s0.dsucc_hi}{\ensuremath{-}2.5}
\setR{v4.medagent.itr_gemma3.s0.dsucc_lo}{\ensuremath{-}11.0}
\setR{v4.medagent.itr_gemma3.s0.dtok}{0.36}
\setR{v4.medagent.itr_gemma3.s0.dtokp}{\ensuremath{-}16.0}
\setR{v4.medagent.itr_gemma3.s0.dtokp_hi}{\ensuremath{-}6.4}
\setR{v4.medagent.itr_gemma3.s0.dtokp_lo}{\ensuremath{-}24.8}
\setR{v4.medagent.itr_gemma3.s0.dutokp}{\ensuremath{-}21.7}
\setR{v4.medagent.itr_gemma3.s0.dutokp_hi}{\ensuremath{-}11.5}
\setR{v4.medagent.itr_gemma3.s0.dutokp_lo}{\ensuremath{-}30.7}
\setR{v4.medagent.itr_gemma3.s0.dwtokp}{\ensuremath{-}11.0}
\setR{v4.medagent.itr_gemma3.s0.dwtokp_hi}{\ensuremath{-}1.0}
\setR{v4.medagent.itr_gemma3.s0.dwtokp_lo}{\ensuremath{-}20.1}
\setR{v4.medagent.itr_gemma3.s0.failed}{0}
\setR{v4.medagent.itr_gemma3.s0.gated}{1.80}
\setR{v4.medagent.itr_gemma3.s0.inval}{0.35}
\setR{v4.medagent.itr_gemma3.s0.invprop}{0.35}
\setR{v4.medagent.itr_gemma3.s0.menu}{0.00}
\setR{v4.medagent.itr_gemma3.s0.n}{200}
\setR{v4.medagent.itr_gemma3.s0.ni}{no}
\setR{v4.medagent.itr_gemma3.s0.parsefail}{0.00}
\setR{v4.medagent.itr_gemma3.s0.pholm}{0.004}
\setR{v4.medagent.itr_gemma3.s0.pmcn}{0.004}
\setR{v4.medagent.itr_gemma3.s0.r1}{0.00}
\setR{v4.medagent.itr_gemma3.s0.r2}{0.00}
\setR{v4.medagent.itr_gemma3.s0.r3}{0.09}
\setR{v4.medagent.itr_gemma3.s0.r4}{0.27}
\setR{v4.medagent.itr_gemma3.s0.rcalls}{1.8}
\setR{v4.medagent.itr_gemma3.s0.read}{56}
\setR{v4.medagent.itr_gemma3.s0.readn}{0.00}
\setR{v4.medagent.itr_gemma3.s0.readobs}{1.00}
\setR{v4.medagent.itr_gemma3.s0.rerr}{0.00}
\setR{v4.medagent.itr_gemma3.s0.rfuzzy}{0.00}
\setR{v4.medagent.itr_gemma3.s0.rtok}{5.3}
\setR{v4.medagent.itr_gemma3.s0.score}{43.0}
\setR{v4.medagent.itr_gemma3.s0.sig}{$^{-}$}
\setR{v4.medagent.itr_gemma3.s0.steps}{2.9}
\setR{v4.medagent.itr_gemma3.s0.stok}{0.0}
\setR{v4.medagent.itr_gemma3.s0.succ}{43.0}
\setR{v4.medagent.itr_gemma3.s0.succ_hi}{50.0}
\setR{v4.medagent.itr_gemma3.s0.succ_lo}{36.5}
\setR{v4.medagent.itr_gemma3.s0.timeout}{4}
\setR{v4.medagent.itr_gemma3.s0.tok}{14.4}
\setR{v4.medagent.itr_gemma3.s0.utok}{12.0}
\setR{v4.medagent.itr_gemma3.s0.wall}{28.7}
\setR{v4.medagent.itr_gemma3.s0.wtok}{15.6}
\setR{v4.medagent.itr_gemma3.s1.calls}{3.8}
\setR{v4.medagent.itr_gemma3.s1.cards}{0.80}
\setR{v4.medagent.itr_gemma3.s1.ci}{6.8}
\setR{v4.medagent.itr_gemma3.s1.complete}{yes}
\setR{v4.medagent.itr_gemma3.s1.ctok}{11.0}
\setR{v4.medagent.itr_gemma3.s1.dcallsp}{+2.3}
\setR{v4.medagent.itr_gemma3.s1.dcallsp_hi}{+6.6}
\setR{v4.medagent.itr_gemma3.s1.dcallsp_lo}{\ensuremath{-}1.8}
\setR{v4.medagent.itr_gemma3.s1.ddtokp}{+1.6}
\setR{v4.medagent.itr_gemma3.s1.ddtokp_hi}{+14.1}
\setR{v4.medagent.itr_gemma3.s1.ddtokp_lo}{\ensuremath{-}9.5}
\setR{v4.medagent.itr_gemma3.s1.drops}{0.00}
\setR{v4.medagent.itr_gemma3.s1.dstepsp}{+3.1}
\setR{v4.medagent.itr_gemma3.s1.dstepsp_hi}{+9.1}
\setR{v4.medagent.itr_gemma3.s1.dstepsp_lo}{\ensuremath{-}2.5}
\setR{v4.medagent.itr_gemma3.s1.dsucc}{\ensuremath{-}7.0}
\setR{v4.medagent.itr_gemma3.s1.dsucc_hi}{\ensuremath{-}3.0}
\setR{v4.medagent.itr_gemma3.s1.dsucc_lo}{\ensuremath{-}11.5}
\setR{v4.medagent.itr_gemma3.s1.dtok}{0.35}
\setR{v4.medagent.itr_gemma3.s1.dtokp}{\ensuremath{-}16.5}
\setR{v4.medagent.itr_gemma3.s1.dtokp_hi}{\ensuremath{-}7.1}
\setR{v4.medagent.itr_gemma3.s1.dtokp_lo}{\ensuremath{-}25.1}
\setR{v4.medagent.itr_gemma3.s1.dutokp}{\ensuremath{-}78.2}
\setR{v4.medagent.itr_gemma3.s1.dutokp_hi}{\ensuremath{-}74.9}
\setR{v4.medagent.itr_gemma3.s1.dutokp_lo}{\ensuremath{-}81.2}
\setR{v4.medagent.itr_gemma3.s1.dwtokp}{\ensuremath{-}11.3}
\setR{v4.medagent.itr_gemma3.s1.dwtokp_hi}{\ensuremath{-}1.5}
\setR{v4.medagent.itr_gemma3.s1.dwtokp_lo}{\ensuremath{-}20.2}
\setR{v4.medagent.itr_gemma3.s1.failed}{0}
\setR{v4.medagent.itr_gemma3.s1.gated}{1.80}
\setR{v4.medagent.itr_gemma3.s1.inval}{0.33}
\setR{v4.medagent.itr_gemma3.s1.invprop}{0.34}
\setR{v4.medagent.itr_gemma3.s1.menu}{0.00}
\setR{v4.medagent.itr_gemma3.s1.n}{200}
\setR{v4.medagent.itr_gemma3.s1.ni}{no}
\setR{v4.medagent.itr_gemma3.s1.parsefail}{0.00}
\setR{v4.medagent.itr_gemma3.s1.pholm}{0.003}
\setR{v4.medagent.itr_gemma3.s1.pmcn}{0.003}
\setR{v4.medagent.itr_gemma3.s1.r1}{0.01}
\setR{v4.medagent.itr_gemma3.s1.r2}{0.00}
\setR{v4.medagent.itr_gemma3.s1.r3}{0.07}
\setR{v4.medagent.itr_gemma3.s1.r4}{0.26}
\setR{v4.medagent.itr_gemma3.s1.rcalls}{1.8}
\setR{v4.medagent.itr_gemma3.s1.read}{56}
\setR{v4.medagent.itr_gemma3.s1.readn}{0.00}
\setR{v4.medagent.itr_gemma3.s1.readobs}{1.00}
\setR{v4.medagent.itr_gemma3.s1.rerr}{0.00}
\setR{v4.medagent.itr_gemma3.s1.rfuzzy}{0.00}
\setR{v4.medagent.itr_gemma3.s1.rtok}{5.6}
\setR{v4.medagent.itr_gemma3.s1.score}{42.5}
\setR{v4.medagent.itr_gemma3.s1.sig}{$^{-}$}
\setR{v4.medagent.itr_gemma3.s1.steps}{2.8}
\setR{v4.medagent.itr_gemma3.s1.stok}{0.0}
\setR{v4.medagent.itr_gemma3.s1.succ}{42.5}
\setR{v4.medagent.itr_gemma3.s1.succ_hi}{49.5}
\setR{v4.medagent.itr_gemma3.s1.succ_lo}{36.0}
\setR{v4.medagent.itr_gemma3.s1.timeout}{5}
\setR{v4.medagent.itr_gemma3.s1.tok}{14.3}
\setR{v4.medagent.itr_gemma3.s1.utok}{3.3}
\setR{v4.medagent.itr_gemma3.s1.wall}{11.0}
\setR{v4.medagent.itr_gemma3.s1.wtok}{15.5}
\setR{v4.medagent.itr_gemma3.s2.calls}{3.8}
\setR{v4.medagent.itr_gemma3.s2.cards}{0.81}
\setR{v4.medagent.itr_gemma3.s2.ci}{6.8}
\setR{v4.medagent.itr_gemma3.s2.complete}{yes}
\setR{v4.medagent.itr_gemma3.s2.ctok}{11.1}
\setR{v4.medagent.itr_gemma3.s2.dcallsp}{+1.9}
\setR{v4.medagent.itr_gemma3.s2.dcallsp_hi}{+6.4}
\setR{v4.medagent.itr_gemma3.s2.dcallsp_lo}{\ensuremath{-}2.5}
\setR{v4.medagent.itr_gemma3.s2.ddtokp}{+0.9}
\setR{v4.medagent.itr_gemma3.s2.ddtokp_hi}{+14.5}
\setR{v4.medagent.itr_gemma3.s2.ddtokp_lo}{\ensuremath{-}11.4}
\setR{v4.medagent.itr_gemma3.s2.drops}{0.00}
\setR{v4.medagent.itr_gemma3.s2.dstepsp}{+2.5}
\setR{v4.medagent.itr_gemma3.s2.dstepsp_hi}{+8.8}
\setR{v4.medagent.itr_gemma3.s2.dstepsp_lo}{\ensuremath{-}3.4}
\setR{v4.medagent.itr_gemma3.s2.dsucc}{\ensuremath{-}7.5}
\setR{v4.medagent.itr_gemma3.s2.dsucc_hi}{\ensuremath{-}3.5}
\setR{v4.medagent.itr_gemma3.s2.dsucc_lo}{\ensuremath{-}11.5}
\setR{v4.medagent.itr_gemma3.s2.dtok}{0.35}
\setR{v4.medagent.itr_gemma3.s2.dtokp}{\ensuremath{-}17.1}
\setR{v4.medagent.itr_gemma3.s2.dtokp_hi}{\ensuremath{-}7.6}
\setR{v4.medagent.itr_gemma3.s2.dtokp_lo}{\ensuremath{-}25.9}
\setR{v4.medagent.itr_gemma3.s2.dutokp}{\ensuremath{-}79.3}
\setR{v4.medagent.itr_gemma3.s2.dutokp_hi}{\ensuremath{-}76.2}
\setR{v4.medagent.itr_gemma3.s2.dutokp_lo}{\ensuremath{-}82.1}
\setR{v4.medagent.itr_gemma3.s2.dwtokp}{\ensuremath{-}11.8}
\setR{v4.medagent.itr_gemma3.s2.dwtokp_hi}{\ensuremath{-}1.9}
\setR{v4.medagent.itr_gemma3.s2.dwtokp_lo}{\ensuremath{-}21.0}
\setR{v4.medagent.itr_gemma3.s2.failed}{0}
\setR{v4.medagent.itr_gemma3.s2.gated}{1.80}
\setR{v4.medagent.itr_gemma3.s2.inval}{0.30}
\setR{v4.medagent.itr_gemma3.s2.invprop}{0.30}
\setR{v4.medagent.itr_gemma3.s2.menu}{0.00}
\setR{v4.medagent.itr_gemma3.s2.n}{200}
\setR{v4.medagent.itr_gemma3.s2.ni}{no}
\setR{v4.medagent.itr_gemma3.s2.parsefail}{0.00}
\setR{v4.medagent.itr_gemma3.s2.pholm}{\ensuremath{<}0.001}
\setR{v4.medagent.itr_gemma3.s2.pmcn}{\ensuremath{<}0.001}
\setR{v4.medagent.itr_gemma3.s2.r1}{0.00}
\setR{v4.medagent.itr_gemma3.s2.r2}{0.00}
\setR{v4.medagent.itr_gemma3.s2.r3}{0.07}
\setR{v4.medagent.itr_gemma3.s2.r4}{0.23}
\setR{v4.medagent.itr_gemma3.s2.rcalls}{1.8}
\setR{v4.medagent.itr_gemma3.s2.read}{55}
\setR{v4.medagent.itr_gemma3.s2.readn}{0.00}
\setR{v4.medagent.itr_gemma3.s2.readobs}{1.00}
\setR{v4.medagent.itr_gemma3.s2.rerr}{0.00}
\setR{v4.medagent.itr_gemma3.s2.rfuzzy}{0.00}
\setR{v4.medagent.itr_gemma3.s2.rtok}{5.6}
\setR{v4.medagent.itr_gemma3.s2.score}{42.0}
\setR{v4.medagent.itr_gemma3.s2.sig}{$^{-}$}
\setR{v4.medagent.itr_gemma3.s2.steps}{2.8}
\setR{v4.medagent.itr_gemma3.s2.stok}{0.0}
\setR{v4.medagent.itr_gemma3.s2.succ}{42.0}
\setR{v4.medagent.itr_gemma3.s2.succ_hi}{49.0}
\setR{v4.medagent.itr_gemma3.s2.succ_lo}{35.5}
\setR{v4.medagent.itr_gemma3.s2.timeout}{5}
\setR{v4.medagent.itr_gemma3.s2.tok}{14.2}
\setR{v4.medagent.itr_gemma3.s2.utok}{3.2}
\setR{v4.medagent.itr_gemma3.s2.wall}{10.6}
\setR{v4.medagent.itr_gemma3.s2.wtok}{15.4}
\setR{v4.medagent.itr_intern.cat.n_task1}{20}
\setR{v4.medagent.itr_intern.cat.n_task10}{20}
\setR{v4.medagent.itr_intern.cat.n_task2}{20}
\setR{v4.medagent.itr_intern.cat.n_task3}{20}
\setR{v4.medagent.itr_intern.cat.n_task4}{20}
\setR{v4.medagent.itr_intern.cat.n_task5}{20}
\setR{v4.medagent.itr_intern.cat.n_task6}{20}
\setR{v4.medagent.itr_intern.cat.n_task7}{20}
\setR{v4.medagent.itr_intern.cat.n_task8}{20}
\setR{v4.medagent.itr_intern.cat.n_task9}{20}
\setR{v4.medagent.itr_intern.cat.succ_task1}{100.0}
\setR{v4.medagent.itr_intern.cat.succ_task10}{0.0}
\setR{v4.medagent.itr_intern.cat.succ_task2}{100.0}
\setR{v4.medagent.itr_intern.cat.succ_task3}{100.0}
\setR{v4.medagent.itr_intern.cat.succ_task4}{76.7}
\setR{v4.medagent.itr_intern.cat.succ_task5}{75.0}
\setR{v4.medagent.itr_intern.cat.succ_task6}{51.7}
\setR{v4.medagent.itr_intern.cat.succ_task7}{0.0}
\setR{v4.medagent.itr_intern.cat.succ_task8}{0.0}
\setR{v4.medagent.itr_intern.cat.succ_task9}{75.0}
\setR{v4.medagent.itr_intern.dev.a2}{0}
\setR{v4.medagent.itr_intern.dev.auc}{0.26}
\setR{v4.medagent.itr_intern.dev.auc_hi}{0.43}
\setR{v4.medagent.itr_intern.dev.auc_lo}{0.08}
\setR{v4.medagent.itr_intern.mean.calls}{3.4}
\setR{v4.medagent.itr_intern.mean.cards}{0.89}
\setR{v4.medagent.itr_intern.mean.ci}{6.8}
\setR{v4.medagent.itr_intern.mean.complete}{yes}
\setR{v4.medagent.itr_intern.mean.ctok}{1.7}
\setR{v4.medagent.itr_intern.mean.dcallsp}{\ensuremath{-}6.3}
\setR{v4.medagent.itr_intern.mean.dcallsp_hi}{\ensuremath{-}3.1}
\setR{v4.medagent.itr_intern.mean.dcallsp_lo}{\ensuremath{-}9.2}
\setR{v4.medagent.itr_intern.mean.ddtokp}{\ensuremath{-}8.9}
\setR{v4.medagent.itr_intern.mean.ddtokp_hi}{+0.0}
\setR{v4.medagent.itr_intern.mean.ddtokp_lo}{\ensuremath{-}16.1}
\setR{v4.medagent.itr_intern.mean.drops}{0.00}
\setR{v4.medagent.itr_intern.mean.dstepsp}{\ensuremath{-}8.8}
\setR{v4.medagent.itr_intern.mean.dstepsp_hi}{\ensuremath{-}4.9}
\setR{v4.medagent.itr_intern.mean.dstepsp_lo}{\ensuremath{-}12.3}
\setR{v4.medagent.itr_intern.mean.dsucc}{\ensuremath{-}2.7}
\setR{v4.medagent.itr_intern.mean.dsucc_hi}{+0.5}
\setR{v4.medagent.itr_intern.mean.dsucc_lo}{\ensuremath{-}6.0}
\setR{v4.medagent.itr_intern.mean.dtok}{0.33}
\setR{v4.medagent.itr_intern.mean.dtokp}{\ensuremath{-}31.1}
\setR{v4.medagent.itr_intern.mean.dtokp_hi}{\ensuremath{-}24.4}
\setR{v4.medagent.itr_intern.mean.dtokp_lo}{\ensuremath{-}37.4}
\setR{v4.medagent.itr_intern.mean.dutokp}{\ensuremath{-}29.4}
\setR{v4.medagent.itr_intern.mean.dutokp_hi}{\ensuremath{-}21.7}
\setR{v4.medagent.itr_intern.mean.dutokp_lo}{\ensuremath{-}36.5}
\setR{v4.medagent.itr_intern.mean.dwtokp}{\ensuremath{-}21.0}
\setR{v4.medagent.itr_intern.mean.dwtokp_hi}{\ensuremath{-}13.9}
\setR{v4.medagent.itr_intern.mean.dwtokp_lo}{\ensuremath{-}27.8}
\setR{v4.medagent.itr_intern.mean.failed}{0}
\setR{v4.medagent.itr_intern.mean.gated}{1.90}
\setR{v4.medagent.itr_intern.mean.inval}{0.00}
\setR{v4.medagent.itr_intern.mean.invprop}{0.31}
\setR{v4.medagent.itr_intern.mean.menu}{0.00}
\setR{v4.medagent.itr_intern.mean.n}{200}
\setR{v4.medagent.itr_intern.mean.ni}{no}
\setR{v4.medagent.itr_intern.mean.parsefail}{0.02}
\setR{v4.medagent.itr_intern.mean.pholm}{1.000}
\setR{v4.medagent.itr_intern.mean.pmcn}{0.267}
\setR{v4.medagent.itr_intern.mean.r1}{0.31}
\setR{v4.medagent.itr_intern.mean.r2}{0.00}
\setR{v4.medagent.itr_intern.mean.r3}{0.00}
\setR{v4.medagent.itr_intern.mean.r4}{0.00}
\setR{v4.medagent.itr_intern.mean.rcalls}{1.9}
\setR{v4.medagent.itr_intern.mean.read}{53}
\setR{v4.medagent.itr_intern.mean.readn}{0.01}
\setR{v4.medagent.itr_intern.mean.readobs}{1.00}
\setR{v4.medagent.itr_intern.mean.rerr}{0.00}
\setR{v4.medagent.itr_intern.mean.rfuzzy}{0.00}
\setR{v4.medagent.itr_intern.mean.rtok}{8.4}
\setR{v4.medagent.itr_intern.mean.score}{57.8}
\setR{v4.medagent.itr_intern.mean.sig}{}
\setR{v4.medagent.itr_intern.mean.steps}{2.4}
\setR{v4.medagent.itr_intern.mean.stok}{0.0}
\setR{v4.medagent.itr_intern.mean.succ}{57.8}
\setR{v4.medagent.itr_intern.mean.succ_hi}{64.7}
\setR{v4.medagent.itr_intern.mean.succ_lo}{51.2}
\setR{v4.medagent.itr_intern.mean.timeout}{1}
\setR{v4.medagent.itr_intern.mean.tok}{12.3}
\setR{v4.medagent.itr_intern.mean.utok}{10.6}
\setR{v4.medagent.itr_intern.mean.wall}{84.0}
\setR{v4.medagent.itr_intern.mean.wtok}{14.4}
\setR{v4.medagent.itr_intern.s0.calls}{3.4}
\setR{v4.medagent.itr_intern.s0.cards}{0.91}
\setR{v4.medagent.itr_intern.s0.ci}{7.0}
\setR{v4.medagent.itr_intern.s0.complete}{yes}
\setR{v4.medagent.itr_intern.s0.ctok}{1.6}
\setR{v4.medagent.itr_intern.s0.dcallsp}{\ensuremath{-}6.4}
\setR{v4.medagent.itr_intern.s0.dcallsp_hi}{\ensuremath{-}2.8}
\setR{v4.medagent.itr_intern.s0.dcallsp_lo}{\ensuremath{-}9.6}
\setR{v4.medagent.itr_intern.s0.ddtokp}{\ensuremath{-}9.3}
\setR{v4.medagent.itr_intern.s0.ddtokp_hi}{+0.5}
\setR{v4.medagent.itr_intern.s0.ddtokp_lo}{\ensuremath{-}17.4}
\setR{v4.medagent.itr_intern.s0.drops}{0.00}
\setR{v4.medagent.itr_intern.s0.dstepsp}{\ensuremath{-}8.9}
\setR{v4.medagent.itr_intern.s0.dstepsp_hi}{\ensuremath{-}4.4}
\setR{v4.medagent.itr_intern.s0.dstepsp_lo}{\ensuremath{-}12.9}
\setR{v4.medagent.itr_intern.s0.dsucc}{\ensuremath{-}2.5}
\setR{v4.medagent.itr_intern.s0.dsucc_hi}{+1.5}
\setR{v4.medagent.itr_intern.s0.dsucc_lo}{\ensuremath{-}6.5}
\setR{v4.medagent.itr_intern.s0.dtok}{0.33}
\setR{v4.medagent.itr_intern.s0.dtokp}{\ensuremath{-}29.2}
\setR{v4.medagent.itr_intern.s0.dtokp_hi}{\ensuremath{-}20.3}
\setR{v4.medagent.itr_intern.s0.dtokp_lo}{\ensuremath{-}36.9}
\setR{v4.medagent.itr_intern.s0.dutokp}{\ensuremath{-}27.0}
\setR{v4.medagent.itr_intern.s0.dutokp_hi}{\ensuremath{-}16.4}
\setR{v4.medagent.itr_intern.s0.dutokp_lo}{\ensuremath{-}35.8}
\setR{v4.medagent.itr_intern.s0.dwtokp}{\ensuremath{-}18.8}
\setR{v4.medagent.itr_intern.s0.dwtokp_hi}{\ensuremath{-}9.1}
\setR{v4.medagent.itr_intern.s0.dwtokp_lo}{\ensuremath{-}27.2}
\setR{v4.medagent.itr_intern.s0.failed}{0}
\setR{v4.medagent.itr_intern.s0.gated}{1.92}
\setR{v4.medagent.itr_intern.s0.inval}{0.00}
\setR{v4.medagent.itr_intern.s0.invprop}{0.32}
\setR{v4.medagent.itr_intern.s0.menu}{0.00}
\setR{v4.medagent.itr_intern.s0.n}{200}
\setR{v4.medagent.itr_intern.s0.ni}{no}
\setR{v4.medagent.itr_intern.s0.parsefail}{0.01}
\setR{v4.medagent.itr_intern.s0.pholm}{0.302}
\setR{v4.medagent.itr_intern.s0.pmcn}{0.302}
\setR{v4.medagent.itr_intern.s0.r1}{0.32}
\setR{v4.medagent.itr_intern.s0.r2}{0.00}
\setR{v4.medagent.itr_intern.s0.r3}{0.00}
\setR{v4.medagent.itr_intern.s0.r4}{0.00}
\setR{v4.medagent.itr_intern.s0.rcalls}{1.9}
\setR{v4.medagent.itr_intern.s0.read}{52}
\setR{v4.medagent.itr_intern.s0.readn}{0.01}
\setR{v4.medagent.itr_intern.s0.readobs}{1.00}
\setR{v4.medagent.itr_intern.s0.rerr}{0.00}
\setR{v4.medagent.itr_intern.s0.rfuzzy}{0.00}
\setR{v4.medagent.itr_intern.s0.rtok}{8.7}
\setR{v4.medagent.itr_intern.s0.score}{59.0}
\setR{v4.medagent.itr_intern.s0.sig}{}
\setR{v4.medagent.itr_intern.s0.steps}{2.4}
\setR{v4.medagent.itr_intern.s0.stok}{0.0}
\setR{v4.medagent.itr_intern.s0.succ}{59.0}
\setR{v4.medagent.itr_intern.s0.succ_hi}{66.0}
\setR{v4.medagent.itr_intern.s0.succ_lo}{52.0}
\setR{v4.medagent.itr_intern.s0.timeout}{1}
\setR{v4.medagent.itr_intern.s0.tok}{12.6}
\setR{v4.medagent.itr_intern.s0.utok}{11.0}
\setR{v4.medagent.itr_intern.s0.wall}{83.8}
\setR{v4.medagent.itr_intern.s0.wtok}{14.8}
\setR{v4.medagent.itr_intern.s1.calls}{3.4}
\setR{v4.medagent.itr_intern.s1.cards}{0.89}
\setR{v4.medagent.itr_intern.s1.ci}{7.0}
\setR{v4.medagent.itr_intern.s1.complete}{yes}
\setR{v4.medagent.itr_intern.s1.ctok}{1.7}
\setR{v4.medagent.itr_intern.s1.dcallsp}{\ensuremath{-}6.4}
\setR{v4.medagent.itr_intern.s1.dcallsp_hi}{\ensuremath{-}3.0}
\setR{v4.medagent.itr_intern.s1.dcallsp_lo}{\ensuremath{-}9.3}
\setR{v4.medagent.itr_intern.s1.ddtokp}{\ensuremath{-}9.5}
\setR{v4.medagent.itr_intern.s1.ddtokp_hi}{\ensuremath{-}0.0}
\setR{v4.medagent.itr_intern.s1.ddtokp_lo}{\ensuremath{-}17.2}
\setR{v4.medagent.itr_intern.s1.drops}{0.00}
\setR{v4.medagent.itr_intern.s1.dstepsp}{\ensuremath{-}8.5}
\setR{v4.medagent.itr_intern.s1.dstepsp_hi}{\ensuremath{-}4.4}
\setR{v4.medagent.itr_intern.s1.dstepsp_lo}{\ensuremath{-}12.1}
\setR{v4.medagent.itr_intern.s1.dsucc}{\ensuremath{-}5.0}
\setR{v4.medagent.itr_intern.s1.dsucc_hi}{\ensuremath{-}1.0}
\setR{v4.medagent.itr_intern.s1.dsucc_lo}{\ensuremath{-}9.0}
\setR{v4.medagent.itr_intern.s1.dtok}{0.33}
\setR{v4.medagent.itr_intern.s1.dtokp}{\ensuremath{-}31.8}
\setR{v4.medagent.itr_intern.s1.dtokp_hi}{\ensuremath{-}25.3}
\setR{v4.medagent.itr_intern.s1.dtokp_lo}{\ensuremath{-}37.7}
\setR{v4.medagent.itr_intern.s1.dutokp}{\ensuremath{-}30.1}
\setR{v4.medagent.itr_intern.s1.dutokp_hi}{\ensuremath{-}22.6}
\setR{v4.medagent.itr_intern.s1.dutokp_lo}{\ensuremath{-}36.9}
\setR{v4.medagent.itr_intern.s1.dwtokp}{\ensuremath{-}21.7}
\setR{v4.medagent.itr_intern.s1.dwtokp_hi}{\ensuremath{-}14.7}
\setR{v4.medagent.itr_intern.s1.dwtokp_lo}{\ensuremath{-}28.2}
\setR{v4.medagent.itr_intern.s1.failed}{0}
\setR{v4.medagent.itr_intern.s1.gated}{1.89}
\setR{v4.medagent.itr_intern.s1.inval}{0.00}
\setR{v4.medagent.itr_intern.s1.invprop}{0.33}
\setR{v4.medagent.itr_intern.s1.menu}{0.00}
\setR{v4.medagent.itr_intern.s1.n}{200}
\setR{v4.medagent.itr_intern.s1.ni}{no}
\setR{v4.medagent.itr_intern.s1.parsefail}{0.02}
\setR{v4.medagent.itr_intern.s1.pholm}{0.031}
\setR{v4.medagent.itr_intern.s1.pmcn}{0.031}
\setR{v4.medagent.itr_intern.s1.r1}{0.33}
\setR{v4.medagent.itr_intern.s1.r2}{0.00}
\setR{v4.medagent.itr_intern.s1.r3}{0.00}
\setR{v4.medagent.itr_intern.s1.r4}{0.00}
\setR{v4.medagent.itr_intern.s1.rcalls}{1.9}
\setR{v4.medagent.itr_intern.s1.read}{53}
\setR{v4.medagent.itr_intern.s1.readn}{0.00}
\setR{v4.medagent.itr_intern.s1.readobs}{1.00}
\setR{v4.medagent.itr_intern.s1.rerr}{0.00}
\setR{v4.medagent.itr_intern.s1.rfuzzy}{0.00}
\setR{v4.medagent.itr_intern.s1.rtok}{8.4}
\setR{v4.medagent.itr_intern.s1.score}{56.5}
\setR{v4.medagent.itr_intern.s1.sig}{$^{-}$}
\setR{v4.medagent.itr_intern.s1.steps}{2.4}
\setR{v4.medagent.itr_intern.s1.stok}{0.0}
\setR{v4.medagent.itr_intern.s1.succ}{56.5}
\setR{v4.medagent.itr_intern.s1.succ_hi}{63.5}
\setR{v4.medagent.itr_intern.s1.succ_lo}{49.5}
\setR{v4.medagent.itr_intern.s1.timeout}{0}
\setR{v4.medagent.itr_intern.s1.tok}{12.2}
\setR{v4.medagent.itr_intern.s1.utok}{10.5}
\setR{v4.medagent.itr_intern.s1.wall}{84.3}
\setR{v4.medagent.itr_intern.s1.wtok}{14.3}
\setR{v4.medagent.itr_intern.s2.calls}{3.4}
\setR{v4.medagent.itr_intern.s2.cards}{0.88}
\setR{v4.medagent.itr_intern.s2.ci}{7.0}
\setR{v4.medagent.itr_intern.s2.complete}{yes}
\setR{v4.medagent.itr_intern.s2.ctok}{1.7}
\setR{v4.medagent.itr_intern.s2.dcallsp}{\ensuremath{-}7.2}
\setR{v4.medagent.itr_intern.s2.dcallsp_hi}{\ensuremath{-}3.7}
\setR{v4.medagent.itr_intern.s2.dcallsp_lo}{\ensuremath{-}10.4}
\setR{v4.medagent.itr_intern.s2.ddtokp}{\ensuremath{-}11.4}
\setR{v4.medagent.itr_intern.s2.ddtokp_hi}{\ensuremath{-}2.1}
\setR{v4.medagent.itr_intern.s2.ddtokp_lo}{\ensuremath{-}19.3}
\setR{v4.medagent.itr_intern.s2.drops}{0.00}
\setR{v4.medagent.itr_intern.s2.dstepsp}{\ensuremath{-}9.6}
\setR{v4.medagent.itr_intern.s2.dstepsp_hi}{\ensuremath{-}5.4}
\setR{v4.medagent.itr_intern.s2.dstepsp_lo}{\ensuremath{-}13.5}
\setR{v4.medagent.itr_intern.s2.dsucc}{\ensuremath{-}3.5}
\setR{v4.medagent.itr_intern.s2.dsucc_hi}{+0.0}
\setR{v4.medagent.itr_intern.s2.dsucc_lo}{\ensuremath{-}7.5}
\setR{v4.medagent.itr_intern.s2.dtok}{0.32}
\setR{v4.medagent.itr_intern.s2.dtokp}{\ensuremath{-}32.7}
\setR{v4.medagent.itr_intern.s2.dtokp_hi}{\ensuremath{-}26.1}
\setR{v4.medagent.itr_intern.s2.dtokp_lo}{\ensuremath{-}39.2}
\setR{v4.medagent.itr_intern.s2.dutokp}{\ensuremath{-}31.6}
\setR{v4.medagent.itr_intern.s2.dutokp_hi}{\ensuremath{-}23.9}
\setR{v4.medagent.itr_intern.s2.dutokp_lo}{\ensuremath{-}38.9}
\setR{v4.medagent.itr_intern.s2.dwtokp}{\ensuremath{-}22.8}
\setR{v4.medagent.itr_intern.s2.dwtokp_hi}{\ensuremath{-}15.8}
\setR{v4.medagent.itr_intern.s2.dwtokp_lo}{\ensuremath{-}29.9}
\setR{v4.medagent.itr_intern.s2.failed}{0}
\setR{v4.medagent.itr_intern.s2.gated}{1.88}
\setR{v4.medagent.itr_intern.s2.inval}{0.00}
\setR{v4.medagent.itr_intern.s2.invprop}{0.30}
\setR{v4.medagent.itr_intern.s2.menu}{0.00}
\setR{v4.medagent.itr_intern.s2.n}{200}
\setR{v4.medagent.itr_intern.s2.ni}{no}
\setR{v4.medagent.itr_intern.s2.parsefail}{0.02}
\setR{v4.medagent.itr_intern.s2.pholm}{0.118}
\setR{v4.medagent.itr_intern.s2.pmcn}{0.118}
\setR{v4.medagent.itr_intern.s2.r1}{0.30}
\setR{v4.medagent.itr_intern.s2.r2}{0.00}
\setR{v4.medagent.itr_intern.s2.r3}{0.00}
\setR{v4.medagent.itr_intern.s2.r4}{0.00}
\setR{v4.medagent.itr_intern.s2.rcalls}{1.9}
\setR{v4.medagent.itr_intern.s2.read}{53}
\setR{v4.medagent.itr_intern.s2.readn}{0.00}
\setR{v4.medagent.itr_intern.s2.readobs}{1.00}
\setR{v4.medagent.itr_intern.s2.rerr}{0.00}
\setR{v4.medagent.itr_intern.s2.rfuzzy}{0.00}
\setR{v4.medagent.itr_intern.s2.rtok}{8.2}
\setR{v4.medagent.itr_intern.s2.score}{58.0}
\setR{v4.medagent.itr_intern.s2.sig}{}
\setR{v4.medagent.itr_intern.s2.steps}{2.4}
\setR{v4.medagent.itr_intern.s2.stok}{0.0}
\setR{v4.medagent.itr_intern.s2.succ}{58.0}
\setR{v4.medagent.itr_intern.s2.succ_hi}{65.0}
\setR{v4.medagent.itr_intern.s2.succ_lo}{51.0}
\setR{v4.medagent.itr_intern.s2.timeout}{0}
\setR{v4.medagent.itr_intern.s2.tok}{12.0}
\setR{v4.medagent.itr_intern.s2.utok}{10.3}
\setR{v4.medagent.itr_intern.s2.wall}{83.9}
\setR{v4.medagent.itr_intern.s2.wtok}{14.1}
\setR{v4.medagent.itr_kev.cat.n_task1}{20}
\setR{v4.medagent.itr_kev.cat.n_task10}{20}
\setR{v4.medagent.itr_kev.cat.n_task2}{20}
\setR{v4.medagent.itr_kev.cat.n_task3}{20}
\setR{v4.medagent.itr_kev.cat.n_task4}{20}
\setR{v4.medagent.itr_kev.cat.n_task5}{20}
\setR{v4.medagent.itr_kev.cat.n_task6}{20}
\setR{v4.medagent.itr_kev.cat.n_task7}{20}
\setR{v4.medagent.itr_kev.cat.n_task8}{20}
\setR{v4.medagent.itr_kev.cat.n_task9}{20}
\setR{v4.medagent.itr_kev.cat.succ_task1}{100.0}
\setR{v4.medagent.itr_kev.cat.succ_task10}{0.0}
\setR{v4.medagent.itr_kev.cat.succ_task2}{100.0}
\setR{v4.medagent.itr_kev.cat.succ_task3}{100.0}
\setR{v4.medagent.itr_kev.cat.succ_task4}{80.0}
\setR{v4.medagent.itr_kev.cat.succ_task5}{80.0}
\setR{v4.medagent.itr_kev.cat.succ_task6}{53.3}
\setR{v4.medagent.itr_kev.cat.succ_task7}{0.0}
\setR{v4.medagent.itr_kev.cat.succ_task8}{0.0}
\setR{v4.medagent.itr_kev.cat.succ_task9}{73.3}
\setR{v4.medagent.itr_kev.dev.a2}{0}
\setR{v4.medagent.itr_kev.dev.auc}{0.26}
\setR{v4.medagent.itr_kev.dev.auc_hi}{0.43}
\setR{v4.medagent.itr_kev.dev.auc_lo}{0.08}
\setR{v4.medagent.itr_kev.mean.calls}{3.4}
\setR{v4.medagent.itr_kev.mean.cards}{0.72}
\setR{v4.medagent.itr_kev.mean.ci}{6.8}
\setR{v4.medagent.itr_kev.mean.complete}{yes}
\setR{v4.medagent.itr_kev.mean.ctok}{1.9}
\setR{v4.medagent.itr_kev.mean.dcallsp}{\ensuremath{-}7.0}
\setR{v4.medagent.itr_kev.mean.dcallsp_hi}{\ensuremath{-}4.8}
\setR{v4.medagent.itr_kev.mean.dcallsp_lo}{\ensuremath{-}9.4}
\setR{v4.medagent.itr_kev.mean.ddtokp}{\ensuremath{-}13.5}
\setR{v4.medagent.itr_kev.mean.ddtokp_hi}{\ensuremath{-}8.3}
\setR{v4.medagent.itr_kev.mean.ddtokp_lo}{\ensuremath{-}18.7}
\setR{v4.medagent.itr_kev.mean.drops}{0.00}
\setR{v4.medagent.itr_kev.mean.dstepsp}{\ensuremath{-}9.4}
\setR{v4.medagent.itr_kev.mean.dstepsp_hi}{\ensuremath{-}6.4}
\setR{v4.medagent.itr_kev.mean.dstepsp_lo}{\ensuremath{-}12.4}
\setR{v4.medagent.itr_kev.mean.dsucc}{\ensuremath{-}1.8}
\setR{v4.medagent.itr_kev.mean.dsucc_hi}{+1.3}
\setR{v4.medagent.itr_kev.mean.dsucc_lo}{\ensuremath{-}5.2}
\setR{v4.medagent.itr_kev.mean.dtok}{0.31}
\setR{v4.medagent.itr_kev.mean.dtokp}{\ensuremath{-}32.2}
\setR{v4.medagent.itr_kev.mean.dtokp_hi}{\ensuremath{-}26.7}
\setR{v4.medagent.itr_kev.mean.dtokp_lo}{\ensuremath{-}37.8}
\setR{v4.medagent.itr_kev.mean.dutokp}{\ensuremath{-}32.0}
\setR{v4.medagent.itr_kev.mean.dutokp_hi}{\ensuremath{-}25.6}
\setR{v4.medagent.itr_kev.mean.dutokp_lo}{\ensuremath{-}38.2}
\setR{v4.medagent.itr_kev.mean.dwtokp}{\ensuremath{-}23.3}
\setR{v4.medagent.itr_kev.mean.dwtokp_hi}{\ensuremath{-}17.5}
\setR{v4.medagent.itr_kev.mean.dwtokp_lo}{\ensuremath{-}29.3}
\setR{v4.medagent.itr_kev.mean.failed}{0}
\setR{v4.medagent.itr_kev.mean.gated}{1.84}
\setR{v4.medagent.itr_kev.mean.inval}{0.00}
\setR{v4.medagent.itr_kev.mean.invprop}{0.32}
\setR{v4.medagent.itr_kev.mean.menu}{0.00}
\setR{v4.medagent.itr_kev.mean.n}{200}
\setR{v4.medagent.itr_kev.mean.ni}{no}
\setR{v4.medagent.itr_kev.mean.parsefail}{0.01}
\setR{v4.medagent.itr_kev.mean.pholm}{1.000}
\setR{v4.medagent.itr_kev.mean.pmcn}{0.146}
\setR{v4.medagent.itr_kev.mean.r1}{0.32}
\setR{v4.medagent.itr_kev.mean.r2}{0.00}
\setR{v4.medagent.itr_kev.mean.r3}{0.00}
\setR{v4.medagent.itr_kev.mean.r4}{0.00}
\setR{v4.medagent.itr_kev.mean.rcalls}{1.8}
\setR{v4.medagent.itr_kev.mean.read}{61}
\setR{v4.medagent.itr_kev.mean.readn}{0.00}
\setR{v4.medagent.itr_kev.mean.readobs}{1.12}
\setR{v4.medagent.itr_kev.mean.rerr}{0.00}
\setR{v4.medagent.itr_kev.mean.rfuzzy}{0.00}
\setR{v4.medagent.itr_kev.mean.rtok}{7.4}
\setR{v4.medagent.itr_kev.mean.score}{58.7}
\setR{v4.medagent.itr_kev.mean.sig}{}
\setR{v4.medagent.itr_kev.mean.steps}{2.4}
\setR{v4.medagent.itr_kev.mean.stok}{0.0}
\setR{v4.medagent.itr_kev.mean.succ}{58.7}
\setR{v4.medagent.itr_kev.mean.succ_hi}{65.5}
\setR{v4.medagent.itr_kev.mean.succ_lo}{51.8}
\setR{v4.medagent.itr_kev.mean.timeout}{0}
\setR{v4.medagent.itr_kev.mean.tok}{12.1}
\setR{v4.medagent.itr_kev.mean.utok}{10.2}
\setR{v4.medagent.itr_kev.mean.wall}{102.7}
\setR{v4.medagent.itr_kev.mean.wtok}{14.0}
\setR{v4.medagent.itr_kev.s0.calls}{3.4}
\setR{v4.medagent.itr_kev.s0.cards}{0.72}
\setR{v4.medagent.itr_kev.s0.ci}{7.0}
\setR{v4.medagent.itr_kev.s0.complete}{yes}
\setR{v4.medagent.itr_kev.s0.ctok}{1.8}
\setR{v4.medagent.itr_kev.s0.dcallsp}{\ensuremath{-}7.3}
\setR{v4.medagent.itr_kev.s0.dcallsp_hi}{\ensuremath{-}4.5}
\setR{v4.medagent.itr_kev.s0.dcallsp_lo}{\ensuremath{-}9.9}
\setR{v4.medagent.itr_kev.s0.ddtokp}{\ensuremath{-}14.3}
\setR{v4.medagent.itr_kev.s0.ddtokp_hi}{\ensuremath{-}7.4}
\setR{v4.medagent.itr_kev.s0.ddtokp_lo}{\ensuremath{-}20.5}
\setR{v4.medagent.itr_kev.s0.drops}{0.00}
\setR{v4.medagent.itr_kev.s0.dstepsp}{\ensuremath{-}9.8}
\setR{v4.medagent.itr_kev.s0.dstepsp_hi}{\ensuremath{-}6.3}
\setR{v4.medagent.itr_kev.s0.dstepsp_lo}{\ensuremath{-}13.1}
\setR{v4.medagent.itr_kev.s0.dsucc}{\ensuremath{-}3.5}
\setR{v4.medagent.itr_kev.s0.dsucc_hi}{+0.0}
\setR{v4.medagent.itr_kev.s0.dsucc_lo}{\ensuremath{-}7.5}
\setR{v4.medagent.itr_kev.s0.dtok}{0.31}
\setR{v4.medagent.itr_kev.s0.dtokp}{\ensuremath{-}32.1}
\setR{v4.medagent.itr_kev.s0.dtokp_hi}{\ensuremath{-}26.1}
\setR{v4.medagent.itr_kev.s0.dtokp_lo}{\ensuremath{-}38.0}
\setR{v4.medagent.itr_kev.s0.dutokp}{\ensuremath{-}31.6}
\setR{v4.medagent.itr_kev.s0.dutokp_hi}{\ensuremath{-}24.5}
\setR{v4.medagent.itr_kev.s0.dutokp_lo}{\ensuremath{-}38.5}
\setR{v4.medagent.itr_kev.s0.dwtokp}{\ensuremath{-}23.3}
\setR{v4.medagent.itr_kev.s0.dwtokp_hi}{\ensuremath{-}16.9}
\setR{v4.medagent.itr_kev.s0.dwtokp_lo}{\ensuremath{-}29.5}
\setR{v4.medagent.itr_kev.s0.failed}{0}
\setR{v4.medagent.itr_kev.s0.gated}{1.84}
\setR{v4.medagent.itr_kev.s0.inval}{0.01}
\setR{v4.medagent.itr_kev.s0.invprop}{0.32}
\setR{v4.medagent.itr_kev.s0.menu}{0.00}
\setR{v4.medagent.itr_kev.s0.n}{200}
\setR{v4.medagent.itr_kev.s0.ni}{no}
\setR{v4.medagent.itr_kev.s0.parsefail}{0.02}
\setR{v4.medagent.itr_kev.s0.pholm}{0.118}
\setR{v4.medagent.itr_kev.s0.pmcn}{0.118}
\setR{v4.medagent.itr_kev.s0.r1}{0.31}
\setR{v4.medagent.itr_kev.s0.r2}{0.00}
\setR{v4.medagent.itr_kev.s0.r3}{0.01}
\setR{v4.medagent.itr_kev.s0.r4}{0.00}
\setR{v4.medagent.itr_kev.s0.rcalls}{1.8}
\setR{v4.medagent.itr_kev.s0.read}{61}
\setR{v4.medagent.itr_kev.s0.readn}{0.01}
\setR{v4.medagent.itr_kev.s0.readobs}{1.12}
\setR{v4.medagent.itr_kev.s0.rerr}{0.00}
\setR{v4.medagent.itr_kev.s0.rfuzzy}{0.00}
\setR{v4.medagent.itr_kev.s0.rtok}{7.3}
\setR{v4.medagent.itr_kev.s0.score}{58.0}
\setR{v4.medagent.itr_kev.s0.sig}{}
\setR{v4.medagent.itr_kev.s0.steps}{2.4}
\setR{v4.medagent.itr_kev.s0.stok}{0.0}
\setR{v4.medagent.itr_kev.s0.succ}{58.0}
\setR{v4.medagent.itr_kev.s0.succ_hi}{65.0}
\setR{v4.medagent.itr_kev.s0.succ_lo}{51.0}
\setR{v4.medagent.itr_kev.s0.timeout}{0}
\setR{v4.medagent.itr_kev.s0.tok}{12.1}
\setR{v4.medagent.itr_kev.s0.utok}{10.3}
\setR{v4.medagent.itr_kev.s0.wall}{103.6}
\setR{v4.medagent.itr_kev.s0.wtok}{14.0}
\setR{v4.medagent.itr_kev.s1.calls}{3.4}
\setR{v4.medagent.itr_kev.s1.cards}{0.73}
\setR{v4.medagent.itr_kev.s1.ci}{7.0}
\setR{v4.medagent.itr_kev.s1.complete}{yes}
\setR{v4.medagent.itr_kev.s1.ctok}{1.9}
\setR{v4.medagent.itr_kev.s1.dcallsp}{\ensuremath{-}7.1}
\setR{v4.medagent.itr_kev.s1.dcallsp_hi}{\ensuremath{-}4.2}
\setR{v4.medagent.itr_kev.s1.dcallsp_lo}{\ensuremath{-}9.8}
\setR{v4.medagent.itr_kev.s1.ddtokp}{\ensuremath{-}13.8}
\setR{v4.medagent.itr_kev.s1.ddtokp_hi}{\ensuremath{-}7.4}
\setR{v4.medagent.itr_kev.s1.ddtokp_lo}{\ensuremath{-}19.9}
\setR{v4.medagent.itr_kev.s1.drops}{0.00}
\setR{v4.medagent.itr_kev.s1.dstepsp}{\ensuremath{-}9.1}
\setR{v4.medagent.itr_kev.s1.dstepsp_hi}{\ensuremath{-}5.3}
\setR{v4.medagent.itr_kev.s1.dstepsp_lo}{\ensuremath{-}12.7}
\setR{v4.medagent.itr_kev.s1.dsucc}{\ensuremath{-}3.0}
\setR{v4.medagent.itr_kev.s1.dsucc_hi}{+0.5}
\setR{v4.medagent.itr_kev.s1.dsucc_lo}{\ensuremath{-}7.0}
\setR{v4.medagent.itr_kev.s1.dtok}{0.32}
\setR{v4.medagent.itr_kev.s1.dtokp}{\ensuremath{-}31.9}
\setR{v4.medagent.itr_kev.s1.dtokp_hi}{\ensuremath{-}25.8}
\setR{v4.medagent.itr_kev.s1.dtokp_lo}{\ensuremath{-}38.3}
\setR{v4.medagent.itr_kev.s1.dutokp}{\ensuremath{-}31.9}
\setR{v4.medagent.itr_kev.s1.dutokp_hi}{\ensuremath{-}25.0}
\setR{v4.medagent.itr_kev.s1.dutokp_lo}{\ensuremath{-}38.8}
\setR{v4.medagent.itr_kev.s1.dwtokp}{\ensuremath{-}22.8}
\setR{v4.medagent.itr_kev.s1.dwtokp_hi}{\ensuremath{-}15.9}
\setR{v4.medagent.itr_kev.s1.dwtokp_lo}{\ensuremath{-}29.8}
\setR{v4.medagent.itr_kev.s1.failed}{0}
\setR{v4.medagent.itr_kev.s1.gated}{1.85}
\setR{v4.medagent.itr_kev.s1.inval}{0.00}
\setR{v4.medagent.itr_kev.s1.invprop}{0.32}
\setR{v4.medagent.itr_kev.s1.menu}{0.00}
\setR{v4.medagent.itr_kev.s1.n}{200}
\setR{v4.medagent.itr_kev.s1.ni}{no}
\setR{v4.medagent.itr_kev.s1.parsefail}{0.01}
\setR{v4.medagent.itr_kev.s1.pholm}{0.180}
\setR{v4.medagent.itr_kev.s1.pmcn}{0.180}
\setR{v4.medagent.itr_kev.s1.r1}{0.32}
\setR{v4.medagent.itr_kev.s1.r2}{0.00}
\setR{v4.medagent.itr_kev.s1.r3}{0.00}
\setR{v4.medagent.itr_kev.s1.r4}{0.00}
\setR{v4.medagent.itr_kev.s1.rcalls}{1.9}
\setR{v4.medagent.itr_kev.s1.read}{60}
\setR{v4.medagent.itr_kev.s1.readn}{0.00}
\setR{v4.medagent.itr_kev.s1.readobs}{1.11}
\setR{v4.medagent.itr_kev.s1.rerr}{0.00}
\setR{v4.medagent.itr_kev.s1.rfuzzy}{0.00}
\setR{v4.medagent.itr_kev.s1.rtok}{7.6}
\setR{v4.medagent.itr_kev.s1.score}{58.5}
\setR{v4.medagent.itr_kev.s1.sig}{}
\setR{v4.medagent.itr_kev.s1.steps}{2.4}
\setR{v4.medagent.itr_kev.s1.stok}{0.0}
\setR{v4.medagent.itr_kev.s1.succ}{58.5}
\setR{v4.medagent.itr_kev.s1.succ_hi}{65.5}
\setR{v4.medagent.itr_kev.s1.succ_lo}{51.5}
\setR{v4.medagent.itr_kev.s1.timeout}{0}
\setR{v4.medagent.itr_kev.s1.tok}{12.2}
\setR{v4.medagent.itr_kev.s1.utok}{10.3}
\setR{v4.medagent.itr_kev.s1.wall}{103.1}
\setR{v4.medagent.itr_kev.s1.wtok}{14.1}
\setR{v4.medagent.itr_kev.s2.calls}{3.4}
\setR{v4.medagent.itr_kev.s2.cards}{0.71}
\setR{v4.medagent.itr_kev.s2.ci}{7.0}
\setR{v4.medagent.itr_kev.s2.complete}{yes}
\setR{v4.medagent.itr_kev.s2.ctok}{1.9}
\setR{v4.medagent.itr_kev.s2.dcallsp}{\ensuremath{-}7.7}
\setR{v4.medagent.itr_kev.s2.dcallsp_hi}{\ensuremath{-}5.0}
\setR{v4.medagent.itr_kev.s2.dcallsp_lo}{\ensuremath{-}10.4}
\setR{v4.medagent.itr_kev.s2.ddtokp}{\ensuremath{-}15.8}
\setR{v4.medagent.itr_kev.s2.ddtokp_hi}{\ensuremath{-}9.3}
\setR{v4.medagent.itr_kev.s2.ddtokp_lo}{\ensuremath{-}21.9}
\setR{v4.medagent.itr_kev.s2.drops}{0.00}
\setR{v4.medagent.itr_kev.s2.dstepsp}{\ensuremath{-}10.0}
\setR{v4.medagent.itr_kev.s2.dstepsp_hi}{\ensuremath{-}6.3}
\setR{v4.medagent.itr_kev.s2.dstepsp_lo}{\ensuremath{-}13.5}
\setR{v4.medagent.itr_kev.s2.dsucc}{\ensuremath{-}2.0}
\setR{v4.medagent.itr_kev.s2.dsucc_hi}{+2.0}
\setR{v4.medagent.itr_kev.s2.dsucc_lo}{\ensuremath{-}6.0}
\setR{v4.medagent.itr_kev.s2.dtok}{0.31}
\setR{v4.medagent.itr_kev.s2.dtokp}{\ensuremath{-}32.8}
\setR{v4.medagent.itr_kev.s2.dtokp_hi}{\ensuremath{-}27.0}
\setR{v4.medagent.itr_kev.s2.dtokp_lo}{\ensuremath{-}38.8}
\setR{v4.medagent.itr_kev.s2.dutokp}{\ensuremath{-}32.7}
\setR{v4.medagent.itr_kev.s2.dutokp_hi}{\ensuremath{-}25.9}
\setR{v4.medagent.itr_kev.s2.dutokp_lo}{\ensuremath{-}39.5}
\setR{v4.medagent.itr_kev.s2.dwtokp}{\ensuremath{-}24.1}
\setR{v4.medagent.itr_kev.s2.dwtokp_hi}{\ensuremath{-}17.9}
\setR{v4.medagent.itr_kev.s2.dwtokp_lo}{\ensuremath{-}30.6}
\setR{v4.medagent.itr_kev.s2.failed}{0}
\setR{v4.medagent.itr_kev.s2.gated}{1.83}
\setR{v4.medagent.itr_kev.s2.inval}{0.00}
\setR{v4.medagent.itr_kev.s2.invprop}{0.33}
\setR{v4.medagent.itr_kev.s2.menu}{0.00}
\setR{v4.medagent.itr_kev.s2.n}{200}
\setR{v4.medagent.itr_kev.s2.ni}{no}
\setR{v4.medagent.itr_kev.s2.parsefail}{0.01}
\setR{v4.medagent.itr_kev.s2.pholm}{0.454}
\setR{v4.medagent.itr_kev.s2.pmcn}{0.454}
\setR{v4.medagent.itr_kev.s2.r1}{0.33}
\setR{v4.medagent.itr_kev.s2.r2}{0.00}
\setR{v4.medagent.itr_kev.s2.r3}{0.00}
\setR{v4.medagent.itr_kev.s2.r4}{0.00}
\setR{v4.medagent.itr_kev.s2.rcalls}{1.8}
\setR{v4.medagent.itr_kev.s2.read}{61}
\setR{v4.medagent.itr_kev.s2.readn}{0.00}
\setR{v4.medagent.itr_kev.s2.readobs}{1.12}
\setR{v4.medagent.itr_kev.s2.rerr}{0.00}
\setR{v4.medagent.itr_kev.s2.rfuzzy}{0.00}
\setR{v4.medagent.itr_kev.s2.rtok}{7.3}
\setR{v4.medagent.itr_kev.s2.score}{59.5}
\setR{v4.medagent.itr_kev.s2.sig}{}
\setR{v4.medagent.itr_kev.s2.steps}{2.4}
\setR{v4.medagent.itr_kev.s2.stok}{0.0}
\setR{v4.medagent.itr_kev.s2.succ}{59.5}
\setR{v4.medagent.itr_kev.s2.succ_hi}{66.5}
\setR{v4.medagent.itr_kev.s2.succ_lo}{52.5}
\setR{v4.medagent.itr_kev.s2.timeout}{0}
\setR{v4.medagent.itr_kev.s2.tok}{12.0}
\setR{v4.medagent.itr_kev.s2.utok}{10.1}
\setR{v4.medagent.itr_kev.s2.wall}{101.5}
\setR{v4.medagent.itr_kev.s2.wtok}{13.8}
\setR{v4.medagent.itr_laya.cat.n_task1}{20}
\setR{v4.medagent.itr_laya.cat.n_task10}{20}
\setR{v4.medagent.itr_laya.cat.n_task2}{20}
\setR{v4.medagent.itr_laya.cat.n_task3}{20}
\setR{v4.medagent.itr_laya.cat.n_task4}{20}
\setR{v4.medagent.itr_laya.cat.n_task5}{20}
\setR{v4.medagent.itr_laya.cat.n_task6}{20}
\setR{v4.medagent.itr_laya.cat.n_task7}{20}
\setR{v4.medagent.itr_laya.cat.n_task8}{20}
\setR{v4.medagent.itr_laya.cat.n_task9}{20}
\setR{v4.medagent.itr_laya.cat.succ_task1}{100.0}
\setR{v4.medagent.itr_laya.cat.succ_task10}{0.0}
\setR{v4.medagent.itr_laya.cat.succ_task2}{100.0}
\setR{v4.medagent.itr_laya.cat.succ_task3}{100.0}
\setR{v4.medagent.itr_laya.cat.succ_task4}{85.0}
\setR{v4.medagent.itr_laya.cat.succ_task5}{88.3}
\setR{v4.medagent.itr_laya.cat.succ_task6}{51.7}
\setR{v4.medagent.itr_laya.cat.succ_task7}{6.7}
\setR{v4.medagent.itr_laya.cat.succ_task8}{0.0}
\setR{v4.medagent.itr_laya.cat.succ_task9}{75.0}
\setR{v4.medagent.itr_laya.dev.a2}{0}
\setR{v4.medagent.itr_laya.dev.auc}{0.24}
\setR{v4.medagent.itr_laya.dev.auc_hi}{0.40}
\setR{v4.medagent.itr_laya.dev.auc_lo}{0.07}
\setR{v4.medagent.itr_laya.mean.calls}{3.4}
\setR{v4.medagent.itr_laya.mean.cards}{0.01}
\setR{v4.medagent.itr_laya.mean.ci}{6.5}
\setR{v4.medagent.itr_laya.mean.complete}{yes}
\setR{v4.medagent.itr_laya.mean.ctok}{1.8}
\setR{v4.medagent.itr_laya.mean.dcallsp}{\ensuremath{-}7.2}
\setR{v4.medagent.itr_laya.mean.dcallsp_hi}{\ensuremath{-}5.4}
\setR{v4.medagent.itr_laya.mean.dcallsp_lo}{\ensuremath{-}9.1}
\setR{v4.medagent.itr_laya.mean.ddtokp}{\ensuremath{-}5.7}
\setR{v4.medagent.itr_laya.mean.ddtokp_hi}{\ensuremath{-}1.0}
\setR{v4.medagent.itr_laya.mean.ddtokp_lo}{\ensuremath{-}9.9}
\setR{v4.medagent.itr_laya.mean.drops}{0.03}
\setR{v4.medagent.itr_laya.mean.dstepsp}{\ensuremath{-}10.3}
\setR{v4.medagent.itr_laya.mean.dstepsp_hi}{\ensuremath{-}7.8}
\setR{v4.medagent.itr_laya.mean.dstepsp_lo}{\ensuremath{-}12.9}
\setR{v4.medagent.itr_laya.mean.dsucc}{+0.2}
\setR{v4.medagent.itr_laya.mean.dsucc_hi}{+2.3}
\setR{v4.medagent.itr_laya.mean.dsucc_lo}{\ensuremath{-}1.8}
\setR{v4.medagent.itr_laya.mean.dtok}{0.34}
\setR{v4.medagent.itr_laya.mean.dtokp}{\ensuremath{-}7.0}
\setR{v4.medagent.itr_laya.mean.dtokp_hi}{\ensuremath{-}1.2}
\setR{v4.medagent.itr_laya.mean.dtokp_lo}{\ensuremath{-}11.9}
\setR{v4.medagent.itr_laya.mean.dutokp}{\ensuremath{-}1.4}
\setR{v4.medagent.itr_laya.mean.dutokp_hi}{+5.3}
\setR{v4.medagent.itr_laya.mean.dutokp_lo}{\ensuremath{-}7.0}
\setR{v4.medagent.itr_laya.mean.dwtokp}{\ensuremath{-}3.7}
\setR{v4.medagent.itr_laya.mean.dwtokp_hi}{+2.1}
\setR{v4.medagent.itr_laya.mean.dwtokp_lo}{\ensuremath{-}8.7}
\setR{v4.medagent.itr_laya.mean.failed}{0}
\setR{v4.medagent.itr_laya.mean.gated}{1.86}
\setR{v4.medagent.itr_laya.mean.inval}{0.00}
\setR{v4.medagent.itr_laya.mean.invprop}{0.33}
\setR{v4.medagent.itr_laya.mean.menu}{0.00}
\setR{v4.medagent.itr_laya.mean.n}{200}
\setR{v4.medagent.itr_laya.mean.ni}{yes}
\setR{v4.medagent.itr_laya.mean.parsefail}{0.03}
\setR{v4.medagent.itr_laya.mean.pholm}{1.000}
\setR{v4.medagent.itr_laya.mean.pmcn}{1.000}
\setR{v4.medagent.itr_laya.mean.r1}{0.33}
\setR{v4.medagent.itr_laya.mean.r2}{0.00}
\setR{v4.medagent.itr_laya.mean.r3}{0.00}
\setR{v4.medagent.itr_laya.mean.r4}{0.00}
\setR{v4.medagent.itr_laya.mean.rcalls}{1.9}
\setR{v4.medagent.itr_laya.mean.read}{99}
\setR{v4.medagent.itr_laya.mean.readn}{0.00}
\setR{v4.medagent.itr_laya.mean.readobs}{1.85}
\setR{v4.medagent.itr_laya.mean.rerr}{0.00}
\setR{v4.medagent.itr_laya.mean.rfuzzy}{0.00}
\setR{v4.medagent.itr_laya.mean.rtok}{2.8}
\setR{v4.medagent.itr_laya.mean.score}{60.7}
\setR{v4.medagent.itr_laya.mean.sig}{}
\setR{v4.medagent.itr_laya.mean.steps}{2.4}
\setR{v4.medagent.itr_laya.mean.stok}{0.0}
\setR{v4.medagent.itr_laya.mean.succ}{60.7}
\setR{v4.medagent.itr_laya.mean.succ_hi}{67.2}
\setR{v4.medagent.itr_laya.mean.succ_lo}{54.2}
\setR{v4.medagent.itr_laya.mean.timeout}{0}
\setR{v4.medagent.itr_laya.mean.tok}{16.6}
\setR{v4.medagent.itr_laya.mean.utok}{14.8}
\setR{v4.medagent.itr_laya.mean.wall}{159.4}
\setR{v4.medagent.itr_laya.mean.wtok}{17.5}
\setR{v4.medagent.itr_laya.s0.calls}{3.4}
\setR{v4.medagent.itr_laya.s0.cards}{0.01}
\setR{v4.medagent.itr_laya.s0.ci}{7.0}
\setR{v4.medagent.itr_laya.s0.complete}{yes}
\setR{v4.medagent.itr_laya.s0.ctok}{1.7}
\setR{v4.medagent.itr_laya.s0.dcallsp}{\ensuremath{-}7.1}
\setR{v4.medagent.itr_laya.s0.dcallsp_hi}{\ensuremath{-}4.9}
\setR{v4.medagent.itr_laya.s0.dcallsp_lo}{\ensuremath{-}9.3}
\setR{v4.medagent.itr_laya.s0.ddtokp}{\ensuremath{-}6.9}
\setR{v4.medagent.itr_laya.s0.ddtokp_hi}{\ensuremath{-}1.8}
\setR{v4.medagent.itr_laya.s0.ddtokp_lo}{\ensuremath{-}11.7}
\setR{v4.medagent.itr_laya.s0.drops}{0.04}
\setR{v4.medagent.itr_laya.s0.dstepsp}{\ensuremath{-}10.0}
\setR{v4.medagent.itr_laya.s0.dstepsp_hi}{\ensuremath{-}7.1}
\setR{v4.medagent.itr_laya.s0.dstepsp_lo}{\ensuremath{-}12.9}
\setR{v4.medagent.itr_laya.s0.dsucc}{\ensuremath{-}2.5}
\setR{v4.medagent.itr_laya.s0.dsucc_hi}{+0.5}
\setR{v4.medagent.itr_laya.s0.dsucc_lo}{\ensuremath{-}6.0}
\setR{v4.medagent.itr_laya.s0.dtok}{0.34}
\setR{v4.medagent.itr_laya.s0.dtokp}{\ensuremath{-}5.7}
\setR{v4.medagent.itr_laya.s0.dtokp_hi}{+0.2}
\setR{v4.medagent.itr_laya.s0.dtokp_lo}{\ensuremath{-}11.2}
\setR{v4.medagent.itr_laya.s0.dutokp}{+0.7}
\setR{v4.medagent.itr_laya.s0.dutokp_hi}{+7.4}
\setR{v4.medagent.itr_laya.s0.dutokp_lo}{\ensuremath{-}5.3}
\setR{v4.medagent.itr_laya.s0.dwtokp}{\ensuremath{-}2.5}
\setR{v4.medagent.itr_laya.s0.dwtokp_hi}{+3.5}
\setR{v4.medagent.itr_laya.s0.dwtokp_lo}{\ensuremath{-}7.9}
\setR{v4.medagent.itr_laya.s0.failed}{0}
\setR{v4.medagent.itr_laya.s0.gated}{1.87}
\setR{v4.medagent.itr_laya.s0.inval}{0.01}
\setR{v4.medagent.itr_laya.s0.invprop}{0.34}
\setR{v4.medagent.itr_laya.s0.menu}{0.00}
\setR{v4.medagent.itr_laya.s0.n}{200}
\setR{v4.medagent.itr_laya.s0.ni}{no}
\setR{v4.medagent.itr_laya.s0.parsefail}{0.04}
\setR{v4.medagent.itr_laya.s0.pholm}{0.227}
\setR{v4.medagent.itr_laya.s0.pmcn}{0.227}
\setR{v4.medagent.itr_laya.s0.r1}{0.34}
\setR{v4.medagent.itr_laya.s0.r2}{0.00}
\setR{v4.medagent.itr_laya.s0.r3}{0.01}
\setR{v4.medagent.itr_laya.s0.r4}{0.00}
\setR{v4.medagent.itr_laya.s0.rcalls}{1.9}
\setR{v4.medagent.itr_laya.s0.read}{99}
\setR{v4.medagent.itr_laya.s0.readn}{0.00}
\setR{v4.medagent.itr_laya.s0.readobs}{1.85}
\setR{v4.medagent.itr_laya.s0.rerr}{0.00}
\setR{v4.medagent.itr_laya.s0.rfuzzy}{0.00}
\setR{v4.medagent.itr_laya.s0.rtok}{2.8}
\setR{v4.medagent.itr_laya.s0.score}{59.0}
\setR{v4.medagent.itr_laya.s0.sig}{}
\setR{v4.medagent.itr_laya.s0.steps}{2.4}
\setR{v4.medagent.itr_laya.s0.stok}{0.0}
\setR{v4.medagent.itr_laya.s0.succ}{59.0}
\setR{v4.medagent.itr_laya.s0.succ_hi}{66.0}
\setR{v4.medagent.itr_laya.s0.succ_lo}{52.0}
\setR{v4.medagent.itr_laya.s0.timeout}{1}
\setR{v4.medagent.itr_laya.s0.tok}{16.9}
\setR{v4.medagent.itr_laya.s0.utok}{15.2}
\setR{v4.medagent.itr_laya.s0.wall}{161.4}
\setR{v4.medagent.itr_laya.s0.wtok}{17.8}
\setR{v4.medagent.itr_laya.s1.calls}{3.4}
\setR{v4.medagent.itr_laya.s1.cards}{0.01}
\setR{v4.medagent.itr_laya.s1.ci}{6.8}
\setR{v4.medagent.itr_laya.s1.complete}{yes}
\setR{v4.medagent.itr_laya.s1.ctok}{1.8}
\setR{v4.medagent.itr_laya.s1.dcallsp}{\ensuremath{-}8.0}
\setR{v4.medagent.itr_laya.s1.dcallsp_hi}{\ensuremath{-}5.9}
\setR{v4.medagent.itr_laya.s1.dcallsp_lo}{\ensuremath{-}10.1}
\setR{v4.medagent.itr_laya.s1.ddtokp}{\ensuremath{-}7.4}
\setR{v4.medagent.itr_laya.s1.ddtokp_hi}{\ensuremath{-}2.7}
\setR{v4.medagent.itr_laya.s1.ddtokp_lo}{\ensuremath{-}12.0}
\setR{v4.medagent.itr_laya.s1.drops}{0.02}
\setR{v4.medagent.itr_laya.s1.dstepsp}{\ensuremath{-}11.1}
\setR{v4.medagent.itr_laya.s1.dstepsp_hi}{\ensuremath{-}8.4}
\setR{v4.medagent.itr_laya.s1.dstepsp_lo}{\ensuremath{-}13.8}
\setR{v4.medagent.itr_laya.s1.dsucc}{\ensuremath{-}1.0}
\setR{v4.medagent.itr_laya.s1.dsucc_hi}{+2.5}
\setR{v4.medagent.itr_laya.s1.dsucc_lo}{\ensuremath{-}4.5}
\setR{v4.medagent.itr_laya.s1.dtok}{0.34}
\setR{v4.medagent.itr_laya.s1.dtokp}{\ensuremath{-}8.7}
\setR{v4.medagent.itr_laya.s1.dtokp_hi}{\ensuremath{-}4.1}
\setR{v4.medagent.itr_laya.s1.dtokp_lo}{\ensuremath{-}13.5}
\setR{v4.medagent.itr_laya.s1.dutokp}{\ensuremath{-}3.6}
\setR{v4.medagent.itr_laya.s1.dutokp_hi}{+1.9}
\setR{v4.medagent.itr_laya.s1.dutokp_lo}{\ensuremath{-}9.1}
\setR{v4.medagent.itr_laya.s1.dwtokp}{\ensuremath{-}5.5}
\setR{v4.medagent.itr_laya.s1.dwtokp_hi}{\ensuremath{-}0.8}
\setR{v4.medagent.itr_laya.s1.dwtokp_lo}{\ensuremath{-}10.3}
\setR{v4.medagent.itr_laya.s1.failed}{0}
\setR{v4.medagent.itr_laya.s1.gated}{1.84}
\setR{v4.medagent.itr_laya.s1.inval}{0.00}
\setR{v4.medagent.itr_laya.s1.invprop}{0.32}
\setR{v4.medagent.itr_laya.s1.menu}{0.00}
\setR{v4.medagent.itr_laya.s1.n}{200}
\setR{v4.medagent.itr_laya.s1.ni}{no}
\setR{v4.medagent.itr_laya.s1.parsefail}{0.03}
\setR{v4.medagent.itr_laya.s1.pholm}{0.774}
\setR{v4.medagent.itr_laya.s1.pmcn}{0.774}
\setR{v4.medagent.itr_laya.s1.r1}{0.32}
\setR{v4.medagent.itr_laya.s1.r2}{0.00}
\setR{v4.medagent.itr_laya.s1.r3}{0.00}
\setR{v4.medagent.itr_laya.s1.r4}{0.00}
\setR{v4.medagent.itr_laya.s1.rcalls}{1.8}
\setR{v4.medagent.itr_laya.s1.read}{100}
\setR{v4.medagent.itr_laya.s1.readn}{0.00}
\setR{v4.medagent.itr_laya.s1.readobs}{1.84}
\setR{v4.medagent.itr_laya.s1.rerr}{0.00}
\setR{v4.medagent.itr_laya.s1.rfuzzy}{0.00}
\setR{v4.medagent.itr_laya.s1.rtok}{2.8}
\setR{v4.medagent.itr_laya.s1.score}{60.5}
\setR{v4.medagent.itr_laya.s1.sig}{}
\setR{v4.medagent.itr_laya.s1.steps}{2.4}
\setR{v4.medagent.itr_laya.s1.stok}{0.0}
\setR{v4.medagent.itr_laya.s1.succ}{60.5}
\setR{v4.medagent.itr_laya.s1.succ_hi}{67.5}
\setR{v4.medagent.itr_laya.s1.succ_lo}{54.0}
\setR{v4.medagent.itr_laya.s1.timeout}{0}
\setR{v4.medagent.itr_laya.s1.tok}{16.3}
\setR{v4.medagent.itr_laya.s1.utok}{14.5}
\setR{v4.medagent.itr_laya.s1.wall}{158.5}
\setR{v4.medagent.itr_laya.s1.wtok}{17.2}
\setR{v4.medagent.itr_laya.s2.calls}{3.4}
\setR{v4.medagent.itr_laya.s2.cards}{0.01}
\setR{v4.medagent.itr_laya.s2.ci}{6.8}
\setR{v4.medagent.itr_laya.s2.complete}{yes}
\setR{v4.medagent.itr_laya.s2.ctok}{1.8}
\setR{v4.medagent.itr_laya.s2.dcallsp}{\ensuremath{-}7.6}
\setR{v4.medagent.itr_laya.s2.dcallsp_hi}{\ensuremath{-}5.4}
\setR{v4.medagent.itr_laya.s2.dcallsp_lo}{\ensuremath{-}9.8}
\setR{v4.medagent.itr_laya.s2.ddtokp}{\ensuremath{-}6.3}
\setR{v4.medagent.itr_laya.s2.ddtokp_hi}{+1.0}
\setR{v4.medagent.itr_laya.s2.ddtokp_lo}{\ensuremath{-}12.4}
\setR{v4.medagent.itr_laya.s2.drops}{0.02}
\setR{v4.medagent.itr_laya.s2.dstepsp}{\ensuremath{-}10.6}
\setR{v4.medagent.itr_laya.s2.dstepsp_hi}{\ensuremath{-}7.8}
\setR{v4.medagent.itr_laya.s2.dstepsp_lo}{\ensuremath{-}13.5}
\setR{v4.medagent.itr_laya.s2.dsucc}{+1.0}
\setR{v4.medagent.itr_laya.s2.dsucc_hi}{+4.0}
\setR{v4.medagent.itr_laya.s2.dsucc_lo}{\ensuremath{-}2.0}
\setR{v4.medagent.itr_laya.s2.dtok}{0.34}
\setR{v4.medagent.itr_laya.s2.dtokp}{\ensuremath{-}6.9}
\setR{v4.medagent.itr_laya.s2.dtokp_hi}{+2.1}
\setR{v4.medagent.itr_laya.s2.dtokp_lo}{\ensuremath{-}14.7}
\setR{v4.medagent.itr_laya.s2.dutokp}{\ensuremath{-}1.8}
\setR{v4.medagent.itr_laya.s2.dutokp_hi}{+8.5}
\setR{v4.medagent.itr_laya.s2.dutokp_lo}{\ensuremath{-}10.8}
\setR{v4.medagent.itr_laya.s2.dwtokp}{\ensuremath{-}3.6}
\setR{v4.medagent.itr_laya.s2.dwtokp_hi}{+5.3}
\setR{v4.medagent.itr_laya.s2.dwtokp_lo}{\ensuremath{-}11.5}
\setR{v4.medagent.itr_laya.s2.failed}{0}
\setR{v4.medagent.itr_laya.s2.gated}{1.86}
\setR{v4.medagent.itr_laya.s2.inval}{0.01}
\setR{v4.medagent.itr_laya.s2.invprop}{0.34}
\setR{v4.medagent.itr_laya.s2.menu}{0.00}
\setR{v4.medagent.itr_laya.s2.n}{200}
\setR{v4.medagent.itr_laya.s2.ni}{yes}
\setR{v4.medagent.itr_laya.s2.parsefail}{0.04}
\setR{v4.medagent.itr_laya.s2.pholm}{0.754}
\setR{v4.medagent.itr_laya.s2.pmcn}{0.754}
\setR{v4.medagent.itr_laya.s2.r1}{0.33}
\setR{v4.medagent.itr_laya.s2.r2}{0.00}
\setR{v4.medagent.itr_laya.s2.r3}{0.01}
\setR{v4.medagent.itr_laya.s2.r4}{0.00}
\setR{v4.medagent.itr_laya.s2.rcalls}{1.9}
\setR{v4.medagent.itr_laya.s2.read}{99}
\setR{v4.medagent.itr_laya.s2.readn}{0.00}
\setR{v4.medagent.itr_laya.s2.readobs}{1.85}
\setR{v4.medagent.itr_laya.s2.rerr}{0.00}
\setR{v4.medagent.itr_laya.s2.rfuzzy}{0.00}
\setR{v4.medagent.itr_laya.s2.rtok}{2.8}
\setR{v4.medagent.itr_laya.s2.score}{62.5}
\setR{v4.medagent.itr_laya.s2.sig}{}
\setR{v4.medagent.itr_laya.s2.steps}{2.4}
\setR{v4.medagent.itr_laya.s2.stok}{0.0}
\setR{v4.medagent.itr_laya.s2.succ}{62.5}
\setR{v4.medagent.itr_laya.s2.succ_hi}{69.5}
\setR{v4.medagent.itr_laya.s2.succ_lo}{56.0}
\setR{v4.medagent.itr_laya.s2.timeout}{0}
\setR{v4.medagent.itr_laya.s2.tok}{16.6}
\setR{v4.medagent.itr_laya.s2.utok}{14.8}
\setR{v4.medagent.itr_laya.s2.wall}{158.4}
\setR{v4.medagent.itr_laya.s2.wtok}{17.6}
\setR{v4.medagent.itr_llama31.cat.n_task1}{20}
\setR{v4.medagent.itr_llama31.cat.n_task10}{20}
\setR{v4.medagent.itr_llama31.cat.n_task2}{20}
\setR{v4.medagent.itr_llama31.cat.n_task3}{20}
\setR{v4.medagent.itr_llama31.cat.n_task4}{20}
\setR{v4.medagent.itr_llama31.cat.n_task5}{20}
\setR{v4.medagent.itr_llama31.cat.n_task6}{20}
\setR{v4.medagent.itr_llama31.cat.n_task7}{20}
\setR{v4.medagent.itr_llama31.cat.n_task8}{20}
\setR{v4.medagent.itr_llama31.cat.n_task9}{20}
\setR{v4.medagent.itr_llama31.cat.succ_task1}{58.3}
\setR{v4.medagent.itr_llama31.cat.succ_task10}{1.7}
\setR{v4.medagent.itr_llama31.cat.succ_task2}{0.0}
\setR{v4.medagent.itr_llama31.cat.succ_task3}{0.0}
\setR{v4.medagent.itr_llama31.cat.succ_task4}{41.7}
\setR{v4.medagent.itr_llama31.cat.succ_task5}{35.0}
\setR{v4.medagent.itr_llama31.cat.succ_task6}{45.0}
\setR{v4.medagent.itr_llama31.cat.succ_task7}{0.0}
\setR{v4.medagent.itr_llama31.cat.succ_task8}{100.0}
\setR{v4.medagent.itr_llama31.cat.succ_task9}{30.0}
\setR{v4.medagent.itr_llama31.mean.calls}{5.3}
\setR{v4.medagent.itr_llama31.mean.cards}{2.20}
\setR{v4.medagent.itr_llama31.mean.ci}{5.8}
\setR{v4.medagent.itr_llama31.mean.complete}{yes}
\setR{v4.medagent.itr_llama31.mean.ctok}{12.3}
\setR{v4.medagent.itr_llama31.mean.dcallsp}{+13.0}
\setR{v4.medagent.itr_llama31.mean.dcallsp_hi}{+19.7}
\setR{v4.medagent.itr_llama31.mean.dcallsp_lo}{+6.4}
\setR{v4.medagent.itr_llama31.mean.ddtokp}{+20.0}
\setR{v4.medagent.itr_llama31.mean.ddtokp_hi}{+32.6}
\setR{v4.medagent.itr_llama31.mean.ddtokp_lo}{+8.3}
\setR{v4.medagent.itr_llama31.mean.drops}{0.14}
\setR{v4.medagent.itr_llama31.mean.dstepsp}{+4.0}
\setR{v4.medagent.itr_llama31.mean.dstepsp_hi}{+10.8}
\setR{v4.medagent.itr_llama31.mean.dstepsp_lo}{\ensuremath{-}2.6}
\setR{v4.medagent.itr_llama31.mean.dsucc}{+5.8}
\setR{v4.medagent.itr_llama31.mean.dsucc_hi}{+9.7}
\setR{v4.medagent.itr_llama31.mean.dsucc_lo}{+2.2}
\setR{v4.medagent.itr_llama31.mean.dtok}{0.44}
\setR{v4.medagent.itr_llama31.mean.dtokp}{\ensuremath{-}9.4}
\setR{v4.medagent.itr_llama31.mean.dtokp_hi}{+5.9}
\setR{v4.medagent.itr_llama31.mean.dtokp_lo}{\ensuremath{-}22.8}
\setR{v4.medagent.itr_llama31.mean.dutokp}{\ensuremath{-}21.4}
\setR{v4.medagent.itr_llama31.mean.dutokp_hi}{\ensuremath{-}5.7}
\setR{v4.medagent.itr_llama31.mean.dutokp_lo}{\ensuremath{-}35.1}
\setR{v4.medagent.itr_llama31.mean.dwtokp}{\ensuremath{-}1.8}
\setR{v4.medagent.itr_llama31.mean.dwtokp_hi}{+14.1}
\setR{v4.medagent.itr_llama31.mean.dwtokp_lo}{\ensuremath{-}15.8}
\setR{v4.medagent.itr_llama31.mean.failed}{0}
\setR{v4.medagent.itr_llama31.mean.gated}{3.25}
\setR{v4.medagent.itr_llama31.mean.inval}{0.16}
\setR{v4.medagent.itr_llama31.mean.invprop}{0.15}
\setR{v4.medagent.itr_llama31.mean.menu}{0.00}
\setR{v4.medagent.itr_llama31.mean.n}{200}
\setR{v4.medagent.itr_llama31.mean.ni}{yes}
\setR{v4.medagent.itr_llama31.mean.parsefail}{0.00}
\setR{v4.medagent.itr_llama31.mean.pholm}{0.006}
\setR{v4.medagent.itr_llama31.mean.pmcn}{0.006}
\setR{v4.medagent.itr_llama31.mean.r1}{0.00}
\setR{v4.medagent.itr_llama31.mean.r2}{0.00}
\setR{v4.medagent.itr_llama31.mean.r3}{0.10}
\setR{v4.medagent.itr_llama31.mean.r4}{0.05}
\setR{v4.medagent.itr_llama31.mean.rcalls}{3.3}
\setR{v4.medagent.itr_llama31.mean.read}{31}
\setR{v4.medagent.itr_llama31.mean.readn}{0.57}
\setR{v4.medagent.itr_llama31.mean.readobs}{1.00}
\setR{v4.medagent.itr_llama31.mean.rerr}{0.00}
\setR{v4.medagent.itr_llama31.mean.rfuzzy}{0.00}
\setR{v4.medagent.itr_llama31.mean.rtok}{9.4}
\setR{v4.medagent.itr_llama31.mean.score}{31.2}
\setR{v4.medagent.itr_llama31.mean.sig}{$^{+}$}
\setR{v4.medagent.itr_llama31.mean.steps}{3.8}
\setR{v4.medagent.itr_llama31.mean.stok}{0.0}
\setR{v4.medagent.itr_llama31.mean.succ}{31.2}
\setR{v4.medagent.itr_llama31.mean.succ_hi}{37.2}
\setR{v4.medagent.itr_llama31.mean.succ_lo}{25.5}
\setR{v4.medagent.itr_llama31.mean.timeout}{9}
\setR{v4.medagent.itr_llama31.mean.tok}{27.0}
\setR{v4.medagent.itr_llama31.mean.utok}{14.7}
\setR{v4.medagent.itr_llama31.mean.wall}{132.3}
\setR{v4.medagent.itr_llama31.mean.wtok}{29.7}
\setR{v4.medagent.itr_llama31.s0.calls}{5.2}
\setR{v4.medagent.itr_llama31.s0.cards}{2.08}
\setR{v4.medagent.itr_llama31.s0.ci}{6.2}
\setR{v4.medagent.itr_llama31.s0.complete}{yes}
\setR{v4.medagent.itr_llama31.s0.ctok}{5.8}
\setR{v4.medagent.itr_llama31.s0.dcallsp}{+12.4}
\setR{v4.medagent.itr_llama31.s0.dcallsp_hi}{+21.1}
\setR{v4.medagent.itr_llama31.s0.dcallsp_lo}{+4.0}
\setR{v4.medagent.itr_llama31.s0.ddtokp}{+23.4}
\setR{v4.medagent.itr_llama31.s0.ddtokp_hi}{+42.1}
\setR{v4.medagent.itr_llama31.s0.ddtokp_lo}{+7.3}
\setR{v4.medagent.itr_llama31.s0.drops}{0.04}
\setR{v4.medagent.itr_llama31.s0.dstepsp}{+3.7}
\setR{v4.medagent.itr_llama31.s0.dstepsp_hi}{+13.0}
\setR{v4.medagent.itr_llama31.s0.dstepsp_lo}{\ensuremath{-}4.9}
\setR{v4.medagent.itr_llama31.s0.dsucc}{+2.0}
\setR{v4.medagent.itr_llama31.s0.dsucc_hi}{+7.0}
\setR{v4.medagent.itr_llama31.s0.dsucc_lo}{\ensuremath{-}3.0}
\setR{v4.medagent.itr_llama31.s0.dtok}{0.43}
\setR{v4.medagent.itr_llama31.s0.dtokp}{\ensuremath{-}14.0}
\setR{v4.medagent.itr_llama31.s0.dtokp_hi}{+3.9}
\setR{v4.medagent.itr_llama31.s0.dtokp_lo}{\ensuremath{-}28.6}
\setR{v4.medagent.itr_llama31.s0.dutokp}{\ensuremath{-}21.3}
\setR{v4.medagent.itr_llama31.s0.dutokp_hi}{\ensuremath{-}4.1}
\setR{v4.medagent.itr_llama31.s0.dutokp_lo}{\ensuremath{-}35.5}
\setR{v4.medagent.itr_llama31.s0.dwtokp}{\ensuremath{-}6.3}
\setR{v4.medagent.itr_llama31.s0.dwtokp_hi}{+12.5}
\setR{v4.medagent.itr_llama31.s0.dwtokp_lo}{\ensuremath{-}21.8}
\setR{v4.medagent.itr_llama31.s0.failed}{0}
\setR{v4.medagent.itr_llama31.s0.gated}{3.12}
\setR{v4.medagent.itr_llama31.s0.inval}{0.17}
\setR{v4.medagent.itr_llama31.s0.invprop}{0.17}
\setR{v4.medagent.itr_llama31.s0.menu}{0.00}
\setR{v4.medagent.itr_llama31.s0.n}{200}
\setR{v4.medagent.itr_llama31.s0.ni}{no}
\setR{v4.medagent.itr_llama31.s0.parsefail}{0.00}
\setR{v4.medagent.itr_llama31.s0.pholm}{0.557}
\setR{v4.medagent.itr_llama31.s0.pmcn}{0.557}
\setR{v4.medagent.itr_llama31.s0.r1}{0.00}
\setR{v4.medagent.itr_llama31.s0.r2}{0.00}
\setR{v4.medagent.itr_llama31.s0.r3}{0.10}
\setR{v4.medagent.itr_llama31.s0.r4}{0.08}
\setR{v4.medagent.itr_llama31.s0.rcalls}{3.1}
\setR{v4.medagent.itr_llama31.s0.read}{32}
\setR{v4.medagent.itr_llama31.s0.readn}{0.56}
\setR{v4.medagent.itr_llama31.s0.readobs}{1.00}
\setR{v4.medagent.itr_llama31.s0.rerr}{0.00}
\setR{v4.medagent.itr_llama31.s0.rfuzzy}{0.00}
\setR{v4.medagent.itr_llama31.s0.rtok}{9.0}
\setR{v4.medagent.itr_llama31.s0.score}{30.0}
\setR{v4.medagent.itr_llama31.s0.sig}{}
\setR{v4.medagent.itr_llama31.s0.steps}{3.6}
\setR{v4.medagent.itr_llama31.s0.stok}{0.0}
\setR{v4.medagent.itr_llama31.s0.succ}{30.0}
\setR{v4.medagent.itr_llama31.s0.succ_hi}{36.5}
\setR{v4.medagent.itr_llama31.s0.succ_lo}{24.0}
\setR{v4.medagent.itr_llama31.s0.timeout}{7}
\setR{v4.medagent.itr_llama31.s0.tok}{24.7}
\setR{v4.medagent.itr_llama31.s0.utok}{19.0}
\setR{v4.medagent.itr_llama31.s0.wall}{290.1}
\setR{v4.medagent.itr_llama31.s0.wtok}{27.3}
\setR{v4.medagent.itr_llama31.s1.calls}{5.5}
\setR{v4.medagent.itr_llama31.s1.cards}{2.31}
\setR{v4.medagent.itr_llama31.s1.ci}{6.5}
\setR{v4.medagent.itr_llama31.s1.complete}{yes}
\setR{v4.medagent.itr_llama31.s1.ctok}{10.1}
\setR{v4.medagent.itr_llama31.s1.dcallsp}{+18.3}
\setR{v4.medagent.itr_llama31.s1.dcallsp_hi}{+28.5}
\setR{v4.medagent.itr_llama31.s1.dcallsp_lo}{+8.5}
\setR{v4.medagent.itr_llama31.s1.ddtokp}{+28.0}
\setR{v4.medagent.itr_llama31.s1.ddtokp_hi}{+45.5}
\setR{v4.medagent.itr_llama31.s1.ddtokp_lo}{+12.6}
\setR{v4.medagent.itr_llama31.s1.drops}{0.18}
\setR{v4.medagent.itr_llama31.s1.dstepsp}{+10.7}
\setR{v4.medagent.itr_llama31.s1.dstepsp_hi}{+20.9}
\setR{v4.medagent.itr_llama31.s1.dstepsp_lo}{+1.1}
\setR{v4.medagent.itr_llama31.s1.dsucc}{+4.0}
\setR{v4.medagent.itr_llama31.s1.dsucc_hi}{+9.0}
\setR{v4.medagent.itr_llama31.s1.dsucc_lo}{\ensuremath{-}0.5}
\setR{v4.medagent.itr_llama31.s1.dtok}{0.44}
\setR{v4.medagent.itr_llama31.s1.dtokp}{\ensuremath{-}2.0}
\setR{v4.medagent.itr_llama31.s1.dtokp_hi}{+21.6}
\setR{v4.medagent.itr_llama31.s1.dtokp_lo}{\ensuremath{-}21.2}
\setR{v4.medagent.itr_llama31.s1.dutokp}{\ensuremath{-}24.9}
\setR{v4.medagent.itr_llama31.s1.dutokp_hi}{\ensuremath{-}0.9}
\setR{v4.medagent.itr_llama31.s1.dutokp_lo}{\ensuremath{-}43.8}
\setR{v4.medagent.itr_llama31.s1.dwtokp}{+6.2}
\setR{v4.medagent.itr_llama31.s1.dwtokp_hi}{+30.9}
\setR{v4.medagent.itr_llama31.s1.dwtokp_lo}{\ensuremath{-}13.9}
\setR{v4.medagent.itr_llama31.s1.failed}{0}
\setR{v4.medagent.itr_llama31.s1.gated}{3.38}
\setR{v4.medagent.itr_llama31.s1.inval}{0.16}
\setR{v4.medagent.itr_llama31.s1.invprop}{0.12}
\setR{v4.medagent.itr_llama31.s1.menu}{0.00}
\setR{v4.medagent.itr_llama31.s1.n}{200}
\setR{v4.medagent.itr_llama31.s1.ni}{yes}
\setR{v4.medagent.itr_llama31.s1.parsefail}{0.00}
\setR{v4.medagent.itr_llama31.s1.pholm}{0.152}
\setR{v4.medagent.itr_llama31.s1.pmcn}{0.152}
\setR{v4.medagent.itr_llama31.s1.r1}{0.00}
\setR{v4.medagent.itr_llama31.s1.r2}{0.00}
\setR{v4.medagent.itr_llama31.s1.r3}{0.09}
\setR{v4.medagent.itr_llama31.s1.r4}{0.04}
\setR{v4.medagent.itr_llama31.s1.rcalls}{3.4}
\setR{v4.medagent.itr_llama31.s1.read}{30}
\setR{v4.medagent.itr_llama31.s1.readn}{0.58}
\setR{v4.medagent.itr_llama31.s1.readobs}{1.00}
\setR{v4.medagent.itr_llama31.s1.rerr}{0.00}
\setR{v4.medagent.itr_llama31.s1.rfuzzy}{0.00}
\setR{v4.medagent.itr_llama31.s1.rtok}{9.8}
\setR{v4.medagent.itr_llama31.s1.score}{32.0}
\setR{v4.medagent.itr_llama31.s1.sig}{}
\setR{v4.medagent.itr_llama31.s1.steps}{3.9}
\setR{v4.medagent.itr_llama31.s1.stok}{0.0}
\setR{v4.medagent.itr_llama31.s1.succ}{32.0}
\setR{v4.medagent.itr_llama31.s1.succ_hi}{38.5}
\setR{v4.medagent.itr_llama31.s1.succ_lo}{25.5}
\setR{v4.medagent.itr_llama31.s1.timeout}{10}
\setR{v4.medagent.itr_llama31.s1.tok}{28.2}
\setR{v4.medagent.itr_llama31.s1.utok}{18.1}
\setR{v4.medagent.itr_llama31.s1.wall}{84.7}
\setR{v4.medagent.itr_llama31.s1.wtok}{30.9}
\setR{v4.medagent.itr_llama31.s2.calls}{5.3}
\setR{v4.medagent.itr_llama31.s2.cards}{2.21}
\setR{v4.medagent.itr_llama31.s2.ci}{6.5}
\setR{v4.medagent.itr_llama31.s2.complete}{yes}
\setR{v4.medagent.itr_llama31.s2.ctok}{21.0}
\setR{v4.medagent.itr_llama31.s2.dcallsp}{+16.2}
\setR{v4.medagent.itr_llama31.s2.dcallsp_hi}{+26.0}
\setR{v4.medagent.itr_llama31.s2.dcallsp_lo}{+6.8}
\setR{v4.medagent.itr_llama31.s2.ddtokp}{+27.3}
\setR{v4.medagent.itr_llama31.s2.ddtokp_hi}{+44.8}
\setR{v4.medagent.itr_llama31.s2.ddtokp_lo}{+11.8}
\setR{v4.medagent.itr_llama31.s2.drops}{0.20}
\setR{v4.medagent.itr_llama31.s2.dstepsp}{+8.3}
\setR{v4.medagent.itr_llama31.s2.dstepsp_hi}{+18.3}
\setR{v4.medagent.itr_llama31.s2.dstepsp_lo}{\ensuremath{-}1.1}
\setR{v4.medagent.itr_llama31.s2.dsucc}{+3.5}
\setR{v4.medagent.itr_llama31.s2.dsucc_hi}{+8.5}
\setR{v4.medagent.itr_llama31.s2.dsucc_lo}{\ensuremath{-}1.5}
\setR{v4.medagent.itr_llama31.s2.dtok}{0.44}
\setR{v4.medagent.itr_llama31.s2.dtokp}{\ensuremath{-}2.2}
\setR{v4.medagent.itr_llama31.s2.dtokp_hi}{+20.7}
\setR{v4.medagent.itr_llama31.s2.dtokp_lo}{\ensuremath{-}21.0}
\setR{v4.medagent.itr_llama31.s2.dutokp}{\ensuremath{-}70.3}
\setR{v4.medagent.itr_llama31.s2.dutokp_hi}{\ensuremath{-}60.6}
\setR{v4.medagent.itr_llama31.s2.dutokp_lo}{\ensuremath{-}78.2}
\setR{v4.medagent.itr_llama31.s2.dwtokp}{+5.8}
\setR{v4.medagent.itr_llama31.s2.dwtokp_hi}{+29.9}
\setR{v4.medagent.itr_llama31.s2.dwtokp_lo}{\ensuremath{-}14.0}
\setR{v4.medagent.itr_llama31.s2.failed}{0}
\setR{v4.medagent.itr_llama31.s2.gated}{3.27}
\setR{v4.medagent.itr_llama31.s2.inval}{0.15}
\setR{v4.medagent.itr_llama31.s2.invprop}{0.15}
\setR{v4.medagent.itr_llama31.s2.menu}{0.00}
\setR{v4.medagent.itr_llama31.s2.n}{200}
\setR{v4.medagent.itr_llama31.s2.ni}{yes}
\setR{v4.medagent.itr_llama31.s2.parsefail}{0.00}
\setR{v4.medagent.itr_llama31.s2.pholm}{0.265}
\setR{v4.medagent.itr_llama31.s2.pmcn}{0.265}
\setR{v4.medagent.itr_llama31.s2.r1}{0.00}
\setR{v4.medagent.itr_llama31.s2.r2}{0.00}
\setR{v4.medagent.itr_llama31.s2.r3}{0.10}
\setR{v4.medagent.itr_llama31.s2.r4}{0.04}
\setR{v4.medagent.itr_llama31.s2.rcalls}{3.3}
\setR{v4.medagent.itr_llama31.s2.read}{31}
\setR{v4.medagent.itr_llama31.s2.readn}{0.57}
\setR{v4.medagent.itr_llama31.s2.readobs}{1.00}
\setR{v4.medagent.itr_llama31.s2.rerr}{0.00}
\setR{v4.medagent.itr_llama31.s2.rfuzzy}{0.00}
\setR{v4.medagent.itr_llama31.s2.rtok}{9.5}
\setR{v4.medagent.itr_llama31.s2.score}{31.5}
\setR{v4.medagent.itr_llama31.s2.sig}{}
\setR{v4.medagent.itr_llama31.s2.steps}{3.8}
\setR{v4.medagent.itr_llama31.s2.stok}{0.0}
\setR{v4.medagent.itr_llama31.s2.succ}{31.5}
\setR{v4.medagent.itr_llama31.s2.succ_hi}{38.0}
\setR{v4.medagent.itr_llama31.s2.succ_lo}{25.0}
\setR{v4.medagent.itr_llama31.s2.timeout}{9}
\setR{v4.medagent.itr_llama31.s2.tok}{28.1}
\setR{v4.medagent.itr_llama31.s2.utok}{7.2}
\setR{v4.medagent.itr_llama31.s2.wall}{22.0}
\setR{v4.medagent.itr_llama31.s2.wtok}{30.8}
\setR{v4.medagent.itr_phi4mini.cat.n_task1}{20}
\setR{v4.medagent.itr_phi4mini.cat.n_task10}{20}
\setR{v4.medagent.itr_phi4mini.cat.n_task2}{20}
\setR{v4.medagent.itr_phi4mini.cat.n_task3}{20}
\setR{v4.medagent.itr_phi4mini.cat.n_task4}{20}
\setR{v4.medagent.itr_phi4mini.cat.n_task5}{20}
\setR{v4.medagent.itr_phi4mini.cat.n_task6}{20}
\setR{v4.medagent.itr_phi4mini.cat.n_task7}{20}
\setR{v4.medagent.itr_phi4mini.cat.n_task8}{20}
\setR{v4.medagent.itr_phi4mini.cat.n_task9}{20}
\setR{v4.medagent.itr_phi4mini.cat.succ_task1}{45.0}
\setR{v4.medagent.itr_phi4mini.cat.succ_task10}{30.0}
\setR{v4.medagent.itr_phi4mini.cat.succ_task2}{20.0}
\setR{v4.medagent.itr_phi4mini.cat.succ_task3}{0.0}
\setR{v4.medagent.itr_phi4mini.cat.succ_task4}{31.7}
\setR{v4.medagent.itr_phi4mini.cat.succ_task5}{76.7}
\setR{v4.medagent.itr_phi4mini.cat.succ_task6}{11.7}
\setR{v4.medagent.itr_phi4mini.cat.succ_task7}{0.0}
\setR{v4.medagent.itr_phi4mini.cat.succ_task8}{0.0}
\setR{v4.medagent.itr_phi4mini.cat.succ_task9}{16.7}
\setR{v4.medagent.itr_phi4mini.mean.calls}{5.0}
\setR{v4.medagent.itr_phi4mini.mean.cards}{1.18}
\setR{v4.medagent.itr_phi4mini.mean.ci}{4.8}
\setR{v4.medagent.itr_phi4mini.mean.complete}{yes}
\setR{v4.medagent.itr_phi4mini.mean.ctok}{15.2}
\setR{v4.medagent.itr_phi4mini.mean.dcallsp}{+4.3}
\setR{v4.medagent.itr_phi4mini.mean.dcallsp_hi}{+9.0}
\setR{v4.medagent.itr_phi4mini.mean.dcallsp_lo}{\ensuremath{-}0.1}
\setR{v4.medagent.itr_phi4mini.mean.ddtokp}{\ensuremath{-}6.8}
\setR{v4.medagent.itr_phi4mini.mean.ddtokp_hi}{+2.7}
\setR{v4.medagent.itr_phi4mini.mean.ddtokp_lo}{\ensuremath{-}15.4}
\setR{v4.medagent.itr_phi4mini.mean.drops}{0.00}
\setR{v4.medagent.itr_phi4mini.mean.dstepsp}{+5.5}
\setR{v4.medagent.itr_phi4mini.mean.dstepsp_hi}{+11.4}
\setR{v4.medagent.itr_phi4mini.mean.dstepsp_lo}{\ensuremath{-}0.0}
\setR{v4.medagent.itr_phi4mini.mean.dsucc}{+3.2}
\setR{v4.medagent.itr_phi4mini.mean.dsucc_hi}{+6.5}
\setR{v4.medagent.itr_phi4mini.mean.dsucc_lo}{\ensuremath{-}0.2}
\setR{v4.medagent.itr_phi4mini.mean.dtok}{0.48}
\setR{v4.medagent.itr_phi4mini.mean.dtokp}{\ensuremath{-}12.9}
\setR{v4.medagent.itr_phi4mini.mean.dtokp_hi}{\ensuremath{-}6.2}
\setR{v4.medagent.itr_phi4mini.mean.dtokp_lo}{\ensuremath{-}19.1}
\setR{v4.medagent.itr_phi4mini.mean.dutokp}{\ensuremath{-}41.5}
\setR{v4.medagent.itr_phi4mini.mean.dutokp_hi}{\ensuremath{-}33.0}
\setR{v4.medagent.itr_phi4mini.mean.dutokp_lo}{\ensuremath{-}48.8}
\setR{v4.medagent.itr_phi4mini.mean.dwtokp}{+3.1}
\setR{v4.medagent.itr_phi4mini.mean.dwtokp_hi}{+10.7}
\setR{v4.medagent.itr_phi4mini.mean.dwtokp_lo}{\ensuremath{-}3.9}
\setR{v4.medagent.itr_phi4mini.mean.failed}{0}
\setR{v4.medagent.itr_phi4mini.mean.gated}{2.21}
\setR{v4.medagent.itr_phi4mini.mean.inval}{1.14}
\setR{v4.medagent.itr_phi4mini.mean.invprop}{1.14}
\setR{v4.medagent.itr_phi4mini.mean.menu}{0.00}
\setR{v4.medagent.itr_phi4mini.mean.n}{200}
\setR{v4.medagent.itr_phi4mini.mean.ni}{yes}
\setR{v4.medagent.itr_phi4mini.mean.parsefail}{0.00}
\setR{v4.medagent.itr_phi4mini.mean.pholm}{1.000}
\setR{v4.medagent.itr_phi4mini.mean.pmcn}{1.000}
\setR{v4.medagent.itr_phi4mini.mean.r1}{0.00}
\setR{v4.medagent.itr_phi4mini.mean.r2}{0.00}
\setR{v4.medagent.itr_phi4mini.mean.r3}{0.32}
\setR{v4.medagent.itr_phi4mini.mean.r4}{0.82}
\setR{v4.medagent.itr_phi4mini.mean.rcalls}{2.2}
\setR{v4.medagent.itr_phi4mini.mean.read}{46}
\setR{v4.medagent.itr_phi4mini.mean.readn}{0.00}
\setR{v4.medagent.itr_phi4mini.mean.readobs}{1.01}
\setR{v4.medagent.itr_phi4mini.mean.rerr}{0.00}
\setR{v4.medagent.itr_phi4mini.mean.rfuzzy}{0.00}
\setR{v4.medagent.itr_phi4mini.mean.rtok}{7.5}
\setR{v4.medagent.itr_phi4mini.mean.score}{23.2}
\setR{v4.medagent.itr_phi4mini.mean.sig}{}
\setR{v4.medagent.itr_phi4mini.mean.steps}{4.0}
\setR{v4.medagent.itr_phi4mini.mean.stok}{0.0}
\setR{v4.medagent.itr_phi4mini.mean.succ}{23.2}
\setR{v4.medagent.itr_phi4mini.mean.succ_hi}{28.2}
\setR{v4.medagent.itr_phi4mini.mean.succ_lo}{18.5}
\setR{v4.medagent.itr_phi4mini.mean.timeout}{18}
\setR{v4.medagent.itr_phi4mini.mean.tok}{19.7}
\setR{v4.medagent.itr_phi4mini.mean.utok}{4.5}
\setR{v4.medagent.itr_phi4mini.mean.wall}{61.3}
\setR{v4.medagent.itr_phi4mini.mean.wtok}{23.8}
\setR{v4.medagent.itr_phi4mini.s0.calls}{5.0}
\setR{v4.medagent.itr_phi4mini.s0.cards}{1.21}
\setR{v4.medagent.itr_phi4mini.s0.ci}{5.8}
\setR{v4.medagent.itr_phi4mini.s0.complete}{yes}
\setR{v4.medagent.itr_phi4mini.s0.ctok}{10.0}
\setR{v4.medagent.itr_phi4mini.s0.dcallsp}{+2.4}
\setR{v4.medagent.itr_phi4mini.s0.dcallsp_hi}{+8.8}
\setR{v4.medagent.itr_phi4mini.s0.dcallsp_lo}{\ensuremath{-}3.6}
\setR{v4.medagent.itr_phi4mini.s0.ddtokp}{\ensuremath{-}8.1}
\setR{v4.medagent.itr_phi4mini.s0.ddtokp_hi}{+6.4}
\setR{v4.medagent.itr_phi4mini.s0.ddtokp_lo}{\ensuremath{-}20.9}
\setR{v4.medagent.itr_phi4mini.s0.drops}{0.00}
\setR{v4.medagent.itr_phi4mini.s0.dstepsp}{+3.1}
\setR{v4.medagent.itr_phi4mini.s0.dstepsp_hi}{+11.3}
\setR{v4.medagent.itr_phi4mini.s0.dstepsp_lo}{\ensuremath{-}4.3}
\setR{v4.medagent.itr_phi4mini.s0.dsucc}{+3.0}
\setR{v4.medagent.itr_phi4mini.s0.dsucc_hi}{+9.0}
\setR{v4.medagent.itr_phi4mini.s0.dsucc_lo}{\ensuremath{-}3.0}
\setR{v4.medagent.itr_phi4mini.s0.dtok}{0.46}
\setR{v4.medagent.itr_phi4mini.s0.dtokp}{\ensuremath{-}14.5}
\setR{v4.medagent.itr_phi4mini.s0.dtokp_hi}{\ensuremath{-}4.6}
\setR{v4.medagent.itr_phi4mini.s0.dtokp_lo}{\ensuremath{-}23.5}
\setR{v4.medagent.itr_phi4mini.s0.dutokp}{\ensuremath{-}34.1}
\setR{v4.medagent.itr_phi4mini.s0.dutokp_hi}{\ensuremath{-}20.0}
\setR{v4.medagent.itr_phi4mini.s0.dutokp_lo}{\ensuremath{-}45.7}
\setR{v4.medagent.itr_phi4mini.s0.dwtokp}{+2.0}
\setR{v4.medagent.itr_phi4mini.s0.dwtokp_hi}{+13.4}
\setR{v4.medagent.itr_phi4mini.s0.dwtokp_lo}{\ensuremath{-}8.2}
\setR{v4.medagent.itr_phi4mini.s0.failed}{0}
\setR{v4.medagent.itr_phi4mini.s0.gated}{2.23}
\setR{v4.medagent.itr_phi4mini.s0.inval}{1.01}
\setR{v4.medagent.itr_phi4mini.s0.invprop}{1.01}
\setR{v4.medagent.itr_phi4mini.s0.menu}{0.00}
\setR{v4.medagent.itr_phi4mini.s0.n}{200}
\setR{v4.medagent.itr_phi4mini.s0.ni}{no}
\setR{v4.medagent.itr_phi4mini.s0.parsefail}{0.00}
\setR{v4.medagent.itr_phi4mini.s0.pholm}{0.418}
\setR{v4.medagent.itr_phi4mini.s0.pmcn}{0.418}
\setR{v4.medagent.itr_phi4mini.s0.r1}{0.00}
\setR{v4.medagent.itr_phi4mini.s0.r2}{0.00}
\setR{v4.medagent.itr_phi4mini.s0.r3}{0.29}
\setR{v4.medagent.itr_phi4mini.s0.r4}{0.71}
\setR{v4.medagent.itr_phi4mini.s0.rcalls}{2.2}
\setR{v4.medagent.itr_phi4mini.s0.read}{45}
\setR{v4.medagent.itr_phi4mini.s0.readn}{0.00}
\setR{v4.medagent.itr_phi4mini.s0.readobs}{1.00}
\setR{v4.medagent.itr_phi4mini.s0.rerr}{0.00}
\setR{v4.medagent.itr_phi4mini.s0.rfuzzy}{0.00}
\setR{v4.medagent.itr_phi4mini.s0.rtok}{7.7}
\setR{v4.medagent.itr_phi4mini.s0.score}{23.5}
\setR{v4.medagent.itr_phi4mini.s0.sig}{}
\setR{v4.medagent.itr_phi4mini.s0.steps}{4.0}
\setR{v4.medagent.itr_phi4mini.s0.stok}{0.0}
\setR{v4.medagent.itr_phi4mini.s0.succ}{23.5}
\setR{v4.medagent.itr_phi4mini.s0.succ_hi}{29.5}
\setR{v4.medagent.itr_phi4mini.s0.succ_lo}{18.0}
\setR{v4.medagent.itr_phi4mini.s0.timeout}{18}
\setR{v4.medagent.itr_phi4mini.s0.tok}{19.4}
\setR{v4.medagent.itr_phi4mini.s0.utok}{9.4}
\setR{v4.medagent.itr_phi4mini.s0.wall}{143.3}
\setR{v4.medagent.itr_phi4mini.s0.wtok}{23.6}
\setR{v4.medagent.itr_phi4mini.s1.calls}{5.0}
\setR{v4.medagent.itr_phi4mini.s1.cards}{1.19}
\setR{v4.medagent.itr_phi4mini.s1.ci}{6.0}
\setR{v4.medagent.itr_phi4mini.s1.complete}{yes}
\setR{v4.medagent.itr_phi4mini.s1.ctok}{16.8}
\setR{v4.medagent.itr_phi4mini.s1.dcallsp}{+3.2}
\setR{v4.medagent.itr_phi4mini.s1.dcallsp_hi}{+10.4}
\setR{v4.medagent.itr_phi4mini.s1.dcallsp_lo}{\ensuremath{-}3.6}
\setR{v4.medagent.itr_phi4mini.s1.ddtokp}{\ensuremath{-}4.7}
\setR{v4.medagent.itr_phi4mini.s1.ddtokp_hi}{+11.9}
\setR{v4.medagent.itr_phi4mini.s1.ddtokp_lo}{\ensuremath{-}18.8}
\setR{v4.medagent.itr_phi4mini.s1.drops}{0.00}
\setR{v4.medagent.itr_phi4mini.s1.dstepsp}{+4.1}
\setR{v4.medagent.itr_phi4mini.s1.dstepsp_hi}{+13.4}
\setR{v4.medagent.itr_phi4mini.s1.dstepsp_lo}{\ensuremath{-}4.3}
\setR{v4.medagent.itr_phi4mini.s1.dsucc}{+4.5}
\setR{v4.medagent.itr_phi4mini.s1.dsucc_hi}{+10.0}
\setR{v4.medagent.itr_phi4mini.s1.dsucc_lo}{\ensuremath{-}1.0}
\setR{v4.medagent.itr_phi4mini.s1.dtok}{0.48}
\setR{v4.medagent.itr_phi4mini.s1.dtokp}{\ensuremath{-}13.5}
\setR{v4.medagent.itr_phi4mini.s1.dtokp_hi}{\ensuremath{-}2.7}
\setR{v4.medagent.itr_phi4mini.s1.dtokp_lo}{\ensuremath{-}23.1}
\setR{v4.medagent.itr_phi4mini.s1.dutokp}{\ensuremath{-}80.6}
\setR{v4.medagent.itr_phi4mini.s1.dutokp_hi}{\ensuremath{-}77.2}
\setR{v4.medagent.itr_phi4mini.s1.dutokp_lo}{\ensuremath{-}83.5}
\setR{v4.medagent.itr_phi4mini.s1.dwtokp}{+1.6}
\setR{v4.medagent.itr_phi4mini.s1.dwtokp_hi}{+13.7}
\setR{v4.medagent.itr_phi4mini.s1.dwtokp_lo}{\ensuremath{-}9.3}
\setR{v4.medagent.itr_phi4mini.s1.failed}{0}
\setR{v4.medagent.itr_phi4mini.s1.gated}{2.21}
\setR{v4.medagent.itr_phi4mini.s1.inval}{1.06}
\setR{v4.medagent.itr_phi4mini.s1.invprop}{1.06}
\setR{v4.medagent.itr_phi4mini.s1.menu}{0.00}
\setR{v4.medagent.itr_phi4mini.s1.n}{200}
\setR{v4.medagent.itr_phi4mini.s1.ni}{yes}
\setR{v4.medagent.itr_phi4mini.s1.parsefail}{0.00}
\setR{v4.medagent.itr_phi4mini.s1.pholm}{0.163}
\setR{v4.medagent.itr_phi4mini.s1.pmcn}{0.163}
\setR{v4.medagent.itr_phi4mini.s1.r1}{0.00}
\setR{v4.medagent.itr_phi4mini.s1.r2}{0.00}
\setR{v4.medagent.itr_phi4mini.s1.r3}{0.32}
\setR{v4.medagent.itr_phi4mini.s1.r4}{0.74}
\setR{v4.medagent.itr_phi4mini.s1.rcalls}{2.2}
\setR{v4.medagent.itr_phi4mini.s1.read}{45}
\setR{v4.medagent.itr_phi4mini.s1.readn}{0.00}
\setR{v4.medagent.itr_phi4mini.s1.readobs}{1.00}
\setR{v4.medagent.itr_phi4mini.s1.rerr}{0.00}
\setR{v4.medagent.itr_phi4mini.s1.rfuzzy}{0.00}
\setR{v4.medagent.itr_phi4mini.s1.rtok}{7.0}
\setR{v4.medagent.itr_phi4mini.s1.score}{25.0}
\setR{v4.medagent.itr_phi4mini.s1.sig}{}
\setR{v4.medagent.itr_phi4mini.s1.steps}{4.0}
\setR{v4.medagent.itr_phi4mini.s1.stok}{0.0}
\setR{v4.medagent.itr_phi4mini.s1.succ}{25.0}
\setR{v4.medagent.itr_phi4mini.s1.succ_hi}{31.0}
\setR{v4.medagent.itr_phi4mini.s1.succ_lo}{19.0}
\setR{v4.medagent.itr_phi4mini.s1.timeout}{18}
\setR{v4.medagent.itr_phi4mini.s1.tok}{19.6}
\setR{v4.medagent.itr_phi4mini.s1.utok}{2.8}
\setR{v4.medagent.itr_phi4mini.s1.wall}{20.0}
\setR{v4.medagent.itr_phi4mini.s1.wtok}{23.5}
\setR{v4.medagent.itr_phi4mini.s2.calls}{5.1}
\setR{v4.medagent.itr_phi4mini.s2.cards}{1.15}
\setR{v4.medagent.itr_phi4mini.s2.ci}{5.5}
\setR{v4.medagent.itr_phi4mini.s2.complete}{yes}
\setR{v4.medagent.itr_phi4mini.s2.ctok}{18.9}
\setR{v4.medagent.itr_phi4mini.s2.dcallsp}{+5.2}
\setR{v4.medagent.itr_phi4mini.s2.dcallsp_hi}{+13.1}
\setR{v4.medagent.itr_phi4mini.s2.dcallsp_lo}{\ensuremath{-}1.9}
\setR{v4.medagent.itr_phi4mini.s2.ddtokp}{\ensuremath{-}2.0}
\setR{v4.medagent.itr_phi4mini.s2.ddtokp_hi}{+15.1}
\setR{v4.medagent.itr_phi4mini.s2.ddtokp_lo}{\ensuremath{-}16.4}
\setR{v4.medagent.itr_phi4mini.s2.drops}{0.00}
\setR{v4.medagent.itr_phi4mini.s2.dstepsp}{+6.7}
\setR{v4.medagent.itr_phi4mini.s2.dstepsp_hi}{+16.9}
\setR{v4.medagent.itr_phi4mini.s2.dstepsp_lo}{\ensuremath{-}2.2}
\setR{v4.medagent.itr_phi4mini.s2.dsucc}{+0.5}
\setR{v4.medagent.itr_phi4mini.s2.dsucc_hi}{+6.0}
\setR{v4.medagent.itr_phi4mini.s2.dsucc_lo}{\ensuremath{-}5.0}
\setR{v4.medagent.itr_phi4mini.s2.dtok}{0.49}
\setR{v4.medagent.itr_phi4mini.s2.dtokp}{\ensuremath{-}11.2}
\setR{v4.medagent.itr_phi4mini.s2.dtokp_hi}{\ensuremath{-}0.0}
\setR{v4.medagent.itr_phi4mini.s2.dtokp_lo}{\ensuremath{-}21.1}
\setR{v4.medagent.itr_phi4mini.s2.dutokp}{\ensuremath{-}91.3}
\setR{v4.medagent.itr_phi4mini.s2.dutokp_hi}{\ensuremath{-}89.4}
\setR{v4.medagent.itr_phi4mini.s2.dutokp_lo}{\ensuremath{-}92.9}
\setR{v4.medagent.itr_phi4mini.s2.dwtokp}{+5.2}
\setR{v4.medagent.itr_phi4mini.s2.dwtokp_hi}{+18.1}
\setR{v4.medagent.itr_phi4mini.s2.dwtokp_lo}{\ensuremath{-}6.0}
\setR{v4.medagent.itr_phi4mini.s2.failed}{0}
\setR{v4.medagent.itr_phi4mini.s2.gated}{2.19}
\setR{v4.medagent.itr_phi4mini.s2.inval}{1.35}
\setR{v4.medagent.itr_phi4mini.s2.invprop}{1.35}
\setR{v4.medagent.itr_phi4mini.s2.menu}{0.00}
\setR{v4.medagent.itr_phi4mini.s2.n}{200}
\setR{v4.medagent.itr_phi4mini.s2.ni}{no}
\setR{v4.medagent.itr_phi4mini.s2.parsefail}{0.00}
\setR{v4.medagent.itr_phi4mini.s2.pholm}{1.000}
\setR{v4.medagent.itr_phi4mini.s2.pmcn}{1.000}
\setR{v4.medagent.itr_phi4mini.s2.r1}{0.00}
\setR{v4.medagent.itr_phi4mini.s2.r2}{0.00}
\setR{v4.medagent.itr_phi4mini.s2.r3}{0.35}
\setR{v4.medagent.itr_phi4mini.s2.r4}{0.99}
\setR{v4.medagent.itr_phi4mini.s2.rcalls}{2.2}
\setR{v4.medagent.itr_phi4mini.s2.read}{47}
\setR{v4.medagent.itr_phi4mini.s2.readn}{0.00}
\setR{v4.medagent.itr_phi4mini.s2.readobs}{1.04}
\setR{v4.medagent.itr_phi4mini.s2.rerr}{0.00}
\setR{v4.medagent.itr_phi4mini.s2.rfuzzy}{0.00}
\setR{v4.medagent.itr_phi4mini.s2.rtok}{7.7}
\setR{v4.medagent.itr_phi4mini.s2.score}{21.0}
\setR{v4.medagent.itr_phi4mini.s2.sig}{}
\setR{v4.medagent.itr_phi4mini.s2.steps}{4.1}
\setR{v4.medagent.itr_phi4mini.s2.stok}{0.0}
\setR{v4.medagent.itr_phi4mini.s2.succ}{21.0}
\setR{v4.medagent.itr_phi4mini.s2.succ_hi}{26.5}
\setR{v4.medagent.itr_phi4mini.s2.succ_lo}{15.5}
\setR{v4.medagent.itr_phi4mini.s2.timeout}{20}
\setR{v4.medagent.itr_phi4mini.s2.tok}{20.1}
\setR{v4.medagent.itr_phi4mini.s2.utok}{1.2}
\setR{v4.medagent.itr_phi4mini.s2.wall}{20.7}
\setR{v4.medagent.itr_phi4mini.s2.wtok}{24.4}
\setR{v4.medagent.itr_self.cat.n_task1}{20}
\setR{v4.medagent.itr_self.cat.n_task10}{20}
\setR{v4.medagent.itr_self.cat.n_task2}{20}
\setR{v4.medagent.itr_self.cat.n_task3}{20}
\setR{v4.medagent.itr_self.cat.n_task4}{20}
\setR{v4.medagent.itr_self.cat.n_task5}{20}
\setR{v4.medagent.itr_self.cat.n_task6}{20}
\setR{v4.medagent.itr_self.cat.n_task7}{20}
\setR{v4.medagent.itr_self.cat.n_task8}{20}
\setR{v4.medagent.itr_self.cat.n_task9}{20}
\setR{v4.medagent.itr_self.cat.succ_task1}{100.0}
\setR{v4.medagent.itr_self.cat.succ_task10}{0.0}
\setR{v4.medagent.itr_self.cat.succ_task2}{100.0}
\setR{v4.medagent.itr_self.cat.succ_task3}{100.0}
\setR{v4.medagent.itr_self.cat.succ_task4}{76.7}
\setR{v4.medagent.itr_self.cat.succ_task5}{80.0}
\setR{v4.medagent.itr_self.cat.succ_task6}{53.3}
\setR{v4.medagent.itr_self.cat.succ_task7}{0.0}
\setR{v4.medagent.itr_self.cat.succ_task8}{0.0}
\setR{v4.medagent.itr_self.cat.succ_task9}{68.3}
\setR{v4.medagent.itr_self.dev.a2}{0}
\setR{v4.medagent.itr_self.dev.auc}{0.28}
\setR{v4.medagent.itr_self.dev.auc_hi}{0.47}
\setR{v4.medagent.itr_self.dev.auc_lo}{0.09}
\setR{v4.medagent.itr_self.mean.calls}{5.3}
\setR{v4.medagent.itr_self.mean.cards}{0.75}
\setR{v4.medagent.itr_self.mean.ci}{6.7}
\setR{v4.medagent.itr_self.mean.complete}{yes}
\setR{v4.medagent.itr_self.mean.ctok}{3.1}
\setR{v4.medagent.itr_self.mean.dcallsp}{+43.6}
\setR{v4.medagent.itr_self.mean.dcallsp_hi}{+47.8}
\setR{v4.medagent.itr_self.mean.dcallsp_lo}{+39.8}
\setR{v4.medagent.itr_self.mean.ddtokp}{\ensuremath{-}12.3}
\setR{v4.medagent.itr_self.mean.ddtokp_hi}{\ensuremath{-}6.3}
\setR{v4.medagent.itr_self.mean.ddtokp_lo}{\ensuremath{-}17.9}
\setR{v4.medagent.itr_self.mean.drops}{0.00}
\setR{v4.medagent.itr_self.mean.dstepsp}{\ensuremath{-}9.4}
\setR{v4.medagent.itr_self.mean.dstepsp_hi}{\ensuremath{-}6.0}
\setR{v4.medagent.itr_self.mean.dstepsp_lo}{\ensuremath{-}12.6}
\setR{v4.medagent.itr_self.mean.dsucc}{\ensuremath{-}2.7}
\setR{v4.medagent.itr_self.mean.dsucc_hi}{+0.3}
\setR{v4.medagent.itr_self.mean.dsucc_lo}{\ensuremath{-}5.8}
\setR{v4.medagent.itr_self.mean.dtok}{0.32}
\setR{v4.medagent.itr_self.mean.dtokp}{+9.9}
\setR{v4.medagent.itr_self.mean.dtokp_hi}{+18.5}
\setR{v4.medagent.itr_self.mean.dtokp_lo}{+1.6}
\setR{v4.medagent.itr_self.mean.dutokp}{+10.0}
\setR{v4.medagent.itr_self.mean.dutokp_hi}{+19.3}
\setR{v4.medagent.itr_self.mean.dutokp_lo}{+0.8}
\setR{v4.medagent.itr_self.mean.dwtokp}{+9.5}
\setR{v4.medagent.itr_self.mean.dwtokp_hi}{+17.9}
\setR{v4.medagent.itr_self.mean.dwtokp_lo}{+1.3}
\setR{v4.medagent.itr_self.mean.failed}{0}
\setR{v4.medagent.itr_self.mean.gated}{1.86}
\setR{v4.medagent.itr_self.mean.inval}{0.00}
\setR{v4.medagent.itr_self.mean.invprop}{0.33}
\setR{v4.medagent.itr_self.mean.menu}{0.00}
\setR{v4.medagent.itr_self.mean.n}{200}
\setR{v4.medagent.itr_self.mean.ni}{no}
\setR{v4.medagent.itr_self.mean.parsefail}{0.01}
\setR{v4.medagent.itr_self.mean.pholm}{0.247}
\setR{v4.medagent.itr_self.mean.pmcn}{0.022}
\setR{v4.medagent.itr_self.mean.r1}{0.33}
\setR{v4.medagent.itr_self.mean.r2}{0.00}
\setR{v4.medagent.itr_self.mean.r3}{0.00}
\setR{v4.medagent.itr_self.mean.r4}{0.00}
\setR{v4.medagent.itr_self.mean.rcalls}{1.9}
\setR{v4.medagent.itr_self.mean.read}{59}
\setR{v4.medagent.itr_self.mean.readn}{0.00}
\setR{v4.medagent.itr_self.mean.readobs}{1.10}
\setR{v4.medagent.itr_self.mean.rerr}{0.00}
\setR{v4.medagent.itr_self.mean.rfuzzy}{0.00}
\setR{v4.medagent.itr_self.mean.rtok}{0.0}
\setR{v4.medagent.itr_self.mean.score}{57.8}
\setR{v4.medagent.itr_self.mean.sig}{}
\setR{v4.medagent.itr_self.mean.steps}{2.4}
\setR{v4.medagent.itr_self.mean.stok}{0.0}
\setR{v4.medagent.itr_self.mean.succ}{57.8}
\setR{v4.medagent.itr_self.mean.succ_hi}{64.5}
\setR{v4.medagent.itr_self.mean.succ_lo}{51.2}
\setR{v4.medagent.itr_self.mean.timeout}{0}
\setR{v4.medagent.itr_self.mean.tok}{19.6}
\setR{v4.medagent.itr_self.mean.utok}{16.6}
\setR{v4.medagent.itr_self.mean.wall}{67.1}
\setR{v4.medagent.itr_self.mean.wtok}{19.9}
\setR{v4.medagent.itr_self.s0.calls}{5.2}
\setR{v4.medagent.itr_self.s0.cards}{0.73}
\setR{v4.medagent.itr_self.s0.ci}{7.0}
\setR{v4.medagent.itr_self.s0.complete}{yes}
\setR{v4.medagent.itr_self.s0.ctok}{2.9}
\setR{v4.medagent.itr_self.s0.dcallsp}{+41.7}
\setR{v4.medagent.itr_self.s0.dcallsp_hi}{+45.7}
\setR{v4.medagent.itr_self.s0.dcallsp_lo}{+37.8}
\setR{v4.medagent.itr_self.s0.ddtokp}{\ensuremath{-}14.8}
\setR{v4.medagent.itr_self.s0.ddtokp_hi}{\ensuremath{-}8.2}
\setR{v4.medagent.itr_self.s0.ddtokp_lo}{\ensuremath{-}20.7}
\setR{v4.medagent.itr_self.s0.drops}{0.00}
\setR{v4.medagent.itr_self.s0.dstepsp}{\ensuremath{-}10.8}
\setR{v4.medagent.itr_self.s0.dstepsp_hi}{\ensuremath{-}7.5}
\setR{v4.medagent.itr_self.s0.dstepsp_lo}{\ensuremath{-}14.0}
\setR{v4.medagent.itr_self.s0.dsucc}{\ensuremath{-}2.5}
\setR{v4.medagent.itr_self.s0.dsucc_hi}{+1.0}
\setR{v4.medagent.itr_self.s0.dsucc_lo}{\ensuremath{-}6.5}
\setR{v4.medagent.itr_self.s0.dtok}{0.31}
\setR{v4.medagent.itr_self.s0.dtokp}{+7.3}
\setR{v4.medagent.itr_self.s0.dtokp_hi}{+15.4}
\setR{v4.medagent.itr_self.s0.dtokp_lo}{\ensuremath{-}1.3}
\setR{v4.medagent.itr_self.s0.dutokp}{+8.3}
\setR{v4.medagent.itr_self.s0.dutokp_hi}{+17.9}
\setR{v4.medagent.itr_self.s0.dutokp_lo}{\ensuremath{-}1.5}
\setR{v4.medagent.itr_self.s0.dwtokp}{+6.9}
\setR{v4.medagent.itr_self.s0.dwtokp_hi}{+14.8}
\setR{v4.medagent.itr_self.s0.dwtokp_lo}{\ensuremath{-}1.7}
\setR{v4.medagent.itr_self.s0.failed}{0}
\setR{v4.medagent.itr_self.s0.gated}{1.84}
\setR{v4.medagent.itr_self.s0.inval}{0.00}
\setR{v4.medagent.itr_self.s0.invprop}{0.33}
\setR{v4.medagent.itr_self.s0.menu}{0.00}
\setR{v4.medagent.itr_self.s0.n}{200}
\setR{v4.medagent.itr_self.s0.ni}{no}
\setR{v4.medagent.itr_self.s0.parsefail}{0.01}
\setR{v4.medagent.itr_self.s0.pholm}{0.302}
\setR{v4.medagent.itr_self.s0.pmcn}{0.302}
\setR{v4.medagent.itr_self.s0.r1}{0.33}
\setR{v4.medagent.itr_self.s0.r2}{0.00}
\setR{v4.medagent.itr_self.s0.r3}{0.00}
\setR{v4.medagent.itr_self.s0.r4}{0.00}
\setR{v4.medagent.itr_self.s0.rcalls}{1.8}
\setR{v4.medagent.itr_self.s0.read}{60}
\setR{v4.medagent.itr_self.s0.readn}{0.01}
\setR{v4.medagent.itr_self.s0.readobs}{1.10}
\setR{v4.medagent.itr_self.s0.rerr}{0.00}
\setR{v4.medagent.itr_self.s0.rfuzzy}{0.00}
\setR{v4.medagent.itr_self.s0.rtok}{0.0}
\setR{v4.medagent.itr_self.s0.score}{59.0}
\setR{v4.medagent.itr_self.s0.sig}{}
\setR{v4.medagent.itr_self.s0.steps}{2.4}
\setR{v4.medagent.itr_self.s0.stok}{0.0}
\setR{v4.medagent.itr_self.s0.succ}{59.0}
\setR{v4.medagent.itr_self.s0.succ_hi}{66.0}
\setR{v4.medagent.itr_self.s0.succ_lo}{52.0}
\setR{v4.medagent.itr_self.s0.timeout}{0}
\setR{v4.medagent.itr_self.s0.tok}{19.2}
\setR{v4.medagent.itr_self.s0.utok}{16.3}
\setR{v4.medagent.itr_self.s0.wall}{66.6}
\setR{v4.medagent.itr_self.s0.wtok}{19.5}
\setR{v4.medagent.itr_self.s1.calls}{5.3}
\setR{v4.medagent.itr_self.s1.cards}{0.76}
\setR{v4.medagent.itr_self.s1.ci}{7.0}
\setR{v4.medagent.itr_self.s1.complete}{yes}
\setR{v4.medagent.itr_self.s1.ctok}{3.2}
\setR{v4.medagent.itr_self.s1.dcallsp}{+43.5}
\setR{v4.medagent.itr_self.s1.dcallsp_hi}{+49.0}
\setR{v4.medagent.itr_self.s1.dcallsp_lo}{+38.8}
\setR{v4.medagent.itr_self.s1.ddtokp}{\ensuremath{-}13.6}
\setR{v4.medagent.itr_self.s1.ddtokp_hi}{\ensuremath{-}6.1}
\setR{v4.medagent.itr_self.s1.ddtokp_lo}{\ensuremath{-}20.3}
\setR{v4.medagent.itr_self.s1.drops}{0.00}
\setR{v4.medagent.itr_self.s1.dstepsp}{\ensuremath{-}9.2}
\setR{v4.medagent.itr_self.s1.dstepsp_hi}{\ensuremath{-}5.0}
\setR{v4.medagent.itr_self.s1.dstepsp_lo}{\ensuremath{-}13.1}
\setR{v4.medagent.itr_self.s1.dsucc}{\ensuremath{-}4.0}
\setR{v4.medagent.itr_self.s1.dsucc_hi}{+0.0}
\setR{v4.medagent.itr_self.s1.dsucc_lo}{\ensuremath{-}8.0}
\setR{v4.medagent.itr_self.s1.dtok}{0.32}
\setR{v4.medagent.itr_self.s1.dtokp}{+10.4}
\setR{v4.medagent.itr_self.s1.dtokp_hi}{+21.1}
\setR{v4.medagent.itr_self.s1.dtokp_lo}{+0.5}
\setR{v4.medagent.itr_self.s1.dutokp}{+9.7}
\setR{v4.medagent.itr_self.s1.dutokp_hi}{+22.0}
\setR{v4.medagent.itr_self.s1.dutokp_lo}{\ensuremath{-}1.3}
\setR{v4.medagent.itr_self.s1.dwtokp}{+9.9}
\setR{v4.medagent.itr_self.s1.dwtokp_hi}{+20.4}
\setR{v4.medagent.itr_self.s1.dwtokp_lo}{+0.1}
\setR{v4.medagent.itr_self.s1.failed}{0}
\setR{v4.medagent.itr_self.s1.gated}{1.86}
\setR{v4.medagent.itr_self.s1.inval}{0.00}
\setR{v4.medagent.itr_self.s1.invprop}{0.34}
\setR{v4.medagent.itr_self.s1.menu}{0.00}
\setR{v4.medagent.itr_self.s1.n}{200}
\setR{v4.medagent.itr_self.s1.ni}{no}
\setR{v4.medagent.itr_self.s1.parsefail}{0.01}
\setR{v4.medagent.itr_self.s1.pholm}{0.096}
\setR{v4.medagent.itr_self.s1.pmcn}{0.096}
\setR{v4.medagent.itr_self.s1.r1}{0.34}
\setR{v4.medagent.itr_self.s1.r2}{0.00}
\setR{v4.medagent.itr_self.s1.r3}{0.00}
\setR{v4.medagent.itr_self.s1.r4}{0.00}
\setR{v4.medagent.itr_self.s1.rcalls}{1.9}
\setR{v4.medagent.itr_self.s1.read}{59}
\setR{v4.medagent.itr_self.s1.readn}{0.00}
\setR{v4.medagent.itr_self.s1.readobs}{1.10}
\setR{v4.medagent.itr_self.s1.rerr}{0.00}
\setR{v4.medagent.itr_self.s1.rfuzzy}{0.00}
\setR{v4.medagent.itr_self.s1.rtok}{0.0}
\setR{v4.medagent.itr_self.s1.score}{57.5}
\setR{v4.medagent.itr_self.s1.sig}{}
\setR{v4.medagent.itr_self.s1.steps}{2.4}
\setR{v4.medagent.itr_self.s1.stok}{0.0}
\setR{v4.medagent.itr_self.s1.succ}{57.5}
\setR{v4.medagent.itr_self.s1.succ_hi}{64.5}
\setR{v4.medagent.itr_self.s1.succ_lo}{50.5}
\setR{v4.medagent.itr_self.s1.timeout}{0}
\setR{v4.medagent.itr_self.s1.tok}{19.7}
\setR{v4.medagent.itr_self.s1.utok}{16.6}
\setR{v4.medagent.itr_self.s1.wall}{67.4}
\setR{v4.medagent.itr_self.s1.wtok}{20.0}
\setR{v4.medagent.itr_self.s2.calls}{5.3}
\setR{v4.medagent.itr_self.s2.cards}{0.76}
\setR{v4.medagent.itr_self.s2.ci}{7.0}
\setR{v4.medagent.itr_self.s2.complete}{yes}
\setR{v4.medagent.itr_self.s2.ctok}{3.2}
\setR{v4.medagent.itr_self.s2.dcallsp}{+44.0}
\setR{v4.medagent.itr_self.s2.dcallsp_hi}{+49.3}
\setR{v4.medagent.itr_self.s2.dcallsp_lo}{+39.5}
\setR{v4.medagent.itr_self.s2.ddtokp}{\ensuremath{-}11.8}
\setR{v4.medagent.itr_self.s2.ddtokp_hi}{\ensuremath{-}4.1}
\setR{v4.medagent.itr_self.s2.ddtokp_lo}{\ensuremath{-}18.6}
\setR{v4.medagent.itr_self.s2.drops}{0.00}
\setR{v4.medagent.itr_self.s2.dstepsp}{\ensuremath{-}8.9}
\setR{v4.medagent.itr_self.s2.dstepsp_hi}{\ensuremath{-}4.7}
\setR{v4.medagent.itr_self.s2.dstepsp_lo}{\ensuremath{-}12.5}
\setR{v4.medagent.itr_self.s2.dsucc}{\ensuremath{-}4.5}
\setR{v4.medagent.itr_self.s2.dsucc_hi}{\ensuremath{-}0.5}
\setR{v4.medagent.itr_self.s2.dsucc_lo}{\ensuremath{-}9.0}
\setR{v4.medagent.itr_self.s2.dtok}{0.32}
\setR{v4.medagent.itr_self.s2.dtokp}{+11.6}
\setR{v4.medagent.itr_self.s2.dtokp_hi}{+22.0}
\setR{v4.medagent.itr_self.s2.dtokp_lo}{+2.4}
\setR{v4.medagent.itr_self.s2.dutokp}{+11.3}
\setR{v4.medagent.itr_self.s2.dutokp_hi}{+22.4}
\setR{v4.medagent.itr_self.s2.dutokp_lo}{+1.1}
\setR{v4.medagent.itr_self.s2.dwtokp}{+11.1}
\setR{v4.medagent.itr_self.s2.dwtokp_hi}{+21.4}
\setR{v4.medagent.itr_self.s2.dwtokp_lo}{+2.0}
\setR{v4.medagent.itr_self.s2.failed}{0}
\setR{v4.medagent.itr_self.s2.gated}{1.86}
\setR{v4.medagent.itr_self.s2.inval}{0.01}
\setR{v4.medagent.itr_self.s2.invprop}{0.33}
\setR{v4.medagent.itr_self.s2.menu}{0.00}
\setR{v4.medagent.itr_self.s2.n}{200}
\setR{v4.medagent.itr_self.s2.ni}{no}
\setR{v4.medagent.itr_self.s2.parsefail}{0.01}
\setR{v4.medagent.itr_self.s2.pholm}{0.064}
\setR{v4.medagent.itr_self.s2.pmcn}{0.064}
\setR{v4.medagent.itr_self.s2.r1}{0.32}
\setR{v4.medagent.itr_self.s2.r2}{0.00}
\setR{v4.medagent.itr_self.s2.r3}{0.01}
\setR{v4.medagent.itr_self.s2.r4}{0.00}
\setR{v4.medagent.itr_self.s2.rcalls}{1.9}
\setR{v4.medagent.itr_self.s2.read}{59}
\setR{v4.medagent.itr_self.s2.readn}{0.01}
\setR{v4.medagent.itr_self.s2.readobs}{1.10}
\setR{v4.medagent.itr_self.s2.rerr}{0.00}
\setR{v4.medagent.itr_self.s2.rfuzzy}{0.00}
\setR{v4.medagent.itr_self.s2.rtok}{0.0}
\setR{v4.medagent.itr_self.s2.score}{57.0}
\setR{v4.medagent.itr_self.s2.sig}{}
\setR{v4.medagent.itr_self.s2.steps}{2.4}
\setR{v4.medagent.itr_self.s2.stok}{0.0}
\setR{v4.medagent.itr_self.s2.succ}{57.0}
\setR{v4.medagent.itr_self.s2.succ_hi}{64.0}
\setR{v4.medagent.itr_self.s2.succ_lo}{50.0}
\setR{v4.medagent.itr_self.s2.timeout}{0}
\setR{v4.medagent.itr_self.s2.tok}{19.9}
\setR{v4.medagent.itr_self.s2.utok}{16.8}
\setR{v4.medagent.itr_self.s2.wall}{67.4}
\setR{v4.medagent.itr_self.s2.wtok}{20.3}
\setR{v4.medagent.itrintern_gemma3.cat.n_task1}{20}
\setR{v4.medagent.itrintern_gemma3.cat.n_task10}{20}
\setR{v4.medagent.itrintern_gemma3.cat.n_task2}{20}
\setR{v4.medagent.itrintern_gemma3.cat.n_task3}{20}
\setR{v4.medagent.itrintern_gemma3.cat.n_task4}{20}
\setR{v4.medagent.itrintern_gemma3.cat.n_task5}{20}
\setR{v4.medagent.itrintern_gemma3.cat.n_task6}{20}
\setR{v4.medagent.itrintern_gemma3.cat.n_task7}{20}
\setR{v4.medagent.itrintern_gemma3.cat.n_task8}{20}
\setR{v4.medagent.itrintern_gemma3.cat.n_task9}{20}
\setR{v4.medagent.itrintern_gemma3.cat.succ_task1}{100.0}
\setR{v4.medagent.itrintern_gemma3.cat.succ_task10}{0.0}
\setR{v4.medagent.itrintern_gemma3.cat.succ_task2}{80.0}
\setR{v4.medagent.itrintern_gemma3.cat.succ_task3}{0.0}
\setR{v4.medagent.itrintern_gemma3.cat.succ_task4}{70.0}
\setR{v4.medagent.itrintern_gemma3.cat.succ_task5}{85.0}
\setR{v4.medagent.itrintern_gemma3.cat.succ_task6}{25.0}
\setR{v4.medagent.itrintern_gemma3.cat.succ_task7}{0.0}
\setR{v4.medagent.itrintern_gemma3.cat.succ_task8}{100.0}
\setR{v4.medagent.itrintern_gemma3.cat.succ_task9}{0.0}
\setR{v4.medagent.itrintern_gemma3.s0.calls}{3.8}
\setR{v4.medagent.itrintern_gemma3.s0.cards}{0.80}
\setR{v4.medagent.itrintern_gemma3.s0.ci}{6.8}
\setR{v4.medagent.itrintern_gemma3.s0.complete}{yes}
\setR{v4.medagent.itrintern_gemma3.s0.ctok}{7.0}
\setR{v4.medagent.itrintern_gemma3.s0.dcallsp}{\ensuremath{-}0.7}
\setR{v4.medagent.itrintern_gemma3.s0.dcallsp_hi}{+2.5}
\setR{v4.medagent.itrintern_gemma3.s0.dcallsp_lo}{\ensuremath{-}3.8}
\setR{v4.medagent.itrintern_gemma3.s0.ddtokp}{\ensuremath{-}8.1}
\setR{v4.medagent.itrintern_gemma3.s0.ddtokp_hi}{+0.9}
\setR{v4.medagent.itrintern_gemma3.s0.ddtokp_lo}{\ensuremath{-}16.1}
\setR{v4.medagent.itrintern_gemma3.s0.drops}{0.00}
\setR{v4.medagent.itrintern_gemma3.s0.dstepsp}{\ensuremath{-}0.9}
\setR{v4.medagent.itrintern_gemma3.s0.dstepsp_hi}{+3.4}
\setR{v4.medagent.itrintern_gemma3.s0.dstepsp_lo}{\ensuremath{-}5.1}
\setR{v4.medagent.itrintern_gemma3.s0.dsucc}{\ensuremath{-}4.0}
\setR{v4.medagent.itrintern_gemma3.s0.dsucc_hi}{\ensuremath{-}0.7}
\setR{v4.medagent.itrintern_gemma3.s0.dsucc_lo}{\ensuremath{-}7.5}
\setR{v4.medagent.itrintern_gemma3.s0.dtok}{0.33}
\setR{v4.medagent.itrintern_gemma3.s0.dtokp}{\ensuremath{-}19.9}
\setR{v4.medagent.itrintern_gemma3.s0.dtokp_hi}{\ensuremath{-}12.6}
\setR{v4.medagent.itrintern_gemma3.s0.dtokp_lo}{\ensuremath{-}26.9}
\setR{v4.medagent.itrintern_gemma3.s0.dutokp}{\ensuremath{-}13.2}
\setR{v4.medagent.itrintern_gemma3.s0.dutokp_hi}{\ensuremath{-}3.8}
\setR{v4.medagent.itrintern_gemma3.s0.dutokp_lo}{\ensuremath{-}21.6}
\setR{v4.medagent.itrintern_gemma3.s0.dwtokp}{\ensuremath{-}14.3}
\setR{v4.medagent.itrintern_gemma3.s0.dwtokp_hi}{\ensuremath{-}6.6}
\setR{v4.medagent.itrintern_gemma3.s0.dwtokp_lo}{\ensuremath{-}21.6}
\setR{v4.medagent.itrintern_gemma3.s0.failed}{0}
\setR{v4.medagent.itrintern_gemma3.s0.gated}{1.80}
\setR{v4.medagent.itrintern_gemma3.s0.inval}{0.22}
\setR{v4.medagent.itrintern_gemma3.s0.invprop}{0.23}
\setR{v4.medagent.itrintern_gemma3.s0.menu}{0.00}
\setR{v4.medagent.itrintern_gemma3.s0.n}{200}
\setR{v4.medagent.itrintern_gemma3.s0.ni}{no}
\setR{v4.medagent.itrintern_gemma3.s0.parsefail}{0.00}
\setR{v4.medagent.itrintern_gemma3.s0.pholm}{0.057}
\setR{v4.medagent.itrintern_gemma3.s0.pmcn}{0.057}
\setR{v4.medagent.itrintern_gemma3.s0.r1}{0.01}
\setR{v4.medagent.itrintern_gemma3.s0.r2}{0.00}
\setR{v4.medagent.itrintern_gemma3.s0.r3}{0.06}
\setR{v4.medagent.itrintern_gemma3.s0.r4}{0.17}
\setR{v4.medagent.itrintern_gemma3.s0.rcalls}{1.8}
\setR{v4.medagent.itrintern_gemma3.s0.read}{56}
\setR{v4.medagent.itrintern_gemma3.s0.readn}{0.00}
\setR{v4.medagent.itrintern_gemma3.s0.readobs}{1.00}
\setR{v4.medagent.itrintern_gemma3.s0.rerr}{0.00}
\setR{v4.medagent.itrintern_gemma3.s0.rfuzzy}{0.00}
\setR{v4.medagent.itrintern_gemma3.s0.rtok}{6.1}
\setR{v4.medagent.itrintern_gemma3.s0.score}{46.0}
\setR{v4.medagent.itrintern_gemma3.s0.sig}{}
\setR{v4.medagent.itrintern_gemma3.s0.steps}{2.8}
\setR{v4.medagent.itrintern_gemma3.s0.stok}{0.0}
\setR{v4.medagent.itrintern_gemma3.s0.succ}{46.0}
\setR{v4.medagent.itrintern_gemma3.s0.succ_hi}{53.0}
\setR{v4.medagent.itrintern_gemma3.s0.succ_lo}{39.5}
\setR{v4.medagent.itrintern_gemma3.s0.timeout}{3}
\setR{v4.medagent.itrintern_gemma3.s0.tok}{13.8}
\setR{v4.medagent.itrintern_gemma3.s0.utok}{6.8}
\setR{v4.medagent.itrintern_gemma3.s0.wall}{25.1}
\setR{v4.medagent.itrintern_gemma3.s0.wtok}{15.1}
\setR{v4.medagent.itrlaya_gemma3.cat.n_task1}{20}
\setR{v4.medagent.itrlaya_gemma3.cat.n_task10}{20}
\setR{v4.medagent.itrlaya_gemma3.cat.n_task2}{20}
\setR{v4.medagent.itrlaya_gemma3.cat.n_task3}{20}
\setR{v4.medagent.itrlaya_gemma3.cat.n_task4}{20}
\setR{v4.medagent.itrlaya_gemma3.cat.n_task5}{20}
\setR{v4.medagent.itrlaya_gemma3.cat.n_task6}{20}
\setR{v4.medagent.itrlaya_gemma3.cat.n_task7}{20}
\setR{v4.medagent.itrlaya_gemma3.cat.n_task8}{20}
\setR{v4.medagent.itrlaya_gemma3.cat.n_task9}{20}
\setR{v4.medagent.itrlaya_gemma3.cat.succ_task1}{95.0}
\setR{v4.medagent.itrlaya_gemma3.cat.succ_task10}{0.0}
\setR{v4.medagent.itrlaya_gemma3.cat.succ_task2}{80.0}
\setR{v4.medagent.itrlaya_gemma3.cat.succ_task3}{5.0}
\setR{v4.medagent.itrlaya_gemma3.cat.succ_task4}{65.0}
\setR{v4.medagent.itrlaya_gemma3.cat.succ_task5}{85.0}
\setR{v4.medagent.itrlaya_gemma3.cat.succ_task6}{35.0}
\setR{v4.medagent.itrlaya_gemma3.cat.succ_task7}{35.0}
\setR{v4.medagent.itrlaya_gemma3.cat.succ_task8}{100.0}
\setR{v4.medagent.itrlaya_gemma3.cat.succ_task9}{5.0}
\setR{v4.medagent.itrlaya_gemma3.s0.calls}{3.8}
\setR{v4.medagent.itrlaya_gemma3.s0.cards}{0.01}
\setR{v4.medagent.itrlaya_gemma3.s0.ci}{7.0}
\setR{v4.medagent.itrlaya_gemma3.s0.complete}{yes}
\setR{v4.medagent.itrlaya_gemma3.s0.ctok}{11.5}
\setR{v4.medagent.itrlaya_gemma3.s0.dcallsp}{+1.5}
\setR{v4.medagent.itrlaya_gemma3.s0.dcallsp_hi}{+4.1}
\setR{v4.medagent.itrlaya_gemma3.s0.dcallsp_lo}{\ensuremath{-}0.9}
\setR{v4.medagent.itrlaya_gemma3.s0.ddtokp}{+4.4}
\setR{v4.medagent.itrlaya_gemma3.s0.ddtokp_hi}{+12.0}
\setR{v4.medagent.itrlaya_gemma3.s0.ddtokp_lo}{\ensuremath{-}2.3}
\setR{v4.medagent.itrlaya_gemma3.s0.drops}{0.00}
\setR{v4.medagent.itrlaya_gemma3.s0.dstepsp}{+2.0}
\setR{v4.medagent.itrlaya_gemma3.s0.dstepsp_hi}{+5.6}
\setR{v4.medagent.itrlaya_gemma3.s0.dstepsp_lo}{\ensuremath{-}1.2}
\setR{v4.medagent.itrlaya_gemma3.s0.dsucc}{+0.5}
\setR{v4.medagent.itrlaya_gemma3.s0.dsucc_hi}{+2.7}
\setR{v4.medagent.itrlaya_gemma3.s0.dsucc_lo}{\ensuremath{-}1.5}
\setR{v4.medagent.itrlaya_gemma3.s0.dtok}{0.37}
\setR{v4.medagent.itrlaya_gemma3.s0.dtokp}{+2.7}
\setR{v4.medagent.itrlaya_gemma3.s0.dtokp_hi}{+10.0}
\setR{v4.medagent.itrlaya_gemma3.s0.dtokp_lo}{\ensuremath{-}3.7}
\setR{v4.medagent.itrlaya_gemma3.s0.dutokp}{\ensuremath{-}21.4}
\setR{v4.medagent.itrlaya_gemma3.s0.dutokp_hi}{\ensuremath{-}12.7}
\setR{v4.medagent.itrlaya_gemma3.s0.dutokp_lo}{\ensuremath{-}27.9}
\setR{v4.medagent.itrlaya_gemma3.s0.dwtokp}{+5.0}
\setR{v4.medagent.itrlaya_gemma3.s0.dwtokp_hi}{+12.3}
\setR{v4.medagent.itrlaya_gemma3.s0.dwtokp_lo}{\ensuremath{-}1.3}
\setR{v4.medagent.itrlaya_gemma3.s0.failed}{0}
\setR{v4.medagent.itrlaya_gemma3.s0.gated}{1.81}
\setR{v4.medagent.itrlaya_gemma3.s0.inval}{0.39}
\setR{v4.medagent.itrlaya_gemma3.s0.invprop}{0.40}
\setR{v4.medagent.itrlaya_gemma3.s0.menu}{0.00}
\setR{v4.medagent.itrlaya_gemma3.s0.n}{200}
\setR{v4.medagent.itrlaya_gemma3.s0.ni}{yes}
\setR{v4.medagent.itrlaya_gemma3.s0.parsefail}{0.00}
\setR{v4.medagent.itrlaya_gemma3.s0.pholm}{1.000}
\setR{v4.medagent.itrlaya_gemma3.s0.pmcn}{1.000}
\setR{v4.medagent.itrlaya_gemma3.s0.r1}{0.01}
\setR{v4.medagent.itrlaya_gemma3.s0.r2}{0.00}
\setR{v4.medagent.itrlaya_gemma3.s0.r3}{0.09}
\setR{v4.medagent.itrlaya_gemma3.s0.r4}{0.30}
\setR{v4.medagent.itrlaya_gemma3.s0.rcalls}{1.8}
\setR{v4.medagent.itrlaya_gemma3.s0.read}{99}
\setR{v4.medagent.itrlaya_gemma3.s0.readn}{0.00}
\setR{v4.medagent.itrlaya_gemma3.s0.readobs}{1.80}
\setR{v4.medagent.itrlaya_gemma3.s0.rerr}{0.00}
\setR{v4.medagent.itrlaya_gemma3.s0.rfuzzy}{0.00}
\setR{v4.medagent.itrlaya_gemma3.s0.rtok}{2.6}
\setR{v4.medagent.itrlaya_gemma3.s0.score}{50.5}
\setR{v4.medagent.itrlaya_gemma3.s0.sig}{}
\setR{v4.medagent.itrlaya_gemma3.s0.steps}{2.8}
\setR{v4.medagent.itrlaya_gemma3.s0.stok}{0.0}
\setR{v4.medagent.itrlaya_gemma3.s0.succ}{50.5}
\setR{v4.medagent.itrlaya_gemma3.s0.succ_hi}{57.5}
\setR{v4.medagent.itrlaya_gemma3.s0.succ_lo}{43.5}
\setR{v4.medagent.itrlaya_gemma3.s0.timeout}{6}
\setR{v4.medagent.itrlaya_gemma3.s0.tok}{17.7}
\setR{v4.medagent.itrlaya_gemma3.s0.utok}{6.2}
\setR{v4.medagent.itrlaya_gemma3.s0.wall}{11.2}
\setR{v4.medagent.itrlaya_gemma3.s0.wtok}{18.5}
\setR{v4.medagent.lex.cat.n_task1}{20}
\setR{v4.medagent.lex.cat.n_task10}{20}
\setR{v4.medagent.lex.cat.n_task2}{20}
\setR{v4.medagent.lex.cat.n_task3}{20}
\setR{v4.medagent.lex.cat.n_task4}{20}
\setR{v4.medagent.lex.cat.n_task5}{20}
\setR{v4.medagent.lex.cat.n_task6}{20}
\setR{v4.medagent.lex.cat.n_task7}{20}
\setR{v4.medagent.lex.cat.n_task8}{20}
\setR{v4.medagent.lex.cat.n_task9}{20}
\setR{v4.medagent.lex.cat.succ_task1}{100.0}
\setR{v4.medagent.lex.cat.succ_task10}{0.0}
\setR{v4.medagent.lex.cat.succ_task2}{100.0}
\setR{v4.medagent.lex.cat.succ_task3}{100.0}
\setR{v4.medagent.lex.cat.succ_task4}{71.7}
\setR{v4.medagent.lex.cat.succ_task5}{83.3}
\setR{v4.medagent.lex.cat.succ_task6}{55.0}
\setR{v4.medagent.lex.cat.succ_task7}{0.0}
\setR{v4.medagent.lex.cat.succ_task8}{0.0}
\setR{v4.medagent.lex.cat.succ_task9}{63.3}
\setR{v4.medagent.lex.mean.calls}{3.4}
\setR{v4.medagent.lex.mean.cards}{0.85}
\setR{v4.medagent.lex.mean.ci}{6.8}
\setR{v4.medagent.lex.mean.complete}{yes}
\setR{v4.medagent.lex.mean.ctok}{2.8}
\setR{v4.medagent.lex.mean.dcallsp}{\ensuremath{-}8.0}
\setR{v4.medagent.lex.mean.dcallsp_hi}{\ensuremath{-}5.3}
\setR{v4.medagent.lex.mean.dcallsp_lo}{\ensuremath{-}10.5}
\setR{v4.medagent.lex.mean.ddtokp}{\ensuremath{-}13.1}
\setR{v4.medagent.lex.mean.ddtokp_hi}{\ensuremath{-}6.5}
\setR{v4.medagent.lex.mean.ddtokp_lo}{\ensuremath{-}19.3}
\setR{v4.medagent.lex.mean.drops}{0.00}
\setR{v4.medagent.lex.mean.dstepsp}{\ensuremath{-}10.8}
\setR{v4.medagent.lex.mean.dstepsp_hi}{\ensuremath{-}7.3}
\setR{v4.medagent.lex.mean.dstepsp_lo}{\ensuremath{-}14.1}
\setR{v4.medagent.lex.mean.dsucc}{\ensuremath{-}3.2}
\setR{v4.medagent.lex.mean.dsucc_hi}{+0.3}
\setR{v4.medagent.lex.mean.dsucc_lo}{\ensuremath{-}6.7}
\setR{v4.medagent.lex.mean.dtok}{0.31}
\setR{v4.medagent.lex.mean.dtokp}{\ensuremath{-}34.1}
\setR{v4.medagent.lex.mean.dtokp_hi}{\ensuremath{-}28.2}
\setR{v4.medagent.lex.mean.dtokp_lo}{\ensuremath{-}39.8}
\setR{v4.medagent.lex.mean.dutokp}{\ensuremath{-}40.5}
\setR{v4.medagent.lex.mean.dutokp_hi}{\ensuremath{-}34.3}
\setR{v4.medagent.lex.mean.dutokp_lo}{\ensuremath{-}46.4}
\setR{v4.medagent.lex.mean.dwtokp}{\ensuremath{-}33.6}
\setR{v4.medagent.lex.mean.dwtokp_hi}{\ensuremath{-}27.8}
\setR{v4.medagent.lex.mean.dwtokp_lo}{\ensuremath{-}39.4}
\setR{v4.medagent.lex.mean.failed}{0}
\setR{v4.medagent.lex.mean.gated}{0.85}
\setR{v4.medagent.lex.mean.inval}{0.00}
\setR{v4.medagent.lex.mean.invprop}{0.32}
\setR{v4.medagent.lex.mean.menu}{0.00}
\setR{v4.medagent.lex.mean.n}{200}
\setR{v4.medagent.lex.mean.ni}{no}
\setR{v4.medagent.lex.mean.parsefail}{0.01}
\setR{v4.medagent.lex.mean.pholm}{0.768}
\setR{v4.medagent.lex.mean.pmcn}{0.077}
\setR{v4.medagent.lex.mean.r1}{0.32}
\setR{v4.medagent.lex.mean.r2}{0.00}
\setR{v4.medagent.lex.mean.r3}{0.00}
\setR{v4.medagent.lex.mean.r4}{0.00}
\setR{v4.medagent.lex.mean.rcalls}{0.0}
\setR{v4.medagent.lex.mean.read}{0}
\setR{v4.medagent.lex.mean.readn}{0.00}
\setR{v4.medagent.lex.mean.readobs}{0.00}
\setR{v4.medagent.lex.mean.rerr}{0.00}
\setR{v4.medagent.lex.mean.rfuzzy}{0.00}
\setR{v4.medagent.lex.mean.rtok}{0.0}
\setR{v4.medagent.lex.mean.score}{57.3}
\setR{v4.medagent.lex.mean.sig}{}
\setR{v4.medagent.lex.mean.steps}{2.4}
\setR{v4.medagent.lex.mean.stok}{0.0}
\setR{v4.medagent.lex.mean.succ}{57.3}
\setR{v4.medagent.lex.mean.succ_hi}{64.2}
\setR{v4.medagent.lex.mean.succ_lo}{50.5}
\setR{v4.medagent.lex.mean.timeout}{0}
\setR{v4.medagent.lex.mean.tok}{11.8}
\setR{v4.medagent.lex.mean.utok}{9.0}
\setR{v4.medagent.lex.mean.wall}{76.7}
\setR{v4.medagent.lex.mean.wtok}{12.1}
\setR{v4.medagent.lex.s0.calls}{3.4}
\setR{v4.medagent.lex.s0.cards}{0.85}
\setR{v4.medagent.lex.s0.ci}{7.0}
\setR{v4.medagent.lex.s0.complete}{yes}
\setR{v4.medagent.lex.s0.ctok}{2.5}
\setR{v4.medagent.lex.s0.dcallsp}{\ensuremath{-}7.9}
\setR{v4.medagent.lex.s0.dcallsp_hi}{\ensuremath{-}4.8}
\setR{v4.medagent.lex.s0.dcallsp_lo}{\ensuremath{-}10.8}
\setR{v4.medagent.lex.s0.ddtokp}{\ensuremath{-}13.7}
\setR{v4.medagent.lex.s0.ddtokp_hi}{\ensuremath{-}6.1}
\setR{v4.medagent.lex.s0.ddtokp_lo}{\ensuremath{-}20.5}
\setR{v4.medagent.lex.s0.drops}{0.00}
\setR{v4.medagent.lex.s0.dstepsp}{\ensuremath{-}10.8}
\setR{v4.medagent.lex.s0.dstepsp_hi}{\ensuremath{-}6.8}
\setR{v4.medagent.lex.s0.dstepsp_lo}{\ensuremath{-}14.4}
\setR{v4.medagent.lex.s0.dsucc}{\ensuremath{-}4.5}
\setR{v4.medagent.lex.s0.dsucc_hi}{\ensuremath{-}0.5}
\setR{v4.medagent.lex.s0.dsucc_lo}{\ensuremath{-}9.0}
\setR{v4.medagent.lex.s0.dtok}{0.32}
\setR{v4.medagent.lex.s0.dtokp}{\ensuremath{-}33.6}
\setR{v4.medagent.lex.s0.dtokp_hi}{\ensuremath{-}27.2}
\setR{v4.medagent.lex.s0.dtokp_lo}{\ensuremath{-}39.9}
\setR{v4.medagent.lex.s0.dutokp}{\ensuremath{-}37.6}
\setR{v4.medagent.lex.s0.dutokp_hi}{\ensuremath{-}30.8}
\setR{v4.medagent.lex.s0.dutokp_lo}{\ensuremath{-}44.1}
\setR{v4.medagent.lex.s0.dwtokp}{\ensuremath{-}33.2}
\setR{v4.medagent.lex.s0.dwtokp_hi}{\ensuremath{-}26.8}
\setR{v4.medagent.lex.s0.dwtokp_lo}{\ensuremath{-}39.5}
\setR{v4.medagent.lex.s0.failed}{0}
\setR{v4.medagent.lex.s0.gated}{0.85}
\setR{v4.medagent.lex.s0.inval}{0.00}
\setR{v4.medagent.lex.s0.invprop}{0.32}
\setR{v4.medagent.lex.s0.menu}{0.00}
\setR{v4.medagent.lex.s0.n}{200}
\setR{v4.medagent.lex.s0.ni}{no}
\setR{v4.medagent.lex.s0.parsefail}{0.02}
\setR{v4.medagent.lex.s0.pholm}{0.064}
\setR{v4.medagent.lex.s0.pmcn}{0.064}
\setR{v4.medagent.lex.s0.r1}{0.32}
\setR{v4.medagent.lex.s0.r2}{0.00}
\setR{v4.medagent.lex.s0.r3}{0.00}
\setR{v4.medagent.lex.s0.r4}{0.00}
\setR{v4.medagent.lex.s0.rcalls}{0.0}
\setR{v4.medagent.lex.s0.read}{0}
\setR{v4.medagent.lex.s0.readn}{0.00}
\setR{v4.medagent.lex.s0.readobs}{0.00}
\setR{v4.medagent.lex.s0.rerr}{0.00}
\setR{v4.medagent.lex.s0.rfuzzy}{0.00}
\setR{v4.medagent.lex.s0.rtok}{0.0}
\setR{v4.medagent.lex.s0.score}{57.0}
\setR{v4.medagent.lex.s0.sig}{}
\setR{v4.medagent.lex.s0.steps}{2.4}
\setR{v4.medagent.lex.s0.stok}{0.0}
\setR{v4.medagent.lex.s0.succ}{57.0}
\setR{v4.medagent.lex.s0.succ_hi}{64.0}
\setR{v4.medagent.lex.s0.succ_lo}{50.0}
\setR{v4.medagent.lex.s0.timeout}{0}
\setR{v4.medagent.lex.s0.tok}{11.9}
\setR{v4.medagent.lex.s0.utok}{9.4}
\setR{v4.medagent.lex.s0.wall}{100.3}
\setR{v4.medagent.lex.s0.wtok}{12.2}
\setR{v4.medagent.lex.s1.calls}{3.3}
\setR{v4.medagent.lex.s1.cards}{0.83}
\setR{v4.medagent.lex.s1.ci}{7.0}
\setR{v4.medagent.lex.s1.complete}{yes}
\setR{v4.medagent.lex.s1.ctok}{3.1}
\setR{v4.medagent.lex.s1.dcallsp}{\ensuremath{-}9.2}
\setR{v4.medagent.lex.s1.dcallsp_hi}{\ensuremath{-}6.5}
\setR{v4.medagent.lex.s1.dcallsp_lo}{\ensuremath{-}11.9}
\setR{v4.medagent.lex.s1.ddtokp}{\ensuremath{-}16.3}
\setR{v4.medagent.lex.s1.ddtokp_hi}{\ensuremath{-}9.0}
\setR{v4.medagent.lex.s1.ddtokp_lo}{\ensuremath{-}23.0}
\setR{v4.medagent.lex.s1.drops}{0.00}
\setR{v4.medagent.lex.s1.dstepsp}{\ensuremath{-}12.3}
\setR{v4.medagent.lex.s1.dstepsp_hi}{\ensuremath{-}8.7}
\setR{v4.medagent.lex.s1.dstepsp_lo}{\ensuremath{-}15.6}
\setR{v4.medagent.lex.s1.dsucc}{\ensuremath{-}3.5}
\setR{v4.medagent.lex.s1.dsucc_hi}{+0.5}
\setR{v4.medagent.lex.s1.dsucc_lo}{\ensuremath{-}8.0}
\setR{v4.medagent.lex.s1.dtok}{0.31}
\setR{v4.medagent.lex.s1.dtokp}{\ensuremath{-}35.4}
\setR{v4.medagent.lex.s1.dtokp_hi}{\ensuremath{-}29.4}
\setR{v4.medagent.lex.s1.dtokp_lo}{\ensuremath{-}41.3}
\setR{v4.medagent.lex.s1.dutokp}{\ensuremath{-}43.8}
\setR{v4.medagent.lex.s1.dutokp_hi}{\ensuremath{-}37.5}
\setR{v4.medagent.lex.s1.dutokp_lo}{\ensuremath{-}49.9}
\setR{v4.medagent.lex.s1.dwtokp}{\ensuremath{-}35.0}
\setR{v4.medagent.lex.s1.dwtokp_hi}{\ensuremath{-}29.0}
\setR{v4.medagent.lex.s1.dwtokp_lo}{\ensuremath{-}40.9}
\setR{v4.medagent.lex.s1.failed}{0}
\setR{v4.medagent.lex.s1.gated}{0.83}
\setR{v4.medagent.lex.s1.inval}{0.00}
\setR{v4.medagent.lex.s1.invprop}{0.32}
\setR{v4.medagent.lex.s1.menu}{0.00}
\setR{v4.medagent.lex.s1.n}{200}
\setR{v4.medagent.lex.s1.ni}{no}
\setR{v4.medagent.lex.s1.parsefail}{0.01}
\setR{v4.medagent.lex.s1.pholm}{0.167}
\setR{v4.medagent.lex.s1.pmcn}{0.167}
\setR{v4.medagent.lex.s1.r1}{0.32}
\setR{v4.medagent.lex.s1.r2}{0.00}
\setR{v4.medagent.lex.s1.r3}{0.00}
\setR{v4.medagent.lex.s1.r4}{0.00}
\setR{v4.medagent.lex.s1.rcalls}{0.0}
\setR{v4.medagent.lex.s1.read}{0}
\setR{v4.medagent.lex.s1.readn}{0.00}
\setR{v4.medagent.lex.s1.readobs}{0.00}
\setR{v4.medagent.lex.s1.rerr}{0.00}
\setR{v4.medagent.lex.s1.rfuzzy}{0.00}
\setR{v4.medagent.lex.s1.rtok}{0.0}
\setR{v4.medagent.lex.s1.score}{58.0}
\setR{v4.medagent.lex.s1.sig}{}
\setR{v4.medagent.lex.s1.steps}{2.3}
\setR{v4.medagent.lex.s1.stok}{0.0}
\setR{v4.medagent.lex.s1.succ}{58.0}
\setR{v4.medagent.lex.s1.succ_hi}{65.0}
\setR{v4.medagent.lex.s1.succ_lo}{51.0}
\setR{v4.medagent.lex.s1.timeout}{0}
\setR{v4.medagent.lex.s1.tok}{11.6}
\setR{v4.medagent.lex.s1.utok}{8.5}
\setR{v4.medagent.lex.s1.wall}{78.6}
\setR{v4.medagent.lex.s1.wtok}{11.9}
\setR{v4.medagent.lex.s2.calls}{3.4}
\setR{v4.medagent.lex.s2.cards}{0.86}
\setR{v4.medagent.lex.s2.ci}{7.0}
\setR{v4.medagent.lex.s2.complete}{yes}
\setR{v4.medagent.lex.s2.ctok}{2.9}
\setR{v4.medagent.lex.s2.dcallsp}{\ensuremath{-}7.7}
\setR{v4.medagent.lex.s2.dcallsp_hi}{\ensuremath{-}4.4}
\setR{v4.medagent.lex.s2.dcallsp_lo}{\ensuremath{-}10.8}
\setR{v4.medagent.lex.s2.ddtokp}{\ensuremath{-}12.6}
\setR{v4.medagent.lex.s2.ddtokp_hi}{\ensuremath{-}3.3}
\setR{v4.medagent.lex.s2.ddtokp_lo}{\ensuremath{-}20.3}
\setR{v4.medagent.lex.s2.drops}{0.00}
\setR{v4.medagent.lex.s2.dstepsp}{\ensuremath{-}10.0}
\setR{v4.medagent.lex.s2.dstepsp_hi}{\ensuremath{-}5.6}
\setR{v4.medagent.lex.s2.dstepsp_lo}{\ensuremath{-}14.0}
\setR{v4.medagent.lex.s2.dsucc}{\ensuremath{-}4.5}
\setR{v4.medagent.lex.s2.dsucc_hi}{\ensuremath{-}0.5}
\setR{v4.medagent.lex.s2.dsucc_lo}{\ensuremath{-}8.5}
\setR{v4.medagent.lex.s2.dtok}{0.32}
\setR{v4.medagent.lex.s2.dtokp}{\ensuremath{-}33.6}
\setR{v4.medagent.lex.s2.dtokp_hi}{\ensuremath{-}27.0}
\setR{v4.medagent.lex.s2.dtokp_lo}{\ensuremath{-}39.9}
\setR{v4.medagent.lex.s2.dutokp}{\ensuremath{-}40.4}
\setR{v4.medagent.lex.s2.dutokp_hi}{\ensuremath{-}33.3}
\setR{v4.medagent.lex.s2.dutokp_lo}{\ensuremath{-}47.0}
\setR{v4.medagent.lex.s2.dwtokp}{\ensuremath{-}33.1}
\setR{v4.medagent.lex.s2.dwtokp_hi}{\ensuremath{-}26.6}
\setR{v4.medagent.lex.s2.dwtokp_lo}{\ensuremath{-}39.5}
\setR{v4.medagent.lex.s2.failed}{0}
\setR{v4.medagent.lex.s2.gated}{0.86}
\setR{v4.medagent.lex.s2.inval}{0.00}
\setR{v4.medagent.lex.s2.invprop}{0.33}
\setR{v4.medagent.lex.s2.menu}{0.00}
\setR{v4.medagent.lex.s2.n}{200}
\setR{v4.medagent.lex.s2.ni}{no}
\setR{v4.medagent.lex.s2.parsefail}{0.01}
\setR{v4.medagent.lex.s2.pholm}{0.049}
\setR{v4.medagent.lex.s2.pmcn}{0.049}
\setR{v4.medagent.lex.s2.r1}{0.33}
\setR{v4.medagent.lex.s2.r2}{0.00}
\setR{v4.medagent.lex.s2.r3}{0.00}
\setR{v4.medagent.lex.s2.r4}{0.00}
\setR{v4.medagent.lex.s2.rcalls}{0.0}
\setR{v4.medagent.lex.s2.read}{0}
\setR{v4.medagent.lex.s2.readn}{0.00}
\setR{v4.medagent.lex.s2.readobs}{0.00}
\setR{v4.medagent.lex.s2.rerr}{0.00}
\setR{v4.medagent.lex.s2.rfuzzy}{0.00}
\setR{v4.medagent.lex.s2.rtok}{0.0}
\setR{v4.medagent.lex.s2.score}{57.0}
\setR{v4.medagent.lex.s2.sig}{$^{-}$}
\setR{v4.medagent.lex.s2.steps}{2.4}
\setR{v4.medagent.lex.s2.stok}{0.0}
\setR{v4.medagent.lex.s2.succ}{57.0}
\setR{v4.medagent.lex.s2.succ_hi}{64.0}
\setR{v4.medagent.lex.s2.succ_lo}{50.0}
\setR{v4.medagent.lex.s2.timeout}{0}
\setR{v4.medagent.lex.s2.tok}{11.9}
\setR{v4.medagent.lex.s2.utok}{9.0}
\setR{v4.medagent.lex.s2.wall}{51.2}
\setR{v4.medagent.lex.s2.wtok}{12.2}
\setR{v4.medagent.lex_vs_itr.s0.dcallsp}{+0.0}
\setR{v4.medagent.lex_vs_itr.s0.dcallsp_hi}{+2.3}
\setR{v4.medagent.lex_vs_itr.s0.dcallsp_lo}{\ensuremath{-}2.4}
\setR{v4.medagent.lex_vs_itr.s0.dsucc}{\ensuremath{-}1.5}
\setR{v4.medagent.lex_vs_itr.s0.dsucc_hi}{+1.5}
\setR{v4.medagent.lex_vs_itr.s0.dsucc_lo}{\ensuremath{-}4.5}
\setR{v4.medagent.lex_vs_itr.s0.dtokp}{\ensuremath{-}0.0}
\setR{v4.medagent.lex_vs_itr.s0.dtokp_hi}{+4.1}
\setR{v4.medagent.lex_vs_itr.s0.dtokp_lo}{\ensuremath{-}4.2}
\setR{v4.medagent.lex_vs_itr.s0.n}{200}
\setR{v4.medagent.lex_vs_itr.s0.nsucc}{114}
\setR{v4.medagent.lex_vs_itr.s0.nsucc_itr}{117}
\setR{v4.medagent.lex_vs_itr.s0.read}{0}
\setR{v4.medagent.llmread.cat.n_task1}{20}
\setR{v4.medagent.llmread.cat.n_task10}{20}
\setR{v4.medagent.llmread.cat.n_task2}{20}
\setR{v4.medagent.llmread.cat.n_task3}{20}
\setR{v4.medagent.llmread.cat.n_task4}{20}
\setR{v4.medagent.llmread.cat.n_task5}{20}
\setR{v4.medagent.llmread.cat.n_task6}{20}
\setR{v4.medagent.llmread.cat.n_task7}{20}
\setR{v4.medagent.llmread.cat.n_task8}{20}
\setR{v4.medagent.llmread.cat.n_task9}{20}
\setR{v4.medagent.llmread.cat.succ_task1}{100.0}
\setR{v4.medagent.llmread.cat.succ_task10}{0.0}
\setR{v4.medagent.llmread.cat.succ_task2}{100.0}
\setR{v4.medagent.llmread.cat.succ_task3}{100.0}
\setR{v4.medagent.llmread.cat.succ_task4}{73.3}
\setR{v4.medagent.llmread.cat.succ_task5}{80.0}
\setR{v4.medagent.llmread.cat.succ_task6}{55.0}
\setR{v4.medagent.llmread.cat.succ_task7}{0.0}
\setR{v4.medagent.llmread.cat.succ_task8}{0.0}
\setR{v4.medagent.llmread.cat.succ_task9}{71.7}
\setR{v4.medagent.llmread.mean.calls}{3.4}
\setR{v4.medagent.llmread.mean.cards}{0.87}
\setR{v4.medagent.llmread.mean.ci}{6.8}
\setR{v4.medagent.llmread.mean.complete}{yes}
\setR{v4.medagent.llmread.mean.ctok}{3.3}
\setR{v4.medagent.llmread.mean.dcallsp}{\ensuremath{-}6.9}
\setR{v4.medagent.llmread.mean.dcallsp_hi}{\ensuremath{-}4.2}
\setR{v4.medagent.llmread.mean.dcallsp_lo}{\ensuremath{-}9.4}
\setR{v4.medagent.llmread.mean.ddtokp}{\ensuremath{-}10.7}
\setR{v4.medagent.llmread.mean.ddtokp_hi}{\ensuremath{-}4.6}
\setR{v4.medagent.llmread.mean.ddtokp_lo}{\ensuremath{-}16.4}
\setR{v4.medagent.llmread.mean.drops}{0.00}
\setR{v4.medagent.llmread.mean.dstepsp}{\ensuremath{-}9.5}
\setR{v4.medagent.llmread.mean.dstepsp_hi}{\ensuremath{-}5.9}
\setR{v4.medagent.llmread.mean.dstepsp_lo}{\ensuremath{-}12.8}
\setR{v4.medagent.llmread.mean.dsucc}{\ensuremath{-}2.5}
\setR{v4.medagent.llmread.mean.dsucc_hi}{+0.3}
\setR{v4.medagent.llmread.mean.dsucc_lo}{\ensuremath{-}5.5}
\setR{v4.medagent.llmread.mean.dtok}{0.32}
\setR{v4.medagent.llmread.mean.dtokp}{\ensuremath{-}32.4}
\setR{v4.medagent.llmread.mean.dtokp_hi}{\ensuremath{-}26.8}
\setR{v4.medagent.llmread.mean.dtokp_lo}{\ensuremath{-}38.0}
\setR{v4.medagent.llmread.mean.dutokp}{\ensuremath{-}42.1}
\setR{v4.medagent.llmread.mean.dutokp_hi}{\ensuremath{-}36.6}
\setR{v4.medagent.llmread.mean.dutokp_lo}{\ensuremath{-}47.6}
\setR{v4.medagent.llmread.mean.dwtokp}{\ensuremath{-}27.2}
\setR{v4.medagent.llmread.mean.dwtokp_hi}{\ensuremath{-}21.2}
\setR{v4.medagent.llmread.mean.dwtokp_lo}{\ensuremath{-}33.0}
\setR{v4.medagent.llmread.mean.failed}{0}
\setR{v4.medagent.llmread.mean.gated}{0.87}
\setR{v4.medagent.llmread.mean.inval}{0.00}
\setR{v4.medagent.llmread.mean.invprop}{0.34}
\setR{v4.medagent.llmread.mean.menu}{0.00}
\setR{v4.medagent.llmread.mean.n}{200}
\setR{v4.medagent.llmread.mean.ni}{no}
\setR{v4.medagent.llmread.mean.parsefail}{0.01}
\setR{v4.medagent.llmread.mean.pholm}{0.875}
\setR{v4.medagent.llmread.mean.pmcn}{0.109}
\setR{v4.medagent.llmread.mean.r1}{0.34}
\setR{v4.medagent.llmread.mean.r2}{0.00}
\setR{v4.medagent.llmread.mean.r3}{0.00}
\setR{v4.medagent.llmread.mean.r4}{0.00}
\setR{v4.medagent.llmread.mean.rcalls}{0.9}
\setR{v4.medagent.llmread.mean.read}{0}
\setR{v4.medagent.llmread.mean.readn}{0.01}
\setR{v4.medagent.llmread.mean.readobs}{0.00}
\setR{v4.medagent.llmread.mean.rerr}{0.00}
\setR{v4.medagent.llmread.mean.rfuzzy}{0.00}
\setR{v4.medagent.llmread.mean.rtok}{4.2}
\setR{v4.medagent.llmread.mean.score}{58.0}
\setR{v4.medagent.llmread.mean.sig}{}
\setR{v4.medagent.llmread.mean.steps}{2.4}
\setR{v4.medagent.llmread.mean.stok}{0.0}
\setR{v4.medagent.llmread.mean.succ}{58.0}
\setR{v4.medagent.llmread.mean.succ_hi}{64.8}
\setR{v4.medagent.llmread.mean.succ_lo}{51.2}
\setR{v4.medagent.llmread.mean.timeout}{0}
\setR{v4.medagent.llmread.mean.tok}{12.1}
\setR{v4.medagent.llmread.mean.utok}{8.7}
\setR{v4.medagent.llmread.mean.wall}{60.7}
\setR{v4.medagent.llmread.mean.wtok}{13.3}
\setR{v4.medagent.llmread.s0.calls}{3.4}
\setR{v4.medagent.llmread.s0.cards}{0.88}
\setR{v4.medagent.llmread.s0.ci}{7.0}
\setR{v4.medagent.llmread.s0.complete}{yes}
\setR{v4.medagent.llmread.s0.ctok}{3.1}
\setR{v4.medagent.llmread.s0.dcallsp}{\ensuremath{-}6.7}
\setR{v4.medagent.llmread.s0.dcallsp_hi}{\ensuremath{-}3.5}
\setR{v4.medagent.llmread.s0.dcallsp_lo}{\ensuremath{-}9.6}
\setR{v4.medagent.llmread.s0.ddtokp}{\ensuremath{-}11.4}
\setR{v4.medagent.llmread.s0.ddtokp_hi}{\ensuremath{-}4.0}
\setR{v4.medagent.llmread.s0.ddtokp_lo}{\ensuremath{-}18.1}
\setR{v4.medagent.llmread.s0.drops}{0.00}
\setR{v4.medagent.llmread.s0.dstepsp}{\ensuremath{-}9.1}
\setR{v4.medagent.llmread.s0.dstepsp_hi}{\ensuremath{-}5.0}
\setR{v4.medagent.llmread.s0.dstepsp_lo}{\ensuremath{-}12.9}
\setR{v4.medagent.llmread.s0.dsucc}{\ensuremath{-}4.0}
\setR{v4.medagent.llmread.s0.dsucc_hi}{\ensuremath{-}0.5}
\setR{v4.medagent.llmread.s0.dsucc_lo}{\ensuremath{-}8.0}
\setR{v4.medagent.llmread.s0.dtok}{0.32}
\setR{v4.medagent.llmread.s0.dtokp}{\ensuremath{-}31.8}
\setR{v4.medagent.llmread.s0.dtokp_hi}{\ensuremath{-}25.4}
\setR{v4.medagent.llmread.s0.dtokp_lo}{\ensuremath{-}38.1}
\setR{v4.medagent.llmread.s0.dutokp}{\ensuremath{-}39.5}
\setR{v4.medagent.llmread.s0.dutokp_hi}{\ensuremath{-}33.0}
\setR{v4.medagent.llmread.s0.dutokp_lo}{\ensuremath{-}45.9}
\setR{v4.medagent.llmread.s0.dwtokp}{\ensuremath{-}26.5}
\setR{v4.medagent.llmread.s0.dwtokp_hi}{\ensuremath{-}19.8}
\setR{v4.medagent.llmread.s0.dwtokp_lo}{\ensuremath{-}33.1}
\setR{v4.medagent.llmread.s0.failed}{0}
\setR{v4.medagent.llmread.s0.gated}{0.88}
\setR{v4.medagent.llmread.s0.inval}{0.00}
\setR{v4.medagent.llmread.s0.invprop}{0.33}
\setR{v4.medagent.llmread.s0.menu}{0.00}
\setR{v4.medagent.llmread.s0.n}{200}
\setR{v4.medagent.llmread.s0.ni}{no}
\setR{v4.medagent.llmread.s0.parsefail}{0.01}
\setR{v4.medagent.llmread.s0.pholm}{0.077}
\setR{v4.medagent.llmread.s0.pmcn}{0.077}
\setR{v4.medagent.llmread.s0.r1}{0.33}
\setR{v4.medagent.llmread.s0.r2}{0.00}
\setR{v4.medagent.llmread.s0.r3}{0.00}
\setR{v4.medagent.llmread.s0.r4}{0.00}
\setR{v4.medagent.llmread.s0.rcalls}{0.9}
\setR{v4.medagent.llmread.s0.read}{0}
\setR{v4.medagent.llmread.s0.readn}{0.01}
\setR{v4.medagent.llmread.s0.readobs}{0.00}
\setR{v4.medagent.llmread.s0.rerr}{0.00}
\setR{v4.medagent.llmread.s0.rfuzzy}{0.00}
\setR{v4.medagent.llmread.s0.rtok}{4.2}
\setR{v4.medagent.llmread.s0.score}{57.5}
\setR{v4.medagent.llmread.s0.sig}{}
\setR{v4.medagent.llmread.s0.steps}{2.4}
\setR{v4.medagent.llmread.s0.stok}{0.0}
\setR{v4.medagent.llmread.s0.succ}{57.5}
\setR{v4.medagent.llmread.s0.succ_hi}{64.5}
\setR{v4.medagent.llmread.s0.succ_lo}{50.5}
\setR{v4.medagent.llmread.s0.timeout}{0}
\setR{v4.medagent.llmread.s0.tok}{12.2}
\setR{v4.medagent.llmread.s0.utok}{9.1}
\setR{v4.medagent.llmread.s0.wall}{98.2}
\setR{v4.medagent.llmread.s0.wtok}{13.4}
\setR{v4.medagent.llmread.s1.calls}{3.4}
\setR{v4.medagent.llmread.s1.cards}{0.86}
\setR{v4.medagent.llmread.s1.ci}{7.0}
\setR{v4.medagent.llmread.s1.complete}{yes}
\setR{v4.medagent.llmread.s1.ctok}{2.7}
\setR{v4.medagent.llmread.s1.dcallsp}{\ensuremath{-}8.0}
\setR{v4.medagent.llmread.s1.dcallsp_hi}{\ensuremath{-}5.2}
\setR{v4.medagent.llmread.s1.dcallsp_lo}{\ensuremath{-}10.6}
\setR{v4.medagent.llmread.s1.ddtokp}{\ensuremath{-}12.6}
\setR{v4.medagent.llmread.s1.ddtokp_hi}{\ensuremath{-}6.0}
\setR{v4.medagent.llmread.s1.ddtokp_lo}{\ensuremath{-}18.6}
\setR{v4.medagent.llmread.s1.drops}{0.00}
\setR{v4.medagent.llmread.s1.dstepsp}{\ensuremath{-}10.4}
\setR{v4.medagent.llmread.s1.dstepsp_hi}{\ensuremath{-}6.6}
\setR{v4.medagent.llmread.s1.dstepsp_lo}{\ensuremath{-}13.7}
\setR{v4.medagent.llmread.s1.dsucc}{\ensuremath{-}3.5}
\setR{v4.medagent.llmread.s1.dsucc_hi}{+0.0}
\setR{v4.medagent.llmread.s1.dsucc_lo}{\ensuremath{-}7.5}
\setR{v4.medagent.llmread.s1.dtok}{0.32}
\setR{v4.medagent.llmread.s1.dtokp}{\ensuremath{-}33.7}
\setR{v4.medagent.llmread.s1.dtokp_hi}{\ensuremath{-}28.1}
\setR{v4.medagent.llmread.s1.dtokp_lo}{\ensuremath{-}39.1}
\setR{v4.medagent.llmread.s1.dutokp}{\ensuremath{-}39.3}
\setR{v4.medagent.llmread.s1.dutokp_hi}{\ensuremath{-}33.4}
\setR{v4.medagent.llmread.s1.dutokp_lo}{\ensuremath{-}44.9}
\setR{v4.medagent.llmread.s1.dwtokp}{\ensuremath{-}28.5}
\setR{v4.medagent.llmread.s1.dwtokp_hi}{\ensuremath{-}22.6}
\setR{v4.medagent.llmread.s1.dwtokp_lo}{\ensuremath{-}34.1}
\setR{v4.medagent.llmread.s1.failed}{0}
\setR{v4.medagent.llmread.s1.gated}{0.86}
\setR{v4.medagent.llmread.s1.inval}{0.00}
\setR{v4.medagent.llmread.s1.invprop}{0.34}
\setR{v4.medagent.llmread.s1.menu}{0.00}
\setR{v4.medagent.llmread.s1.n}{200}
\setR{v4.medagent.llmread.s1.ni}{no}
\setR{v4.medagent.llmread.s1.parsefail}{0.01}
\setR{v4.medagent.llmread.s1.pholm}{0.118}
\setR{v4.medagent.llmread.s1.pmcn}{0.118}
\setR{v4.medagent.llmread.s1.r1}{0.34}
\setR{v4.medagent.llmread.s1.r2}{0.00}
\setR{v4.medagent.llmread.s1.r3}{0.00}
\setR{v4.medagent.llmread.s1.r4}{0.00}
\setR{v4.medagent.llmread.s1.rcalls}{0.9}
\setR{v4.medagent.llmread.s1.read}{0}
\setR{v4.medagent.llmread.s1.readn}{0.00}
\setR{v4.medagent.llmread.s1.readobs}{0.00}
\setR{v4.medagent.llmread.s1.rerr}{0.00}
\setR{v4.medagent.llmread.s1.rfuzzy}{0.00}
\setR{v4.medagent.llmread.s1.rtok}{4.1}
\setR{v4.medagent.llmread.s1.score}{58.0}
\setR{v4.medagent.llmread.s1.sig}{}
\setR{v4.medagent.llmread.s1.steps}{2.4}
\setR{v4.medagent.llmread.s1.stok}{0.0}
\setR{v4.medagent.llmread.s1.succ}{58.0}
\setR{v4.medagent.llmread.s1.succ_hi}{65.0}
\setR{v4.medagent.llmread.s1.succ_lo}{51.0}
\setR{v4.medagent.llmread.s1.timeout}{0}
\setR{v4.medagent.llmread.s1.tok}{11.8}
\setR{v4.medagent.llmread.s1.utok}{9.2}
\setR{v4.medagent.llmread.s1.wall}{50.9}
\setR{v4.medagent.llmread.s1.wtok}{13.0}
\setR{v4.medagent.llmread.s2.calls}{3.4}
\setR{v4.medagent.llmread.s2.cards}{0.86}
\setR{v4.medagent.llmread.s2.ci}{7.0}
\setR{v4.medagent.llmread.s2.complete}{yes}
\setR{v4.medagent.llmread.s2.ctok}{4.3}
\setR{v4.medagent.llmread.s2.dcallsp}{\ensuremath{-}7.1}
\setR{v4.medagent.llmread.s2.dcallsp_hi}{\ensuremath{-}3.9}
\setR{v4.medagent.llmread.s2.dcallsp_lo}{\ensuremath{-}10.0}
\setR{v4.medagent.llmread.s2.ddtokp}{\ensuremath{-}11.3}
\setR{v4.medagent.llmread.s2.ddtokp_hi}{\ensuremath{-}3.4}
\setR{v4.medagent.llmread.s2.ddtokp_lo}{\ensuremath{-}18.4}
\setR{v4.medagent.llmread.s2.drops}{0.00}
\setR{v4.medagent.llmread.s2.dstepsp}{\ensuremath{-}9.6}
\setR{v4.medagent.llmread.s2.dstepsp_hi}{\ensuremath{-}5.7}
\setR{v4.medagent.llmread.s2.dstepsp_lo}{\ensuremath{-}13.3}
\setR{v4.medagent.llmread.s2.dsucc}{\ensuremath{-}3.0}
\setR{v4.medagent.llmread.s2.dsucc_hi}{+0.5}
\setR{v4.medagent.llmread.s2.dsucc_lo}{\ensuremath{-}6.5}
\setR{v4.medagent.llmread.s2.dtok}{0.32}
\setR{v4.medagent.llmread.s2.dtokp}{\ensuremath{-}32.2}
\setR{v4.medagent.llmread.s2.dtokp_hi}{\ensuremath{-}26.0}
\setR{v4.medagent.llmread.s2.dtokp_lo}{\ensuremath{-}38.4}
\setR{v4.medagent.llmread.s2.dutokp}{\ensuremath{-}47.8}
\setR{v4.medagent.llmread.s2.dutokp_hi}{\ensuremath{-}42.1}
\setR{v4.medagent.llmread.s2.dutokp_lo}{\ensuremath{-}53.6}
\setR{v4.medagent.llmread.s2.dwtokp}{\ensuremath{-}27.0}
\setR{v4.medagent.llmread.s2.dwtokp_hi}{\ensuremath{-}20.4}
\setR{v4.medagent.llmread.s2.dwtokp_lo}{\ensuremath{-}33.6}
\setR{v4.medagent.llmread.s2.failed}{0}
\setR{v4.medagent.llmread.s2.gated}{0.86}
\setR{v4.medagent.llmread.s2.inval}{0.00}
\setR{v4.medagent.llmread.s2.invprop}{0.34}
\setR{v4.medagent.llmread.s2.menu}{0.00}
\setR{v4.medagent.llmread.s2.n}{200}
\setR{v4.medagent.llmread.s2.ni}{no}
\setR{v4.medagent.llmread.s2.parsefail}{0.02}
\setR{v4.medagent.llmread.s2.pholm}{0.180}
\setR{v4.medagent.llmread.s2.pmcn}{0.180}
\setR{v4.medagent.llmread.s2.r1}{0.34}
\setR{v4.medagent.llmread.s2.r2}{0.00}
\setR{v4.medagent.llmread.s2.r3}{0.00}
\setR{v4.medagent.llmread.s2.r4}{0.00}
\setR{v4.medagent.llmread.s2.rcalls}{0.9}
\setR{v4.medagent.llmread.s2.read}{0}
\setR{v4.medagent.llmread.s2.readn}{0.01}
\setR{v4.medagent.llmread.s2.readobs}{0.00}
\setR{v4.medagent.llmread.s2.rerr}{0.00}
\setR{v4.medagent.llmread.s2.rfuzzy}{0.00}
\setR{v4.medagent.llmread.s2.rtok}{4.2}
\setR{v4.medagent.llmread.s2.score}{58.5}
\setR{v4.medagent.llmread.s2.sig}{}
\setR{v4.medagent.llmread.s2.steps}{2.4}
\setR{v4.medagent.llmread.s2.stok}{0.0}
\setR{v4.medagent.llmread.s2.succ}{58.5}
\setR{v4.medagent.llmread.s2.succ_hi}{65.5}
\setR{v4.medagent.llmread.s2.succ_lo}{51.5}
\setR{v4.medagent.llmread.s2.timeout}{0}
\setR{v4.medagent.llmread.s2.tok}{12.1}
\setR{v4.medagent.llmread.s2.utok}{7.9}
\setR{v4.medagent.llmread.s2.wall}{33.0}
\setR{v4.medagent.llmread.s2.wtok}{13.3}
\setR{v4.medagent.llmread_vs_itr.s0.dcallsp}{+1.3}
\setR{v4.medagent.llmread_vs_itr.s0.dcallsp_hi}{+4.3}
\setR{v4.medagent.llmread_vs_itr.s0.dcallsp_lo}{\ensuremath{-}1.6}
\setR{v4.medagent.llmread_vs_itr.s0.dsucc}{\ensuremath{-}1.0}
\setR{v4.medagent.llmread_vs_itr.s0.dsucc_hi}{+1.0}
\setR{v4.medagent.llmread_vs_itr.s0.dsucc_lo}{\ensuremath{-}3.0}
\setR{v4.medagent.llmread_vs_itr.s0.dtokp}{+2.7}
\setR{v4.medagent.llmread_vs_itr.s0.dtokp_hi}{+8.3}
\setR{v4.medagent.llmread_vs_itr.s0.dtokp_lo}{\ensuremath{-}2.5}
\setR{v4.medagent.llmread_vs_itr.s0.n}{200}
\setR{v4.medagent.llmread_vs_itr.s0.nsucc}{115}
\setR{v4.medagent.llmread_vs_itr.s0.nsucc_itr}{117}
\setR{v4.medagent.llmread_vs_itr.s0.read}{0}
\setR{v4.medagent.mask.cat.n_task1}{20}
\setR{v4.medagent.mask.cat.n_task10}{20}
\setR{v4.medagent.mask.cat.n_task2}{20}
\setR{v4.medagent.mask.cat.n_task3}{20}
\setR{v4.medagent.mask.cat.n_task4}{20}
\setR{v4.medagent.mask.cat.n_task5}{20}
\setR{v4.medagent.mask.cat.n_task6}{20}
\setR{v4.medagent.mask.cat.n_task7}{20}
\setR{v4.medagent.mask.cat.n_task8}{20}
\setR{v4.medagent.mask.cat.n_task9}{20}
\setR{v4.medagent.mask.cat.succ_task1}{100.0}
\setR{v4.medagent.mask.cat.succ_task10}{0.0}
\setR{v4.medagent.mask.cat.succ_task2}{0.0}
\setR{v4.medagent.mask.cat.succ_task3}{100.0}
\setR{v4.medagent.mask.cat.succ_task4}{0.0}
\setR{v4.medagent.mask.cat.succ_task5}{86.7}
\setR{v4.medagent.mask.cat.succ_task6}{30.0}
\setR{v4.medagent.mask.cat.succ_task7}{43.3}
\setR{v4.medagent.mask.cat.succ_task8}{0.0}
\setR{v4.medagent.mask.cat.succ_task9}{78.3}
\setR{v4.medagent.mask.lat.cachehit}{65}
\setR{v4.medagent.mask.lat.decode}{1702}
\setR{v4.medagent.mask.lat.env}{9}
\setR{v4.medagent.mask.lat.latcalls}{5.3}
\setR{v4.medagent.mask.lat.latn}{10}
\setR{v4.medagent.mask.lat.latp50}{5.1}
\setR{v4.medagent.mask.lat.latp95}{18.0}
\setR{v4.medagent.mask.lat.latsteps}{45}
\setR{v4.medagent.mask.lat.latsucc}{20}
\setR{v4.medagent.mask.lat.latx}{0.96}
\setR{v4.medagent.mask.lat.mem}{32.5}
\setR{v4.medagent.mask.lat.other}{56}
\setR{v4.medagent.mask.lat.prefill}{128}
\setR{v4.medagent.mask.lat.reader}{0}
\setR{v4.medagent.mask.lat.stepp50}{1.77}
\setR{v4.medagent.mask.lat.stepp95}{3.22}
\setR{v4.medagent.mask.mean.calls}{4.6}
\setR{v4.medagent.mask.mean.cards}{0.00}
\setR{v4.medagent.mask.mean.ci}{6.7}
\setR{v4.medagent.mask.mean.complete}{yes}
\setR{v4.medagent.mask.mean.ctok}{3.8}
\setR{v4.medagent.mask.mean.dcallsp}{+24.4}
\setR{v4.medagent.mask.mean.dcallsp_hi}{+30.1}
\setR{v4.medagent.mask.mean.dcallsp_lo}{+19.1}
\setR{v4.medagent.mask.mean.ddtokp}{+36.2}
\setR{v4.medagent.mask.mean.ddtokp_hi}{+46.1}
\setR{v4.medagent.mask.mean.ddtokp_lo}{+26.8}
\setR{v4.medagent.mask.mean.drops}{0.00}
\setR{v4.medagent.mask.mean.dstepsp}{+33.5}
\setR{v4.medagent.mask.mean.dstepsp_hi}{+41.1}
\setR{v4.medagent.mask.mean.dstepsp_lo}{+26.3}
\setR{v4.medagent.mask.mean.dsucc}{\ensuremath{-}16.7}
\setR{v4.medagent.mask.mean.dsucc_hi}{\ensuremath{-}10.2}
\setR{v4.medagent.mask.mean.dsucc_lo}{\ensuremath{-}23.2}
\setR{v4.medagent.mask.mean.dtok}{0.49}
\setR{v4.medagent.mask.mean.dtokp}{\ensuremath{-}24.5}
\setR{v4.medagent.mask.mean.dtokp_hi}{\ensuremath{-}17.7}
\setR{v4.medagent.mask.mean.dtokp_lo}{\ensuremath{-}31.3}
\setR{v4.medagent.mask.mean.dutokp}{\ensuremath{-}35.5}
\setR{v4.medagent.mask.mean.dutokp_hi}{\ensuremath{-}28.4}
\setR{v4.medagent.mask.mean.dutokp_lo}{\ensuremath{-}42.5}
\setR{v4.medagent.mask.mean.dwtokp}{\ensuremath{-}23.3}
\setR{v4.medagent.mask.mean.dwtokp_hi}{\ensuremath{-}16.5}
\setR{v4.medagent.mask.mean.dwtokp_lo}{\ensuremath{-}30.2}
\setR{v4.medagent.mask.mean.failed}{0}
\setR{v4.medagent.mask.mean.gated}{0.00}
\setR{v4.medagent.mask.mean.inval}{0.53}
\setR{v4.medagent.mask.mean.invprop}{0.00}
\setR{v4.medagent.mask.mean.menu}{0.00}
\setR{v4.medagent.mask.mean.n}{200}
\setR{v4.medagent.mask.mean.ni}{no}
\setR{v4.medagent.mask.mean.parsefail}{0.03}
\setR{v4.medagent.mask.mean.pholm}{\ensuremath{<}0.001}
\setR{v4.medagent.mask.mean.pmcn}{\ensuremath{<}0.001}
\setR{v4.medagent.mask.mean.r1}{0.00}
\setR{v4.medagent.mask.mean.r2}{0.00}
\setR{v4.medagent.mask.mean.r3}{0.00}
\setR{v4.medagent.mask.mean.r4}{0.00}
\setR{v4.medagent.mask.mean.rcalls}{0.0}
\setR{v4.medagent.mask.mean.readn}{0.00}
\setR{v4.medagent.mask.mean.readobs}{0.00}
\setR{v4.medagent.mask.mean.rerr}{0.00}
\setR{v4.medagent.mask.mean.rfuzzy}{0.00}
\setR{v4.medagent.mask.mean.rtok}{0.0}
\setR{v4.medagent.mask.mean.score}{43.8}
\setR{v4.medagent.mask.mean.sig}{$^{-}$}
\setR{v4.medagent.mask.mean.steps}{3.5}
\setR{v4.medagent.mask.mean.stok}{0.0}
\setR{v4.medagent.mask.mean.succ}{43.8}
\setR{v4.medagent.mask.mean.succ_hi}{50.7}
\setR{v4.medagent.mask.mean.succ_lo}{37.2}
\setR{v4.medagent.mask.mean.timeout}{15}
\setR{v4.medagent.mask.mean.tok}{13.5}
\setR{v4.medagent.mask.mean.utok}{9.7}
\setR{v4.medagent.mask.mean.wall}{68.4}
\setR{v4.medagent.mask.mean.wtok}{14.0}
\setR{v4.medagent.mask.s0.calls}{4.5}
\setR{v4.medagent.mask.s0.cards}{0.00}
\setR{v4.medagent.mask.s0.ci}{7.0}
\setR{v4.medagent.mask.s0.complete}{yes}
\setR{v4.medagent.mask.s0.ctok}{3.7}
\setR{v4.medagent.mask.s0.dcallsp}{+22.3}
\setR{v4.medagent.mask.s0.dcallsp_hi}{+28.5}
\setR{v4.medagent.mask.s0.dcallsp_lo}{+16.7}
\setR{v4.medagent.mask.s0.ddtokp}{+32.7}
\setR{v4.medagent.mask.s0.ddtokp_hi}{+44.7}
\setR{v4.medagent.mask.s0.ddtokp_lo}{+21.7}
\setR{v4.medagent.mask.s0.drops}{0.00}
\setR{v4.medagent.mask.s0.dstepsp}{+30.4}
\setR{v4.medagent.mask.s0.dstepsp_hi}{+38.4}
\setR{v4.medagent.mask.s0.dstepsp_lo}{+23.0}
\setR{v4.medagent.mask.s0.dsucc}{\ensuremath{-}16.0}
\setR{v4.medagent.mask.s0.dsucc_hi}{\ensuremath{-}9.0}
\setR{v4.medagent.mask.s0.dsucc_lo}{\ensuremath{-}23.0}
\setR{v4.medagent.mask.s0.dtok}{0.49}
\setR{v4.medagent.mask.s0.dtokp}{\ensuremath{-}24.1}
\setR{v4.medagent.mask.s0.dtokp_hi}{\ensuremath{-}15.4}
\setR{v4.medagent.mask.s0.dtokp_lo}{\ensuremath{-}32.2}
\setR{v4.medagent.mask.s0.dutokp}{\ensuremath{-}34.7}
\setR{v4.medagent.mask.s0.dutokp_hi}{\ensuremath{-}25.4}
\setR{v4.medagent.mask.s0.dutokp_lo}{\ensuremath{-}43.2}
\setR{v4.medagent.mask.s0.dwtokp}{\ensuremath{-}23.0}
\setR{v4.medagent.mask.s0.dwtokp_hi}{\ensuremath{-}14.2}
\setR{v4.medagent.mask.s0.dwtokp_lo}{\ensuremath{-}31.1}
\setR{v4.medagent.mask.s0.failed}{0}
\setR{v4.medagent.mask.s0.gated}{0.00}
\setR{v4.medagent.mask.s0.inval}{0.52}
\setR{v4.medagent.mask.s0.invprop}{0.00}
\setR{v4.medagent.mask.s0.menu}{0.00}
\setR{v4.medagent.mask.s0.n}{200}
\setR{v4.medagent.mask.s0.ni}{no}
\setR{v4.medagent.mask.s0.parsefail}{0.04}
\setR{v4.medagent.mask.s0.pholm}{\ensuremath{<}0.001}
\setR{v4.medagent.mask.s0.pmcn}{\ensuremath{<}0.001}
\setR{v4.medagent.mask.s0.r1}{0.00}
\setR{v4.medagent.mask.s0.r2}{0.00}
\setR{v4.medagent.mask.s0.r3}{0.00}
\setR{v4.medagent.mask.s0.r4}{0.00}
\setR{v4.medagent.mask.s0.rcalls}{0.0}
\setR{v4.medagent.mask.s0.readn}{0.00}
\setR{v4.medagent.mask.s0.readobs}{0.00}
\setR{v4.medagent.mask.s0.rerr}{0.00}
\setR{v4.medagent.mask.s0.rfuzzy}{0.00}
\setR{v4.medagent.mask.s0.rtok}{0.0}
\setR{v4.medagent.mask.s0.score}{45.5}
\setR{v4.medagent.mask.s0.sig}{$^{-}$}
\setR{v4.medagent.mask.s0.steps}{3.5}
\setR{v4.medagent.mask.s0.stok}{0.0}
\setR{v4.medagent.mask.s0.succ}{45.5}
\setR{v4.medagent.mask.s0.succ_hi}{52.5}
\setR{v4.medagent.mask.s0.succ_lo}{38.5}
\setR{v4.medagent.mask.s0.timeout}{14}
\setR{v4.medagent.mask.s0.tok}{13.6}
\setR{v4.medagent.mask.s0.utok}{9.9}
\setR{v4.medagent.mask.s0.wall}{75.3}
\setR{v4.medagent.mask.s0.wtok}{14.1}
\setR{v4.medagent.mask.s1.calls}{4.6}
\setR{v4.medagent.mask.s1.cards}{0.00}
\setR{v4.medagent.mask.s1.ci}{6.8}
\setR{v4.medagent.mask.s1.complete}{yes}
\setR{v4.medagent.mask.s1.ctok}{3.8}
\setR{v4.medagent.mask.s1.dcallsp}{+24.3}
\setR{v4.medagent.mask.s1.dcallsp_hi}{+30.5}
\setR{v4.medagent.mask.s1.dcallsp_lo}{+18.3}
\setR{v4.medagent.mask.s1.ddtokp}{+35.8}
\setR{v4.medagent.mask.s1.ddtokp_hi}{+46.9}
\setR{v4.medagent.mask.s1.ddtokp_lo}{+25.5}
\setR{v4.medagent.mask.s1.drops}{0.00}
\setR{v4.medagent.mask.s1.dstepsp}{+33.6}
\setR{v4.medagent.mask.s1.dstepsp_hi}{+42.1}
\setR{v4.medagent.mask.s1.dstepsp_lo}{+25.4}
\setR{v4.medagent.mask.s1.dsucc}{\ensuremath{-}19.5}
\setR{v4.medagent.mask.s1.dsucc_hi}{\ensuremath{-}12.5}
\setR{v4.medagent.mask.s1.dsucc_lo}{\ensuremath{-}26.5}
\setR{v4.medagent.mask.s1.dtok}{0.50}
\setR{v4.medagent.mask.s1.dtokp}{\ensuremath{-}24.3}
\setR{v4.medagent.mask.s1.dtokp_hi}{\ensuremath{-}16.9}
\setR{v4.medagent.mask.s1.dtokp_lo}{\ensuremath{-}31.3}
\setR{v4.medagent.mask.s1.dutokp}{\ensuremath{-}35.2}
\setR{v4.medagent.mask.s1.dutokp_hi}{\ensuremath{-}27.5}
\setR{v4.medagent.mask.s1.dutokp_lo}{\ensuremath{-}42.2}
\setR{v4.medagent.mask.s1.dwtokp}{\ensuremath{-}23.1}
\setR{v4.medagent.mask.s1.dwtokp_hi}{\ensuremath{-}15.7}
\setR{v4.medagent.mask.s1.dwtokp_lo}{\ensuremath{-}30.1}
\setR{v4.medagent.mask.s1.failed}{0}
\setR{v4.medagent.mask.s1.gated}{0.00}
\setR{v4.medagent.mask.s1.inval}{0.57}
\setR{v4.medagent.mask.s1.invprop}{0.00}
\setR{v4.medagent.mask.s1.menu}{0.00}
\setR{v4.medagent.mask.s1.n}{200}
\setR{v4.medagent.mask.s1.ni}{no}
\setR{v4.medagent.mask.s1.parsefail}{0.04}
\setR{v4.medagent.mask.s1.pholm}{\ensuremath{<}0.001}
\setR{v4.medagent.mask.s1.pmcn}{\ensuremath{<}0.001}
\setR{v4.medagent.mask.s1.r1}{0.00}
\setR{v4.medagent.mask.s1.r2}{0.00}
\setR{v4.medagent.mask.s1.r3}{0.00}
\setR{v4.medagent.mask.s1.r4}{0.00}
\setR{v4.medagent.mask.s1.rcalls}{0.0}
\setR{v4.medagent.mask.s1.readn}{0.00}
\setR{v4.medagent.mask.s1.readobs}{0.00}
\setR{v4.medagent.mask.s1.rerr}{0.00}
\setR{v4.medagent.mask.s1.rfuzzy}{0.00}
\setR{v4.medagent.mask.s1.rtok}{0.0}
\setR{v4.medagent.mask.s1.score}{42.0}
\setR{v4.medagent.mask.s1.sig}{$^{-}$}
\setR{v4.medagent.mask.s1.steps}{3.5}
\setR{v4.medagent.mask.s1.stok}{0.0}
\setR{v4.medagent.mask.s1.succ}{42.0}
\setR{v4.medagent.mask.s1.succ_hi}{49.0}
\setR{v4.medagent.mask.s1.succ_lo}{35.5}
\setR{v4.medagent.mask.s1.timeout}{15}
\setR{v4.medagent.mask.s1.tok}{13.5}
\setR{v4.medagent.mask.s1.utok}{9.8}
\setR{v4.medagent.mask.s1.wall}{69.9}
\setR{v4.medagent.mask.s1.wtok}{14.0}
\setR{v4.medagent.mask.s2.calls}{4.6}
\setR{v4.medagent.mask.s2.cards}{0.00}
\setR{v4.medagent.mask.s2.ci}{7.0}
\setR{v4.medagent.mask.s2.complete}{yes}
\setR{v4.medagent.mask.s2.ctok}{3.8}
\setR{v4.medagent.mask.s2.dcallsp}{+25.3}
\setR{v4.medagent.mask.s2.dcallsp_hi}{+31.5}
\setR{v4.medagent.mask.s2.dcallsp_lo}{+19.4}
\setR{v4.medagent.mask.s2.ddtokp}{+34.9}
\setR{v4.medagent.mask.s2.ddtokp_hi}{+46.6}
\setR{v4.medagent.mask.s2.ddtokp_lo}{+24.0}
\setR{v4.medagent.mask.s2.drops}{0.00}
\setR{v4.medagent.mask.s2.dstepsp}{+35.5}
\setR{v4.medagent.mask.s2.dstepsp_hi}{+43.9}
\setR{v4.medagent.mask.s2.dstepsp_lo}{+27.4}
\setR{v4.medagent.mask.s2.dsucc}{\ensuremath{-}17.5}
\setR{v4.medagent.mask.s2.dsucc_hi}{\ensuremath{-}10.5}
\setR{v4.medagent.mask.s2.dsucc_lo}{\ensuremath{-}25.0}
\setR{v4.medagent.mask.s2.dtok}{0.49}
\setR{v4.medagent.mask.s2.dtokp}{\ensuremath{-}25.6}
\setR{v4.medagent.mask.s2.dtokp_hi}{\ensuremath{-}17.4}
\setR{v4.medagent.mask.s2.dtokp_lo}{\ensuremath{-}33.2}
\setR{v4.medagent.mask.s2.dutokp}{\ensuremath{-}37.0}
\setR{v4.medagent.mask.s2.dutokp_hi}{\ensuremath{-}28.3}
\setR{v4.medagent.mask.s2.dutokp_lo}{\ensuremath{-}44.7}
\setR{v4.medagent.mask.s2.dwtokp}{\ensuremath{-}24.4}
\setR{v4.medagent.mask.s2.dwtokp_hi}{\ensuremath{-}16.2}
\setR{v4.medagent.mask.s2.dwtokp_lo}{\ensuremath{-}32.0}
\setR{v4.medagent.mask.s2.failed}{0}
\setR{v4.medagent.mask.s2.gated}{0.00}
\setR{v4.medagent.mask.s2.inval}{0.49}
\setR{v4.medagent.mask.s2.invprop}{0.00}
\setR{v4.medagent.mask.s2.menu}{0.00}
\setR{v4.medagent.mask.s2.n}{200}
\setR{v4.medagent.mask.s2.ni}{no}
\setR{v4.medagent.mask.s2.parsefail}{0.02}
\setR{v4.medagent.mask.s2.pholm}{\ensuremath{<}0.001}
\setR{v4.medagent.mask.s2.pmcn}{\ensuremath{<}0.001}
\setR{v4.medagent.mask.s2.r1}{0.00}
\setR{v4.medagent.mask.s2.r2}{0.00}
\setR{v4.medagent.mask.s2.r3}{0.00}
\setR{v4.medagent.mask.s2.r4}{0.00}
\setR{v4.medagent.mask.s2.rcalls}{0.0}
\setR{v4.medagent.mask.s2.readn}{0.00}
\setR{v4.medagent.mask.s2.readobs}{0.00}
\setR{v4.medagent.mask.s2.rerr}{0.00}
\setR{v4.medagent.mask.s2.rfuzzy}{0.00}
\setR{v4.medagent.mask.s2.rtok}{0.0}
\setR{v4.medagent.mask.s2.score}{44.0}
\setR{v4.medagent.mask.s2.sig}{$^{-}$}
\setR{v4.medagent.mask.s2.steps}{3.6}
\setR{v4.medagent.mask.s2.stok}{0.0}
\setR{v4.medagent.mask.s2.succ}{44.0}
\setR{v4.medagent.mask.s2.succ_hi}{51.0}
\setR{v4.medagent.mask.s2.succ_lo}{37.0}
\setR{v4.medagent.mask.s2.timeout}{16}
\setR{v4.medagent.mask.s2.tok}{13.3}
\setR{v4.medagent.mask.s2.utok}{9.5}
\setR{v4.medagent.mask.s2.wall}{60.1}
\setR{v4.medagent.mask.s2.wtok}{13.8}
\setR{v4.medagent.mask_vs_itr.s0.dcallsp}{+32.7}
\setR{v4.medagent.mask_vs_itr.s0.dcallsp_hi}{+39.8}
\setR{v4.medagent.mask_vs_itr.s0.dcallsp_lo}{+25.8}
\setR{v4.medagent.mask_vs_itr.s0.dsucc}{\ensuremath{-}13.0}
\setR{v4.medagent.mask_vs_itr.s0.dsucc_hi}{\ensuremath{-}6.0}
\setR{v4.medagent.mask_vs_itr.s0.dsucc_lo}{\ensuremath{-}20.0}
\setR{v4.medagent.mask_vs_itr.s0.dtokp}{+14.3}
\setR{v4.medagent.mask_vs_itr.s0.dtokp_hi}{+26.9}
\setR{v4.medagent.mask_vs_itr.s0.dtokp_lo}{+3.7}
\setR{v4.medagent.mask_vs_itr.s0.n}{200}
\setR{v4.medagent.mask_vs_itr.s0.nsucc}{91}
\setR{v4.medagent.mask_vs_itr.s0.nsucc_itr}{117}
\setR{v4.medagent.never.cat.n_task1}{20}
\setR{v4.medagent.never.cat.n_task10}{20}
\setR{v4.medagent.never.cat.n_task2}{20}
\setR{v4.medagent.never.cat.n_task3}{20}
\setR{v4.medagent.never.cat.n_task4}{20}
\setR{v4.medagent.never.cat.n_task5}{20}
\setR{v4.medagent.never.cat.n_task6}{20}
\setR{v4.medagent.never.cat.n_task7}{20}
\setR{v4.medagent.never.cat.n_task8}{20}
\setR{v4.medagent.never.cat.n_task9}{20}
\setR{v4.medagent.never.cat.succ_task1}{100.0}
\setR{v4.medagent.never.cat.succ_task10}{0.0}
\setR{v4.medagent.never.cat.succ_task2}{100.0}
\setR{v4.medagent.never.cat.succ_task3}{100.0}
\setR{v4.medagent.never.cat.succ_task4}{75.0}
\setR{v4.medagent.never.cat.succ_task5}{78.3}
\setR{v4.medagent.never.cat.succ_task6}{56.7}
\setR{v4.medagent.never.cat.succ_task7}{0.0}
\setR{v4.medagent.never.cat.succ_task8}{0.0}
\setR{v4.medagent.never.cat.succ_task9}{70.0}
\setR{v4.medagent.never.lat.cachehit}{93}
\setR{v4.medagent.never.lat.decode}{1650}
\setR{v4.medagent.never.lat.env}{12}
\setR{v4.medagent.never.lat.latcalls}{3.5}
\setR{v4.medagent.never.lat.latn}{10}
\setR{v4.medagent.never.lat.latp50}{4.2}
\setR{v4.medagent.never.lat.latp95}{8.8}
\setR{v4.medagent.never.lat.latsteps}{25}
\setR{v4.medagent.never.lat.latsucc}{60}
\setR{v4.medagent.never.lat.latx}{0.79}
\setR{v4.medagent.never.lat.mem}{33.4}
\setR{v4.medagent.never.lat.other}{101}
\setR{v4.medagent.never.lat.prefill}{96}
\setR{v4.medagent.never.lat.reader}{79}
\setR{v4.medagent.never.lat.stepp50}{1.60}
\setR{v4.medagent.never.lat.stepp95}{3.79}
\setR{v4.medagent.never.mean.calls}{3.4}
\setR{v4.medagent.never.mean.cards}{0.88}
\setR{v4.medagent.never.mean.ci}{6.8}
\setR{v4.medagent.never.mean.complete}{yes}
\setR{v4.medagent.never.mean.ctok}{3.5}
\setR{v4.medagent.never.mean.dcallsp}{\ensuremath{-}6.5}
\setR{v4.medagent.never.mean.dcallsp_hi}{\ensuremath{-}3.6}
\setR{v4.medagent.never.mean.dcallsp_lo}{\ensuremath{-}9.2}
\setR{v4.medagent.never.mean.ddtokp}{\ensuremath{-}10.3}
\setR{v4.medagent.never.mean.ddtokp_hi}{\ensuremath{-}2.8}
\setR{v4.medagent.never.mean.ddtokp_lo}{\ensuremath{-}16.7}
\setR{v4.medagent.never.mean.drops}{0.00}
\setR{v4.medagent.never.mean.dstepsp}{\ensuremath{-}8.8}
\setR{v4.medagent.never.mean.dstepsp_hi}{\ensuremath{-}5.3}
\setR{v4.medagent.never.mean.dstepsp_lo}{\ensuremath{-}12.1}
\setR{v4.medagent.never.mean.dsucc}{\ensuremath{-}2.5}
\setR{v4.medagent.never.mean.dsucc_hi}{+0.7}
\setR{v4.medagent.never.mean.dsucc_lo}{\ensuremath{-}5.7}
\setR{v4.medagent.never.mean.dtok}{0.32}
\setR{v4.medagent.never.mean.dtokp}{\ensuremath{-}32.2}
\setR{v4.medagent.never.mean.dtokp_hi}{\ensuremath{-}26.4}
\setR{v4.medagent.never.mean.dtokp_lo}{\ensuremath{-}37.8}
\setR{v4.medagent.never.mean.dutokp}{\ensuremath{-}43.0}
\setR{v4.medagent.never.mean.dutokp_hi}{\ensuremath{-}37.3}
\setR{v4.medagent.never.mean.dutokp_lo}{\ensuremath{-}48.4}
\setR{v4.medagent.never.mean.dwtokp}{\ensuremath{-}27.0}
\setR{v4.medagent.never.mean.dwtokp_hi}{\ensuremath{-}21.1}
\setR{v4.medagent.never.mean.dwtokp_lo}{\ensuremath{-}32.7}
\setR{v4.medagent.never.mean.failed}{0}
\setR{v4.medagent.never.mean.gated}{0.88}
\setR{v4.medagent.never.mean.inval}{0.00}
\setR{v4.medagent.never.mean.invprop}{0.33}
\setR{v4.medagent.never.mean.menu}{0.00}
\setR{v4.medagent.never.mean.n}{200}
\setR{v4.medagent.never.mean.ni}{no}
\setR{v4.medagent.never.mean.parsefail}{0.01}
\setR{v4.medagent.never.mean.pholm}{1.000}
\setR{v4.medagent.never.mean.pmcn}{0.267}
\setR{v4.medagent.never.mean.r1}{0.33}
\setR{v4.medagent.never.mean.r2}{0.00}
\setR{v4.medagent.never.mean.r3}{0.00}
\setR{v4.medagent.never.mean.r4}{0.00}
\setR{v4.medagent.never.mean.rcalls}{0.9}
\setR{v4.medagent.never.mean.read}{0}
\setR{v4.medagent.never.mean.readn}{0.00}
\setR{v4.medagent.never.mean.readobs}{0.00}
\setR{v4.medagent.never.mean.rerr}{0.00}
\setR{v4.medagent.never.mean.rfuzzy}{0.00}
\setR{v4.medagent.never.mean.rtok}{4.1}
\setR{v4.medagent.never.mean.score}{58.0}
\setR{v4.medagent.never.mean.sig}{}
\setR{v4.medagent.never.mean.steps}{2.4}
\setR{v4.medagent.never.mean.stok}{0.0}
\setR{v4.medagent.never.mean.succ}{58.0}
\setR{v4.medagent.never.mean.succ_hi}{64.8}
\setR{v4.medagent.never.mean.succ_lo}{51.2}
\setR{v4.medagent.never.mean.timeout}{0}
\setR{v4.medagent.never.mean.tok}{12.1}
\setR{v4.medagent.never.mean.utok}{8.6}
\setR{v4.medagent.never.mean.wall}{77.3}
\setR{v4.medagent.never.mean.wtok}{13.3}
\setR{v4.medagent.never.s0.calls}{3.4}
\setR{v4.medagent.never.s0.cards}{0.87}
\setR{v4.medagent.never.s0.ci}{7.0}
\setR{v4.medagent.never.s0.complete}{yes}
\setR{v4.medagent.never.s0.ctok}{3.4}
\setR{v4.medagent.never.s0.dcallsp}{\ensuremath{-}7.1}
\setR{v4.medagent.never.s0.dcallsp_hi}{\ensuremath{-}4.0}
\setR{v4.medagent.never.s0.dcallsp_lo}{\ensuremath{-}9.9}
\setR{v4.medagent.never.s0.ddtokp}{\ensuremath{-}11.8}
\setR{v4.medagent.never.s0.ddtokp_hi}{\ensuremath{-}3.7}
\setR{v4.medagent.never.s0.ddtokp_lo}{\ensuremath{-}18.7}
\setR{v4.medagent.never.s0.drops}{0.00}
\setR{v4.medagent.never.s0.dstepsp}{\ensuremath{-}9.2}
\setR{v4.medagent.never.s0.dstepsp_hi}{\ensuremath{-}5.5}
\setR{v4.medagent.never.s0.dstepsp_lo}{\ensuremath{-}12.8}
\setR{v4.medagent.never.s0.dsucc}{\ensuremath{-}3.5}
\setR{v4.medagent.never.s0.dsucc_hi}{+0.5}
\setR{v4.medagent.never.s0.dsucc_lo}{\ensuremath{-}7.5}
\setR{v4.medagent.never.s0.dtok}{0.32}
\setR{v4.medagent.never.s0.dtokp}{\ensuremath{-}32.7}
\setR{v4.medagent.never.s0.dtokp_hi}{\ensuremath{-}26.5}
\setR{v4.medagent.never.s0.dtokp_lo}{\ensuremath{-}38.8}
\setR{v4.medagent.never.s0.dutokp}{\ensuremath{-}42.6}
\setR{v4.medagent.never.s0.dutokp_hi}{\ensuremath{-}36.3}
\setR{v4.medagent.never.s0.dutokp_lo}{\ensuremath{-}48.6}
\setR{v4.medagent.never.s0.dwtokp}{\ensuremath{-}27.7}
\setR{v4.medagent.never.s0.dwtokp_hi}{\ensuremath{-}21.4}
\setR{v4.medagent.never.s0.dwtokp_lo}{\ensuremath{-}33.9}
\setR{v4.medagent.never.s0.failed}{0}
\setR{v4.medagent.never.s0.gated}{0.87}
\setR{v4.medagent.never.s0.inval}{0.00}
\setR{v4.medagent.never.s0.invprop}{0.33}
\setR{v4.medagent.never.s0.menu}{0.00}
\setR{v4.medagent.never.s0.n}{200}
\setR{v4.medagent.never.s0.ni}{no}
\setR{v4.medagent.never.s0.parsefail}{0.01}
\setR{v4.medagent.never.s0.pholm}{0.143}
\setR{v4.medagent.never.s0.pmcn}{0.143}
\setR{v4.medagent.never.s0.r1}{0.33}
\setR{v4.medagent.never.s0.r2}{0.00}
\setR{v4.medagent.never.s0.r3}{0.00}
\setR{v4.medagent.never.s0.r4}{0.00}
\setR{v4.medagent.never.s0.rcalls}{0.9}
\setR{v4.medagent.never.s0.read}{0}
\setR{v4.medagent.never.s0.readn}{0.00}
\setR{v4.medagent.never.s0.readobs}{0.00}
\setR{v4.medagent.never.s0.rerr}{0.00}
\setR{v4.medagent.never.s0.rfuzzy}{0.00}
\setR{v4.medagent.never.s0.rtok}{4.0}
\setR{v4.medagent.never.s0.score}{58.0}
\setR{v4.medagent.never.s0.sig}{}
\setR{v4.medagent.never.s0.steps}{2.4}
\setR{v4.medagent.never.s0.stok}{0.0}
\setR{v4.medagent.never.s0.succ}{58.0}
\setR{v4.medagent.never.s0.succ_hi}{65.0}
\setR{v4.medagent.never.s0.succ_lo}{51.0}
\setR{v4.medagent.never.s0.timeout}{0}
\setR{v4.medagent.never.s0.tok}{12.0}
\setR{v4.medagent.never.s0.utok}{8.7}
\setR{v4.medagent.never.s0.wall}{69.7}
\setR{v4.medagent.never.s0.wtok}{13.2}
\setR{v4.medagent.never.s1.calls}{3.5}
\setR{v4.medagent.never.s1.cards}{0.94}
\setR{v4.medagent.never.s1.ci}{7.0}
\setR{v4.medagent.never.s1.complete}{yes}
\setR{v4.medagent.never.s1.ctok}{4.5}
\setR{v4.medagent.never.s1.dcallsp}{\ensuremath{-}4.9}
\setR{v4.medagent.never.s1.dcallsp_hi}{\ensuremath{-}0.4}
\setR{v4.medagent.never.s1.dcallsp_lo}{\ensuremath{-}8.8}
\setR{v4.medagent.never.s1.ddtokp}{\ensuremath{-}7.1}
\setR{v4.medagent.never.s1.ddtokp_hi}{+5.7}
\setR{v4.medagent.never.s1.ddtokp_lo}{\ensuremath{-}16.8}
\setR{v4.medagent.never.s1.drops}{0.00}
\setR{v4.medagent.never.s1.dstepsp}{\ensuremath{-}6.8}
\setR{v4.medagent.never.s1.dstepsp_hi}{\ensuremath{-}1.5}
\setR{v4.medagent.never.s1.dstepsp_lo}{\ensuremath{-}11.5}
\setR{v4.medagent.never.s1.dsucc}{\ensuremath{-}5.0}
\setR{v4.medagent.never.s1.dsucc_hi}{\ensuremath{-}1.0}
\setR{v4.medagent.never.s1.dsucc_lo}{\ensuremath{-}9.0}
\setR{v4.medagent.never.s1.dtok}{0.34}
\setR{v4.medagent.never.s1.dtokp}{\ensuremath{-}29.7}
\setR{v4.medagent.never.s1.dtokp_hi}{\ensuremath{-}21.8}
\setR{v4.medagent.never.s1.dtokp_lo}{\ensuremath{-}36.8}
\setR{v4.medagent.never.s1.dutokp}{\ensuremath{-}46.8}
\setR{v4.medagent.never.s1.dutokp_hi}{\ensuremath{-}39.1}
\setR{v4.medagent.never.s1.dutokp_lo}{\ensuremath{-}53.4}
\setR{v4.medagent.never.s1.dwtokp}{\ensuremath{-}23.8}
\setR{v4.medagent.never.s1.dwtokp_hi}{\ensuremath{-}15.4}
\setR{v4.medagent.never.s1.dwtokp_lo}{\ensuremath{-}31.4}
\setR{v4.medagent.never.s1.failed}{0}
\setR{v4.medagent.never.s1.gated}{0.94}
\setR{v4.medagent.never.s1.inval}{0.00}
\setR{v4.medagent.never.s1.invprop}{0.33}
\setR{v4.medagent.never.s1.menu}{0.00}
\setR{v4.medagent.never.s1.n}{200}
\setR{v4.medagent.never.s1.ni}{no}
\setR{v4.medagent.never.s1.parsefail}{0.03}
\setR{v4.medagent.never.s1.pholm}{0.031}
\setR{v4.medagent.never.s1.pmcn}{0.031}
\setR{v4.medagent.never.s1.r1}{0.33}
\setR{v4.medagent.never.s1.r2}{0.00}
\setR{v4.medagent.never.s1.r3}{0.00}
\setR{v4.medagent.never.s1.r4}{0.00}
\setR{v4.medagent.never.s1.rcalls}{0.9}
\setR{v4.medagent.never.s1.read}{0}
\setR{v4.medagent.never.s1.readn}{0.00}
\setR{v4.medagent.never.s1.readobs}{0.00}
\setR{v4.medagent.never.s1.rerr}{0.00}
\setR{v4.medagent.never.s1.rfuzzy}{0.00}
\setR{v4.medagent.never.s1.rtok}{4.7}
\setR{v4.medagent.never.s1.score}{56.5}
\setR{v4.medagent.never.s1.sig}{$^{-}$}
\setR{v4.medagent.never.s1.steps}{2.5}
\setR{v4.medagent.never.s1.stok}{0.0}
\setR{v4.medagent.never.s1.succ}{56.5}
\setR{v4.medagent.never.s1.succ_hi}{63.5}
\setR{v4.medagent.never.s1.succ_lo}{49.5}
\setR{v4.medagent.never.s1.timeout}{2}
\setR{v4.medagent.never.s1.tok}{12.6}
\setR{v4.medagent.never.s1.utok}{8.0}
\setR{v4.medagent.never.s1.wall}{82.6}
\setR{v4.medagent.never.s1.wtok}{13.9}
\setR{v4.medagent.never.s2.calls}{3.4}
\setR{v4.medagent.never.s2.cards}{0.83}
\setR{v4.medagent.never.s2.ci}{7.0}
\setR{v4.medagent.never.s2.complete}{yes}
\setR{v4.medagent.never.s2.ctok}{2.6}
\setR{v4.medagent.never.s2.dcallsp}{\ensuremath{-}8.6}
\setR{v4.medagent.never.s2.dcallsp_hi}{\ensuremath{-}6.1}
\setR{v4.medagent.never.s2.dcallsp_lo}{\ensuremath{-}10.9}
\setR{v4.medagent.never.s2.ddtokp}{\ensuremath{-}15.5}
\setR{v4.medagent.never.s2.ddtokp_hi}{\ensuremath{-}9.1}
\setR{v4.medagent.never.s2.ddtokp_lo}{\ensuremath{-}21.3}
\setR{v4.medagent.never.s2.drops}{0.00}
\setR{v4.medagent.never.s2.dstepsp}{\ensuremath{-}11.1}
\setR{v4.medagent.never.s2.dstepsp_hi}{\ensuremath{-}8.0}
\setR{v4.medagent.never.s2.dstepsp_lo}{\ensuremath{-}14.2}
\setR{v4.medagent.never.s2.dsucc}{\ensuremath{-}2.0}
\setR{v4.medagent.never.s2.dsucc_hi}{+1.5}
\setR{v4.medagent.never.s2.dsucc_lo}{\ensuremath{-}5.5}
\setR{v4.medagent.never.s2.dtok}{0.31}
\setR{v4.medagent.never.s2.dtokp}{\ensuremath{-}34.6}
\setR{v4.medagent.never.s2.dtokp_hi}{\ensuremath{-}29.3}
\setR{v4.medagent.never.s2.dtokp_lo}{\ensuremath{-}40.1}
\setR{v4.medagent.never.s2.dutokp}{\ensuremath{-}39.9}
\setR{v4.medagent.never.s2.dutokp_hi}{\ensuremath{-}34.2}
\setR{v4.medagent.never.s2.dutokp_lo}{\ensuremath{-}45.7}
\setR{v4.medagent.never.s2.dwtokp}{\ensuremath{-}29.9}
\setR{v4.medagent.never.s2.dwtokp_hi}{\ensuremath{-}24.7}
\setR{v4.medagent.never.s2.dwtokp_lo}{\ensuremath{-}35.2}
\setR{v4.medagent.never.s2.failed}{0}
\setR{v4.medagent.never.s2.gated}{0.83}
\setR{v4.medagent.never.s2.inval}{0.00}
\setR{v4.medagent.never.s2.invprop}{0.32}
\setR{v4.medagent.never.s2.menu}{0.00}
\setR{v4.medagent.never.s2.n}{200}
\setR{v4.medagent.never.s2.ni}{no}
\setR{v4.medagent.never.s2.parsefail}{0.01}
\setR{v4.medagent.never.s2.pholm}{0.424}
\setR{v4.medagent.never.s2.pmcn}{0.424}
\setR{v4.medagent.never.s2.r1}{0.32}
\setR{v4.medagent.never.s2.r2}{0.00}
\setR{v4.medagent.never.s2.r3}{0.00}
\setR{v4.medagent.never.s2.r4}{0.00}
\setR{v4.medagent.never.s2.rcalls}{0.8}
\setR{v4.medagent.never.s2.read}{0}
\setR{v4.medagent.never.s2.readn}{0.00}
\setR{v4.medagent.never.s2.readobs}{0.00}
\setR{v4.medagent.never.s2.rerr}{0.00}
\setR{v4.medagent.never.s2.rfuzzy}{0.00}
\setR{v4.medagent.never.s2.rtok}{3.8}
\setR{v4.medagent.never.s2.score}{59.5}
\setR{v4.medagent.never.s2.sig}{}
\setR{v4.medagent.never.s2.steps}{2.4}
\setR{v4.medagent.never.s2.stok}{0.0}
\setR{v4.medagent.never.s2.succ}{59.5}
\setR{v4.medagent.never.s2.succ_hi}{66.5}
\setR{v4.medagent.never.s2.succ_lo}{52.5}
\setR{v4.medagent.never.s2.timeout}{0}
\setR{v4.medagent.never.s2.tok}{11.7}
\setR{v4.medagent.never.s2.utok}{9.1}
\setR{v4.medagent.never.s2.wall}{79.5}
\setR{v4.medagent.never.s2.wtok}{12.8}
\setR{v4.medagent.never_gemma3.cat.n_task1}{20}
\setR{v4.medagent.never_gemma3.cat.n_task10}{20}
\setR{v4.medagent.never_gemma3.cat.n_task2}{20}
\setR{v4.medagent.never_gemma3.cat.n_task3}{20}
\setR{v4.medagent.never_gemma3.cat.n_task4}{20}
\setR{v4.medagent.never_gemma3.cat.n_task5}{20}
\setR{v4.medagent.never_gemma3.cat.n_task6}{20}
\setR{v4.medagent.never_gemma3.cat.n_task7}{20}
\setR{v4.medagent.never_gemma3.cat.n_task8}{20}
\setR{v4.medagent.never_gemma3.cat.n_task9}{20}
\setR{v4.medagent.never_gemma3.cat.succ_task1}{90.0}
\setR{v4.medagent.never_gemma3.cat.succ_task10}{0.0}
\setR{v4.medagent.never_gemma3.cat.succ_task2}{70.0}
\setR{v4.medagent.never_gemma3.cat.succ_task3}{0.0}
\setR{v4.medagent.never_gemma3.cat.succ_task4}{65.0}
\setR{v4.medagent.never_gemma3.cat.succ_task5}{80.0}
\setR{v4.medagent.never_gemma3.cat.succ_task6}{25.0}
\setR{v4.medagent.never_gemma3.cat.succ_task7}{0.0}
\setR{v4.medagent.never_gemma3.cat.succ_task8}{100.0}
\setR{v4.medagent.never_gemma3.cat.succ_task9}{0.0}
\setR{v4.medagent.never_gemma3.s0.calls}{3.8}
\setR{v4.medagent.never_gemma3.s0.cards}{0.80}
\setR{v4.medagent.never_gemma3.s0.ci}{6.8}
\setR{v4.medagent.never_gemma3.s0.complete}{yes}
\setR{v4.medagent.never_gemma3.s0.ctok}{10.2}
\setR{v4.medagent.never_gemma3.s0.dcallsp}{+1.1}
\setR{v4.medagent.never_gemma3.s0.dcallsp_hi}{+4.7}
\setR{v4.medagent.never_gemma3.s0.dcallsp_lo}{\ensuremath{-}2.4}
\setR{v4.medagent.never_gemma3.s0.ddtokp}{\ensuremath{-}1.2}
\setR{v4.medagent.never_gemma3.s0.ddtokp_hi}{+9.2}
\setR{v4.medagent.never_gemma3.s0.ddtokp_lo}{\ensuremath{-}11.0}
\setR{v4.medagent.never_gemma3.s0.drops}{0.00}
\setR{v4.medagent.never_gemma3.s0.dstepsp}{+1.4}
\setR{v4.medagent.never_gemma3.s0.dstepsp_hi}{+6.4}
\setR{v4.medagent.never_gemma3.s0.dstepsp_lo}{\ensuremath{-}3.3}
\setR{v4.medagent.never_gemma3.s0.dsucc}{\ensuremath{-}7.0}
\setR{v4.medagent.never_gemma3.s0.dsucc_hi}{\ensuremath{-}3.8}
\setR{v4.medagent.never_gemma3.s0.dsucc_lo}{\ensuremath{-}10.5}
\setR{v4.medagent.never_gemma3.s0.dtok}{0.35}
\setR{v4.medagent.never_gemma3.s0.dtokp}{\ensuremath{-}17.5}
\setR{v4.medagent.never_gemma3.s0.dtokp_hi}{\ensuremath{-}9.5}
\setR{v4.medagent.never_gemma3.s0.dtokp_lo}{\ensuremath{-}25.2}
\setR{v4.medagent.never_gemma3.s0.dutokp}{\ensuremath{-}49.2}
\setR{v4.medagent.never_gemma3.s0.dutokp_hi}{\ensuremath{-}43.7}
\setR{v4.medagent.never_gemma3.s0.dutokp_lo}{\ensuremath{-}54.4}
\setR{v4.medagent.never_gemma3.s0.dwtokp}{\ensuremath{-}15.5}
\setR{v4.medagent.never_gemma3.s0.dwtokp_hi}{\ensuremath{-}7.6}
\setR{v4.medagent.never_gemma3.s0.dwtokp_lo}{\ensuremath{-}23.3}
\setR{v4.medagent.never_gemma3.s0.failed}{0}
\setR{v4.medagent.never_gemma3.s0.gated}{0.80}
\setR{v4.medagent.never_gemma3.s0.inval}{0.33}
\setR{v4.medagent.never_gemma3.s0.invprop}{0.33}
\setR{v4.medagent.never_gemma3.s0.menu}{0.00}
\setR{v4.medagent.never_gemma3.s0.n}{200}
\setR{v4.medagent.never_gemma3.s0.ni}{no}
\setR{v4.medagent.never_gemma3.s0.parsefail}{0.00}
\setR{v4.medagent.never_gemma3.s0.pholm}{\ensuremath{<}0.001}
\setR{v4.medagent.never_gemma3.s0.pmcn}{\ensuremath{<}0.001}
\setR{v4.medagent.never_gemma3.s0.r1}{0.01}
\setR{v4.medagent.never_gemma3.s0.r2}{0.00}
\setR{v4.medagent.never_gemma3.s0.r3}{0.09}
\setR{v4.medagent.never_gemma3.s0.r4}{0.23}
\setR{v4.medagent.never_gemma3.s0.rcalls}{0.8}
\setR{v4.medagent.never_gemma3.s0.read}{0}
\setR{v4.medagent.never_gemma3.s0.readn}{0.00}
\setR{v4.medagent.never_gemma3.s0.readobs}{0.00}
\setR{v4.medagent.never_gemma3.s0.rerr}{0.00}
\setR{v4.medagent.never_gemma3.s0.rfuzzy}{0.00}
\setR{v4.medagent.never_gemma3.s0.rtok}{1.8}
\setR{v4.medagent.never_gemma3.s0.score}{43.0}
\setR{v4.medagent.never_gemma3.s0.sig}{$^{-}$}
\setR{v4.medagent.never_gemma3.s0.steps}{2.8}
\setR{v4.medagent.never_gemma3.s0.stok}{0.0}
\setR{v4.medagent.never_gemma3.s0.succ}{43.0}
\setR{v4.medagent.never_gemma3.s0.succ_hi}{50.0}
\setR{v4.medagent.never_gemma3.s0.succ_lo}{36.5}
\setR{v4.medagent.never_gemma3.s0.timeout}{4}
\setR{v4.medagent.never_gemma3.s0.tok}{14.2}
\setR{v4.medagent.never_gemma3.s0.utok}{4.0}
\setR{v4.medagent.never_gemma3.s0.wall}{10.1}
\setR{v4.medagent.never_gemma3.s0.wtok}{14.9}
\setR{v4.medagent.never_llama31.cat.n_task1}{20}
\setR{v4.medagent.never_llama31.cat.n_task10}{20}
\setR{v4.medagent.never_llama31.cat.n_task2}{20}
\setR{v4.medagent.never_llama31.cat.n_task3}{20}
\setR{v4.medagent.never_llama31.cat.n_task4}{20}
\setR{v4.medagent.never_llama31.cat.n_task5}{20}
\setR{v4.medagent.never_llama31.cat.n_task6}{20}
\setR{v4.medagent.never_llama31.cat.n_task7}{20}
\setR{v4.medagent.never_llama31.cat.n_task8}{20}
\setR{v4.medagent.never_llama31.cat.n_task9}{20}
\setR{v4.medagent.never_llama31.cat.succ_task1}{60.0}
\setR{v4.medagent.never_llama31.cat.succ_task10}{0.0}
\setR{v4.medagent.never_llama31.cat.succ_task2}{0.0}
\setR{v4.medagent.never_llama31.cat.succ_task3}{0.0}
\setR{v4.medagent.never_llama31.cat.succ_task4}{15.0}
\setR{v4.medagent.never_llama31.cat.succ_task5}{50.0}
\setR{v4.medagent.never_llama31.cat.succ_task6}{5.0}
\setR{v4.medagent.never_llama31.cat.succ_task7}{0.0}
\setR{v4.medagent.never_llama31.cat.succ_task8}{100.0}
\setR{v4.medagent.never_llama31.cat.succ_task9}{35.0}
\setR{v4.medagent.never_llama31.s0.calls}{5.7}
\setR{v4.medagent.never_llama31.s0.cards}{2.59}
\setR{v4.medagent.never_llama31.s0.ci}{6.2}
\setR{v4.medagent.never_llama31.s0.complete}{yes}
\setR{v4.medagent.never_llama31.s0.ctok}{19.8}
\setR{v4.medagent.never_llama31.s0.dcallsp}{+21.6}
\setR{v4.medagent.never_llama31.s0.dcallsp_hi}{+30.1}
\setR{v4.medagent.never_llama31.s0.dcallsp_lo}{+13.9}
\setR{v4.medagent.never_llama31.s0.ddtokp}{+30.4}
\setR{v4.medagent.never_llama31.s0.ddtokp_hi}{+45.2}
\setR{v4.medagent.never_llama31.s0.ddtokp_lo}{+17.1}
\setR{v4.medagent.never_llama31.s0.drops}{0.00}
\setR{v4.medagent.never_llama31.s0.dstepsp}{+17.0}
\setR{v4.medagent.never_llama31.s0.dstepsp_hi}{+25.8}
\setR{v4.medagent.never_llama31.s0.dstepsp_lo}{+8.8}
\setR{v4.medagent.never_llama31.s0.dsucc}{+1.2}
\setR{v4.medagent.never_llama31.s0.dsucc_hi}{+6.0}
\setR{v4.medagent.never_llama31.s0.dsucc_lo}{\ensuremath{-}3.3}
\setR{v4.medagent.never_llama31.s0.dtok}{0.48}
\setR{v4.medagent.never_llama31.s0.dtokp}{\ensuremath{-}20.9}
\setR{v4.medagent.never_llama31.s0.dtokp_hi}{\ensuremath{-}10.0}
\setR{v4.medagent.never_llama31.s0.dtokp_lo}{\ensuremath{-}30.1}
\setR{v4.medagent.never_llama31.s0.dutokp}{\ensuremath{-}79.6}
\setR{v4.medagent.never_llama31.s0.dutokp_hi}{\ensuremath{-}76.7}
\setR{v4.medagent.never_llama31.s0.dutokp_lo}{\ensuremath{-}82.1}
\setR{v4.medagent.never_llama31.s0.dwtokp}{\ensuremath{-}15.9}
\setR{v4.medagent.never_llama31.s0.dwtokp_hi}{\ensuremath{-}4.6}
\setR{v4.medagent.never_llama31.s0.dwtokp_lo}{\ensuremath{-}25.5}
\setR{v4.medagent.never_llama31.s0.failed}{0}
\setR{v4.medagent.never_llama31.s0.gated}{2.59}
\setR{v4.medagent.never_llama31.s0.inval}{0.12}
\setR{v4.medagent.never_llama31.s0.invprop}{0.12}
\setR{v4.medagent.never_llama31.s0.menu}{0.00}
\setR{v4.medagent.never_llama31.s0.n}{200}
\setR{v4.medagent.never_llama31.s0.ni}{no}
\setR{v4.medagent.never_llama31.s0.parsefail}{0.01}
\setR{v4.medagent.never_llama31.s0.pholm}{0.572}
\setR{v4.medagent.never_llama31.s0.pmcn}{0.572}
\setR{v4.medagent.never_llama31.s0.r1}{0.00}
\setR{v4.medagent.never_llama31.s0.r2}{0.00}
\setR{v4.medagent.never_llama31.s0.r3}{0.07}
\setR{v4.medagent.never_llama31.s0.r4}{0.04}
\setR{v4.medagent.never_llama31.s0.rcalls}{2.6}
\setR{v4.medagent.never_llama31.s0.read}{0}
\setR{v4.medagent.never_llama31.s0.readn}{0.00}
\setR{v4.medagent.never_llama31.s0.readobs}{0.00}
\setR{v4.medagent.never_llama31.s0.rerr}{0.00}
\setR{v4.medagent.never_llama31.s0.rfuzzy}{0.00}
\setR{v4.medagent.never_llama31.s0.rtok}{5.6}
\setR{v4.medagent.never_llama31.s0.score}{26.5}
\setR{v4.medagent.never_llama31.s0.sig}{}
\setR{v4.medagent.never_llama31.s0.steps}{4.2}
\setR{v4.medagent.never_llama31.s0.stok}{0.0}
\setR{v4.medagent.never_llama31.s0.succ}{26.5}
\setR{v4.medagent.never_llama31.s0.succ_hi}{33.0}
\setR{v4.medagent.never_llama31.s0.succ_lo}{20.5}
\setR{v4.medagent.never_llama31.s0.timeout}{14}
\setR{v4.medagent.never_llama31.s0.tok}{23.6}
\setR{v4.medagent.never_llama31.s0.utok}{3.8}
\setR{v4.medagent.never_llama31.s0.wall}{14.3}
\setR{v4.medagent.never_llama31.s0.wtok}{25.4}
\setR{v4.medagent.never_phi4mini.cat.n_task1}{20}
\setR{v4.medagent.never_phi4mini.cat.n_task10}{20}
\setR{v4.medagent.never_phi4mini.cat.n_task2}{20}
\setR{v4.medagent.never_phi4mini.cat.n_task3}{20}
\setR{v4.medagent.never_phi4mini.cat.n_task4}{20}
\setR{v4.medagent.never_phi4mini.cat.n_task5}{20}
\setR{v4.medagent.never_phi4mini.cat.n_task6}{20}
\setR{v4.medagent.never_phi4mini.cat.n_task7}{20}
\setR{v4.medagent.never_phi4mini.cat.n_task8}{20}
\setR{v4.medagent.never_phi4mini.cat.n_task9}{20}
\setR{v4.medagent.never_phi4mini.cat.succ_task1}{50.0}
\setR{v4.medagent.never_phi4mini.cat.succ_task10}{20.0}
\setR{v4.medagent.never_phi4mini.cat.succ_task2}{10.0}
\setR{v4.medagent.never_phi4mini.cat.succ_task3}{0.0}
\setR{v4.medagent.never_phi4mini.cat.succ_task4}{20.0}
\setR{v4.medagent.never_phi4mini.cat.succ_task5}{75.0}
\setR{v4.medagent.never_phi4mini.cat.succ_task6}{5.0}
\setR{v4.medagent.never_phi4mini.cat.succ_task7}{0.0}
\setR{v4.medagent.never_phi4mini.cat.succ_task8}{0.0}
\setR{v4.medagent.never_phi4mini.cat.succ_task9}{5.0}
\setR{v4.medagent.never_phi4mini.s0.calls}{5.3}
\setR{v4.medagent.never_phi4mini.s0.cards}{1.29}
\setR{v4.medagent.never_phi4mini.s0.ci}{5.5}
\setR{v4.medagent.never_phi4mini.s0.complete}{yes}
\setR{v4.medagent.never_phi4mini.s0.ctok}{17.1}
\setR{v4.medagent.never_phi4mini.s0.dcallsp}{+10.2}
\setR{v4.medagent.never_phi4mini.s0.dcallsp_hi}{+16.8}
\setR{v4.medagent.never_phi4mini.s0.dcallsp_lo}{+4.2}
\setR{v4.medagent.never_phi4mini.s0.ddtokp}{+3.2}
\setR{v4.medagent.never_phi4mini.s0.ddtokp_hi}{+16.7}
\setR{v4.medagent.never_phi4mini.s0.ddtokp_lo}{\ensuremath{-}9.0}
\setR{v4.medagent.never_phi4mini.s0.drops}{0.00}
\setR{v4.medagent.never_phi4mini.s0.dstepsp}{+12.3}
\setR{v4.medagent.never_phi4mini.s0.dstepsp_hi}{+20.3}
\setR{v4.medagent.never_phi4mini.s0.dstepsp_lo}{+5.0}
\setR{v4.medagent.never_phi4mini.s0.dsucc}{\ensuremath{-}1.5}
\setR{v4.medagent.never_phi4mini.s0.dsucc_hi}{+2.3}
\setR{v4.medagent.never_phi4mini.s0.dsucc_lo}{\ensuremath{-}5.5}
\setR{v4.medagent.never_phi4mini.s0.dtok}{0.53}
\setR{v4.medagent.never_phi4mini.s0.dtokp}{\ensuremath{-}5.9}
\setR{v4.medagent.never_phi4mini.s0.dtokp_hi}{+3.2}
\setR{v4.medagent.never_phi4mini.s0.dtokp_lo}{\ensuremath{-}13.9}
\setR{v4.medagent.never_phi4mini.s0.dutokp}{\ensuremath{-}45.8}
\setR{v4.medagent.never_phi4mini.s0.dutokp_hi}{\ensuremath{-}39.7}
\setR{v4.medagent.never_phi4mini.s0.dutokp_lo}{\ensuremath{-}51.0}
\setR{v4.medagent.never_phi4mini.s0.dwtokp}{+4.1}
\setR{v4.medagent.never_phi4mini.s0.dwtokp_hi}{+13.6}
\setR{v4.medagent.never_phi4mini.s0.dwtokp_lo}{\ensuremath{-}4.5}
\setR{v4.medagent.never_phi4mini.s0.failed}{0}
\setR{v4.medagent.never_phi4mini.s0.gated}{1.29}
\setR{v4.medagent.never_phi4mini.s0.inval}{1.30}
\setR{v4.medagent.never_phi4mini.s0.invprop}{1.26}
\setR{v4.medagent.never_phi4mini.s0.menu}{0.00}
\setR{v4.medagent.never_phi4mini.s0.n}{200}
\setR{v4.medagent.never_phi4mini.s0.ni}{no}
\setR{v4.medagent.never_phi4mini.s0.parsefail}{0.00}
\setR{v4.medagent.never_phi4mini.s0.pholm}{0.383}
\setR{v4.medagent.never_phi4mini.s0.pmcn}{0.383}
\setR{v4.medagent.never_phi4mini.s0.r1}{0.00}
\setR{v4.medagent.never_phi4mini.s0.r2}{0.00}
\setR{v4.medagent.never_phi4mini.s0.r3}{0.37}
\setR{v4.medagent.never_phi4mini.s0.r4}{0.90}
\setR{v4.medagent.never_phi4mini.s0.rcalls}{1.3}
\setR{v4.medagent.never_phi4mini.s0.read}{0}
\setR{v4.medagent.never_phi4mini.s0.readn}{0.00}
\setR{v4.medagent.never_phi4mini.s0.readobs}{0.00}
\setR{v4.medagent.never_phi4mini.s0.rerr}{0.00}
\setR{v4.medagent.never_phi4mini.s0.rfuzzy}{0.00}
\setR{v4.medagent.never_phi4mini.s0.rtok}{4.6}
\setR{v4.medagent.never_phi4mini.s0.score}{18.5}
\setR{v4.medagent.never_phi4mini.s0.sig}{}
\setR{v4.medagent.never_phi4mini.s0.steps}{4.3}
\setR{v4.medagent.never_phi4mini.s0.stok}{0.0}
\setR{v4.medagent.never_phi4mini.s0.succ}{18.5}
\setR{v4.medagent.never_phi4mini.s0.succ_hi}{24.0}
\setR{v4.medagent.never_phi4mini.s0.succ_lo}{13.0}
\setR{v4.medagent.never_phi4mini.s0.timeout}{25}
\setR{v4.medagent.never_phi4mini.s0.tok}{21.3}
\setR{v4.medagent.never_phi4mini.s0.utok}{4.1}
\setR{v4.medagent.never_phi4mini.s0.wall}{17.2}
\setR{v4.medagent.never_phi4mini.s0.wtok}{24.1}
\setR{v4.medagent.never_vs_itr.s0.dcallsp}{+0.9}
\setR{v4.medagent.never_vs_itr.s0.dcallsp_hi}{+3.7}
\setR{v4.medagent.never_vs_itr.s0.dcallsp_lo}{\ensuremath{-}1.7}
\setR{v4.medagent.never_vs_itr.s0.dsucc}{\ensuremath{-}0.5}
\setR{v4.medagent.never_vs_itr.s0.dsucc_hi}{+1.5}
\setR{v4.medagent.never_vs_itr.s0.dsucc_lo}{\ensuremath{-}3.0}
\setR{v4.medagent.never_vs_itr.s0.dtokp}{+1.3}
\setR{v4.medagent.never_vs_itr.s0.dtokp_hi}{+6.2}
\setR{v4.medagent.never_vs_itr.s0.dtokp_lo}{\ensuremath{-}3.1}
\setR{v4.medagent.never_vs_itr.s0.n}{200}
\setR{v4.medagent.never_vs_itr.s0.nsucc}{116}
\setR{v4.medagent.never_vs_itr.s0.nsucc_itr}{117}
\setR{v4.medagent.never_vs_itr.s0.read}{0}
\setR{v4.medagent.summ.cat.n_task1}{20}
\setR{v4.medagent.summ.cat.n_task10}{20}
\setR{v4.medagent.summ.cat.n_task2}{20}
\setR{v4.medagent.summ.cat.n_task3}{20}
\setR{v4.medagent.summ.cat.n_task4}{20}
\setR{v4.medagent.summ.cat.n_task5}{20}
\setR{v4.medagent.summ.cat.n_task6}{20}
\setR{v4.medagent.summ.cat.n_task7}{20}
\setR{v4.medagent.summ.cat.n_task8}{20}
\setR{v4.medagent.summ.cat.n_task9}{20}
\setR{v4.medagent.summ.cat.succ_task1}{6.7}
\setR{v4.medagent.summ.cat.succ_task10}{0.0}
\setR{v4.medagent.summ.cat.succ_task2}{75.0}
\setR{v4.medagent.summ.cat.succ_task3}{0.0}
\setR{v4.medagent.summ.cat.succ_task4}{0.0}
\setR{v4.medagent.summ.cat.succ_task5}{90.0}
\setR{v4.medagent.summ.cat.succ_task6}{1.7}
\setR{v4.medagent.summ.cat.succ_task7}{8.3}
\setR{v4.medagent.summ.cat.succ_task8}{0.0}
\setR{v4.medagent.summ.cat.succ_task9}{11.7}
\setR{v4.medagent.summ.mean.calls}{3.9}
\setR{v4.medagent.summ.mean.cards}{0.00}
\setR{v4.medagent.summ.mean.ci}{5.0}
\setR{v4.medagent.summ.mean.complete}{yes}
\setR{v4.medagent.summ.mean.ctok}{3.4}
\setR{v4.medagent.summ.mean.dcallsp}{+7.6}
\setR{v4.medagent.summ.mean.dcallsp_hi}{+16.2}
\setR{v4.medagent.summ.mean.dcallsp_lo}{\ensuremath{-}0.4}
\setR{v4.medagent.summ.mean.ddtokp}{+8.0}
\setR{v4.medagent.summ.mean.ddtokp_hi}{+23.8}
\setR{v4.medagent.summ.mean.ddtokp_lo}{\ensuremath{-}6.1}
\setR{v4.medagent.summ.mean.drops}{0.00}
\setR{v4.medagent.summ.mean.dstepsp}{+10.0}
\setR{v4.medagent.summ.mean.dstepsp_hi}{+21.6}
\setR{v4.medagent.summ.mean.dstepsp_lo}{\ensuremath{-}1.0}
\setR{v4.medagent.summ.mean.dsucc}{\ensuremath{-}41.2}
\setR{v4.medagent.summ.mean.dsucc_hi}{\ensuremath{-}34.7}
\setR{v4.medagent.summ.mean.dsucc_lo}{\ensuremath{-}47.8}
\setR{v4.medagent.summ.mean.dtok}{0.39}
\setR{v4.medagent.summ.mean.dtokp}{\ensuremath{-}70.2}
\setR{v4.medagent.summ.mean.dtokp_hi}{\ensuremath{-}65.8}
\setR{v4.medagent.summ.mean.dtokp_lo}{\ensuremath{-}74.2}
\setR{v4.medagent.summ.mean.dutokp}{\ensuremath{-}87.1}
\setR{v4.medagent.summ.mean.dutokp_hi}{\ensuremath{-}84.9}
\setR{v4.medagent.summ.mean.dutokp_lo}{\ensuremath{-}89.0}
\setR{v4.medagent.summ.mean.dwtokp}{\ensuremath{-}61.3}
\setR{v4.medagent.summ.mean.dwtokp_hi}{\ensuremath{-}55.8}
\setR{v4.medagent.summ.mean.dwtokp_lo}{\ensuremath{-}66.3}
\setR{v4.medagent.summ.mean.failed}{0}
\setR{v4.medagent.summ.mean.gated}{0.00}
\setR{v4.medagent.summ.mean.inval}{0.01}
\setR{v4.medagent.summ.mean.invprop}{0.56}
\setR{v4.medagent.summ.mean.menu}{0.00}
\setR{v4.medagent.summ.mean.n}{200}
\setR{v4.medagent.summ.mean.ni}{no}
\setR{v4.medagent.summ.mean.parsefail}{0.02}
\setR{v4.medagent.summ.mean.pholm}{\ensuremath{<}0.001}
\setR{v4.medagent.summ.mean.pmcn}{\ensuremath{<}0.001}
\setR{v4.medagent.summ.mean.r1}{0.54}
\setR{v4.medagent.summ.mean.r2}{0.00}
\setR{v4.medagent.summ.mean.r3}{0.01}
\setR{v4.medagent.summ.mean.r4}{0.00}
\setR{v4.medagent.summ.mean.rcalls}{0.0}
\setR{v4.medagent.summ.mean.readn}{0.02}
\setR{v4.medagent.summ.mean.readobs}{0.00}
\setR{v4.medagent.summ.mean.rerr}{0.00}
\setR{v4.medagent.summ.mean.rfuzzy}{0.00}
\setR{v4.medagent.summ.mean.rtok}{0.0}
\setR{v4.medagent.summ.mean.score}{19.3}
\setR{v4.medagent.summ.mean.sig}{$^{-}$}
\setR{v4.medagent.summ.mean.steps}{2.9}
\setR{v4.medagent.summ.mean.stok}{6.3}
\setR{v4.medagent.summ.mean.succ}{19.3}
\setR{v4.medagent.summ.mean.succ_hi}{24.5}
\setR{v4.medagent.summ.mean.succ_lo}{14.5}
\setR{v4.medagent.summ.mean.timeout}{10}
\setR{v4.medagent.summ.mean.tok}{5.3}
\setR{v4.medagent.summ.mean.utok}{1.9}
\setR{v4.medagent.summ.mean.wall}{53.4}
\setR{v4.medagent.summ.mean.wtok}{7.0}
\setR{v4.medagent.summ.s0.calls}{3.9}
\setR{v4.medagent.summ.s0.cards}{0.00}
\setR{v4.medagent.summ.s0.ci}{5.2}
\setR{v4.medagent.summ.s0.complete}{yes}
\setR{v4.medagent.summ.s0.ctok}{3.0}
\setR{v4.medagent.summ.s0.dcallsp}{+5.0}
\setR{v4.medagent.summ.s0.dcallsp_hi}{+14.0}
\setR{v4.medagent.summ.s0.dcallsp_lo}{\ensuremath{-}3.4}
\setR{v4.medagent.summ.s0.ddtokp}{+3.3}
\setR{v4.medagent.summ.s0.ddtokp_hi}{+20.8}
\setR{v4.medagent.summ.s0.ddtokp_lo}{\ensuremath{-}12.0}
\setR{v4.medagent.summ.s0.drops}{0.00}
\setR{v4.medagent.summ.s0.dstepsp}{+7.0}
\setR{v4.medagent.summ.s0.dstepsp_hi}{+19.3}
\setR{v4.medagent.summ.s0.dstepsp_lo}{\ensuremath{-}4.6}
\setR{v4.medagent.summ.s0.dsucc}{\ensuremath{-}43.0}
\setR{v4.medagent.summ.s0.dsucc_hi}{\ensuremath{-}36.0}
\setR{v4.medagent.summ.s0.dsucc_lo}{\ensuremath{-}50.0}
\setR{v4.medagent.summ.s0.dtok}{0.38}
\setR{v4.medagent.summ.s0.dtokp}{\ensuremath{-}71.3}
\setR{v4.medagent.summ.s0.dtokp_hi}{\ensuremath{-}66.6}
\setR{v4.medagent.summ.s0.dtokp_lo}{\ensuremath{-}75.5}
\setR{v4.medagent.summ.s0.dutokp}{\ensuremath{-}85.7}
\setR{v4.medagent.summ.s0.dutokp_hi}{\ensuremath{-}82.8}
\setR{v4.medagent.summ.s0.dutokp_lo}{\ensuremath{-}88.2}
\setR{v4.medagent.summ.s0.dwtokp}{\ensuremath{-}63.0}
\setR{v4.medagent.summ.s0.dwtokp_hi}{\ensuremath{-}57.3}
\setR{v4.medagent.summ.s0.dwtokp_lo}{\ensuremath{-}68.2}
\setR{v4.medagent.summ.s0.failed}{0}
\setR{v4.medagent.summ.s0.gated}{0.00}
\setR{v4.medagent.summ.s0.inval}{0.01}
\setR{v4.medagent.summ.s0.invprop}{0.47}
\setR{v4.medagent.summ.s0.menu}{0.00}
\setR{v4.medagent.summ.s0.n}{200}
\setR{v4.medagent.summ.s0.ni}{no}
\setR{v4.medagent.summ.s0.parsefail}{0.03}
\setR{v4.medagent.summ.s0.pholm}{\ensuremath{<}0.001}
\setR{v4.medagent.summ.s0.pmcn}{\ensuremath{<}0.001}
\setR{v4.medagent.summ.s0.r1}{0.46}
\setR{v4.medagent.summ.s0.r2}{0.00}
\setR{v4.medagent.summ.s0.r3}{0.01}
\setR{v4.medagent.summ.s0.r4}{0.00}
\setR{v4.medagent.summ.s0.rcalls}{0.0}
\setR{v4.medagent.summ.s0.readn}{0.01}
\setR{v4.medagent.summ.s0.readobs}{0.00}
\setR{v4.medagent.summ.s0.rerr}{0.00}
\setR{v4.medagent.summ.s0.rfuzzy}{0.00}
\setR{v4.medagent.summ.s0.rtok}{0.0}
\setR{v4.medagent.summ.s0.score}{18.5}
\setR{v4.medagent.summ.s0.sig}{$^{-}$}
\setR{v4.medagent.summ.s0.steps}{2.8}
\setR{v4.medagent.summ.s0.stok}{5.9}
\setR{v4.medagent.summ.s0.succ}{18.5}
\setR{v4.medagent.summ.s0.succ_hi}{24.0}
\setR{v4.medagent.summ.s0.succ_lo}{13.5}
\setR{v4.medagent.summ.s0.timeout}{8}
\setR{v4.medagent.summ.s0.tok}{5.1}
\setR{v4.medagent.summ.s0.utok}{2.2}
\setR{v4.medagent.summ.s0.wall}{97.8}
\setR{v4.medagent.summ.s0.wtok}{6.8}
\setR{v4.medagent.summ.s1.calls}{4.0}
\setR{v4.medagent.summ.s1.cards}{0.00}
\setR{v4.medagent.summ.s1.ci}{5.8}
\setR{v4.medagent.summ.s1.complete}{yes}
\setR{v4.medagent.summ.s1.ctok}{3.5}
\setR{v4.medagent.summ.s1.dcallsp}{+8.0}
\setR{v4.medagent.summ.s1.dcallsp_hi}{+17.3}
\setR{v4.medagent.summ.s1.dcallsp_lo}{\ensuremath{-}0.4}
\setR{v4.medagent.summ.s1.ddtokp}{+8.1}
\setR{v4.medagent.summ.s1.ddtokp_hi}{+26.2}
\setR{v4.medagent.summ.s1.ddtokp_lo}{\ensuremath{-}7.5}
\setR{v4.medagent.summ.s1.drops}{0.00}
\setR{v4.medagent.summ.s1.dstepsp}{+11.5}
\setR{v4.medagent.summ.s1.dstepsp_hi}{+24.3}
\setR{v4.medagent.summ.s1.dstepsp_lo}{\ensuremath{-}0.2}
\setR{v4.medagent.summ.s1.dsucc}{\ensuremath{-}40.5}
\setR{v4.medagent.summ.s1.dsucc_hi}{\ensuremath{-}33.5}
\setR{v4.medagent.summ.s1.dsucc_lo}{\ensuremath{-}47.5}
\setR{v4.medagent.summ.s1.dtok}{0.40}
\setR{v4.medagent.summ.s1.dtokp}{\ensuremath{-}69.9}
\setR{v4.medagent.summ.s1.dtokp_hi}{\ensuremath{-}65.1}
\setR{v4.medagent.summ.s1.dtokp_lo}{\ensuremath{-}74.2}
\setR{v4.medagent.summ.s1.dutokp}{\ensuremath{-}87.7}
\setR{v4.medagent.summ.s1.dutokp_hi}{\ensuremath{-}85.4}
\setR{v4.medagent.summ.s1.dutokp_lo}{\ensuremath{-}89.7}
\setR{v4.medagent.summ.s1.dwtokp}{\ensuremath{-}60.8}
\setR{v4.medagent.summ.s1.dwtokp_hi}{\ensuremath{-}54.7}
\setR{v4.medagent.summ.s1.dwtokp_lo}{\ensuremath{-}66.3}
\setR{v4.medagent.summ.s1.failed}{0}
\setR{v4.medagent.summ.s1.gated}{0.00}
\setR{v4.medagent.summ.s1.inval}{0.01}
\setR{v4.medagent.summ.s1.invprop}{0.57}
\setR{v4.medagent.summ.s1.menu}{0.00}
\setR{v4.medagent.summ.s1.n}{200}
\setR{v4.medagent.summ.s1.ni}{no}
\setR{v4.medagent.summ.s1.parsefail}{0.02}
\setR{v4.medagent.summ.s1.pholm}{\ensuremath{<}0.001}
\setR{v4.medagent.summ.s1.pmcn}{\ensuremath{<}0.001}
\setR{v4.medagent.summ.s1.r1}{0.56}
\setR{v4.medagent.summ.s1.r2}{0.00}
\setR{v4.medagent.summ.s1.r3}{0.01}
\setR{v4.medagent.summ.s1.r4}{0.00}
\setR{v4.medagent.summ.s1.rcalls}{0.0}
\setR{v4.medagent.summ.s1.readn}{0.01}
\setR{v4.medagent.summ.s1.readobs}{0.00}
\setR{v4.medagent.summ.s1.rerr}{0.00}
\setR{v4.medagent.summ.s1.rfuzzy}{0.00}
\setR{v4.medagent.summ.s1.rtok}{0.0}
\setR{v4.medagent.summ.s1.score}{21.0}
\setR{v4.medagent.summ.s1.sig}{$^{-}$}
\setR{v4.medagent.summ.s1.steps}{3.0}
\setR{v4.medagent.summ.s1.stok}{6.6}
\setR{v4.medagent.summ.s1.succ}{21.0}
\setR{v4.medagent.summ.s1.succ_hi}{27.0}
\setR{v4.medagent.summ.s1.succ_lo}{15.5}
\setR{v4.medagent.summ.s1.timeout}{12}
\setR{v4.medagent.summ.s1.tok}{5.4}
\setR{v4.medagent.summ.s1.utok}{1.9}
\setR{v4.medagent.summ.s1.wall}{31.1}
\setR{v4.medagent.summ.s1.wtok}{7.2}
\setR{v4.medagent.summ.s2.calls}{4.0}
\setR{v4.medagent.summ.s2.cards}{0.00}
\setR{v4.medagent.summ.s2.ci}{5.2}
\setR{v4.medagent.summ.s2.complete}{yes}
\setR{v4.medagent.summ.s2.ctok}{3.6}
\setR{v4.medagent.summ.s2.dcallsp}{+8.6}
\setR{v4.medagent.summ.s2.dcallsp_hi}{+18.3}
\setR{v4.medagent.summ.s2.dcallsp_lo}{\ensuremath{-}0.4}
\setR{v4.medagent.summ.s2.ddtokp}{+8.4}
\setR{v4.medagent.summ.s2.ddtokp_hi}{+25.9}
\setR{v4.medagent.summ.s2.ddtokp_lo}{\ensuremath{-}7.2}
\setR{v4.medagent.summ.s2.drops}{0.00}
\setR{v4.medagent.summ.s2.dstepsp}{+10.6}
\setR{v4.medagent.summ.s2.dstepsp_hi}{+23.3}
\setR{v4.medagent.summ.s2.dstepsp_lo}{\ensuremath{-}1.3}
\setR{v4.medagent.summ.s2.dsucc}{\ensuremath{-}43.0}
\setR{v4.medagent.summ.s2.dsucc_hi}{\ensuremath{-}36.0}
\setR{v4.medagent.summ.s2.dsucc_lo}{\ensuremath{-}50.5}
\setR{v4.medagent.summ.s2.dtok}{0.40}
\setR{v4.medagent.summ.s2.dtokp}{\ensuremath{-}69.4}
\setR{v4.medagent.summ.s2.dtokp_hi}{\ensuremath{-}64.4}
\setR{v4.medagent.summ.s2.dtokp_lo}{\ensuremath{-}74.0}
\setR{v4.medagent.summ.s2.dutokp}{\ensuremath{-}87.9}
\setR{v4.medagent.summ.s2.dutokp_hi}{\ensuremath{-}85.6}
\setR{v4.medagent.summ.s2.dutokp_lo}{\ensuremath{-}89.9}
\setR{v4.medagent.summ.s2.dwtokp}{\ensuremath{-}60.4}
\setR{v4.medagent.summ.s2.dwtokp_hi}{\ensuremath{-}54.1}
\setR{v4.medagent.summ.s2.dwtokp_lo}{\ensuremath{-}66.0}
\setR{v4.medagent.summ.s2.failed}{0}
\setR{v4.medagent.summ.s2.gated}{0.00}
\setR{v4.medagent.summ.s2.inval}{0.03}
\setR{v4.medagent.summ.s2.invprop}{0.64}
\setR{v4.medagent.summ.s2.menu}{0.00}
\setR{v4.medagent.summ.s2.n}{200}
\setR{v4.medagent.summ.s2.ni}{no}
\setR{v4.medagent.summ.s2.parsefail}{0.03}
\setR{v4.medagent.summ.s2.pholm}{\ensuremath{<}0.001}
\setR{v4.medagent.summ.s2.pmcn}{\ensuremath{<}0.001}
\setR{v4.medagent.summ.s2.r1}{0.61}
\setR{v4.medagent.summ.s2.r2}{0.00}
\setR{v4.medagent.summ.s2.r3}{0.02}
\setR{v4.medagent.summ.s2.r4}{0.00}
\setR{v4.medagent.summ.s2.rcalls}{0.0}
\setR{v4.medagent.summ.s2.readn}{0.04}
\setR{v4.medagent.summ.s2.readobs}{0.00}
\setR{v4.medagent.summ.s2.rerr}{0.00}
\setR{v4.medagent.summ.s2.rfuzzy}{0.00}
\setR{v4.medagent.summ.s2.rtok}{0.0}
\setR{v4.medagent.summ.s2.score}{18.5}
\setR{v4.medagent.summ.s2.sig}{$^{-}$}
\setR{v4.medagent.summ.s2.steps}{2.9}
\setR{v4.medagent.summ.s2.stok}{6.5}
\setR{v4.medagent.summ.s2.succ}{18.5}
\setR{v4.medagent.summ.s2.succ_hi}{24.0}
\setR{v4.medagent.summ.s2.succ_lo}{13.5}
\setR{v4.medagent.summ.s2.timeout}{11}
\setR{v4.medagent.summ.s2.tok}{5.5}
\setR{v4.medagent.summ.s2.utok}{1.8}
\setR{v4.medagent.summ.s2.wall}{31.3}
\setR{v4.medagent.summ.s2.wtok}{7.2}
\setR{v4.medagent.summ_vs_itr.s0.dcallsp}{+14.0}
\setR{v4.medagent.summ_vs_itr.s0.dcallsp_hi}{+23.9}
\setR{v4.medagent.summ_vs_itr.s0.dcallsp_lo}{+5.0}
\setR{v4.medagent.summ_vs_itr.s0.dsucc}{\ensuremath{-}40.0}
\setR{v4.medagent.summ_vs_itr.s0.dsucc_hi}{\ensuremath{-}32.5}
\setR{v4.medagent.summ_vs_itr.s0.dsucc_lo}{\ensuremath{-}47.5}
\setR{v4.medagent.summ_vs_itr.s0.dtokp}{\ensuremath{-}56.7}
\setR{v4.medagent.summ_vs_itr.s0.dtokp_hi}{\ensuremath{-}50.7}
\setR{v4.medagent.summ_vs_itr.s0.dtokp_lo}{\ensuremath{-}62.2}
\setR{v4.medagent.summ_vs_itr.s0.n}{200}
\setR{v4.medagent.summ_vs_itr.s0.nsucc}{37}
\setR{v4.medagent.summ_vs_itr.s0.nsucc_itr}{117}
\setR{v4.medagent.thresh.cat.n_task1}{20}
\setR{v4.medagent.thresh.cat.n_task10}{20}
\setR{v4.medagent.thresh.cat.n_task2}{20}
\setR{v4.medagent.thresh.cat.n_task3}{20}
\setR{v4.medagent.thresh.cat.n_task4}{20}
\setR{v4.medagent.thresh.cat.n_task5}{20}
\setR{v4.medagent.thresh.cat.n_task6}{20}
\setR{v4.medagent.thresh.cat.n_task7}{20}
\setR{v4.medagent.thresh.cat.n_task8}{20}
\setR{v4.medagent.thresh.cat.n_task9}{20}
\setR{v4.medagent.thresh.cat.succ_task1}{100.0}
\setR{v4.medagent.thresh.cat.succ_task10}{0.0}
\setR{v4.medagent.thresh.cat.succ_task2}{98.3}
\setR{v4.medagent.thresh.cat.succ_task3}{100.0}
\setR{v4.medagent.thresh.cat.succ_task4}{81.7}
\setR{v4.medagent.thresh.cat.succ_task5}{90.0}
\setR{v4.medagent.thresh.cat.succ_task6}{60.0}
\setR{v4.medagent.thresh.cat.succ_task7}{5.0}
\setR{v4.medagent.thresh.cat.succ_task8}{0.0}
\setR{v4.medagent.thresh.cat.succ_task9}{76.7}
\setR{v4.medagent.thresh.lat.cachehit}{75}
\setR{v4.medagent.thresh.lat.decode}{1728}
\setR{v4.medagent.thresh.lat.env}{19}
\setR{v4.medagent.thresh.lat.latcalls}{3.8}
\setR{v4.medagent.thresh.lat.latn}{10}
\setR{v4.medagent.thresh.lat.latp50}{5.7}
\setR{v4.medagent.thresh.lat.latp95}{11.6}
\setR{v4.medagent.thresh.lat.latsteps}{28}
\setR{v4.medagent.thresh.lat.latsucc}{60}
\setR{v4.medagent.thresh.lat.latx}{1.07}
\setR{v4.medagent.thresh.lat.mem}{33.5}
\setR{v4.medagent.thresh.lat.other}{93}
\setR{v4.medagent.thresh.lat.prefill}{200}
\setR{v4.medagent.thresh.lat.reader}{122}
\setR{v4.medagent.thresh.lat.stepp50}{1.73}
\setR{v4.medagent.thresh.lat.stepp95}{4.18}
\setR{v4.medagent.thresh.mean.calls}{3.4}
\setR{v4.medagent.thresh.mean.cards}{0.31}
\setR{v4.medagent.thresh.mean.ci}{6.6}
\setR{v4.medagent.thresh.mean.complete}{yes}
\setR{v4.medagent.thresh.mean.ctok}{3.6}
\setR{v4.medagent.thresh.mean.dcallsp}{\ensuremath{-}8.0}
\setR{v4.medagent.thresh.mean.dcallsp_hi}{\ensuremath{-}5.9}
\setR{v4.medagent.thresh.mean.dcallsp_lo}{\ensuremath{-}10.1}
\setR{v4.medagent.thresh.mean.ddtokp}{\ensuremath{-}10.6}
\setR{v4.medagent.thresh.mean.ddtokp_hi}{\ensuremath{-}6.1}
\setR{v4.medagent.thresh.mean.ddtokp_lo}{\ensuremath{-}15.2}
\setR{v4.medagent.thresh.mean.drops}{0.01}
\setR{v4.medagent.thresh.mean.dstepsp}{\ensuremath{-}11.4}
\setR{v4.medagent.thresh.mean.dstepsp_hi}{\ensuremath{-}8.7}
\setR{v4.medagent.thresh.mean.dstepsp_lo}{\ensuremath{-}14.2}
\setR{v4.medagent.thresh.mean.dsucc}{+0.7}
\setR{v4.medagent.thresh.mean.dsucc_hi}{+3.0}
\setR{v4.medagent.thresh.mean.dsucc_lo}{\ensuremath{-}1.7}
\setR{v4.medagent.thresh.mean.dtok}{0.32}
\setR{v4.medagent.thresh.mean.dtokp}{\ensuremath{-}16.1}
\setR{v4.medagent.thresh.mean.dtokp_hi}{\ensuremath{-}9.8}
\setR{v4.medagent.thresh.mean.dtokp_lo}{\ensuremath{-}22.8}
\setR{v4.medagent.thresh.mean.dutokp}{\ensuremath{-}24.6}
\setR{v4.medagent.thresh.mean.dutokp_hi}{\ensuremath{-}18.0}
\setR{v4.medagent.thresh.mean.dutokp_lo}{\ensuremath{-}31.6}
\setR{v4.medagent.thresh.mean.dwtokp}{\ensuremath{-}7.4}
\setR{v4.medagent.thresh.mean.dwtokp_hi}{\ensuremath{-}0.8}
\setR{v4.medagent.thresh.mean.dwtokp_lo}{\ensuremath{-}14.5}
\setR{v4.medagent.thresh.mean.failed}{0}
\setR{v4.medagent.thresh.mean.gated}{1.84}
\setR{v4.medagent.thresh.mean.inval}{0.00}
\setR{v4.medagent.thresh.mean.invprop}{0.33}
\setR{v4.medagent.thresh.mean.menu}{0.00}
\setR{v4.medagent.thresh.mean.n}{200}
\setR{v4.medagent.thresh.mean.ni}{yes}
\setR{v4.medagent.thresh.mean.parsefail}{0.04}
\setR{v4.medagent.thresh.mean.pholm}{1.000}
\setR{v4.medagent.thresh.mean.pmcn}{1.000}
\setR{v4.medagent.thresh.mean.r1}{0.33}
\setR{v4.medagent.thresh.mean.r2}{0.00}
\setR{v4.medagent.thresh.mean.r3}{0.00}
\setR{v4.medagent.thresh.mean.r4}{0.00}
\setR{v4.medagent.thresh.mean.rcalls}{1.8}
\setR{v4.medagent.thresh.mean.read}{83}
\setR{v4.medagent.thresh.mean.readn}{0.00}
\setR{v4.medagent.thresh.mean.readobs}{1.53}
\setR{v4.medagent.thresh.mean.rerr}{0.00}
\setR{v4.medagent.thresh.mean.rfuzzy}{0.00}
\setR{v4.medagent.thresh.mean.rtok}{7.4}
\setR{v4.medagent.thresh.mean.score}{61.2}
\setR{v4.medagent.thresh.mean.sig}{}
\setR{v4.medagent.thresh.mean.steps}{2.3}
\setR{v4.medagent.thresh.mean.stok}{0.0}
\setR{v4.medagent.thresh.mean.succ}{61.2}
\setR{v4.medagent.thresh.mean.succ_hi}{67.8}
\setR{v4.medagent.thresh.mean.succ_lo}{54.7}
\setR{v4.medagent.thresh.mean.timeout}{0}
\setR{v4.medagent.thresh.mean.tok}{15.0}
\setR{v4.medagent.thresh.mean.utok}{11.3}
\setR{v4.medagent.thresh.mean.wall}{57.9}
\setR{v4.medagent.thresh.mean.wtok}{16.9}
\setR{v4.medagent.thresh.s0.calls}{3.4}
\setR{v4.medagent.thresh.s0.cards}{0.32}
\setR{v4.medagent.thresh.s0.ci}{6.5}
\setR{v4.medagent.thresh.s0.complete}{yes}
\setR{v4.medagent.thresh.s0.ctok}{2.5}
\setR{v4.medagent.thresh.s0.dcallsp}{\ensuremath{-}8.4}
\setR{v4.medagent.thresh.s0.dcallsp_hi}{\ensuremath{-}6.1}
\setR{v4.medagent.thresh.s0.dcallsp_lo}{\ensuremath{-}10.8}
\setR{v4.medagent.thresh.s0.ddtokp}{\ensuremath{-}11.8}
\setR{v4.medagent.thresh.s0.ddtokp_hi}{\ensuremath{-}5.8}
\setR{v4.medagent.thresh.s0.ddtokp_lo}{\ensuremath{-}17.6}
\setR{v4.medagent.thresh.s0.drops}{0.01}
\setR{v4.medagent.thresh.s0.dstepsp}{\ensuremath{-}11.3}
\setR{v4.medagent.thresh.s0.dstepsp_hi}{\ensuremath{-}8.2}
\setR{v4.medagent.thresh.s0.dstepsp_lo}{\ensuremath{-}14.4}
\setR{v4.medagent.thresh.s0.dsucc}{+1.0}
\setR{v4.medagent.thresh.s0.dsucc_hi}{+4.0}
\setR{v4.medagent.thresh.s0.dsucc_lo}{\ensuremath{-}2.0}
\setR{v4.medagent.thresh.s0.dtok}{0.32}
\setR{v4.medagent.thresh.s0.dtokp}{\ensuremath{-}15.8}
\setR{v4.medagent.thresh.s0.dtokp_hi}{\ensuremath{-}7.4}
\setR{v4.medagent.thresh.s0.dtokp_lo}{\ensuremath{-}24.1}
\setR{v4.medagent.thresh.s0.dutokp}{\ensuremath{-}16.7}
\setR{v4.medagent.thresh.s0.dutokp_hi}{\ensuremath{-}7.2}
\setR{v4.medagent.thresh.s0.dutokp_lo}{\ensuremath{-}25.9}
\setR{v4.medagent.thresh.s0.dwtokp}{\ensuremath{-}7.1}
\setR{v4.medagent.thresh.s0.dwtokp_hi}{+1.9}
\setR{v4.medagent.thresh.s0.dwtokp_lo}{\ensuremath{-}16.0}
\setR{v4.medagent.thresh.s0.failed}{0}
\setR{v4.medagent.thresh.s0.gated}{1.85}
\setR{v4.medagent.thresh.s0.inval}{0.00}
\setR{v4.medagent.thresh.s0.invprop}{0.33}
\setR{v4.medagent.thresh.s0.menu}{0.00}
\setR{v4.medagent.thresh.s0.n}{200}
\setR{v4.medagent.thresh.s0.ni}{yes}
\setR{v4.medagent.thresh.s0.parsefail}{0.02}
\setR{v4.medagent.thresh.s0.pholm}{0.754}
\setR{v4.medagent.thresh.s0.pmcn}{0.754}
\setR{v4.medagent.thresh.s0.r1}{0.33}
\setR{v4.medagent.thresh.s0.r2}{0.00}
\setR{v4.medagent.thresh.s0.r3}{0.00}
\setR{v4.medagent.thresh.s0.r4}{0.00}
\setR{v4.medagent.thresh.s0.rcalls}{1.9}
\setR{v4.medagent.thresh.s0.read}{83}
\setR{v4.medagent.thresh.s0.readn}{0.00}
\setR{v4.medagent.thresh.s0.readobs}{1.53}
\setR{v4.medagent.thresh.s0.rerr}{0.00}
\setR{v4.medagent.thresh.s0.rfuzzy}{0.00}
\setR{v4.medagent.thresh.s0.rtok}{7.5}
\setR{v4.medagent.thresh.s0.score}{62.5}
\setR{v4.medagent.thresh.s0.sig}{}
\setR{v4.medagent.thresh.s0.steps}{2.4}
\setR{v4.medagent.thresh.s0.stok}{0.0}
\setR{v4.medagent.thresh.s0.succ}{62.5}
\setR{v4.medagent.thresh.s0.succ_hi}{69.0}
\setR{v4.medagent.thresh.s0.succ_lo}{56.0}
\setR{v4.medagent.thresh.s0.timeout}{0}
\setR{v4.medagent.thresh.s0.tok}{15.1}
\setR{v4.medagent.thresh.s0.utok}{12.6}
\setR{v4.medagent.thresh.s0.wall}{86.4}
\setR{v4.medagent.thresh.s0.wtok}{17.0}
\setR{v4.medagent.thresh.s1.calls}{3.4}
\setR{v4.medagent.thresh.s1.cards}{0.32}
\setR{v4.medagent.thresh.s1.ci}{7.0}
\setR{v4.medagent.thresh.s1.complete}{yes}
\setR{v4.medagent.thresh.s1.ctok}{5.6}
\setR{v4.medagent.thresh.s1.dcallsp}{\ensuremath{-}8.0}
\setR{v4.medagent.thresh.s1.dcallsp_hi}{\ensuremath{-}5.8}
\setR{v4.medagent.thresh.s1.dcallsp_lo}{\ensuremath{-}10.2}
\setR{v4.medagent.thresh.s1.ddtokp}{\ensuremath{-}11.9}
\setR{v4.medagent.thresh.s1.ddtokp_hi}{\ensuremath{-}6.8}
\setR{v4.medagent.thresh.s1.ddtokp_lo}{\ensuremath{-}17.0}
\setR{v4.medagent.thresh.s1.drops}{0.00}
\setR{v4.medagent.thresh.s1.dstepsp}{\ensuremath{-}11.7}
\setR{v4.medagent.thresh.s1.dstepsp_hi}{\ensuremath{-}9.0}
\setR{v4.medagent.thresh.s1.dstepsp_lo}{\ensuremath{-}14.4}
\setR{v4.medagent.thresh.s1.dsucc}{\ensuremath{-}1.0}
\setR{v4.medagent.thresh.s1.dsucc_hi}{+1.5}
\setR{v4.medagent.thresh.s1.dsucc_lo}{\ensuremath{-}4.0}
\setR{v4.medagent.thresh.s1.dtok}{0.32}
\setR{v4.medagent.thresh.s1.dtokp}{\ensuremath{-}16.4}
\setR{v4.medagent.thresh.s1.dtokp_hi}{\ensuremath{-}9.6}
\setR{v4.medagent.thresh.s1.dtokp_lo}{\ensuremath{-}23.2}
\setR{v4.medagent.thresh.s1.dutokp}{\ensuremath{-}38.4}
\setR{v4.medagent.thresh.s1.dutokp_hi}{\ensuremath{-}32.0}
\setR{v4.medagent.thresh.s1.dutokp_lo}{\ensuremath{-}44.7}
\setR{v4.medagent.thresh.s1.dwtokp}{\ensuremath{-}7.9}
\setR{v4.medagent.thresh.s1.dwtokp_hi}{\ensuremath{-}0.7}
\setR{v4.medagent.thresh.s1.dwtokp_lo}{\ensuremath{-}14.9}
\setR{v4.medagent.thresh.s1.failed}{0}
\setR{v4.medagent.thresh.s1.gated}{1.84}
\setR{v4.medagent.thresh.s1.inval}{0.00}
\setR{v4.medagent.thresh.s1.invprop}{0.34}
\setR{v4.medagent.thresh.s1.menu}{0.00}
\setR{v4.medagent.thresh.s1.n}{200}
\setR{v4.medagent.thresh.s1.ni}{no}
\setR{v4.medagent.thresh.s1.parsefail}{0.04}
\setR{v4.medagent.thresh.s1.pholm}{0.727}
\setR{v4.medagent.thresh.s1.pmcn}{0.727}
\setR{v4.medagent.thresh.s1.r1}{0.34}
\setR{v4.medagent.thresh.s1.r2}{0.00}
\setR{v4.medagent.thresh.s1.r3}{0.00}
\setR{v4.medagent.thresh.s1.r4}{0.00}
\setR{v4.medagent.thresh.s1.rcalls}{1.8}
\setR{v4.medagent.thresh.s1.read}{83}
\setR{v4.medagent.thresh.s1.readn}{0.00}
\setR{v4.medagent.thresh.s1.readobs}{1.52}
\setR{v4.medagent.thresh.s1.rerr}{0.00}
\setR{v4.medagent.thresh.s1.rfuzzy}{0.00}
\setR{v4.medagent.thresh.s1.rtok}{7.4}
\setR{v4.medagent.thresh.s1.score}{60.5}
\setR{v4.medagent.thresh.s1.sig}{}
\setR{v4.medagent.thresh.s1.steps}{2.3}
\setR{v4.medagent.thresh.s1.stok}{0.0}
\setR{v4.medagent.thresh.s1.succ}{60.5}
\setR{v4.medagent.thresh.s1.succ_hi}{67.5}
\setR{v4.medagent.thresh.s1.succ_lo}{53.5}
\setR{v4.medagent.thresh.s1.timeout}{0}
\setR{v4.medagent.thresh.s1.tok}{14.9}
\setR{v4.medagent.thresh.s1.utok}{9.3}
\setR{v4.medagent.thresh.s1.wall}{28.7}
\setR{v4.medagent.thresh.s1.wtok}{16.8}
\setR{v4.medagent.thresh.s2.calls}{3.4}
\setR{v4.medagent.thresh.s2.cards}{0.30}
\setR{v4.medagent.thresh.s2.ci}{6.8}
\setR{v4.medagent.thresh.s2.complete}{yes}
\setR{v4.medagent.thresh.s2.ctok}{2.7}
\setR{v4.medagent.thresh.s2.dcallsp}{\ensuremath{-}8.4}
\setR{v4.medagent.thresh.s2.dcallsp_hi}{\ensuremath{-}5.8}
\setR{v4.medagent.thresh.s2.dcallsp_lo}{\ensuremath{-}11.0}
\setR{v4.medagent.thresh.s2.ddtokp}{\ensuremath{-}11.4}
\setR{v4.medagent.thresh.s2.ddtokp_hi}{\ensuremath{-}5.3}
\setR{v4.medagent.thresh.s2.ddtokp_lo}{\ensuremath{-}17.4}
\setR{v4.medagent.thresh.s2.drops}{0.01}
\setR{v4.medagent.thresh.s2.dstepsp}{\ensuremath{-}11.9}
\setR{v4.medagent.thresh.s2.dstepsp_hi}{\ensuremath{-}8.6}
\setR{v4.medagent.thresh.s2.dstepsp_lo}{\ensuremath{-}15.2}
\setR{v4.medagent.thresh.s2.dsucc}{\ensuremath{-}1.0}
\setR{v4.medagent.thresh.s2.dsucc_hi}{+2.5}
\setR{v4.medagent.thresh.s2.dsucc_lo}{\ensuremath{-}4.5}
\setR{v4.medagent.thresh.s2.dtok}{0.32}
\setR{v4.medagent.thresh.s2.dtokp}{\ensuremath{-}16.5}
\setR{v4.medagent.thresh.s2.dtokp_hi}{\ensuremath{-}9.2}
\setR{v4.medagent.thresh.s2.dtokp_lo}{\ensuremath{-}24.1}
\setR{v4.medagent.thresh.s2.dutokp}{\ensuremath{-}19.2}
\setR{v4.medagent.thresh.s2.dutokp_hi}{\ensuremath{-}10.9}
\setR{v4.medagent.thresh.s2.dutokp_lo}{\ensuremath{-}27.6}
\setR{v4.medagent.thresh.s2.dwtokp}{\ensuremath{-}7.8}
\setR{v4.medagent.thresh.s2.dwtokp_hi}{\ensuremath{-}0.1}
\setR{v4.medagent.thresh.s2.dwtokp_lo}{\ensuremath{-}16.0}
\setR{v4.medagent.thresh.s2.failed}{0}
\setR{v4.medagent.thresh.s2.gated}{1.84}
\setR{v4.medagent.thresh.s2.inval}{0.01}
\setR{v4.medagent.thresh.s2.invprop}{0.33}
\setR{v4.medagent.thresh.s2.menu}{0.00}
\setR{v4.medagent.thresh.s2.n}{200}
\setR{v4.medagent.thresh.s2.ni}{no}
\setR{v4.medagent.thresh.s2.parsefail}{0.04}
\setR{v4.medagent.thresh.s2.pholm}{0.774}
\setR{v4.medagent.thresh.s2.pmcn}{0.774}
\setR{v4.medagent.thresh.s2.r1}{0.32}
\setR{v4.medagent.thresh.s2.r2}{0.00}
\setR{v4.medagent.thresh.s2.r3}{0.01}
\setR{v4.medagent.thresh.s2.r4}{0.00}
\setR{v4.medagent.thresh.s2.rcalls}{1.8}
\setR{v4.medagent.thresh.s2.read}{84}
\setR{v4.medagent.thresh.s2.readn}{0.00}
\setR{v4.medagent.thresh.s2.readobs}{1.54}
\setR{v4.medagent.thresh.s2.rerr}{0.00}
\setR{v4.medagent.thresh.s2.rfuzzy}{0.00}
\setR{v4.medagent.thresh.s2.rtok}{7.4}
\setR{v4.medagent.thresh.s2.score}{60.5}
\setR{v4.medagent.thresh.s2.sig}{}
\setR{v4.medagent.thresh.s2.steps}{2.3}
\setR{v4.medagent.thresh.s2.stok}{0.0}
\setR{v4.medagent.thresh.s2.succ}{60.5}
\setR{v4.medagent.thresh.s2.succ_hi}{67.5}
\setR{v4.medagent.thresh.s2.succ_lo}{54.0}
\setR{v4.medagent.thresh.s2.timeout}{0}
\setR{v4.medagent.thresh.s2.tok}{14.9}
\setR{v4.medagent.thresh.s2.utok}{12.2}
\setR{v4.medagent.thresh.s2.wall}{58.7}
\setR{v4.medagent.thresh.s2.wtok}{16.8}
\setR{v4.medagent.thresh_vs_itr.s0.dcallsp}{\ensuremath{-}0.6}
\setR{v4.medagent.thresh_vs_itr.s0.dcallsp_hi}{+2.0}
\setR{v4.medagent.thresh_vs_itr.s0.dcallsp_lo}{\ensuremath{-}3.5}
\setR{v4.medagent.thresh_vs_itr.s0.dsucc}{+4.0}
\setR{v4.medagent.thresh_vs_itr.s0.dsucc_hi}{+7.5}
\setR{v4.medagent.thresh_vs_itr.s0.dsucc_lo}{+1.0}
\setR{v4.medagent.thresh_vs_itr.s0.dtokp}{+26.8}
\setR{v4.medagent.thresh_vs_itr.s0.dtokp_hi}{+38.2}
\setR{v4.medagent.thresh_vs_itr.s0.dtokp_lo}{+16.3}
\setR{v4.medagent.thresh_vs_itr.s0.n}{200}
\setR{v4.medagent.thresh_vs_itr.s0.nsucc}{125}
\setR{v4.medagent.thresh_vs_itr.s0.nsucc_itr}{117}
\setR{v4.medagent.thresh_vs_itr.s0.read}{83}
\setR{v4.sciw.cand_full.dev.succ}{36.7}
\setR{v4.sciw.cand_full.dev.tok}{215.9}
\setR{v4.sciw.cand_fullr.dev.succ}{43.3}
\setR{v4.sciw.cand_itr_r0.dev.chosen}{}
\setR{v4.sciw.cand_itr_r0.dev.read}{7}
\setR{v4.sciw.cand_itr_r0.dev.succ}{33.3}
\setR{v4.sciw.cand_itr_r0.dev.tok}{238.3}
\setR{v4.sciw.cand_itr_r30.dev.chosen}{}
\setR{v4.sciw.cand_itr_r30.dev.read}{36}
\setR{v4.sciw.cand_itr_r30.dev.succ}{43.3}
\setR{v4.sciw.cand_itr_r30.dev.tok}{215.6}
\setR{v4.sciw.cand_itr_r60.dev.chosen}{\ding{51}}
\setR{v4.sciw.cand_itr_r60.dev.read}{44}
\setR{v4.sciw.cand_itr_r60.dev.succ}{36.7}
\setR{v4.sciw.cand_itr_r60.dev.tok}{200.7}
\setR{v4.sciw.cand_never.dev.succ}{10.0}
\setR{v4.sciw.cand_never.dev.tok}{244.0}
\setR{v4.sciw.cand_thresh_r30.dev.read}{34}
\setR{v4.sciw.cand_thresh_r30.dev.succ}{30.0}
\setR{v4.sciw.cand_thresh_r30.dev.tok}{183.3}
\setR{v4.sciw.cand_thresh_r60.dev.read}{47}
\setR{v4.sciw.cand_thresh_r60.dev.succ}{36.7}
\setR{v4.sciw.cand_thresh_r60.dev.tok}{168.8}
\setR{v4.sciw.data.dev.n}{30}
\setR{v4.sciw.full.lat.cachehit}{91}
\setR{v4.sciw.full.lat.decode}{752}
\setR{v4.sciw.full.lat.env}{38}
\setR{v4.sciw.full.lat.latcalls}{46.3}
\setR{v4.sciw.full.lat.latn}{20}
\setR{v4.sciw.full.lat.latp50}{42.5}
\setR{v4.sciw.full.lat.latp95}{92.8}
\setR{v4.sciw.full.lat.latsteps}{910}
\setR{v4.sciw.full.lat.latsucc}{25}
\setR{v4.sciw.full.lat.latx}{1.00}
\setR{v4.sciw.full.lat.mem}{32.4}
\setR{v4.sciw.full.lat.other}{7}
\setR{v4.sciw.full.lat.prefill}{100}
\setR{v4.sciw.full.lat.reader}{0}
\setR{v4.sciw.full.lat.stepp50}{0.83}
\setR{v4.sciw.full.lat.stepp95}{1.78}
\setR{v4.sciw.full.mean.calls}{41.8}
\setR{v4.sciw.full.mean.cards}{0.00}
\setR{v4.sciw.full.mean.ci}{6.4}
\setR{v4.sciw.full.mean.complete}{yes}
\setR{v4.sciw.full.mean.ctok}{141.0}
\setR{v4.sciw.full.mean.drops}{0.00}
\setR{v4.sciw.full.mean.dtok}{2.29}
\setR{v4.sciw.full.mean.failed}{0}
\setR{v4.sciw.full.mean.gated}{0.00}
\setR{v4.sciw.full.mean.inval}{10.64}
\setR{v4.sciw.full.mean.invprop}{0.00}
\setR{v4.sciw.full.mean.menu}{0.31}
\setR{v4.sciw.full.mean.n}{149}
\setR{v4.sciw.full.mean.parsefail}{1.61}
\setR{v4.sciw.full.mean.r1}{0.00}
\setR{v4.sciw.full.mean.r2}{0.00}
\setR{v4.sciw.full.mean.r3}{0.00}
\setR{v4.sciw.full.mean.r4}{0.00}
\setR{v4.sciw.full.mean.rcalls}{0.0}
\setR{v4.sciw.full.mean.readn}{0.01}
\setR{v4.sciw.full.mean.readobs}{0.00}
\setR{v4.sciw.full.mean.rerr}{0.00}
\setR{v4.sciw.full.mean.rfuzzy}{0.00}
\setR{v4.sciw.full.mean.rtok}{0.0}
\setR{v4.sciw.full.mean.score}{46.6}
\setR{v4.sciw.full.mean.steps}{39.1}
\setR{v4.sciw.full.mean.stok}{0.0}
\setR{v4.sciw.full.mean.succ}{31.3}
\setR{v4.sciw.full.mean.succ_hi}{37.8}
\setR{v4.sciw.full.mean.succ_lo}{25.1}
\setR{v4.sciw.full.mean.timeout}{51}
\setR{v4.sciw.full.mean.tok}{197.9}
\setR{v4.sciw.full.mean.utok}{57.0}
\setR{v4.sciw.full.mean.wall}{377.1}
\setR{v4.sciw.full.mean.wtok}{200.2}
\setR{v4.sciw.full.s0.calls}{41.9}
\setR{v4.sciw.full.s0.cards}{0.00}
\setR{v4.sciw.full.s0.ci}{7.4}
\setR{v4.sciw.full.s0.complete}{yes}
\setR{v4.sciw.full.s0.ctok}{82.1}
\setR{v4.sciw.full.s0.drops}{0.00}
\setR{v4.sciw.full.s0.dtok}{2.30}
\setR{v4.sciw.full.s0.failed}{0}
\setR{v4.sciw.full.s0.gated}{0.00}
\setR{v4.sciw.full.s0.inval}{11.13}
\setR{v4.sciw.full.s0.invprop}{0.00}
\setR{v4.sciw.full.s0.menu}{0.23}
\setR{v4.sciw.full.s0.n}{149}
\setR{v4.sciw.full.s0.parsefail}{1.37}
\setR{v4.sciw.full.s0.r1}{0.00}
\setR{v4.sciw.full.s0.r2}{0.00}
\setR{v4.sciw.full.s0.r3}{0.00}
\setR{v4.sciw.full.s0.r4}{0.00}
\setR{v4.sciw.full.s0.rcalls}{0.0}
\setR{v4.sciw.full.s0.readn}{0.01}
\setR{v4.sciw.full.s0.readobs}{0.00}
\setR{v4.sciw.full.s0.rerr}{0.00}
\setR{v4.sciw.full.s0.rfuzzy}{0.00}
\setR{v4.sciw.full.s0.rtok}{0.0}
\setR{v4.sciw.full.s0.score}{46.7}
\setR{v4.sciw.full.s0.steps}{39.5}
\setR{v4.sciw.full.s0.stok}{0.0}
\setR{v4.sciw.full.s0.succ}{31.5}
\setR{v4.sciw.full.s0.succ_hi}{38.9}
\setR{v4.sciw.full.s0.succ_lo}{24.2}
\setR{v4.sciw.full.s0.timeout}{52}
\setR{v4.sciw.full.s0.tok}{198.1}
\setR{v4.sciw.full.s0.utok}{116.0}
\setR{v4.sciw.full.s0.wall}{693.8}
\setR{v4.sciw.full.s0.wtok}{200.4}
\setR{v4.sciw.full.s1.calls}{41.3}
\setR{v4.sciw.full.s1.cards}{0.00}
\setR{v4.sciw.full.s1.ci}{7.4}
\setR{v4.sciw.full.s1.complete}{yes}
\setR{v4.sciw.full.s1.ctok}{158.6}
\setR{v4.sciw.full.s1.drops}{0.00}
\setR{v4.sciw.full.s1.dtok}{2.25}
\setR{v4.sciw.full.s1.failed}{0}
\setR{v4.sciw.full.s1.gated}{0.00}
\setR{v4.sciw.full.s1.inval}{9.75}
\setR{v4.sciw.full.s1.invprop}{0.00}
\setR{v4.sciw.full.s1.menu}{0.33}
\setR{v4.sciw.full.s1.n}{149}
\setR{v4.sciw.full.s1.parsefail}{2.15}
\setR{v4.sciw.full.s1.r1}{0.00}
\setR{v4.sciw.full.s1.r2}{0.00}
\setR{v4.sciw.full.s1.r3}{0.00}
\setR{v4.sciw.full.s1.r4}{0.00}
\setR{v4.sciw.full.s1.rcalls}{0.0}
\setR{v4.sciw.full.s1.readn}{0.01}
\setR{v4.sciw.full.s1.readobs}{0.00}
\setR{v4.sciw.full.s1.rerr}{0.00}
\setR{v4.sciw.full.s1.rfuzzy}{0.00}
\setR{v4.sciw.full.s1.rtok}{0.0}
\setR{v4.sciw.full.s1.score}{48.0}
\setR{v4.sciw.full.s1.steps}{38.2}
\setR{v4.sciw.full.s1.stok}{0.0}
\setR{v4.sciw.full.s1.succ}{34.2}
\setR{v4.sciw.full.s1.succ_hi}{41.6}
\setR{v4.sciw.full.s1.succ_lo}{26.8}
\setR{v4.sciw.full.s1.timeout}{48}
\setR{v4.sciw.full.s1.tok}{197.1}
\setR{v4.sciw.full.s1.utok}{38.5}
\setR{v4.sciw.full.s1.wall}{292.0}
\setR{v4.sciw.full.s1.wtok}{199.3}
\setR{v4.sciw.full.s2.calls}{42.1}
\setR{v4.sciw.full.s2.cards}{0.00}
\setR{v4.sciw.full.s2.ci}{7.4}
\setR{v4.sciw.full.s2.complete}{yes}
\setR{v4.sciw.full.s2.ctok}{182.2}
\setR{v4.sciw.full.s2.drops}{0.00}
\setR{v4.sciw.full.s2.dtok}{2.30}
\setR{v4.sciw.full.s2.failed}{0}
\setR{v4.sciw.full.s2.gated}{0.00}
\setR{v4.sciw.full.s2.inval}{11.03}
\setR{v4.sciw.full.s2.invprop}{0.00}
\setR{v4.sciw.full.s2.menu}{0.36}
\setR{v4.sciw.full.s2.n}{149}
\setR{v4.sciw.full.s2.parsefail}{1.30}
\setR{v4.sciw.full.s2.r1}{0.00}
\setR{v4.sciw.full.s2.r2}{0.00}
\setR{v4.sciw.full.s2.r3}{0.00}
\setR{v4.sciw.full.s2.r4}{0.00}
\setR{v4.sciw.full.s2.rcalls}{0.0}
\setR{v4.sciw.full.s2.readn}{0.00}
\setR{v4.sciw.full.s2.readobs}{0.00}
\setR{v4.sciw.full.s2.rerr}{0.00}
\setR{v4.sciw.full.s2.rfuzzy}{0.00}
\setR{v4.sciw.full.s2.rtok}{0.0}
\setR{v4.sciw.full.s2.score}{45.0}
\setR{v4.sciw.full.s2.steps}{39.8}
\setR{v4.sciw.full.s2.stok}{0.0}
\setR{v4.sciw.full.s2.succ}{28.2}
\setR{v4.sciw.full.s2.succ_hi}{35.6}
\setR{v4.sciw.full.s2.succ_lo}{20.8}
\setR{v4.sciw.full.s2.timeout}{55}
\setR{v4.sciw.full.s2.tok}{198.7}
\setR{v4.sciw.full.s2.utok}{16.5}
\setR{v4.sciw.full.s2.wall}{145.5}
\setR{v4.sciw.full.s2.wtok}{201.0}
\setR{v4.sciw.fullr.s0.calls}{39.4}
\setR{v4.sciw.fullr.s0.cards}{0.00}
\setR{v4.sciw.fullr.s0.ci}{7.4}
\setR{v4.sciw.fullr.s0.complete}{yes}
\setR{v4.sciw.fullr.s0.ctok}{15.8}
\setR{v4.sciw.fullr.s0.dcallsp}{\ensuremath{-}5.7}
\setR{v4.sciw.fullr.s0.dcallsp_hi}{+1.5}
\setR{v4.sciw.fullr.s0.dcallsp_lo}{\ensuremath{-}12.8}
\setR{v4.sciw.fullr.s0.ddtokp}{\ensuremath{-}8.6}
\setR{v4.sciw.fullr.s0.ddtokp_hi}{+1.7}
\setR{v4.sciw.fullr.s0.ddtokp_lo}{\ensuremath{-}18.2}
\setR{v4.sciw.fullr.s0.drops}{0.00}
\setR{v4.sciw.fullr.s0.dstepsp}{\ensuremath{-}7.4}
\setR{v4.sciw.fullr.s0.dstepsp_hi}{\ensuremath{-}0.6}
\setR{v4.sciw.fullr.s0.dstepsp_lo}{\ensuremath{-}14.2}
\setR{v4.sciw.fullr.s0.dsucc}{\ensuremath{-}1.8}
\setR{v4.sciw.fullr.s0.dsucc_hi}{+5.1}
\setR{v4.sciw.fullr.s0.dsucc_lo}{\ensuremath{-}8.5}
\setR{v4.sciw.fullr.s0.dtok}{2.09}
\setR{v4.sciw.fullr.s0.dtokp}{\ensuremath{-}6.0}
\setR{v4.sciw.fullr.s0.dtokp_hi}{+4.4}
\setR{v4.sciw.fullr.s0.dtokp_lo}{\ensuremath{-}15.9}
\setR{v4.sciw.fullr.s0.dutokp}{+198.7}
\setR{v4.sciw.fullr.s0.dutokp_hi}{+245.6}
\setR{v4.sciw.fullr.s0.dutokp_lo}{+157.8}
\setR{v4.sciw.fullr.s0.dwtokp}{\ensuremath{-}5.8}
\setR{v4.sciw.fullr.s0.dwtokp_hi}{+4.6}
\setR{v4.sciw.fullr.s0.dwtokp_lo}{\ensuremath{-}15.7}
\setR{v4.sciw.fullr.s0.failed}{0}
\setR{v4.sciw.fullr.s0.gated}{0.00}
\setR{v4.sciw.fullr.s0.inval}{4.66}
\setR{v4.sciw.fullr.s0.invprop}{9.34}
\setR{v4.sciw.fullr.s0.menu}{0.33}
\setR{v4.sciw.fullr.s0.n}{149}
\setR{v4.sciw.fullr.s0.ni}{no}
\setR{v4.sciw.fullr.s0.parsefail}{2.11}
\setR{v4.sciw.fullr.s0.pholm}{1.000}
\setR{v4.sciw.fullr.s0.pmcn}{0.711}
\setR{v4.sciw.fullr.s0.r1}{0.00}
\setR{v4.sciw.fullr.s0.r2}{1.48}
\setR{v4.sciw.fullr.s0.r3}{5.92}
\setR{v4.sciw.fullr.s0.r4}{1.93}
\setR{v4.sciw.fullr.s0.rcalls}{9.5}
\setR{v4.sciw.fullr.s0.readn}{0.02}
\setR{v4.sciw.fullr.s0.readobs}{0.00}
\setR{v4.sciw.fullr.s0.rerr}{0.00}
\setR{v4.sciw.fullr.s0.rfuzzy}{0.00}
\setR{v4.sciw.fullr.s0.rtok}{2.5}
\setR{v4.sciw.fullr.s0.score}{45.3}
\setR{v4.sciw.fullr.s0.sig}{}
\setR{v4.sciw.fullr.s0.steps}{36.2}
\setR{v4.sciw.fullr.s0.stok}{0.0}
\setR{v4.sciw.fullr.s0.succ}{29.5}
\setR{v4.sciw.fullr.s0.succ_hi}{36.9}
\setR{v4.sciw.fullr.s0.succ_lo}{22.1}
\setR{v4.sciw.fullr.s0.timeout}{43}
\setR{v4.sciw.fullr.s0.tok}{186.0}
\setR{v4.sciw.fullr.s0.utok}{170.2}
\setR{v4.sciw.fullr.s0.wall}{723.4}
\setR{v4.sciw.fullr.s0.wtok}{188.6}
\setR{v4.sciw.fullr_fuzzy.s0.calls}{44.5}
\setR{v4.sciw.fullr_fuzzy.s0.cards}{0.00}
\setR{v4.sciw.fullr_fuzzy.s0.ci}{7.0}
\setR{v4.sciw.fullr_fuzzy.s0.complete}{yes}
\setR{v4.sciw.fullr_fuzzy.s0.ctok}{39.9}
\setR{v4.sciw.fullr_fuzzy.s0.dcallsp}{+6.5}
\setR{v4.sciw.fullr_fuzzy.s0.dcallsp_hi}{+13.6}
\setR{v4.sciw.fullr_fuzzy.s0.dcallsp_lo}{\ensuremath{-}0.2}
\setR{v4.sciw.fullr_fuzzy.s0.ddtokp}{+8.0}
\setR{v4.sciw.fullr_fuzzy.s0.ddtokp_hi}{+18.5}
\setR{v4.sciw.fullr_fuzzy.s0.ddtokp_lo}{\ensuremath{-}1.5}
\setR{v4.sciw.fullr_fuzzy.s0.drops}{0.00}
\setR{v4.sciw.fullr_fuzzy.s0.dstepsp}{+4.5}
\setR{v4.sciw.fullr_fuzzy.s0.dstepsp_hi}{+10.1}
\setR{v4.sciw.fullr_fuzzy.s0.dstepsp_lo}{\ensuremath{-}0.7}
\setR{v4.sciw.fullr_fuzzy.s0.dsucc}{\ensuremath{-}2.5}
\setR{v4.sciw.fullr_fuzzy.s0.dsucc_hi}{+3.1}
\setR{v4.sciw.fullr_fuzzy.s0.dsucc_lo}{\ensuremath{-}8.1}
\setR{v4.sciw.fullr_fuzzy.s0.dtok}{2.47}
\setR{v4.sciw.fullr_fuzzy.s0.dtokp}{+9.8}
\setR{v4.sciw.fullr_fuzzy.s0.dtokp_hi}{+21.1}
\setR{v4.sciw.fullr_fuzzy.s0.dtokp_lo}{\ensuremath{-}0.1}
\setR{v4.sciw.fullr_fuzzy.s0.dutokp}{+211.6}
\setR{v4.sciw.fullr_fuzzy.s0.dutokp_hi}{+253.3}
\setR{v4.sciw.fullr_fuzzy.s0.dutokp_lo}{+176.5}
\setR{v4.sciw.fullr_fuzzy.s0.dwtokp}{+9.8}
\setR{v4.sciw.fullr_fuzzy.s0.dwtokp_hi}{+21.1}
\setR{v4.sciw.fullr_fuzzy.s0.dwtokp_lo}{\ensuremath{-}0.1}
\setR{v4.sciw.fullr_fuzzy.s0.failed}{0}
\setR{v4.sciw.fullr_fuzzy.s0.gated}{0.00}
\setR{v4.sciw.fullr_fuzzy.s0.inval}{10.74}
\setR{v4.sciw.fullr_fuzzy.s0.invprop}{16.11}
\setR{v4.sciw.fullr_fuzzy.s0.menu}{0.28}
\setR{v4.sciw.fullr_fuzzy.s0.n}{149}
\setR{v4.sciw.fullr_fuzzy.s0.ni}{no}
\setR{v4.sciw.fullr_fuzzy.s0.parsefail}{2.53}
\setR{v4.sciw.fullr_fuzzy.s0.pholm}{1.000}
\setR{v4.sciw.fullr_fuzzy.s0.pmcn}{0.839}
\setR{v4.sciw.fullr_fuzzy.s0.r1}{0.00}
\setR{v4.sciw.fullr_fuzzy.s0.r2}{0.00}
\setR{v4.sciw.fullr_fuzzy.s0.r3}{0.00}
\setR{v4.sciw.fullr_fuzzy.s0.r4}{0.00}
\setR{v4.sciw.fullr_fuzzy.s0.rcalls}{0.0}
\setR{v4.sciw.fullr_fuzzy.s0.readn}{0.00}
\setR{v4.sciw.fullr_fuzzy.s0.readobs}{0.00}
\setR{v4.sciw.fullr_fuzzy.s0.rerr}{0.00}
\setR{v4.sciw.fullr_fuzzy.s0.rfuzzy}{0.65}
\setR{v4.sciw.fullr_fuzzy.s0.rtok}{0.0}
\setR{v4.sciw.fullr_fuzzy.s0.score}{46.7}
\setR{v4.sciw.fullr_fuzzy.s0.sig}{}
\setR{v4.sciw.fullr_fuzzy.s0.steps}{40.9}
\setR{v4.sciw.fullr_fuzzy.s0.stok}{0.0}
\setR{v4.sciw.fullr_fuzzy.s0.succ}{28.9}
\setR{v4.sciw.fullr_fuzzy.s0.succ_hi}{36.2}
\setR{v4.sciw.fullr_fuzzy.s0.succ_lo}{22.1}
\setR{v4.sciw.fullr_fuzzy.s0.timeout}{56}
\setR{v4.sciw.fullr_fuzzy.s0.tok}{217.4}
\setR{v4.sciw.fullr_fuzzy.s0.utok}{177.6}
\setR{v4.sciw.fullr_fuzzy.s0.wall}{757.3}
\setR{v4.sciw.fullr_fuzzy.s0.wtok}{219.9}
\setR{v4.sciw.gate.dev.auc}{0.30}
\setR{v4.sciw.gate.dev.auc_noconf}{0.27}
\setR{v4.sciw.gate.dev.auc_noconf_hi}{0.67}
\setR{v4.sciw.gate.dev.auc_noconf_lo}{0.19}
\setR{v4.sciw.gate.dev.auc_thresh}{0.64}
\setR{v4.sciw.gate.dev.chg}{43.1}
\setR{v4.sciw.gate.dev.eps}{40}
\setR{v4.sciw.gate.dev.pairs}{216}
\setR{v4.sciw.itr.lat.cachehit}{90}
\setR{v4.sciw.itr.lat.decode}{755}
\setR{v4.sciw.itr.lat.env}{41}
\setR{v4.sciw.itr.lat.latcalls}{42.0}
\setR{v4.sciw.itr.lat.latn}{20}
\setR{v4.sciw.itr.lat.latp50}{35.4}
\setR{v4.sciw.itr.lat.latp95}{71.4}
\setR{v4.sciw.itr.lat.latsteps}{805}
\setR{v4.sciw.itr.lat.latsucc}{35}
\setR{v4.sciw.itr.lat.latx}{0.83}
\setR{v4.sciw.itr.lat.mem}{32.5}
\setR{v4.sciw.itr.lat.other}{14}
\setR{v4.sciw.itr.lat.prefill}{101}
\setR{v4.sciw.itr.lat.reader}{44}
\setR{v4.sciw.itr.lat.stepp50}{0.90}
\setR{v4.sciw.itr.lat.stepp95}{1.63}
\setR{v4.sciw.itr.mean.calls}{38.0}
\setR{v4.sciw.itr.mean.cards}{5.46}
\setR{v4.sciw.itr.mean.ci}{5.9}
\setR{v4.sciw.itr.mean.complete}{yes}
\setR{v4.sciw.itr.mean.ctok}{85.1}
\setR{v4.sciw.itr.mean.dcallsp}{\ensuremath{-}9.1}
\setR{v4.sciw.itr.mean.dcallsp_hi}{\ensuremath{-}2.2}
\setR{v4.sciw.itr.mean.dcallsp_lo}{\ensuremath{-}15.7}
\setR{v4.sciw.itr.mean.ddtokp}{\ensuremath{-}9.3}
\setR{v4.sciw.itr.mean.ddtokp_hi}{+0.1}
\setR{v4.sciw.itr.mean.ddtokp_lo}{\ensuremath{-}18.0}
\setR{v4.sciw.itr.mean.drops}{0.00}
\setR{v4.sciw.itr.mean.dstepsp}{\ensuremath{-}10.3}
\setR{v4.sciw.itr.mean.dstepsp_hi}{\ensuremath{-}3.7}
\setR{v4.sciw.itr.mean.dstepsp_lo}{\ensuremath{-}16.7}
\setR{v4.sciw.itr.mean.dsucc}{\ensuremath{-}0.2}
\setR{v4.sciw.itr.mean.dsucc_hi}{+5.4}
\setR{v4.sciw.itr.mean.dsucc_lo}{\ensuremath{-}5.8}
\setR{v4.sciw.itr.mean.dtok}{2.07}
\setR{v4.sciw.itr.mean.dtokp}{\ensuremath{-}13.2}
\setR{v4.sciw.itr.mean.dtokp_hi}{\ensuremath{-}4.6}
\setR{v4.sciw.itr.mean.dtokp_lo}{\ensuremath{-}21.4}
\setR{v4.sciw.itr.mean.dutokp}{+52.1}
\setR{v4.sciw.itr.mean.dutokp_hi}{+75.3}
\setR{v4.sciw.itr.mean.dutokp_lo}{+32.1}
\setR{v4.sciw.itr.mean.dwtokp}{\ensuremath{-}12.6}
\setR{v4.sciw.itr.mean.dwtokp_hi}{\ensuremath{-}3.9}
\setR{v4.sciw.itr.mean.dwtokp_lo}{\ensuremath{-}20.8}
\setR{v4.sciw.itr.mean.failed}{0}
\setR{v4.sciw.itr.mean.gated}{7.99}
\setR{v4.sciw.itr.mean.inval}{4.36}
\setR{v4.sciw.itr.mean.invprop}{7.94}
\setR{v4.sciw.itr.mean.menu}{0.26}
\setR{v4.sciw.itr.mean.n}{149}
\setR{v4.sciw.itr.mean.ni}{no}
\setR{v4.sciw.itr.mean.parsefail}{1.03}
\setR{v4.sciw.itr.mean.pholm}{1.000}
\setR{v4.sciw.itr.mean.pmcn}{0.690}
\setR{v4.sciw.itr.mean.r1}{0.00}
\setR{v4.sciw.itr.mean.r2}{1.37}
\setR{v4.sciw.itr.mean.r3}{5.59}
\setR{v4.sciw.itr.mean.r4}{0.99}
\setR{v4.sciw.itr.mean.rcalls}{16.1}
\setR{v4.sciw.itr.mean.read}{32}
\setR{v4.sciw.itr.mean.readn}{0.83}
\setR{v4.sciw.itr.mean.readobs}{2.53}
\setR{v4.sciw.itr.mean.rerr}{0.00}
\setR{v4.sciw.itr.mean.rfuzzy}{0.00}
\setR{v4.sciw.itr.mean.rtok}{5.1}
\setR{v4.sciw.itr.mean.score}{47.0}
\setR{v4.sciw.itr.mean.sig}{}
\setR{v4.sciw.itr.mean.steps}{35.1}
\setR{v4.sciw.itr.mean.stok}{0.0}
\setR{v4.sciw.itr.mean.succ}{31.1}
\setR{v4.sciw.itr.mean.succ_hi}{37.1}
\setR{v4.sciw.itr.mean.succ_lo}{25.3}
\setR{v4.sciw.itr.mean.timeout}{43}
\setR{v4.sciw.itr.mean.tok}{171.8}
\setR{v4.sciw.itr.mean.utok}{86.7}
\setR{v4.sciw.itr.mean.wall}{382.7}
\setR{v4.sciw.itr.mean.wtok}{174.9}
\setR{v4.sciw.itr.s0.calls}{38.0}
\setR{v4.sciw.itr.s0.cards}{5.76}
\setR{v4.sciw.itr.s0.ci}{7.4}
\setR{v4.sciw.itr.s0.complete}{yes}
\setR{v4.sciw.itr.s0.ctok}{26.9}
\setR{v4.sciw.itr.s0.dcallsp}{\ensuremath{-}9.2}
\setR{v4.sciw.itr.s0.dcallsp_hi}{\ensuremath{-}0.3}
\setR{v4.sciw.itr.s0.dcallsp_lo}{\ensuremath{-}17.5}
\setR{v4.sciw.itr.s0.ddtokp}{\ensuremath{-}10.8}
\setR{v4.sciw.itr.s0.ddtokp_hi}{+1.5}
\setR{v4.sciw.itr.s0.ddtokp_lo}{\ensuremath{-}21.6}
\setR{v4.sciw.itr.s0.drops}{0.00}
\setR{v4.sciw.itr.s0.dstepsp}{\ensuremath{-}10.9}
\setR{v4.sciw.itr.s0.dstepsp_hi}{\ensuremath{-}2.2}
\setR{v4.sciw.itr.s0.dstepsp_lo}{\ensuremath{-}19.2}
\setR{v4.sciw.itr.s0.dsucc}{+1.3}
\setR{v4.sciw.itr.s0.dsucc_hi}{+10.1}
\setR{v4.sciw.itr.s0.dsucc_lo}{\ensuremath{-}7.4}
\setR{v4.sciw.itr.s0.dtok}{2.05}
\setR{v4.sciw.itr.s0.dtokp}{\ensuremath{-}12.5}
\setR{v4.sciw.itr.s0.dtokp_hi}{\ensuremath{-}0.2}
\setR{v4.sciw.itr.s0.dtokp_lo}{\ensuremath{-}23.5}
\setR{v4.sciw.itr.s0.dutokp}{+26.3}
\setR{v4.sciw.itr.s0.dutokp_hi}{+49.2}
\setR{v4.sciw.itr.s0.dutokp_lo}{+6.7}
\setR{v4.sciw.itr.s0.dwtokp}{\ensuremath{-}11.9}
\setR{v4.sciw.itr.s0.dwtokp_hi}{+0.5}
\setR{v4.sciw.itr.s0.dwtokp_lo}{\ensuremath{-}23.0}
\setR{v4.sciw.itr.s0.epsucc_r2}{30}
\setR{v4.sciw.itr.s0.epsucc_r3}{29}
\setR{v4.sciw.itr.s0.epsucc_r4}{13}
\setR{v4.sciw.itr.s0.failed}{0}
\setR{v4.sciw.itr.s0.forced_b0}{147}
\setR{v4.sciw.itr.s0.forced_b250}{2}
\setR{v4.sciw.itr.s0.gated}{8.34}
\setR{v4.sciw.itr.s0.inval}{5.43}
\setR{v4.sciw.itr.s0.invprop}{7.40}
\setR{v4.sciw.itr.s0.meanl_b0}{126}
\setR{v4.sciw.itr.s0.meanl_b250}{265}
\setR{v4.sciw.itr.s0.menu}{0.23}
\setR{v4.sciw.itr.s0.n}{149}
\setR{v4.sciw.itr.s0.n_r2}{175}
\setR{v4.sciw.itr.s0.n_r3}{731}
\setR{v4.sciw.itr.s0.n_r4}{197}
\setR{v4.sciw.itr.s0.ni}{no}
\setR{v4.sciw.itr.s0.nobs_b0}{1210}
\setR{v4.sciw.itr.s0.nobs_b250}{33}
\setR{v4.sciw.itr.s0.parsefail}{0.87}
\setR{v4.sciw.itr.s0.pholm}{0.878}
\setR{v4.sciw.itr.s0.pmcn}{0.878}
\setR{v4.sciw.itr.s0.r1}{0.00}
\setR{v4.sciw.itr.s0.r2}{1.17}
\setR{v4.sciw.itr.s0.r3}{4.91}
\setR{v4.sciw.itr.s0.r4}{1.32}
\setR{v4.sciw.itr.s0.rcalls}{15.8}
\setR{v4.sciw.itr.s0.read}{31}
\setR{v4.sciw.itr.s0.read_b0}{31}
\setR{v4.sciw.itr.s0.read_b250}{21}
\setR{v4.sciw.itr.s0.readn}{0.97}
\setR{v4.sciw.itr.s0.readobs}{2.58}
\setR{v4.sciw.itr.s0.rerr}{0.00}
\setR{v4.sciw.itr.s0.rfuzzy}{0.00}
\setR{v4.sciw.itr.s0.rtok}{5.1}
\setR{v4.sciw.itr.s0.saved_b0}{39}
\setR{v4.sciw.itr.s0.saved_b250}{62}
\setR{v4.sciw.itr.s0.score}{48.4}
\setR{v4.sciw.itr.s0.sig}{}
\setR{v4.sciw.itr.s0.steps}{35.2}
\setR{v4.sciw.itr.s0.stok}{0.0}
\setR{v4.sciw.itr.s0.succ}{32.9}
\setR{v4.sciw.itr.s0.succ_hi}{40.3}
\setR{v4.sciw.itr.s0.succ_lo}{25.5}
\setR{v4.sciw.itr.s0.timeout}{44}
\setR{v4.sciw.itr.s0.tok}{173.4}
\setR{v4.sciw.itr.s0.utok}{146.5}
\setR{v4.sciw.itr.s0.valid_r2}{98}
\setR{v4.sciw.itr.s0.valid_r3}{49}
\setR{v4.sciw.itr.s0.valid_r4}{5}
\setR{v4.sciw.itr.s0.wall}{613.1}
\setR{v4.sciw.itr.s0.wtok}{176.5}
\setR{v4.sciw.itr.s1.calls}{37.4}
\setR{v4.sciw.itr.s1.cards}{5.11}
\setR{v4.sciw.itr.s1.ci}{7.4}
\setR{v4.sciw.itr.s1.complete}{yes}
\setR{v4.sciw.itr.s1.ctok}{109.4}
\setR{v4.sciw.itr.s1.dcallsp}{\ensuremath{-}10.7}
\setR{v4.sciw.itr.s1.dcallsp_hi}{\ensuremath{-}1.4}
\setR{v4.sciw.itr.s1.dcallsp_lo}{\ensuremath{-}19.2}
\setR{v4.sciw.itr.s1.ddtokp}{\ensuremath{-}10.7}
\setR{v4.sciw.itr.s1.ddtokp_hi}{+2.4}
\setR{v4.sciw.itr.s1.ddtokp_lo}{\ensuremath{-}22.3}
\setR{v4.sciw.itr.s1.drops}{0.00}
\setR{v4.sciw.itr.s1.dstepsp}{\ensuremath{-}12.4}
\setR{v4.sciw.itr.s1.dstepsp_hi}{\ensuremath{-}3.4}
\setR{v4.sciw.itr.s1.dstepsp_lo}{\ensuremath{-}20.6}
\setR{v4.sciw.itr.s1.dsucc}{\ensuremath{-}2.0}
\setR{v4.sciw.itr.s1.dsucc_hi}{+6.0}
\setR{v4.sciw.itr.s1.dsucc_lo}{\ensuremath{-}10.1}
\setR{v4.sciw.itr.s1.dtok}{2.05}
\setR{v4.sciw.itr.s1.dtokp}{\ensuremath{-}15.6}
\setR{v4.sciw.itr.s1.dtokp_hi}{\ensuremath{-}3.3}
\setR{v4.sciw.itr.s1.dtokp_lo}{\ensuremath{-}26.5}
\setR{v4.sciw.itr.s1.dutokp}{\ensuremath{-}50.2}
\setR{v4.sciw.itr.s1.dutokp_hi}{\ensuremath{-}36.3}
\setR{v4.sciw.itr.s1.dutokp_lo}{\ensuremath{-}62.1}
\setR{v4.sciw.itr.s1.dwtokp}{\ensuremath{-}15.0}
\setR{v4.sciw.itr.s1.dwtokp_hi}{\ensuremath{-}2.7}
\setR{v4.sciw.itr.s1.dwtokp_lo}{\ensuremath{-}26.0}
\setR{v4.sciw.itr.s1.failed}{0}
\setR{v4.sciw.itr.s1.gated}{7.62}
\setR{v4.sciw.itr.s1.inval}{4.16}
\setR{v4.sciw.itr.s1.invprop}{8.03}
\setR{v4.sciw.itr.s1.menu}{0.21}
\setR{v4.sciw.itr.s1.n}{149}
\setR{v4.sciw.itr.s1.ni}{no}
\setR{v4.sciw.itr.s1.parsefail}{1.04}
\setR{v4.sciw.itr.s1.pholm}{0.743}
\setR{v4.sciw.itr.s1.pmcn}{0.743}
\setR{v4.sciw.itr.s1.r1}{0.00}
\setR{v4.sciw.itr.s1.r2}{1.56}
\setR{v4.sciw.itr.s1.r3}{5.49}
\setR{v4.sciw.itr.s1.r4}{0.99}
\setR{v4.sciw.itr.s1.rcalls}{15.7}
\setR{v4.sciw.itr.s1.read}{33}
\setR{v4.sciw.itr.s1.readn}{0.74}
\setR{v4.sciw.itr.s1.readobs}{2.50}
\setR{v4.sciw.itr.s1.rerr}{0.00}
\setR{v4.sciw.itr.s1.rfuzzy}{0.00}
\setR{v4.sciw.itr.s1.rtok}{5.0}
\setR{v4.sciw.itr.s1.score}{44.7}
\setR{v4.sciw.itr.s1.sig}{}
\setR{v4.sciw.itr.s1.steps}{34.6}
\setR{v4.sciw.itr.s1.stok}{0.0}
\setR{v4.sciw.itr.s1.succ}{29.5}
\setR{v4.sciw.itr.s1.succ_hi}{36.9}
\setR{v4.sciw.itr.s1.succ_lo}{22.1}
\setR{v4.sciw.itr.s1.timeout}{42}
\setR{v4.sciw.itr.s1.tok}{167.2}
\setR{v4.sciw.itr.s1.utok}{57.8}
\setR{v4.sciw.itr.s1.wall}{265.7}
\setR{v4.sciw.itr.s1.wtok}{170.3}
\setR{v4.sciw.itr.s2.calls}{38.5}
\setR{v4.sciw.itr.s2.cards}{5.50}
\setR{v4.sciw.itr.s2.ci}{7.4}
\setR{v4.sciw.itr.s2.complete}{yes}
\setR{v4.sciw.itr.s2.ctok}{119.1}
\setR{v4.sciw.itr.s2.dcallsp}{\ensuremath{-}7.9}
\setR{v4.sciw.itr.s2.dcallsp_hi}{+2.3}
\setR{v4.sciw.itr.s2.dcallsp_lo}{\ensuremath{-}17.0}
\setR{v4.sciw.itr.s2.ddtokp}{\ensuremath{-}7.8}
\setR{v4.sciw.itr.s2.ddtokp_hi}{+6.1}
\setR{v4.sciw.itr.s2.ddtokp_lo}{\ensuremath{-}19.8}
\setR{v4.sciw.itr.s2.drops}{0.00}
\setR{v4.sciw.itr.s2.dstepsp}{\ensuremath{-}9.9}
\setR{v4.sciw.itr.s2.dstepsp_hi}{\ensuremath{-}0.4}
\setR{v4.sciw.itr.s2.dstepsp_lo}{\ensuremath{-}18.6}
\setR{v4.sciw.itr.s2.dsucc}{\ensuremath{-}0.7}
\setR{v4.sciw.itr.s2.dsucc_hi}{+7.4}
\setR{v4.sciw.itr.s2.dsucc_lo}{\ensuremath{-}8.7}
\setR{v4.sciw.itr.s2.dtok}{2.12}
\setR{v4.sciw.itr.s2.dtokp}{\ensuremath{-}11.8}
\setR{v4.sciw.itr.s2.dtokp_hi}{+1.3}
\setR{v4.sciw.itr.s2.dtokp_lo}{\ensuremath{-}23.4}
\setR{v4.sciw.itr.s2.dutokp}{\ensuremath{-}52.0}
\setR{v4.sciw.itr.s2.dutokp_hi}{\ensuremath{-}38.0}
\setR{v4.sciw.itr.s2.dutokp_lo}{\ensuremath{-}63.2}
\setR{v4.sciw.itr.s2.dwtokp}{\ensuremath{-}11.2}
\setR{v4.sciw.itr.s2.dwtokp_hi}{+2.0}
\setR{v4.sciw.itr.s2.dwtokp_lo}{\ensuremath{-}22.9}
\setR{v4.sciw.itr.s2.failed}{0}
\setR{v4.sciw.itr.s2.gated}{8.01}
\setR{v4.sciw.itr.s2.inval}{3.48}
\setR{v4.sciw.itr.s2.invprop}{8.40}
\setR{v4.sciw.itr.s2.menu}{0.33}
\setR{v4.sciw.itr.s2.n}{149}
\setR{v4.sciw.itr.s2.ni}{no}
\setR{v4.sciw.itr.s2.parsefail}{1.19}
\setR{v4.sciw.itr.s2.pholm}{1.000}
\setR{v4.sciw.itr.s2.pmcn}{1.000}
\setR{v4.sciw.itr.s2.r1}{0.00}
\setR{v4.sciw.itr.s2.r2}{1.38}
\setR{v4.sciw.itr.s2.r3}{6.36}
\setR{v4.sciw.itr.s2.r4}{0.65}
\setR{v4.sciw.itr.s2.rcalls}{16.6}
\setR{v4.sciw.itr.s2.read}{31}
\setR{v4.sciw.itr.s2.readn}{0.79}
\setR{v4.sciw.itr.s2.readobs}{2.52}
\setR{v4.sciw.itr.s2.rerr}{0.00}
\setR{v4.sciw.itr.s2.rfuzzy}{0.00}
\setR{v4.sciw.itr.s2.rtok}{5.2}
\setR{v4.sciw.itr.s2.score}{48.0}
\setR{v4.sciw.itr.s2.sig}{}
\setR{v4.sciw.itr.s2.steps}{35.6}
\setR{v4.sciw.itr.s2.stok}{0.0}
\setR{v4.sciw.itr.s2.succ}{30.9}
\setR{v4.sciw.itr.s2.succ_hi}{38.3}
\setR{v4.sciw.itr.s2.succ_lo}{23.5}
\setR{v4.sciw.itr.s2.timeout}{43}
\setR{v4.sciw.itr.s2.tok}{174.8}
\setR{v4.sciw.itr.s2.utok}{55.7}
\setR{v4.sciw.itr.s2.wall}{269.2}
\setR{v4.sciw.itr.s2.wtok}{178.0}
\setR{v4.sciw.itrnor.s0.calls}{47.0}
\setR{v4.sciw.itrnor.s0.cards}{6.68}
\setR{v4.sciw.itrnor.s0.ci}{7.0}
\setR{v4.sciw.itrnor.s0.complete}{yes}
\setR{v4.sciw.itrnor.s0.ctok}{41.0}
\setR{v4.sciw.itrnor.s0.dcallsp}{+12.6}
\setR{v4.sciw.itrnor.s0.dcallsp_hi}{+20.1}
\setR{v4.sciw.itrnor.s0.dcallsp_lo}{+5.4}
\setR{v4.sciw.itrnor.s0.ddtokp}{+22.1}
\setR{v4.sciw.itrnor.s0.ddtokp_hi}{+34.6}
\setR{v4.sciw.itrnor.s0.ddtokp_lo}{+10.7}
\setR{v4.sciw.itrnor.s0.drops}{0.00}
\setR{v4.sciw.itrnor.s0.dstepsp}{+8.6}
\setR{v4.sciw.itrnor.s0.dstepsp_hi}{+14.9}
\setR{v4.sciw.itrnor.s0.dstepsp_lo}{+2.6}
\setR{v4.sciw.itrnor.s0.dsucc}{\ensuremath{-}5.8}
\setR{v4.sciw.itrnor.s0.dsucc_hi}{+0.4}
\setR{v4.sciw.itrnor.s0.dsucc_lo}{\ensuremath{-}11.9}
\setR{v4.sciw.itrnor.s0.dtok}{2.79}
\setR{v4.sciw.itrnor.s0.dtokp}{+17.1}
\setR{v4.sciw.itrnor.s0.dtokp_hi}{+28.2}
\setR{v4.sciw.itrnor.s0.dtokp_lo}{+6.8}
\setR{v4.sciw.itrnor.s0.dutokp}{+234.7}
\setR{v4.sciw.itrnor.s0.dutokp_hi}{+285.6}
\setR{v4.sciw.itrnor.s0.dutokp_lo}{+192.3}
\setR{v4.sciw.itrnor.s0.dwtokp}{+17.6}
\setR{v4.sciw.itrnor.s0.dwtokp_hi}{+28.8}
\setR{v4.sciw.itrnor.s0.dwtokp_lo}{+7.3}
\setR{v4.sciw.itrnor.s0.failed}{0}
\setR{v4.sciw.itrnor.s0.gated}{10.58}
\setR{v4.sciw.itrnor.s0.inval}{11.95}
\setR{v4.sciw.itrnor.s0.invprop}{0.00}
\setR{v4.sciw.itrnor.s0.menu}{0.36}
\setR{v4.sciw.itrnor.s0.n}{149}
\setR{v4.sciw.itrnor.s0.ni}{no}
\setR{v4.sciw.itrnor.s0.parsefail}{2.12}
\setR{v4.sciw.itrnor.s0.pholm}{1.000}
\setR{v4.sciw.itrnor.s0.pmcn}{0.720}
\setR{v4.sciw.itrnor.s0.r1}{0.00}
\setR{v4.sciw.itrnor.s0.r2}{0.00}
\setR{v4.sciw.itrnor.s0.r3}{0.00}
\setR{v4.sciw.itrnor.s0.r4}{0.00}
\setR{v4.sciw.itrnor.s0.rcalls}{10.6}
\setR{v4.sciw.itrnor.s0.read}{37}
\setR{v4.sciw.itrnor.s0.readn}{1.38}
\setR{v4.sciw.itrnor.s0.readobs}{3.90}
\setR{v4.sciw.itrnor.s0.rerr}{0.00}
\setR{v4.sciw.itrnor.s0.rfuzzy}{0.00}
\setR{v4.sciw.itrnor.s0.rtok}{4.0}
\setR{v4.sciw.itrnor.s0.score}{39.3}
\setR{v4.sciw.itrnor.s0.sig}{}
\setR{v4.sciw.itrnor.s0.steps}{42.5}
\setR{v4.sciw.itrnor.s0.stok}{0.0}
\setR{v4.sciw.itrnor.s0.succ}{25.5}
\setR{v4.sciw.itrnor.s0.succ_hi}{32.9}
\setR{v4.sciw.itrnor.s0.succ_lo}{18.8}
\setR{v4.sciw.itrnor.s0.timeout}{57}
\setR{v4.sciw.itrnor.s0.tok}{231.8}
\setR{v4.sciw.itrnor.s0.utok}{190.7}
\setR{v4.sciw.itrnor.s0.wall}{799.8}
\setR{v4.sciw.itrnor.s0.wtok}{235.4}
\setR{v4.sciw.itrnor_vs_itr.s0.dcallsp}{+23.6}
\setR{v4.sciw.itrnor_vs_itr.s0.dcallsp_hi}{+35.6}
\setR{v4.sciw.itrnor_vs_itr.s0.dcallsp_lo}{+13.3}
\setR{v4.sciw.itrnor_vs_itr.s0.dsucc}{\ensuremath{-}7.4}
\setR{v4.sciw.itrnor_vs_itr.s0.dsucc_hi}{\ensuremath{-}0.7}
\setR{v4.sciw.itrnor_vs_itr.s0.dsucc_lo}{\ensuremath{-}14.1}
\setR{v4.sciw.itrnor_vs_itr.s0.dtokp}{+33.7}
\setR{v4.sciw.itrnor_vs_itr.s0.dtokp_hi}{+50.5}
\setR{v4.sciw.itrnor_vs_itr.s0.dtokp_lo}{+19.7}
\setR{v4.sciw.itrnor_vs_itr.s0.n}{149}
\setR{v4.sciw.itrnor_vs_itr.s0.nsucc}{38}
\setR{v4.sciw.itrnor_vs_itr.s0.nsucc_itr}{49}
\setR{v4.sciw.itrnor_vs_itr.s0.read}{37}
\setR{v4.sciw.llmread.s0.calls}{43.4}
\setR{v4.sciw.llmread.s0.cards}{14.03}
\setR{v4.sciw.llmread.s0.ci}{7.0}
\setR{v4.sciw.llmread.s0.complete}{yes}
\setR{v4.sciw.llmread.s0.ctok}{33.8}
\setR{v4.sciw.llmread.s0.dcallsp}{+4.0}
\setR{v4.sciw.llmread.s0.dcallsp_hi}{+14.0}
\setR{v4.sciw.llmread.s0.dcallsp_lo}{\ensuremath{-}5.2}
\setR{v4.sciw.llmread.s0.ddtokp}{+4.3}
\setR{v4.sciw.llmread.s0.ddtokp_hi}{+17.2}
\setR{v4.sciw.llmread.s0.ddtokp_lo}{\ensuremath{-}7.5}
\setR{v4.sciw.llmread.s0.drops}{0.00}
\setR{v4.sciw.llmread.s0.dstepsp}{\ensuremath{-}1.8}
\setR{v4.sciw.llmread.s0.dstepsp_hi}{+7.1}
\setR{v4.sciw.llmread.s0.dstepsp_lo}{\ensuremath{-}10.2}
\setR{v4.sciw.llmread.s0.dsucc}{\ensuremath{-}5.8}
\setR{v4.sciw.llmread.s0.dsucc_hi}{+2.2}
\setR{v4.sciw.llmread.s0.dsucc_lo}{\ensuremath{-}13.9}
\setR{v4.sciw.llmread.s0.dtok}{2.38}
\setR{v4.sciw.llmread.s0.dtokp}{+7.4}
\setR{v4.sciw.llmread.s0.dtokp_hi}{+21.0}
\setR{v4.sciw.llmread.s0.dtokp_lo}{\ensuremath{-}5.2}
\setR{v4.sciw.llmread.s0.dutokp}{+213.6}
\setR{v4.sciw.llmread.s0.dutokp_hi}{+265.0}
\setR{v4.sciw.llmread.s0.dutokp_lo}{+168.9}
\setR{v4.sciw.llmread.s0.dwtokp}{+8.1}
\setR{v4.sciw.llmread.s0.dwtokp_hi}{+21.8}
\setR{v4.sciw.llmread.s0.dwtokp_lo}{\ensuremath{-}4.6}
\setR{v4.sciw.llmread.s0.failed}{0}
\setR{v4.sciw.llmread.s0.gated}{14.03}
\setR{v4.sciw.llmread.s0.inval}{4.36}
\setR{v4.sciw.llmread.s0.invprop}{6.72}
\setR{v4.sciw.llmread.s0.menu}{0.42}
\setR{v4.sciw.llmread.s0.n}{149}
\setR{v4.sciw.llmread.s0.ni}{no}
\setR{v4.sciw.llmread.s0.parsefail}{1.46}
\setR{v4.sciw.llmread.s0.pholm}{1.000}
\setR{v4.sciw.llmread.s0.pmcn}{0.755}
\setR{v4.sciw.llmread.s0.r1}{0.00}
\setR{v4.sciw.llmread.s0.r2}{0.79}
\setR{v4.sciw.llmread.s0.r3}{4.91}
\setR{v4.sciw.llmread.s0.r4}{1.02}
\setR{v4.sciw.llmread.s0.rcalls}{20.8}
\setR{v4.sciw.llmread.s0.read}{0}
\setR{v4.sciw.llmread.s0.readn}{2.52}
\setR{v4.sciw.llmread.s0.readobs}{0.00}
\setR{v4.sciw.llmread.s0.rerr}{0.00}
\setR{v4.sciw.llmread.s0.rfuzzy}{0.00}
\setR{v4.sciw.llmread.s0.rtok}{7.0}
\setR{v4.sciw.llmread.s0.score}{39.0}
\setR{v4.sciw.llmread.s0.sig}{}
\setR{v4.sciw.llmread.s0.steps}{38.4}
\setR{v4.sciw.llmread.s0.stok}{0.0}
\setR{v4.sciw.llmread.s0.succ}{25.5}
\setR{v4.sciw.llmread.s0.succ_hi}{32.9}
\setR{v4.sciw.llmread.s0.succ_lo}{18.8}
\setR{v4.sciw.llmread.s0.timeout}{50}
\setR{v4.sciw.llmread.s0.tok}{212.5}
\setR{v4.sciw.llmread.s0.utok}{178.7}
\setR{v4.sciw.llmread.s0.wall}{749.8}
\setR{v4.sciw.llmread.s0.wtok}{216.4}
\setR{v4.sciw.llmread_vs_itr.s0.dcallsp}{+14.2}
\setR{v4.sciw.llmread_vs_itr.s0.dcallsp_hi}{+27.8}
\setR{v4.sciw.llmread_vs_itr.s0.dcallsp_lo}{+2.3}
\setR{v4.sciw.llmread_vs_itr.s0.dsucc}{\ensuremath{-}7.4}
\setR{v4.sciw.llmread_vs_itr.s0.dsucc_hi}{+0.7}
\setR{v4.sciw.llmread_vs_itr.s0.dsucc_lo}{\ensuremath{-}15.4}
\setR{v4.sciw.llmread_vs_itr.s0.dtokp}{+22.6}
\setR{v4.sciw.llmread_vs_itr.s0.dtokp_hi}{+42.2}
\setR{v4.sciw.llmread_vs_itr.s0.dtokp_lo}{+5.7}
\setR{v4.sciw.llmread_vs_itr.s0.n}{149}
\setR{v4.sciw.llmread_vs_itr.s0.nsucc}{38}
\setR{v4.sciw.llmread_vs_itr.s0.nsucc_itr}{49}
\setR{v4.sciw.llmread_vs_itr.s0.read}{0}
\setR{v4.sciw.mask.lat.cachehit}{84}
\setR{v4.sciw.mask.lat.decode}{695}
\setR{v4.sciw.mask.lat.env}{40}
\setR{v4.sciw.mask.lat.latcalls}{47.2}
\setR{v4.sciw.mask.lat.latn}{20}
\setR{v4.sciw.mask.lat.latp50}{41.8}
\setR{v4.sciw.mask.lat.latp95}{62.9}
\setR{v4.sciw.mask.lat.latsteps}{928}
\setR{v4.sciw.mask.lat.latsucc}{15}
\setR{v4.sciw.mask.lat.latx}{0.98}
\setR{v4.sciw.mask.lat.mem}{32.4}
\setR{v4.sciw.mask.lat.other}{7}
\setR{v4.sciw.mask.lat.prefill}{112}
\setR{v4.sciw.mask.lat.reader}{0}
\setR{v4.sciw.mask.lat.stepp50}{0.82}
\setR{v4.sciw.mask.lat.stepp95}{1.33}
\setR{v4.sciw.mask.s0.calls}{41.9}
\setR{v4.sciw.mask.s0.cards}{0.00}
\setR{v4.sciw.mask.s0.ci}{7.0}
\setR{v4.sciw.mask.s0.complete}{yes}
\setR{v4.sciw.mask.s0.ctok}{138.5}
\setR{v4.sciw.mask.s0.dcallsp}{+0.4}
\setR{v4.sciw.mask.s0.dcallsp_hi}{+7.3}
\setR{v4.sciw.mask.s0.dcallsp_lo}{\ensuremath{-}6.1}
\setR{v4.sciw.mask.s0.ddtokp}{\ensuremath{-}5.0}
\setR{v4.sciw.mask.s0.ddtokp_hi}{+4.8}
\setR{v4.sciw.mask.s0.ddtokp_lo}{\ensuremath{-}13.9}
\setR{v4.sciw.mask.s0.drops}{0.00}
\setR{v4.sciw.mask.s0.dstepsp}{+2.6}
\setR{v4.sciw.mask.s0.dstepsp_hi}{+9.2}
\setR{v4.sciw.mask.s0.dstepsp_lo}{\ensuremath{-}3.7}
\setR{v4.sciw.mask.s0.dsucc}{\ensuremath{-}3.8}
\setR{v4.sciw.mask.s0.dsucc_hi}{+1.3}
\setR{v4.sciw.mask.s0.dsucc_lo}{\ensuremath{-}8.9}
\setR{v4.sciw.mask.s0.dtok}{2.17}
\setR{v4.sciw.mask.s0.dtokp}{\ensuremath{-}17.8}
\setR{v4.sciw.mask.s0.dtokp_hi}{\ensuremath{-}10.0}
\setR{v4.sciw.mask.s0.dtokp_lo}{\ensuremath{-}25.1}
\setR{v4.sciw.mask.s0.dutokp}{\ensuremath{-}57.6}
\setR{v4.sciw.mask.s0.dutokp_hi}{\ensuremath{-}51.9}
\setR{v4.sciw.mask.s0.dutokp_lo}{\ensuremath{-}62.2}
\setR{v4.sciw.mask.s0.dwtokp}{\ensuremath{-}17.6}
\setR{v4.sciw.mask.s0.dwtokp_hi}{\ensuremath{-}9.8}
\setR{v4.sciw.mask.s0.dwtokp_lo}{\ensuremath{-}25.0}
\setR{v4.sciw.mask.s0.failed}{0}
\setR{v4.sciw.mask.s0.gated}{0.00}
\setR{v4.sciw.mask.s0.inval}{7.33}
\setR{v4.sciw.mask.s0.invprop}{0.00}
\setR{v4.sciw.mask.s0.menu}{0.34}
\setR{v4.sciw.mask.s0.n}{149}
\setR{v4.sciw.mask.s0.ni}{no}
\setR{v4.sciw.mask.s0.parsefail}{0.80}
\setR{v4.sciw.mask.s0.pholm}{1.000}
\setR{v4.sciw.mask.s0.pmcn}{1.000}
\setR{v4.sciw.mask.s0.r1}{0.00}
\setR{v4.sciw.mask.s0.r2}{0.00}
\setR{v4.sciw.mask.s0.r3}{0.00}
\setR{v4.sciw.mask.s0.r4}{0.00}
\setR{v4.sciw.mask.s0.rcalls}{0.0}
\setR{v4.sciw.mask.s0.readn}{0.00}
\setR{v4.sciw.mask.s0.readobs}{0.00}
\setR{v4.sciw.mask.s0.rerr}{0.00}
\setR{v4.sciw.mask.s0.rfuzzy}{0.00}
\setR{v4.sciw.mask.s0.rtok}{0.0}
\setR{v4.sciw.mask.s0.score}{46.8}
\setR{v4.sciw.mask.s0.sig}{}
\setR{v4.sciw.mask.s0.steps}{40.1}
\setR{v4.sciw.mask.s0.stok}{0.0}
\setR{v4.sciw.mask.s0.succ}{27.5}
\setR{v4.sciw.mask.s0.succ_hi}{34.9}
\setR{v4.sciw.mask.s0.succ_lo}{20.8}
\setR{v4.sciw.mask.s0.timeout}{52}
\setR{v4.sciw.mask.s0.tok}{162.7}
\setR{v4.sciw.mask.s0.utok}{24.2}
\setR{v4.sciw.mask.s0.wall}{155.9}
\setR{v4.sciw.mask.s0.wtok}{164.9}
\setR{v4.sciw.maskr.s0.calls}{36.7}
\setR{v4.sciw.maskr.s0.cards}{0.00}
\setR{v4.sciw.maskr.s0.ci}{7.4}
\setR{v4.sciw.maskr.s0.complete}{yes}
\setR{v4.sciw.maskr.s0.ctok}{117.8}
\setR{v4.sciw.maskr.s0.dcallsp}{\ensuremath{-}12.0}
\setR{v4.sciw.maskr.s0.dcallsp_hi}{\ensuremath{-}4.8}
\setR{v4.sciw.maskr.s0.dcallsp_lo}{\ensuremath{-}19.4}
\setR{v4.sciw.maskr.s0.ddtokp}{\ensuremath{-}20.6}
\setR{v4.sciw.maskr.s0.ddtokp_hi}{\ensuremath{-}11.6}
\setR{v4.sciw.maskr.s0.ddtokp_lo}{\ensuremath{-}29.3}
\setR{v4.sciw.maskr.s0.drops}{0.00}
\setR{v4.sciw.maskr.s0.dstepsp}{\ensuremath{-}9.6}
\setR{v4.sciw.maskr.s0.dstepsp_hi}{\ensuremath{-}2.5}
\setR{v4.sciw.maskr.s0.dstepsp_lo}{\ensuremath{-}17.0}
\setR{v4.sciw.maskr.s0.dsucc}{\ensuremath{-}1.8}
\setR{v4.sciw.maskr.s0.dsucc_hi}{+5.1}
\setR{v4.sciw.maskr.s0.dsucc_lo}{\ensuremath{-}8.5}
\setR{v4.sciw.maskr.s0.dtok}{1.81}
\setR{v4.sciw.maskr.s0.dtokp}{\ensuremath{-}29.6}
\setR{v4.sciw.maskr.s0.dtokp_hi}{\ensuremath{-}21.9}
\setR{v4.sciw.maskr.s0.dtokp_lo}{\ensuremath{-}37.0}
\setR{v4.sciw.maskr.s0.dutokp}{\ensuremath{-}62.1}
\setR{v4.sciw.maskr.s0.dutokp_hi}{\ensuremath{-}56.5}
\setR{v4.sciw.maskr.s0.dutokp_lo}{\ensuremath{-}66.7}
\setR{v4.sciw.maskr.s0.dwtokp}{\ensuremath{-}29.2}
\setR{v4.sciw.maskr.s0.dwtokp_hi}{\ensuremath{-}21.6}
\setR{v4.sciw.maskr.s0.dwtokp_lo}{\ensuremath{-}36.7}
\setR{v4.sciw.maskr.s0.failed}{0}
\setR{v4.sciw.maskr.s0.gated}{0.00}
\setR{v4.sciw.maskr.s0.inval}{4.99}
\setR{v4.sciw.maskr.s0.invprop}{8.88}
\setR{v4.sciw.maskr.s0.menu}{0.58}
\setR{v4.sciw.maskr.s0.n}{149}
\setR{v4.sciw.maskr.s0.ni}{no}
\setR{v4.sciw.maskr.s0.parsefail}{0.36}
\setR{v4.sciw.maskr.s0.pholm}{1.000}
\setR{v4.sciw.maskr.s0.pmcn}{0.720}
\setR{v4.sciw.maskr.s0.r1}{0.00}
\setR{v4.sciw.maskr.s0.r2}{1.27}
\setR{v4.sciw.maskr.s0.r3}{6.28}
\setR{v4.sciw.maskr.s0.r4}{1.34}
\setR{v4.sciw.maskr.s0.rcalls}{9.3}
\setR{v4.sciw.maskr.s0.readn}{0.01}
\setR{v4.sciw.maskr.s0.readobs}{0.00}
\setR{v4.sciw.maskr.s0.rerr}{0.00}
\setR{v4.sciw.maskr.s0.rfuzzy}{0.00}
\setR{v4.sciw.maskr.s0.rtok}{2.4}
\setR{v4.sciw.maskr.s0.score}{43.6}
\setR{v4.sciw.maskr.s0.sig}{}
\setR{v4.sciw.maskr.s0.steps}{35.4}
\setR{v4.sciw.maskr.s0.stok}{0.0}
\setR{v4.sciw.maskr.s0.succ}{29.5}
\setR{v4.sciw.maskr.s0.succ_hi}{36.9}
\setR{v4.sciw.maskr.s0.succ_lo}{22.1}
\setR{v4.sciw.maskr.s0.timeout}{44}
\setR{v4.sciw.maskr.s0.tok}{139.4}
\setR{v4.sciw.maskr.s0.utok}{21.6}
\setR{v4.sciw.maskr.s0.wall}{43.8}
\setR{v4.sciw.maskr.s0.wtok}{141.7}
\setR{v4.sciw.maskr_vs_itr.s0.dcallsp}{\ensuremath{-}3.4}
\setR{v4.sciw.maskr_vs_itr.s0.dcallsp_hi}{+7.8}
\setR{v4.sciw.maskr_vs_itr.s0.dcallsp_lo}{\ensuremath{-}13.5}
\setR{v4.sciw.maskr_vs_itr.s0.dsucc}{\ensuremath{-}3.4}
\setR{v4.sciw.maskr_vs_itr.s0.dsucc_hi}{+3.4}
\setR{v4.sciw.maskr_vs_itr.s0.dsucc_lo}{\ensuremath{-}10.1}
\setR{v4.sciw.maskr_vs_itr.s0.dtokp}{\ensuremath{-}19.6}
\setR{v4.sciw.maskr_vs_itr.s0.dtokp_hi}{\ensuremath{-}7.7}
\setR{v4.sciw.maskr_vs_itr.s0.dtokp_lo}{\ensuremath{-}30.4}
\setR{v4.sciw.maskr_vs_itr.s0.n}{149}
\setR{v4.sciw.maskr_vs_itr.s0.nsucc}{44}
\setR{v4.sciw.maskr_vs_itr.s0.nsucc_itr}{49}
\setR{v4.sciw.never.lat.cachehit}{92}
\setR{v4.sciw.never.lat.decode}{1041}
\setR{v4.sciw.never.lat.env}{68}
\setR{v4.sciw.never.lat.latcalls}{62.0}
\setR{v4.sciw.never.lat.latn}{20}
\setR{v4.sciw.never.lat.latp50}{71.2}
\setR{v4.sciw.never.lat.latp95}{103.9}
\setR{v4.sciw.never.lat.latsteps}{1159}
\setR{v4.sciw.never.lat.latsucc}{0}
\setR{v4.sciw.never.lat.latx}{1.67}
\setR{v4.sciw.never.lat.mem}{32.5}
\setR{v4.sciw.never.lat.other}{16}
\setR{v4.sciw.never.lat.prefill}{107}
\setR{v4.sciw.never.lat.reader}{91}
\setR{v4.sciw.never.lat.stepp50}{1.21}
\setR{v4.sciw.never.lat.stepp95}{2.07}
\setR{v4.sciw.never.s0.calls}{52.1}
\setR{v4.sciw.never.s0.cards}{27.27}
\setR{v4.sciw.never.s0.ci}{5.0}
\setR{v4.sciw.never.s0.complete}{yes}
\setR{v4.sciw.never.s0.ctok}{33.6}
\setR{v4.sciw.never.s0.dcallsp}{+24.7}
\setR{v4.sciw.never.s0.dcallsp_hi}{+39.5}
\setR{v4.sciw.never.s0.dcallsp_lo}{+12.0}
\setR{v4.sciw.never.s0.ddtokp}{+47.8}
\setR{v4.sciw.never.s0.ddtokp_hi}{+69.6}
\setR{v4.sciw.never.s0.ddtokp_lo}{+29.1}
\setR{v4.sciw.never.s0.drops}{0.00}
\setR{v4.sciw.never.s0.dstepsp}{+16.7}
\setR{v4.sciw.never.s0.dstepsp_hi}{+28.7}
\setR{v4.sciw.never.s0.dstepsp_lo}{+5.8}
\setR{v4.sciw.never.s0.dsucc}{\ensuremath{-}21.3}
\setR{v4.sciw.never.s0.dsucc_hi}{\ensuremath{-}13.6}
\setR{v4.sciw.never.s0.dsucc_lo}{\ensuremath{-}28.6}
\setR{v4.sciw.never.s0.dtok}{3.38}
\setR{v4.sciw.never.s0.dtokp}{+38.0}
\setR{v4.sciw.never.s0.dtokp_hi}{+58.9}
\setR{v4.sciw.never.s0.dtokp_lo}{+20.4}
\setR{v4.sciw.never.s0.dutokp}{+320.6}
\setR{v4.sciw.never.s0.dutokp_hi}{+396.4}
\setR{v4.sciw.never.s0.dutokp_lo}{+257.7}
\setR{v4.sciw.never.s0.dwtokp}{+39.4}
\setR{v4.sciw.never.s0.dwtokp_hi}{+60.4}
\setR{v4.sciw.never.s0.dwtokp_lo}{+21.7}
\setR{v4.sciw.never.s0.failed}{0}
\setR{v4.sciw.never.s0.gated}{27.27}
\setR{v4.sciw.never.s0.inval}{7.83}
\setR{v4.sciw.never.s0.invprop}{6.17}
\setR{v4.sciw.never.s0.menu}{0.31}
\setR{v4.sciw.never.s0.n}{149}
\setR{v4.sciw.never.s0.ni}{no}
\setR{v4.sciw.never.s0.parsefail}{3.83}
\setR{v4.sciw.never.s0.pholm}{\ensuremath{<}0.001}
\setR{v4.sciw.never.s0.pmcn}{\ensuremath{<}0.001}
\setR{v4.sciw.never.s0.r1}{0.00}
\setR{v4.sciw.never.s0.r2}{0.77}
\setR{v4.sciw.never.s0.r3}{3.86}
\setR{v4.sciw.never.s0.r4}{1.54}
\setR{v4.sciw.never.s0.rcalls}{33.6}
\setR{v4.sciw.never.s0.read}{0}
\setR{v4.sciw.never.s0.readn}{0.00}
\setR{v4.sciw.never.s0.readobs}{0.00}
\setR{v4.sciw.never.s0.rerr}{0.00}
\setR{v4.sciw.never.s0.rfuzzy}{0.00}
\setR{v4.sciw.never.s0.rtok}{12.3}
\setR{v4.sciw.never.s0.score}{21.0}
\setR{v4.sciw.never.s0.sig}{$^{-}$}
\setR{v4.sciw.never.s0.steps}{45.7}
\setR{v4.sciw.never.s0.stok}{0.0}
\setR{v4.sciw.never.s0.succ}{10.1}
\setR{v4.sciw.never.s0.succ_hi}{15.4}
\setR{v4.sciw.never.s0.succ_lo}{5.4}
\setR{v4.sciw.never.s0.timeout}{67}
\setR{v4.sciw.never.s0.tok}{273.2}
\setR{v4.sciw.never.s0.utok}{239.7}
\setR{v4.sciw.never.s0.wall}{981.5}
\setR{v4.sciw.never.s0.wtok}{279.2}
\setR{v4.sciw.never_vs_itr.s0.dcallsp}{+37.0}
\setR{v4.sciw.never_vs_itr.s0.dcallsp_hi}{+55.8}
\setR{v4.sciw.never_vs_itr.s0.dcallsp_lo}{+21.8}
\setR{v4.sciw.never_vs_itr.s0.dsucc}{\ensuremath{-}22.8}
\setR{v4.sciw.never_vs_itr.s0.dsucc_hi}{\ensuremath{-}14.8}
\setR{v4.sciw.never_vs_itr.s0.dsucc_lo}{\ensuremath{-}30.9}
\setR{v4.sciw.never_vs_itr.s0.dtokp}{+57.6}
\setR{v4.sciw.never_vs_itr.s0.dtokp_hi}{+85.6}
\setR{v4.sciw.never_vs_itr.s0.dtokp_lo}{+35.3}
\setR{v4.sciw.never_vs_itr.s0.n}{149}
\setR{v4.sciw.never_vs_itr.s0.nsucc}{15}
\setR{v4.sciw.never_vs_itr.s0.nsucc_itr}{49}
\setR{v4.sciw.never_vs_itr.s0.read}{0}
\setR{v4.sciw.rand.mean.calls}{39.7}
\setR{v4.sciw.rand.mean.cards}{4.60}
\setR{v4.sciw.rand.mean.ci}{5.9}
\setR{v4.sciw.rand.mean.complete}{yes}
\setR{v4.sciw.rand.mean.ctok}{43.0}
\setR{v4.sciw.rand.mean.dcallsp}{\ensuremath{-}4.9}
\setR{v4.sciw.rand.mean.dcallsp_hi}{+2.3}
\setR{v4.sciw.rand.mean.dcallsp_lo}{\ensuremath{-}11.6}
\setR{v4.sciw.rand.mean.ddtokp}{\ensuremath{-}6.1}
\setR{v4.sciw.rand.mean.ddtokp_hi}{+3.5}
\setR{v4.sciw.rand.mean.ddtokp_lo}{\ensuremath{-}14.9}
\setR{v4.sciw.rand.mean.drops}{0.00}
\setR{v4.sciw.rand.mean.dstepsp}{\ensuremath{-}6.2}
\setR{v4.sciw.rand.mean.dstepsp_hi}{+0.6}
\setR{v4.sciw.rand.mean.dstepsp_lo}{\ensuremath{-}12.7}
\setR{v4.sciw.rand.mean.dsucc}{+0.7}
\setR{v4.sciw.rand.mean.dsucc_hi}{+6.5}
\setR{v4.sciw.rand.mean.dsucc_lo}{\ensuremath{-}5.1}
\setR{v4.sciw.rand.mean.dtok}{2.15}
\setR{v4.sciw.rand.mean.dtokp}{\ensuremath{-}8.5}
\setR{v4.sciw.rand.mean.dtokp_hi}{+0.5}
\setR{v4.sciw.rand.mean.dtokp_lo}{\ensuremath{-}16.6}
\setR{v4.sciw.rand.mean.dutokp}{+142.4}
\setR{v4.sciw.rand.mean.dutokp_hi}{+177.8}
\setR{v4.sciw.rand.mean.dutokp_lo}{+112.8}
\setR{v4.sciw.rand.mean.dwtokp}{\ensuremath{-}7.9}
\setR{v4.sciw.rand.mean.dwtokp_hi}{+1.1}
\setR{v4.sciw.rand.mean.dwtokp_lo}{\ensuremath{-}16.1}
\setR{v4.sciw.rand.mean.failed}{0}
\setR{v4.sciw.rand.mean.gated}{7.91}
\setR{v4.sciw.rand.mean.inval}{3.87}
\setR{v4.sciw.rand.mean.invprop}{8.35}
\setR{v4.sciw.rand.mean.menu}{0.38}
\setR{v4.sciw.rand.mean.n}{149}
\setR{v4.sciw.rand.mean.ni}{no}
\setR{v4.sciw.rand.mean.parsefail}{1.28}
\setR{v4.sciw.rand.mean.pholm}{1.000}
\setR{v4.sciw.rand.mean.pmcn}{0.608}
\setR{v4.sciw.rand.mean.r1}{0.00}
\setR{v4.sciw.rand.mean.r2}{1.70}
\setR{v4.sciw.rand.mean.r3}{5.80}
\setR{v4.sciw.rand.mean.r4}{0.85}
\setR{v4.sciw.rand.mean.rcalls}{16.4}
\setR{v4.sciw.rand.mean.read}{42}
\setR{v4.sciw.rand.mean.readn}{0.72}
\setR{v4.sciw.rand.mean.readobs}{3.31}
\setR{v4.sciw.rand.mean.rerr}{0.00}
\setR{v4.sciw.rand.mean.rfuzzy}{0.00}
\setR{v4.sciw.rand.mean.rtok}{5.2}
\setR{v4.sciw.rand.mean.score}{46.4}
\setR{v4.sciw.rand.mean.sig}{}
\setR{v4.sciw.rand.mean.steps}{36.7}
\setR{v4.sciw.rand.mean.stok}{0.0}
\setR{v4.sciw.rand.mean.succ}{32.0}
\setR{v4.sciw.rand.mean.succ_hi}{38.0}
\setR{v4.sciw.rand.mean.succ_lo}{26.2}
\setR{v4.sciw.rand.mean.timeout}{43}
\setR{v4.sciw.rand.mean.tok}{181.1}
\setR{v4.sciw.rand.mean.utok}{138.1}
\setR{v4.sciw.rand.mean.wall}{614.2}
\setR{v4.sciw.rand.mean.wtok}{184.4}
\setR{v4.sciw.rand.s0.calls}{39.8}
\setR{v4.sciw.rand.s0.cards}{4.24}
\setR{v4.sciw.rand.s0.ci}{7.7}
\setR{v4.sciw.rand.s0.complete}{yes}
\setR{v4.sciw.rand.s0.ctok}{80.6}
\setR{v4.sciw.rand.s0.dcallsp}{\ensuremath{-}5.0}
\setR{v4.sciw.rand.s0.dcallsp_hi}{+4.0}
\setR{v4.sciw.rand.s0.dcallsp_lo}{\ensuremath{-}13.3}
\setR{v4.sciw.rand.s0.ddtokp}{\ensuremath{-}8.1}
\setR{v4.sciw.rand.s0.ddtokp_hi}{+4.1}
\setR{v4.sciw.rand.s0.ddtokp_lo}{\ensuremath{-}19.1}
\setR{v4.sciw.rand.s0.drops}{0.00}
\setR{v4.sciw.rand.s0.dstepsp}{\ensuremath{-}7.3}
\setR{v4.sciw.rand.s0.dstepsp_hi}{+1.3}
\setR{v4.sciw.rand.s0.dstepsp_lo}{\ensuremath{-}15.3}
\setR{v4.sciw.rand.s0.dsucc}{+2.0}
\setR{v4.sciw.rand.s0.dsucc_hi}{+10.1}
\setR{v4.sciw.rand.s0.dsucc_lo}{\ensuremath{-}6.0}
\setR{v4.sciw.rand.s0.dtok}{2.11}
\setR{v4.sciw.rand.s0.dtokp}{\ensuremath{-}9.1}
\setR{v4.sciw.rand.s0.dtokp_hi}{+3.1}
\setR{v4.sciw.rand.s0.dtokp_lo}{\ensuremath{-}20.0}
\setR{v4.sciw.rand.s0.dutokp}{\ensuremath{-}14.3}
\setR{v4.sciw.rand.s0.dutokp_hi}{+5.9}
\setR{v4.sciw.rand.s0.dutokp_lo}{\ensuremath{-}31.1}
\setR{v4.sciw.rand.s0.dwtokp}{\ensuremath{-}8.6}
\setR{v4.sciw.rand.s0.dwtokp_hi}{+3.7}
\setR{v4.sciw.rand.s0.dwtokp_lo}{\ensuremath{-}19.5}
\setR{v4.sciw.rand.s0.failed}{0}
\setR{v4.sciw.rand.s0.gated}{7.30}
\setR{v4.sciw.rand.s0.inval}{3.52}
\setR{v4.sciw.rand.s0.invprop}{8.17}
\setR{v4.sciw.rand.s0.menu}{0.27}
\setR{v4.sciw.rand.s0.n}{149}
\setR{v4.sciw.rand.s0.ni}{no}
\setR{v4.sciw.rand.s0.parsefail}{1.40}
\setR{v4.sciw.rand.s0.pholm}{0.743}
\setR{v4.sciw.rand.s0.pmcn}{0.743}
\setR{v4.sciw.rand.s0.r1}{0.00}
\setR{v4.sciw.rand.s0.r2}{1.95}
\setR{v4.sciw.rand.s0.r3}{5.66}
\setR{v4.sciw.rand.s0.r4}{0.57}
\setR{v4.sciw.rand.s0.rcalls}{15.5}
\setR{v4.sciw.rand.s0.read}{42}
\setR{v4.sciw.rand.s0.readn}{0.77}
\setR{v4.sciw.rand.s0.readobs}{3.05}
\setR{v4.sciw.rand.s0.rerr}{0.00}
\setR{v4.sciw.rand.s0.rfuzzy}{0.00}
\setR{v4.sciw.rand.s0.rtok}{4.9}
\setR{v4.sciw.rand.s0.score}{48.9}
\setR{v4.sciw.rand.s0.sig}{}
\setR{v4.sciw.rand.s0.steps}{36.6}
\setR{v4.sciw.rand.s0.stok}{0.0}
\setR{v4.sciw.rand.s0.succ}{33.6}
\setR{v4.sciw.rand.s0.succ_hi}{41.6}
\setR{v4.sciw.rand.s0.succ_lo}{26.2}
\setR{v4.sciw.rand.s0.timeout}{44}
\setR{v4.sciw.rand.s0.tok}{180.0}
\setR{v4.sciw.rand.s0.utok}{99.3}
\setR{v4.sciw.rand.s0.wall}{468.5}
\setR{v4.sciw.rand.s0.wtok}{183.1}
\setR{v4.sciw.rand.s1.calls}{40.6}
\setR{v4.sciw.rand.s1.cards}{5.24}
\setR{v4.sciw.rand.s1.ci}{7.4}
\setR{v4.sciw.rand.s1.complete}{yes}
\setR{v4.sciw.rand.s1.ctok}{33.7}
\setR{v4.sciw.rand.s1.dcallsp}{\ensuremath{-}3.1}
\setR{v4.sciw.rand.s1.dcallsp_hi}{+7.0}
\setR{v4.sciw.rand.s1.dcallsp_lo}{\ensuremath{-}12.5}
\setR{v4.sciw.rand.s1.ddtokp}{\ensuremath{-}2.9}
\setR{v4.sciw.rand.s1.ddtokp_hi}{+10.4}
\setR{v4.sciw.rand.s1.ddtokp_lo}{\ensuremath{-}14.8}
\setR{v4.sciw.rand.s1.drops}{0.00}
\setR{v4.sciw.rand.s1.dstepsp}{\ensuremath{-}5.0}
\setR{v4.sciw.rand.s1.dstepsp_hi}{+4.4}
\setR{v4.sciw.rand.s1.dstepsp_lo}{\ensuremath{-}13.8}
\setR{v4.sciw.rand.s1.dsucc}{\ensuremath{-}3.4}
\setR{v4.sciw.rand.s1.dsucc_hi}{+4.7}
\setR{v4.sciw.rand.s1.dsucc_lo}{\ensuremath{-}11.4}
\setR{v4.sciw.rand.s1.dtok}{2.23}
\setR{v4.sciw.rand.s1.dtokp}{\ensuremath{-}4.9}
\setR{v4.sciw.rand.s1.dtokp_hi}{+8.7}
\setR{v4.sciw.rand.s1.dtokp_lo}{\ensuremath{-}17.0}
\setR{v4.sciw.rand.s1.dutokp}{+33.5}
\setR{v4.sciw.rand.s1.dutokp_hi}{+57.9}
\setR{v4.sciw.rand.s1.dutokp_lo}{+13.3}
\setR{v4.sciw.rand.s1.dwtokp}{\ensuremath{-}4.2}
\setR{v4.sciw.rand.s1.dwtokp_hi}{+9.4}
\setR{v4.sciw.rand.s1.dwtokp_lo}{\ensuremath{-}16.4}
\setR{v4.sciw.rand.s1.failed}{0}
\setR{v4.sciw.rand.s1.gated}{8.87}
\setR{v4.sciw.rand.s1.inval}{4.46}
\setR{v4.sciw.rand.s1.invprop}{9.04}
\setR{v4.sciw.rand.s1.menu}{0.41}
\setR{v4.sciw.rand.s1.n}{149}
\setR{v4.sciw.rand.s1.ni}{no}
\setR{v4.sciw.rand.s1.parsefail}{1.27}
\setR{v4.sciw.rand.s1.pholm}{0.500}
\setR{v4.sciw.rand.s1.pmcn}{0.500}
\setR{v4.sciw.rand.s1.r1}{0.00}
\setR{v4.sciw.rand.s1.r2}{1.72}
\setR{v4.sciw.rand.s1.r3}{6.03}
\setR{v4.sciw.rand.s1.r4}{1.28}
\setR{v4.sciw.rand.s1.rcalls}{18.1}
\setR{v4.sciw.rand.s1.read}{41}
\setR{v4.sciw.rand.s1.readn}{0.79}
\setR{v4.sciw.rand.s1.readobs}{3.63}
\setR{v4.sciw.rand.s1.rerr}{0.00}
\setR{v4.sciw.rand.s1.rfuzzy}{0.00}
\setR{v4.sciw.rand.s1.rtok}{5.7}
\setR{v4.sciw.rand.s1.score}{44.3}
\setR{v4.sciw.rand.s1.sig}{}
\setR{v4.sciw.rand.s1.steps}{37.5}
\setR{v4.sciw.rand.s1.stok}{0.0}
\setR{v4.sciw.rand.s1.succ}{28.2}
\setR{v4.sciw.rand.s1.succ_hi}{35.6}
\setR{v4.sciw.rand.s1.succ_lo}{20.8}
\setR{v4.sciw.rand.s1.timeout}{47}
\setR{v4.sciw.rand.s1.tok}{188.5}
\setR{v4.sciw.rand.s1.utok}{154.8}
\setR{v4.sciw.rand.s1.wall}{673.2}
\setR{v4.sciw.rand.s1.wtok}{191.9}
\setR{v4.sciw.rand.s2.calls}{38.8}
\setR{v4.sciw.rand.s2.cards}{4.32}
\setR{v4.sciw.rand.s2.ci}{7.4}
\setR{v4.sciw.rand.s2.complete}{yes}
\setR{v4.sciw.rand.s2.ctok}{14.7}
\setR{v4.sciw.rand.s2.dcallsp}{\ensuremath{-}7.3}
\setR{v4.sciw.rand.s2.dcallsp_hi}{+2.4}
\setR{v4.sciw.rand.s2.dcallsp_lo}{\ensuremath{-}16.2}
\setR{v4.sciw.rand.s2.ddtokp}{\ensuremath{-}8.9}
\setR{v4.sciw.rand.s2.ddtokp_hi}{+4.2}
\setR{v4.sciw.rand.s2.ddtokp_lo}{\ensuremath{-}20.6}
\setR{v4.sciw.rand.s2.drops}{0.00}
\setR{v4.sciw.rand.s2.dstepsp}{\ensuremath{-}8.8}
\setR{v4.sciw.rand.s2.dstepsp_hi}{+0.1}
\setR{v4.sciw.rand.s2.dstepsp_lo}{\ensuremath{-}17.1}
\setR{v4.sciw.rand.s2.dsucc}{+2.7}
\setR{v4.sciw.rand.s2.dsucc_hi}{+11.4}
\setR{v4.sciw.rand.s2.dsucc_lo}{\ensuremath{-}5.4}
\setR{v4.sciw.rand.s2.dtok}{2.09}
\setR{v4.sciw.rand.s2.dtokp}{\ensuremath{-}11.7}
\setR{v4.sciw.rand.s2.dtokp_hi}{+1.1}
\setR{v4.sciw.rand.s2.dtokp_lo}{\ensuremath{-}23.2}
\setR{v4.sciw.rand.s2.dutokp}{+38.1}
\setR{v4.sciw.rand.s2.dutokp_hi}{+63.5}
\setR{v4.sciw.rand.s2.dutokp_lo}{+17.0}
\setR{v4.sciw.rand.s2.dwtokp}{\ensuremath{-}11.2}
\setR{v4.sciw.rand.s2.dwtokp_hi}{+1.8}
\setR{v4.sciw.rand.s2.dwtokp_lo}{\ensuremath{-}22.7}
\setR{v4.sciw.rand.s2.failed}{0}
\setR{v4.sciw.rand.s2.gated}{7.56}
\setR{v4.sciw.rand.s2.inval}{3.64}
\setR{v4.sciw.rand.s2.invprop}{7.84}
\setR{v4.sciw.rand.s2.menu}{0.46}
\setR{v4.sciw.rand.s2.n}{149}
\setR{v4.sciw.rand.s2.ni}{no}
\setR{v4.sciw.rand.s2.parsefail}{1.17}
\setR{v4.sciw.rand.s2.pholm}{0.644}
\setR{v4.sciw.rand.s2.pmcn}{0.644}
\setR{v4.sciw.rand.s2.r1}{0.00}
\setR{v4.sciw.rand.s2.r2}{1.42}
\setR{v4.sciw.rand.s2.r3}{5.71}
\setR{v4.sciw.rand.s2.r4}{0.71}
\setR{v4.sciw.rand.s2.rcalls}{15.6}
\setR{v4.sciw.rand.s2.read}{43}
\setR{v4.sciw.rand.s2.readn}{0.60}
\setR{v4.sciw.rand.s2.readobs}{3.24}
\setR{v4.sciw.rand.s2.rerr}{0.00}
\setR{v4.sciw.rand.s2.rfuzzy}{0.00}
\setR{v4.sciw.rand.s2.rtok}{5.0}
\setR{v4.sciw.rand.s2.score}{46.0}
\setR{v4.sciw.rand.s2.sig}{}
\setR{v4.sciw.rand.s2.steps}{36.0}
\setR{v4.sciw.rand.s2.stok}{0.0}
\setR{v4.sciw.rand.s2.succ}{34.2}
\setR{v4.sciw.rand.s2.succ_hi}{41.6}
\setR{v4.sciw.rand.s2.succ_lo}{26.8}
\setR{v4.sciw.rand.s2.timeout}{40}
\setR{v4.sciw.rand.s2.tok}{174.9}
\setR{v4.sciw.rand.s2.utok}{160.2}
\setR{v4.sciw.rand.s2.wall}{700.9}
\setR{v4.sciw.rand.s2.wtok}{178.0}
\setR{v4.sciw.rand_vs_itr.s0.dcallsp}{+4.6}
\setR{v4.sciw.rand_vs_itr.s0.dcallsp_hi}{+15.7}
\setR{v4.sciw.rand_vs_itr.s0.dcallsp_lo}{\ensuremath{-}5.0}
\setR{v4.sciw.rand_vs_itr.s0.dsucc}{+0.7}
\setR{v4.sciw.rand_vs_itr.s0.dsucc_hi}{+8.1}
\setR{v4.sciw.rand_vs_itr.s0.dsucc_lo}{\ensuremath{-}6.7}
\setR{v4.sciw.rand_vs_itr.s0.dtokp}{+3.8}
\setR{v4.sciw.rand_vs_itr.s0.dtokp_hi}{+18.2}
\setR{v4.sciw.rand_vs_itr.s0.dtokp_lo}{\ensuremath{-}8.5}
\setR{v4.sciw.rand_vs_itr.s0.n}{149}
\setR{v4.sciw.rand_vs_itr.s0.nsucc}{50}
\setR{v4.sciw.rand_vs_itr.s0.nsucc_itr}{49}
\setR{v4.sciw.rand_vs_itr.s0.read}{42}
\setR{v4.sciw.summ.mean.calls}{39.9}
\setR{v4.sciw.summ.mean.cards}{0.00}
\setR{v4.sciw.summ.mean.ci}{5.9}
\setR{v4.sciw.summ.mean.complete}{yes}
\setR{v4.sciw.summ.mean.ctok}{89.3}
\setR{v4.sciw.summ.mean.dcallsp}{\ensuremath{-}4.5}
\setR{v4.sciw.summ.mean.dcallsp_hi}{+4.1}
\setR{v4.sciw.summ.mean.dcallsp_lo}{\ensuremath{-}12.6}
\setR{v4.sciw.summ.mean.ddtokp}{\ensuremath{-}0.8}
\setR{v4.sciw.summ.mean.ddtokp_hi}{+10.5}
\setR{v4.sciw.summ.mean.ddtokp_lo}{\ensuremath{-}11.2}
\setR{v4.sciw.summ.mean.drops}{0.00}
\setR{v4.sciw.summ.mean.dstepsp}{\ensuremath{-}4.9}
\setR{v4.sciw.summ.mean.dstepsp_hi}{+3.4}
\setR{v4.sciw.summ.mean.dstepsp_lo}{\ensuremath{-}12.8}
\setR{v4.sciw.summ.mean.dsucc}{\ensuremath{-}5.4}
\setR{v4.sciw.summ.mean.dsucc_hi}{+1.1}
\setR{v4.sciw.summ.mean.dsucc_lo}{\ensuremath{-}11.9}
\setR{v4.sciw.summ.mean.dtok}{2.27}
\setR{v4.sciw.summ.mean.dtokp}{\ensuremath{-}11.2}
\setR{v4.sciw.summ.mean.dtokp_hi}{\ensuremath{-}1.4}
\setR{v4.sciw.summ.mean.dtokp_lo}{\ensuremath{-}20.2}
\setR{v4.sciw.summ.mean.dutokp}{+51.7}
\setR{v4.sciw.summ.mean.dutokp_hi}{+80.3}
\setR{v4.sciw.summ.mean.dutokp_lo}{+27.6}
\setR{v4.sciw.summ.mean.dwtokp}{\ensuremath{-}10.5}
\setR{v4.sciw.summ.mean.dwtokp_hi}{\ensuremath{-}0.6}
\setR{v4.sciw.summ.mean.dwtokp_lo}{\ensuremath{-}19.6}
\setR{v4.sciw.summ.mean.failed}{0}
\setR{v4.sciw.summ.mean.gated}{0.00}
\setR{v4.sciw.summ.mean.inval}{4.88}
\setR{v4.sciw.summ.mean.invprop}{9.35}
\setR{v4.sciw.summ.mean.menu}{0.45}
\setR{v4.sciw.summ.mean.n}{149}
\setR{v4.sciw.summ.mean.ni}{no}
\setR{v4.sciw.summ.mean.parsefail}{1.59}
\setR{v4.sciw.summ.mean.pholm}{1.000}
\setR{v4.sciw.summ.mean.pmcn}{0.500}
\setR{v4.sciw.summ.mean.r1}{0.00}
\setR{v4.sciw.summ.mean.r2}{1.85}
\setR{v4.sciw.summ.mean.r3}{6.04}
\setR{v4.sciw.summ.mean.r4}{1.47}
\setR{v4.sciw.summ.mean.rcalls}{9.6}
\setR{v4.sciw.summ.mean.readn}{0.06}
\setR{v4.sciw.summ.mean.readobs}{0.00}
\setR{v4.sciw.summ.mean.rerr}{0.00}
\setR{v4.sciw.summ.mean.rfuzzy}{0.00}
\setR{v4.sciw.summ.mean.rtok}{2.6}
\setR{v4.sciw.summ.mean.score}{37.6}
\setR{v4.sciw.summ.mean.sig}{}
\setR{v4.sciw.summ.mean.steps}{37.2}
\setR{v4.sciw.summ.mean.stok}{2.9}
\setR{v4.sciw.summ.mean.succ}{26.0}
\setR{v4.sciw.summ.mean.succ_hi}{32.0}
\setR{v4.sciw.summ.mean.succ_lo}{20.1}
\setR{v4.sciw.summ.mean.timeout}{49}
\setR{v4.sciw.summ.mean.tok}{175.8}
\setR{v4.sciw.summ.mean.utok}{86.4}
\setR{v4.sciw.summ.mean.wall}{338.0}
\setR{v4.sciw.summ.mean.wtok}{179.2}
\setR{v4.sciw.summ.s0.calls}{40.8}
\setR{v4.sciw.summ.s0.cards}{0.00}
\setR{v4.sciw.summ.s0.ci}{7.1}
\setR{v4.sciw.summ.s0.complete}{yes}
\setR{v4.sciw.summ.s0.ctok}{118.1}
\setR{v4.sciw.summ.s0.dcallsp}{\ensuremath{-}2.6}
\setR{v4.sciw.summ.s0.dcallsp_hi}{+8.3}
\setR{v4.sciw.summ.s0.dcallsp_lo}{\ensuremath{-}12.8}
\setR{v4.sciw.summ.s0.ddtokp}{\ensuremath{-}1.0}
\setR{v4.sciw.summ.s0.ddtokp_hi}{+13.2}
\setR{v4.sciw.summ.s0.ddtokp_lo}{\ensuremath{-}13.7}
\setR{v4.sciw.summ.s0.drops}{0.00}
\setR{v4.sciw.summ.s0.dstepsp}{\ensuremath{-}4.0}
\setR{v4.sciw.summ.s0.dstepsp_hi}{+5.9}
\setR{v4.sciw.summ.s0.dstepsp_lo}{\ensuremath{-}13.4}
\setR{v4.sciw.summ.s0.dsucc}{\ensuremath{-}4.0}
\setR{v4.sciw.summ.s0.dsucc_hi}{+4.7}
\setR{v4.sciw.summ.s0.dsucc_lo}{\ensuremath{-}12.8}
\setR{v4.sciw.summ.s0.dtok}{2.28}
\setR{v4.sciw.summ.s0.dtokp}{\ensuremath{-}9.1}
\setR{v4.sciw.summ.s0.dtokp_hi}{+4.2}
\setR{v4.sciw.summ.s0.dtokp_lo}{\ensuremath{-}21.4}
\setR{v4.sciw.summ.s0.dutokp}{\ensuremath{-}46.6}
\setR{v4.sciw.summ.s0.dutokp_hi}{\ensuremath{-}29.2}
\setR{v4.sciw.summ.s0.dutokp_lo}{\ensuremath{-}60.6}
\setR{v4.sciw.summ.s0.dwtokp}{\ensuremath{-}8.5}
\setR{v4.sciw.summ.s0.dwtokp_hi}{+4.9}
\setR{v4.sciw.summ.s0.dwtokp_lo}{\ensuremath{-}20.8}
\setR{v4.sciw.summ.s0.failed}{0}
\setR{v4.sciw.summ.s0.gated}{0.00}
\setR{v4.sciw.summ.s0.inval}{4.48}
\setR{v4.sciw.summ.s0.invprop}{8.59}
\setR{v4.sciw.summ.s0.menu}{0.32}
\setR{v4.sciw.summ.s0.n}{149}
\setR{v4.sciw.summ.s0.ni}{no}
\setR{v4.sciw.summ.s0.parsefail}{1.82}
\setR{v4.sciw.summ.s0.pholm}{0.451}
\setR{v4.sciw.summ.s0.pmcn}{0.451}
\setR{v4.sciw.summ.s0.r1}{0.00}
\setR{v4.sciw.summ.s0.r2}{2.19}
\setR{v4.sciw.summ.s0.r3}{5.38}
\setR{v4.sciw.summ.s0.r4}{1.01}
\setR{v4.sciw.summ.s0.rcalls}{8.8}
\setR{v4.sciw.summ.s0.readn}{0.08}
\setR{v4.sciw.summ.s0.readobs}{0.00}
\setR{v4.sciw.summ.s0.rerr}{0.00}
\setR{v4.sciw.summ.s0.rfuzzy}{0.00}
\setR{v4.sciw.summ.s0.rtok}{2.5}
\setR{v4.sciw.summ.s0.score}{38.4}
\setR{v4.sciw.summ.s0.sig}{}
\setR{v4.sciw.summ.s0.steps}{37.9}
\setR{v4.sciw.summ.s0.stok}{2.9}
\setR{v4.sciw.summ.s0.succ}{27.5}
\setR{v4.sciw.summ.s0.succ_hi}{34.9}
\setR{v4.sciw.summ.s0.succ_lo}{20.8}
\setR{v4.sciw.summ.s0.timeout}{48}
\setR{v4.sciw.summ.s0.tok}{180.0}
\setR{v4.sciw.summ.s0.utok}{61.9}
\setR{v4.sciw.summ.s0.wall}{327.0}
\setR{v4.sciw.summ.s0.wtok}{183.4}
\setR{v4.sciw.summ.s1.calls}{38.7}
\setR{v4.sciw.summ.s1.cards}{0.00}
\setR{v4.sciw.summ.s1.ci}{6.7}
\setR{v4.sciw.summ.s1.complete}{yes}
\setR{v4.sciw.summ.s1.ctok}{68.6}
\setR{v4.sciw.summ.s1.dcallsp}{\ensuremath{-}7.5}
\setR{v4.sciw.summ.s1.dcallsp_hi}{+4.1}
\setR{v4.sciw.summ.s1.dcallsp_lo}{\ensuremath{-}17.9}
\setR{v4.sciw.summ.s1.ddtokp}{\ensuremath{-}4.3}
\setR{v4.sciw.summ.s1.ddtokp_hi}{+11.5}
\setR{v4.sciw.summ.s1.ddtokp_lo}{\ensuremath{-}17.8}
\setR{v4.sciw.summ.s1.drops}{0.00}
\setR{v4.sciw.summ.s1.dstepsp}{\ensuremath{-}7.8}
\setR{v4.sciw.summ.s1.dstepsp_hi}{+3.0}
\setR{v4.sciw.summ.s1.dstepsp_lo}{\ensuremath{-}17.7}
\setR{v4.sciw.summ.s1.dsucc}{\ensuremath{-}7.4}
\setR{v4.sciw.summ.s1.dsucc_hi}{+0.7}
\setR{v4.sciw.summ.s1.dsucc_lo}{\ensuremath{-}15.4}
\setR{v4.sciw.summ.s1.dtok}{2.20}
\setR{v4.sciw.summ.s1.dtokp}{\ensuremath{-}15.4}
\setR{v4.sciw.summ.s1.dtokp_hi}{\ensuremath{-}2.0}
\setR{v4.sciw.summ.s1.dtokp_lo}{\ensuremath{-}27.1}
\setR{v4.sciw.summ.s1.dutokp}{\ensuremath{-}14.6}
\setR{v4.sciw.summ.s1.dutokp_hi}{+4.1}
\setR{v4.sciw.summ.s1.dutokp_lo}{\ensuremath{-}30.3}
\setR{v4.sciw.summ.s1.dwtokp}{\ensuremath{-}14.7}
\setR{v4.sciw.summ.s1.dwtokp_hi}{\ensuremath{-}1.2}
\setR{v4.sciw.summ.s1.dwtokp_lo}{\ensuremath{-}26.6}
\setR{v4.sciw.summ.s1.failed}{0}
\setR{v4.sciw.summ.s1.gated}{0.00}
\setR{v4.sciw.summ.s1.inval}{5.66}
\setR{v4.sciw.summ.s1.invprop}{9.23}
\setR{v4.sciw.summ.s1.menu}{0.45}
\setR{v4.sciw.summ.s1.n}{149}
\setR{v4.sciw.summ.s1.ni}{no}
\setR{v4.sciw.summ.s1.parsefail}{1.29}
\setR{v4.sciw.summ.s1.pholm}{0.117}
\setR{v4.sciw.summ.s1.pmcn}{0.117}
\setR{v4.sciw.summ.s1.r1}{0.00}
\setR{v4.sciw.summ.s1.r2}{1.77}
\setR{v4.sciw.summ.s1.r3}{5.58}
\setR{v4.sciw.summ.s1.r4}{1.87}
\setR{v4.sciw.summ.s1.rcalls}{9.4}
\setR{v4.sciw.summ.s1.readn}{0.05}
\setR{v4.sciw.summ.s1.readobs}{0.00}
\setR{v4.sciw.summ.s1.rerr}{0.00}
\setR{v4.sciw.summ.s1.rfuzzy}{0.00}
\setR{v4.sciw.summ.s1.rtok}{2.6}
\setR{v4.sciw.summ.s1.score}{36.8}
\setR{v4.sciw.summ.s1.sig}{}
\setR{v4.sciw.summ.s1.steps}{36.4}
\setR{v4.sciw.summ.s1.stok}{2.4}
\setR{v4.sciw.summ.s1.succ}{24.2}
\setR{v4.sciw.summ.s1.succ_hi}{30.9}
\setR{v4.sciw.summ.s1.succ_lo}{17.4}
\setR{v4.sciw.summ.s1.timeout}{47}
\setR{v4.sciw.summ.s1.tok}{167.6}
\setR{v4.sciw.summ.s1.utok}{99.1}
\setR{v4.sciw.summ.s1.wall}{311.7}
\setR{v4.sciw.summ.s1.wtok}{170.9}
\setR{v4.sciw.summ.s2.calls}{40.1}
\setR{v4.sciw.summ.s2.cards}{0.00}
\setR{v4.sciw.summ.s2.ci}{7.0}
\setR{v4.sciw.summ.s2.complete}{yes}
\setR{v4.sciw.summ.s2.ctok}{81.3}
\setR{v4.sciw.summ.s2.dcallsp}{\ensuremath{-}4.1}
\setR{v4.sciw.summ.s2.dcallsp_hi}{+6.4}
\setR{v4.sciw.summ.s2.dcallsp_lo}{\ensuremath{-}14.0}
\setR{v4.sciw.summ.s2.ddtokp}{+1.2}
\setR{v4.sciw.summ.s2.ddtokp_hi}{+15.7}
\setR{v4.sciw.summ.s2.ddtokp_lo}{\ensuremath{-}12.0}
\setR{v4.sciw.summ.s2.drops}{0.00}
\setR{v4.sciw.summ.s2.dstepsp}{\ensuremath{-}5.2}
\setR{v4.sciw.summ.s2.dstepsp_hi}{+4.6}
\setR{v4.sciw.summ.s2.dstepsp_lo}{\ensuremath{-}14.4}
\setR{v4.sciw.summ.s2.dsucc}{\ensuremath{-}5.4}
\setR{v4.sciw.summ.s2.dsucc_hi}{+4.0}
\setR{v4.sciw.summ.s2.dsucc_lo}{\ensuremath{-}14.1}
\setR{v4.sciw.summ.s2.dtok}{2.32}
\setR{v4.sciw.summ.s2.dtokp}{\ensuremath{-}9.3}
\setR{v4.sciw.summ.s2.dtokp_hi}{+4.2}
\setR{v4.sciw.summ.s2.dtokp_lo}{\ensuremath{-}21.5}
\setR{v4.sciw.summ.s2.dutokp}{\ensuremath{-}15.2}
\setR{v4.sciw.summ.s2.dutokp_hi}{+5.7}
\setR{v4.sciw.summ.s2.dutokp_lo}{\ensuremath{-}33.1}
\setR{v4.sciw.summ.s2.dwtokp}{\ensuremath{-}8.6}
\setR{v4.sciw.summ.s2.dwtokp_hi}{+5.0}
\setR{v4.sciw.summ.s2.dwtokp_lo}{\ensuremath{-}20.8}
\setR{v4.sciw.summ.s2.failed}{0}
\setR{v4.sciw.summ.s2.gated}{0.00}
\setR{v4.sciw.summ.s2.inval}{4.50}
\setR{v4.sciw.summ.s2.invprop}{10.24}
\setR{v4.sciw.summ.s2.menu}{0.59}
\setR{v4.sciw.summ.s2.n}{149}
\setR{v4.sciw.summ.s2.ni}{no}
\setR{v4.sciw.summ.s2.parsefail}{1.66}
\setR{v4.sciw.summ.s2.pholm}{0.322}
\setR{v4.sciw.summ.s2.pmcn}{0.322}
\setR{v4.sciw.summ.s2.r1}{0.00}
\setR{v4.sciw.summ.s2.r2}{1.58}
\setR{v4.sciw.summ.s2.r3}{7.15}
\setR{v4.sciw.summ.s2.r4}{1.51}
\setR{v4.sciw.summ.s2.rcalls}{10.5}
\setR{v4.sciw.summ.s2.readn}{0.04}
\setR{v4.sciw.summ.s2.readobs}{0.00}
\setR{v4.sciw.summ.s2.rerr}{0.00}
\setR{v4.sciw.summ.s2.rfuzzy}{0.00}
\setR{v4.sciw.summ.s2.rtok}{2.8}
\setR{v4.sciw.summ.s2.score}{37.4}
\setR{v4.sciw.summ.s2.sig}{}
\setR{v4.sciw.summ.s2.steps}{37.4}
\setR{v4.sciw.summ.s2.stok}{3.3}
\setR{v4.sciw.summ.s2.succ}{26.2}
\setR{v4.sciw.summ.s2.succ_hi}{33.6}
\setR{v4.sciw.summ.s2.succ_lo}{19.5}
\setR{v4.sciw.summ.s2.timeout}{50}
\setR{v4.sciw.summ.s2.tok}{179.6}
\setR{v4.sciw.summ.s2.utok}{98.3}
\setR{v4.sciw.summ.s2.wall}{375.3}
\setR{v4.sciw.summ.s2.wtok}{183.2}
\setR{v4.sciw.thresh.lat.cachehit}{91}
\setR{v4.sciw.thresh.lat.decode}{667}
\setR{v4.sciw.thresh.lat.env}{46}
\setR{v4.sciw.thresh.lat.latcalls}{47.8}
\setR{v4.sciw.thresh.lat.latn}{20}
\setR{v4.sciw.thresh.lat.latp50}{43.1}
\setR{v4.sciw.thresh.lat.latp95}{66.6}
\setR{v4.sciw.thresh.lat.latsteps}{940}
\setR{v4.sciw.thresh.lat.latsucc}{45}
\setR{v4.sciw.thresh.lat.latx}{1.02}
\setR{v4.sciw.thresh.lat.mem}{32.5}
\setR{v4.sciw.thresh.lat.other}{13}
\setR{v4.sciw.thresh.lat.prefill}{100}
\setR{v4.sciw.thresh.lat.reader}{51}
\setR{v4.sciw.thresh.lat.stepp50}{0.85}
\setR{v4.sciw.thresh.lat.stepp95}{1.39}
\setR{v4.sciw.thresh.mean.calls}{39.0}
\setR{v4.sciw.thresh.mean.cards}{5.86}
\setR{v4.sciw.thresh.mean.ci}{6.4}
\setR{v4.sciw.thresh.mean.complete}{yes}
\setR{v4.sciw.thresh.mean.ctok}{75.5}
\setR{v4.sciw.thresh.mean.dcallsp}{\ensuremath{-}6.7}
\setR{v4.sciw.thresh.mean.dcallsp_hi}{\ensuremath{-}0.0}
\setR{v4.sciw.thresh.mean.dcallsp_lo}{\ensuremath{-}13.0}
\setR{v4.sciw.thresh.mean.ddtokp}{\ensuremath{-}11.4}
\setR{v4.sciw.thresh.mean.ddtokp_hi}{\ensuremath{-}3.1}
\setR{v4.sciw.thresh.mean.ddtokp_lo}{\ensuremath{-}19.3}
\setR{v4.sciw.thresh.mean.drops}{0.00}
\setR{v4.sciw.thresh.mean.dstepsp}{\ensuremath{-}7.4}
\setR{v4.sciw.thresh.mean.dstepsp_hi}{\ensuremath{-}1.0}
\setR{v4.sciw.thresh.mean.dstepsp_lo}{\ensuremath{-}13.4}
\setR{v4.sciw.thresh.mean.dsucc}{\ensuremath{-}1.1}
\setR{v4.sciw.thresh.mean.dsucc_hi}{+5.4}
\setR{v4.sciw.thresh.mean.dsucc_lo}{\ensuremath{-}7.6}
\setR{v4.sciw.thresh.mean.dtok}{2.02}
\setR{v4.sciw.thresh.mean.dtokp}{\ensuremath{-}7.4}
\setR{v4.sciw.thresh.mean.dtokp_hi}{+1.0}
\setR{v4.sciw.thresh.mean.dtokp_lo}{\ensuremath{-}15.5}
\setR{v4.sciw.thresh.mean.dutokp}{+89.1}
\setR{v4.sciw.thresh.mean.dutokp_hi}{+118.7}
\setR{v4.sciw.thresh.mean.dutokp_lo}{+63.6}
\setR{v4.sciw.thresh.mean.dwtokp}{\ensuremath{-}6.9}
\setR{v4.sciw.thresh.mean.dwtokp_hi}{+1.6}
\setR{v4.sciw.thresh.mean.dwtokp_lo}{\ensuremath{-}14.9}
\setR{v4.sciw.thresh.mean.failed}{0}
\setR{v4.sciw.thresh.mean.gated}{9.89}
\setR{v4.sciw.thresh.mean.inval}{3.89}
\setR{v4.sciw.thresh.mean.invprop}{7.38}
\setR{v4.sciw.thresh.mean.menu}{0.34}
\setR{v4.sciw.thresh.mean.n}{149}
\setR{v4.sciw.thresh.mean.ni}{no}
\setR{v4.sciw.thresh.mean.parsefail}{1.09}
\setR{v4.sciw.thresh.mean.pholm}{1.000}
\setR{v4.sciw.thresh.mean.pmcn}{0.627}
\setR{v4.sciw.thresh.mean.r1}{0.00}
\setR{v4.sciw.thresh.mean.r2}{1.19}
\setR{v4.sciw.thresh.mean.r3}{5.28}
\setR{v4.sciw.thresh.mean.r4}{0.92}
\setR{v4.sciw.thresh.mean.rcalls}{17.5}
\setR{v4.sciw.thresh.mean.read}{41}
\setR{v4.sciw.thresh.mean.readn}{0.63}
\setR{v4.sciw.thresh.mean.readobs}{4.03}
\setR{v4.sciw.thresh.mean.rerr}{0.00}
\setR{v4.sciw.thresh.mean.rfuzzy}{0.00}
\setR{v4.sciw.thresh.mean.rtok}{5.9}
\setR{v4.sciw.thresh.mean.score}{43.9}
\setR{v4.sciw.thresh.mean.sig}{}
\setR{v4.sciw.thresh.mean.steps}{36.3}
\setR{v4.sciw.thresh.mean.stok}{0.0}
\setR{v4.sciw.thresh.mean.succ}{30.2}
\setR{v4.sciw.thresh.mean.succ_hi}{36.7}
\setR{v4.sciw.thresh.mean.succ_lo}{23.9}
\setR{v4.sciw.thresh.mean.timeout}{44}
\setR{v4.sciw.thresh.mean.tok}{183.2}
\setR{v4.sciw.thresh.mean.utok}{107.7}
\setR{v4.sciw.thresh.mean.wall}{440.6}
\setR{v4.sciw.thresh.mean.wtok}{186.5}
\setR{v4.sciw.thresh.s0.calls}{37.7}
\setR{v4.sciw.thresh.s0.cards}{6.08}
\setR{v4.sciw.thresh.s0.ci}{7.4}
\setR{v4.sciw.thresh.s0.complete}{yes}
\setR{v4.sciw.thresh.s0.ctok}{121.6}
\setR{v4.sciw.thresh.s0.dcallsp}{\ensuremath{-}10.0}
\setR{v4.sciw.thresh.s0.dcallsp_hi}{\ensuremath{-}0.8}
\setR{v4.sciw.thresh.s0.dcallsp_lo}{\ensuremath{-}18.5}
\setR{v4.sciw.thresh.s0.ddtokp}{\ensuremath{-}15.8}
\setR{v4.sciw.thresh.s0.ddtokp_hi}{\ensuremath{-}4.9}
\setR{v4.sciw.thresh.s0.ddtokp_lo}{\ensuremath{-}25.7}
\setR{v4.sciw.thresh.s0.drops}{0.00}
\setR{v4.sciw.thresh.s0.dstepsp}{\ensuremath{-}10.6}
\setR{v4.sciw.thresh.s0.dstepsp_hi}{\ensuremath{-}1.7}
\setR{v4.sciw.thresh.s0.dstepsp_lo}{\ensuremath{-}18.9}
\setR{v4.sciw.thresh.s0.dsucc}{+0.7}
\setR{v4.sciw.thresh.s0.dsucc_hi}{+9.4}
\setR{v4.sciw.thresh.s0.dsucc_lo}{\ensuremath{-}7.4}
\setR{v4.sciw.thresh.s0.dtok}{1.93}
\setR{v4.sciw.thresh.s0.dtokp}{\ensuremath{-}11.6}
\setR{v4.sciw.thresh.s0.dtokp_hi}{+1.1}
\setR{v4.sciw.thresh.s0.dtokp_lo}{\ensuremath{-}23.1}
\setR{v4.sciw.thresh.s0.dutokp}{\ensuremath{-}53.9}
\setR{v4.sciw.thresh.s0.dutokp_hi}{\ensuremath{-}36.1}
\setR{v4.sciw.thresh.s0.dutokp_lo}{\ensuremath{-}67.8}
\setR{v4.sciw.thresh.s0.dwtokp}{\ensuremath{-}11.0}
\setR{v4.sciw.thresh.s0.dwtokp_hi}{+1.8}
\setR{v4.sciw.thresh.s0.dwtokp_lo}{\ensuremath{-}22.5}
\setR{v4.sciw.thresh.s0.failed}{0}
\setR{v4.sciw.thresh.s0.gated}{10.11}
\setR{v4.sciw.thresh.s0.inval}{3.56}
\setR{v4.sciw.thresh.s0.invprop}{6.85}
\setR{v4.sciw.thresh.s0.menu}{0.34}
\setR{v4.sciw.thresh.s0.n}{149}
\setR{v4.sciw.thresh.s0.ni}{no}
\setR{v4.sciw.thresh.s0.parsefail}{0.79}
\setR{v4.sciw.thresh.s0.pholm}{1.000}
\setR{v4.sciw.thresh.s0.pmcn}{1.000}
\setR{v4.sciw.thresh.s0.r1}{0.00}
\setR{v4.sciw.thresh.s0.r2}{1.13}
\setR{v4.sciw.thresh.s0.r3}{4.79}
\setR{v4.sciw.thresh.s0.r4}{0.93}
\setR{v4.sciw.thresh.s0.rcalls}{17.1}
\setR{v4.sciw.thresh.s0.read}{40}
\setR{v4.sciw.thresh.s0.readn}{0.58}
\setR{v4.sciw.thresh.s0.readobs}{4.03}
\setR{v4.sciw.thresh.s0.rerr}{0.00}
\setR{v4.sciw.thresh.s0.rfuzzy}{0.00}
\setR{v4.sciw.thresh.s0.rtok}{6.0}
\setR{v4.sciw.thresh.s0.score}{46.0}
\setR{v4.sciw.thresh.s0.sig}{}
\setR{v4.sciw.thresh.s0.steps}{35.3}
\setR{v4.sciw.thresh.s0.stok}{0.0}
\setR{v4.sciw.thresh.s0.succ}{32.2}
\setR{v4.sciw.thresh.s0.succ_hi}{39.6}
\setR{v4.sciw.thresh.s0.succ_lo}{24.8}
\setR{v4.sciw.thresh.s0.timeout}{43}
\setR{v4.sciw.thresh.s0.tok}{175.1}
\setR{v4.sciw.thresh.s0.utok}{53.5}
\setR{v4.sciw.thresh.s0.wall}{225.5}
\setR{v4.sciw.thresh.s0.wtok}{178.3}
\setR{v4.sciw.thresh.s1.calls}{39.4}
\setR{v4.sciw.thresh.s1.cards}{5.44}
\setR{v4.sciw.thresh.s1.ci}{7.4}
\setR{v4.sciw.thresh.s1.complete}{yes}
\setR{v4.sciw.thresh.s1.ctok}{23.7}
\setR{v4.sciw.thresh.s1.dcallsp}{\ensuremath{-}6.0}
\setR{v4.sciw.thresh.s1.dcallsp_hi}{+3.5}
\setR{v4.sciw.thresh.s1.dcallsp_lo}{\ensuremath{-}14.7}
\setR{v4.sciw.thresh.s1.ddtokp}{\ensuremath{-}10.1}
\setR{v4.sciw.thresh.s1.ddtokp_hi}{+1.7}
\setR{v4.sciw.thresh.s1.ddtokp_lo}{\ensuremath{-}21.2}
\setR{v4.sciw.thresh.s1.drops}{0.00}
\setR{v4.sciw.thresh.s1.dstepsp}{\ensuremath{-}8.0}
\setR{v4.sciw.thresh.s1.dstepsp_hi}{+0.6}
\setR{v4.sciw.thresh.s1.dstepsp_lo}{\ensuremath{-}16.2}
\setR{v4.sciw.thresh.s1.dsucc}{\ensuremath{-}2.7}
\setR{v4.sciw.thresh.s1.dsucc_hi}{+6.0}
\setR{v4.sciw.thresh.s1.dsucc_lo}{\ensuremath{-}11.4}
\setR{v4.sciw.thresh.s1.dtok}{2.06}
\setR{v4.sciw.thresh.s1.dtokp}{\ensuremath{-}6.2}
\setR{v4.sciw.thresh.s1.dtokp_hi}{+7.2}
\setR{v4.sciw.thresh.s1.dtokp_lo}{\ensuremath{-}18.2}
\setR{v4.sciw.thresh.s1.dutokp}{+39.8}
\setR{v4.sciw.thresh.s1.dutokp_hi}{+65.1}
\setR{v4.sciw.thresh.s1.dutokp_lo}{+18.6}
\setR{v4.sciw.thresh.s1.dwtokp}{\ensuremath{-}5.6}
\setR{v4.sciw.thresh.s1.dwtokp_hi}{+7.9}
\setR{v4.sciw.thresh.s1.dwtokp_lo}{\ensuremath{-}17.7}
\setR{v4.sciw.thresh.s1.failed}{0}
\setR{v4.sciw.thresh.s1.gated}{9.39}
\setR{v4.sciw.thresh.s1.inval}{3.56}
\setR{v4.sciw.thresh.s1.invprop}{7.97}
\setR{v4.sciw.thresh.s1.menu}{0.34}
\setR{v4.sciw.thresh.s1.n}{149}
\setR{v4.sciw.thresh.s1.ni}{no}
\setR{v4.sciw.thresh.s1.parsefail}{1.43}
\setR{v4.sciw.thresh.s1.pholm}{0.652}
\setR{v4.sciw.thresh.s1.pmcn}{0.652}
\setR{v4.sciw.thresh.s1.r1}{0.00}
\setR{v4.sciw.thresh.s1.r2}{1.17}
\setR{v4.sciw.thresh.s1.r3}{5.75}
\setR{v4.sciw.thresh.s1.r4}{1.05}
\setR{v4.sciw.thresh.s1.rcalls}{17.6}
\setR{v4.sciw.thresh.s1.read}{42}
\setR{v4.sciw.thresh.s1.readn}{0.60}
\setR{v4.sciw.thresh.s1.readobs}{3.95}
\setR{v4.sciw.thresh.s1.rerr}{0.00}
\setR{v4.sciw.thresh.s1.rfuzzy}{0.00}
\setR{v4.sciw.thresh.s1.rtok}{5.8}
\setR{v4.sciw.thresh.s1.score}{41.0}
\setR{v4.sciw.thresh.s1.sig}{}
\setR{v4.sciw.thresh.s1.steps}{36.3}
\setR{v4.sciw.thresh.s1.stok}{0.0}
\setR{v4.sciw.thresh.s1.succ}{28.9}
\setR{v4.sciw.thresh.s1.succ_hi}{36.2}
\setR{v4.sciw.thresh.s1.succ_lo}{21.5}
\setR{v4.sciw.thresh.s1.timeout}{42}
\setR{v4.sciw.thresh.s1.tok}{185.9}
\setR{v4.sciw.thresh.s1.utok}{162.1}
\setR{v4.sciw.thresh.s1.wall}{703.3}
\setR{v4.sciw.thresh.s1.wtok}{189.1}
\setR{v4.sciw.thresh.s2.calls}{39.9}
\setR{v4.sciw.thresh.s2.cards}{6.05}
\setR{v4.sciw.thresh.s2.ci}{7.4}
\setR{v4.sciw.thresh.s2.complete}{yes}
\setR{v4.sciw.thresh.s2.ctok}{81.1}
\setR{v4.sciw.thresh.s2.dcallsp}{\ensuremath{-}4.7}
\setR{v4.sciw.thresh.s2.dcallsp_hi}{+4.5}
\setR{v4.sciw.thresh.s2.dcallsp_lo}{\ensuremath{-}13.5}
\setR{v4.sciw.thresh.s2.ddtokp}{\ensuremath{-}9.8}
\setR{v4.sciw.thresh.s2.ddtokp_hi}{+2.4}
\setR{v4.sciw.thresh.s2.ddtokp_lo}{\ensuremath{-}21.0}
\setR{v4.sciw.thresh.s2.drops}{0.00}
\setR{v4.sciw.thresh.s2.dstepsp}{\ensuremath{-}5.9}
\setR{v4.sciw.thresh.s2.dstepsp_hi}{+2.7}
\setR{v4.sciw.thresh.s2.dstepsp_lo}{\ensuremath{-}14.2}
\setR{v4.sciw.thresh.s2.dsucc}{\ensuremath{-}2.0}
\setR{v4.sciw.thresh.s2.dsucc_hi}{+6.7}
\setR{v4.sciw.thresh.s2.dsucc_lo}{\ensuremath{-}10.7}
\setR{v4.sciw.thresh.s2.dtok}{2.07}
\setR{v4.sciw.thresh.s2.dtokp}{\ensuremath{-}4.8}
\setR{v4.sciw.thresh.s2.dtokp_hi}{+8.2}
\setR{v4.sciw.thresh.s2.dtokp_lo}{\ensuremath{-}16.8}
\setR{v4.sciw.thresh.s2.dutokp}{\ensuremath{-}7.3}
\setR{v4.sciw.thresh.s2.dutokp_hi}{+12.4}
\setR{v4.sciw.thresh.s2.dutokp_lo}{\ensuremath{-}24.7}
\setR{v4.sciw.thresh.s2.dwtokp}{\ensuremath{-}4.2}
\setR{v4.sciw.thresh.s2.dwtokp_hi}{+8.8}
\setR{v4.sciw.thresh.s2.dwtokp_lo}{\ensuremath{-}16.2}
\setR{v4.sciw.thresh.s2.failed}{0}
\setR{v4.sciw.thresh.s2.gated}{10.17}
\setR{v4.sciw.thresh.s2.inval}{4.54}
\setR{v4.sciw.thresh.s2.invprop}{7.33}
\setR{v4.sciw.thresh.s2.menu}{0.32}
\setR{v4.sciw.thresh.s2.n}{149}
\setR{v4.sciw.thresh.s2.ni}{no}
\setR{v4.sciw.thresh.s2.parsefail}{1.05}
\setR{v4.sciw.thresh.s2.pholm}{0.766}
\setR{v4.sciw.thresh.s2.pmcn}{0.766}
\setR{v4.sciw.thresh.s2.r1}{0.00}
\setR{v4.sciw.thresh.s2.r2}{1.26}
\setR{v4.sciw.thresh.s2.r3}{5.30}
\setR{v4.sciw.thresh.s2.r4}{0.77}
\setR{v4.sciw.thresh.s2.rcalls}{17.7}
\setR{v4.sciw.thresh.s2.read}{41}
\setR{v4.sciw.thresh.s2.readn}{0.69}
\setR{v4.sciw.thresh.s2.readobs}{4.13}
\setR{v4.sciw.thresh.s2.rerr}{0.00}
\setR{v4.sciw.thresh.s2.rfuzzy}{0.00}
\setR{v4.sciw.thresh.s2.rtok}{6.1}
\setR{v4.sciw.thresh.s2.score}{44.8}
\setR{v4.sciw.thresh.s2.sig}{}
\setR{v4.sciw.thresh.s2.steps}{37.1}
\setR{v4.sciw.thresh.s2.stok}{0.0}
\setR{v4.sciw.thresh.s2.succ}{29.5}
\setR{v4.sciw.thresh.s2.succ_hi}{36.9}
\setR{v4.sciw.thresh.s2.succ_lo}{22.1}
\setR{v4.sciw.thresh.s2.timeout}{46}
\setR{v4.sciw.thresh.s2.tok}{188.6}
\setR{v4.sciw.thresh.s2.utok}{107.5}
\setR{v4.sciw.thresh.s2.wall}{392.9}
\setR{v4.sciw.thresh.s2.wtok}{192.0}
\setR{v4.sciw.thresh_vs_itr.s0.dcallsp}{\ensuremath{-}0.9}
\setR{v4.sciw.thresh_vs_itr.s0.dcallsp_hi}{+10.1}
\setR{v4.sciw.thresh_vs_itr.s0.dcallsp_lo}{\ensuremath{-}10.7}
\setR{v4.sciw.thresh_vs_itr.s0.dsucc}{\ensuremath{-}0.7}
\setR{v4.sciw.thresh_vs_itr.s0.dsucc_hi}{+8.1}
\setR{v4.sciw.thresh_vs_itr.s0.dsucc_lo}{\ensuremath{-}9.4}
\setR{v4.sciw.thresh_vs_itr.s0.dtokp}{+1.0}
\setR{v4.sciw.thresh_vs_itr.s0.dtokp_hi}{+16.3}
\setR{v4.sciw.thresh_vs_itr.s0.dtokp_lo}{\ensuremath{-}12.3}
\setR{v4.sciw.thresh_vs_itr.s0.n}{149}
\setR{v4.sciw.thresh_vs_itr.s0.nsucc}{48}
\setR{v4.sciw.thresh_vs_itr.s0.nsucc_itr}{49}
\setR{v4.sciw.thresh_vs_itr.s0.read}{40}
\setR{v4.webhtml.cand_full.dev.succ}{36.7}
\setR{v4.webhtml.cand_full.dev.tok}{68.5}
\setR{v4.webhtml.cand_fullr.dev.succ}{50.0}
\setR{v4.webhtml.cand_fullr.dev.tok}{75.3}
\setR{v4.webhtml.cand_itr_r0.dev.chosen}{}
\setR{v4.webhtml.cand_itr_r0.dev.read}{21}
\setR{v4.webhtml.cand_itr_r0.dev.succ}{36.7}
\setR{v4.webhtml.cand_itr_r0.dev.tok}{14.6}
\setR{v4.webhtml.cand_itr_r30.dev.chosen}{}
\setR{v4.webhtml.cand_itr_r30.dev.read}{66}
\setR{v4.webhtml.cand_itr_r30.dev.succ}{53.3}
\setR{v4.webhtml.cand_itr_r30.dev.tok}{52.3}
\setR{v4.webhtml.cand_itr_r60.dev.chosen}{\ding{51}}
\setR{v4.webhtml.cand_itr_r60.dev.read}{72}
\setR{v4.webhtml.cand_itr_r60.dev.succ}{53.3}
\setR{v4.webhtml.cand_itr_r60.dev.tok}{50.8}
\setR{v4.webhtml.cand_never.dev.succ}{40.0}
\setR{v4.webhtml.cand_never.dev.tok}{12.1}
\setR{v4.webhtml.cand_thresh_r30.dev.read}{53}
\setR{v4.webhtml.cand_thresh_r30.dev.succ}{50.0}
\setR{v4.webhtml.cand_thresh_r30.dev.tok}{51.7}
\setR{v4.webhtml.cand_thresh_r60.dev.read}{62}
\setR{v4.webhtml.cand_thresh_r60.dev.succ}{43.3}
\setR{v4.webhtml.cand_thresh_r60.dev.tok}{57.1}
\setR{v4.webhtml.data.dev.n}{30}
\setR{v4.webhtml.full.lat.cachehit}{81}
\setR{v4.webhtml.full.lat.decode}{1040}
\setR{v4.webhtml.full.lat.env}{23}
\setR{v4.webhtml.full.lat.latcalls}{8.4}
\setR{v4.webhtml.full.lat.latn}{20}
\setR{v4.webhtml.full.lat.latp50}{5.5}
\setR{v4.webhtml.full.lat.latp95}{24.6}
\setR{v4.webhtml.full.lat.latsteps}{130}
\setR{v4.webhtml.full.lat.latsucc}{50}
\setR{v4.webhtml.full.lat.latx}{1.00}
\setR{v4.webhtml.full.lat.mem}{32.4}
\setR{v4.webhtml.full.lat.other}{86}
\setR{v4.webhtml.full.lat.prefill}{255}
\setR{v4.webhtml.full.lat.reader}{0}
\setR{v4.webhtml.full.lat.stepp50}{1.26}
\setR{v4.webhtml.full.lat.stepp95}{2.41}
\setR{v4.webhtml.full.mean.calls}{8.6}
\setR{v4.webhtml.full.mean.cards}{0.00}
\setR{v4.webhtml.full.mean.ci}{3.7}
\setR{v4.webhtml.full.mean.complete}{yes}
\setR{v4.webhtml.full.mean.ctok}{34.0}
\setR{v4.webhtml.full.mean.drops}{0.63}
\setR{v4.webhtml.full.mean.dtok}{0.55}
\setR{v4.webhtml.full.mean.failed}{0}
\setR{v4.webhtml.full.mean.gated}{0.00}
\setR{v4.webhtml.full.mean.inval}{2.06}
\setR{v4.webhtml.full.mean.invprop}{0.00}
\setR{v4.webhtml.full.mean.menu}{0.00}
\setR{v4.webhtml.full.mean.n}{500}
\setR{v4.webhtml.full.mean.parsefail}{0.76}
\setR{v4.webhtml.full.mean.r1}{0.00}
\setR{v4.webhtml.full.mean.r2}{0.00}
\setR{v4.webhtml.full.mean.r3}{0.00}
\setR{v4.webhtml.full.mean.r4}{0.00}
\setR{v4.webhtml.full.mean.rcalls}{0.0}
\setR{v4.webhtml.full.mean.readn}{0.00}
\setR{v4.webhtml.full.mean.readobs}{0.00}
\setR{v4.webhtml.full.mean.rerr}{0.00}
\setR{v4.webhtml.full.mean.rfuzzy}{0.00}
\setR{v4.webhtml.full.mean.rtok}{0.0}
\setR{v4.webhtml.full.mean.score}{56.5}
\setR{v4.webhtml.full.mean.steps}{6.9}
\setR{v4.webhtml.full.mean.stok}{0.0}
\setR{v4.webhtml.full.mean.succ}{34.0}
\setR{v4.webhtml.full.mean.succ_hi}{37.8}
\setR{v4.webhtml.full.mean.succ_lo}{30.3}
\setR{v4.webhtml.full.mean.timeout}{22}
\setR{v4.webhtml.full.mean.tok}{102.1}
\setR{v4.webhtml.full.mean.utok}{68.1}
\setR{v4.webhtml.full.mean.wall}{117.7}
\setR{v4.webhtml.full.mean.wtok}{102.7}
\setR{v4.webhtml.full.s0.calls}{8.6}
\setR{v4.webhtml.full.s0.cards}{0.00}
\setR{v4.webhtml.full.s0.ci}{4.1}
\setR{v4.webhtml.full.s0.complete}{yes}
\setR{v4.webhtml.full.s0.ctok}{62.1}
\setR{v4.webhtml.full.s0.drops}{0.72}
\setR{v4.webhtml.full.s0.dtok}{0.55}
\setR{v4.webhtml.full.s0.failed}{0}
\setR{v4.webhtml.full.s0.gated}{0.00}
\setR{v4.webhtml.full.s0.inval}{1.90}
\setR{v4.webhtml.full.s0.invprop}{0.00}
\setR{v4.webhtml.full.s0.menu}{0.00}
\setR{v4.webhtml.full.s0.n}{500}
\setR{v4.webhtml.full.s0.parsefail}{0.76}
\setR{v4.webhtml.full.s0.r1}{0.00}
\setR{v4.webhtml.full.s0.r2}{0.00}
\setR{v4.webhtml.full.s0.r3}{0.00}
\setR{v4.webhtml.full.s0.r4}{0.00}
\setR{v4.webhtml.full.s0.rcalls}{0.0}
\setR{v4.webhtml.full.s0.readn}{0.00}
\setR{v4.webhtml.full.s0.readobs}{0.00}
\setR{v4.webhtml.full.s0.rerr}{0.00}
\setR{v4.webhtml.full.s0.rfuzzy}{0.00}
\setR{v4.webhtml.full.s0.rtok}{0.0}
\setR{v4.webhtml.full.s0.score}{56.4}
\setR{v4.webhtml.full.s0.steps}{6.8}
\setR{v4.webhtml.full.s0.stok}{0.0}
\setR{v4.webhtml.full.s0.succ}{33.4}
\setR{v4.webhtml.full.s0.succ_hi}{37.6}
\setR{v4.webhtml.full.s0.succ_lo}{29.4}
\setR{v4.webhtml.full.s0.timeout}{21}
\setR{v4.webhtml.full.s0.tok}{103.1}
\setR{v4.webhtml.full.s0.utok}{41.0}
\setR{v4.webhtml.full.s0.wall}{55.8}
\setR{v4.webhtml.full.s0.wtok}{103.7}
\setR{v4.webhtml.full.s1.calls}{8.5}
\setR{v4.webhtml.full.s1.cards}{0.00}
\setR{v4.webhtml.full.s1.ci}{4.2}
\setR{v4.webhtml.full.s1.complete}{yes}
\setR{v4.webhtml.full.s1.ctok}{6.5}
\setR{v4.webhtml.full.s1.drops}{0.53}
\setR{v4.webhtml.full.s1.dtok}{0.55}
\setR{v4.webhtml.full.s1.failed}{0}
\setR{v4.webhtml.full.s1.gated}{0.00}
\setR{v4.webhtml.full.s1.inval}{2.13}
\setR{v4.webhtml.full.s1.invprop}{0.00}
\setR{v4.webhtml.full.s1.menu}{0.00}
\setR{v4.webhtml.full.s1.n}{500}
\setR{v4.webhtml.full.s1.parsefail}{0.75}
\setR{v4.webhtml.full.s1.r1}{0.00}
\setR{v4.webhtml.full.s1.r2}{0.00}
\setR{v4.webhtml.full.s1.r3}{0.00}
\setR{v4.webhtml.full.s1.r4}{0.00}
\setR{v4.webhtml.full.s1.rcalls}{0.0}
\setR{v4.webhtml.full.s1.readn}{0.00}
\setR{v4.webhtml.full.s1.readobs}{0.00}
\setR{v4.webhtml.full.s1.rerr}{0.00}
\setR{v4.webhtml.full.s1.rfuzzy}{0.00}
\setR{v4.webhtml.full.s1.rtok}{0.0}
\setR{v4.webhtml.full.s1.score}{57.0}
\setR{v4.webhtml.full.s1.steps}{6.8}
\setR{v4.webhtml.full.s1.stok}{0.0}
\setR{v4.webhtml.full.s1.succ}{34.4}
\setR{v4.webhtml.full.s1.succ_hi}{38.6}
\setR{v4.webhtml.full.s1.succ_lo}{30.2}
\setR{v4.webhtml.full.s1.timeout}{21}
\setR{v4.webhtml.full.s1.tok}{97.3}
\setR{v4.webhtml.full.s1.utok}{90.8}
\setR{v4.webhtml.full.s1.wall}{169.3}
\setR{v4.webhtml.full.s1.wtok}{97.8}
\setR{v4.webhtml.full.s2.calls}{8.8}
\setR{v4.webhtml.full.s2.cards}{0.00}
\setR{v4.webhtml.full.s2.ci}{4.2}
\setR{v4.webhtml.full.s2.complete}{yes}
\setR{v4.webhtml.full.s2.ctok}{33.4}
\setR{v4.webhtml.full.s2.drops}{0.64}
\setR{v4.webhtml.full.s2.dtok}{0.56}
\setR{v4.webhtml.full.s2.failed}{0}
\setR{v4.webhtml.full.s2.gated}{0.00}
\setR{v4.webhtml.full.s2.inval}{2.15}
\setR{v4.webhtml.full.s2.invprop}{0.00}
\setR{v4.webhtml.full.s2.menu}{0.00}
\setR{v4.webhtml.full.s2.n}{500}
\setR{v4.webhtml.full.s2.parsefail}{0.79}
\setR{v4.webhtml.full.s2.r1}{0.00}
\setR{v4.webhtml.full.s2.r2}{0.00}
\setR{v4.webhtml.full.s2.r3}{0.00}
\setR{v4.webhtml.full.s2.r4}{0.00}
\setR{v4.webhtml.full.s2.rcalls}{0.0}
\setR{v4.webhtml.full.s2.readn}{0.00}
\setR{v4.webhtml.full.s2.readobs}{0.00}
\setR{v4.webhtml.full.s2.rerr}{0.00}
\setR{v4.webhtml.full.s2.rfuzzy}{0.00}
\setR{v4.webhtml.full.s2.rtok}{0.0}
\setR{v4.webhtml.full.s2.score}{56.1}
\setR{v4.webhtml.full.s2.steps}{7.0}
\setR{v4.webhtml.full.s2.stok}{0.0}
\setR{v4.webhtml.full.s2.succ}{34.2}
\setR{v4.webhtml.full.s2.succ_hi}{38.4}
\setR{v4.webhtml.full.s2.succ_lo}{30.0}
\setR{v4.webhtml.full.s2.timeout}{23}
\setR{v4.webhtml.full.s2.tok}{106.0}
\setR{v4.webhtml.full.s2.utok}{72.5}
\setR{v4.webhtml.full.s2.wall}{128.1}
\setR{v4.webhtml.full.s2.wtok}{106.5}
\setR{v4.webhtml.full_4b.s0.calls}{9.5}
\setR{v4.webhtml.full_4b.s0.cards}{0.00}
\setR{v4.webhtml.full_4b.s0.ci}{4.0}
\setR{v4.webhtml.full_4b.s0.complete}{yes}
\setR{v4.webhtml.full_4b.s0.ctok}{86.7}
\setR{v4.webhtml.full_4b.s0.drops}{0.47}
\setR{v4.webhtml.full_4b.s0.dtok}{0.77}
\setR{v4.webhtml.full_4b.s0.failed}{0}
\setR{v4.webhtml.full_4b.s0.gated}{0.00}
\setR{v4.webhtml.full_4b.s0.inval}{2.63}
\setR{v4.webhtml.full_4b.s0.invprop}{0.00}
\setR{v4.webhtml.full_4b.s0.menu}{0.00}
\setR{v4.webhtml.full_4b.s0.n}{500}
\setR{v4.webhtml.full_4b.s0.parsefail}{1.10}
\setR{v4.webhtml.full_4b.s0.r1}{0.00}
\setR{v4.webhtml.full_4b.s0.r2}{0.00}
\setR{v4.webhtml.full_4b.s0.r3}{0.00}
\setR{v4.webhtml.full_4b.s0.r4}{0.00}
\setR{v4.webhtml.full_4b.s0.rcalls}{0.0}
\setR{v4.webhtml.full_4b.s0.readn}{0.05}
\setR{v4.webhtml.full_4b.s0.readobs}{0.00}
\setR{v4.webhtml.full_4b.s0.rerr}{0.00}
\setR{v4.webhtml.full_4b.s0.rfuzzy}{0.00}
\setR{v4.webhtml.full_4b.s0.rtok}{0.0}
\setR{v4.webhtml.full_4b.s0.score}{52.7}
\setR{v4.webhtml.full_4b.s0.steps}{7.4}
\setR{v4.webhtml.full_4b.s0.stok}{0.0}
\setR{v4.webhtml.full_4b.s0.succ}{30.2}
\setR{v4.webhtml.full_4b.s0.succ_hi}{34.2}
\setR{v4.webhtml.full_4b.s0.succ_lo}{26.2}
\setR{v4.webhtml.full_4b.s0.timeout}{26}
\setR{v4.webhtml.full_4b.s0.tok}{108.2}
\setR{v4.webhtml.full_4b.s0.utok}{21.5}
\setR{v4.webhtml.full_4b.s0.wall}{32.9}
\setR{v4.webhtml.full_4b.s0.wtok}{109.0}
\setR{v4.webhtml.full_gemma3.s0.calls}{10.2}
\setR{v4.webhtml.full_gemma3.s0.cards}{0.00}
\setR{v4.webhtml.full_gemma3.s0.ci}{3.8}
\setR{v4.webhtml.full_gemma3.s0.complete}{yes}
\setR{v4.webhtml.full_gemma3.s0.ctok}{49.1}
\setR{v4.webhtml.full_gemma3.s0.drops}{0.58}
\setR{v4.webhtml.full_gemma3.s0.dtok}{0.51}
\setR{v4.webhtml.full_gemma3.s0.failed}{0}
\setR{v4.webhtml.full_gemma3.s0.gated}{0.00}
\setR{v4.webhtml.full_gemma3.s0.inval}{2.18}
\setR{v4.webhtml.full_gemma3.s0.invprop}{0.00}
\setR{v4.webhtml.full_gemma3.s0.menu}{0.00}
\setR{v4.webhtml.full_gemma3.s0.n}{500}
\setR{v4.webhtml.full_gemma3.s0.parsefail}{0.39}
\setR{v4.webhtml.full_gemma3.s0.r1}{0.00}
\setR{v4.webhtml.full_gemma3.s0.r2}{0.00}
\setR{v4.webhtml.full_gemma3.s0.r3}{0.00}
\setR{v4.webhtml.full_gemma3.s0.r4}{0.00}
\setR{v4.webhtml.full_gemma3.s0.rcalls}{0.0}
\setR{v4.webhtml.full_gemma3.s0.readn}{0.04}
\setR{v4.webhtml.full_gemma3.s0.readobs}{0.00}
\setR{v4.webhtml.full_gemma3.s0.rerr}{0.00}
\setR{v4.webhtml.full_gemma3.s0.rfuzzy}{0.00}
\setR{v4.webhtml.full_gemma3.s0.rtok}{0.0}
\setR{v4.webhtml.full_gemma3.s0.score}{46.0}
\setR{v4.webhtml.full_gemma3.s0.steps}{8.8}
\setR{v4.webhtml.full_gemma3.s0.stok}{0.0}
\setR{v4.webhtml.full_gemma3.s0.succ}{24.4}
\setR{v4.webhtml.full_gemma3.s0.succ_hi}{28.4}
\setR{v4.webhtml.full_gemma3.s0.succ_lo}{20.8}
\setR{v4.webhtml.full_gemma3.s0.timeout}{33}
\setR{v4.webhtml.full_gemma3.s0.tok}{133.1}
\setR{v4.webhtml.full_gemma3.s0.utok}{84.0}
\setR{v4.webhtml.full_gemma3.s0.wall}{42.5}
\setR{v4.webhtml.full_gemma3.s0.wtok}{133.6}
\setR{v4.webhtml.full_llama31.s0.calls}{13.4}
\setR{v4.webhtml.full_llama31.s0.cards}{0.00}
\setR{v4.webhtml.full_llama31.s0.ci}{2.5}
\setR{v4.webhtml.full_llama31.s0.complete}{yes}
\setR{v4.webhtml.full_llama31.s0.ctok}{94.3}
\setR{v4.webhtml.full_llama31.s0.drops}{1.51}
\setR{v4.webhtml.full_llama31.s0.dtok}{0.81}
\setR{v4.webhtml.full_llama31.s0.failed}{0}
\setR{v4.webhtml.full_llama31.s0.gated}{0.00}
\setR{v4.webhtml.full_llama31.s0.inval}{5.68}
\setR{v4.webhtml.full_llama31.s0.invprop}{0.00}
\setR{v4.webhtml.full_llama31.s0.menu}{0.00}
\setR{v4.webhtml.full_llama31.s0.n}{500}
\setR{v4.webhtml.full_llama31.s0.parsefail}{0.02}
\setR{v4.webhtml.full_llama31.s0.r1}{0.00}
\setR{v4.webhtml.full_llama31.s0.r2}{0.00}
\setR{v4.webhtml.full_llama31.s0.r3}{0.00}
\setR{v4.webhtml.full_llama31.s0.r4}{0.00}
\setR{v4.webhtml.full_llama31.s0.rcalls}{0.0}
\setR{v4.webhtml.full_llama31.s0.readn}{0.23}
\setR{v4.webhtml.full_llama31.s0.readobs}{0.00}
\setR{v4.webhtml.full_llama31.s0.rerr}{0.00}
\setR{v4.webhtml.full_llama31.s0.rfuzzy}{0.00}
\setR{v4.webhtml.full_llama31.s0.rtok}{0.0}
\setR{v4.webhtml.full_llama31.s0.score}{24.3}
\setR{v4.webhtml.full_llama31.s0.steps}{12.1}
\setR{v4.webhtml.full_llama31.s0.stok}{0.0}
\setR{v4.webhtml.full_llama31.s0.succ}{9.6}
\setR{v4.webhtml.full_llama31.s0.succ_hi}{12.2}
\setR{v4.webhtml.full_llama31.s0.succ_lo}{7.2}
\setR{v4.webhtml.full_llama31.s0.timeout}{61}
\setR{v4.webhtml.full_llama31.s0.tok}{188.8}
\setR{v4.webhtml.full_llama31.s0.utok}{94.4}
\setR{v4.webhtml.full_llama31.s0.wall}{169.0}
\setR{v4.webhtml.full_llama31.s0.wtok}{189.6}
\setR{v4.webhtml.full_phi4mini.s0.calls}{14.2}
\setR{v4.webhtml.full_phi4mini.s0.cards}{0.00}
\setR{v4.webhtml.full_phi4mini.s0.ci}{1.3}
\setR{v4.webhtml.full_phi4mini.s0.complete}{yes}
\setR{v4.webhtml.full_phi4mini.s0.ctok}{16.5}
\setR{v4.webhtml.full_phi4mini.s0.drops}{0.94}
\setR{v4.webhtml.full_phi4mini.s0.dtok}{0.83}
\setR{v4.webhtml.full_phi4mini.s0.failed}{0}
\setR{v4.webhtml.full_phi4mini.s0.gated}{0.00}
\setR{v4.webhtml.full_phi4mini.s0.inval}{9.85}
\setR{v4.webhtml.full_phi4mini.s0.invprop}{0.00}
\setR{v4.webhtml.full_phi4mini.s0.menu}{0.00}
\setR{v4.webhtml.full_phi4mini.s0.n}{500}
\setR{v4.webhtml.full_phi4mini.s0.parsefail}{0.15}
\setR{v4.webhtml.full_phi4mini.s0.r1}{0.00}
\setR{v4.webhtml.full_phi4mini.s0.r2}{0.00}
\setR{v4.webhtml.full_phi4mini.s0.r3}{0.00}
\setR{v4.webhtml.full_phi4mini.s0.r4}{0.00}
\setR{v4.webhtml.full_phi4mini.s0.rcalls}{0.0}
\setR{v4.webhtml.full_phi4mini.s0.readn}{0.52}
\setR{v4.webhtml.full_phi4mini.s0.readobs}{0.00}
\setR{v4.webhtml.full_phi4mini.s0.rerr}{0.00}
\setR{v4.webhtml.full_phi4mini.s0.rfuzzy}{0.00}
\setR{v4.webhtml.full_phi4mini.s0.rtok}{0.0}
\setR{v4.webhtml.full_phi4mini.s0.score}{12.1}
\setR{v4.webhtml.full_phi4mini.s0.steps}{12.6}
\setR{v4.webhtml.full_phi4mini.s0.stok}{0.0}
\setR{v4.webhtml.full_phi4mini.s0.succ}{2.6}
\setR{v4.webhtml.full_phi4mini.s0.succ_hi}{4.0}
\setR{v4.webhtml.full_phi4mini.s0.succ_lo}{1.4}
\setR{v4.webhtml.full_phi4mini.s0.timeout}{77}
\setR{v4.webhtml.full_phi4mini.s0.tok}{115.3}
\setR{v4.webhtml.full_phi4mini.s0.utok}{98.9}
\setR{v4.webhtml.full_phi4mini.s0.wall}{255.5}
\setR{v4.webhtml.full_phi4mini.s0.wtok}{116.2}
\setR{v4.webhtml.fullr.s0.calls}{7.7}
\setR{v4.webhtml.fullr.s0.cards}{0.00}
\setR{v4.webhtml.fullr.s0.ci}{4.3}
\setR{v4.webhtml.fullr.s0.complete}{yes}
\setR{v4.webhtml.fullr.s0.ctok}{6.9}
\setR{v4.webhtml.fullr.s0.dcallsp}{\ensuremath{-}10.4}
\setR{v4.webhtml.fullr.s0.dcallsp_hi}{\ensuremath{-}6.4}
\setR{v4.webhtml.fullr.s0.dcallsp_lo}{\ensuremath{-}14.1}
\setR{v4.webhtml.fullr.s0.ddtokp}{\ensuremath{-}12.3}
\setR{v4.webhtml.fullr.s0.ddtokp_hi}{\ensuremath{-}7.5}
\setR{v4.webhtml.fullr.s0.ddtokp_lo}{\ensuremath{-}16.8}
\setR{v4.webhtml.fullr.s0.drops}{0.91}
\setR{v4.webhtml.fullr.s0.dstepsp}{\ensuremath{-}10.7}
\setR{v4.webhtml.fullr.s0.dstepsp_hi}{\ensuremath{-}7.1}
\setR{v4.webhtml.fullr.s0.dstepsp_lo}{\ensuremath{-}14.2}
\setR{v4.webhtml.fullr.s0.dsucc}{+2.8}
\setR{v4.webhtml.fullr.s0.dsucc_hi}{+5.5}
\setR{v4.webhtml.fullr.s0.dsucc_lo}{+0.1}
\setR{v4.webhtml.fullr.s0.dtok}{0.49}
\setR{v4.webhtml.fullr.s0.dtokp}{\ensuremath{-}5.3}
\setR{v4.webhtml.fullr.s0.dtokp_hi}{+2.6}
\setR{v4.webhtml.fullr.s0.dtokp_lo}{\ensuremath{-}12.8}
\setR{v4.webhtml.fullr.s0.dutokp}{+31.9}
\setR{v4.webhtml.fullr.s0.dutokp_hi}{+43.7}
\setR{v4.webhtml.fullr.s0.dutokp_lo}{+20.8}
\setR{v4.webhtml.fullr.s0.dwtokp}{\ensuremath{-}4.7}
\setR{v4.webhtml.fullr.s0.dwtokp_hi}{+3.3}
\setR{v4.webhtml.fullr.s0.dwtokp_lo}{\ensuremath{-}12.2}
\setR{v4.webhtml.fullr.s0.failed}{0}
\setR{v4.webhtml.fullr.s0.gated}{0.00}
\setR{v4.webhtml.fullr.s0.inval}{0.38}
\setR{v4.webhtml.fullr.s0.invprop}{0.85}
\setR{v4.webhtml.fullr.s0.menu}{0.00}
\setR{v4.webhtml.fullr.s0.n}{500}
\setR{v4.webhtml.fullr.s0.ni}{yes}
\setR{v4.webhtml.fullr.s0.parsefail}{0.59}
\setR{v4.webhtml.fullr.s0.pholm}{0.363}
\setR{v4.webhtml.fullr.s0.pmcn}{0.052}
\setR{v4.webhtml.fullr.s0.r1}{0.00}
\setR{v4.webhtml.fullr.s0.r2}{0.49}
\setR{v4.webhtml.fullr.s0.r3}{0.33}
\setR{v4.webhtml.fullr.s0.r4}{0.03}
\setR{v4.webhtml.fullr.s0.rcalls}{0.8}
\setR{v4.webhtml.fullr.s0.readn}{0.01}
\setR{v4.webhtml.fullr.s0.readobs}{0.00}
\setR{v4.webhtml.fullr.s0.rerr}{0.00}
\setR{v4.webhtml.fullr.s0.rfuzzy}{0.00}
\setR{v4.webhtml.fullr.s0.rtok}{3.0}
\setR{v4.webhtml.fullr.s0.score}{61.1}
\setR{v4.webhtml.fullr.s0.sig}{}
\setR{v4.webhtml.fullr.s0.steps}{6.1}
\setR{v4.webhtml.fullr.s0.stok}{0.0}
\setR{v4.webhtml.fullr.s0.succ}{36.8}
\setR{v4.webhtml.fullr.s0.succ_hi}{41.2}
\setR{v4.webhtml.fullr.s0.succ_lo}{32.6}
\setR{v4.webhtml.fullr.s0.timeout}{15}
\setR{v4.webhtml.fullr.s0.tok}{96.7}
\setR{v4.webhtml.fullr.s0.utok}{89.8}
\setR{v4.webhtml.fullr.s0.wall}{155.2}
\setR{v4.webhtml.fullr.s0.wtok}{97.8}
\setR{v4.webhtml.fullr_fuzzy.s0.calls}{8.6}
\setR{v4.webhtml.fullr_fuzzy.s0.cards}{0.00}
\setR{v4.webhtml.fullr_fuzzy.s0.ci}{4.1}
\setR{v4.webhtml.fullr_fuzzy.s0.complete}{yes}
\setR{v4.webhtml.fullr_fuzzy.s0.ctok}{20.9}
\setR{v4.webhtml.fullr_fuzzy.s0.dcallsp}{\ensuremath{-}0.3}
\setR{v4.webhtml.fullr_fuzzy.s0.dcallsp_hi}{+3.9}
\setR{v4.webhtml.fullr_fuzzy.s0.dcallsp_lo}{\ensuremath{-}4.1}
\setR{v4.webhtml.fullr_fuzzy.s0.ddtokp}{\ensuremath{-}0.1}
\setR{v4.webhtml.fullr_fuzzy.s0.ddtokp_hi}{+5.0}
\setR{v4.webhtml.fullr_fuzzy.s0.ddtokp_lo}{\ensuremath{-}4.9}
\setR{v4.webhtml.fullr_fuzzy.s0.drops}{0.66}
\setR{v4.webhtml.fullr_fuzzy.s0.dstepsp}{+2.1}
\setR{v4.webhtml.fullr_fuzzy.s0.dstepsp_hi}{+6.3}
\setR{v4.webhtml.fullr_fuzzy.s0.dstepsp_lo}{\ensuremath{-}1.8}
\setR{v4.webhtml.fullr_fuzzy.s0.dsucc}{+0.2}
\setR{v4.webhtml.fullr_fuzzy.s0.dsucc_hi}{+2.6}
\setR{v4.webhtml.fullr_fuzzy.s0.dsucc_lo}{\ensuremath{-}2.3}
\setR{v4.webhtml.fullr_fuzzy.s0.dtok}{0.55}
\setR{v4.webhtml.fullr_fuzzy.s0.dtokp}{\ensuremath{-}0.6}
\setR{v4.webhtml.fullr_fuzzy.s0.dtokp_hi}{+7.1}
\setR{v4.webhtml.fullr_fuzzy.s0.dtokp_lo}{\ensuremath{-}7.7}
\setR{v4.webhtml.fullr_fuzzy.s0.dutokp}{+18.4}
\setR{v4.webhtml.fullr_fuzzy.s0.dutokp_hi}{+29.3}
\setR{v4.webhtml.fullr_fuzzy.s0.dutokp_lo}{+8.2}
\setR{v4.webhtml.fullr_fuzzy.s0.dwtokp}{\ensuremath{-}0.6}
\setR{v4.webhtml.fullr_fuzzy.s0.dwtokp_hi}{+7.1}
\setR{v4.webhtml.fullr_fuzzy.s0.dwtokp_lo}{\ensuremath{-}7.6}
\setR{v4.webhtml.fullr_fuzzy.s0.failed}{0}
\setR{v4.webhtml.fullr_fuzzy.s0.gated}{0.00}
\setR{v4.webhtml.fullr_fuzzy.s0.inval}{2.19}
\setR{v4.webhtml.fullr_fuzzy.s0.invprop}{2.16}
\setR{v4.webhtml.fullr_fuzzy.s0.menu}{0.00}
\setR{v4.webhtml.fullr_fuzzy.s0.n}{500}
\setR{v4.webhtml.fullr_fuzzy.s0.ni}{yes}
\setR{v4.webhtml.fullr_fuzzy.s0.parsefail}{0.58}
\setR{v4.webhtml.fullr_fuzzy.s0.pholm}{1.000}
\setR{v4.webhtml.fullr_fuzzy.s0.pmcn}{0.766}
\setR{v4.webhtml.fullr_fuzzy.s0.r1}{0.00}
\setR{v4.webhtml.fullr_fuzzy.s0.r2}{0.00}
\setR{v4.webhtml.fullr_fuzzy.s0.r3}{0.00}
\setR{v4.webhtml.fullr_fuzzy.s0.r4}{0.00}
\setR{v4.webhtml.fullr_fuzzy.s0.rcalls}{0.0}
\setR{v4.webhtml.fullr_fuzzy.s0.readn}{0.01}
\setR{v4.webhtml.fullr_fuzzy.s0.readobs}{0.00}
\setR{v4.webhtml.fullr_fuzzy.s0.rerr}{0.00}
\setR{v4.webhtml.fullr_fuzzy.s0.rfuzzy}{0.01}
\setR{v4.webhtml.fullr_fuzzy.s0.rtok}{0.0}
\setR{v4.webhtml.fullr_fuzzy.s0.score}{56.2}
\setR{v4.webhtml.fullr_fuzzy.s0.sig}{}
\setR{v4.webhtml.fullr_fuzzy.s0.steps}{7.0}
\setR{v4.webhtml.fullr_fuzzy.s0.stok}{0.0}
\setR{v4.webhtml.fullr_fuzzy.s0.succ}{34.2}
\setR{v4.webhtml.fullr_fuzzy.s0.succ_hi}{38.4}
\setR{v4.webhtml.fullr_fuzzy.s0.succ_lo}{30.2}
\setR{v4.webhtml.fullr_fuzzy.s0.timeout}{22}
\setR{v4.webhtml.fullr_fuzzy.s0.tok}{101.5}
\setR{v4.webhtml.fullr_fuzzy.s0.utok}{80.6}
\setR{v4.webhtml.fullr_fuzzy.s0.wall}{135.7}
\setR{v4.webhtml.fullr_fuzzy.s0.wtok}{102.1}
\setR{v4.webhtml.gate.dev.auc}{0.70}
\setR{v4.webhtml.gate.dev.auc_noconf}{0.54}
\setR{v4.webhtml.gate.dev.auc_noconf_hi}{0.61}
\setR{v4.webhtml.gate.dev.auc_noconf_lo}{0.47}
\setR{v4.webhtml.gate.dev.auc_thresh}{0.57}
\setR{v4.webhtml.gate.dev.chg}{56.5}
\setR{v4.webhtml.gate.dev.eps}{60}
\setR{v4.webhtml.gate.dev.pairs}{209}
\setR{v4.webhtml.itr.lat.cachehit}{79}
\setR{v4.webhtml.itr.lat.decode}{981}
\setR{v4.webhtml.itr.lat.env}{18}
\setR{v4.webhtml.itr.lat.latcalls}{8.7}
\setR{v4.webhtml.itr.lat.latn}{20}
\setR{v4.webhtml.itr.lat.latp50}{7.6}
\setR{v4.webhtml.itr.lat.latp95}{22.4}
\setR{v4.webhtml.itr.lat.latsteps}{145}
\setR{v4.webhtml.itr.lat.latsucc}{35}
\setR{v4.webhtml.itr.lat.latx}{1.37}
\setR{v4.webhtml.itr.lat.mem}{33.1}
\setR{v4.webhtml.itr.lat.other}{51}
\setR{v4.webhtml.itr.lat.prefill}{181}
\setR{v4.webhtml.itr.lat.reader}{142}
\setR{v4.webhtml.itr.lat.stepp50}{1.33}
\setR{v4.webhtml.itr.lat.stepp95}{2.42}
\setR{v4.webhtml.itr.mean.calls}{7.4}
\setR{v4.webhtml.itr.mean.cards}{1.54}
\setR{v4.webhtml.itr.mean.ci}{4.0}
\setR{v4.webhtml.itr.mean.complete}{yes}
\setR{v4.webhtml.itr.mean.ctok}{10.0}
\setR{v4.webhtml.itr.mean.dcallsp}{\ensuremath{-}14.0}
\setR{v4.webhtml.itr.mean.dcallsp_hi}{\ensuremath{-}10.0}
\setR{v4.webhtml.itr.mean.dcallsp_lo}{\ensuremath{-}17.8}
\setR{v4.webhtml.itr.mean.ddtokp}{\ensuremath{-}17.5}
\setR{v4.webhtml.itr.mean.ddtokp_hi}{\ensuremath{-}12.7}
\setR{v4.webhtml.itr.mean.ddtokp_lo}{\ensuremath{-}22.1}
\setR{v4.webhtml.itr.mean.drops}{0.21}
\setR{v4.webhtml.itr.mean.dstepsp}{\ensuremath{-}12.0}
\setR{v4.webhtml.itr.mean.dstepsp_hi}{\ensuremath{-}7.8}
\setR{v4.webhtml.itr.mean.dstepsp_lo}{\ensuremath{-}16.0}
\setR{v4.webhtml.itr.mean.dsucc}{+6.8}
\setR{v4.webhtml.itr.mean.dsucc_hi}{+9.7}
\setR{v4.webhtml.itr.mean.dsucc_lo}{+4.0}
\setR{v4.webhtml.itr.mean.dtok}{0.46}
\setR{v4.webhtml.itr.mean.dtokp}{\ensuremath{-}46.9}
\setR{v4.webhtml.itr.mean.dtokp_hi}{\ensuremath{-}41.4}
\setR{v4.webhtml.itr.mean.dtokp_lo}{\ensuremath{-}52.0}
\setR{v4.webhtml.itr.mean.dutokp}{\ensuremath{-}35.0}
\setR{v4.webhtml.itr.mean.dutokp_hi}{\ensuremath{-}27.6}
\setR{v4.webhtml.itr.mean.dutokp_lo}{\ensuremath{-}41.8}
\setR{v4.webhtml.itr.mean.dwtokp}{\ensuremath{-}42.3}
\setR{v4.webhtml.itr.mean.dwtokp_hi}{\ensuremath{-}36.5}
\setR{v4.webhtml.itr.mean.dwtokp_lo}{\ensuremath{-}47.7}
\setR{v4.webhtml.itr.mean.failed}{0}
\setR{v4.webhtml.itr.mean.gated}{4.80}
\setR{v4.webhtml.itr.mean.inval}{0.51}
\setR{v4.webhtml.itr.mean.invprop}{0.94}
\setR{v4.webhtml.itr.mean.menu}{0.00}
\setR{v4.webhtml.itr.mean.n}{500}
\setR{v4.webhtml.itr.mean.ni}{yes}
\setR{v4.webhtml.itr.mean.parsefail}{0.37}
\setR{v4.webhtml.itr.mean.pholm}{\ensuremath{<}0.001}
\setR{v4.webhtml.itr.mean.pmcn}{\ensuremath{<}0.001}
\setR{v4.webhtml.itr.mean.r1}{0.00}
\setR{v4.webhtml.itr.mean.r2}{0.45}
\setR{v4.webhtml.itr.mean.r3}{0.38}
\setR{v4.webhtml.itr.mean.r4}{0.11}
\setR{v4.webhtml.itr.mean.rcalls}{5.7}
\setR{v4.webhtml.itr.mean.read}{68}
\setR{v4.webhtml.itr.mean.readn}{0.01}
\setR{v4.webhtml.itr.mean.readobs}{3.26}
\setR{v4.webhtml.itr.mean.rerr}{0.00}
\setR{v4.webhtml.itr.mean.rfuzzy}{0.00}
\setR{v4.webhtml.itr.mean.rtok}{21.7}
\setR{v4.webhtml.itr.mean.score}{64.9}
\setR{v4.webhtml.itr.mean.sig}{$^{+}$}
\setR{v4.webhtml.itr.mean.steps}{6.0}
\setR{v4.webhtml.itr.mean.stok}{0.0}
\setR{v4.webhtml.itr.mean.succ}{40.8}
\setR{v4.webhtml.itr.mean.succ_hi}{44.8}
\setR{v4.webhtml.itr.mean.succ_lo}{36.9}
\setR{v4.webhtml.itr.mean.timeout}{10}
\setR{v4.webhtml.itr.mean.tok}{54.3}
\setR{v4.webhtml.itr.mean.utok}{44.2}
\setR{v4.webhtml.itr.mean.wall}{116.8}
\setR{v4.webhtml.itr.mean.wtok}{59.3}
\setR{v4.webhtml.itr.s0.calls}{7.5}
\setR{v4.webhtml.itr.s0.cards}{1.54}
\setR{v4.webhtml.itr.s0.ci}{4.3}
\setR{v4.webhtml.itr.s0.complete}{yes}
\setR{v4.webhtml.itr.s0.ctok}{5.0}
\setR{v4.webhtml.itr.s0.dcallsp}{\ensuremath{-}12.5}
\setR{v4.webhtml.itr.s0.dcallsp_hi}{\ensuremath{-}6.9}
\setR{v4.webhtml.itr.s0.dcallsp_lo}{\ensuremath{-}17.6}
\setR{v4.webhtml.itr.s0.ddtokp}{\ensuremath{-}16.8}
\setR{v4.webhtml.itr.s0.ddtokp_hi}{\ensuremath{-}10.1}
\setR{v4.webhtml.itr.s0.ddtokp_lo}{\ensuremath{-}22.8}
\setR{v4.webhtml.itr.s0.drops}{0.22}
\setR{v4.webhtml.itr.s0.dstepsp}{\ensuremath{-}10.0}
\setR{v4.webhtml.itr.s0.dstepsp_hi}{\ensuremath{-}4.0}
\setR{v4.webhtml.itr.s0.dstepsp_lo}{\ensuremath{-}15.4}
\setR{v4.webhtml.itr.s0.dsucc}{+7.0}
\setR{v4.webhtml.itr.s0.dsucc_hi}{+11.0}
\setR{v4.webhtml.itr.s0.dsucc_lo}{+3.0}
\setR{v4.webhtml.itr.s0.dtok}{0.46}
\setR{v4.webhtml.itr.s0.dtokp}{\ensuremath{-}45.9}
\setR{v4.webhtml.itr.s0.dtokp_hi}{\ensuremath{-}38.4}
\setR{v4.webhtml.itr.s0.dtokp_lo}{\ensuremath{-}52.7}
\setR{v4.webhtml.itr.s0.dutokp}{+23.7}
\setR{v4.webhtml.itr.s0.dutokp_hi}{+45.1}
\setR{v4.webhtml.itr.s0.dutokp_lo}{+5.7}
\setR{v4.webhtml.itr.s0.dwtokp}{\ensuremath{-}41.3}
\setR{v4.webhtml.itr.s0.dwtokp_hi}{\ensuremath{-}33.4}
\setR{v4.webhtml.itr.s0.dwtokp_lo}{\ensuremath{-}48.4}
\setR{v4.webhtml.itr.s0.epsucc_r2}{15}
\setR{v4.webhtml.itr.s0.epsucc_r3}{21}
\setR{v4.webhtml.itr.s0.epsucc_r4}{12}
\setR{v4.webhtml.itr.s0.failed}{0}
\setR{v4.webhtml.itr.s0.forced_b1000}{0}
\setR{v4.webhtml.itr.s0.forced_b2000}{0}
\setR{v4.webhtml.itr.s0.forced_b250}{500}
\setR{v4.webhtml.itr.s0.forced_b4000}{0}
\setR{v4.webhtml.itr.s0.forced_b500}{0}
\setR{v4.webhtml.itr.s0.forced_b8000}{0}
\setR{v4.webhtml.itr.s0.gated}{4.91}
\setR{v4.webhtml.itr.s0.inval}{0.52}
\setR{v4.webhtml.itr.s0.invprop}{0.94}
\setR{v4.webhtml.itr.s0.meanl_b1000}{1494}
\setR{v4.webhtml.itr.s0.meanl_b2000}{2827}
\setR{v4.webhtml.itr.s0.meanl_b250}{443}
\setR{v4.webhtml.itr.s0.meanl_b4000}{6046}
\setR{v4.webhtml.itr.s0.meanl_b500}{762}
\setR{v4.webhtml.itr.s0.meanl_b8000}{15539}
\setR{v4.webhtml.itr.s0.menu}{0.00}
\setR{v4.webhtml.itr.s0.n}{500}
\setR{v4.webhtml.itr.s0.n_r2}{221}
\setR{v4.webhtml.itr.s0.n_r3}{192}
\setR{v4.webhtml.itr.s0.n_r4}{56}
\setR{v4.webhtml.itr.s0.ni}{yes}
\setR{v4.webhtml.itr.s0.nobs_b1000}{286}
\setR{v4.webhtml.itr.s0.nobs_b2000}{269}
\setR{v4.webhtml.itr.s0.nobs_b250}{695}
\setR{v4.webhtml.itr.s0.nobs_b4000}{990}
\setR{v4.webhtml.itr.s0.nobs_b500}{173}
\setR{v4.webhtml.itr.s0.nobs_b8000}{40}
\setR{v4.webhtml.itr.s0.parsefail}{0.36}
\setR{v4.webhtml.itr.s0.pholm}{\ensuremath{<}0.001}
\setR{v4.webhtml.itr.s0.pmcn}{\ensuremath{<}0.001}
\setR{v4.webhtml.itr.s0.r1}{0.00}
\setR{v4.webhtml.itr.s0.r2}{0.44}
\setR{v4.webhtml.itr.s0.r3}{0.38}
\setR{v4.webhtml.itr.s0.r4}{0.11}
\setR{v4.webhtml.itr.s0.rcalls}{5.8}
\setR{v4.webhtml.itr.s0.read}{69}
\setR{v4.webhtml.itr.s0.read_b1000}{39}
\setR{v4.webhtml.itr.s0.read_b2000}{70}
\setR{v4.webhtml.itr.s0.read_b250}{100}
\setR{v4.webhtml.itr.s0.read_b4000}{49}
\setR{v4.webhtml.itr.s0.read_b500}{98}
\setR{v4.webhtml.itr.s0.read_b8000}{88}
\setR{v4.webhtml.itr.s0.readn}{0.00}
\setR{v4.webhtml.itr.s0.readobs}{3.37}
\setR{v4.webhtml.itr.s0.rerr}{0.00}
\setR{v4.webhtml.itr.s0.rfuzzy}{0.00}
\setR{v4.webhtml.itr.s0.rtok}{22.4}
\setR{v4.webhtml.itr.s0.saved_b1000}{55}
\setR{v4.webhtml.itr.s0.saved_b2000}{29}
\setR{v4.webhtml.itr.s0.saved_b250}{0}
\setR{v4.webhtml.itr.s0.saved_b4000}{50}
\setR{v4.webhtml.itr.s0.saved_b500}{3}
\setR{v4.webhtml.itr.s0.saved_b8000}{8}
\setR{v4.webhtml.itr.s0.score}{64.2}
\setR{v4.webhtml.itr.s0.sig}{$^{+}$}
\setR{v4.webhtml.itr.s0.steps}{6.1}
\setR{v4.webhtml.itr.s0.stok}{0.0}
\setR{v4.webhtml.itr.s0.succ}{40.4}
\setR{v4.webhtml.itr.s0.succ_hi}{44.8}
\setR{v4.webhtml.itr.s0.succ_lo}{36.2}
\setR{v4.webhtml.itr.s0.timeout}{11}
\setR{v4.webhtml.itr.s0.tok}{55.7}
\setR{v4.webhtml.itr.s0.utok}{50.7}
\setR{v4.webhtml.itr.s0.valid_r2}{100}
\setR{v4.webhtml.itr.s0.valid_r3}{0}
\setR{v4.webhtml.itr.s0.valid_r4}{0}
\setR{v4.webhtml.itr.s0.wall}{147.6}
\setR{v4.webhtml.itr.s0.wtok}{60.9}
\setR{v4.webhtml.itr.s1.calls}{7.4}
\setR{v4.webhtml.itr.s1.cards}{1.58}
\setR{v4.webhtml.itr.s1.ci}{4.4}
\setR{v4.webhtml.itr.s1.complete}{yes}
\setR{v4.webhtml.itr.s1.ctok}{10.8}
\setR{v4.webhtml.itr.s1.dcallsp}{\ensuremath{-}13.8}
\setR{v4.webhtml.itr.s1.dcallsp_hi}{\ensuremath{-}8.7}
\setR{v4.webhtml.itr.s1.dcallsp_lo}{\ensuremath{-}18.6}
\setR{v4.webhtml.itr.s1.ddtokp}{\ensuremath{-}17.4}
\setR{v4.webhtml.itr.s1.ddtokp_hi}{\ensuremath{-}11.0}
\setR{v4.webhtml.itr.s1.ddtokp_lo}{\ensuremath{-}23.3}
\setR{v4.webhtml.itr.s1.drops}{0.22}
\setR{v4.webhtml.itr.s1.dstepsp}{\ensuremath{-}12.1}
\setR{v4.webhtml.itr.s1.dstepsp_hi}{\ensuremath{-}6.9}
\setR{v4.webhtml.itr.s1.dstepsp_lo}{\ensuremath{-}17.0}
\setR{v4.webhtml.itr.s1.dsucc}{+7.6}
\setR{v4.webhtml.itr.s1.dsucc_hi}{+11.2}
\setR{v4.webhtml.itr.s1.dsucc_lo}{+4.0}
\setR{v4.webhtml.itr.s1.dtok}{0.46}
\setR{v4.webhtml.itr.s1.dtokp}{\ensuremath{-}47.5}
\setR{v4.webhtml.itr.s1.dtokp_hi}{\ensuremath{-}40.5}
\setR{v4.webhtml.itr.s1.dtokp_lo}{\ensuremath{-}53.8}
\setR{v4.webhtml.itr.s1.dutokp}{+5.8}
\setR{v4.webhtml.itr.s1.dutokp_hi}{+24.0}
\setR{v4.webhtml.itr.s1.dutokp_lo}{\ensuremath{-}9.8}
\setR{v4.webhtml.itr.s1.dwtokp}{\ensuremath{-}42.9}
\setR{v4.webhtml.itr.s1.dwtokp_hi}{\ensuremath{-}35.5}
\setR{v4.webhtml.itr.s1.dwtokp_lo}{\ensuremath{-}49.5}
\setR{v4.webhtml.itr.s1.failed}{0}
\setR{v4.webhtml.itr.s1.gated}{4.80}
\setR{v4.webhtml.itr.s1.inval}{0.50}
\setR{v4.webhtml.itr.s1.invprop}{0.90}
\setR{v4.webhtml.itr.s1.menu}{0.00}
\setR{v4.webhtml.itr.s1.n}{500}
\setR{v4.webhtml.itr.s1.ni}{yes}
\setR{v4.webhtml.itr.s1.parsefail}{0.38}
\setR{v4.webhtml.itr.s1.pholm}{\ensuremath{<}0.001}
\setR{v4.webhtml.itr.s1.pmcn}{\ensuremath{<}0.001}
\setR{v4.webhtml.itr.s1.r1}{0.00}
\setR{v4.webhtml.itr.s1.r2}{0.42}
\setR{v4.webhtml.itr.s1.r3}{0.38}
\setR{v4.webhtml.itr.s1.r4}{0.09}
\setR{v4.webhtml.itr.s1.rcalls}{5.7}
\setR{v4.webhtml.itr.s1.read}{67}
\setR{v4.webhtml.itr.s1.readn}{0.02}
\setR{v4.webhtml.itr.s1.readobs}{3.21}
\setR{v4.webhtml.itr.s1.rerr}{0.00}
\setR{v4.webhtml.itr.s1.rfuzzy}{0.00}
\setR{v4.webhtml.itr.s1.rtok}{21.9}
\setR{v4.webhtml.itr.s1.score}{65.0}
\setR{v4.webhtml.itr.s1.sig}{$^{+}$}
\setR{v4.webhtml.itr.s1.steps}{6.0}
\setR{v4.webhtml.itr.s1.stok}{0.0}
\setR{v4.webhtml.itr.s1.succ}{41.0}
\setR{v4.webhtml.itr.s1.succ_hi}{45.4}
\setR{v4.webhtml.itr.s1.succ_lo}{36.6}
\setR{v4.webhtml.itr.s1.timeout}{10}
\setR{v4.webhtml.itr.s1.tok}{54.1}
\setR{v4.webhtml.itr.s1.utok}{43.4}
\setR{v4.webhtml.itr.s1.wall}{109.4}
\setR{v4.webhtml.itr.s1.wtok}{59.2}
\setR{v4.webhtml.itr.s2.calls}{7.4}
\setR{v4.webhtml.itr.s2.cards}{1.50}
\setR{v4.webhtml.itr.s2.ci}{4.2}
\setR{v4.webhtml.itr.s2.complete}{yes}
\setR{v4.webhtml.itr.s2.ctok}{14.3}
\setR{v4.webhtml.itr.s2.dcallsp}{\ensuremath{-}14.3}
\setR{v4.webhtml.itr.s2.dcallsp_hi}{\ensuremath{-}9.2}
\setR{v4.webhtml.itr.s2.dcallsp_lo}{\ensuremath{-}19.2}
\setR{v4.webhtml.itr.s2.ddtokp}{\ensuremath{-}17.5}
\setR{v4.webhtml.itr.s2.ddtokp_hi}{\ensuremath{-}11.2}
\setR{v4.webhtml.itr.s2.ddtokp_lo}{\ensuremath{-}23.4}
\setR{v4.webhtml.itr.s2.drops}{0.18}
\setR{v4.webhtml.itr.s2.dstepsp}{\ensuremath{-}12.4}
\setR{v4.webhtml.itr.s2.dstepsp_hi}{\ensuremath{-}7.0}
\setR{v4.webhtml.itr.s2.dstepsp_lo}{\ensuremath{-}17.6}
\setR{v4.webhtml.itr.s2.dsucc}{+7.6}
\setR{v4.webhtml.itr.s2.dsucc_hi}{+11.4}
\setR{v4.webhtml.itr.s2.dsucc_lo}{+3.8}
\setR{v4.webhtml.itr.s2.dtok}{0.46}
\setR{v4.webhtml.itr.s2.dtokp}{\ensuremath{-}48.7}
\setR{v4.webhtml.itr.s2.dtokp_hi}{\ensuremath{-}41.8}
\setR{v4.webhtml.itr.s2.dtokp_lo}{\ensuremath{-}54.8}
\setR{v4.webhtml.itr.s2.dutokp}{\ensuremath{-}5.9}
\setR{v4.webhtml.itr.s2.dutokp_hi}{+11.3}
\setR{v4.webhtml.itr.s2.dutokp_lo}{\ensuremath{-}20.6}
\setR{v4.webhtml.itr.s2.dwtokp}{\ensuremath{-}44.3}
\setR{v4.webhtml.itr.s2.dwtokp_hi}{\ensuremath{-}37.1}
\setR{v4.webhtml.itr.s2.dwtokp_lo}{\ensuremath{-}50.6}
\setR{v4.webhtml.itr.s2.failed}{0}
\setR{v4.webhtml.itr.s2.gated}{4.71}
\setR{v4.webhtml.itr.s2.inval}{0.52}
\setR{v4.webhtml.itr.s2.invprop}{0.97}
\setR{v4.webhtml.itr.s2.menu}{0.00}
\setR{v4.webhtml.itr.s2.n}{500}
\setR{v4.webhtml.itr.s2.ni}{yes}
\setR{v4.webhtml.itr.s2.parsefail}{0.35}
\setR{v4.webhtml.itr.s2.pholm}{\ensuremath{<}0.001}
\setR{v4.webhtml.itr.s2.pmcn}{\ensuremath{<}0.001}
\setR{v4.webhtml.itr.s2.r1}{0.00}
\setR{v4.webhtml.itr.s2.r2}{0.49}
\setR{v4.webhtml.itr.s2.r3}{0.37}
\setR{v4.webhtml.itr.s2.r4}{0.11}
\setR{v4.webhtml.itr.s2.rcalls}{5.7}
\setR{v4.webhtml.itr.s2.read}{68}
\setR{v4.webhtml.itr.s2.readn}{0.02}
\setR{v4.webhtml.itr.s2.readobs}{3.20}
\setR{v4.webhtml.itr.s2.rerr}{0.00}
\setR{v4.webhtml.itr.s2.rfuzzy}{0.00}
\setR{v4.webhtml.itr.s2.rtok}{20.8}
\setR{v4.webhtml.itr.s2.score}{65.6}
\setR{v4.webhtml.itr.s2.sig}{$^{+}$}
\setR{v4.webhtml.itr.s2.steps}{6.0}
\setR{v4.webhtml.itr.s2.stok}{0.0}
\setR{v4.webhtml.itr.s2.succ}{41.0}
\setR{v4.webhtml.itr.s2.succ_hi}{45.2}
\setR{v4.webhtml.itr.s2.succ_lo}{36.8}
\setR{v4.webhtml.itr.s2.timeout}{10}
\setR{v4.webhtml.itr.s2.tok}{52.9}
\setR{v4.webhtml.itr.s2.utok}{38.6}
\setR{v4.webhtml.itr.s2.wall}{93.3}
\setR{v4.webhtml.itr.s2.wtok}{57.8}
\setR{v4.webhtml.itr_4b.s0.calls}{8.2}
\setR{v4.webhtml.itr_4b.s0.cards}{1.68}
\setR{v4.webhtml.itr_4b.s0.ci}{4.1}
\setR{v4.webhtml.itr_4b.s0.complete}{yes}
\setR{v4.webhtml.itr_4b.s0.ctok}{49.4}
\setR{v4.webhtml.itr_4b.s0.dcallsp}{\ensuremath{-}13.3}
\setR{v4.webhtml.itr_4b.s0.dcallsp_hi}{\ensuremath{-}7.7}
\setR{v4.webhtml.itr_4b.s0.dcallsp_lo}{\ensuremath{-}18.5}
\setR{v4.webhtml.itr_4b.s0.ddtokp}{\ensuremath{-}14.4}
\setR{v4.webhtml.itr_4b.s0.ddtokp_hi}{\ensuremath{-}8.2}
\setR{v4.webhtml.itr_4b.s0.ddtokp_lo}{\ensuremath{-}20.2}
\setR{v4.webhtml.itr_4b.s0.drops}{0.27}
\setR{v4.webhtml.itr_4b.s0.dstepsp}{\ensuremath{-}8.8}
\setR{v4.webhtml.itr_4b.s0.dstepsp_hi}{\ensuremath{-}2.8}
\setR{v4.webhtml.itr_4b.s0.dstepsp_lo}{\ensuremath{-}14.3}
\setR{v4.webhtml.itr_4b.s0.dsucc}{+3.0}
\setR{v4.webhtml.itr_4b.s0.dsucc_hi}{+7.0}
\setR{v4.webhtml.itr_4b.s0.dsucc_lo}{\ensuremath{-}0.8}
\setR{v4.webhtml.itr_4b.s0.dtok}{0.66}
\setR{v4.webhtml.itr_4b.s0.dtokp}{\ensuremath{-}37.5}
\setR{v4.webhtml.itr_4b.s0.dtokp_hi}{\ensuremath{-}29.2}
\setR{v4.webhtml.itr_4b.s0.dtokp_lo}{\ensuremath{-}44.9}
\setR{v4.webhtml.itr_4b.s0.dutokp}{\ensuremath{-}14.7}
\setR{v4.webhtml.itr_4b.s0.dutokp_hi}{+2.3}
\setR{v4.webhtml.itr_4b.s0.dutokp_lo}{\ensuremath{-}29.2}
\setR{v4.webhtml.itr_4b.s0.dwtokp}{\ensuremath{-}27.3}
\setR{v4.webhtml.itr_4b.s0.dwtokp_hi}{\ensuremath{-}18.3}
\setR{v4.webhtml.itr_4b.s0.dwtokp_lo}{\ensuremath{-}35.4}
\setR{v4.webhtml.itr_4b.s0.failed}{0}
\setR{v4.webhtml.itr_4b.s0.gated}{5.26}
\setR{v4.webhtml.itr_4b.s0.inval}{0.78}
\setR{v4.webhtml.itr_4b.s0.invprop}{1.18}
\setR{v4.webhtml.itr_4b.s0.menu}{0.00}
\setR{v4.webhtml.itr_4b.s0.n}{500}
\setR{v4.webhtml.itr_4b.s0.ni}{yes}
\setR{v4.webhtml.itr_4b.s0.parsefail}{0.48}
\setR{v4.webhtml.itr_4b.s0.pholm}{0.155}
\setR{v4.webhtml.itr_4b.s0.pmcn}{0.155}
\setR{v4.webhtml.itr_4b.s0.r1}{0.00}
\setR{v4.webhtml.itr_4b.s0.r2}{0.43}
\setR{v4.webhtml.itr_4b.s0.r3}{0.63}
\setR{v4.webhtml.itr_4b.s0.r4}{0.12}
\setR{v4.webhtml.itr_4b.s0.rcalls}{6.3}
\setR{v4.webhtml.itr_4b.s0.read}{68}
\setR{v4.webhtml.itr_4b.s0.readn}{0.06}
\setR{v4.webhtml.itr_4b.s0.readobs}{3.58}
\setR{v4.webhtml.itr_4b.s0.rerr}{0.00}
\setR{v4.webhtml.itr_4b.s0.rfuzzy}{0.00}
\setR{v4.webhtml.itr_4b.s0.rtok}{24.4}
\setR{v4.webhtml.itr_4b.s0.score}{59.9}
\setR{v4.webhtml.itr_4b.s0.sig}{}
\setR{v4.webhtml.itr_4b.s0.steps}{6.7}
\setR{v4.webhtml.itr_4b.s0.stok}{0.0}
\setR{v4.webhtml.itr_4b.s0.succ}{33.2}
\setR{v4.webhtml.itr_4b.s0.succ_hi}{37.4}
\setR{v4.webhtml.itr_4b.s0.succ_lo}{29.2}
\setR{v4.webhtml.itr_4b.s0.timeout}{15}
\setR{v4.webhtml.itr_4b.s0.tok}{67.7}
\setR{v4.webhtml.itr_4b.s0.utok}{18.3}
\setR{v4.webhtml.itr_4b.s0.wall}{77.0}
\setR{v4.webhtml.itr_4b.s0.wtok}{79.2}
\setR{v4.webhtml.itr_gemma3.s0.calls}{7.7}
\setR{v4.webhtml.itr_gemma3.s0.cards}{1.37}
\setR{v4.webhtml.itr_gemma3.s0.ci}{3.9}
\setR{v4.webhtml.itr_gemma3.s0.complete}{yes}
\setR{v4.webhtml.itr_gemma3.s0.ctok}{18.8}
\setR{v4.webhtml.itr_gemma3.s0.dcallsp}{\ensuremath{-}25.3}
\setR{v4.webhtml.itr_gemma3.s0.dcallsp_hi}{\ensuremath{-}21.2}
\setR{v4.webhtml.itr_gemma3.s0.dcallsp_lo}{\ensuremath{-}29.3}
\setR{v4.webhtml.itr_gemma3.s0.ddtokp}{\ensuremath{-}29.9}
\setR{v4.webhtml.itr_gemma3.s0.ddtokp_hi}{\ensuremath{-}25.2}
\setR{v4.webhtml.itr_gemma3.s0.ddtokp_lo}{\ensuremath{-}34.3}
\setR{v4.webhtml.itr_gemma3.s0.drops}{0.27}
\setR{v4.webhtml.itr_gemma3.s0.dstepsp}{\ensuremath{-}27.1}
\setR{v4.webhtml.itr_gemma3.s0.dstepsp_hi}{\ensuremath{-}22.6}
\setR{v4.webhtml.itr_gemma3.s0.dstepsp_lo}{\ensuremath{-}31.5}
\setR{v4.webhtml.itr_gemma3.s0.dsucc}{+5.2}
\setR{v4.webhtml.itr_gemma3.s0.dsucc_hi}{+9.0}
\setR{v4.webhtml.itr_gemma3.s0.dsucc_lo}{+1.2}
\setR{v4.webhtml.itr_gemma3.s0.dtok}{0.35}
\setR{v4.webhtml.itr_gemma3.s0.dtokp}{\ensuremath{-}53.3}
\setR{v4.webhtml.itr_gemma3.s0.dtokp_hi}{\ensuremath{-}48.0}
\setR{v4.webhtml.itr_gemma3.s0.dtokp_lo}{\ensuremath{-}58.1}
\setR{v4.webhtml.itr_gemma3.s0.dutokp}{\ensuremath{-}48.4}
\setR{v4.webhtml.itr_gemma3.s0.dutokp_hi}{\ensuremath{-}40.8}
\setR{v4.webhtml.itr_gemma3.s0.dutokp_lo}{\ensuremath{-}55.2}
\setR{v4.webhtml.itr_gemma3.s0.dwtokp}{\ensuremath{-}50.7}
\setR{v4.webhtml.itr_gemma3.s0.dwtokp_hi}{\ensuremath{-}45.3}
\setR{v4.webhtml.itr_gemma3.s0.dwtokp_lo}{\ensuremath{-}55.7}
\setR{v4.webhtml.itr_gemma3.s0.failed}{0}
\setR{v4.webhtml.itr_gemma3.s0.gated}{5.20}
\setR{v4.webhtml.itr_gemma3.s0.inval}{0.61}
\setR{v4.webhtml.itr_gemma3.s0.invprop}{0.89}
\setR{v4.webhtml.itr_gemma3.s0.menu}{0.00}
\setR{v4.webhtml.itr_gemma3.s0.n}{500}
\setR{v4.webhtml.itr_gemma3.s0.ni}{yes}
\setR{v4.webhtml.itr_gemma3.s0.parsefail}{0.19}
\setR{v4.webhtml.itr_gemma3.s0.pholm}{0.013}
\setR{v4.webhtml.itr_gemma3.s0.pmcn}{0.013}
\setR{v4.webhtml.itr_gemma3.s0.r1}{0.00}
\setR{v4.webhtml.itr_gemma3.s0.r2}{0.29}
\setR{v4.webhtml.itr_gemma3.s0.r3}{0.53}
\setR{v4.webhtml.itr_gemma3.s0.r4}{0.06}
\setR{v4.webhtml.itr_gemma3.s0.rcalls}{6.0}
\setR{v4.webhtml.itr_gemma3.s0.read}{74}
\setR{v4.webhtml.itr_gemma3.s0.readn}{0.04}
\setR{v4.webhtml.itr_gemma3.s0.readobs}{3.83}
\setR{v4.webhtml.itr_gemma3.s0.rerr}{0.00}
\setR{v4.webhtml.itr_gemma3.s0.rfuzzy}{0.00}
\setR{v4.webhtml.itr_gemma3.s0.rtok}{21.9}
\setR{v4.webhtml.itr_gemma3.s0.score}{60.0}
\setR{v4.webhtml.itr_gemma3.s0.sig}{$^{+}$}
\setR{v4.webhtml.itr_gemma3.s0.steps}{6.4}
\setR{v4.webhtml.itr_gemma3.s0.stok}{0.0}
\setR{v4.webhtml.itr_gemma3.s0.succ}{29.6}
\setR{v4.webhtml.itr_gemma3.s0.succ_hi}{33.6}
\setR{v4.webhtml.itr_gemma3.s0.succ_lo}{25.8}
\setR{v4.webhtml.itr_gemma3.s0.timeout}{12}
\setR{v4.webhtml.itr_gemma3.s0.tok}{62.1}
\setR{v4.webhtml.itr_gemma3.s0.utok}{43.3}
\setR{v4.webhtml.itr_gemma3.s0.wall}{30.7}
\setR{v4.webhtml.itr_gemma3.s0.wtok}{65.9}
\setR{v4.webhtml.itr_llama31.s0.calls}{10.4}
\setR{v4.webhtml.itr_llama31.s0.cards}{2.51}
\setR{v4.webhtml.itr_llama31.s0.ci}{3.7}
\setR{v4.webhtml.itr_llama31.s0.complete}{yes}
\setR{v4.webhtml.itr_llama31.s0.ctok}{35.7}
\setR{v4.webhtml.itr_llama31.s0.dcallsp}{\ensuremath{-}22.3}
\setR{v4.webhtml.itr_llama31.s0.dcallsp_hi}{\ensuremath{-}18.8}
\setR{v4.webhtml.itr_llama31.s0.dcallsp_lo}{\ensuremath{-}25.6}
\setR{v4.webhtml.itr_llama31.s0.ddtokp}{\ensuremath{-}26.8}
\setR{v4.webhtml.itr_llama31.s0.ddtokp_hi}{\ensuremath{-}23.0}
\setR{v4.webhtml.itr_llama31.s0.ddtokp_lo}{\ensuremath{-}30.6}
\setR{v4.webhtml.itr_llama31.s0.drops}{0.61}
\setR{v4.webhtml.itr_llama31.s0.dstepsp}{\ensuremath{-}24.4}
\setR{v4.webhtml.itr_llama31.s0.dstepsp_hi}{\ensuremath{-}20.8}
\setR{v4.webhtml.itr_llama31.s0.dstepsp_lo}{\ensuremath{-}27.9}
\setR{v4.webhtml.itr_llama31.s0.dsucc}{+14.0}
\setR{v4.webhtml.itr_llama31.s0.dsucc_hi}{+18.0}
\setR{v4.webhtml.itr_llama31.s0.dsucc_lo}{+10.2}
\setR{v4.webhtml.itr_llama31.s0.dtok}{0.59}
\setR{v4.webhtml.itr_llama31.s0.dtokp}{\ensuremath{-}53.8}
\setR{v4.webhtml.itr_llama31.s0.dtokp_hi}{\ensuremath{-}49.5}
\setR{v4.webhtml.itr_llama31.s0.dtokp_lo}{\ensuremath{-}57.9}
\setR{v4.webhtml.itr_llama31.s0.dutokp}{\ensuremath{-}45.4}
\setR{v4.webhtml.itr_llama31.s0.dutokp_hi}{\ensuremath{-}38.3}
\setR{v4.webhtml.itr_llama31.s0.dutokp_lo}{\ensuremath{-}52.0}
\setR{v4.webhtml.itr_llama31.s0.dwtokp}{\ensuremath{-}48.9}
\setR{v4.webhtml.itr_llama31.s0.dwtokp_hi}{\ensuremath{-}44.3}
\setR{v4.webhtml.itr_llama31.s0.dwtokp_lo}{\ensuremath{-}53.2}
\setR{v4.webhtml.itr_llama31.s0.failed}{0}
\setR{v4.webhtml.itr_llama31.s0.gated}{7.17}
\setR{v4.webhtml.itr_llama31.s0.inval}{1.43}
\setR{v4.webhtml.itr_llama31.s0.invprop}{2.24}
\setR{v4.webhtml.itr_llama31.s0.menu}{0.00}
\setR{v4.webhtml.itr_llama31.s0.n}{500}
\setR{v4.webhtml.itr_llama31.s0.ni}{yes}
\setR{v4.webhtml.itr_llama31.s0.parsefail}{0.00}
\setR{v4.webhtml.itr_llama31.s0.pholm}{\ensuremath{<}0.001}
\setR{v4.webhtml.itr_llama31.s0.pmcn}{\ensuremath{<}0.001}
\setR{v4.webhtml.itr_llama31.s0.r1}{0.00}
\setR{v4.webhtml.itr_llama31.s0.r2}{0.84}
\setR{v4.webhtml.itr_llama31.s0.r3}{1.33}
\setR{v4.webhtml.itr_llama31.s0.r4}{0.07}
\setR{v4.webhtml.itr_llama31.s0.rcalls}{9.4}
\setR{v4.webhtml.itr_llama31.s0.read}{65}
\setR{v4.webhtml.itr_llama31.s0.readn}{0.23}
\setR{v4.webhtml.itr_llama31.s0.readobs}{4.67}
\setR{v4.webhtml.itr_llama31.s0.rerr}{0.00}
\setR{v4.webhtml.itr_llama31.s0.rfuzzy}{0.00}
\setR{v4.webhtml.itr_llama31.s0.rtok}{38.7}
\setR{v4.webhtml.itr_llama31.s0.score}{49.7}
\setR{v4.webhtml.itr_llama31.s0.sig}{$^{+}$}
\setR{v4.webhtml.itr_llama31.s0.steps}{9.2}
\setR{v4.webhtml.itr_llama31.s0.stok}{0.0}
\setR{v4.webhtml.itr_llama31.s0.succ}{23.6}
\setR{v4.webhtml.itr_llama31.s0.succ_hi}{27.4}
\setR{v4.webhtml.itr_llama31.s0.succ_lo}{20.0}
\setR{v4.webhtml.itr_llama31.s0.timeout}{25}
\setR{v4.webhtml.itr_llama31.s0.tok}{87.3}
\setR{v4.webhtml.itr_llama31.s0.utok}{51.6}
\setR{v4.webhtml.itr_llama31.s0.wall}{158.9}
\setR{v4.webhtml.itr_llama31.s0.wtok}{97.0}
\setR{v4.webhtml.itr_phi4mini.s0.calls}{12.2}
\setR{v4.webhtml.itr_phi4mini.s0.cards}{2.04}
\setR{v4.webhtml.itr_phi4mini.s0.ci}{2.9}
\setR{v4.webhtml.itr_phi4mini.s0.complete}{yes}
\setR{v4.webhtml.itr_phi4mini.s0.ctok}{8.6}
\setR{v4.webhtml.itr_phi4mini.s0.dcallsp}{\ensuremath{-}14.6}
\setR{v4.webhtml.itr_phi4mini.s0.dcallsp_hi}{\ensuremath{-}10.5}
\setR{v4.webhtml.itr_phi4mini.s0.dcallsp_lo}{\ensuremath{-}18.6}
\setR{v4.webhtml.itr_phi4mini.s0.ddtokp}{\ensuremath{-}12.8}
\setR{v4.webhtml.itr_phi4mini.s0.ddtokp_hi}{\ensuremath{-}7.2}
\setR{v4.webhtml.itr_phi4mini.s0.ddtokp_lo}{\ensuremath{-}18.3}
\setR{v4.webhtml.itr_phi4mini.s0.drops}{0.97}
\setR{v4.webhtml.itr_phi4mini.s0.dstepsp}{\ensuremath{-}15.4}
\setR{v4.webhtml.itr_phi4mini.s0.dstepsp_hi}{\ensuremath{-}11.3}
\setR{v4.webhtml.itr_phi4mini.s0.dstepsp_lo}{\ensuremath{-}19.5}
\setR{v4.webhtml.itr_phi4mini.s0.dsucc}{+10.4}
\setR{v4.webhtml.itr_phi4mini.s0.dsucc_hi}{+13.4}
\setR{v4.webhtml.itr_phi4mini.s0.dsucc_lo}{+7.4}
\setR{v4.webhtml.itr_phi4mini.s0.dtok}{0.72}
\setR{v4.webhtml.itr_phi4mini.s0.dtokp}{\ensuremath{-}11.1}
\setR{v4.webhtml.itr_phi4mini.s0.dtokp_hi}{+0.8}
\setR{v4.webhtml.itr_phi4mini.s0.dtokp_lo}{\ensuremath{-}21.3}
\setR{v4.webhtml.itr_phi4mini.s0.dutokp}{\ensuremath{-}5.0}
\setR{v4.webhtml.itr_phi4mini.s0.dutokp_hi}{+9.0}
\setR{v4.webhtml.itr_phi4mini.s0.dutokp_lo}{\ensuremath{-}16.8}
\setR{v4.webhtml.itr_phi4mini.s0.dwtokp}{+3.0}
\setR{v4.webhtml.itr_phi4mini.s0.dwtokp_hi}{+15.9}
\setR{v4.webhtml.itr_phi4mini.s0.dwtokp_lo}{\ensuremath{-}8.1}
\setR{v4.webhtml.itr_phi4mini.s0.failed}{0}
\setR{v4.webhtml.itr_phi4mini.s0.gated}{6.30}
\setR{v4.webhtml.itr_phi4mini.s0.inval}{4.10}
\setR{v4.webhtml.itr_phi4mini.s0.invprop}{4.36}
\setR{v4.webhtml.itr_phi4mini.s0.menu}{0.00}
\setR{v4.webhtml.itr_phi4mini.s0.n}{500}
\setR{v4.webhtml.itr_phi4mini.s0.ni}{yes}
\setR{v4.webhtml.itr_phi4mini.s0.parsefail}{0.09}
\setR{v4.webhtml.itr_phi4mini.s0.pholm}{\ensuremath{<}0.001}
\setR{v4.webhtml.itr_phi4mini.s0.pmcn}{\ensuremath{<}0.001}
\setR{v4.webhtml.itr_phi4mini.s0.r1}{0.01}
\setR{v4.webhtml.itr_phi4mini.s0.r2}{0.87}
\setR{v4.webhtml.itr_phi4mini.s0.r3}{1.99}
\setR{v4.webhtml.itr_phi4mini.s0.r4}{1.49}
\setR{v4.webhtml.itr_phi4mini.s0.rcalls}{9.3}
\setR{v4.webhtml.itr_phi4mini.s0.read}{68}
\setR{v4.webhtml.itr_phi4mini.s0.readn}{0.40}
\setR{v4.webhtml.itr_phi4mini.s0.readobs}{4.26}
\setR{v4.webhtml.itr_phi4mini.s0.rerr}{0.00}
\setR{v4.webhtml.itr_phi4mini.s0.rfuzzy}{0.00}
\setR{v4.webhtml.itr_phi4mini.s0.rtok}{33.4}
\setR{v4.webhtml.itr_phi4mini.s0.score}{31.9}
\setR{v4.webhtml.itr_phi4mini.s0.sig}{$^{+}$}
\setR{v4.webhtml.itr_phi4mini.s0.steps}{10.7}
\setR{v4.webhtml.itr_phi4mini.s0.stok}{0.0}
\setR{v4.webhtml.itr_phi4mini.s0.succ}{13.0}
\setR{v4.webhtml.itr_phi4mini.s0.succ_hi}{16.0}
\setR{v4.webhtml.itr_phi4mini.s0.succ_lo}{10.2}
\setR{v4.webhtml.itr_phi4mini.s0.timeout}{51}
\setR{v4.webhtml.itr_phi4mini.s0.tok}{102.5}
\setR{v4.webhtml.itr_phi4mini.s0.utok}{93.9}
\setR{v4.webhtml.itr_phi4mini.s0.wall}{240.5}
\setR{v4.webhtml.itr_phi4mini.s0.wtok}{119.6}
\setR{v4.webhtml.itrnor.s0.calls}{8.5}
\setR{v4.webhtml.itrnor.s0.cards}{1.30}
\setR{v4.webhtml.itrnor.s0.ci}{4.3}
\setR{v4.webhtml.itrnor.s0.complete}{yes}
\setR{v4.webhtml.itrnor.s0.ctok}{6.1}
\setR{v4.webhtml.itrnor.s0.dcallsp}{\ensuremath{-}1.9}
\setR{v4.webhtml.itrnor.s0.dcallsp_hi}{+3.3}
\setR{v4.webhtml.itrnor.s0.dcallsp_lo}{\ensuremath{-}6.9}
\setR{v4.webhtml.itrnor.s0.ddtokp}{\ensuremath{-}2.5}
\setR{v4.webhtml.itrnor.s0.ddtokp_hi}{+3.9}
\setR{v4.webhtml.itrnor.s0.ddtokp_lo}{\ensuremath{-}8.6}
\setR{v4.webhtml.itrnor.s0.drops}{0.14}
\setR{v4.webhtml.itrnor.s0.dstepsp}{+0.2}
\setR{v4.webhtml.itrnor.s0.dstepsp_hi}{+5.6}
\setR{v4.webhtml.itrnor.s0.dstepsp_lo}{\ensuremath{-}5.0}
\setR{v4.webhtml.itrnor.s0.dsucc}{+3.8}
\setR{v4.webhtml.itrnor.s0.dsucc_hi}{+7.0}
\setR{v4.webhtml.itrnor.s0.dsucc_lo}{+0.7}
\setR{v4.webhtml.itrnor.s0.dtok}{0.54}
\setR{v4.webhtml.itrnor.s0.dtokp}{\ensuremath{-}45.1}
\setR{v4.webhtml.itrnor.s0.dtokp_hi}{\ensuremath{-}39.3}
\setR{v4.webhtml.itrnor.s0.dtokp_lo}{\ensuremath{-}50.5}
\setR{v4.webhtml.itrnor.s0.dutokp}{\ensuremath{-}26.5}
\setR{v4.webhtml.itrnor.s0.dutokp_hi}{\ensuremath{-}18.2}
\setR{v4.webhtml.itrnor.s0.dutokp_lo}{\ensuremath{-}34.2}
\setR{v4.webhtml.itrnor.s0.dwtokp}{\ensuremath{-}41.7}
\setR{v4.webhtml.itrnor.s0.dwtokp_hi}{\ensuremath{-}35.7}
\setR{v4.webhtml.itrnor.s0.dwtokp_lo}{\ensuremath{-}47.1}
\setR{v4.webhtml.itrnor.s0.failed}{0}
\setR{v4.webhtml.itrnor.s0.gated}{4.05}
\setR{v4.webhtml.itrnor.s0.inval}{2.31}
\setR{v4.webhtml.itrnor.s0.invprop}{0.00}
\setR{v4.webhtml.itrnor.s0.menu}{0.00}
\setR{v4.webhtml.itrnor.s0.n}{500}
\setR{v4.webhtml.itrnor.s0.ni}{yes}
\setR{v4.webhtml.itrnor.s0.parsefail}{0.57}
\setR{v4.webhtml.itrnor.s0.pholm}{0.236}
\setR{v4.webhtml.itrnor.s0.pmcn}{0.029}
\setR{v4.webhtml.itrnor.s0.r1}{0.00}
\setR{v4.webhtml.itrnor.s0.r2}{0.00}
\setR{v4.webhtml.itrnor.s0.r3}{0.00}
\setR{v4.webhtml.itrnor.s0.r4}{0.00}
\setR{v4.webhtml.itrnor.s0.rcalls}{4.0}
\setR{v4.webhtml.itrnor.s0.read}{68}
\setR{v4.webhtml.itrnor.s0.readn}{0.01}
\setR{v4.webhtml.itrnor.s0.readobs}{2.75}
\setR{v4.webhtml.itrnor.s0.rerr}{0.00}
\setR{v4.webhtml.itrnor.s0.rfuzzy}{0.00}
\setR{v4.webhtml.itrnor.s0.rtok}{15.6}
\setR{v4.webhtml.itrnor.s0.score}{59.1}
\setR{v4.webhtml.itrnor.s0.sig}{}
\setR{v4.webhtml.itrnor.s0.steps}{6.9}
\setR{v4.webhtml.itrnor.s0.stok}{0.0}
\setR{v4.webhtml.itrnor.s0.succ}{37.8}
\setR{v4.webhtml.itrnor.s0.succ_hi}{42.2}
\setR{v4.webhtml.itrnor.s0.succ_lo}{33.6}
\setR{v4.webhtml.itrnor.s0.timeout}{19}
\setR{v4.webhtml.itrnor.s0.tok}{56.1}
\setR{v4.webhtml.itrnor.s0.utok}{50.0}
\setR{v4.webhtml.itrnor.s0.wall}{167.4}
\setR{v4.webhtml.itrnor.s0.wtok}{59.9}
\setR{v4.webhtml.itrnor_vs_itr.s0.dcallsp}{+12.6}
\setR{v4.webhtml.itrnor_vs_itr.s0.dcallsp_hi}{+18.7}
\setR{v4.webhtml.itrnor_vs_itr.s0.dcallsp_lo}{+7.0}
\setR{v4.webhtml.itrnor_vs_itr.s0.dsucc}{\ensuremath{-}2.6}
\setR{v4.webhtml.itrnor_vs_itr.s0.dsucc_hi}{+0.4}
\setR{v4.webhtml.itrnor_vs_itr.s0.dsucc_lo}{\ensuremath{-}5.6}
\setR{v4.webhtml.itrnor_vs_itr.s0.dtokp}{+0.6}
\setR{v4.webhtml.itrnor_vs_itr.s0.dtokp_hi}{+13.2}
\setR{v4.webhtml.itrnor_vs_itr.s0.dtokp_lo}{\ensuremath{-}10.4}
\setR{v4.webhtml.itrnor_vs_itr.s0.n}{500}
\setR{v4.webhtml.itrnor_vs_itr.s0.nsucc}{189}
\setR{v4.webhtml.itrnor_vs_itr.s0.nsucc_itr}{202}
\setR{v4.webhtml.itrnor_vs_itr.s0.read}{68}
\setR{v4.webhtml.length.s0.calls}{7.7}
\setR{v4.webhtml.length.s0.cards}{1.31}
\setR{v4.webhtml.length.s0.ci}{4.2}
\setR{v4.webhtml.length.s0.complete}{yes}
\setR{v4.webhtml.length.s0.ctok}{3.8}
\setR{v4.webhtml.length.s0.dcallsp}{\ensuremath{-}10.4}
\setR{v4.webhtml.length.s0.dcallsp_hi}{\ensuremath{-}6.1}
\setR{v4.webhtml.length.s0.dcallsp_lo}{\ensuremath{-}14.3}
\setR{v4.webhtml.length.s0.ddtokp}{\ensuremath{-}11.0}
\setR{v4.webhtml.length.s0.ddtokp_hi}{\ensuremath{-}5.4}
\setR{v4.webhtml.length.s0.ddtokp_lo}{\ensuremath{-}16.1}
\setR{v4.webhtml.length.s0.drops}{0.71}
\setR{v4.webhtml.length.s0.dstepsp}{\ensuremath{-}9.6}
\setR{v4.webhtml.length.s0.dstepsp_hi}{\ensuremath{-}5.2}
\setR{v4.webhtml.length.s0.dstepsp_lo}{\ensuremath{-}13.8}
\setR{v4.webhtml.length.s0.dsucc}{+0.2}
\setR{v4.webhtml.length.s0.dsucc_hi}{+2.9}
\setR{v4.webhtml.length.s0.dsucc_lo}{\ensuremath{-}2.5}
\setR{v4.webhtml.length.s0.dtok}{0.49}
\setR{v4.webhtml.length.s0.dtokp}{\ensuremath{-}12.1}
\setR{v4.webhtml.length.s0.dtokp_hi}{\ensuremath{-}4.1}
\setR{v4.webhtml.length.s0.dtokp_lo}{\ensuremath{-}19.4}
\setR{v4.webhtml.length.s0.dutokp}{+26.1}
\setR{v4.webhtml.length.s0.dutokp_hi}{+38.8}
\setR{v4.webhtml.length.s0.dutokp_lo}{+14.9}
\setR{v4.webhtml.length.s0.dwtokp}{\ensuremath{-}7.7}
\setR{v4.webhtml.length.s0.dwtokp_hi}{+0.6}
\setR{v4.webhtml.length.s0.dwtokp_lo}{\ensuremath{-}15.2}
\setR{v4.webhtml.length.s0.failed}{0}
\setR{v4.webhtml.length.s0.gated}{4.90}
\setR{v4.webhtml.length.s0.inval}{0.71}
\setR{v4.webhtml.length.s0.invprop}{1.15}
\setR{v4.webhtml.length.s0.menu}{0.00}
\setR{v4.webhtml.length.s0.n}{500}
\setR{v4.webhtml.length.s0.ni}{no}
\setR{v4.webhtml.length.s0.parsefail}{0.51}
\setR{v4.webhtml.length.s0.pholm}{1.000}
\setR{v4.webhtml.length.s0.pmcn}{0.791}
\setR{v4.webhtml.length.s0.r1}{0.00}
\setR{v4.webhtml.length.s0.r2}{0.45}
\setR{v4.webhtml.length.s0.r3}{0.49}
\setR{v4.webhtml.length.s0.r4}{0.21}
\setR{v4.webhtml.length.s0.rcalls}{5.8}
\setR{v4.webhtml.length.s0.read}{73}
\setR{v4.webhtml.length.s0.readn}{0.02}
\setR{v4.webhtml.length.s0.readobs}{3.60}
\setR{v4.webhtml.length.s0.rerr}{0.00}
\setR{v4.webhtml.length.s0.rfuzzy}{0.00}
\setR{v4.webhtml.length.s0.rtok}{21.5}
\setR{v4.webhtml.length.s0.score}{59.8}
\setR{v4.webhtml.length.s0.sig}{}
\setR{v4.webhtml.length.s0.steps}{6.2}
\setR{v4.webhtml.length.s0.stok}{0.0}
\setR{v4.webhtml.length.s0.succ}{34.2}
\setR{v4.webhtml.length.s0.succ_hi}{38.4}
\setR{v4.webhtml.length.s0.succ_lo}{30.0}
\setR{v4.webhtml.length.s0.timeout}{15}
\setR{v4.webhtml.length.s0.tok}{89.8}
\setR{v4.webhtml.length.s0.utok}{85.9}
\setR{v4.webhtml.length.s0.wall}{137.8}
\setR{v4.webhtml.length.s0.wtok}{94.8}
\setR{v4.webhtml.length_vs_itr.s0.dcallsp}{+3.0}
\setR{v4.webhtml.length_vs_itr.s0.dcallsp_hi}{+8.8}
\setR{v4.webhtml.length_vs_itr.s0.dcallsp_lo}{\ensuremath{-}2.5}
\setR{v4.webhtml.length_vs_itr.s0.dsucc}{\ensuremath{-}6.2}
\setR{v4.webhtml.length_vs_itr.s0.dsucc_hi}{\ensuremath{-}2.6}
\setR{v4.webhtml.length_vs_itr.s0.dsucc_lo}{\ensuremath{-}10.0}
\setR{v4.webhtml.length_vs_itr.s0.dtokp}{+61.0}
\setR{v4.webhtml.length_vs_itr.s0.dtokp_hi}{+83.5}
\setR{v4.webhtml.length_vs_itr.s0.dtokp_lo}{+42.0}
\setR{v4.webhtml.length_vs_itr.s0.n}{500}
\setR{v4.webhtml.length_vs_itr.s0.nsucc}{171}
\setR{v4.webhtml.length_vs_itr.s0.nsucc_itr}{202}
\setR{v4.webhtml.length_vs_itr.s0.read}{73}
\setR{v4.webhtml.llmread.s0.calls}{8.4}
\setR{v4.webhtml.llmread.s0.cards}{5.64}
\setR{v4.webhtml.llmread.s0.ci}{4.2}
\setR{v4.webhtml.llmread.s0.complete}{yes}
\setR{v4.webhtml.llmread.s0.ctok}{5.5}
\setR{v4.webhtml.llmread.s0.dcallsp}{\ensuremath{-}2.4}
\setR{v4.webhtml.llmread.s0.dcallsp_hi}{+3.5}
\setR{v4.webhtml.llmread.s0.dcallsp_lo}{\ensuremath{-}8.0}
\setR{v4.webhtml.llmread.s0.ddtokp}{\ensuremath{-}4.2}
\setR{v4.webhtml.llmread.s0.ddtokp_hi}{+3.0}
\setR{v4.webhtml.llmread.s0.ddtokp_lo}{\ensuremath{-}10.9}
\setR{v4.webhtml.llmread.s0.drops}{0.00}
\setR{v4.webhtml.llmread.s0.dstepsp}{+4.0}
\setR{v4.webhtml.llmread.s0.dstepsp_hi}{+10.8}
\setR{v4.webhtml.llmread.s0.dstepsp_lo}{\ensuremath{-}2.5}
\setR{v4.webhtml.llmread.s0.dsucc}{\ensuremath{-}0.4}
\setR{v4.webhtml.llmread.s0.dsucc_hi}{+3.5}
\setR{v4.webhtml.llmread.s0.dsucc_lo}{\ensuremath{-}4.4}
\setR{v4.webhtml.llmread.s0.dtok}{0.53}
\setR{v4.webhtml.llmread.s0.dtokp}{\ensuremath{-}84.6}
\setR{v4.webhtml.llmread.s0.dtokp_hi}{\ensuremath{-}82.8}
\setR{v4.webhtml.llmread.s0.dtokp_lo}{\ensuremath{-}86.2}
\setR{v4.webhtml.llmread.s0.dutokp}{\ensuremath{-}85.0}
\setR{v4.webhtml.llmread.s0.dutokp_hi}{\ensuremath{-}83.0}
\setR{v4.webhtml.llmread.s0.dutokp_lo}{\ensuremath{-}86.8}
\setR{v4.webhtml.llmread.s0.dwtokp}{\ensuremath{-}78.4}
\setR{v4.webhtml.llmread.s0.dwtokp_hi}{\ensuremath{-}76.1}
\setR{v4.webhtml.llmread.s0.dwtokp_lo}{\ensuremath{-}80.5}
\setR{v4.webhtml.llmread.s0.failed}{0}
\setR{v4.webhtml.llmread.s0.gated}{5.64}
\setR{v4.webhtml.llmread.s0.inval}{0.91}
\setR{v4.webhtml.llmread.s0.invprop}{1.62}
\setR{v4.webhtml.llmread.s0.menu}{0.00}
\setR{v4.webhtml.llmread.s0.n}{500}
\setR{v4.webhtml.llmread.s0.ni}{no}
\setR{v4.webhtml.llmread.s0.parsefail}{0.25}
\setR{v4.webhtml.llmread.s0.pholm}{1.000}
\setR{v4.webhtml.llmread.s0.pmcn}{1.000}
\setR{v4.webhtml.llmread.s0.r1}{0.00}
\setR{v4.webhtml.llmread.s0.r2}{0.73}
\setR{v4.webhtml.llmread.s0.r3}{0.68}
\setR{v4.webhtml.llmread.s0.r4}{0.21}
\setR{v4.webhtml.llmread.s0.rcalls}{7.3}
\setR{v4.webhtml.llmread.s0.read}{0}
\setR{v4.webhtml.llmread.s0.readn}{0.03}
\setR{v4.webhtml.llmread.s0.readobs}{0.00}
\setR{v4.webhtml.llmread.s0.rerr}{0.00}
\setR{v4.webhtml.llmread.s0.rfuzzy}{0.00}
\setR{v4.webhtml.llmread.s0.rtok}{27.9}
\setR{v4.webhtml.llmread.s0.score}{54.2}
\setR{v4.webhtml.llmread.s0.sig}{}
\setR{v4.webhtml.llmread.s0.steps}{7.1}
\setR{v4.webhtml.llmread.s0.stok}{0.0}
\setR{v4.webhtml.llmread.s0.succ}{33.6}
\setR{v4.webhtml.llmread.s0.succ_hi}{37.8}
\setR{v4.webhtml.llmread.s0.succ_lo}{29.4}
\setR{v4.webhtml.llmread.s0.timeout}{24}
\setR{v4.webhtml.llmread.s0.tok}{15.7}
\setR{v4.webhtml.llmread.s0.utok}{10.2}
\setR{v4.webhtml.llmread.s0.wall}{135.4}
\setR{v4.webhtml.llmread.s0.wtok}{22.1}
\setR{v4.webhtml.llmread_vs_itr.s0.dcallsp}{+12.1}
\setR{v4.webhtml.llmread_vs_itr.s0.dcallsp_hi}{+18.5}
\setR{v4.webhtml.llmread_vs_itr.s0.dcallsp_lo}{+5.8}
\setR{v4.webhtml.llmread_vs_itr.s0.dsucc}{\ensuremath{-}6.8}
\setR{v4.webhtml.llmread_vs_itr.s0.dsucc_hi}{\ensuremath{-}2.8}
\setR{v4.webhtml.llmread_vs_itr.s0.dsucc_lo}{\ensuremath{-}10.8}
\setR{v4.webhtml.llmread_vs_itr.s0.dtokp}{\ensuremath{-}71.7}
\setR{v4.webhtml.llmread_vs_itr.s0.dtokp_hi}{\ensuremath{-}67.5}
\setR{v4.webhtml.llmread_vs_itr.s0.dtokp_lo}{\ensuremath{-}75.3}
\setR{v4.webhtml.llmread_vs_itr.s0.n}{500}
\setR{v4.webhtml.llmread_vs_itr.s0.nsucc}{168}
\setR{v4.webhtml.llmread_vs_itr.s0.nsucc_itr}{202}
\setR{v4.webhtml.llmread_vs_itr.s0.read}{0}
\setR{v4.webhtml.mask.lat.cachehit}{39}
\setR{v4.webhtml.mask.lat.decode}{1026}
\setR{v4.webhtml.mask.lat.env}{14}
\setR{v4.webhtml.mask.lat.latcalls}{9.1}
\setR{v4.webhtml.mask.lat.latn}{20}
\setR{v4.webhtml.mask.lat.latp50}{5.7}
\setR{v4.webhtml.mask.lat.latp95}{25.8}
\setR{v4.webhtml.mask.lat.latsteps}{154}
\setR{v4.webhtml.mask.lat.latsucc}{55}
\setR{v4.webhtml.mask.lat.latx}{1.04}
\setR{v4.webhtml.mask.lat.mem}{32.4}
\setR{v4.webhtml.mask.lat.other}{44}
\setR{v4.webhtml.mask.lat.prefill}{235}
\setR{v4.webhtml.mask.lat.reader}{0}
\setR{v4.webhtml.mask.lat.stepp50}{1.24}
\setR{v4.webhtml.mask.lat.stepp95}{2.34}
\setR{v4.webhtml.mask.mean.calls}{9.2}
\setR{v4.webhtml.mask.mean.cards}{0.00}
\setR{v4.webhtml.mask.mean.ci}{3.7}
\setR{v4.webhtml.mask.mean.complete}{yes}
\setR{v4.webhtml.mask.mean.ctok}{5.4}
\setR{v4.webhtml.mask.mean.dcallsp}{+6.1}
\setR{v4.webhtml.mask.mean.dcallsp_hi}{+10.8}
\setR{v4.webhtml.mask.mean.dcallsp_lo}{+1.8}
\setR{v4.webhtml.mask.mean.ddtokp}{+4.9}
\setR{v4.webhtml.mask.mean.ddtokp_hi}{+10.9}
\setR{v4.webhtml.mask.mean.ddtokp_lo}{\ensuremath{-}0.7}
\setR{v4.webhtml.mask.mean.drops}{0.02}
\setR{v4.webhtml.mask.mean.dstepsp}{+8.7}
\setR{v4.webhtml.mask.mean.dstepsp_hi}{+13.2}
\setR{v4.webhtml.mask.mean.dstepsp_lo}{+4.4}
\setR{v4.webhtml.mask.mean.dsucc}{\ensuremath{-}2.5}
\setR{v4.webhtml.mask.mean.dsucc_hi}{\ensuremath{-}0.1}
\setR{v4.webhtml.mask.mean.dsucc_lo}{\ensuremath{-}4.8}
\setR{v4.webhtml.mask.mean.dtok}{0.58}
\setR{v4.webhtml.mask.mean.dtokp}{\ensuremath{-}71.2}
\setR{v4.webhtml.mask.mean.dtokp_hi}{\ensuremath{-}68.8}
\setR{v4.webhtml.mask.mean.dtokp_lo}{\ensuremath{-}73.3}
\setR{v4.webhtml.mask.mean.dutokp}{\ensuremath{-}64.7}
\setR{v4.webhtml.mask.mean.dutokp_hi}{\ensuremath{-}61.4}
\setR{v4.webhtml.mask.mean.dutokp_lo}{\ensuremath{-}67.6}
\setR{v4.webhtml.mask.mean.dwtokp}{\ensuremath{-}70.8}
\setR{v4.webhtml.mask.mean.dwtokp_hi}{\ensuremath{-}68.3}
\setR{v4.webhtml.mask.mean.dwtokp_lo}{\ensuremath{-}73.0}
\setR{v4.webhtml.mask.mean.failed}{0}
\setR{v4.webhtml.mask.mean.gated}{0.00}
\setR{v4.webhtml.mask.mean.inval}{3.00}
\setR{v4.webhtml.mask.mean.invprop}{0.00}
\setR{v4.webhtml.mask.mean.menu}{0.00}
\setR{v4.webhtml.mask.mean.n}{500}
\setR{v4.webhtml.mask.mean.ni}{no}
\setR{v4.webhtml.mask.mean.parsefail}{0.52}
\setR{v4.webhtml.mask.mean.pholm}{0.852}
\setR{v4.webhtml.mask.mean.pmcn}{0.169}
\setR{v4.webhtml.mask.mean.r1}{0.00}
\setR{v4.webhtml.mask.mean.r2}{0.00}
\setR{v4.webhtml.mask.mean.r3}{0.00}
\setR{v4.webhtml.mask.mean.r4}{0.00}
\setR{v4.webhtml.mask.mean.rcalls}{0.0}
\setR{v4.webhtml.mask.mean.readn}{0.18}
\setR{v4.webhtml.mask.mean.readobs}{0.00}
\setR{v4.webhtml.mask.mean.rerr}{0.00}
\setR{v4.webhtml.mask.mean.rfuzzy}{0.00}
\setR{v4.webhtml.mask.mean.rtok}{0.0}
\setR{v4.webhtml.mask.mean.score}{51.9}
\setR{v4.webhtml.mask.mean.sig}{}
\setR{v4.webhtml.mask.mean.steps}{7.5}
\setR{v4.webhtml.mask.mean.stok}{0.0}
\setR{v4.webhtml.mask.mean.succ}{31.5}
\setR{v4.webhtml.mask.mean.succ_hi}{35.3}
\setR{v4.webhtml.mask.mean.succ_lo}{27.9}
\setR{v4.webhtml.mask.mean.timeout}{29}
\setR{v4.webhtml.mask.mean.tok}{29.4}
\setR{v4.webhtml.mask.mean.utok}{24.0}
\setR{v4.webhtml.mask.mean.wall}{138.0}
\setR{v4.webhtml.mask.mean.wtok}{30.0}
\setR{v4.webhtml.mask.s0.calls}{9.2}
\setR{v4.webhtml.mask.s0.cards}{0.00}
\setR{v4.webhtml.mask.s0.ci}{4.0}
\setR{v4.webhtml.mask.s0.complete}{yes}
\setR{v4.webhtml.mask.s0.ctok}{6.3}
\setR{v4.webhtml.mask.s0.dcallsp}{+7.7}
\setR{v4.webhtml.mask.s0.dcallsp_hi}{+14.4}
\setR{v4.webhtml.mask.s0.dcallsp_lo}{+1.3}
\setR{v4.webhtml.mask.s0.ddtokp}{+6.6}
\setR{v4.webhtml.mask.s0.ddtokp_hi}{+15.1}
\setR{v4.webhtml.mask.s0.ddtokp_lo}{\ensuremath{-}1.2}
\setR{v4.webhtml.mask.s0.drops}{0.01}
\setR{v4.webhtml.mask.s0.dstepsp}{+10.9}
\setR{v4.webhtml.mask.s0.dstepsp_hi}{+17.6}
\setR{v4.webhtml.mask.s0.dstepsp_lo}{+4.6}
\setR{v4.webhtml.mask.s0.dsucc}{\ensuremath{-}2.6}
\setR{v4.webhtml.mask.s0.dsucc_hi}{+1.2}
\setR{v4.webhtml.mask.s0.dsucc_lo}{\ensuremath{-}6.4}
\setR{v4.webhtml.mask.s0.dtok}{0.59}
\setR{v4.webhtml.mask.s0.dtokp}{\ensuremath{-}71.2}
\setR{v4.webhtml.mask.s0.dtokp_hi}{\ensuremath{-}68.1}
\setR{v4.webhtml.mask.s0.dtokp_lo}{\ensuremath{-}73.9}
\setR{v4.webhtml.mask.s0.dutokp}{\ensuremath{-}43.0}
\setR{v4.webhtml.mask.s0.dutokp_hi}{\ensuremath{-}34.6}
\setR{v4.webhtml.mask.s0.dutokp_lo}{\ensuremath{-}49.9}
\setR{v4.webhtml.mask.s0.dwtokp}{\ensuremath{-}70.8}
\setR{v4.webhtml.mask.s0.dwtokp_hi}{\ensuremath{-}67.7}
\setR{v4.webhtml.mask.s0.dwtokp_lo}{\ensuremath{-}73.6}
\setR{v4.webhtml.mask.s0.failed}{0}
\setR{v4.webhtml.mask.s0.gated}{0.00}
\setR{v4.webhtml.mask.s0.inval}{3.00}
\setR{v4.webhtml.mask.s0.invprop}{0.00}
\setR{v4.webhtml.mask.s0.menu}{0.00}
\setR{v4.webhtml.mask.s0.n}{500}
\setR{v4.webhtml.mask.s0.ni}{no}
\setR{v4.webhtml.mask.s0.parsefail}{0.51}
\setR{v4.webhtml.mask.s0.pholm}{0.208}
\setR{v4.webhtml.mask.s0.pmcn}{0.208}
\setR{v4.webhtml.mask.s0.r1}{0.00}
\setR{v4.webhtml.mask.s0.r2}{0.00}
\setR{v4.webhtml.mask.s0.r3}{0.00}
\setR{v4.webhtml.mask.s0.r4}{0.00}
\setR{v4.webhtml.mask.s0.rcalls}{0.0}
\setR{v4.webhtml.mask.s0.readn}{0.17}
\setR{v4.webhtml.mask.s0.readobs}{0.00}
\setR{v4.webhtml.mask.s0.rerr}{0.00}
\setR{v4.webhtml.mask.s0.rfuzzy}{0.00}
\setR{v4.webhtml.mask.s0.rtok}{0.0}
\setR{v4.webhtml.mask.s0.score}{50.6}
\setR{v4.webhtml.mask.s0.sig}{}
\setR{v4.webhtml.mask.s0.steps}{7.6}
\setR{v4.webhtml.mask.s0.stok}{0.0}
\setR{v4.webhtml.mask.s0.succ}{30.8}
\setR{v4.webhtml.mask.s0.succ_hi}{35.0}
\setR{v4.webhtml.mask.s0.succ_lo}{27.0}
\setR{v4.webhtml.mask.s0.timeout}{31}
\setR{v4.webhtml.mask.s0.tok}{29.7}
\setR{v4.webhtml.mask.s0.utok}{23.4}
\setR{v4.webhtml.mask.s0.wall}{135.4}
\setR{v4.webhtml.mask.s0.wtok}{30.3}
\setR{v4.webhtml.mask.s1.calls}{8.9}
\setR{v4.webhtml.mask.s1.cards}{0.00}
\setR{v4.webhtml.mask.s1.ci}{4.1}
\setR{v4.webhtml.mask.s1.complete}{yes}
\setR{v4.webhtml.mask.s1.ctok}{4.7}
\setR{v4.webhtml.mask.s1.dcallsp}{+4.1}
\setR{v4.webhtml.mask.s1.dcallsp_hi}{+10.5}
\setR{v4.webhtml.mask.s1.dcallsp_lo}{\ensuremath{-}1.8}
\setR{v4.webhtml.mask.s1.ddtokp}{+3.6}
\setR{v4.webhtml.mask.s1.ddtokp_hi}{+12.0}
\setR{v4.webhtml.mask.s1.ddtokp_lo}{\ensuremath{-}4.1}
\setR{v4.webhtml.mask.s1.drops}{0.00}
\setR{v4.webhtml.mask.s1.dstepsp}{+7.1}
\setR{v4.webhtml.mask.s1.dstepsp_hi}{+13.4}
\setR{v4.webhtml.mask.s1.dstepsp_lo}{+1.2}
\setR{v4.webhtml.mask.s1.dsucc}{\ensuremath{-}2.0}
\setR{v4.webhtml.mask.s1.dsucc_hi}{+1.4}
\setR{v4.webhtml.mask.s1.dsucc_lo}{\ensuremath{-}5.4}
\setR{v4.webhtml.mask.s1.dtok}{0.57}
\setR{v4.webhtml.mask.s1.dtokp}{\ensuremath{-}73.1}
\setR{v4.webhtml.mask.s1.dtokp_hi}{\ensuremath{-}70.2}
\setR{v4.webhtml.mask.s1.dtokp_lo}{\ensuremath{-}75.5}
\setR{v4.webhtml.mask.s1.dutokp}{\ensuremath{-}43.8}
\setR{v4.webhtml.mask.s1.dutokp_hi}{\ensuremath{-}35.6}
\setR{v4.webhtml.mask.s1.dutokp_lo}{\ensuremath{-}50.4}
\setR{v4.webhtml.mask.s1.dwtokp}{\ensuremath{-}72.6}
\setR{v4.webhtml.mask.s1.dwtokp_hi}{\ensuremath{-}69.8}
\setR{v4.webhtml.mask.s1.dwtokp_lo}{\ensuremath{-}75.1}
\setR{v4.webhtml.mask.s1.failed}{0}
\setR{v4.webhtml.mask.s1.gated}{0.00}
\setR{v4.webhtml.mask.s1.inval}{2.92}
\setR{v4.webhtml.mask.s1.invprop}{0.00}
\setR{v4.webhtml.mask.s1.menu}{0.00}
\setR{v4.webhtml.mask.s1.n}{500}
\setR{v4.webhtml.mask.s1.ni}{no}
\setR{v4.webhtml.mask.s1.parsefail}{0.48}
\setR{v4.webhtml.mask.s1.pholm}{0.308}
\setR{v4.webhtml.mask.s1.pmcn}{0.308}
\setR{v4.webhtml.mask.s1.r1}{0.00}
\setR{v4.webhtml.mask.s1.r2}{0.00}
\setR{v4.webhtml.mask.s1.r3}{0.00}
\setR{v4.webhtml.mask.s1.r4}{0.00}
\setR{v4.webhtml.mask.s1.rcalls}{0.0}
\setR{v4.webhtml.mask.s1.readn}{0.15}
\setR{v4.webhtml.mask.s1.readobs}{0.00}
\setR{v4.webhtml.mask.s1.rerr}{0.00}
\setR{v4.webhtml.mask.s1.rfuzzy}{0.00}
\setR{v4.webhtml.mask.s1.rtok}{0.0}
\setR{v4.webhtml.mask.s1.score}{52.3}
\setR{v4.webhtml.mask.s1.sig}{}
\setR{v4.webhtml.mask.s1.steps}{7.3}
\setR{v4.webhtml.mask.s1.stok}{0.0}
\setR{v4.webhtml.mask.s1.succ}{31.4}
\setR{v4.webhtml.mask.s1.succ_hi}{35.6}
\setR{v4.webhtml.mask.s1.succ_lo}{27.4}
\setR{v4.webhtml.mask.s1.timeout}{28}
\setR{v4.webhtml.mask.s1.tok}{27.8}
\setR{v4.webhtml.mask.s1.utok}{23.1}
\setR{v4.webhtml.mask.s1.wall}{147.9}
\setR{v4.webhtml.mask.s1.wtok}{28.4}
\setR{v4.webhtml.mask.s2.calls}{9.3}
\setR{v4.webhtml.mask.s2.cards}{0.00}
\setR{v4.webhtml.mask.s2.ci}{4.2}
\setR{v4.webhtml.mask.s2.complete}{yes}
\setR{v4.webhtml.mask.s2.ctok}{5.1}
\setR{v4.webhtml.mask.s2.dcallsp}{+8.2}
\setR{v4.webhtml.mask.s2.dcallsp_hi}{+15.2}
\setR{v4.webhtml.mask.s2.dcallsp_lo}{+1.8}
\setR{v4.webhtml.mask.s2.ddtokp}{+5.4}
\setR{v4.webhtml.mask.s2.ddtokp_hi}{+14.2}
\setR{v4.webhtml.mask.s2.ddtokp_lo}{\ensuremath{-}2.5}
\setR{v4.webhtml.mask.s2.drops}{0.05}
\setR{v4.webhtml.mask.s2.dstepsp}{+9.9}
\setR{v4.webhtml.mask.s2.dstepsp_hi}{+16.8}
\setR{v4.webhtml.mask.s2.dstepsp_lo}{+3.6}
\setR{v4.webhtml.mask.s2.dsucc}{\ensuremath{-}1.0}
\setR{v4.webhtml.mask.s2.dsucc_hi}{+2.4}
\setR{v4.webhtml.mask.s2.dsucc_lo}{\ensuremath{-}4.4}
\setR{v4.webhtml.mask.s2.dtok}{0.58}
\setR{v4.webhtml.mask.s2.dtokp}{\ensuremath{-}70.2}
\setR{v4.webhtml.mask.s2.dtokp_hi}{\ensuremath{-}66.3}
\setR{v4.webhtml.mask.s2.dtokp_lo}{\ensuremath{-}73.4}
\setR{v4.webhtml.mask.s2.dutokp}{\ensuremath{-}37.4}
\setR{v4.webhtml.mask.s2.dutokp_hi}{\ensuremath{-}27.1}
\setR{v4.webhtml.mask.s2.dutokp_lo}{\ensuremath{-}45.7}
\setR{v4.webhtml.mask.s2.dwtokp}{\ensuremath{-}69.8}
\setR{v4.webhtml.mask.s2.dwtokp_hi}{\ensuremath{-}65.9}
\setR{v4.webhtml.mask.s2.dwtokp_lo}{\ensuremath{-}73.0}
\setR{v4.webhtml.mask.s2.failed}{0}
\setR{v4.webhtml.mask.s2.gated}{0.00}
\setR{v4.webhtml.mask.s2.inval}{3.08}
\setR{v4.webhtml.mask.s2.invprop}{0.00}
\setR{v4.webhtml.mask.s2.menu}{0.00}
\setR{v4.webhtml.mask.s2.n}{500}
\setR{v4.webhtml.mask.s2.ni}{no}
\setR{v4.webhtml.mask.s2.parsefail}{0.57}
\setR{v4.webhtml.mask.s2.pholm}{0.644}
\setR{v4.webhtml.mask.s2.pmcn}{0.644}
\setR{v4.webhtml.mask.s2.r1}{0.00}
\setR{v4.webhtml.mask.s2.r2}{0.00}
\setR{v4.webhtml.mask.s2.r3}{0.00}
\setR{v4.webhtml.mask.s2.r4}{0.00}
\setR{v4.webhtml.mask.s2.rcalls}{0.0}
\setR{v4.webhtml.mask.s2.readn}{0.21}
\setR{v4.webhtml.mask.s2.readobs}{0.00}
\setR{v4.webhtml.mask.s2.rerr}{0.00}
\setR{v4.webhtml.mask.s2.rfuzzy}{0.00}
\setR{v4.webhtml.mask.s2.rtok}{0.0}
\setR{v4.webhtml.mask.s2.score}{52.7}
\setR{v4.webhtml.mask.s2.sig}{}
\setR{v4.webhtml.mask.s2.steps}{7.5}
\setR{v4.webhtml.mask.s2.stok}{0.0}
\setR{v4.webhtml.mask.s2.succ}{32.4}
\setR{v4.webhtml.mask.s2.succ_hi}{36.8}
\setR{v4.webhtml.mask.s2.succ_lo}{28.4}
\setR{v4.webhtml.mask.s2.timeout}{29}
\setR{v4.webhtml.mask.s2.tok}{30.7}
\setR{v4.webhtml.mask.s2.utok}{25.7}
\setR{v4.webhtml.mask.s2.wall}{130.7}
\setR{v4.webhtml.mask.s2.wtok}{31.3}
\setR{v4.webhtml.maskr.s0.calls}{8.0}
\setR{v4.webhtml.maskr.s0.cards}{0.00}
\setR{v4.webhtml.maskr.s0.ci}{4.3}
\setR{v4.webhtml.maskr.s0.complete}{yes}
\setR{v4.webhtml.maskr.s0.ctok}{7.6}
\setR{v4.webhtml.maskr.s0.dcallsp}{\ensuremath{-}7.1}
\setR{v4.webhtml.maskr.s0.dcallsp_hi}{\ensuremath{-}2.4}
\setR{v4.webhtml.maskr.s0.dcallsp_lo}{\ensuremath{-}11.4}
\setR{v4.webhtml.maskr.s0.ddtokp}{\ensuremath{-}9.2}
\setR{v4.webhtml.maskr.s0.ddtokp_hi}{\ensuremath{-}3.5}
\setR{v4.webhtml.maskr.s0.ddtokp_lo}{\ensuremath{-}14.6}
\setR{v4.webhtml.maskr.s0.drops}{0.01}
\setR{v4.webhtml.maskr.s0.dstepsp}{\ensuremath{-}5.0}
\setR{v4.webhtml.maskr.s0.dstepsp_hi}{\ensuremath{-}0.1}
\setR{v4.webhtml.maskr.s0.dstepsp_lo}{\ensuremath{-}9.6}
\setR{v4.webhtml.maskr.s0.dsucc}{+2.2}
\setR{v4.webhtml.maskr.s0.dsucc_hi}{+5.1}
\setR{v4.webhtml.maskr.s0.dsucc_lo}{\ensuremath{-}0.7}
\setR{v4.webhtml.maskr.s0.dtok}{0.50}
\setR{v4.webhtml.maskr.s0.dtokp}{\ensuremath{-}70.5}
\setR{v4.webhtml.maskr.s0.dtokp_hi}{\ensuremath{-}67.9}
\setR{v4.webhtml.maskr.s0.dtokp_lo}{\ensuremath{-}72.8}
\setR{v4.webhtml.maskr.s0.dutokp}{\ensuremath{-}67.0}
\setR{v4.webhtml.maskr.s0.dutokp_hi}{\ensuremath{-}63.8}
\setR{v4.webhtml.maskr.s0.dutokp_lo}{\ensuremath{-}69.8}
\setR{v4.webhtml.maskr.s0.dwtokp}{\ensuremath{-}69.6}
\setR{v4.webhtml.maskr.s0.dwtokp_hi}{\ensuremath{-}67.0}
\setR{v4.webhtml.maskr.s0.dwtokp_lo}{\ensuremath{-}72.0}
\setR{v4.webhtml.maskr.s0.failed}{0}
\setR{v4.webhtml.maskr.s0.gated}{0.00}
\setR{v4.webhtml.maskr.s0.inval}{0.51}
\setR{v4.webhtml.maskr.s0.invprop}{0.94}
\setR{v4.webhtml.maskr.s0.menu}{0.00}
\setR{v4.webhtml.maskr.s0.n}{500}
\setR{v4.webhtml.maskr.s0.ni}{yes}
\setR{v4.webhtml.maskr.s0.parsefail}{0.43}
\setR{v4.webhtml.maskr.s0.pholm}{0.852}
\setR{v4.webhtml.maskr.s0.pmcn}{0.142}
\setR{v4.webhtml.maskr.s0.r1}{0.00}
\setR{v4.webhtml.maskr.s0.r2}{0.46}
\setR{v4.webhtml.maskr.s0.r3}{0.41}
\setR{v4.webhtml.maskr.s0.r4}{0.07}
\setR{v4.webhtml.maskr.s0.rcalls}{0.9}
\setR{v4.webhtml.maskr.s0.readn}{0.06}
\setR{v4.webhtml.maskr.s0.readobs}{0.00}
\setR{v4.webhtml.maskr.s0.rerr}{0.00}
\setR{v4.webhtml.maskr.s0.rfuzzy}{0.00}
\setR{v4.webhtml.maskr.s0.rtok}{2.7}
\setR{v4.webhtml.maskr.s0.score}{60.5}
\setR{v4.webhtml.maskr.s0.sig}{}
\setR{v4.webhtml.maskr.s0.steps}{6.5}
\setR{v4.webhtml.maskr.s0.stok}{0.0}
\setR{v4.webhtml.maskr.s0.succ}{36.2}
\setR{v4.webhtml.maskr.s0.succ_hi}{40.6}
\setR{v4.webhtml.maskr.s0.succ_lo}{32.0}
\setR{v4.webhtml.maskr.s0.timeout}{18}
\setR{v4.webhtml.maskr.s0.tok}{30.1}
\setR{v4.webhtml.maskr.s0.utok}{22.4}
\setR{v4.webhtml.maskr.s0.wall}{65.0}
\setR{v4.webhtml.maskr.s0.wtok}{31.2}
\setR{v4.webhtml.maskr_vs_itr.s0.dcallsp}{+6.7}
\setR{v4.webhtml.maskr_vs_itr.s0.dcallsp_hi}{+13.3}
\setR{v4.webhtml.maskr_vs_itr.s0.dcallsp_lo}{+0.5}
\setR{v4.webhtml.maskr_vs_itr.s0.dsucc}{\ensuremath{-}4.2}
\setR{v4.webhtml.maskr_vs_itr.s0.dsucc_hi}{\ensuremath{-}0.4}
\setR{v4.webhtml.maskr_vs_itr.s0.dsucc_lo}{\ensuremath{-}8.2}
\setR{v4.webhtml.maskr_vs_itr.s0.dtokp}{\ensuremath{-}46.0}
\setR{v4.webhtml.maskr_vs_itr.s0.dtokp_hi}{\ensuremath{-}38.6}
\setR{v4.webhtml.maskr_vs_itr.s0.dtokp_lo}{\ensuremath{-}52.2}
\setR{v4.webhtml.maskr_vs_itr.s0.n}{500}
\setR{v4.webhtml.maskr_vs_itr.s0.nsucc}{181}
\setR{v4.webhtml.maskr_vs_itr.s0.nsucc_itr}{202}
\setR{v4.webhtml.never.lat.cachehit}{74}
\setR{v4.webhtml.never.lat.decode}{998}
\setR{v4.webhtml.never.lat.env}{20}
\setR{v4.webhtml.never.lat.latcalls}{7.1}
\setR{v4.webhtml.never.lat.latn}{20}
\setR{v4.webhtml.never.lat.latp50}{5.6}
\setR{v4.webhtml.never.lat.latp95}{23.9}
\setR{v4.webhtml.never.lat.latsteps}{125}
\setR{v4.webhtml.never.lat.latsucc}{50}
\setR{v4.webhtml.never.lat.latx}{1.02}
\setR{v4.webhtml.never.lat.mem}{33.1}
\setR{v4.webhtml.never.lat.other}{39}
\setR{v4.webhtml.never.lat.prefill}{95}
\setR{v4.webhtml.never.lat.reader}{158}
\setR{v4.webhtml.never.lat.stepp50}{1.33}
\setR{v4.webhtml.never.lat.stepp95}{2.10}
\setR{v4.webhtml.never.mean.calls}{8.4}
\setR{v4.webhtml.never.mean.cards}{5.61}
\setR{v4.webhtml.never.mean.ci}{3.7}
\setR{v4.webhtml.never.mean.complete}{yes}
\setR{v4.webhtml.never.mean.ctok}{4.2}
\setR{v4.webhtml.never.mean.dcallsp}{\ensuremath{-}2.8}
\setR{v4.webhtml.never.mean.dcallsp_hi}{+2.5}
\setR{v4.webhtml.never.mean.dcallsp_lo}{\ensuremath{-}7.9}
\setR{v4.webhtml.never.mean.ddtokp}{\ensuremath{-}3.7}
\setR{v4.webhtml.never.mean.ddtokp_hi}{+3.0}
\setR{v4.webhtml.never.mean.ddtokp_lo}{\ensuremath{-}9.9}
\setR{v4.webhtml.never.mean.drops}{0.00}
\setR{v4.webhtml.never.mean.dstepsp}{+4.8}
\setR{v4.webhtml.never.mean.dstepsp_hi}{+11.0}
\setR{v4.webhtml.never.mean.dstepsp_lo}{\ensuremath{-}1.1}
\setR{v4.webhtml.never.mean.dsucc}{+0.3}
\setR{v4.webhtml.never.mean.dsucc_hi}{+4.0}
\setR{v4.webhtml.never.mean.dsucc_lo}{\ensuremath{-}3.3}
\setR{v4.webhtml.never.mean.dtok}{0.53}
\setR{v4.webhtml.never.mean.dtokp}{\ensuremath{-}85.1}
\setR{v4.webhtml.never.mean.dtokp_hi}{\ensuremath{-}83.6}
\setR{v4.webhtml.never.mean.dtokp_lo}{\ensuremath{-}86.4}
\setR{v4.webhtml.never.mean.dutokp}{\ensuremath{-}83.9}
\setR{v4.webhtml.never.mean.dutokp_hi}{\ensuremath{-}82.2}
\setR{v4.webhtml.never.mean.dutokp_lo}{\ensuremath{-}85.4}
\setR{v4.webhtml.never.mean.dwtokp}{\ensuremath{-}79.0}
\setR{v4.webhtml.never.mean.dwtokp_hi}{\ensuremath{-}76.9}
\setR{v4.webhtml.never.mean.dwtokp_lo}{\ensuremath{-}80.8}
\setR{v4.webhtml.never.mean.failed}{0}
\setR{v4.webhtml.never.mean.gated}{5.61}
\setR{v4.webhtml.never.mean.inval}{0.98}
\setR{v4.webhtml.never.mean.invprop}{1.66}
\setR{v4.webhtml.never.mean.menu}{0.00}
\setR{v4.webhtml.never.mean.n}{500}
\setR{v4.webhtml.never.mean.ni}{no}
\setR{v4.webhtml.never.mean.parsefail}{0.18}
\setR{v4.webhtml.never.mean.pholm}{1.000}
\setR{v4.webhtml.never.mean.pmcn}{0.857}
\setR{v4.webhtml.never.mean.r1}{0.00}
\setR{v4.webhtml.never.mean.r2}{0.70}
\setR{v4.webhtml.never.mean.r3}{0.69}
\setR{v4.webhtml.never.mean.r4}{0.26}
\setR{v4.webhtml.never.mean.rcalls}{7.3}
\setR{v4.webhtml.never.mean.read}{0}
\setR{v4.webhtml.never.mean.readn}{0.00}
\setR{v4.webhtml.never.mean.readobs}{0.00}
\setR{v4.webhtml.never.mean.rerr}{0.00}
\setR{v4.webhtml.never.mean.rfuzzy}{0.00}
\setR{v4.webhtml.never.mean.rtok}{27.9}
\setR{v4.webhtml.never.mean.score}{55.4}
\setR{v4.webhtml.never.mean.sig}{}
\setR{v4.webhtml.never.mean.steps}{7.2}
\setR{v4.webhtml.never.mean.stok}{0.0}
\setR{v4.webhtml.never.mean.succ}{34.3}
\setR{v4.webhtml.never.mean.succ_hi}{38.1}
\setR{v4.webhtml.never.mean.succ_lo}{30.7}
\setR{v4.webhtml.never.mean.timeout}{22}
\setR{v4.webhtml.never.mean.tok}{15.2}
\setR{v4.webhtml.never.mean.utok}{11.0}
\setR{v4.webhtml.never.mean.wall}{138.4}
\setR{v4.webhtml.never.mean.wtok}{21.6}
\setR{v4.webhtml.never.s0.calls}{8.5}
\setR{v4.webhtml.never.s0.cards}{5.70}
\setR{v4.webhtml.never.s0.ci}{4.1}
\setR{v4.webhtml.never.s0.complete}{yes}
\setR{v4.webhtml.never.s0.ctok}{4.2}
\setR{v4.webhtml.never.s0.dcallsp}{\ensuremath{-}1.4}
\setR{v4.webhtml.never.s0.dcallsp_hi}{+5.4}
\setR{v4.webhtml.never.s0.dcallsp_lo}{\ensuremath{-}7.5}
\setR{v4.webhtml.never.s0.ddtokp}{\ensuremath{-}1.2}
\setR{v4.webhtml.never.s0.ddtokp_hi}{+7.6}
\setR{v4.webhtml.never.s0.ddtokp_lo}{\ensuremath{-}9.0}
\setR{v4.webhtml.never.s0.drops}{0.00}
\setR{v4.webhtml.never.s0.dstepsp}{+5.9}
\setR{v4.webhtml.never.s0.dstepsp_hi}{+13.5}
\setR{v4.webhtml.never.s0.dstepsp_lo}{\ensuremath{-}1.0}
\setR{v4.webhtml.never.s0.dsucc}{+0.6}
\setR{v4.webhtml.never.s0.dsucc_hi}{+5.2}
\setR{v4.webhtml.never.s0.dsucc_lo}{\ensuremath{-}4.0}
\setR{v4.webhtml.never.s0.dtok}{0.55}
\setR{v4.webhtml.never.s0.dtokp}{\ensuremath{-}84.9}
\setR{v4.webhtml.never.s0.dtokp_hi}{\ensuremath{-}83.1}
\setR{v4.webhtml.never.s0.dtokp_lo}{\ensuremath{-}86.5}
\setR{v4.webhtml.never.s0.dutokp}{\ensuremath{-}72.3}
\setR{v4.webhtml.never.s0.dutokp_hi}{\ensuremath{-}67.9}
\setR{v4.webhtml.never.s0.dutokp_lo}{\ensuremath{-}75.8}
\setR{v4.webhtml.never.s0.dwtokp}{\ensuremath{-}78.5}
\setR{v4.webhtml.never.s0.dwtokp_hi}{\ensuremath{-}75.9}
\setR{v4.webhtml.never.s0.dwtokp_lo}{\ensuremath{-}80.7}
\setR{v4.webhtml.never.s0.failed}{0}
\setR{v4.webhtml.never.s0.gated}{5.70}
\setR{v4.webhtml.never.s0.inval}{0.97}
\setR{v4.webhtml.never.s0.invprop}{1.71}
\setR{v4.webhtml.never.s0.menu}{0.00}
\setR{v4.webhtml.never.s0.n}{500}
\setR{v4.webhtml.never.s0.ni}{no}
\setR{v4.webhtml.never.s0.parsefail}{0.22}
\setR{v4.webhtml.never.s0.pholm}{0.864}
\setR{v4.webhtml.never.s0.pmcn}{0.864}
\setR{v4.webhtml.never.s0.r1}{0.00}
\setR{v4.webhtml.never.s0.r2}{0.76}
\setR{v4.webhtml.never.s0.r3}{0.73}
\setR{v4.webhtml.never.s0.r4}{0.21}
\setR{v4.webhtml.never.s0.rcalls}{7.4}
\setR{v4.webhtml.never.s0.read}{0}
\setR{v4.webhtml.never.s0.readn}{0.00}
\setR{v4.webhtml.never.s0.readobs}{0.00}
\setR{v4.webhtml.never.s0.rerr}{0.00}
\setR{v4.webhtml.never.s0.rfuzzy}{0.00}
\setR{v4.webhtml.never.s0.rtok}{29.4}
\setR{v4.webhtml.never.s0.score}{55.4}
\setR{v4.webhtml.never.s0.sig}{}
\setR{v4.webhtml.never.s0.steps}{7.2}
\setR{v4.webhtml.never.s0.stok}{0.0}
\setR{v4.webhtml.never.s0.succ}{34.0}
\setR{v4.webhtml.never.s0.succ_hi}{38.2}
\setR{v4.webhtml.never.s0.succ_lo}{30.0}
\setR{v4.webhtml.never.s0.timeout}{23}
\setR{v4.webhtml.never.s0.tok}{15.6}
\setR{v4.webhtml.never.s0.utok}{11.4}
\setR{v4.webhtml.never.s0.wall}{167.0}
\setR{v4.webhtml.never.s0.wtok}{22.3}
\setR{v4.webhtml.never.s1.calls}{8.3}
\setR{v4.webhtml.never.s1.cards}{5.54}
\setR{v4.webhtml.never.s1.ci}{4.1}
\setR{v4.webhtml.never.s1.complete}{yes}
\setR{v4.webhtml.never.s1.ctok}{4.2}
\setR{v4.webhtml.never.s1.dcallsp}{\ensuremath{-}3.3}
\setR{v4.webhtml.never.s1.dcallsp_hi}{+3.1}
\setR{v4.webhtml.never.s1.dcallsp_lo}{\ensuremath{-}9.3}
\setR{v4.webhtml.never.s1.ddtokp}{\ensuremath{-}5.7}
\setR{v4.webhtml.never.s1.ddtokp_hi}{+2.3}
\setR{v4.webhtml.never.s1.ddtokp_lo}{\ensuremath{-}12.8}
\setR{v4.webhtml.never.s1.drops}{0.00}
\setR{v4.webhtml.never.s1.dstepsp}{+4.5}
\setR{v4.webhtml.never.s1.dstepsp_hi}{+11.9}
\setR{v4.webhtml.never.s1.dstepsp_lo}{\ensuremath{-}2.3}
\setR{v4.webhtml.never.s1.dsucc}{+1.2}
\setR{v4.webhtml.never.s1.dsucc_hi}{+5.8}
\setR{v4.webhtml.never.s1.dsucc_lo}{\ensuremath{-}3.4}
\setR{v4.webhtml.never.s1.dtok}{0.52}
\setR{v4.webhtml.never.s1.dtokp}{\ensuremath{-}85.6}
\setR{v4.webhtml.never.s1.dtokp_hi}{\ensuremath{-}83.9}
\setR{v4.webhtml.never.s1.dtokp_lo}{\ensuremath{-}87.1}
\setR{v4.webhtml.never.s1.dutokp}{\ensuremath{-}74.0}
\setR{v4.webhtml.never.s1.dutokp_hi}{\ensuremath{-}69.8}
\setR{v4.webhtml.never.s1.dutokp_lo}{\ensuremath{-}77.4}
\setR{v4.webhtml.never.s1.dwtokp}{\ensuremath{-}79.7}
\setR{v4.webhtml.never.s1.dwtokp_hi}{\ensuremath{-}77.3}
\setR{v4.webhtml.never.s1.dwtokp_lo}{\ensuremath{-}81.7}
\setR{v4.webhtml.never.s1.failed}{0}
\setR{v4.webhtml.never.s1.gated}{5.54}
\setR{v4.webhtml.never.s1.inval}{0.93}
\setR{v4.webhtml.never.s1.invprop}{1.64}
\setR{v4.webhtml.never.s1.menu}{0.00}
\setR{v4.webhtml.never.s1.n}{500}
\setR{v4.webhtml.never.s1.ni}{no}
\setR{v4.webhtml.never.s1.parsefail}{0.15}
\setR{v4.webhtml.never.s1.pholm}{0.671}
\setR{v4.webhtml.never.s1.pmcn}{0.671}
\setR{v4.webhtml.never.s1.r1}{0.00}
\setR{v4.webhtml.never.s1.r2}{0.71}
\setR{v4.webhtml.never.s1.r3}{0.66}
\setR{v4.webhtml.never.s1.r4}{0.27}
\setR{v4.webhtml.never.s1.rcalls}{7.2}
\setR{v4.webhtml.never.s1.read}{0}
\setR{v4.webhtml.never.s1.readn}{0.00}
\setR{v4.webhtml.never.s1.readobs}{0.00}
\setR{v4.webhtml.never.s1.rerr}{0.00}
\setR{v4.webhtml.never.s1.rfuzzy}{0.00}
\setR{v4.webhtml.never.s1.rtok}{27.1}
\setR{v4.webhtml.never.s1.score}{56.6}
\setR{v4.webhtml.never.s1.sig}{}
\setR{v4.webhtml.never.s1.steps}{7.1}
\setR{v4.webhtml.never.s1.stok}{0.0}
\setR{v4.webhtml.never.s1.succ}{34.6}
\setR{v4.webhtml.never.s1.succ_hi}{38.8}
\setR{v4.webhtml.never.s1.succ_lo}{30.6}
\setR{v4.webhtml.never.s1.timeout}{20}
\setR{v4.webhtml.never.s1.tok}{14.9}
\setR{v4.webhtml.never.s1.utok}{10.7}
\setR{v4.webhtml.never.s1.wall}{122.7}
\setR{v4.webhtml.never.s1.wtok}{21.1}
\setR{v4.webhtml.never.s2.calls}{8.4}
\setR{v4.webhtml.never.s2.cards}{5.58}
\setR{v4.webhtml.never.s2.ci}{4.2}
\setR{v4.webhtml.never.s2.complete}{yes}
\setR{v4.webhtml.never.s2.ctok}{4.3}
\setR{v4.webhtml.never.s2.dcallsp}{\ensuremath{-}2.3}
\setR{v4.webhtml.never.s2.dcallsp_hi}{+4.4}
\setR{v4.webhtml.never.s2.dcallsp_lo}{\ensuremath{-}8.4}
\setR{v4.webhtml.never.s2.ddtokp}{\ensuremath{-}3.1}
\setR{v4.webhtml.never.s2.ddtokp_hi}{+5.3}
\setR{v4.webhtml.never.s2.ddtokp_lo}{\ensuremath{-}10.7}
\setR{v4.webhtml.never.s2.drops}{0.00}
\setR{v4.webhtml.never.s2.dstepsp}{+5.6}
\setR{v4.webhtml.never.s2.dstepsp_hi}{+13.1}
\setR{v4.webhtml.never.s2.dstepsp_lo}{\ensuremath{-}1.4}
\setR{v4.webhtml.never.s2.dsucc}{+1.0}
\setR{v4.webhtml.never.s2.dsucc_hi}{+5.4}
\setR{v4.webhtml.never.s2.dsucc_lo}{\ensuremath{-}3.6}
\setR{v4.webhtml.never.s2.dtok}{0.54}
\setR{v4.webhtml.never.s2.dtokp}{\ensuremath{-}85.3}
\setR{v4.webhtml.never.s2.dtokp_hi}{\ensuremath{-}83.5}
\setR{v4.webhtml.never.s2.dtokp_lo}{\ensuremath{-}86.8}
\setR{v4.webhtml.never.s2.dutokp}{\ensuremath{-}73.5}
\setR{v4.webhtml.never.s2.dutokp_hi}{\ensuremath{-}69.2}
\setR{v4.webhtml.never.s2.dutokp_lo}{\ensuremath{-}76.9}
\setR{v4.webhtml.never.s2.dwtokp}{\ensuremath{-}79.3}
\setR{v4.webhtml.never.s2.dwtokp_hi}{\ensuremath{-}76.9}
\setR{v4.webhtml.never.s2.dwtokp_lo}{\ensuremath{-}81.4}
\setR{v4.webhtml.never.s2.failed}{0}
\setR{v4.webhtml.never.s2.gated}{5.58}
\setR{v4.webhtml.never.s2.inval}{1.03}
\setR{v4.webhtml.never.s2.invprop}{1.62}
\setR{v4.webhtml.never.s2.menu}{0.00}
\setR{v4.webhtml.never.s2.n}{500}
\setR{v4.webhtml.never.s2.ni}{no}
\setR{v4.webhtml.never.s2.parsefail}{0.16}
\setR{v4.webhtml.never.s2.pholm}{0.727}
\setR{v4.webhtml.never.s2.pmcn}{0.727}
\setR{v4.webhtml.never.s2.r1}{0.00}
\setR{v4.webhtml.never.s2.r2}{0.64}
\setR{v4.webhtml.never.s2.r3}{0.67}
\setR{v4.webhtml.never.s2.r4}{0.31}
\setR{v4.webhtml.never.s2.rcalls}{7.2}
\setR{v4.webhtml.never.s2.read}{0}
\setR{v4.webhtml.never.s2.readn}{0.00}
\setR{v4.webhtml.never.s2.readobs}{0.00}
\setR{v4.webhtml.never.s2.rerr}{0.00}
\setR{v4.webhtml.never.s2.rfuzzy}{0.00}
\setR{v4.webhtml.never.s2.rtok}{27.0}
\setR{v4.webhtml.never.s2.score}{54.2}
\setR{v4.webhtml.never.s2.sig}{}
\setR{v4.webhtml.never.s2.steps}{7.2}
\setR{v4.webhtml.never.s2.stok}{0.0}
\setR{v4.webhtml.never.s2.succ}{34.4}
\setR{v4.webhtml.never.s2.succ_hi}{38.6}
\setR{v4.webhtml.never.s2.succ_lo}{30.2}
\setR{v4.webhtml.never.s2.timeout}{23}
\setR{v4.webhtml.never.s2.tok}{15.2}
\setR{v4.webhtml.never.s2.utok}{10.9}
\setR{v4.webhtml.never.s2.wall}{125.5}
\setR{v4.webhtml.never.s2.wtok}{21.4}
\setR{v4.webhtml.never_vs_itr.s0.dcallsp}{+12.7}
\setR{v4.webhtml.never_vs_itr.s0.dcallsp_hi}{+18.8}
\setR{v4.webhtml.never_vs_itr.s0.dcallsp_lo}{+6.7}
\setR{v4.webhtml.never_vs_itr.s0.dsucc}{\ensuremath{-}6.4}
\setR{v4.webhtml.never_vs_itr.s0.dsucc_hi}{\ensuremath{-}2.4}
\setR{v4.webhtml.never_vs_itr.s0.dsucc_lo}{\ensuremath{-}10.4}
\setR{v4.webhtml.never_vs_itr.s0.dtokp}{\ensuremath{-}72.1}
\setR{v4.webhtml.never_vs_itr.s0.dtokp_hi}{\ensuremath{-}68.3}
\setR{v4.webhtml.never_vs_itr.s0.dtokp_lo}{\ensuremath{-}75.3}
\setR{v4.webhtml.never_vs_itr.s0.n}{500}
\setR{v4.webhtml.never_vs_itr.s0.nsucc}{170}
\setR{v4.webhtml.never_vs_itr.s0.nsucc_itr}{202}
\setR{v4.webhtml.never_vs_itr.s0.read}{0}
\setR{v4.webhtml.rand.mean.calls}{7.5}
\setR{v4.webhtml.rand.mean.cards}{1.26}
\setR{v4.webhtml.rand.mean.ci}{3.8}
\setR{v4.webhtml.rand.mean.complete}{yes}
\setR{v4.webhtml.rand.mean.ctok}{4.0}
\setR{v4.webhtml.rand.mean.dcallsp}{\ensuremath{-}13.5}
\setR{v4.webhtml.rand.mean.dcallsp_hi}{\ensuremath{-}10.4}
\setR{v4.webhtml.rand.mean.dcallsp_lo}{\ensuremath{-}16.5}
\setR{v4.webhtml.rand.mean.ddtokp}{\ensuremath{-}15.8}
\setR{v4.webhtml.rand.mean.ddtokp_hi}{\ensuremath{-}11.9}
\setR{v4.webhtml.rand.mean.ddtokp_lo}{\ensuremath{-}19.6}
\setR{v4.webhtml.rand.mean.drops}{0.24}
\setR{v4.webhtml.rand.mean.dstepsp}{\ensuremath{-}11.7}
\setR{v4.webhtml.rand.mean.dstepsp_hi}{\ensuremath{-}8.5}
\setR{v4.webhtml.rand.mean.dstepsp_lo}{\ensuremath{-}14.9}
\setR{v4.webhtml.rand.mean.dsucc}{+5.5}
\setR{v4.webhtml.rand.mean.dsucc_hi}{+7.7}
\setR{v4.webhtml.rand.mean.dsucc_lo}{+3.3}
\setR{v4.webhtml.rand.mean.dtok}{0.47}
\setR{v4.webhtml.rand.mean.dtokp}{\ensuremath{-}34.8}
\setR{v4.webhtml.rand.mean.dtokp_hi}{\ensuremath{-}30.3}
\setR{v4.webhtml.rand.mean.dtokp_lo}{\ensuremath{-}39.1}
\setR{v4.webhtml.rand.mean.dutokp}{\ensuremath{-}8.1}
\setR{v4.webhtml.rand.mean.dutokp_hi}{\ensuremath{-}1.0}
\setR{v4.webhtml.rand.mean.dutokp_lo}{\ensuremath{-}14.7}
\setR{v4.webhtml.rand.mean.dwtokp}{\ensuremath{-}30.3}
\setR{v4.webhtml.rand.mean.dwtokp_hi}{\ensuremath{-}25.6}
\setR{v4.webhtml.rand.mean.dwtokp_lo}{\ensuremath{-}34.9}
\setR{v4.webhtml.rand.mean.failed}{0}
\setR{v4.webhtml.rand.mean.gated}{4.74}
\setR{v4.webhtml.rand.mean.inval}{0.56}
\setR{v4.webhtml.rand.mean.invprop}{0.95}
\setR{v4.webhtml.rand.mean.menu}{0.00}
\setR{v4.webhtml.rand.mean.n}{500}
\setR{v4.webhtml.rand.mean.ni}{yes}
\setR{v4.webhtml.rand.mean.parsefail}{0.40}
\setR{v4.webhtml.rand.mean.pholm}{0.022}
\setR{v4.webhtml.rand.mean.pmcn}{0.002}
\setR{v4.webhtml.rand.mean.r1}{0.00}
\setR{v4.webhtml.rand.mean.r2}{0.44}
\setR{v4.webhtml.rand.mean.r3}{0.38}
\setR{v4.webhtml.rand.mean.r4}{0.13}
\setR{v4.webhtml.rand.mean.rcalls}{5.6}
\setR{v4.webhtml.rand.mean.read}{73}
\setR{v4.webhtml.rand.mean.readn}{0.01}
\setR{v4.webhtml.rand.mean.readobs}{3.48}
\setR{v4.webhtml.rand.mean.rerr}{0.00}
\setR{v4.webhtml.rand.mean.rfuzzy}{0.00}
\setR{v4.webhtml.rand.mean.rtok}{21.3}
\setR{v4.webhtml.rand.mean.score}{64.2}
\setR{v4.webhtml.rand.mean.sig}{$^{+}$}
\setR{v4.webhtml.rand.mean.steps}{6.1}
\setR{v4.webhtml.rand.mean.stok}{0.0}
\setR{v4.webhtml.rand.mean.succ}{39.5}
\setR{v4.webhtml.rand.mean.succ_hi}{43.3}
\setR{v4.webhtml.rand.mean.succ_lo}{35.7}
\setR{v4.webhtml.rand.mean.timeout}{11}
\setR{v4.webhtml.rand.mean.tok}{66.6}
\setR{v4.webhtml.rand.mean.utok}{62.6}
\setR{v4.webhtml.rand.mean.wall}{258.2}
\setR{v4.webhtml.rand.mean.wtok}{71.5}
\setR{v4.webhtml.rand.s0.calls}{7.5}
\setR{v4.webhtml.rand.s0.cards}{1.25}
\setR{v4.webhtml.rand.s0.ci}{4.3}
\setR{v4.webhtml.rand.s0.complete}{yes}
\setR{v4.webhtml.rand.s0.ctok}{4.9}
\setR{v4.webhtml.rand.s0.dcallsp}{\ensuremath{-}13.1}
\setR{v4.webhtml.rand.s0.dcallsp_hi}{\ensuremath{-}8.2}
\setR{v4.webhtml.rand.s0.dcallsp_lo}{\ensuremath{-}17.6}
\setR{v4.webhtml.rand.s0.ddtokp}{\ensuremath{-}15.5}
\setR{v4.webhtml.rand.s0.ddtokp_hi}{\ensuremath{-}9.4}
\setR{v4.webhtml.rand.s0.ddtokp_lo}{\ensuremath{-}21.2}
\setR{v4.webhtml.rand.s0.drops}{0.26}
\setR{v4.webhtml.rand.s0.dstepsp}{\ensuremath{-}11.4}
\setR{v4.webhtml.rand.s0.dstepsp_hi}{\ensuremath{-}6.5}
\setR{v4.webhtml.rand.s0.dstepsp_lo}{\ensuremath{-}16.1}
\setR{v4.webhtml.rand.s0.dsucc}{+7.6}
\setR{v4.webhtml.rand.s0.dsucc_hi}{+11.2}
\setR{v4.webhtml.rand.s0.dsucc_lo}{+3.8}
\setR{v4.webhtml.rand.s0.dtok}{0.47}
\setR{v4.webhtml.rand.s0.dtokp}{\ensuremath{-}35.1}
\setR{v4.webhtml.rand.s0.dtokp_hi}{\ensuremath{-}27.9}
\setR{v4.webhtml.rand.s0.dtokp_lo}{\ensuremath{-}41.8}
\setR{v4.webhtml.rand.s0.dutokp}{+51.3}
\setR{v4.webhtml.rand.s0.dutokp_hi}{+74.8}
\setR{v4.webhtml.rand.s0.dutokp_lo}{+31.6}
\setR{v4.webhtml.rand.s0.dwtokp}{\ensuremath{-}30.7}
\setR{v4.webhtml.rand.s0.dwtokp_hi}{\ensuremath{-}23.2}
\setR{v4.webhtml.rand.s0.dwtokp_lo}{\ensuremath{-}37.6}
\setR{v4.webhtml.rand.s0.failed}{0}
\setR{v4.webhtml.rand.s0.gated}{4.72}
\setR{v4.webhtml.rand.s0.inval}{0.55}
\setR{v4.webhtml.rand.s0.invprop}{0.95}
\setR{v4.webhtml.rand.s0.menu}{0.00}
\setR{v4.webhtml.rand.s0.n}{500}
\setR{v4.webhtml.rand.s0.ni}{yes}
\setR{v4.webhtml.rand.s0.parsefail}{0.40}
\setR{v4.webhtml.rand.s0.pholm}{\ensuremath{<}0.001}
\setR{v4.webhtml.rand.s0.pmcn}{\ensuremath{<}0.001}
\setR{v4.webhtml.rand.s0.r1}{0.00}
\setR{v4.webhtml.rand.s0.r2}{0.44}
\setR{v4.webhtml.rand.s0.r3}{0.38}
\setR{v4.webhtml.rand.s0.r4}{0.12}
\setR{v4.webhtml.rand.s0.rcalls}{5.6}
\setR{v4.webhtml.rand.s0.read}{74}
\setR{v4.webhtml.rand.s0.readn}{0.01}
\setR{v4.webhtml.rand.s0.readobs}{3.47}
\setR{v4.webhtml.rand.s0.rerr}{0.00}
\setR{v4.webhtml.rand.s0.rfuzzy}{0.00}
\setR{v4.webhtml.rand.s0.rtok}{21.1}
\setR{v4.webhtml.rand.s0.score}{64.8}
\setR{v4.webhtml.rand.s0.sig}{$^{+}$}
\setR{v4.webhtml.rand.s0.steps}{6.1}
\setR{v4.webhtml.rand.s0.stok}{0.0}
\setR{v4.webhtml.rand.s0.succ}{41.0}
\setR{v4.webhtml.rand.s0.succ_hi}{45.4}
\setR{v4.webhtml.rand.s0.succ_lo}{36.8}
\setR{v4.webhtml.rand.s0.timeout}{10}
\setR{v4.webhtml.rand.s0.tok}{66.9}
\setR{v4.webhtml.rand.s0.utok}{62.0}
\setR{v4.webhtml.rand.s0.wall}{146.2}
\setR{v4.webhtml.rand.s0.wtok}{71.8}
\setR{v4.webhtml.rand.s1.calls}{7.4}
\setR{v4.webhtml.rand.s1.cards}{1.27}
\setR{v4.webhtml.rand.s1.ci}{4.2}
\setR{v4.webhtml.rand.s1.complete}{yes}
\setR{v4.webhtml.rand.s1.ctok}{3.6}
\setR{v4.webhtml.rand.s1.dcallsp}{\ensuremath{-}13.4}
\setR{v4.webhtml.rand.s1.dcallsp_hi}{\ensuremath{-}8.4}
\setR{v4.webhtml.rand.s1.dcallsp_lo}{\ensuremath{-}17.9}
\setR{v4.webhtml.rand.s1.ddtokp}{\ensuremath{-}16.5}
\setR{v4.webhtml.rand.s1.ddtokp_hi}{\ensuremath{-}10.4}
\setR{v4.webhtml.rand.s1.ddtokp_lo}{\ensuremath{-}22.1}
\setR{v4.webhtml.rand.s1.drops}{0.18}
\setR{v4.webhtml.rand.s1.dstepsp}{\ensuremath{-}11.7}
\setR{v4.webhtml.rand.s1.dstepsp_hi}{\ensuremath{-}6.7}
\setR{v4.webhtml.rand.s1.dstepsp_lo}{\ensuremath{-}16.5}
\setR{v4.webhtml.rand.s1.dsucc}{+5.2}
\setR{v4.webhtml.rand.s1.dsucc_hi}{+8.6}
\setR{v4.webhtml.rand.s1.dsucc_lo}{+1.8}
\setR{v4.webhtml.rand.s1.dtok}{0.46}
\setR{v4.webhtml.rand.s1.dtokp}{\ensuremath{-}35.9}
\setR{v4.webhtml.rand.s1.dtokp_hi}{\ensuremath{-}28.6}
\setR{v4.webhtml.rand.s1.dtokp_lo}{\ensuremath{-}42.4}
\setR{v4.webhtml.rand.s1.dutokp}{+52.3}
\setR{v4.webhtml.rand.s1.dutokp_hi}{+76.2}
\setR{v4.webhtml.rand.s1.dutokp_lo}{+32.0}
\setR{v4.webhtml.rand.s1.dwtokp}{\ensuremath{-}31.6}
\setR{v4.webhtml.rand.s1.dwtokp_hi}{\ensuremath{-}23.9}
\setR{v4.webhtml.rand.s1.dwtokp_lo}{\ensuremath{-}38.3}
\setR{v4.webhtml.rand.s1.failed}{0}
\setR{v4.webhtml.rand.s1.gated}{4.73}
\setR{v4.webhtml.rand.s1.inval}{0.57}
\setR{v4.webhtml.rand.s1.invprop}{0.94}
\setR{v4.webhtml.rand.s1.menu}{0.00}
\setR{v4.webhtml.rand.s1.n}{500}
\setR{v4.webhtml.rand.s1.ni}{yes}
\setR{v4.webhtml.rand.s1.parsefail}{0.41}
\setR{v4.webhtml.rand.s1.pholm}{0.003}
\setR{v4.webhtml.rand.s1.pmcn}{0.003}
\setR{v4.webhtml.rand.s1.r1}{0.00}
\setR{v4.webhtml.rand.s1.r2}{0.44}
\setR{v4.webhtml.rand.s1.r3}{0.37}
\setR{v4.webhtml.rand.s1.r4}{0.13}
\setR{v4.webhtml.rand.s1.rcalls}{5.6}
\setR{v4.webhtml.rand.s1.read}{73}
\setR{v4.webhtml.rand.s1.readn}{0.00}
\setR{v4.webhtml.rand.s1.readobs}{3.46}
\setR{v4.webhtml.rand.s1.rerr}{0.00}
\setR{v4.webhtml.rand.s1.rfuzzy}{0.00}
\setR{v4.webhtml.rand.s1.rtok}{21.0}
\setR{v4.webhtml.rand.s1.score}{63.5}
\setR{v4.webhtml.rand.s1.sig}{$^{+}$}
\setR{v4.webhtml.rand.s1.steps}{6.0}
\setR{v4.webhtml.rand.s1.stok}{0.0}
\setR{v4.webhtml.rand.s1.succ}{38.6}
\setR{v4.webhtml.rand.s1.succ_hi}{42.8}
\setR{v4.webhtml.rand.s1.succ_lo}{34.4}
\setR{v4.webhtml.rand.s1.timeout}{10}
\setR{v4.webhtml.rand.s1.tok}{66.1}
\setR{v4.webhtml.rand.s1.utok}{62.4}
\setR{v4.webhtml.rand.s1.wall}{312.4}
\setR{v4.webhtml.rand.s1.wtok}{71.0}
\setR{v4.webhtml.rand.s2.calls}{7.5}
\setR{v4.webhtml.rand.s2.cards}{1.25}
\setR{v4.webhtml.rand.s2.ci}{4.3}
\setR{v4.webhtml.rand.s2.complete}{yes}
\setR{v4.webhtml.rand.s2.ctok}{3.5}
\setR{v4.webhtml.rand.s2.dcallsp}{\ensuremath{-}12.8}
\setR{v4.webhtml.rand.s2.dcallsp_hi}{\ensuremath{-}7.9}
\setR{v4.webhtml.rand.s2.dcallsp_lo}{\ensuremath{-}17.5}
\setR{v4.webhtml.rand.s2.ddtokp}{\ensuremath{-}14.4}
\setR{v4.webhtml.rand.s2.ddtokp_hi}{\ensuremath{-}8.2}
\setR{v4.webhtml.rand.s2.ddtokp_lo}{\ensuremath{-}20.4}
\setR{v4.webhtml.rand.s2.drops}{0.27}
\setR{v4.webhtml.rand.s2.dstepsp}{\ensuremath{-}10.7}
\setR{v4.webhtml.rand.s2.dstepsp_hi}{\ensuremath{-}5.6}
\setR{v4.webhtml.rand.s2.dstepsp_lo}{\ensuremath{-}15.6}
\setR{v4.webhtml.rand.s2.dsucc}{+5.4}
\setR{v4.webhtml.rand.s2.dsucc_hi}{+9.0}
\setR{v4.webhtml.rand.s2.dsucc_lo}{+1.8}
\setR{v4.webhtml.rand.s2.dtok}{0.47}
\setR{v4.webhtml.rand.s2.dtokp}{\ensuremath{-}35.2}
\setR{v4.webhtml.rand.s2.dtokp_hi}{\ensuremath{-}27.8}
\setR{v4.webhtml.rand.s2.dtokp_lo}{\ensuremath{-}42.2}
\setR{v4.webhtml.rand.s2.dutokp}{+54.3}
\setR{v4.webhtml.rand.s2.dutokp_hi}{+79.1}
\setR{v4.webhtml.rand.s2.dutokp_lo}{+33.2}
\setR{v4.webhtml.rand.s2.dwtokp}{\ensuremath{-}30.8}
\setR{v4.webhtml.rand.s2.dwtokp_hi}{\ensuremath{-}23.0}
\setR{v4.webhtml.rand.s2.dwtokp_lo}{\ensuremath{-}38.0}
\setR{v4.webhtml.rand.s2.failed}{0}
\setR{v4.webhtml.rand.s2.gated}{4.77}
\setR{v4.webhtml.rand.s2.inval}{0.56}
\setR{v4.webhtml.rand.s2.invprop}{0.96}
\setR{v4.webhtml.rand.s2.menu}{0.00}
\setR{v4.webhtml.rand.s2.n}{500}
\setR{v4.webhtml.rand.s2.ni}{yes}
\setR{v4.webhtml.rand.s2.parsefail}{0.39}
\setR{v4.webhtml.rand.s2.pholm}{0.005}
\setR{v4.webhtml.rand.s2.pmcn}{0.005}
\setR{v4.webhtml.rand.s2.r1}{0.00}
\setR{v4.webhtml.rand.s2.r2}{0.44}
\setR{v4.webhtml.rand.s2.r3}{0.40}
\setR{v4.webhtml.rand.s2.r4}{0.12}
\setR{v4.webhtml.rand.s2.rcalls}{5.7}
\setR{v4.webhtml.rand.s2.read}{74}
\setR{v4.webhtml.rand.s2.readn}{0.00}
\setR{v4.webhtml.rand.s2.readobs}{3.51}
\setR{v4.webhtml.rand.s2.rerr}{0.00}
\setR{v4.webhtml.rand.s2.rfuzzy}{0.00}
\setR{v4.webhtml.rand.s2.rtok}{21.6}
\setR{v4.webhtml.rand.s2.score}{64.3}
\setR{v4.webhtml.rand.s2.sig}{$^{+}$}
\setR{v4.webhtml.rand.s2.steps}{6.1}
\setR{v4.webhtml.rand.s2.stok}{0.0}
\setR{v4.webhtml.rand.s2.succ}{38.8}
\setR{v4.webhtml.rand.s2.succ_hi}{43.2}
\setR{v4.webhtml.rand.s2.succ_lo}{34.6}
\setR{v4.webhtml.rand.s2.timeout}{11}
\setR{v4.webhtml.rand.s2.tok}{66.8}
\setR{v4.webhtml.rand.s2.utok}{63.3}
\setR{v4.webhtml.rand.s2.wall}{316.0}
\setR{v4.webhtml.rand.s2.wtok}{71.8}
\setR{v4.webhtml.rand_vs_itr.s0.dcallsp}{\ensuremath{-}0.6}
\setR{v4.webhtml.rand_vs_itr.s0.dcallsp_hi}{+5.0}
\setR{v4.webhtml.rand_vs_itr.s0.dcallsp_lo}{\ensuremath{-}6.0}
\setR{v4.webhtml.rand_vs_itr.s0.dsucc}{+0.6}
\setR{v4.webhtml.rand_vs_itr.s0.dsucc_hi}{+4.0}
\setR{v4.webhtml.rand_vs_itr.s0.dsucc_lo}{\ensuremath{-}2.8}
\setR{v4.webhtml.rand_vs_itr.s0.dtokp}{+20.1}
\setR{v4.webhtml.rand_vs_itr.s0.dtokp_hi}{+38.7}
\setR{v4.webhtml.rand_vs_itr.s0.dtokp_lo}{+4.2}
\setR{v4.webhtml.rand_vs_itr.s0.n}{500}
\setR{v4.webhtml.rand_vs_itr.s0.nsucc}{205}
\setR{v4.webhtml.rand_vs_itr.s0.nsucc_itr}{202}
\setR{v4.webhtml.rand_vs_itr.s0.read}{74}
\setR{v4.webhtml.rev.full.sub.succ}{32.5}
\setR{v4.webhtml.rev.itr.sub.succ}{38.5}
\setR{v4.webhtml.rev.lexrand_rand.all.dsucc}{\ensuremath{-}2.2}
\setR{v4.webhtml.rev.lexrand_rand.all.dsucc_hi}{+1.2}
\setR{v4.webhtml.rev.lexrand_rand.all.dsucc_lo}{\ensuremath{-}5.4}
\setR{v4.webhtml.rev.lexrand_rand.all.dtokp}{+13.3}
\setR{v4.webhtml.rev.lexrand_rand.all.dtokp_hi}{+27.9}
\setR{v4.webhtml.rev.lexrand_rand.all.dtokp_lo}{+0.5}
\setR{v4.webhtml.rev.lexrand_rand.all.n}{500}
\setR{v4.webhtml.rev.lexrand_rand.all.pmcn}{0.242}
\setR{v4.webhtml.rev.lexrand_rand.all.read}{73}
\setR{v4.webhtml.rev.lexrand_rand.all.ref}{41.0}
\setR{v4.webhtml.rev.lexrand_rand.all.succ}{38.8}
\setR{v4.webhtml.rev.lexrand_rand.sub.dsucc}{\ensuremath{-}1.0}
\setR{v4.webhtml.rev.lexrand_rand.sub.dsucc_hi}{+4.0}
\setR{v4.webhtml.rev.lexrand_rand.sub.dsucc_lo}{\ensuremath{-}6.0}
\setR{v4.webhtml.rev.lexrand_rand.sub.dtokp}{+23.9}
\setR{v4.webhtml.rev.lexrand_rand.sub.dtokp_hi}{+48.0}
\setR{v4.webhtml.rev.lexrand_rand.sub.dtokp_lo}{+3.3}
\setR{v4.webhtml.rev.lexrand_rand.sub.n}{200}
\setR{v4.webhtml.rev.lexrand_rand.sub.pmcn}{0.851}
\setR{v4.webhtml.rev.lexrand_rand.sub.read}{73}
\setR{v4.webhtml.rev.lexrand_rand.sub.ref}{39.0}
\setR{v4.webhtml.rev.lexrand_rand.sub.succ}{38.0}
\setR{v4.webhtml.rev.lexrand_rand.sub.tok}{84.2}
\setR{v4.webhtml.rev.rand.sub.succ}{39.0}
\setR{v4.webhtml.rev.shortfirst_itr.all.dsucc}{\ensuremath{-}4.6}
\setR{v4.webhtml.rev.shortfirst_itr.all.dsucc_hi}{\ensuremath{-}0.3}
\setR{v4.webhtml.rev.shortfirst_itr.all.dsucc_lo}{\ensuremath{-}8.9}
\setR{v4.webhtml.rev.shortfirst_itr.all.dtokp}{+77.7}
\setR{v4.webhtml.rev.shortfirst_itr.all.dtokp_hi}{+110.7}
\setR{v4.webhtml.rev.shortfirst_itr.all.dtokp_lo}{+49.9}
\setR{v4.webhtml.rev.shortfirst_itr.all.n}{369}
\setR{v4.webhtml.rev.shortfirst_itr.all.pmcn}{0.053}
\setR{v4.webhtml.rev.shortfirst_itr.all.read}{100}
\setR{v4.webhtml.rev.shortfirst_itr.all.ref}{40.9}
\setR{v4.webhtml.rev.shortfirst_itr.all.succ}{36.3}
\setR{v4.webhtml.rev.shortfirst_itr.sub.dsucc}{\ensuremath{-}3.0}
\setR{v4.webhtml.rev.shortfirst_itr.sub.dsucc_hi}{+3.0}
\setR{v4.webhtml.rev.shortfirst_itr.sub.dsucc_lo}{\ensuremath{-}9.0}
\setR{v4.webhtml.rev.shortfirst_itr.sub.dtokp}{+72.9}
\setR{v4.webhtml.rev.shortfirst_itr.sub.dtokp_hi}{+116.8}
\setR{v4.webhtml.rev.shortfirst_itr.sub.dtokp_lo}{+39.2}
\setR{v4.webhtml.rev.shortfirst_itr.sub.n}{200}
\setR{v4.webhtml.rev.shortfirst_itr.sub.pmcn}{0.430}
\setR{v4.webhtml.rev.shortfirst_itr.sub.read}{100}
\setR{v4.webhtml.rev.shortfirst_itr.sub.ref}{38.5}
\setR{v4.webhtml.rev.shortfirst_itr.sub.succ}{35.5}
\setR{v4.webhtml.rev.shortfirst_itr.sub.tok}{91.7}
\setR{v4.webhtml.rev.summ.sub.succ}{11.5}
\setR{v4.webhtml.rev.summ200_full.sub.dsucc}{\ensuremath{-}16.0}
\setR{v4.webhtml.rev.summ200_full.sub.dsucc_hi}{\ensuremath{-}9.0}
\setR{v4.webhtml.rev.summ200_full.sub.dsucc_lo}{\ensuremath{-}23.0}
\setR{v4.webhtml.rev.summ200_full.sub.dtokp}{\ensuremath{-}83.0}
\setR{v4.webhtml.rev.summ200_full.sub.dtokp_hi}{\ensuremath{-}78.8}
\setR{v4.webhtml.rev.summ200_full.sub.dtokp_lo}{\ensuremath{-}86.4}
\setR{v4.webhtml.rev.summ200_full.sub.n}{200}
\setR{v4.webhtml.rev.summ200_full.sub.pmcn}{\ensuremath{<}0.001}
\setR{v4.webhtml.rev.summ200_full.sub.ref}{32.5}
\setR{v4.webhtml.rev.summ200_full.sub.succ}{16.5}
\setR{v4.webhtml.rev.summ200_full.sub.tok}{18.1}
\setR{v4.webhtml.rev.summ200_summ.sub.dsucc}{+5.0}
\setR{v4.webhtml.rev.summ200_summ.sub.dsucc_hi}{+10.5}
\setR{v4.webhtml.rev.summ200_summ.sub.dsucc_lo}{\ensuremath{-}1.0}
\setR{v4.webhtml.rev.summ200_summ.sub.dtokp}{\ensuremath{-}36.7}
\setR{v4.webhtml.rev.summ200_summ.sub.dtokp_hi}{\ensuremath{-}18.5}
\setR{v4.webhtml.rev.summ200_summ.sub.dtokp_lo}{\ensuremath{-}50.4}
\setR{v4.webhtml.rev.summ200_summ.sub.n}{200}
\setR{v4.webhtml.rev.summ200_summ.sub.pmcn}{0.121}
\setR{v4.webhtml.rev.summ200_summ.sub.ref}{11.5}
\setR{v4.webhtml.rev.summ200_summ.sub.succ}{16.5}
\setR{v4.webhtml.rev.summ200_summ.sub.tok}{18.1}
\setR{v4.webhtml.summ.mean.calls}{11.1}
\setR{v4.webhtml.summ.mean.cards}{0.00}
\setR{v4.webhtml.summ.mean.ci}{2.5}
\setR{v4.webhtml.summ.mean.complete}{yes}
\setR{v4.webhtml.summ.mean.ctok}{7.9}
\setR{v4.webhtml.summ.mean.dcallsp}{+28.7}
\setR{v4.webhtml.summ.mean.dcallsp_hi}{+36.0}
\setR{v4.webhtml.summ.mean.dcallsp_lo}{+22.3}
\setR{v4.webhtml.summ.mean.ddtokp}{+26.1}
\setR{v4.webhtml.summ.mean.ddtokp_hi}{+34.9}
\setR{v4.webhtml.summ.mean.ddtokp_lo}{+18.1}
\setR{v4.webhtml.summ.mean.drops}{0.05}
\setR{v4.webhtml.summ.mean.dstepsp}{+38.8}
\setR{v4.webhtml.summ.mean.dstepsp_hi}{+46.9}
\setR{v4.webhtml.summ.mean.dstepsp_lo}{+31.6}
\setR{v4.webhtml.summ.mean.dsucc}{\ensuremath{-}19.1}
\setR{v4.webhtml.summ.mean.dsucc_hi}{\ensuremath{-}15.7}
\setR{v4.webhtml.summ.mean.dsucc_lo}{\ensuremath{-}22.5}
\setR{v4.webhtml.summ.mean.dtok}{0.70}
\setR{v4.webhtml.summ.mean.dtokp}{\ensuremath{-}72.1}
\setR{v4.webhtml.summ.mean.dtokp_hi}{\ensuremath{-}68.3}
\setR{v4.webhtml.summ.mean.dtokp_lo}{\ensuremath{-}75.2}
\setR{v4.webhtml.summ.mean.dutokp}{\ensuremath{-}69.7}
\setR{v4.webhtml.summ.mean.dutokp_hi}{\ensuremath{-}65.3}
\setR{v4.webhtml.summ.mean.dutokp_lo}{\ensuremath{-}73.5}
\setR{v4.webhtml.summ.mean.dwtokp}{\ensuremath{-}64.5}
\setR{v4.webhtml.summ.mean.dwtokp_hi}{\ensuremath{-}60.2}
\setR{v4.webhtml.summ.mean.dwtokp_lo}{\ensuremath{-}68.1}
\setR{v4.webhtml.summ.mean.failed}{0}
\setR{v4.webhtml.summ.mean.gated}{0.00}
\setR{v4.webhtml.summ.mean.inval}{2.03}
\setR{v4.webhtml.summ.mean.invprop}{2.93}
\setR{v4.webhtml.summ.mean.menu}{0.00}
\setR{v4.webhtml.summ.mean.n}{500}
\setR{v4.webhtml.summ.mean.ni}{no}
\setR{v4.webhtml.summ.mean.parsefail}{0.43}
\setR{v4.webhtml.summ.mean.pholm}{\ensuremath{<}0.001}
\setR{v4.webhtml.summ.mean.pmcn}{\ensuremath{<}0.001}
\setR{v4.webhtml.summ.mean.r1}{0.00}
\setR{v4.webhtml.summ.mean.r2}{0.95}
\setR{v4.webhtml.summ.mean.r3}{1.81}
\setR{v4.webhtml.summ.mean.r4}{0.17}
\setR{v4.webhtml.summ.mean.rcalls}{2.8}
\setR{v4.webhtml.summ.mean.readn}{0.16}
\setR{v4.webhtml.summ.mean.readobs}{0.00}
\setR{v4.webhtml.summ.mean.rerr}{0.00}
\setR{v4.webhtml.summ.mean.rfuzzy}{0.00}
\setR{v4.webhtml.summ.mean.rtok}{9.2}
\setR{v4.webhtml.summ.mean.score}{36.8}
\setR{v4.webhtml.summ.mean.sig}{$^{-}$}
\setR{v4.webhtml.summ.mean.steps}{9.5}
\setR{v4.webhtml.summ.mean.stok}{25.3}
\setR{v4.webhtml.summ.mean.succ}{14.9}
\setR{v4.webhtml.summ.mean.succ_hi}{17.5}
\setR{v4.webhtml.summ.mean.succ_lo}{12.5}
\setR{v4.webhtml.summ.mean.timeout}{41}
\setR{v4.webhtml.summ.mean.tok}{28.5}
\setR{v4.webhtml.summ.mean.utok}{20.6}
\setR{v4.webhtml.summ.mean.wall}{152.9}
\setR{v4.webhtml.summ.mean.wtok}{36.5}
\setR{v4.webhtml.summ.s0.calls}{11.2}
\setR{v4.webhtml.summ.s0.cards}{0.00}
\setR{v4.webhtml.summ.s0.ci}{3.1}
\setR{v4.webhtml.summ.s0.complete}{yes}
\setR{v4.webhtml.summ.s0.ctok}{7.8}
\setR{v4.webhtml.summ.s0.dcallsp}{+30.3}
\setR{v4.webhtml.summ.s0.dcallsp_hi}{+39.6}
\setR{v4.webhtml.summ.s0.dcallsp_lo}{+21.5}
\setR{v4.webhtml.summ.s0.ddtokp}{+28.1}
\setR{v4.webhtml.summ.s0.ddtokp_hi}{+39.5}
\setR{v4.webhtml.summ.s0.ddtokp_lo}{+17.6}
\setR{v4.webhtml.summ.s0.drops}{0.03}
\setR{v4.webhtml.summ.s0.dstepsp}{+40.7}
\setR{v4.webhtml.summ.s0.dstepsp_hi}{+51.0}
\setR{v4.webhtml.summ.s0.dstepsp_lo}{+31.1}
\setR{v4.webhtml.summ.s0.dsucc}{\ensuremath{-}19.8}
\setR{v4.webhtml.summ.s0.dsucc_hi}{\ensuremath{-}15.6}
\setR{v4.webhtml.summ.s0.dsucc_lo}{\ensuremath{-}24.2}
\setR{v4.webhtml.summ.s0.dtok}{0.71}
\setR{v4.webhtml.summ.s0.dtokp}{\ensuremath{-}72.5}
\setR{v4.webhtml.summ.s0.dtokp_hi}{\ensuremath{-}67.5}
\setR{v4.webhtml.summ.s0.dtokp_lo}{\ensuremath{-}76.5}
\setR{v4.webhtml.summ.s0.dutokp}{\ensuremath{-}49.7}
\setR{v4.webhtml.summ.s0.dutokp_hi}{\ensuremath{-}37.7}
\setR{v4.webhtml.summ.s0.dutokp_lo}{\ensuremath{-}59.2}
\setR{v4.webhtml.summ.s0.dwtokp}{\ensuremath{-}64.8}
\setR{v4.webhtml.summ.s0.dwtokp_hi}{\ensuremath{-}59.2}
\setR{v4.webhtml.summ.s0.dwtokp_lo}{\ensuremath{-}69.4}
\setR{v4.webhtml.summ.s0.failed}{0}
\setR{v4.webhtml.summ.s0.gated}{0.00}
\setR{v4.webhtml.summ.s0.inval}{1.93}
\setR{v4.webhtml.summ.s0.invprop}{2.96}
\setR{v4.webhtml.summ.s0.menu}{0.00}
\setR{v4.webhtml.summ.s0.n}{500}
\setR{v4.webhtml.summ.s0.ni}{no}
\setR{v4.webhtml.summ.s0.parsefail}{0.43}
\setR{v4.webhtml.summ.s0.pholm}{\ensuremath{<}0.001}
\setR{v4.webhtml.summ.s0.pmcn}{\ensuremath{<}0.001}
\setR{v4.webhtml.summ.s0.r1}{0.00}
\setR{v4.webhtml.summ.s0.r2}{1.06}
\setR{v4.webhtml.summ.s0.r3}{1.78}
\setR{v4.webhtml.summ.s0.r4}{0.12}
\setR{v4.webhtml.summ.s0.rcalls}{2.9}
\setR{v4.webhtml.summ.s0.readn}{0.15}
\setR{v4.webhtml.summ.s0.readobs}{0.00}
\setR{v4.webhtml.summ.s0.rerr}{0.00}
\setR{v4.webhtml.summ.s0.rfuzzy}{0.00}
\setR{v4.webhtml.summ.s0.rtok}{9.7}
\setR{v4.webhtml.summ.s0.score}{35.2}
\setR{v4.webhtml.summ.s0.sig}{$^{-}$}
\setR{v4.webhtml.summ.s0.steps}{9.6}
\setR{v4.webhtml.summ.s0.stok}{25.5}
\setR{v4.webhtml.summ.s0.succ}{13.6}
\setR{v4.webhtml.summ.s0.succ_hi}{16.8}
\setR{v4.webhtml.summ.s0.succ_lo}{10.6}
\setR{v4.webhtml.summ.s0.timeout}{43}
\setR{v4.webhtml.summ.s0.tok}{28.4}
\setR{v4.webhtml.summ.s0.utok}{20.6}
\setR{v4.webhtml.summ.s0.wall}{197.3}
\setR{v4.webhtml.summ.s0.wtok}{36.5}
\setR{v4.webhtml.summ.s1.calls}{10.8}
\setR{v4.webhtml.summ.s1.cards}{0.00}
\setR{v4.webhtml.summ.s1.ci}{3.3}
\setR{v4.webhtml.summ.s1.complete}{yes}
\setR{v4.webhtml.summ.s1.ctok}{7.9}
\setR{v4.webhtml.summ.s1.dcallsp}{+25.3}
\setR{v4.webhtml.summ.s1.dcallsp_hi}{+34.2}
\setR{v4.webhtml.summ.s1.dcallsp_lo}{+17.3}
\setR{v4.webhtml.summ.s1.ddtokp}{+21.6}
\setR{v4.webhtml.summ.s1.ddtokp_hi}{+32.5}
\setR{v4.webhtml.summ.s1.ddtokp_lo}{+12.2}
\setR{v4.webhtml.summ.s1.drops}{0.07}
\setR{v4.webhtml.summ.s1.dstepsp}{+34.7}
\setR{v4.webhtml.summ.s1.dstepsp_hi}{+44.4}
\setR{v4.webhtml.summ.s1.dstepsp_lo}{+25.9}
\setR{v4.webhtml.summ.s1.dsucc}{\ensuremath{-}16.6}
\setR{v4.webhtml.summ.s1.dsucc_hi}{\ensuremath{-}12.4}
\setR{v4.webhtml.summ.s1.dsucc_lo}{\ensuremath{-}20.8}
\setR{v4.webhtml.summ.s1.dtok}{0.67}
\setR{v4.webhtml.summ.s1.dtokp}{\ensuremath{-}72.5}
\setR{v4.webhtml.summ.s1.dtokp_hi}{\ensuremath{-}67.4}
\setR{v4.webhtml.summ.s1.dtokp_lo}{\ensuremath{-}76.8}
\setR{v4.webhtml.summ.s1.dutokp}{\ensuremath{-}50.3}
\setR{v4.webhtml.summ.s1.dutokp_hi}{\ensuremath{-}39.0}
\setR{v4.webhtml.summ.s1.dutokp_lo}{\ensuremath{-}59.3}
\setR{v4.webhtml.summ.s1.dwtokp}{\ensuremath{-}65.2}
\setR{v4.webhtml.summ.s1.dwtokp_hi}{\ensuremath{-}59.5}
\setR{v4.webhtml.summ.s1.dwtokp_lo}{\ensuremath{-}69.9}
\setR{v4.webhtml.summ.s1.failed}{0}
\setR{v4.webhtml.summ.s1.gated}{0.00}
\setR{v4.webhtml.summ.s1.inval}{1.88}
\setR{v4.webhtml.summ.s1.invprop}{2.69}
\setR{v4.webhtml.summ.s1.menu}{0.00}
\setR{v4.webhtml.summ.s1.n}{500}
\setR{v4.webhtml.summ.s1.ni}{no}
\setR{v4.webhtml.summ.s1.parsefail}{0.39}
\setR{v4.webhtml.summ.s1.pholm}{\ensuremath{<}0.001}
\setR{v4.webhtml.summ.s1.pmcn}{\ensuremath{<}0.001}
\setR{v4.webhtml.summ.s1.r1}{0.00}
\setR{v4.webhtml.summ.s1.r2}{0.88}
\setR{v4.webhtml.summ.s1.r3}{1.68}
\setR{v4.webhtml.summ.s1.r4}{0.13}
\setR{v4.webhtml.summ.s1.rcalls}{2.6}
\setR{v4.webhtml.summ.s1.readn}{0.17}
\setR{v4.webhtml.summ.s1.readobs}{0.00}
\setR{v4.webhtml.summ.s1.rerr}{0.00}
\setR{v4.webhtml.summ.s1.rfuzzy}{0.00}
\setR{v4.webhtml.summ.s1.rtok}{8.6}
\setR{v4.webhtml.summ.s1.score}{40.4}
\setR{v4.webhtml.summ.s1.sig}{$^{-}$}
\setR{v4.webhtml.summ.s1.steps}{9.2}
\setR{v4.webhtml.summ.s1.stok}{25.1}
\setR{v4.webhtml.summ.s1.succ}{16.8}
\setR{v4.webhtml.summ.s1.succ_hi}{20.2}
\setR{v4.webhtml.summ.s1.succ_lo}{13.6}
\setR{v4.webhtml.summ.s1.timeout}{38}
\setR{v4.webhtml.summ.s1.tok}{28.3}
\setR{v4.webhtml.summ.s1.utok}{20.4}
\setR{v4.webhtml.summ.s1.wall}{128.5}
\setR{v4.webhtml.summ.s1.wtok}{36.1}
\setR{v4.webhtml.summ.s2.calls}{11.4}
\setR{v4.webhtml.summ.s2.cards}{0.00}
\setR{v4.webhtml.summ.s2.ci}{3.1}
\setR{v4.webhtml.summ.s2.complete}{yes}
\setR{v4.webhtml.summ.s2.ctok}{8.0}
\setR{v4.webhtml.summ.s2.dcallsp}{+32.6}
\setR{v4.webhtml.summ.s2.dcallsp_hi}{+41.4}
\setR{v4.webhtml.summ.s2.dcallsp_lo}{+24.5}
\setR{v4.webhtml.summ.s2.ddtokp}{+29.9}
\setR{v4.webhtml.summ.s2.ddtokp_hi}{+40.5}
\setR{v4.webhtml.summ.s2.ddtokp_lo}{+19.9}
\setR{v4.webhtml.summ.s2.drops}{0.07}
\setR{v4.webhtml.summ.s2.dstepsp}{+43.3}
\setR{v4.webhtml.summ.s2.dstepsp_hi}{+53.0}
\setR{v4.webhtml.summ.s2.dstepsp_lo}{+34.4}
\setR{v4.webhtml.summ.s2.dsucc}{\ensuremath{-}19.0}
\setR{v4.webhtml.summ.s2.dsucc_hi}{\ensuremath{-}14.8}
\setR{v4.webhtml.summ.s2.dsucc_lo}{\ensuremath{-}23.4}
\setR{v4.webhtml.summ.s2.dtok}{0.72}
\setR{v4.webhtml.summ.s2.dtokp}{\ensuremath{-}72.0}
\setR{v4.webhtml.summ.s2.dtokp_hi}{\ensuremath{-}67.1}
\setR{v4.webhtml.summ.s2.dtokp_lo}{\ensuremath{-}76.1}
\setR{v4.webhtml.summ.s2.dutokp}{\ensuremath{-}49.2}
\setR{v4.webhtml.summ.s2.dutokp_hi}{\ensuremath{-}37.9}
\setR{v4.webhtml.summ.s2.dutokp_lo}{\ensuremath{-}58.1}
\setR{v4.webhtml.summ.s2.dwtokp}{\ensuremath{-}64.4}
\setR{v4.webhtml.summ.s2.dwtokp_hi}{\ensuremath{-}59.1}
\setR{v4.webhtml.summ.s2.dwtokp_lo}{\ensuremath{-}68.9}
\setR{v4.webhtml.summ.s2.failed}{0}
\setR{v4.webhtml.summ.s2.gated}{0.00}
\setR{v4.webhtml.summ.s2.inval}{2.26}
\setR{v4.webhtml.summ.s2.invprop}{3.14}
\setR{v4.webhtml.summ.s2.menu}{0.00}
\setR{v4.webhtml.summ.s2.n}{500}
\setR{v4.webhtml.summ.s2.ni}{no}
\setR{v4.webhtml.summ.s2.parsefail}{0.46}
\setR{v4.webhtml.summ.s2.pholm}{\ensuremath{<}0.001}
\setR{v4.webhtml.summ.s2.pmcn}{\ensuremath{<}0.001}
\setR{v4.webhtml.summ.s2.r1}{0.00}
\setR{v4.webhtml.summ.s2.r2}{0.91}
\setR{v4.webhtml.summ.s2.r3}{1.97}
\setR{v4.webhtml.summ.s2.r4}{0.26}
\setR{v4.webhtml.summ.s2.rcalls}{3.0}
\setR{v4.webhtml.summ.s2.readn}{0.15}
\setR{v4.webhtml.summ.s2.readobs}{0.00}
\setR{v4.webhtml.summ.s2.rerr}{0.00}
\setR{v4.webhtml.summ.s2.rfuzzy}{0.00}
\setR{v4.webhtml.summ.s2.rtok}{9.5}
\setR{v4.webhtml.summ.s2.score}{34.7}
\setR{v4.webhtml.summ.s2.sig}{$^{-}$}
\setR{v4.webhtml.summ.s2.steps}{9.8}
\setR{v4.webhtml.summ.s2.stok}{25.2}
\setR{v4.webhtml.summ.s2.succ}{14.4}
\setR{v4.webhtml.summ.s2.succ_hi}{17.6}
\setR{v4.webhtml.summ.s2.succ_lo}{11.4}
\setR{v4.webhtml.summ.s2.timeout}{44}
\setR{v4.webhtml.summ.s2.tok}{28.9}
\setR{v4.webhtml.summ.s2.utok}{20.8}
\setR{v4.webhtml.summ.s2.wall}{133.0}
\setR{v4.webhtml.summ.s2.wtok}{36.9}
\setR{v4.webhtml.thresh.lat.cachehit}{80}
\setR{v4.webhtml.thresh.lat.decode}{1041}
\setR{v4.webhtml.thresh.lat.env}{21}
\setR{v4.webhtml.thresh.lat.latcalls}{7.4}
\setR{v4.webhtml.thresh.lat.latn}{20}
\setR{v4.webhtml.thresh.lat.latp50}{4.9}
\setR{v4.webhtml.thresh.lat.latp95}{19.7}
\setR{v4.webhtml.thresh.lat.latsteps}{113}
\setR{v4.webhtml.thresh.lat.latsucc}{45}
\setR{v4.webhtml.thresh.lat.latx}{0.88}
\setR{v4.webhtml.thresh.lat.mem}{33.1}
\setR{v4.webhtml.thresh.lat.other}{78}
\setR{v4.webhtml.thresh.lat.prefill}{228}
\setR{v4.webhtml.thresh.lat.reader}{149}
\setR{v4.webhtml.thresh.lat.stepp50}{1.29}
\setR{v4.webhtml.thresh.lat.stepp95}{2.95}
\setR{v4.webhtml.thresh.mean.calls}{7.7}
\setR{v4.webhtml.thresh.mean.cards}{2.69}
\setR{v4.webhtml.thresh.mean.ci}{3.9}
\setR{v4.webhtml.thresh.mean.complete}{yes}
\setR{v4.webhtml.thresh.mean.ctok}{5.6}
\setR{v4.webhtml.thresh.mean.dcallsp}{\ensuremath{-}11.4}
\setR{v4.webhtml.thresh.mean.dcallsp_hi}{\ensuremath{-}6.7}
\setR{v4.webhtml.thresh.mean.dcallsp_lo}{\ensuremath{-}15.6}
\setR{v4.webhtml.thresh.mean.ddtokp}{\ensuremath{-}15.2}
\setR{v4.webhtml.thresh.mean.ddtokp_hi}{\ensuremath{-}9.8}
\setR{v4.webhtml.thresh.mean.ddtokp_lo}{\ensuremath{-}20.3}
\setR{v4.webhtml.thresh.mean.drops}{0.08}
\setR{v4.webhtml.thresh.mean.dstepsp}{\ensuremath{-}9.2}
\setR{v4.webhtml.thresh.mean.dstepsp_hi}{\ensuremath{-}4.3}
\setR{v4.webhtml.thresh.mean.dstepsp_lo}{\ensuremath{-}13.9}
\setR{v4.webhtml.thresh.mean.dsucc}{+5.2}
\setR{v4.webhtml.thresh.mean.dsucc_hi}{+8.2}
\setR{v4.webhtml.thresh.mean.dsucc_lo}{+2.2}
\setR{v4.webhtml.thresh.mean.dtok}{0.47}
\setR{v4.webhtml.thresh.mean.dtokp}{\ensuremath{-}55.6}
\setR{v4.webhtml.thresh.mean.dtokp_hi}{\ensuremath{-}50.2}
\setR{v4.webhtml.thresh.mean.dtokp_lo}{\ensuremath{-}60.6}
\setR{v4.webhtml.thresh.mean.dutokp}{\ensuremath{-}41.6}
\setR{v4.webhtml.thresh.mean.dutokp_hi}{\ensuremath{-}33.7}
\setR{v4.webhtml.thresh.mean.dutokp_lo}{\ensuremath{-}48.7}
\setR{v4.webhtml.thresh.mean.dwtokp}{\ensuremath{-}51.0}
\setR{v4.webhtml.thresh.mean.dwtokp_hi}{\ensuremath{-}45.2}
\setR{v4.webhtml.thresh.mean.dwtokp_lo}{\ensuremath{-}56.2}
\setR{v4.webhtml.thresh.mean.failed}{0}
\setR{v4.webhtml.thresh.mean.gated}{4.74}
\setR{v4.webhtml.thresh.mean.inval}{0.70}
\setR{v4.webhtml.thresh.mean.invprop}{1.04}
\setR{v4.webhtml.thresh.mean.menu}{0.00}
\setR{v4.webhtml.thresh.mean.n}{500}
\setR{v4.webhtml.thresh.mean.ni}{yes}
\setR{v4.webhtml.thresh.mean.parsefail}{0.40}
\setR{v4.webhtml.thresh.mean.pholm}{0.022}
\setR{v4.webhtml.thresh.mean.pmcn}{0.002}
\setR{v4.webhtml.thresh.mean.r1}{0.00}
\setR{v4.webhtml.thresh.mean.r2}{0.37}
\setR{v4.webhtml.thresh.mean.r3}{0.47}
\setR{v4.webhtml.thresh.mean.r4}{0.20}
\setR{v4.webhtml.thresh.mean.rcalls}{5.7}
\setR{v4.webhtml.thresh.mean.read}{43}
\setR{v4.webhtml.thresh.mean.readn}{0.02}
\setR{v4.webhtml.thresh.mean.readobs}{2.05}
\setR{v4.webhtml.thresh.mean.rerr}{0.00}
\setR{v4.webhtml.thresh.mean.rfuzzy}{0.00}
\setR{v4.webhtml.thresh.mean.rtok}{21.7}
\setR{v4.webhtml.thresh.mean.score}{63.3}
\setR{v4.webhtml.thresh.mean.sig}{$^{+}$}
\setR{v4.webhtml.thresh.mean.steps}{6.2}
\setR{v4.webhtml.thresh.mean.stok}{0.0}
\setR{v4.webhtml.thresh.mean.succ}{39.2}
\setR{v4.webhtml.thresh.mean.succ_hi}{43.2}
\setR{v4.webhtml.thresh.mean.succ_lo}{35.3}
\setR{v4.webhtml.thresh.mean.timeout}{13}
\setR{v4.webhtml.thresh.mean.tok}{45.3}
\setR{v4.webhtml.thresh.mean.utok}{39.7}
\setR{v4.webhtml.thresh.mean.wall}{228.4}
\setR{v4.webhtml.thresh.mean.wtok}{50.3}
\setR{v4.webhtml.thresh.s0.calls}{7.8}
\setR{v4.webhtml.thresh.s0.cards}{2.78}
\setR{v4.webhtml.thresh.s0.ci}{4.2}
\setR{v4.webhtml.thresh.s0.complete}{yes}
\setR{v4.webhtml.thresh.s0.ctok}{9.1}
\setR{v4.webhtml.thresh.s0.dcallsp}{\ensuremath{-}9.7}
\setR{v4.webhtml.thresh.s0.dcallsp_hi}{\ensuremath{-}3.7}
\setR{v4.webhtml.thresh.s0.dcallsp_lo}{\ensuremath{-}15.2}
\setR{v4.webhtml.thresh.s0.ddtokp}{\ensuremath{-}14.0}
\setR{v4.webhtml.thresh.s0.ddtokp_hi}{\ensuremath{-}6.8}
\setR{v4.webhtml.thresh.s0.ddtokp_lo}{\ensuremath{-}20.6}
\setR{v4.webhtml.thresh.s0.drops}{0.08}
\setR{v4.webhtml.thresh.s0.dstepsp}{\ensuremath{-}7.7}
\setR{v4.webhtml.thresh.s0.dstepsp_hi}{\ensuremath{-}1.3}
\setR{v4.webhtml.thresh.s0.dstepsp_lo}{\ensuremath{-}13.5}
\setR{v4.webhtml.thresh.s0.dsucc}{+4.4}
\setR{v4.webhtml.thresh.s0.dsucc_hi}{+8.2}
\setR{v4.webhtml.thresh.s0.dsucc_lo}{+0.6}
\setR{v4.webhtml.thresh.s0.dtok}{0.47}
\setR{v4.webhtml.thresh.s0.dtokp}{\ensuremath{-}54.6}
\setR{v4.webhtml.thresh.s0.dtokp_hi}{\ensuremath{-}47.4}
\setR{v4.webhtml.thresh.s0.dtokp_lo}{\ensuremath{-}60.9}
\setR{v4.webhtml.thresh.s0.dutokp}{\ensuremath{-}7.9}
\setR{v4.webhtml.thresh.s0.dutokp_hi}{+11.5}
\setR{v4.webhtml.thresh.s0.dutokp_lo}{\ensuremath{-}24.3}
\setR{v4.webhtml.thresh.s0.dwtokp}{\ensuremath{-}49.8}
\setR{v4.webhtml.thresh.s0.dwtokp_hi}{\ensuremath{-}42.1}
\setR{v4.webhtml.thresh.s0.dwtokp_lo}{\ensuremath{-}56.5}
\setR{v4.webhtml.thresh.s0.failed}{0}
\setR{v4.webhtml.thresh.s0.gated}{4.85}
\setR{v4.webhtml.thresh.s0.inval}{0.71}
\setR{v4.webhtml.thresh.s0.invprop}{1.00}
\setR{v4.webhtml.thresh.s0.menu}{0.00}
\setR{v4.webhtml.thresh.s0.n}{500}
\setR{v4.webhtml.thresh.s0.ni}{yes}
\setR{v4.webhtml.thresh.s0.parsefail}{0.43}
\setR{v4.webhtml.thresh.s0.pholm}{0.033}
\setR{v4.webhtml.thresh.s0.pmcn}{0.033}
\setR{v4.webhtml.thresh.s0.r1}{0.00}
\setR{v4.webhtml.thresh.s0.r2}{0.33}
\setR{v4.webhtml.thresh.s0.r3}{0.50}
\setR{v4.webhtml.thresh.s0.r4}{0.17}
\setR{v4.webhtml.thresh.s0.rcalls}{5.7}
\setR{v4.webhtml.thresh.s0.read}{43}
\setR{v4.webhtml.thresh.s0.readn}{0.02}
\setR{v4.webhtml.thresh.s0.readobs}{2.06}
\setR{v4.webhtml.thresh.s0.rerr}{0.00}
\setR{v4.webhtml.thresh.s0.rfuzzy}{0.00}
\setR{v4.webhtml.thresh.s0.rtok}{22.4}
\setR{v4.webhtml.thresh.s0.score}{62.1}
\setR{v4.webhtml.thresh.s0.sig}{$^{+}$}
\setR{v4.webhtml.thresh.s0.steps}{6.3}
\setR{v4.webhtml.thresh.s0.stok}{0.0}
\setR{v4.webhtml.thresh.s0.succ}{37.8}
\setR{v4.webhtml.thresh.s0.succ_hi}{42.0}
\setR{v4.webhtml.thresh.s0.succ_lo}{33.6}
\setR{v4.webhtml.thresh.s0.timeout}{14}
\setR{v4.webhtml.thresh.s0.tok}{46.8}
\setR{v4.webhtml.thresh.s0.utok}{37.8}
\setR{v4.webhtml.thresh.s0.wall}{127.1}
\setR{v4.webhtml.thresh.s0.wtok}{52.0}
\setR{v4.webhtml.thresh.s1.calls}{7.7}
\setR{v4.webhtml.thresh.s1.cards}{2.66}
\setR{v4.webhtml.thresh.s1.ci}{4.3}
\setR{v4.webhtml.thresh.s1.complete}{yes}
\setR{v4.webhtml.thresh.s1.ctok}{3.9}
\setR{v4.webhtml.thresh.s1.dcallsp}{\ensuremath{-}10.9}
\setR{v4.webhtml.thresh.s1.dcallsp_hi}{\ensuremath{-}5.3}
\setR{v4.webhtml.thresh.s1.dcallsp_lo}{\ensuremath{-}16.1}
\setR{v4.webhtml.thresh.s1.ddtokp}{\ensuremath{-}15.5}
\setR{v4.webhtml.thresh.s1.ddtokp_hi}{\ensuremath{-}8.7}
\setR{v4.webhtml.thresh.s1.ddtokp_lo}{\ensuremath{-}21.8}
\setR{v4.webhtml.thresh.s1.drops}{0.07}
\setR{v4.webhtml.thresh.s1.dstepsp}{\ensuremath{-}9.0}
\setR{v4.webhtml.thresh.s1.dstepsp_hi}{\ensuremath{-}3.0}
\setR{v4.webhtml.thresh.s1.dstepsp_lo}{\ensuremath{-}14.7}
\setR{v4.webhtml.thresh.s1.dsucc}{+6.0}
\setR{v4.webhtml.thresh.s1.dsucc_hi}{+10.0}
\setR{v4.webhtml.thresh.s1.dsucc_lo}{+2.0}
\setR{v4.webhtml.thresh.s1.dtok}{0.47}
\setR{v4.webhtml.thresh.s1.dtokp}{\ensuremath{-}57.0}
\setR{v4.webhtml.thresh.s1.dtokp_hi}{\ensuremath{-}50.6}
\setR{v4.webhtml.thresh.s1.dtokp_lo}{\ensuremath{-}62.8}
\setR{v4.webhtml.thresh.s1.dutokp}{\ensuremath{-}1.6}
\setR{v4.webhtml.thresh.s1.dutokp_hi}{+17.0}
\setR{v4.webhtml.thresh.s1.dutokp_lo}{\ensuremath{-}17.0}
\setR{v4.webhtml.thresh.s1.dwtokp}{\ensuremath{-}52.5}
\setR{v4.webhtml.thresh.s1.dwtokp_hi}{\ensuremath{-}45.7}
\setR{v4.webhtml.thresh.s1.dwtokp_lo}{\ensuremath{-}58.6}
\setR{v4.webhtml.thresh.s1.failed}{0}
\setR{v4.webhtml.thresh.s1.gated}{4.68}
\setR{v4.webhtml.thresh.s1.inval}{0.73}
\setR{v4.webhtml.thresh.s1.invprop}{1.01}
\setR{v4.webhtml.thresh.s1.menu}{0.00}
\setR{v4.webhtml.thresh.s1.n}{500}
\setR{v4.webhtml.thresh.s1.ni}{yes}
\setR{v4.webhtml.thresh.s1.parsefail}{0.42}
\setR{v4.webhtml.thresh.s1.pholm}{0.004}
\setR{v4.webhtml.thresh.s1.pmcn}{0.004}
\setR{v4.webhtml.thresh.s1.r1}{0.00}
\setR{v4.webhtml.thresh.s1.r2}{0.35}
\setR{v4.webhtml.thresh.s1.r3}{0.47}
\setR{v4.webhtml.thresh.s1.r4}{0.19}
\setR{v4.webhtml.thresh.s1.rcalls}{5.6}
\setR{v4.webhtml.thresh.s1.read}{43}
\setR{v4.webhtml.thresh.s1.readn}{0.01}
\setR{v4.webhtml.thresh.s1.readobs}{2.02}
\setR{v4.webhtml.thresh.s1.rerr}{0.00}
\setR{v4.webhtml.thresh.s1.rfuzzy}{0.00}
\setR{v4.webhtml.thresh.s1.rtok}{21.3}
\setR{v4.webhtml.thresh.s1.score}{64.2}
\setR{v4.webhtml.thresh.s1.sig}{$^{+}$}
\setR{v4.webhtml.thresh.s1.steps}{6.2}
\setR{v4.webhtml.thresh.s1.stok}{0.0}
\setR{v4.webhtml.thresh.s1.succ}{39.4}
\setR{v4.webhtml.thresh.s1.succ_hi}{43.8}
\setR{v4.webhtml.thresh.s1.succ_lo}{35.2}
\setR{v4.webhtml.thresh.s1.timeout}{12}
\setR{v4.webhtml.thresh.s1.tok}{44.3}
\setR{v4.webhtml.thresh.s1.utok}{40.4}
\setR{v4.webhtml.thresh.s1.wall}{311.5}
\setR{v4.webhtml.thresh.s1.wtok}{49.2}
\setR{v4.webhtml.thresh.s2.calls}{7.5}
\setR{v4.webhtml.thresh.s2.cards}{2.64}
\setR{v4.webhtml.thresh.s2.ci}{4.3}
\setR{v4.webhtml.thresh.s2.complete}{yes}
\setR{v4.webhtml.thresh.s2.ctok}{3.7}
\setR{v4.webhtml.thresh.s2.dcallsp}{\ensuremath{-}12.1}
\setR{v4.webhtml.thresh.s2.dcallsp_hi}{\ensuremath{-}6.4}
\setR{v4.webhtml.thresh.s2.dcallsp_lo}{\ensuremath{-}17.5}
\setR{v4.webhtml.thresh.s2.ddtokp}{\ensuremath{-}15.3}
\setR{v4.webhtml.thresh.s2.ddtokp_hi}{\ensuremath{-}8.1}
\setR{v4.webhtml.thresh.s2.ddtokp_lo}{\ensuremath{-}21.8}
\setR{v4.webhtml.thresh.s2.drops}{0.09}
\setR{v4.webhtml.thresh.s2.dstepsp}{\ensuremath{-}9.6}
\setR{v4.webhtml.thresh.s2.dstepsp_hi}{\ensuremath{-}3.5}
\setR{v4.webhtml.thresh.s2.dstepsp_lo}{\ensuremath{-}15.4}
\setR{v4.webhtml.thresh.s2.dsucc}{+7.0}
\setR{v4.webhtml.thresh.s2.dsucc_hi}{+10.8}
\setR{v4.webhtml.thresh.s2.dsucc_lo}{+3.2}
\setR{v4.webhtml.thresh.s2.dtok}{0.47}
\setR{v4.webhtml.thresh.s2.dtokp}{\ensuremath{-}56.6}
\setR{v4.webhtml.thresh.s2.dtokp_hi}{\ensuremath{-}49.9}
\setR{v4.webhtml.thresh.s2.dtokp_lo}{\ensuremath{-}62.5}
\setR{v4.webhtml.thresh.s2.dutokp}{+0.2}
\setR{v4.webhtml.thresh.s2.dutokp_hi}{+19.5}
\setR{v4.webhtml.thresh.s2.dutokp_lo}{\ensuremath{-}15.9}
\setR{v4.webhtml.thresh.s2.dwtokp}{\ensuremath{-}52.0}
\setR{v4.webhtml.thresh.s2.dwtokp_hi}{\ensuremath{-}45.0}
\setR{v4.webhtml.thresh.s2.dwtokp_lo}{\ensuremath{-}58.3}
\setR{v4.webhtml.thresh.s2.failed}{0}
\setR{v4.webhtml.thresh.s2.gated}{4.70}
\setR{v4.webhtml.thresh.s2.inval}{0.66}
\setR{v4.webhtml.thresh.s2.invprop}{1.10}
\setR{v4.webhtml.thresh.s2.menu}{0.00}
\setR{v4.webhtml.thresh.s2.n}{500}
\setR{v4.webhtml.thresh.s2.ni}{yes}
\setR{v4.webhtml.thresh.s2.parsefail}{0.36}
\setR{v4.webhtml.thresh.s2.pholm}{\ensuremath{<}0.001}
\setR{v4.webhtml.thresh.s2.pmcn}{\ensuremath{<}0.001}
\setR{v4.webhtml.thresh.s2.r1}{0.00}
\setR{v4.webhtml.thresh.s2.r2}{0.44}
\setR{v4.webhtml.thresh.s2.r3}{0.43}
\setR{v4.webhtml.thresh.s2.r4}{0.23}
\setR{v4.webhtml.thresh.s2.rcalls}{5.7}
\setR{v4.webhtml.thresh.s2.read}{44}
\setR{v4.webhtml.thresh.s2.readn}{0.01}
\setR{v4.webhtml.thresh.s2.readobs}{2.06}
\setR{v4.webhtml.thresh.s2.rerr}{0.00}
\setR{v4.webhtml.thresh.s2.rfuzzy}{0.00}
\setR{v4.webhtml.thresh.s2.rtok}{21.3}
\setR{v4.webhtml.thresh.s2.score}{63.7}
\setR{v4.webhtml.thresh.s2.sig}{$^{+}$}
\setR{v4.webhtml.thresh.s2.steps}{6.2}
\setR{v4.webhtml.thresh.s2.stok}{0.0}
\setR{v4.webhtml.thresh.s2.succ}{40.4}
\setR{v4.webhtml.thresh.s2.succ_hi}{44.8}
\setR{v4.webhtml.thresh.s2.succ_lo}{36.2}
\setR{v4.webhtml.thresh.s2.timeout}{12}
\setR{v4.webhtml.thresh.s2.tok}{44.8}
\setR{v4.webhtml.thresh.s2.utok}{41.1}
\setR{v4.webhtml.thresh.s2.wall}{246.7}
\setR{v4.webhtml.thresh.s2.wtok}{49.7}
\setR{v4.webhtml.thresh_vs_itr.s0.dcallsp}{+3.2}
\setR{v4.webhtml.thresh_vs_itr.s0.dcallsp_hi}{+8.4}
\setR{v4.webhtml.thresh_vs_itr.s0.dcallsp_lo}{\ensuremath{-}1.8}
\setR{v4.webhtml.thresh_vs_itr.s0.dsucc}{\ensuremath{-}2.6}
\setR{v4.webhtml.thresh_vs_itr.s0.dsucc_hi}{+0.6}
\setR{v4.webhtml.thresh_vs_itr.s0.dsucc_lo}{\ensuremath{-}5.8}
\setR{v4.webhtml.thresh_vs_itr.s0.dtokp}{\ensuremath{-}15.9}
\setR{v4.webhtml.thresh_vs_itr.s0.dtokp_hi}{\ensuremath{-}4.4}
\setR{v4.webhtml.thresh_vs_itr.s0.dtokp_lo}{\ensuremath{-}26.5}
\setR{v4.webhtml.thresh_vs_itr.s0.n}{500}
\setR{v4.webhtml.thresh_vs_itr.s0.nsucc}{189}
\setR{v4.webhtml.thresh_vs_itr.s0.nsucc_itr}{202}
\setR{v4.webhtml.thresh_vs_itr.s0.read}{43}
\setR{v4.webtext.full.s0.calls}{10.3}
\setR{v4.webtext.full.s0.cards}{0.00}
\setR{v4.webtext.full.s0.ci}{3.8}
\setR{v4.webtext.full.s0.complete}{yes}
\setR{v4.webtext.full.s0.ctok}{7.9}
\setR{v4.webtext.full.s0.drops}{0.00}
\setR{v4.webtext.full.s0.dtok}{0.67}
\setR{v4.webtext.full.s0.failed}{0}
\setR{v4.webtext.full.s0.gated}{0.00}
\setR{v4.webtext.full.s0.inval}{3.68}
\setR{v4.webtext.full.s0.invprop}{0.00}
\setR{v4.webtext.full.s0.menu}{0.00}
\setR{v4.webtext.full.s0.n}{500}
\setR{v4.webtext.full.s0.parsefail}{0.67}
\setR{v4.webtext.full.s0.r1}{0.00}
\setR{v4.webtext.full.s0.r2}{0.00}
\setR{v4.webtext.full.s0.r3}{0.00}
\setR{v4.webtext.full.s0.r4}{0.00}
\setR{v4.webtext.full.s0.rcalls}{0.0}
\setR{v4.webtext.full.s0.readn}{0.01}
\setR{v4.webtext.full.s0.readobs}{0.00}
\setR{v4.webtext.full.s0.rerr}{0.00}
\setR{v4.webtext.full.s0.rfuzzy}{0.00}
\setR{v4.webtext.full.s0.rtok}{0.0}
\setR{v4.webtext.full.s0.score}{44.9}
\setR{v4.webtext.full.s0.steps}{8.6}
\setR{v4.webtext.full.s0.stok}{0.0}
\setR{v4.webtext.full.s0.succ}{26.2}
\setR{v4.webtext.full.s0.succ_hi}{30.0}
\setR{v4.webtext.full.s0.succ_lo}{22.4}
\setR{v4.webtext.full.s0.timeout}{37}
\setR{v4.webtext.full.s0.tok}{24.0}
\setR{v4.webtext.full.s0.utok}{16.0}
\setR{v4.webtext.full.s0.wall}{81.9}
\setR{v4.webtext.full.s0.wtok}{24.7}
\setR{v4.webtext.vsfull.s0.dcallsp}{\ensuremath{-}16.3}
\setR{v4.webtext.vsfull.s0.dcallsp_hi}{\ensuremath{-}11.4}
\setR{v4.webtext.vsfull.s0.dcallsp_lo}{\ensuremath{-}21.0}
\setR{v4.webtext.vsfull.s0.dscore}{+11.5}
\setR{v4.webtext.vsfull.s0.dscore_hi}{+15.1}
\setR{v4.webtext.vsfull.s0.dscore_lo}{+8.1}
\setR{v4.webtext.vsfull.s0.dsucc}{+7.2}
\setR{v4.webtext.vsfull.s0.dsucc_hi}{+11.0}
\setR{v4.webtext.vsfull.s0.dsucc_lo}{+3.4}
\setR{v4.webtext.vsfull.s0.dtokp}{+329.8}
\setR{v4.webtext.vsfull.s0.dtokp_hi}{+373.3}
\setR{v4.webtext.vsfull.s0.dtokp_lo}{+288.2}
\setR{v4.webtext.vsfull.s0.n}{500}
\setR{v4.webtext.vsfull.s0.succ}{33.4}
\setR{v4.webtext.vsfull.s0.succ_text}{26.2}
\setR{v4.webtext.vsitr.s0.dcallsp}{\ensuremath{-}26.7}
\setR{v4.webtext.vsitr.s0.dcallsp_hi}{\ensuremath{-}22.4}
\setR{v4.webtext.vsitr.s0.dcallsp_lo}{\ensuremath{-}30.8}
\setR{v4.webtext.vsitr.s0.dscore}{+19.3}
\setR{v4.webtext.vsitr.s0.dscore_hi}{+23.2}
\setR{v4.webtext.vsitr.s0.dscore_lo}{+15.5}
\setR{v4.webtext.vsitr.s0.dsucc}{+14.2}
\setR{v4.webtext.vsitr.s0.dsucc_hi}{+18.4}
\setR{v4.webtext.vsitr.s0.dsucc_lo}{+10.0}
\setR{v4.webtext.vsitr.s0.dtokp}{+132.3}
\setR{v4.webtext.vsitr.s0.dtokp_hi}{+163.8}
\setR{v4.webtext.vsitr.s0.dtokp_lo}{+103.3}
\setR{v4.webtext.vsitr.s0.n}{500}
\setR{v4.webtext.vsitr.s0.succ}{40.4}
\setR{v4.webtext.vsitr.s0.succ_text}{26.2}

\setcopyright{none}
\acmYear{2027}
\acmConference[26th AAMAS]{26th International Conference on Autonomous Agents and Multiagent Systems}{3--7 May 2027}{Hanoi, Vietnam}{}
\submissionType{Accepted for publication in Findings of AAMAS 2027}
\subtitle{}
\title[Interrogate, Then Read]{Interrogate, Then Read: Selective Observation Access for LLM Agents}

\author{BHVSP Subrahmanyam}
\affiliation{%
  \department{MU-VT Interdisciplinary Advanced Research Centre for Transformative Technologies}
  \institution{Mahindra University}
  \city{Hyderabad}
  \country{India}}

\author{SaiAnkit Shankar}
\affiliation{%
  \department{Department of Computer Science and Engineering}
  \institution{Mahindra University}
  \city{Hyderabad}
  \country{India}}

\author{Neeraj Choudhary}
\affiliation{%
  \department{Department of Computer Science and Engineering}
  \institution{Mahindra University}
  \city{Hyderabad}
  \country{India}}

\begin{abstract}
LLM agents often read an entire tool output to make a single next-action decision, even when most of it is irrelevant. In \emph{Interrogate, Then Read} (ITR), the agent first sees a handle for the observation and asks a small set of typed questions about it. An open-weight System~1 decision model reads the observation and returns answer probabilities. A lightweight controller uses these probabilities, observation length and, in one variant, action uncertainty to estimate whether reading the full text is worth its cost. We train the controller on paired decisions made with and without full observations. On web shopping, clinical records and a science simulator, we compare task completion, input tokens, and end-to-end latency against full reading, fixed confidence thresholds, and short summaries. The study examines when typed interrogation saves context and when errors in the System~1 model make direct reading necessary. Code is available at \url{https://github.com/dr-pandit-69/interrogate-then-read}.
\end{abstract}


\begin{document}

\pagestyle{plain}
\maketitle
\setlength{\parskip}{0.6\baselineskip plus 2pt}

\section{Introduction}
\label{sec:intro}
LLM agents struggle with long contexts. They read every tool output in full before choosing their next action~\cite{yao2023react}, and many tool outputs are long and machine-formatted: a product page in raw HTML runs to thousands of tokens~\cite{yao2022webshop}, a query to an electronic health record returns up to about 10,000 tokens of codes and metadata~\cite{jiang2025medagentbench}, and a simulated room lists every object it contains~\cite{wang2022scienceworld}. The next action usually depends on only a few items in that text, yet the agent pays for all of it, again at every later step that keeps it in the history, and long contexts can make its decisions worse~\cite{liu2024lost}.

\begin{figure*}[t]
\centering
\includegraphics[width=\textwidth]{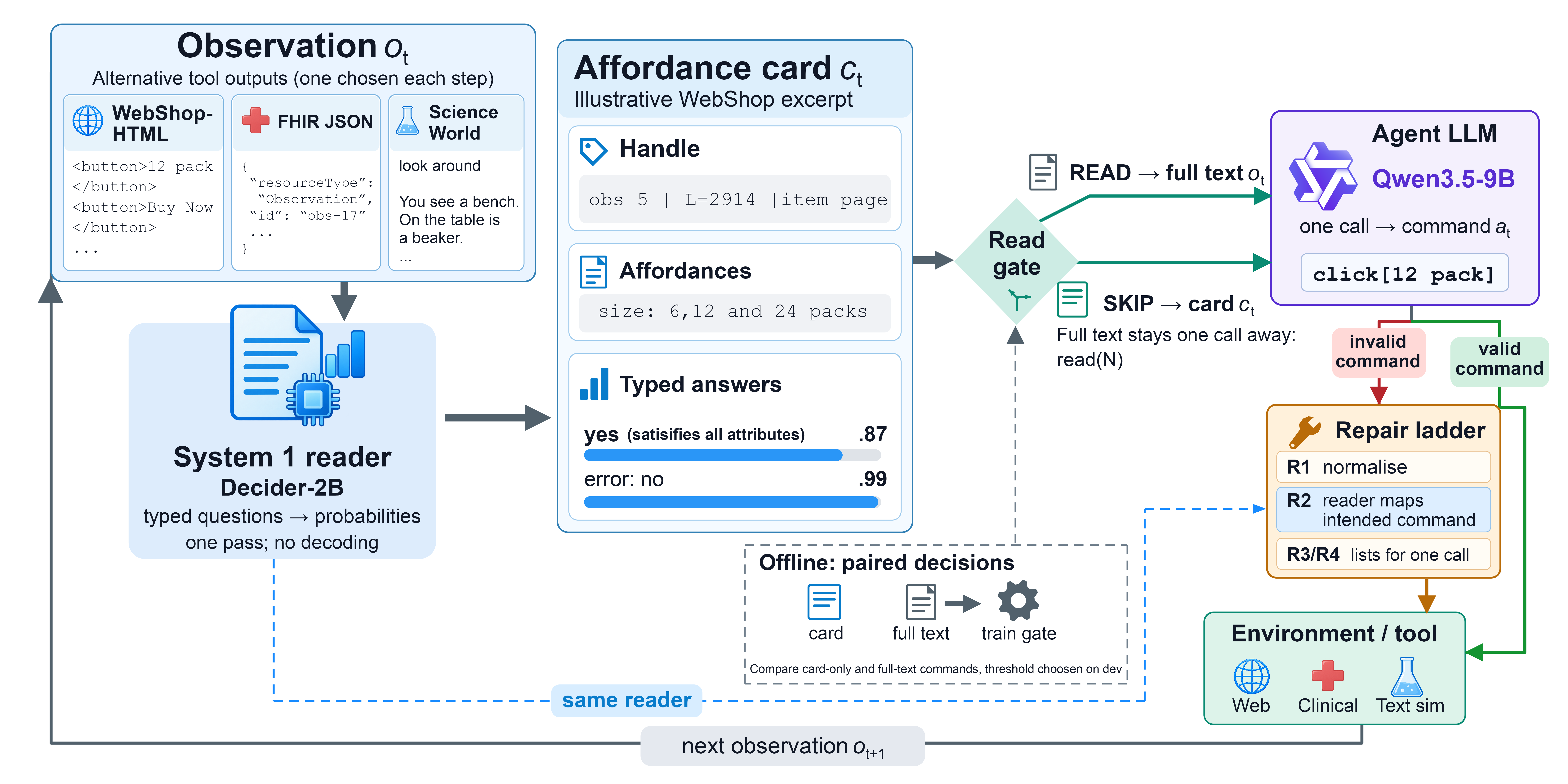}
\caption{Overview of Interrogate, Then Read (\method).}
\Description{Flow diagram. An observation (a WebShop HTML page, a FHIR JSON response or a ScienceWorld room) goes to a System 1 reader, Decider-2B, which answers typed questions in one pass and produces an affordance card with a handle, affordances copied from the observation, and typed answers with probabilities. A read gate sends either the full text or only the card to the agent LLM, Qwen3.5-9B, which makes one call and issues a command; the full text of a skipped observation stays one call away through read(N). An invalid command goes through a repair ladder (R1 normalise, R2 the reader maps it to the intended command, R3 and R4 lists for one call); valid commands go to the environment, which returns the next observation. A dashed offline box shows that paired decisions, card versus full text, train the gate and that its threshold is chosen on development episodes.}
\label{fig:overview}
\end{figure*}

Existing approaches shrink what the agent reads: they mask or summarize past observations~\cite{lindenbauer2025complexity}, compress prompts token by token~\cite{jiang2023llmlingua,pan2024llmlingua2}, learn compression guidelines~\cite{kang2025acon}, prune web pages with a small model~\cite{deng2023mind2web,lee2025lcow}, or train the agent to skip redundant observations~\cite{ning2026agentomit} (Section~\ref{sec:related}). Most of them commit to one reduced view, so a detail that a later decision needs can be lost for good.

Yet the value of reading varies from one observation to the next: in our experiments, short previews alone match full reading when the next action depends on a few specific items, such as product options, but fail when the agent must track the state of a simulator. Reading the full text pays off only when it could change what the agent does next~\cite{howard1966information,russell1991principles}.

Addressing these gaps, we introduce \emph{Interrogate, Then Read} (\method), which lets the agent decide, for each observation, whether to read it (Figure~\ref{fig:overview}). Instead of the full text, the agent first sees an \emph{affordance card}: a short handle, exact copies of the items it can act on, such as buttons, product options or record fields, and the answers of a small System~1 decision model, the \emph{reader}, to a few typed questions, returned as probabilities in one forward pass~\cite{almeida2026jev,decisionindex2026}. A lightweight gate, trained on paired decisions made with and without the full text, uses these answers to choose which observations the agent reads in full. The agent can still read any observation later with one call, and the reader also repairs commands that fail.

On web shopping, \method raises the success of every agent we test, and for the main agent it does so with about half the input tokens; on clinical records and a science simulator, it saves context without a significant loss of success. Our contributions are:
\begin{itemize}
  \item We frame observation access as a value-of-information decision, learn it from paired decisions, and derive when interrogating an observation pays off.
  \item We propose \method, which combines affordance cards, a learned read gate and command repair; it works with any agent and any reader that returns typed probabilities, without training the agent.
  \item We show, in a controlled study on three benchmarks with five agents and five readers, that the cards carry most of the gain, that reading remains necessary when the agent must track state, and that a separate small reader is cheaper than letting the agent answer the card questions itself.
\end{itemize}

\section{Related Work}
\label{sec:related}
{\sloppy Most work on agent context decides in advance what the agent will see. Some methods shorten the history, by masking or summarizing past observations~\cite{lindenbauer2025complexity} or by keeping a compact learned memory~\cite{zhou2025mem1}. Others shorten each new observation, through learned compression guidelines~\cite{kang2025acon}, compressors or retention scorers trained to preserve the next action~\cite{chen2026coact,zhang2026agora}, or small models or rules that prune tool outputs and web pages~\cite{kovacs2026squeez,wang2026swepruner,deng2023mind2web,yang2025agentoccam,lee2025lcow}; some even train the agent to omit redundant observations~\cite{ning2026agentomit}. Prompt compression drops tokens that a small model deems uninformative~\cite{li2023selectivecontext,jiang2023llmlingua}; its query-aware variants, closest in spirit to interrogation, keep what matters for a given question~\cite{jiang2024longllmlingua,xu2023recomp}. All of these commit to one reduced view, so a detail it drops is lost for good. We instead keep each observation one call away and decide, observation by observation, whether the agent reads it.\par}

Deciding whether to read is an instance of an older question: when is information worth acquiring? It is worth acquiring only if it can change a decision~\cite{howard1966information}, and metareasoning applies the same principle to an agent's own computation~\cite{russell1991principles}. For LLMs, adaptive retrieval decides when to fetch more text~\cite{asai2024selfrag,su2024dragin}, and model cascades decide when to call a larger model~\cite{chen2023frugalgpt}. Reading an observation is a different decision: the text is already at hand, the choice recurs at every step, and its value depends on the agent's next action, so we learn it from paired decisions made with and without the full text.

To question an observation cheaply, we use a System~1 decision model, which returns probabilities for typed questions in one forward pass~\cite{almeida2026jev}; open models of this kind are compared on a public benchmark~\cite{decisionindex2026}. One recent tool already uses such a model to control what an agent sees: winnow replaces low-relevance blocks of a coding agent's tool results with recallable stubs, using fixed thresholds on the model's answers~\cite{dweikat2026winnow}. Decision-Aware Memory Cards instead use LLM judges to compress retrieved context into typed cards ranked by their effect on the next action~\cite{guan2026memorycards}. Neither learns when the agent should read, and savings that leave out the reader's own cost can be overstated several times over~\cite{li2026fastmodels}.

\method brings these threads together. Like the methods above, it shrinks what the agent reads, and like adaptive retrieval, it acquires text only when it is worth its cost. Unlike them, it keeps every observation within reach, learns the read decision from the agent's own paired choices, repairs failed commands with the same reader~\cite{huang2022zeroshot}, and counts both the agent's and the reader's costs.

\section{Problem Formulation}
\label{sec:problem}

We consider an LLM agent that pursues a goal $g$ over at most $T$ steps. At each step $t$, the environment returns a text observation $o_t$ of $L_t$ tokens and, often, a set $\mathcal{A}_t$ of admissible commands; a ReAct-style agent then issues a command $a_t\sim\pi(\cdot\mid g,h_{t-1},o_t)$ from the goal, its history and the observation~\cite{yao2023react}. We keep the policy $\pi$ fixed and change only what it sees.

Before the agent sees an observation in full, an access policy $\mu$ decides, from the information $\mathcal{I}_t$ available at that point, whether the agent reads it in full (\Read) or sees only a short card $c_t$ of $\ell_t<L_t$ tokens (\Skip). Whatever the agent sees stays in its history, and a skipped observation can still be read later. We write $a^R_t$ and $a^S_t$ for the commands the agent would issue from the same history in the two cases. A good access policy keeps the agent nearly as successful as full reading while making its steps cheaper: with task success $R\in\{0,1\}$ and a step cost $C_t$ that counts every agent and reader call, we seek $\min_\mu \mathbb{E}_\mu[\sum_t C_t]$ subject to $\mathbb{E}_\mu[R]\ge\mathbb{E}_{\mathrm{full}}[R]-\varepsilon$. In practice, we measure cost in agent input tokens and apply the tolerance $\varepsilon$ on development episodes (Section~\ref{sec:method}), which guides the choice of an operating point but does not guarantee test success.

When does reading help? Intuitively, only when it would change what the agent does. Let $U^R_t$ and $U^S_t$ be the agent's continuation rewards if it reads or skips from the same history, and let $\VOR_t=\mathbb{E}[U^R_t-U^S_t\mid\mathcal{I}_t]$ be the value of reading. If the choice affects the rest of the episode only through the current command, and $\Delta$ bounds how much the continuation can differ between two commands in the same state, then
\begin{equation}
\VOR_t \;\le\; \Delta\cdot \Pr\!\left[a^R_t\ne a^S_t \mid \mathcal{I}_t\right]
\label{eq:vor}
\end{equation}
(Appendix~A, Proposition~A.1). If the two commands agree, reading changes nothing; if they differ, it gains at most $\Delta$. A changed command is necessary for reading to pay but not sufficient, since it need not be a better one, and text kept in the history can still matter later. Eq.~\eqref{eq:vor} therefore motivates our approach rather than guaranteeing it: the gate estimates the probability of a changed command, $p_t=\Pr[a^R_t\ne a^S_t\mid\phi_t]$, from features $\phi_t$ available before reading, and learns it from paired decisions (Section~\ref{sec:method}).

Interrogation itself is not free: the reader processes every carded observation, so it saves compute only if the agent reads rarely enough. Under a simple cost model, in which compute per token is proportional to parameter count, the read decision comes before the agent acts, and \method and full reading decode the same commands, \method saves combined agent and reader compute on observations of $L$ tokens with cards of $\ell$ tokens iff the fraction $r$ of them that the agent reads, forced reads included, satisfies
\begin{equation}
r \;<\; r^\star \;=\; 1-\frac{\rho\,(L+q)}{(1+H)\,(L-\ell)}
\label{eq:breakeven}
\end{equation}
(Appendix~A, Proposition~A.2, which also covers the decide-then-verify variant). Here $\rho=N_S/N_A$ is the ratio of reader to agent parameters, $q$ counts the reader's tokens besides the observation, and $H$ is the number of later agent calls that re-process the observation without cache reuse ($H=0$ under perfect prefix caching). For our reader and agent, $\rho\approx0.21$ (1.88B and 8.95B text-model parameters). With an illustrative $q=100$ and perfect caching, a median \webhtml page ($L\approx440$, $\ell=110$) gives $r^\star\approx0.66$, and a long \medagent record bundle ($L\approx9{,}900$, $\ell=250$) gives $r^\star\approx0.78$; as observations grow, $r^\star$ approaches $1-\rho$, so interrogation pays most on long observations. Because this model idealizes compute, we report agent input tokens, parameter-weighted token volume and measured latency separately (Table~\ref{tab:costs}).

\section{Interrogate, Then Read}
\label{sec:method}

\method wraps an unmodified agent with three components (Figure~\ref{fig:overview}). Two of them implement the access decision of Section~\ref{sec:problem}: an \emph{affordance card}, which the agent sees when it skips an observation, and a \emph{read gate}, which decides when it sees the full text instead. The third, a \emph{repair ladder}, recovers commands that the environment rejects. The agent still writes a short thought and one command per call and needs no training; Algorithm~\ref{alg:itr} gives one step.

\subsection{Affordance cards}
A card gives the agent what it usually needs to act, without the raw text. It combines what can be copied from the observation with what a small model can judge about it. A short, benchmark-specific extractor copies the \emph{affordances}, the items the agent can act on, exactly as they appear, and adds a \emph{handle} that names the observation (its index, length and type). A System~1 reader $S$ then reads the observation together with the goal and the last command (on \medagent, the task's context line) and, in one forward pass, answers a few \emph{typed questions}, with a probability for every possible answer~\cite{almeida2026jev}. These answers cover what cannot simply be copied, such as whether a product meets the goal or a page shows an error. On a WebShop product page, a card reads (values illustrative):
\begin{quote}\scriptsize\ttfamily\raggedright
[obs 5 | L=2914 | item page] size: 6 pack, 12 pack, 24 pack | satisfies all attributes: yes .87 | error: no .99 | buttons: [Back to Search] [Description] [Buy Now] | price < 30: yes .91
\end{quote}
The bracket is the handle, the option and button lists are affordances, and items such as \texttt{error: no .99} are typed answers.

To be useful, a card must be much shorter than the observation it replaces: on \webhtml and \medagent it is capped at $\min(B, L_t/4)$ tokens ($B=200$ and 250), although its handle is always kept, and on \sciw at 60 tokens. An observation shorter than twice its card gains nothing from one, so the agent simply sees it in full (on \sciw, every observation of up to 58 tokens). Within this budget, what a card holds follows the benchmark (Appendix~C). Web-shopping cards list products, prices, option values and buttons, and track which options are still to be chosen; clinical cards list the record's resources with their key fields, newest first; science-simulator cards need no extractor and hold up to six typed answers about the room.

Skipping an observation never loses it: the observation stays in the history as its card, and the agent can bring back the full text at any time with \texttt{read(N)}. Since cards and read observations are never rewritten in the history, prefix caches stay valid and $H\approx0$ in Eq.~\eqref{eq:breakeven}. Nor is the card tied to one reader: readers plug in through one interface, typed questions in and probabilities out, so they can be swapped without touching the agent; in \bSelf, the agent even answers the questions itself from its own next-token probabilities~\cite{li2026llm2jev}.

\subsection{Read gate}
For each card, a logistic regression $g_\psi$ estimates $\hat p_t\approx\Pr[a^R_t\ne a^S_t]$, the probability from Section~\ref{sec:problem} that the full text would change the agent's command. It uses features $\phi_t$ available before reading: the reader's answer probabilities and entropies, $\log L_t$ and the page or tool type, the steps since the last read, and whether the last command failed or was repaired. If $\hat p_t\ge\theta$, the agent sees $o_t$ in full; otherwise it sees $c_t$.

The gate makes this decision before the agent acts (\emph{read-first}), so every step costs one agent call. A \emph{decide-then-verify} variant also uses the confidence of a command proposed from the card; after a read, only the full-text command runs, but both calls count.

Some reads are clearly needed, and for them the gate is bypassed: on the first observation of an episode, after a failed command that was not repaired, and whenever the reader fails or gives an error a probability above 0.5.

The gate learns from the agent's own choices. At carded states of training or development episodes, never test, we query the agent twice from the same history, once with the card and once with the full text, and label the state $y_t=1$ if the two canonicalized commands differ; the episode then continues with the full-text command. Decoding is greedy, so a change reflects the observation rather than sampling. We collected 209, 216 and 44 pairs on \webhtml, \sciw and \medagent (57\%, 43\% and 25\% of them changed; Appendix~F) and fit the gate with episode-grouped cross-validation. Offline, the gate ranks changed decisions only weakly: its out-of-fold AUROC is 0.54 on \webhtml and below 0.5 on the other two, which an audit traces to episodes with nearly uniform labels, not to a label error (Appendix~F).

Because the offline ranking is weak, we choose the threshold in closed loop. We run read rates of 0\%, about 30\% and about 60\% of carded observations on development episodes and keep the cheapest one whose success stays within tolerance of the better of \bFull and \bFullR: at most one fewer success per 30 episodes and a mean score at most 3 points lower. \bThresh gets the same three candidates on its own score, and \bRand reads at \method's realised rate. On \medagent, where we froze the decide-then-verify variant, the rule chose a read rate of 0, so it acts like read-first mode.

\subsection{Command-repair ladder}
Whatever the agent sees, its command can still fail: small agents often issue commands that the environment does not accept, such as a misspelled option or an action whose prerequisite is missing. When a command is not admissible after canonicalization, \method climbs a ladder:
{\sloppy
\begin{description}
  \item[R1, normalize:] fix case, whitespace, articles, punctuation, number formats and verb aliases; the command runs if exactly one admissible command matches.
  \item[R2, reader repair:] shortlist up to eight admissible commands by word overlap with the failed command and the agent's thought, always including commands whose arguments are a subset of the failed command's, which catches missing prerequisites. The reader picks the one that carries out what the agent intends, with ``none of these'' as an option. The top option runs without an LLM call if its probability is at least 0.7 and it is neither terminal nor irreversible (e.g.\ \texttt{click[Buy Now]}).
  \item[R3, short list:] otherwise, the environment's error message is followed by the eight commands ranked by the reader, and the agent chooses.
  \item[R4, full list:] if the next command also fails, the agent sees the full admissible list (on \sciw, its top 40).
\end{description}
}
The ladder is kept cheap and conservative. The R3 and R4 lists appear only in the next prompt and are then replaced by a short marker, so later calls do not pay for them again; at most one repair runs per step; and the reader never acts on its own initiative: it only repairs or shortens what the agent asked for. Finally, the ladder is switched on for a benchmark only if \bFullR stays within tolerance of \bFull on its development episodes.

\begin{algorithm}[t]
\caption{One \method step in read-first mode.}
\label{alg:itr}
\small
\begin{algorithmic}[1]
\Require goal $g$; history $h$; agent $\pi$; reader $S$; gate $g_\psi$ with threshold $\theta$
\State $o\gets$ tool output;\ $c\gets$ \Call{Card}{$o$} \Comment{one reader pass}
\If{$|o|<2\,|c|$ \textbf{or} a forced read applies \textbf{or} $g_\psi(\phi(c,|o|))\ge\theta$}
  \State $v\gets o$ \Comment{read: the full text}
\Else
  \State $v\gets c$ \Comment{skip: the card}
\EndIf
\State $a\gets\pi(g,h\oplus v)$ \Comment{one agent call}
\If{the ladder is on \textbf{and} $a\notin\mathcal{A}$}
  \State $a\gets$ \Call{Repair}{$a$} \Comment{R1, then R2 via $S$}
\EndIf
\State $h\gets h\oplus(v,a)$;\ execute $a$ \Comment{append to the history}
\end{algorithmic}
\end{algorithm}

\section{Experimental Setup}
\label{sec:setup}
\begin{table*}[t]
\centering
\normalsize
\setlength{\tabcolsep}{4pt}
\caption{What each row of the evaluation isolates.}
\label{tab:baselines}
\begin{tabular}{lp{0.6\textwidth}l}
\toprule
Row & What it isolates & Closest prior work \\
\midrule
\bFull & the reference: every observation is read in full, with no repair & ReAct~\cite{yao2023react} \\
\bSumm & cards versus a short summary of each long observation by a small model & LLM summaries~\cite{lindenbauer2025complexity} \\
\bMask & selective reading versus keeping only the latest observations in full & Complexity Trap~\cite{lindenbauer2025complexity} \\
\bNever & cards alone, so the agent never reads & \\
\bLLMRead & the learned gate versus the agent deciding for itself when to read & Self-RAG~\cite{asai2024selfrag} \\
\bThresh & the learned gate versus a fixed threshold on the lowest answer confidence & winnow~\cite{dweikat2026winnow} \\
\bRand & which observations are read, at the read rate that \method realises & \\
\bFullR & the repair ladder alone, without cards & Huang et al.~\cite{huang2022zeroshot} \\
\methodnoR & the repair ladder inside \method & \\
\bSelf & a separate reader versus the agent answering the card questions itself & LLM-as-Jev~\cite{li2026llm2jev} \\
Four other readers & the size and quality of the reader, on \medagent & Decision Index~\cite{decisionindex2026} \\
Four other agents & the family and size of the agent, on \webhtml and \medagent & \\
\bottomrule
\end{tabular}
\end{table*}

The experiments answer four questions. Q1 asks whether \method keeps the task success of full reading while cutting agent input tokens and latency, and whether the savings grow with observation length. Q2 asks which observations the agent should read, comparing on the same cards the learned gate with a fixed threshold, random reads at the same rate, and the agent deciding for itself. Q3 asks what the repair ladder adds, and Q4 asks who should read: a separate small reader, a larger one, or the agent itself. We fixed the metrics, the tests and the selection rules before any test run of a tuned method (Appendix~I).

Since \method acts on long observations, we chose three benchmarks whose observations are long and machine-formatted. When every observation is short, the length rule shows everything in full and \method reduces to \bFull with the repair ladder.
\begin{itemize}
  \item \webhtml runs \web~\cite{yao2022webshop} in its official raw-HTML observation mode, with 500 test goals and a limit of 15 steps. A goal succeeds when its reward is 1, and we also report the mean score. The median page has about 440 tokens and the 90th percentile about 6,000.
  \item \medagent~\cite{jiang2025medagentbench} has 300 clinician-written tasks in 10 categories over a FHIR server with 100 patient profiles. The agent issues GET and POST requests, sees the raw FHIR JSON after each GET, and answers with FINISH. We split the tasks into 100 development and 200 test tasks, 10 and 20 per category. The benchmark's own grader decides success, and the step limit is 8. The median response has about 200 tokens and the 90th percentile about 9,900.
  \item \sciw~\cite{wang2022scienceworld} contributes 149 test episodes over its 30 tasks, in the easy simplification preset with a limit of 60 steps. An episode succeeds when its score reaches 100, and we also report the mean score. Observations are short, except after \texttt{look around}.
\end{itemize}
Development and test episodes never overlap (Appendix~B).

On all three benchmarks, the agent is Qwen3.5-9B~\cite{qwen2026models}, prompted in the ReAct style~\cite{yao2023react} with thinking mode off and served by vLLM~\cite{kwon2023vllm} with prefix caching on a single 40\,GB A100 GPU, which it shares with the reader, a separate prefill-only process. It writes at most 128 new tokens per call, or 512 on \medagent, whose request bodies are longer. The reader is Decider-2B~\cite{mapika2026decider}, a System~1 decision model with 1.88B parameters. On \medagent we also try four other readers, Decider-4B, Laya~\cite{convai2026laya}, Intern-Decision-4B~\cite{internlm2026decision} and Kev-0.8B~\cite{palmer2026kev}, and let the agent serve as its own reader (\bSelf). On \webhtml and \medagent we further run four other agents with the configuration frozen for the 9B agent: Qwen3.5-4B, Llama~3.1~8B~\cite{grattafiori2024llama3}, Gemma~3~12B~\cite{gemmateam2025gemma3} and Phi-4-mini with 3.8B parameters~\cite{microsoft2025phi4mini}.

We compare \method with the rows of Table~\ref{tab:baselines}, each of which isolates one ingredient. All rows share the agent, the prompts, the step limits and the observation caps. \bMask keeps only the most recent observations in full, the last three on \sciw and the last one elsewhere. \bSumm replaces each observation with a summary of at most 60 tokens, less than a card's budget, written by Qwen3.5-2B, and its tokens count toward the cost (Appendix~D). Both settings were fixed before testing. Since the card-based rows and \bSumm use the repair ladder wherever \method does, each differs from \method only in what the agent sees or when it reads.

Nothing is tuned on test episodes. The gate is trained on paired decisions from training or development episodes, and every other tuned choice, namely the read rates of \method and \bThresh and the switch for the repair ladder, is made on development episodes alone, by the rules of Section~\ref{sec:method}. We froze the configuration together with the code hash before the first test run of a tuned method. Untuned rows could run on the test set earlier, but their results stayed unopened until the freeze.

Our main metric is task success as each benchmark defines it, along with the mean score on \webhtml and \sciw. For cost, we count agent input tokens, in total and uncached, decode tokens, LLM calls and reader tokens, all including the card-view calls that a read discards, and a weighted total that charges reader and summariser tokens at their parameter ratio to the agent. We also report the read rate, the repairs at each rung of the ladder, and the time per episode in a separate batch-1 protocol that runs one episode at a time (Appendix~E).

Every difference from \bFull comes with a paired bootstrap 95\% confidence interval over episodes, based on 10{,}000 resamples, and with an exact McNemar test on paired success, Holm-corrected across the rows of each benchmark. \bFull and \method run three seeds on every benchmark, as do most baselines, and the remaining rows run one. For three-seed rows we average each episode over its seeds before bootstrapping, and for the McNemar test an episode counts as solved when at least two of its seeds succeed. Appendix~G lists the seeds of every row.

\section{Results}
\label{sec:results}

\begin{table*}[t]
\centering
\normalsize
\setlength{\tabcolsep}{5pt}
\caption{Main results on the test sets.}
\label{tab:main}
\begin{tabular}{lcrrrrrrrr}
\toprule
Method & Seeds & \multicolumn{3}{c}{\webhtml} & \multicolumn{2}{c}{\medagent} & \multicolumn{3}{c}{\sciw} \\
\cmidrule(lr){3-5} \cmidrule(lr){6-7} \cmidrule(lr){8-10}
 &  & Succ$\uparrow$ & Score$\uparrow$ & $\Delta$Tok$\downarrow$ & Succ$\uparrow$ & $\Delta$Tok$\downarrow$ & Succ$\uparrow$ & Score$\uparrow$ & $\Delta$Tok$\downarrow$ \\
\midrule
\multicolumn{10}{l}{\textit{Reference}} \\
\bFull & 3/3/3 & \R{v4.webhtml.full.mean.succ}{\small$\pm$\R{v4.webhtml.full.mean.ci}} & \R{v4.webhtml.full.mean.score} & (\R{v4.webhtml.full.mean.tok}k) & \R{v4.medagent.full.mean.succ}{\small$\pm$\R{v4.medagent.full.mean.ci}} & (\R{v4.medagent.full.mean.tok}k) & \R{v4.sciw.full.mean.succ}{\small$\pm$\R{v4.sciw.full.mean.ci}} & \R{v4.sciw.full.mean.score} & (\R{v4.sciw.full.mean.tok}k) \\
\midrule
\multicolumn{10}{l}{\textit{Shorten every observation}} \\
\bSumm & 3/3/3 & \R{v4.webhtml.summ.mean.succ}\RO{v4.webhtml.summ.mean.sig}{\small$\pm$\R{v4.webhtml.summ.mean.ci}} & \R{v4.webhtml.summ.mean.score} & \R{v4.webhtml.summ.mean.dtokp} & \R{v4.medagent.summ.mean.succ}\RO{v4.medagent.summ.mean.sig}{\small$\pm$\R{v4.medagent.summ.mean.ci}} & \R{v4.medagent.summ.mean.dtokp} & \R{v4.sciw.summ.mean.succ}\RO{v4.sciw.summ.mean.sig}{\small$\pm$\R{v4.sciw.summ.mean.ci}} & \R{v4.sciw.summ.mean.score} & \R{v4.sciw.summ.mean.dtokp} \\
\bMask & 3/3/1 & \R{v4.webhtml.mask.mean.succ}\RO{v4.webhtml.mask.mean.sig}{\small$\pm$\R{v4.webhtml.mask.mean.ci}} & \R{v4.webhtml.mask.mean.score} & \R{v4.webhtml.mask.mean.dtokp} & \R{v4.medagent.mask.mean.succ}\RO{v4.medagent.mask.mean.sig}{\small$\pm$\R{v4.medagent.mask.mean.ci}} & \R{v4.medagent.mask.mean.dtokp} & \R{v4.sciw.mask.s0.succ}\RO{v4.sciw.mask.s0.sig}{\small$\pm$\R{v4.sciw.mask.s0.ci}} & \R{v4.sciw.mask.s0.score} & \best{\R{v4.sciw.mask.s0.dtokp}} \\
\midrule
\multicolumn{10}{l}{\textit{Same cards, another read decision (repair as in \method)}} \\
\bNever & 3/3/1 & \R{v4.webhtml.never.mean.succ}\RO{v4.webhtml.never.mean.sig}{\small$\pm$\R{v4.webhtml.never.mean.ci}} & \R{v4.webhtml.never.mean.score} & \best{\R{v4.webhtml.never.mean.dtokp}} & \R{v4.medagent.never.mean.succ}\RO{v4.medagent.never.mean.sig}{\small$\pm$\R{v4.medagent.never.mean.ci}} & \R{v4.medagent.never.mean.dtokp} & \R{v4.sciw.never.s0.succ}\RO{v4.sciw.never.s0.sig}{\small$\pm$\R{v4.sciw.never.s0.ci}} & \R{v4.sciw.never.s0.score} & \R{v4.sciw.never.s0.dtokp} \\
\bLLMRead & 1/3/1 & \R{v4.webhtml.llmread.s0.succ}\RO{v4.webhtml.llmread.s0.sig}{\small$\pm$\R{v4.webhtml.llmread.s0.ci}} & \R{v4.webhtml.llmread.s0.score} & \R{v4.webhtml.llmread.s0.dtokp} & \R{v4.medagent.llmread.mean.succ}\RO{v4.medagent.llmread.mean.sig}{\small$\pm$\R{v4.medagent.llmread.mean.ci}} & \R{v4.medagent.llmread.mean.dtokp} & \R{v4.sciw.llmread.s0.succ}\RO{v4.sciw.llmread.s0.sig}{\small$\pm$\R{v4.sciw.llmread.s0.ci}} & \R{v4.sciw.llmread.s0.score} & \R{v4.sciw.llmread.s0.dtokp} \\
\bThresh & 3/3/3 & \R{v4.webhtml.thresh.mean.succ}\RO{v4.webhtml.thresh.mean.sig}{\small$\pm$\R{v4.webhtml.thresh.mean.ci}} & \R{v4.webhtml.thresh.mean.score} & \R{v4.webhtml.thresh.mean.dtokp} & \R{v4.medagent.thresh.mean.succ}\RO{v4.medagent.thresh.mean.sig}{\small$\pm$\R{v4.medagent.thresh.mean.ci}} & \R{v4.medagent.thresh.mean.dtokp} & \R{v4.sciw.thresh.mean.succ}\RO{v4.sciw.thresh.mean.sig}{\small$\pm$\R{v4.sciw.thresh.mean.ci}} & \R{v4.sciw.thresh.mean.score} & \R{v4.sciw.thresh.mean.dtokp} \\
\bRand & 3/--/3 & \R{v4.webhtml.rand.mean.succ}\RO{v4.webhtml.rand.mean.sig}{\small$\pm$\R{v4.webhtml.rand.mean.ci}} & \R{v4.webhtml.rand.mean.score} & \R{v4.webhtml.rand.mean.dtokp} & \NA & \NA & \best{\R{v4.sciw.rand.mean.succ}}\RO{v4.sciw.rand.mean.sig}{\small$\pm$\R{v4.sciw.rand.mean.ci}} & \R{v4.sciw.rand.mean.score} & \R{v4.sciw.rand.mean.dtokp} \\
\midrule
\multicolumn{10}{l}{\textit{Repair ladder on or off}} \\
\bFullR & 1/3/1 & \R{v4.webhtml.fullr.s0.succ}\RO{v4.webhtml.fullr.s0.sig}{\small$\pm$\R{v4.webhtml.fullr.s0.ci}} & \R{v4.webhtml.fullr.s0.score} & \R{v4.webhtml.fullr.s0.dtokp} & \best{\R{v4.medagent.fullr.mean.succ}}\RO{v4.medagent.fullr.mean.sig}{\small$\pm$\R{v4.medagent.fullr.mean.ci}} & \R{v4.medagent.fullr.mean.dtokp} & \R{v4.sciw.fullr.s0.succ}\RO{v4.sciw.fullr.s0.sig}{\small$\pm$\R{v4.sciw.fullr.s0.ci}} & \R{v4.sciw.fullr.s0.score} & \R{v4.sciw.fullr.s0.dtokp} \\
\methodnoR & 1/--/1 & \R{v4.webhtml.itrnor.s0.succ}\RO{v4.webhtml.itrnor.s0.sig}{\small$\pm$\R{v4.webhtml.itrnor.s0.ci}} & \R{v4.webhtml.itrnor.s0.score} & \R{v4.webhtml.itrnor.s0.dtokp} & \NA & \NA & \R{v4.sciw.itrnor.s0.succ}\RO{v4.sciw.itrnor.s0.sig}{\small$\pm$\R{v4.sciw.itrnor.s0.ci}} & \R{v4.sciw.itrnor.s0.score} & \R{v4.sciw.itrnor.s0.dtokp} \\
\midrule
\multicolumn{10}{l}{\textit{Ours}} \\
\method & 3/3/3 & \best{\R{v4.webhtml.itr.mean.succ}}\RO{v4.webhtml.itr.mean.sig}{\small$\pm$\R{v4.webhtml.itr.mean.ci}} & \best{\R{v4.webhtml.itr.mean.score}} & \R{v4.webhtml.itr.mean.dtokp} & \R{v4.medagent.itr.mean.succ}\RO{v4.medagent.itr.mean.sig}{\small$\pm$\R{v4.medagent.itr.mean.ci}} & \best{\R{v4.medagent.itr.mean.dtokp}} & \R{v4.sciw.itr.mean.succ}\RO{v4.sciw.itr.mean.sig}{\small$\pm$\R{v4.sciw.itr.mean.ci}} & \best{\R{v4.sciw.itr.mean.score}} & \R{v4.sciw.itr.mean.dtokp} \\
\bottomrule
\end{tabular}
\end{table*}

\begin{figure*}[t]
\centering
\begin{tikzpicture}
\begin{groupplot}[group style={group size=3 by 1, horizontal sep=11mm},
  width=0.36\textwidth, height=44mm, xmode=log, log ticks with fixed point,
  xlabel={agent input tokens / episode ($\times10^3$)}, xlabel style={font=\footnotesize, yshift=1mm},
  ylabel style={font=\footnotesize, yshift=-1mm}, tick label style={font=\footnotesize}, title style={font=\small, yshift=-1mm},
  every axis plot/.append style={only marks, mark size=2.4pt, line width=0.5pt},
  error bars/y dir=both, error bars/y explicit, error bars/error bar style={line width=0.5pt},
  error bars/error mark options={rotate=90, mark size=1.5pt, line width=0.5pt},
  legend style={font=\footnotesize, draw=none, column sep=3pt, /tikz/every even column/.append style={column sep=6pt}},
  legend columns=10, enlarge x limits=0.08, enlarge y limits=0.06]
\nextgroupplot[title={\webhtml}, xtick={15,30,60,100}, ylabel={success (\%)}, legend to name=figparetolegend]
\addplot[black, mark=*] coordinates {(102.111,34.00) += (0,3.80) -= (0,3.67)};
\addlegendentry{\bFull}
\addplot[black, mark=o] coordinates {(96.671,36.80) += (0,4.40) -= (0,4.20)};
\addlegendentry{\bFullR}
\addplot[gray, mark=triangle*] coordinates {(28.531,14.93) += (0,2.60) -= (0,2.47)};
\addlegendentry{\bSumm}
\addplot[gray, mark=square*] coordinates {(29.397,31.53) += (0,3.80) -= (0,3.60)};
\addlegendentry{\bMask}
\addplot[blue!70!black, mark=diamond*] coordinates {(15.209,34.33) += (0,3.80) -= (0,3.67)};
\addlegendentry{\bNever}
\addplot[blue!70!black, mark=diamond] coordinates {(15.750,33.60) += (0,4.20) -= (0,4.20)};
\addlegendentry{\bLLMRead}
\addplot[teal, mark=pentagon*] coordinates {(45.311,39.20) += (0,4.00) -= (0,3.87)};
\addlegendentry{\bThresh}
\addplot[teal, mark=pentagon] coordinates {(66.594,39.47) += (0,3.80) -= (0,3.73)};
\addlegendentry{\bRand}
\addplot[orange!90!black, mark=star, mark size=3.1pt] coordinates {(56.081,37.80) += (0,4.40) -= (0,4.20)};
\addlegendentry{\methodnoR}
\addplot[red!85!black, mark=*, mark size=3.3pt] coordinates {(54.265,40.80) += (0,4.00) -= (0,3.93)};
\addlegendentry{\method}
\nextgroupplot[title={\medagent}, xtick={5,10,20}]
\addplot[black, mark=*] coordinates {(17.844,60.50) += (0,6.50) -= (0,6.50)};
\addplot[black, mark=o] coordinates {(16.735,61.83) += (0,6.50) -= (0,6.50)};
\addplot[gray, mark=triangle*] coordinates {(5.324,19.33) += (0,5.17) -= (0,4.83)};
\addplot[gray, mark=square*] coordinates {(13.464,43.83) += (0,6.83) -= (0,6.67)};
\addplot[blue!70!black, mark=diamond*] coordinates {(12.094,58.00) += (0,6.83) -= (0,6.83)};
\addplot[blue!70!black, mark=diamond] coordinates {(12.054,58.00) += (0,6.83) -= (0,6.83)};
\addplot[teal, mark=pentagon*] coordinates {(14.974,61.17) += (0,6.67) -= (0,6.50)};
\addplot[red!85!black, mark=*, mark size=3.3pt] coordinates {(11.998,58.50) += (0,6.83) -= (0,6.67)};
\nextgroupplot[title={\sciw}, xtick={160,200,250}]
\addplot[black, mark=*] coordinates {(197.944,31.32) += (0,6.49) -= (0,6.26)};
\addplot[black, mark=o] coordinates {(186.020,29.53) += (0,7.38) -= (0,7.38)};
\addplot[gray, mark=triangle*] coordinates {(175.762,25.95) += (0,6.04) -= (0,5.82)};
\addplot[gray, mark=square*] coordinates {(162.720,27.52) += (0,7.38) -= (0,6.71)};
\addplot[blue!70!black, mark=diamond*] coordinates {(273.244,10.07) += (0,5.37) -= (0,4.70)};
\addplot[blue!70!black, mark=diamond] coordinates {(212.502,25.50) += (0,7.38) -= (0,6.71)};
\addplot[teal, mark=pentagon*] coordinates {(183.198,30.20) += (0,6.49) -= (0,6.26)};
\addplot[teal, mark=pentagon] coordinates {(181.120,31.99) += (0,6.04) -= (0,5.82)};
\addplot[orange!90!black, mark=star, mark size=3.1pt] coordinates {(231.769,25.50) += (0,7.38) -= (0,6.71)};
\addplot[red!85!black, mark=*, mark size=3.3pt] coordinates {(171.789,31.10) += (0,6.04) -= (0,5.82)};
\end{groupplot}
\end{tikzpicture}
\\[1mm]
\ref{figparetolegend}
\caption{Cost and success on the test sets.}
\Description{Three scatter plots, one per benchmark (WebShop-HTML, MedAgentBench, ScienceWorld), of task success in percent against agent input tokens per episode in thousands on a log scale, one point with a confidence bar per method. On WebShop-HTML, ITR is highest at about 41 percent with about 54 thousand tokens, against Full at 34 percent with 102 thousand. On MedAgentBench and ScienceWorld, ITR is close to Full in success with fewer tokens; cards alone (Never) fail on ScienceWorld.}
\label{fig:pareto}
\end{figure*}
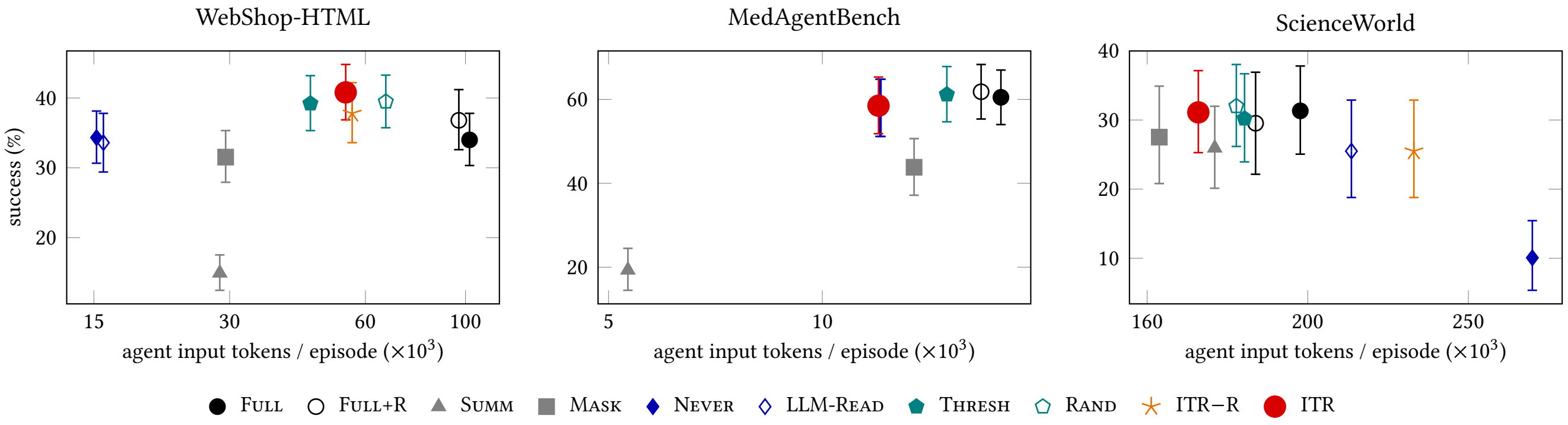
\begin{figure*}[t]
\centering
\begin{minipage}[t]{0.45\textwidth}\centering
\begin{tikzpicture}
\begin{axis}[width=0.96\linewidth, height=44mm, xmode=log, log ticks with fixed point,
  xtick={125,250,500,1000,2000,4000,8000,16000}, xticklabels={125,250,500,1k,2k,4k,8k,16k},
  ymin=-5, ymax=105, ytick={0,25,50,75,100},
  xlabel={mean observation length in the bin (tokens)}, ylabel={\%},
  xlabel style={font=\footnotesize, yshift=1mm}, ylabel style={font=\footnotesize, yshift=-1mm},
  tick label style={font=\footnotesize}, title={(a) Savings by observation length (\method, one test run)},
  title style={font=\small, yshift=-1mm},
  legend to name=figlengthlegendA,
  legend style={font=\footnotesize, draw=none, column sep=3pt,
    /tikz/every even column/.append style={column sep=4pt}}, legend columns=2]
\addplot[blue!70!black, solid, mark=*, mark size=2pt, line width=0.9pt] coordinates {(443,0.0) (762,3.0) (1494,55.0) (2827,29.0) (6046,50.0) (15539,8.0)};
\addlegendentry{\webhtml tokens saved}
\addplot[blue!70!black, densely dashed, mark=o, mark size=2pt, line width=0.9pt] coordinates {(443,100.0) (762,98.0) (1494,39.0) (2827,70.0) (6046,49.0) (15539,88.0)};
\addlegendentry{\webhtml read rate}
\addplot[orange!85!black, solid, mark=*, mark size=2pt, line width=0.9pt] coordinates {(126,39.0) (265,62.0)};
\addlegendentry{\sciw tokens saved}
\addplot[orange!85!black, densely dashed, mark=o, mark size=2pt, line width=0.9pt] coordinates {(126,31.0) (265,21.0)};
\addlegendentry{\sciw read rate}
\end{axis}
\end{tikzpicture}\\[1mm]
\ref{figlengthlegendA}
\end{minipage}\hfill
\begin{minipage}[t]{0.535\textwidth}\centering
\begin{tikzpicture}
\begin{groupplot}[group style={group size=3 by 1, horizontal sep=7.5mm},
  width=0.395\linewidth, height=44mm,
  xlabel={$\Delta$tokens (\%)}, xlabel style={font=\footnotesize, yshift=1mm},
  ylabel style={font=\footnotesize, yshift=-1mm},
  tick label style={font=\footnotesize}, title style={font=\small, yshift=-1mm, text depth=0.25em},
  every axis plot/.append style={only marks, mark size=2.3pt, line width=0.5pt},
  error bars/y dir=both, error bars/y explicit, error bars/x dir=both, error bars/x explicit,
  error bars/error bar style={line width=0.5pt}, error bars/error mark options={mark size=1.3pt, line width=0.5pt},
  extra x ticks={0}, extra x tick labels={}, extra x tick style={grid=major, grid style={gray!60, densely dotted}},
  extra y ticks={0}, extra y tick labels={}, extra y tick style={grid=major, grid style={gray!60, densely dotted}},
  legend style={font=\footnotesize, draw=none, column sep=2pt, /tikz/every even column/.append style={column sep=4pt}},
  legend columns=5]
\nextgroupplot[title={(b) \webhtml}, xmin=-91, xmax=-25, ymin=-6, ymax=11, ylabel={$\Delta$success (points)}, legend to name=figlengthlegend]
\addplot[blue!70!black, mark=diamond*] coordinates {(-85.11,0.33) += (1.48,3.67) -= (1.29,3.67)};
\addlegendentry{\bNever}
\addplot[blue!70!black, mark=diamond] coordinates {(-84.58,-0.40) += (1.77,3.93) -= (1.58,4.00)};
\addlegendentry{\bLLMRead}
\addplot[teal, mark=pentagon*] coordinates {(-55.63,5.20) += (5.44,3.00) -= (4.99,3.00)};
\addlegendentry{\bThresh}
\addplot[teal, mark=pentagon] coordinates {(-34.78,5.47) += (4.52,2.27) -= (4.34,2.20)};
\addlegendentry{\bRand}
\addplot[red!85!black, mark=*, mark size=3.2pt] coordinates {(-46.86,6.80) += (5.49,2.87) -= (5.18,2.80)};
\addlegendentry{\method}
\nextgroupplot[title={\medagent}, xmin=-41, xmax=-7, ymin=-7, ymax=4]
\addplot[blue!70!black, mark=diamond*] coordinates {(-32.23,-2.50) += (5.87,3.17) -= (5.62,3.17)};
\addplot[blue!70!black, mark=diamond] coordinates {(-32.45,-2.50) += (5.63,2.83) -= (5.57,3.00)};
\addplot[teal, mark=pentagon*] coordinates {(-16.09,0.67) += (6.27,2.33) -= (6.71,2.33)};
\addplot[red!85!black, mark=*, mark size=3.2pt] coordinates {(-32.76,-2.00) += (5.34,2.83) -= (5.40,3.00)};
\nextgroupplot[title={\sciw}, xmin=-28, xmax=66, ymin=-32, ymax=10]
\addplot[blue!70!black, mark=diamond*] coordinates {(38.04,-21.25) += (20.85,7.61) -= (17.67,7.38)};
\addplot[blue!70!black, mark=diamond] coordinates {(7.35,-5.82) += (13.65,8.05) -= (12.58,8.05)};
\addplot[teal, mark=pentagon*] coordinates {(-7.45,-1.12) += (8.45,6.49) -= (8.01,6.49)};
\addplot[teal, mark=pentagon] coordinates {(-8.50,0.67) += (9.01,5.82) -= (8.11,5.82)};
\addplot[red!85!black, mark=*, mark size=3.2pt] coordinates {(-13.21,-0.22) += (8.64,5.59) -= (8.18,5.59)};
\end{groupplot}
\end{tikzpicture}\\[1mm]
\ref{figlengthlegend}
\end{minipage}
\caption{Savings by length (a) and read policies (b).}
\Description{Panel (a): line plot of tokens saved and read rate, in percent, against mean observation length per bin on a log scale, for WebShop-HTML and ScienceWorld. On WebShop-HTML, pages under 1,000 tokens are read almost always and save almost nothing, while pages of 1,000 to 8,000 tokens are read 39 to 70 percent of the time and save 29 to 55 percent of their tokens. Panel (b): three scatter plots, one per benchmark, of the change in success in points against the change in agent input tokens in percent relative to Full, for Never, LLM-Read, Thresh, Rand and ITR, with confidence bars. On WebShop-HTML, Never and LLM-Read stay level with Full at 85 percent fewer tokens, and Thresh, Rand and ITR gain 5 to 7 points at 56, 35 and 47 percent fewer tokens. On MedAgentBench, Never, LLM-Read and ITR lose about 2 points with a third fewer tokens, and Thresh gains 0.7 points with 16 percent fewer. On ScienceWorld, cards alone (Never) lose 21 points and use 38 percent more tokens, while Thresh, Rand and ITR stay within about 1 point of Full with 7 to 13 percent fewer tokens.}
\label{fig:length}
\end{figure*}
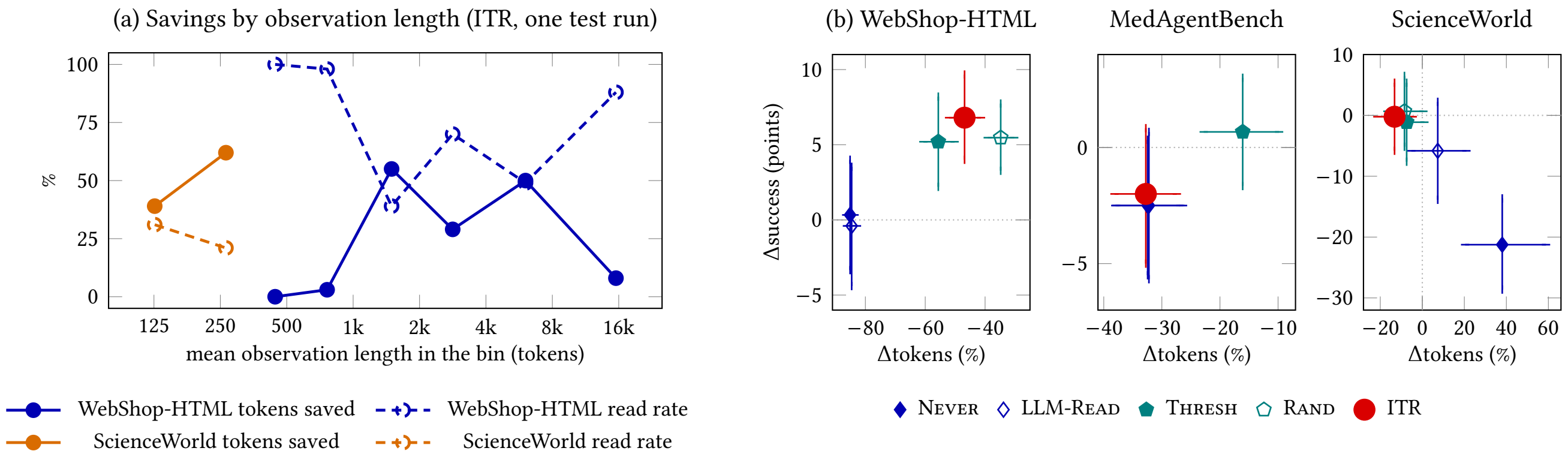

\begin{table*}[t]
\centering
\normalsize
\setlength{\tabcolsep}{4pt}
\caption{Cost per test episode, in thousands of tokens, counting the reader.}
\label{tab:costs}
\begin{tabular}{lrrrrrrrrrrrrrrr}
\toprule
Method & \multicolumn{5}{c}{\webhtml} & \multicolumn{5}{c}{\medagent} & \multicolumn{5}{c}{\sciw} \\
\cmidrule(lr){2-6} \cmidrule(lr){7-11} \cmidrule(lr){12-16}
 & Tok$\downarrow$ & Rdr & W.Tot$\downarrow$ & Read & p50$\downarrow$ & Tok$\downarrow$ & Rdr & W.Tot$\downarrow$ & Read & p50$\downarrow$ & Tok$\downarrow$ & Rdr & W.Tot$\downarrow$ & Read & p50$\downarrow$ \\
\midrule
\bFull & \R{v4.webhtml.full.mean.tok} & 0 & \R{v4.webhtml.full.mean.wtok} & 100 & \R{v4.webhtml.full.lat.latp50} & \R{v4.medagent.full.mean.tok} & 0 & \R{v4.medagent.full.mean.wtok} & 100 & \R{v4.medagent.full.lat.latp50} & \R{v4.sciw.full.mean.tok} & 0 & \R{v4.sciw.full.mean.wtok} & 100 & \R{v4.sciw.full.lat.latp50} \\
\bMask & \R{v4.webhtml.mask.mean.tok} & 0 & \R{v4.webhtml.mask.mean.wtok} & 100 & \R{v4.webhtml.mask.lat.latp50} & \R{v4.medagent.mask.mean.tok} & 0 & \R{v4.medagent.mask.mean.wtok} & 100 & \R{v4.medagent.mask.lat.latp50} & \best{\R{v4.sciw.mask.s0.tok}} & 0 & \best{\R{v4.sciw.mask.s0.wtok}} & 100 & \R{v4.sciw.mask.lat.latp50} \\
\bNever & \best{\R{v4.webhtml.never.mean.tok}} & \R{v4.webhtml.never.mean.rtok} & \best{\R{v4.webhtml.never.mean.wtok}} & \R{v4.webhtml.never.mean.read} & \R{v4.webhtml.never.lat.latp50} & \R{v4.medagent.never.mean.tok} & \R{v4.medagent.never.mean.rtok} & \best{\R{v4.medagent.never.mean.wtok}} & \R{v4.medagent.never.mean.read} & \best{\R{v4.medagent.never.lat.latp50}} & \R{v4.sciw.never.s0.tok} & \R{v4.sciw.never.s0.rtok} & \R{v4.sciw.never.s0.wtok} & \R{v4.sciw.never.s0.read} & \R{v4.sciw.never.lat.latp50} \\
\bThresh & \R{v4.webhtml.thresh.mean.tok} & \R{v4.webhtml.thresh.mean.rtok} & \R{v4.webhtml.thresh.mean.wtok} & \R{v4.webhtml.thresh.mean.read} & \best{\R{v4.webhtml.thresh.lat.latp50}} & \R{v4.medagent.thresh.mean.tok} & \R{v4.medagent.thresh.mean.rtok} & \R{v4.medagent.thresh.mean.wtok} & \R{v4.medagent.thresh.mean.read} & \R{v4.medagent.thresh.lat.latp50} & \R{v4.sciw.thresh.mean.tok} & \R{v4.sciw.thresh.mean.rtok} & \R{v4.sciw.thresh.mean.wtok} & \R{v4.sciw.thresh.mean.read} & \R{v4.sciw.thresh.lat.latp50} \\
\method & \R{v4.webhtml.itr.mean.tok} & \R{v4.webhtml.itr.mean.rtok} & \R{v4.webhtml.itr.mean.wtok} & \R{v4.webhtml.itr.mean.read} & \R{v4.webhtml.itr.lat.latp50} & \best{\R{v4.medagent.itr.mean.tok}} & \R{v4.medagent.itr.mean.rtok} & \R{v4.medagent.itr.mean.wtok} & \R{v4.medagent.itr.mean.read} & \R{v4.medagent.itr.lat.latp50} & \R{v4.sciw.itr.mean.tok} & \R{v4.sciw.itr.mean.rtok} & \R{v4.sciw.itr.mean.wtok} & \R{v4.sciw.itr.mean.read} & \best{\R{v4.sciw.itr.lat.latp50}} \\
\bottomrule
\end{tabular}
\end{table*}

\subsection{Savings without a significant loss of success}
Table~\ref{tab:main} compares all rows with the main agent and reader. Success carries the half-width of its 95\% confidence interval, a raised plus or minus marks a significant difference from \bFull, and token columns give the change against \bFull, whose row gives tokens per episode. In Tables~\ref{tab:main}--\ref{tab:readers}, an upward arrow means higher is better and a downward arrow lower is better, and bold marks the best value in a column, where token and time columns count only rows without a significant loss of success. Figure~\ref{fig:pareto} shows the same rows on the cost--success plane; up and to the left is better.

On \webhtml, \method succeeds on 40.8\% of goals vs.\ 34.0\% for \bFull (+6.8 points, 95\% CI [+4.0, +9.7]; Holm-adjusted McNemar $p<0.001$) with 47\% fewer agent input tokens and 14\% fewer LLM calls. On \medagent and \sciw it stays within the confidence interval of \bFull (58.5\% vs.\ 60.5\%, $-$2.0 [$-$5.0, +0.8]; 31.1\% vs.\ 31.3\%, $-$0.2 [$-$5.8, +5.4]) with 33\% and 13\% fewer agent input tokens. These intervals do not exclude losses larger than 2 points (one-sided 95\% lower bounds $-$4.5 and $-$4.9), so we claim no significant loss, not equivalence.

Fixed reductions trade success for tokens. Keeping only the last observation (\bMask) saves 71\% of tokens on \webhtml but loses 2.5 points, and on \medagent it loses 16.7 points, because records retrieved earlier drop out of view. Summaries fail outright: \bSumm solves 14.9\% of \webhtml goals and 19.3\% of \medagent tasks, because a short summary drops the option values and record fields that the next action needs. Even with the card's 200-token budget and a prompt that copies ids, options and buttons exactly, summaries stay 16.0 points below \bFull on a 200-goal subset (one run, added after the main results; Appendix~G).

\subsection{Which observations to read}
Every read policy in Table~\ref{tab:main} sees the same cards, so differences between \bNever, \bLLMRead, \bThresh, \bRand and \method come only from which observations the agent reads. Cards alone (\bNever) show no significant loss against \bFull on \webhtml (34.3\% vs.\ 34.0\%, with 85\% fewer tokens) and on \medagent (58.0\% vs.\ 60.5\%, with 32\% fewer), but on \sciw they solve only 10.1\% of episodes: without reading, the agent loses track of the simulator's state and its episodes grow longer, so it even spends 38\% \emph{more} tokens. Left to decide for itself (\bLLMRead), the agent almost never asks to read and behaves like \bNever.

On \webhtml, simple read policies on the same cards already beat \bFull: \bThresh reaches 39.2\% and \bRand 39.5\%, so \method's gain does not hinge on a finely tuned gate. The learned gate is the most accurate of them (40.8\%), but not significantly so: over all three seeds, it is 1.3 points above random reads at a similar rate ([$-$0.9, +3.6]), with fewer tokens (47\% vs.\ 35\% below \bFull), because it reads almost every short page and skips more long ones (Section~\ref{sec:analysis}); and 1.6 points above a fixed threshold ([$-$0.6, +3.8]), which reads less and saves more (56\%). Which observations are read matters more than how the decision is learned: a length-only gate that reads the long observations, at a similar rate to \method, loses 6.2 points ([$-$10.0, $-$2.6]) while spending 61\% more.

On \sciw, where cards alone fail, \bThresh, \bRand and \method all stay within the confidence interval of \bFull (30.2--32.0\%). On \medagent, the development rule chose to read only when a read is forced, so \method ends close to \bNever with a third fewer tokens than \bFull; \bThresh reads more and reaches 61.2\% ($+$0.7 against \bFull) with 16\% fewer, so there it beats \method by 4.0 points in one run ([+1.0, +7.5]) at 27\% more tokens: a different point on the success--token trade-off. The cards carry most of the success, and the read decision sets how much of the observations' length the agent pays for (Figure~\ref{fig:length}b).

\subsection{Full cost accounting}
Table~\ref{tab:costs} counts every cost: agent input tokens (Tok), including card-view calls that reads discard, reader tokens (Rdr), a weighted total (W.Tot) that adds decode tokens and charges reader tokens at the reader's parameter ratio to the agent, the read rate, and the median seconds per episode at batch 1 (p50). The weighted total falls by 42\% on \webhtml, 24\% on \medagent and 13\% on \sciw. Like the input-token counts, it includes cached prompt tokens and so measures context volume, not compute. Uncached agent tokens fall by 35\% and 40\% on the first two benchmarks; on \sciw they rise in the main runs, where they depend on how many episodes share the server, while at batch 1 \method and \bFull hit the prefix cache about equally often (90\% and 91\%).

Median batch-1 episode time falls by 17\% on \medagent and \sciw, and rises 1.37-fold on \webhtml, where a page that is both interrogated and read costs a reader prefill and an agent prefill and \method reads 68\% of carded pages; \bThresh, which reads 43\%, has the lowest median there (12\% below \bFull). With 10--20 paired episodes per benchmark, none of these latency differences is significant (Appendix~E), so we claim savings in context, not in time. Fewer tokens do not always mean faster runs~\cite{satish2026beyond}, so we also report calls, steps and re-reads (Appendices~E and~G).

Which variant to deploy depends on the binding resource. \method reaches the highest success on \webhtml, with about half of \bFull's tokens. When latency binds on pages like \webhtml's, \bThresh on the same cards keeps most of the gain (39.2\%) and reads less. Where the agent need not track state, cards alone (\bNever) cut tokens by 32--85\% with no significant loss of success.

\section{When Must the Agent Read?}
\label{sec:analysis}

\begin{table*}[t]
\centering
\normalsize
\setlength{\tabcolsep}{2.5pt}
\caption{Readers and agents on the test sets.}
\label{tab:readers}
\begin{minipage}[t]{0.48\textwidth}\centering
\textit{(a) Readers on \medagent (agent Qwen3.5-9B)}\\[1pt]
\begin{tabular}{lrrrrr}
\toprule
Reader & B & Rate & Succ$\uparrow$ & $\Delta$S$\uparrow$ [95\% CI] & $\Delta$Tok$\downarrow$ \\
\midrule
Decider-2B (main) & \R{v4.all.dec2.static.params} & \R{v4.medagent.itr.dev.a2} & \R{v4.medagent.itr.mean.succ} & \R{v4.medagent.itr.mean.dsucc} [\R{v4.medagent.itr.mean.dsucc_lo}, \R{v4.medagent.itr.mean.dsucc_hi}] & \best{\R{v4.medagent.itr.mean.dtokp}} \\
Decider-4B & \R{v4.all.dec4.static.params} & \R{v4.medagent.itr_dec4b.dev.a2} & \R{v4.medagent.itr_dec4b.mean.succ} & \R{v4.medagent.itr_dec4b.mean.dsucc} [\R{v4.medagent.itr_dec4b.mean.dsucc_lo}, \R{v4.medagent.itr_dec4b.mean.dsucc_hi}] & \R{v4.medagent.itr_dec4b.mean.dtokp} \\
Laya & \R{v4.all.laya.static.params} & \R{v4.medagent.itr_laya.dev.a2} & \best{\R{v4.medagent.itr_laya.mean.succ}} & \best{\R{v4.medagent.itr_laya.mean.dsucc}} [\R{v4.medagent.itr_laya.mean.dsucc_lo}, \R{v4.medagent.itr_laya.mean.dsucc_hi}] & \R{v4.medagent.itr_laya.mean.dtokp} \\
Intern-Decision-4B & \R{v4.all.intern.static.params} & \R{v4.medagent.itr_intern.dev.a2} & \R{v4.medagent.itr_intern.mean.succ} & \R{v4.medagent.itr_intern.mean.dsucc} [\R{v4.medagent.itr_intern.mean.dsucc_lo}, \R{v4.medagent.itr_intern.mean.dsucc_hi}] & \R{v4.medagent.itr_intern.mean.dtokp} \\
Kev-0.8B & \R{v4.all.kev.static.params} & \R{v4.medagent.itr_kev.dev.a2} & \R{v4.medagent.itr_kev.mean.succ} & \R{v4.medagent.itr_kev.mean.dsucc} [\R{v4.medagent.itr_kev.mean.dsucc_lo}, \R{v4.medagent.itr_kev.mean.dsucc_hi}] & \R{v4.medagent.itr_kev.mean.dtokp} \\
\bSelf (agent) & \R{v4.all.q9.static.params} & \R{v4.medagent.itr_self.dev.a2} & \R{v4.medagent.itr_self.mean.succ} & \R{v4.medagent.itr_self.mean.dsucc} [\R{v4.medagent.itr_self.mean.dsucc_lo}, \R{v4.medagent.itr_self.mean.dsucc_hi}] & \R{v4.medagent.itr_self.mean.dtokp} \\
\bottomrule
\end{tabular}
\end{minipage}\hfill
\begin{minipage}[t]{0.51\textwidth}\centering
\textit{(b) Agents with Decider-2B (one run)}\\[1pt]
\begin{tabular}{lrrrrrrrr}
\toprule
Agent & \multicolumn{4}{c}{\webhtml} & \multicolumn{4}{c}{\medagent} \\
\cmidrule(lr){2-5} \cmidrule(lr){6-9}
 & \bFull & \method & $\Delta$S$\uparrow$ & $\Delta$Tok$\downarrow$ & \bFull & \method & $\Delta$S$\uparrow$ & $\Delta$Tok$\downarrow$ \\
\midrule
Qwen3.5-9B & \R{v4.webhtml.full.s0.succ} & \best{\R{v4.webhtml.itr.s0.succ}} & \R{v4.webhtml.itr.s0.dsucc} & \R{v4.webhtml.itr.s0.dtokp} & \best{\R{v4.medagent.full.s0.succ}} & \R{v4.medagent.itr.s0.succ} & \R{v4.medagent.itr.s0.dsucc} & \R{v4.medagent.itr.s0.dtokp} \\
Qwen3.5-4B & \R{v4.webhtml.full_4b.s0.succ} & \best{\R{v4.webhtml.itr_4b.s0.succ}} & \R{v4.webhtml.itr_4b.s0.dsucc} & \R{v4.webhtml.itr_4b.s0.dtokp} & \R{v4.medagent.full_4b.s0.succ} & \best{\R{v4.medagent.itr_4b.s0.succ}} & \R{v4.medagent.itr_4b.s0.dsucc} & \R{v4.medagent.itr_4b.s0.dtokp} \\
Llama 3.1 8B & \R{v4.webhtml.full_llama31.s0.succ} & \best{\R{v4.webhtml.itr_llama31.s0.succ}} & \R{v4.webhtml.itr_llama31.s0.dsucc} & \R{v4.webhtml.itr_llama31.s0.dtokp} & \R{v4.medagent.full_llama31.s0.succ} & \best{\R{v4.medagent.itr_llama31.s0.succ}} & \R{v4.medagent.itr_llama31.s0.dsucc} & \R{v4.medagent.itr_llama31.s0.dtokp} \\
Gemma 3 12B & \R{v4.webhtml.full_gemma3.s0.succ} & \best{\R{v4.webhtml.itr_gemma3.s0.succ}} & \R{v4.webhtml.itr_gemma3.s0.dsucc} & \R{v4.webhtml.itr_gemma3.s0.dtokp} & \best{\R{v4.medagent.full_gemma3.s0.succ}} & \R{v4.medagent.itr_gemma3.s0.succ} & \R{v4.medagent.itr_gemma3.s0.dsucc} & \R{v4.medagent.itr_gemma3.s0.dtokp} \\
Phi-4-mini (3.8B) & \R{v4.webhtml.full_phi4mini.s0.succ} & \best{\R{v4.webhtml.itr_phi4mini.s0.succ}} & \R{v4.webhtml.itr_phi4mini.s0.dsucc} & \R{v4.webhtml.itr_phi4mini.s0.dtokp} & \R{v4.medagent.full_phi4mini.s0.succ} & \best{\R{v4.medagent.itr_phi4mini.s0.succ}} & \R{v4.medagent.itr_phi4mini.s0.dsucc} & \R{v4.medagent.itr_phi4mini.s0.dtokp} \\
\bottomrule
\end{tabular}
\end{minipage}
\end{table*}

The savings come from long observations. On \webhtml, pages of 1--2k tokens are read 39\% of the time and \method saves 55\% of their tokens; pages of 4--8k tokens are read 49\% of the time and it saves half of them. Pages under 1k tokens are almost always read (the first page of every episode by rule, the others by the gate), so they save almost nothing (Figure~\ref{fig:length}a). This is what Eq.~\eqref{eq:breakeven} predicts: with a capped card, the card's share $\ell/L$ and the question overhead $\rho q/L$ fall as $L$ grows, so the break-even read rate rises.

The cards and the repair ladder add up. On \webhtml, the ladder alone raises \bFull's success by 2.8 points (\bFullR), the cards with selective reading alone by 3.8 points (\methodnoR), and both together by 6.8 points (Table~\ref{tab:main}). Within the card, the reader's typed answers mainly save tokens: without them, at the same random read rate, success changes by $-$2.2 points ([$-$5.4, +1.2]) and agent input rises by 13\% (all 500 goals, one run, added after the main results; Appendix~G). On \sciw the cards need the ladder: without it, \method loses 5.8 points against \bFull and spends 17\% more tokens, while with it \method is within 0.2 points of \bFull with 13\% fewer. The reader's repairs (R2) yield admissible commands: all 221 on \webhtml and 98\% of the 175 on \sciw (Appendix~E).

The reader can be swapped with little effect on success, but not on cost. Table~\ref{tab:readers} varies the reader and the agent with everything else fixed. On \medagent, every reader's development rule chose to read only when forced, a read rate of 0 in Table~\ref{tab:readers}a, and success varies little with the reader: Decider-2B reaches 58.5\%, Decider-4B 58.8\%, Laya 60.7\%, Intern-Decision-4B 57.8\% and Kev-0.8B 58.7\%. The readers differ in cost. Laya's 512-token context cannot hold a long record bundle, so its cards force reads on 99\% of observations and save only 7\% of tokens, against 31--33\% for the other four readers. When the agent answers the card questions itself (\bSelf), success is 57.8\% but agent tokens \emph{rise} by 10\% and calls by 44\%, because every card question costs a 9B prefill: a separate small reader is the cheaper choice.

{\sloppy The gains also carry over to other agents. Across five agents, \method shows no significant loss against \bFull in 9 of the 10 agent--benchmark pairs, always with fewer agent input tokens, and significant gains in four, all on \webhtml (Table~\ref{tab:readers}b, where bold marks the better of \bFull and \method for each agent). On \webhtml it raises success for every agent: from 30.2\% to 33.2\% (Qwen3.5-4B), 24.4\% to 29.6\% (Gemma~3~12B), 9.6\% to 23.6\% (Llama~3.1~8B) and 2.6\% to 13.0\% (Phi-4-mini), with 11--54\% fewer tokens. The two weakest agents gain most: with \bFull, 47\% (Llama) and 79\% (Phi-4-mini) of their actions are invalid or unparsable, against 16\% and 39\% with \method. On \medagent, success changes by $-$3.0 to +4.0 points for four agents with 14--34\% fewer tokens; the exception is Gemma~3~12B, which loses 6.5 points (95\% CI [$-$11.0, $-$2.5]).\par}

Cards are not always enough, however. Against \bFull on the same episodes (one run), \method rescues 70 \webhtml goals and harms 35. Of the harmed goals, 14 fail after an observation seen only as a card, 11 fail after a read, and 10 hit the step limit. On \sciw it rescues 22 episodes and harms 20, 14 of them by running out of steps: there the agent must track the state of many objects across steps, which a short card does not convey, and this is why cards alone fail on \sciw.

These cases answer the question in our abstract: typed interrogation saves context when the next decision rests on a few specific items, such as product options or the latest record values, and direct reading is necessary when the agent must track detailed state over many steps or when the reader cannot see the whole observation.

\section{Limitations and Broader Impact}
\label{sec:limitations}

We test three text benchmarks and agents of 3.8--12B parameters; larger or proprietary agents, coding agents, live websites and multi-agent settings remain untested. Cards need a small extractor and a few typed questions per benchmark (Appendix~C), and \method shortens only what enters the history. The gate's labels look only at the next command and come from full-text histories, whereas the deployed gate sees histories with cards. Because we split \medagent into development and test tasks, its success rates are not comparable with published ones. Finally, the reader sees raw pages and records, so injected text could steer cards, reads and repairs, and System~1 models can be misled~\cite{hu2026jevadvbench} or confidently wrong~\cite{alkhubaizi2026gates}. Repairs never run terminal or irreversible commands and reads are forced on errors, but deployments should log both. Cheaper agents widen access to local deployment, but they also make it easier to run many agents with little oversight.

\section{Conclusion}
\label{sec:conclusion}
We treated reading as a decision of the agent. An open System~1 model turns each long observation into a card of exact affordances and typed answers, a gate trained on paired decisions chooses which observations the agent reads in full, and the same model repairs commands that are not admissible. None of it requires training the agent.

On \webhtml, \method raises success from 34.0\% to 40.8\% with 47\% fewer agent input tokens, and success rises for all five agents we test. On \medagent and \sciw, it stays within the confidence interval of full reading's success with 33\% and 13\% fewer input tokens.
Cards suffice when the next decision rests on a few specific items, such as product options or the latest record; reading remains necessary when the agent must track detailed state over many steps, as on \sciw.

\bibliographystyle{ACM-Reference-Format}
\bibliography{references}

\end{document}